\documentclass[10pt]{article}
\usepackage[preprint]{tmlr}
\newif\ifanonymous\anonymousfalse
\usepackage{amsmath,amssymb}
\usepackage{booktabs,array,tabularx,multirow}
\usepackage{graphicx}
\usepackage{hyperref}
\usepackage{url}

\newcommand{\Ledger}{\textsc{Ledger}}
\newcommand{\LedgerFive}{\textsc{Ledger+5}}
\newcommand{\figfull}[3]{\begin{figure}[t]\centering\includegraphics[width=\linewidth]{figures/#1}\caption{#2}\label{#3}\end{figure}}

\newcolumntype{Y}{>{\raggedright\arraybackslash}X}

\makeatletter
\newcommand{\val}[1]{\ifcsname val@#1\endcsname\csname val@#1\endcsname\else\PackageError{values}{Unknown value: #1}{}\textbf{??}\fi}
\newcommand{\valraw}[1]{\ifcsname valraw@#1\endcsname\csname valraw@#1\endcsname\else\PackageError{values}{Unknown value: #1}{}\textbf{??}\fi}
\makeatother
\expandafter\gdef\csname val@s01:A: mu in the coefficient file\endcsname{0.305509686}\expandafter\gdef\csname valraw@s01:A: mu in the coefficient file\endcsname{0.305509686}
\expandafter\gdef\csname val@s01:A: sigma in the coefficient file\endcsname{0.254598856}\expandafter\gdef\csname valraw@s01:A: sigma in the coefficient file\endcsname{0.254598856}
\expandafter\gdef\csname val@s01:A: mean of the raw target on the 4,096 reference inputs\endcsname{0.30550968647003174}\expandafter\gdef\csname valraw@s01:A: mean of the raw target on the 4,096 reference inputs\endcsname{0.30550968647003174}
\expandafter\gdef\csname val@s01:A: population s.d. of the raw target on the reference inputs\endcsname{0.25459885597229004}\expandafter\gdef\csname valraw@s01:A: population s.d. of the raw target on the reference inputs\endcsname{0.25459885597229004}
\expandafter\gdef\csname val@s01:A: s.d. of adaptation labels minus g x nominal 0.03\endcsname{0.03}\expandafter\gdef\csname valraw@s01:A: s.d. of adaptation labels minus g x nominal 0.03\endcsname{0.03}
\expandafter\gdef\csname val@s01:A: adaptation set has 512 examples\endcsname{512}\expandafter\gdef\csname valraw@s01:A: adaptation set has 512 examples\endcsname{512}
\expandafter\gdef\csname val@s01:B: mu in the coefficient file\endcsname{-0.016323552}\expandafter\gdef\csname valraw@s01:B: mu in the coefficient file\endcsname{-0.016323552}
\expandafter\gdef\csname val@s01:B: sigma in the coefficient file\endcsname{1.193136334}\expandafter\gdef\csname valraw@s01:B: sigma in the coefficient file\endcsname{1.193136334}
\expandafter\gdef\csname val@s01:B: mean of the raw target on the 4,096 reference inputs\endcsname{-0.016323551535606384}\expandafter\gdef\csname valraw@s01:B: mean of the raw target on the 4,096 reference inputs\endcsname{-0.016323551535606384}
\expandafter\gdef\csname val@s01:B: population s.d. of the raw target on the reference inputs\endcsname{1.1931363344192505}\expandafter\gdef\csname valraw@s01:B: population s.d. of the raw target on the reference inputs\endcsname{1.1931363344192505}
\expandafter\gdef\csname val@s01:B: s.d. of adaptation labels minus g x nominal 0.03\endcsname{0.03}\expandafter\gdef\csname valraw@s01:B: s.d. of adaptation labels minus g x nominal 0.03\endcsname{0.03}
\expandafter\gdef\csname val@s01:B: adaptation set has 512 examples\endcsname{512}\expandafter\gdef\csname valraw@s01:B: adaptation set has 512 examples\endcsname{512}
\expandafter\gdef\csname val@s01:C: mu in the coefficient file\endcsname{-0.479069501}\expandafter\gdef\csname valraw@s01:C: mu in the coefficient file\endcsname{-0.479069501}
\expandafter\gdef\csname val@s01:C: sigma in the coefficient file\endcsname{0.156621277}\expandafter\gdef\csname valraw@s01:C: sigma in the coefficient file\endcsname{0.156621277}
\expandafter\gdef\csname val@s01:C: mean of the raw target on the 4,096 reference inputs\endcsname{-0.4790695011615753}\expandafter\gdef\csname valraw@s01:C: mean of the raw target on the 4,096 reference inputs\endcsname{-0.4790695011615753}
\expandafter\gdef\csname val@s01:C: population s.d. of the raw target on the reference inputs\endcsname{0.1566212773323059}\expandafter\gdef\csname valraw@s01:C: population s.d. of the raw target on the reference inputs\endcsname{0.1566212773323059}
\expandafter\gdef\csname val@s01:C: s.d. of adaptation labels minus g x nominal 0.03\endcsname{0.03}\expandafter\gdef\csname valraw@s01:C: s.d. of adaptation labels minus g x nominal 0.03\endcsname{0.03}
\expandafter\gdef\csname val@s01:C: adaptation set has 512 examples\endcsname{512}\expandafter\gdef\csname valraw@s01:C: adaptation set has 512 examples\endcsname{512}
\expandafter\gdef\csname val@s01:A: MSE of a constant predictor on the adaptation labels\endcsname{1.048177}\expandafter\gdef\csname valraw@s01:A: MSE of a constant predictor on the adaptation labels\endcsname{1.048177}
\expandafter\gdef\csname val@s01:B: MSE of a constant predictor on the adaptation labels\endcsname{1.066200}\expandafter\gdef\csname valraw@s01:B: MSE of a constant predictor on the adaptation labels\endcsname{1.066200}
\expandafter\gdef\csname val@s01:C: MSE of a constant predictor on the adaptation labels\endcsname{1.027057}\expandafter\gdef\csname valraw@s01:C: MSE of a constant predictor on the adaptation labels\endcsname{1.027057}
\expandafter\gdef\csname val@s01:A: nine-segment lower bound, noisy labels\endcsname{0.000838}\expandafter\gdef\csname valraw@s01:A: nine-segment lower bound, noisy labels\endcsname{0.000838}
\expandafter\gdef\csname val@s01:A: dynamic program and separate least-squares fits agree\endcsname{0.0}\expandafter\gdef\csname valraw@s01:A: dynamic program and separate least-squares fits agree\endcsname{0.0}
\expandafter\gdef\csname val@s01:B: nine-segment lower bound, noisy labels\endcsname{0.090898}\expandafter\gdef\csname valraw@s01:B: nine-segment lower bound, noisy labels\endcsname{0.090898}
\expandafter\gdef\csname val@s01:B: dynamic program and separate least-squares fits agree\endcsname{0.0}\expandafter\gdef\csname valraw@s01:B: dynamic program and separate least-squares fits agree\endcsname{0.0}
\expandafter\gdef\csname val@s01:B: nine-segment lower bound, noise-free labels\endcsname{0.089865}\expandafter\gdef\csname valraw@s01:B: nine-segment lower bound, noise-free labels\endcsname{0.089865}
\expandafter\gdef\csname val@s01:C: nine-segment lower bound, noisy labels\endcsname{0.000863}\expandafter\gdef\csname valraw@s01:C: nine-segment lower bound, noisy labels\endcsname{0.000863}
\expandafter\gdef\csname val@s01:C: dynamic program and separate least-squares fits agree\endcsname{0.0}\expandafter\gdef\csname valraw@s01:C: dynamic program and separate least-squares fits agree\endcsname{0.0}
\expandafter\gdef\csname val@s01:C: nine-segment lower bound, noise-free labels\endcsname{0.000121}\expandafter\gdef\csname valraw@s01:C: nine-segment lower bound, noise-free labels\endcsname{0.000121}
\expandafter\gdef\csname val@s01:B: attained upper bound L-BFGS, seed 231\endcsname{0.366493}\expandafter\gdef\csname valraw@s01:B: attained upper bound L-BFGS, seed 231\endcsname{0.366493}
\expandafter\gdef\csname val@s01:B: evaluation of that minimum\endcsname{522}\expandafter\gdef\csname valraw@s01:B: evaluation of that minimum\endcsname{522}
\expandafter\gdef\csname val@s01:B: float64 replay of that state\endcsname{0.3664928674697876}\expandafter\gdef\csname valraw@s01:B: float64 replay of that state\endcsname{0.3664928674697876}
\expandafter\gdef\csname val@s01:C: attained upper bound L-BFGS, seed 231\endcsname{0.000918}\expandafter\gdef\csname valraw@s01:C: attained upper bound L-BFGS, seed 231\endcsname{0.000918}
\expandafter\gdef\csname val@s01:C: evaluation of that minimum\endcsname{438}\expandafter\gdef\csname valraw@s01:C: evaluation of that minimum\endcsname{438}
\expandafter\gdef\csname val@s01:C: float64 replay of that state\endcsname{0.0009177206084132195}\expandafter\gdef\csname valraw@s01:C: float64 replay of that state\endcsname{0.0009177206084132195}
\expandafter\gdef\csname val@s01:A: attained upper bound separate long Adam run, recorded loss\endcsname{0.000895}\expandafter\gdef\csname valraw@s01:A: attained upper bound separate long Adam run, recorded loss\endcsname{0.000895}
\expandafter\gdef\csname val@s01:A: evaluation of that minimum\endcsname{39,605}\expandafter\gdef\csname valraw@s01:A: evaluation of that minimum\endcsname{39605}
\expandafter\gdef\csname val@s02:valid updates per trajectory\endcsname{1,400}\expandafter\gdef\csname valraw@s02:valid updates per trajectory\endcsname{1400}
\expandafter\gdef\csname val@s02:evaluations per trajectory\endcsname{1,401}\expandafter\gdef\csname valraw@s02:evaluations per trajectory\endcsname{1401}
\expandafter\gdef\csname val@s02:evaluation count in the middle of the window\endcsname{701}\expandafter\gdef\csname valraw@s02:evaluation count in the middle of the window\endcsname{701}
\expandafter\gdef\csname val@s02:updates in half the window\endcsname{700}\expandafter\gdef\csname valraw@s02:updates in half the window\endcsname{700}
\expandafter\gdef\csname val@s02:valid updates of the 36 trajectories\endcsname{50,400}\expandafter\gdef\csname valraw@s02:valid updates of the 36 trajectories\endcsname{50400}
\expandafter\gdef\csname val@s02:valid updates of one history condition\endcsname{25,200}\expandafter\gdef\csname valraw@s02:valid updates of one history condition\endcsname{25200}
\expandafter\gdef\csname val@s02:evaluations of the 234 runs\endcsname{327,834}\expandafter\gdef\csname valraw@s02:evaluations of the 234 runs\endcsname{327834}
\expandafter\gdef\csname val@s02:evaluations of the 198 numerical runs\endcsname{277,398}\expandafter\gdef\csname valraw@s02:evaluations of the 198 numerical runs\endcsname{277398}
\expandafter\gdef\csname val@s02:trajectories with L end < L mid < L 1\endcsname{36}\expandafter\gdef\csname valraw@s02:trajectories with L end < L mid < L 1\endcsname{36}
\expandafter\gdef\csname val@s02:updates that decrease the loss\endcsname{36,843}\expandafter\gdef\csname valraw@s02:updates that decrease the loss\endcsname{36843}
\expandafter\gdef\csname val@s02:updates that increase the loss\endcsname{12,047}\expandafter\gdef\csname valraw@s02:updates that increase the loss\endcsname{12047}
\expandafter\gdef\csname val@s02:updates that leave the loss unchanged\endcsname{1,510}\expandafter\gdef\csname valraw@s02:updates that leave the loss unchanged\endcsname{1510}
\expandafter\gdef\csname val@s02:material new records\endcsname{27,226}\expandafter\gdef\csname valraw@s02:material new records\endcsname{27226}
\expandafter\gdef\csname val@s02:updates that change exactly one coordinate\endcsname{31,273}\expandafter\gdef\csname valraw@s02:updates that change exactly one coordinate\endcsname{31273}
\expandafter\gdef\csname val@s02:share of updates that decrease the loss\endcsname{73.10}\expandafter\gdef\csname valraw@s02:share of updates that decrease the loss\endcsname{73.10}
\expandafter\gdef\csname val@s02:share of updates that set a record\endcsname{54.02}\expandafter\gdef\csname valraw@s02:share of updates that set a record\endcsname{54.02}
\expandafter\gdef\csname val@s02:records in the first half, minimum\endcsname{287}\expandafter\gdef\csname valraw@s02:records in the first half, minimum\endcsname{287}
\expandafter\gdef\csname val@s02:records in the first half, maximum\endcsname{459}\expandafter\gdef\csname valraw@s02:records in the first half, maximum\endcsname{459}
\expandafter\gdef\csname val@s02:records in the second half, minimum\endcsname{114}\expandafter\gdef\csname valraw@s02:records in the second half, minimum\endcsname{114}
\expandafter\gdef\csname val@s02:records in the second half, maximum\endcsname{462}\expandafter\gdef\csname valraw@s02:records in the second half, maximum\endcsname{462}
\expandafter\gdef\csname val@s02:records in the first half, median\endcsname{409.5}\expandafter\gdef\csname valraw@s02:records in the first half, median\endcsname{409.5}
\expandafter\gdef\csname val@s02:records in the second half, median\endcsname{368.5}\expandafter\gdef\csname valraw@s02:records in the second half, median\endcsname{368.5}
\expandafter\gdef\csname val@s02:A: median L end/L 1\endcsname{0.028}\expandafter\gdef\csname valraw@s02:A: median L end/L 1\endcsname{0.028}
\expandafter\gdef\csname val@s02:A: median B end/B mid\endcsname{0.56}\expandafter\gdef\csname valraw@s02:A: median B end/B mid\endcsname{0.56}
\expandafter\gdef\csname val@s02:B: median L end/L 1\endcsname{0.639}\expandafter\gdef\csname valraw@s02:B: median L end/L 1\endcsname{0.639}
\expandafter\gdef\csname val@s02:B: median B end/B mid\endcsname{0.96}\expandafter\gdef\csname valraw@s02:B: median B end/B mid\endcsname{0.96}
\expandafter\gdef\csname val@s02:C: median L end/L 1\endcsname{0.019}\expandafter\gdef\csname valraw@s02:C: median L end/L 1\endcsname{0.019}
\expandafter\gdef\csname val@s02:C: median B end/B mid\endcsname{0.61}\expandafter\gdef\csname valraw@s02:C: median B end/B mid\endcsname{0.61}
\expandafter\gdef\csname val@s02:Ledger, A: mean\endcsname{0.0340}\expandafter\gdef\csname valraw@s02:Ledger, A: mean\endcsname{0.0340}
\expandafter\gdef\csname val@s02:Ledger, A: sample s.d.\endcsname{0.0093}\expandafter\gdef\csname valraw@s02:Ledger, A: sample s.d.\endcsname{0.0093}
\expandafter\gdef\csname val@s02:Ledger, B: mean\endcsname{0.7708}\expandafter\gdef\csname valraw@s02:Ledger, B: mean\endcsname{0.7708}
\expandafter\gdef\csname val@s02:Ledger, B: sample s.d.\endcsname{0.0474}\expandafter\gdef\csname valraw@s02:Ledger, B: sample s.d.\endcsname{0.0474}
\expandafter\gdef\csname val@s02:Ledger, C: mean\endcsname{0.0541}\expandafter\gdef\csname valraw@s02:Ledger, C: mean\endcsname{0.0541}
\expandafter\gdef\csname val@s02:Ledger, C: sample s.d.\endcsname{0.0374}\expandafter\gdef\csname valraw@s02:Ledger, C: sample s.d.\endcsname{0.0374}
\expandafter\gdef\csname val@s02:Ledger+5, A: mean\endcsname{0.0389}\expandafter\gdef\csname valraw@s02:Ledger+5, A: mean\endcsname{0.0389}
\expandafter\gdef\csname val@s02:Ledger+5, A: sample s.d.\endcsname{0.0148}\expandafter\gdef\csname valraw@s02:Ledger+5, A: sample s.d.\endcsname{0.0148}
\expandafter\gdef\csname val@s02:Ledger+5, B: mean\endcsname{0.8189}\expandafter\gdef\csname valraw@s02:Ledger+5, B: mean\endcsname{0.8189}
\expandafter\gdef\csname val@s02:Ledger+5, B: sample s.d.\endcsname{0.0822}\expandafter\gdef\csname valraw@s02:Ledger+5, B: sample s.d.\endcsname{0.0822}
\expandafter\gdef\csname val@s02:Ledger+5, C: mean\endcsname{0.0251}\expandafter\gdef\csname valraw@s02:Ledger+5, C: mean\endcsname{0.0251}
\expandafter\gdef\csname val@s02:Ledger+5, C: sample s.d.\endcsname{0.0264}\expandafter\gdef\csname valraw@s02:Ledger+5, C: sample s.d.\endcsname{0.0264}
\expandafter\gdef\csname val@s02:BOBYQA, A: mean\endcsname{0.0113}\expandafter\gdef\csname valraw@s02:BOBYQA, A: mean\endcsname{0.0113}
\expandafter\gdef\csname val@s02:BOBYQA, A: sample s.d.\endcsname{0.0052}\expandafter\gdef\csname valraw@s02:BOBYQA, A: sample s.d.\endcsname{0.0052}
\expandafter\gdef\csname val@s02:BOBYQA, B: mean\endcsname{0.6690}\expandafter\gdef\csname valraw@s02:BOBYQA, B: mean\endcsname{0.6690}
\expandafter\gdef\csname val@s02:BOBYQA, B: sample s.d.\endcsname{0.1736}\expandafter\gdef\csname valraw@s02:BOBYQA, B: sample s.d.\endcsname{0.1736}
\expandafter\gdef\csname val@s02:BOBYQA, C: mean\endcsname{0.0034}\expandafter\gdef\csname valraw@s02:BOBYQA, C: mean\endcsname{0.0034}
\expandafter\gdef\csname val@s02:BOBYQA, C: sample s.d.\endcsname{0.0015}\expandafter\gdef\csname valraw@s02:BOBYQA, C: sample s.d.\endcsname{0.0015}
\expandafter\gdef\csname val@s02:Cyclic quadratic, A: mean\endcsname{0.0220}\expandafter\gdef\csname valraw@s02:Cyclic quadratic, A: mean\endcsname{0.0220}
\expandafter\gdef\csname val@s02:Cyclic quadratic, A: sample s.d.\endcsname{0.0044}\expandafter\gdef\csname valraw@s02:Cyclic quadratic, A: sample s.d.\endcsname{0.0044}
\expandafter\gdef\csname val@s02:Cyclic quadratic, B: mean\endcsname{0.8616}\expandafter\gdef\csname valraw@s02:Cyclic quadratic, B: mean\endcsname{0.8616}
\expandafter\gdef\csname val@s02:Cyclic quadratic, B: sample s.d.\endcsname{0.0781}\expandafter\gdef\csname valraw@s02:Cyclic quadratic, B: sample s.d.\endcsname{0.0781}
\expandafter\gdef\csname val@s02:Cyclic quadratic, C: mean\endcsname{0.0039}\expandafter\gdef\csname valraw@s02:Cyclic quadratic, C: mean\endcsname{0.0039}
\expandafter\gdef\csname val@s02:Cyclic quadratic, C: sample s.d.\endcsname{0.0015}\expandafter\gdef\csname valraw@s02:Cyclic quadratic, C: sample s.d.\endcsname{0.0015}
\expandafter\gdef\csname val@s02:Random quadratic, A: mean\endcsname{0.0289}\expandafter\gdef\csname valraw@s02:Random quadratic, A: mean\endcsname{0.0289}
\expandafter\gdef\csname val@s02:Random quadratic, A: sample s.d.\endcsname{0.0081}\expandafter\gdef\csname valraw@s02:Random quadratic, A: sample s.d.\endcsname{0.0081}
\expandafter\gdef\csname val@s02:Random quadratic, B: mean\endcsname{0.8751}\expandafter\gdef\csname valraw@s02:Random quadratic, B: mean\endcsname{0.8751}
\expandafter\gdef\csname val@s02:Random quadratic, B: sample s.d.\endcsname{0.0752}\expandafter\gdef\csname valraw@s02:Random quadratic, B: sample s.d.\endcsname{0.0752}
\expandafter\gdef\csname val@s02:Random quadratic, C: mean\endcsname{0.0074}\expandafter\gdef\csname valraw@s02:Random quadratic, C: mean\endcsname{0.0074}
\expandafter\gdef\csname val@s02:Random quadratic, C: sample s.d.\endcsname{0.0101}\expandafter\gdef\csname valraw@s02:Random quadratic, C: sample s.d.\endcsname{0.0101}
\expandafter\gdef\csname val@s02:Coordinate pattern, A: mean\endcsname{0.0214}\expandafter\gdef\csname valraw@s02:Coordinate pattern, A: mean\endcsname{0.0214}
\expandafter\gdef\csname val@s02:Coordinate pattern, A: sample s.d.\endcsname{0.0028}\expandafter\gdef\csname valraw@s02:Coordinate pattern, A: sample s.d.\endcsname{0.0028}
\expandafter\gdef\csname val@s02:Coordinate pattern, B: mean\endcsname{0.8694}\expandafter\gdef\csname valraw@s02:Coordinate pattern, B: mean\endcsname{0.8694}
\expandafter\gdef\csname val@s02:Coordinate pattern, B: sample s.d.\endcsname{0.0917}\expandafter\gdef\csname valraw@s02:Coordinate pattern, B: sample s.d.\endcsname{0.0917}
\expandafter\gdef\csname val@s02:Coordinate pattern, C: mean\endcsname{0.0038}\expandafter\gdef\csname valraw@s02:Coordinate pattern, C: mean\endcsname{0.0038}
\expandafter\gdef\csname val@s02:Coordinate pattern, C: sample s.d.\endcsname{0.0022}\expandafter\gdef\csname valraw@s02:Coordinate pattern, C: sample s.d.\endcsname{0.0022}
\expandafter\gdef\csname val@s02:NES, A: mean\endcsname{0.1198}\expandafter\gdef\csname valraw@s02:NES, A: mean\endcsname{0.1198}
\expandafter\gdef\csname val@s02:NES, A: sample s.d.\endcsname{0.0178}\expandafter\gdef\csname valraw@s02:NES, A: sample s.d.\endcsname{0.0178}
\expandafter\gdef\csname val@s02:NES, B: mean\endcsname{0.9930}\expandafter\gdef\csname valraw@s02:NES, B: mean\endcsname{0.9930}
\expandafter\gdef\csname val@s02:NES, B: sample s.d.\endcsname{0.0099}\expandafter\gdef\csname valraw@s02:NES, B: sample s.d.\endcsname{0.0099}
\expandafter\gdef\csname val@s02:NES, C: mean\endcsname{0.0569}\expandafter\gdef\csname valraw@s02:NES, C: mean\endcsname{0.0569}
\expandafter\gdef\csname val@s02:NES, C: sample s.d.\endcsname{0.0166}\expandafter\gdef\csname valraw@s02:NES, C: sample s.d.\endcsname{0.0166}
\expandafter\gdef\csname val@s02:SPSA, A: mean\endcsname{0.6394}\expandafter\gdef\csname valraw@s02:SPSA, A: mean\endcsname{0.6394}
\expandafter\gdef\csname val@s02:SPSA, A: sample s.d.\endcsname{0.1195}\expandafter\gdef\csname valraw@s02:SPSA, A: sample s.d.\endcsname{0.1195}
\expandafter\gdef\csname val@s02:SPSA, B: mean\endcsname{1.0002}\expandafter\gdef\csname valraw@s02:SPSA, B: mean\endcsname{1.0002}
\expandafter\gdef\csname val@s02:SPSA, B: sample s.d.\endcsname{0.0072}\expandafter\gdef\csname valraw@s02:SPSA, B: sample s.d.\endcsname{0.0072}
\expandafter\gdef\csname val@s02:SPSA, C: mean\endcsname{0.2574}\expandafter\gdef\csname valraw@s02:SPSA, C: mean\endcsname{0.2574}
\expandafter\gdef\csname val@s02:SPSA, C: sample s.d.\endcsname{0.0368}\expandafter\gdef\csname valraw@s02:SPSA, C: sample s.d.\endcsname{0.0368}
\expandafter\gdef\csname val@s02:CMA-ES, A: mean\endcsname{0.0389}\expandafter\gdef\csname valraw@s02:CMA-ES, A: mean\endcsname{0.0389}
\expandafter\gdef\csname val@s02:CMA-ES, A: sample s.d.\endcsname{0.0142}\expandafter\gdef\csname valraw@s02:CMA-ES, A: sample s.d.\endcsname{0.0142}
\expandafter\gdef\csname val@s02:CMA-ES, B: mean\endcsname{0.8775}\expandafter\gdef\csname valraw@s02:CMA-ES, B: mean\endcsname{0.8775}
\expandafter\gdef\csname val@s02:CMA-ES, B: sample s.d.\endcsname{0.0713}\expandafter\gdef\csname valraw@s02:CMA-ES, B: sample s.d.\endcsname{0.0713}
\expandafter\gdef\csname val@s02:CMA-ES, C: mean\endcsname{0.0140}\expandafter\gdef\csname valraw@s02:CMA-ES, C: mean\endcsname{0.0140}
\expandafter\gdef\csname val@s02:CMA-ES, C: sample s.d.\endcsname{0.0108}\expandafter\gdef\csname valraw@s02:CMA-ES, C: sample s.d.\endcsname{0.0108}
\expandafter\gdef\csname val@s02:Local random, A: mean\endcsname{0.0291}\expandafter\gdef\csname valraw@s02:Local random, A: mean\endcsname{0.0291}
\expandafter\gdef\csname val@s02:Local random, A: sample s.d.\endcsname{0.0039}\expandafter\gdef\csname valraw@s02:Local random, A: sample s.d.\endcsname{0.0039}
\expandafter\gdef\csname val@s02:Local random, B: mean\endcsname{0.8934}\expandafter\gdef\csname valraw@s02:Local random, B: mean\endcsname{0.8934}
\expandafter\gdef\csname val@s02:Local random, B: sample s.d.\endcsname{0.0409}\expandafter\gdef\csname valraw@s02:Local random, B: sample s.d.\endcsname{0.0409}
\expandafter\gdef\csname val@s02:Local random, C: mean\endcsname{0.0193}\expandafter\gdef\csname valraw@s02:Local random, C: mean\endcsname{0.0193}
\expandafter\gdef\csname val@s02:Local random, C: sample s.d.\endcsname{0.0179}\expandafter\gdef\csname valraw@s02:Local random, C: sample s.d.\endcsname{0.0179}
\expandafter\gdef\csname val@s02:TuRBO-1, A: mean\endcsname{0.0359}\expandafter\gdef\csname valraw@s02:TuRBO-1, A: mean\endcsname{0.0359}
\expandafter\gdef\csname val@s02:TuRBO-1, A: sample s.d.\endcsname{0.0250}\expandafter\gdef\csname valraw@s02:TuRBO-1, A: sample s.d.\endcsname{0.0250}
\expandafter\gdef\csname val@s02:TuRBO-1, B: mean\endcsname{0.8351}\expandafter\gdef\csname valraw@s02:TuRBO-1, B: mean\endcsname{0.8351}
\expandafter\gdef\csname val@s02:TuRBO-1, B: sample s.d.\endcsname{0.0435}\expandafter\gdef\csname valraw@s02:TuRBO-1, B: sample s.d.\endcsname{0.0435}
\expandafter\gdef\csname val@s02:TuRBO-1, C: mean\endcsname{0.0097}\expandafter\gdef\csname valraw@s02:TuRBO-1, C: mean\endcsname{0.0097}
\expandafter\gdef\csname val@s02:TuRBO-1, C: sample s.d.\endcsname{0.0029}\expandafter\gdef\csname valraw@s02:TuRBO-1, C: sample s.d.\endcsname{0.0029}
\expandafter\gdef\csname val@s02:Adam, A: mean\endcsname{0.0111}\expandafter\gdef\csname valraw@s02:Adam, A: mean\endcsname{0.0111}
\expandafter\gdef\csname val@s02:Adam, A: sample s.d.\endcsname{0.0055}\expandafter\gdef\csname valraw@s02:Adam, A: sample s.d.\endcsname{0.0055}
\expandafter\gdef\csname val@s02:Adam, B: mean\endcsname{0.8181}\expandafter\gdef\csname valraw@s02:Adam, B: mean\endcsname{0.8181}
\expandafter\gdef\csname val@s02:Adam, B: sample s.d.\endcsname{0.1950}\expandafter\gdef\csname valraw@s02:Adam, B: sample s.d.\endcsname{0.1950}
\expandafter\gdef\csname val@s02:Adam, C: mean\endcsname{0.0027}\expandafter\gdef\csname valraw@s02:Adam, C: mean\endcsname{0.0027}
\expandafter\gdef\csname val@s02:Adam, C: sample s.d.\endcsname{0.0014}\expandafter\gdef\csname valraw@s02:Adam, C: sample s.d.\endcsname{0.0014}
\expandafter\gdef\csname val@s02:L-BFGS, A: mean\endcsname{0.0153}\expandafter\gdef\csname valraw@s02:L-BFGS, A: mean\endcsname{0.0153}
\expandafter\gdef\csname val@s02:L-BFGS, A: sample s.d.\endcsname{0.0026}\expandafter\gdef\csname valraw@s02:L-BFGS, A: sample s.d.\endcsname{0.0026}
\expandafter\gdef\csname val@s02:L-BFGS, B: mean\endcsname{0.6019}\expandafter\gdef\csname valraw@s02:L-BFGS, B: mean\endcsname{0.6019}
\expandafter\gdef\csname val@s02:L-BFGS, B: sample s.d.\endcsname{0.2163}\expandafter\gdef\csname valraw@s02:L-BFGS, B: sample s.d.\endcsname{0.2163}
\expandafter\gdef\csname val@s02:L-BFGS, C: mean\endcsname{0.0016}\expandafter\gdef\csname valraw@s02:L-BFGS, C: mean\endcsname{0.0016}
\expandafter\gdef\csname val@s02:L-BFGS, C: sample s.d.\endcsname{0.0011}\expandafter\gdef\csname valraw@s02:L-BFGS, C: sample s.d.\endcsname{0.0011}
\expandafter\gdef\csname val@s02:A: constant-predictor MSE\endcsname{1.048}\expandafter\gdef\csname valraw@s02:A: constant-predictor MSE\endcsname{1.048}
\expandafter\gdef\csname val@s02:A, Ledger: share of the constant-predictor error removed\endcsname{96.8}\expandafter\gdef\csname valraw@s02:A, Ledger: share of the constant-predictor error removed\endcsname{96.8}
\expandafter\gdef\csname val@s02:A, Ledger+5: share of the constant-predictor error removed\endcsname{96.3}\expandafter\gdef\csname valraw@s02:A, Ledger+5: share of the constant-predictor error removed\endcsname{96.3}
\expandafter\gdef\csname val@s02:A, BOBYQA: share of the constant-predictor error removed\endcsname{98.9}\expandafter\gdef\csname valraw@s02:A, BOBYQA: share of the constant-predictor error removed\endcsname{98.9}
\expandafter\gdef\csname val@s02:A, Cyclic quadratic: share of the constant-predictor error removed\endcsname{97.9}\expandafter\gdef\csname valraw@s02:A, Cyclic quadratic: share of the constant-predictor error removed\endcsname{97.9}
\expandafter\gdef\csname val@s02:A, Random quadratic: share of the constant-predictor error removed\endcsname{97.2}\expandafter\gdef\csname valraw@s02:A, Random quadratic: share of the constant-predictor error removed\endcsname{97.2}
\expandafter\gdef\csname val@s02:A, Coordinate pattern: share of the constant-predictor error removed\endcsname{98.0}\expandafter\gdef\csname valraw@s02:A, Coordinate pattern: share of the constant-predictor error removed\endcsname{98.0}
\expandafter\gdef\csname val@s02:A, NES: share of the constant-predictor error removed\endcsname{88.6}\expandafter\gdef\csname valraw@s02:A, NES: share of the constant-predictor error removed\endcsname{88.6}
\expandafter\gdef\csname val@s02:A, SPSA: share of the constant-predictor error removed\endcsname{39.0}\expandafter\gdef\csname valraw@s02:A, SPSA: share of the constant-predictor error removed\endcsname{39.0}
\expandafter\gdef\csname val@s02:A, CMA-ES: share of the constant-predictor error removed\endcsname{96.3}\expandafter\gdef\csname valraw@s02:A, CMA-ES: share of the constant-predictor error removed\endcsname{96.3}
\expandafter\gdef\csname val@s02:A, Local random: share of the constant-predictor error removed\endcsname{97.2}\expandafter\gdef\csname valraw@s02:A, Local random: share of the constant-predictor error removed\endcsname{97.2}
\expandafter\gdef\csname val@s02:A, TuRBO-1: share of the constant-predictor error removed\endcsname{96.6}\expandafter\gdef\csname valraw@s02:A, TuRBO-1: share of the constant-predictor error removed\endcsname{96.6}
\expandafter\gdef\csname val@s02:A, Adam: share of the constant-predictor error removed\endcsname{98.9}\expandafter\gdef\csname valraw@s02:A, Adam: share of the constant-predictor error removed\endcsname{98.9}
\expandafter\gdef\csname val@s02:A, L-BFGS: share of the constant-predictor error removed\endcsname{98.5}\expandafter\gdef\csname valraw@s02:A, L-BFGS: share of the constant-predictor error removed\endcsname{98.5}
\expandafter\gdef\csname val@s02:B: constant-predictor MSE\endcsname{1.066}\expandafter\gdef\csname valraw@s02:B: constant-predictor MSE\endcsname{1.066}
\expandafter\gdef\csname val@s02:B, Ledger: share of the constant-predictor error removed\endcsname{27.7}\expandafter\gdef\csname valraw@s02:B, Ledger: share of the constant-predictor error removed\endcsname{27.7}
\expandafter\gdef\csname val@s02:B, Ledger+5: share of the constant-predictor error removed\endcsname{23.2}\expandafter\gdef\csname valraw@s02:B, Ledger+5: share of the constant-predictor error removed\endcsname{23.2}
\expandafter\gdef\csname val@s02:B, BOBYQA: share of the constant-predictor error removed\endcsname{37.3}\expandafter\gdef\csname valraw@s02:B, BOBYQA: share of the constant-predictor error removed\endcsname{37.3}
\expandafter\gdef\csname val@s02:B, Cyclic quadratic: share of the constant-predictor error removed\endcsname{19.2}\expandafter\gdef\csname valraw@s02:B, Cyclic quadratic: share of the constant-predictor error removed\endcsname{19.2}
\expandafter\gdef\csname val@s02:B, Random quadratic: share of the constant-predictor error removed\endcsname{17.9}\expandafter\gdef\csname valraw@s02:B, Random quadratic: share of the constant-predictor error removed\endcsname{17.9}
\expandafter\gdef\csname val@s02:B, Coordinate pattern: share of the constant-predictor error removed\endcsname{18.5}\expandafter\gdef\csname valraw@s02:B, Coordinate pattern: share of the constant-predictor error removed\endcsname{18.5}
\expandafter\gdef\csname val@s02:B, NES: share of the constant-predictor error removed\endcsname{6.9}\expandafter\gdef\csname valraw@s02:B, NES: share of the constant-predictor error removed\endcsname{6.9}
\expandafter\gdef\csname val@s02:B, SPSA: share of the constant-predictor error removed\endcsname{6.2}\expandafter\gdef\csname valraw@s02:B, SPSA: share of the constant-predictor error removed\endcsname{6.2}
\expandafter\gdef\csname val@s02:B, CMA-ES: share of the constant-predictor error removed\endcsname{17.7}\expandafter\gdef\csname valraw@s02:B, CMA-ES: share of the constant-predictor error removed\endcsname{17.7}
\expandafter\gdef\csname val@s02:B, Local random: share of the constant-predictor error removed\endcsname{16.2}\expandafter\gdef\csname valraw@s02:B, Local random: share of the constant-predictor error removed\endcsname{16.2}
\expandafter\gdef\csname val@s02:B, TuRBO-1: share of the constant-predictor error removed\endcsname{21.7}\expandafter\gdef\csname valraw@s02:B, TuRBO-1: share of the constant-predictor error removed\endcsname{21.7}
\expandafter\gdef\csname val@s02:B, Adam: share of the constant-predictor error removed\endcsname{23.3}\expandafter\gdef\csname valraw@s02:B, Adam: share of the constant-predictor error removed\endcsname{23.3}
\expandafter\gdef\csname val@s02:B, L-BFGS: share of the constant-predictor error removed\endcsname{43.5}\expandafter\gdef\csname valraw@s02:B, L-BFGS: share of the constant-predictor error removed\endcsname{43.5}
\expandafter\gdef\csname val@s02:C: constant-predictor MSE\endcsname{1.027}\expandafter\gdef\csname valraw@s02:C: constant-predictor MSE\endcsname{1.027}
\expandafter\gdef\csname val@s02:C, Ledger: share of the constant-predictor error removed\endcsname{94.7}\expandafter\gdef\csname valraw@s02:C, Ledger: share of the constant-predictor error removed\endcsname{94.7}
\expandafter\gdef\csname val@s02:C, Ledger+5: share of the constant-predictor error removed\endcsname{97.6}\expandafter\gdef\csname valraw@s02:C, Ledger+5: share of the constant-predictor error removed\endcsname{97.6}
\expandafter\gdef\csname val@s02:C, BOBYQA: share of the constant-predictor error removed\endcsname{99.7}\expandafter\gdef\csname valraw@s02:C, BOBYQA: share of the constant-predictor error removed\endcsname{99.7}
\expandafter\gdef\csname val@s02:C, Cyclic quadratic: share of the constant-predictor error removed\endcsname{99.6}\expandafter\gdef\csname valraw@s02:C, Cyclic quadratic: share of the constant-predictor error removed\endcsname{99.6}
\expandafter\gdef\csname val@s02:C, Random quadratic: share of the constant-predictor error removed\endcsname{99.3}\expandafter\gdef\csname valraw@s02:C, Random quadratic: share of the constant-predictor error removed\endcsname{99.3}
\expandafter\gdef\csname val@s02:C, Coordinate pattern: share of the constant-predictor error removed\endcsname{99.6}\expandafter\gdef\csname valraw@s02:C, Coordinate pattern: share of the constant-predictor error removed\endcsname{99.6}
\expandafter\gdef\csname val@s02:C, NES: share of the constant-predictor error removed\endcsname{94.5}\expandafter\gdef\csname valraw@s02:C, NES: share of the constant-predictor error removed\endcsname{94.5}
\expandafter\gdef\csname val@s02:C, SPSA: share of the constant-predictor error removed\endcsname{74.9}\expandafter\gdef\csname valraw@s02:C, SPSA: share of the constant-predictor error removed\endcsname{74.9}
\expandafter\gdef\csname val@s02:C, CMA-ES: share of the constant-predictor error removed\endcsname{98.6}\expandafter\gdef\csname valraw@s02:C, CMA-ES: share of the constant-predictor error removed\endcsname{98.6}
\expandafter\gdef\csname val@s02:C, Local random: share of the constant-predictor error removed\endcsname{98.1}\expandafter\gdef\csname valraw@s02:C, Local random: share of the constant-predictor error removed\endcsname{98.1}
\expandafter\gdef\csname val@s02:C, TuRBO-1: share of the constant-predictor error removed\endcsname{99.1}\expandafter\gdef\csname valraw@s02:C, TuRBO-1: share of the constant-predictor error removed\endcsname{99.1}
\expandafter\gdef\csname val@s02:C, Adam: share of the constant-predictor error removed\endcsname{99.7}\expandafter\gdef\csname valraw@s02:C, Adam: share of the constant-predictor error removed\endcsname{99.7}
\expandafter\gdef\csname val@s02:C, L-BFGS: share of the constant-predictor error removed\endcsname{99.8}\expandafter\gdef\csname valraw@s02:C, L-BFGS: share of the constant-predictor error removed\endcsname{99.8}
\expandafter\gdef\csname val@s02:A and C, LLM conditions: smallest share of the constant-predictor error removed\endcsname{95}\expandafter\gdef\csname valraw@s02:A and C, LLM conditions: smallest share of the constant-predictor error removed\endcsname{95}
\expandafter\gdef\csname val@s02:A and C, LLM conditions: largest share of the constant-predictor error removed\endcsname{98}\expandafter\gdef\csname valraw@s02:A and C, LLM conditions: largest share of the constant-predictor error removed\endcsname{98}
\expandafter\gdef\csname val@s02:B, LLM conditions: smallest share of the constant-predictor error removed\endcsname{23}\expandafter\gdef\csname valraw@s02:B, LLM conditions: smallest share of the constant-predictor error removed\endcsname{23}
\expandafter\gdef\csname val@s02:B, LLM conditions: largest share of the constant-predictor error removed\endcsname{28}\expandafter\gdef\csname valraw@s02:B, LLM conditions: largest share of the constant-predictor error removed\endcsname{28}
\expandafter\gdef\csname val@s02:A: derivative-free methods with a lower mean best loss than Ledger of 9\endcsname{5}\expandafter\gdef\csname valraw@s02:A: derivative-free methods with a lower mean best loss than Ledger of 9\endcsname{5}
\expandafter\gdef\csname val@s02:A: numerical methods with a lower mean best loss than Ledger of 11\endcsname{7}\expandafter\gdef\csname valraw@s02:A: numerical methods with a lower mean best loss than Ledger of 11\endcsname{7}
\expandafter\gdef\csname val@s02:A: derivative-free methods with a lower mean best loss than Ledger+5 of 9\endcsname{6}\expandafter\gdef\csname valraw@s02:A: derivative-free methods with a lower mean best loss than Ledger+5 of 9\endcsname{6}
\expandafter\gdef\csname val@s02:A: numerical methods with a lower mean best loss than Ledger+5 of 11\endcsname{8}\expandafter\gdef\csname valraw@s02:A: numerical methods with a lower mean best loss than Ledger+5 of 11\endcsname{8}
\expandafter\gdef\csname val@s02:A: lowest mean best loss among the derivative-free methods\endcsname{0.0113}\expandafter\gdef\csname valraw@s02:A: lowest mean best loss among the derivative-free methods\endcsname{0.0113}
\expandafter\gdef\csname val@s02:A: ratio of the lower LLM mean to the lowest derivative-free mean\endcsname{3.0}\expandafter\gdef\csname valraw@s02:A: ratio of the lower LLM mean to the lowest derivative-free mean\endcsname{3.0}
\expandafter\gdef\csname val@s02:B: derivative-free methods with a lower mean best loss than Ledger of 9\endcsname{1}\expandafter\gdef\csname valraw@s02:B: derivative-free methods with a lower mean best loss than Ledger of 9\endcsname{1}
\expandafter\gdef\csname val@s02:B: numerical methods with a lower mean best loss than Ledger of 11\endcsname{2}\expandafter\gdef\csname valraw@s02:B: numerical methods with a lower mean best loss than Ledger of 11\endcsname{2}
\expandafter\gdef\csname val@s02:B: derivative-free methods with a lower mean best loss than Ledger+5 of 9\endcsname{1}\expandafter\gdef\csname valraw@s02:B: derivative-free methods with a lower mean best loss than Ledger+5 of 9\endcsname{1}
\expandafter\gdef\csname val@s02:B: numerical methods with a lower mean best loss than Ledger+5 of 11\endcsname{3}\expandafter\gdef\csname valraw@s02:B: numerical methods with a lower mean best loss than Ledger+5 of 11\endcsname{3}
\expandafter\gdef\csname val@s02:B: lowest mean best loss among the derivative-free methods\endcsname{0.6690}\expandafter\gdef\csname valraw@s02:B: lowest mean best loss among the derivative-free methods\endcsname{0.6690}
\expandafter\gdef\csname val@s02:B: ratio of the lower LLM mean to the lowest derivative-free mean\endcsname{1.2}\expandafter\gdef\csname valraw@s02:B: ratio of the lower LLM mean to the lowest derivative-free mean\endcsname{1.2}
\expandafter\gdef\csname val@s02:C: derivative-free methods with a lower mean best loss than Ledger of 9\endcsname{7}\expandafter\gdef\csname valraw@s02:C: derivative-free methods with a lower mean best loss than Ledger of 9\endcsname{7}
\expandafter\gdef\csname val@s02:C: numerical methods with a lower mean best loss than Ledger of 11\endcsname{9}\expandafter\gdef\csname valraw@s02:C: numerical methods with a lower mean best loss than Ledger of 11\endcsname{9}
\expandafter\gdef\csname val@s02:C: derivative-free methods with a lower mean best loss than Ledger+5 of 9\endcsname{7}\expandafter\gdef\csname valraw@s02:C: derivative-free methods with a lower mean best loss than Ledger+5 of 9\endcsname{7}
\expandafter\gdef\csname val@s02:C: numerical methods with a lower mean best loss than Ledger+5 of 11\endcsname{9}\expandafter\gdef\csname valraw@s02:C: numerical methods with a lower mean best loss than Ledger+5 of 11\endcsname{9}
\expandafter\gdef\csname val@s02:C: lowest mean best loss among the derivative-free methods\endcsname{0.0034}\expandafter\gdef\csname valraw@s02:C: lowest mean best loss among the derivative-free methods\endcsname{0.0034}
\expandafter\gdef\csname val@s02:C: ratio of the lower LLM mean to the lowest derivative-free mean\endcsname{7.3}\expandafter\gdef\csname valraw@s02:C: ratio of the lower LLM mean to the lowest derivative-free mean\endcsname{7.3}
\expandafter\gdef\csname val@s02:Ledger below BOBYQA at Q=51 of 18\endcsname{18}\expandafter\gdef\csname valraw@s02:Ledger below BOBYQA at Q=51 of 18\endcsname{18}
\expandafter\gdef\csname val@s02:Ledger below BOBYQA at Q=101 of 18\endcsname{10}\expandafter\gdef\csname valraw@s02:Ledger below BOBYQA at Q=101 of 18\endcsname{10}
\expandafter\gdef\csname val@s02:Ledger below BOBYQA at Q=201 of 18\endcsname{5}\expandafter\gdef\csname valraw@s02:Ledger below BOBYQA at Q=201 of 18\endcsname{5}
\expandafter\gdef\csname val@s02:Ledger below BOBYQA at Q=301 of 18\endcsname{5}\expandafter\gdef\csname valraw@s02:Ledger below BOBYQA at Q=301 of 18\endcsname{5}
\expandafter\gdef\csname val@s02:Ledger below BOBYQA at Q=401 of 18\endcsname{4}\expandafter\gdef\csname valraw@s02:Ledger below BOBYQA at Q=401 of 18\endcsname{4}
\expandafter\gdef\csname val@s02:Ledger below BOBYQA at Q=501 of 18\endcsname{3}\expandafter\gdef\csname valraw@s02:Ledger below BOBYQA at Q=501 of 18\endcsname{3}
\expandafter\gdef\csname val@s02:Ledger below BOBYQA at Q=601 of 18\endcsname{3}\expandafter\gdef\csname valraw@s02:Ledger below BOBYQA at Q=601 of 18\endcsname{3}
\expandafter\gdef\csname val@s02:Ledger below BOBYQA at Q=701 of 18\endcsname{3}\expandafter\gdef\csname valraw@s02:Ledger below BOBYQA at Q=701 of 18\endcsname{3}
\expandafter\gdef\csname val@s02:Ledger below BOBYQA at Q=801 of 18\endcsname{4}\expandafter\gdef\csname valraw@s02:Ledger below BOBYQA at Q=801 of 18\endcsname{4}
\expandafter\gdef\csname val@s02:Ledger below BOBYQA at Q=901 of 18\endcsname{4}\expandafter\gdef\csname valraw@s02:Ledger below BOBYQA at Q=901 of 18\endcsname{4}
\expandafter\gdef\csname val@s02:Ledger below BOBYQA at Q=1001 of 18\endcsname{3}\expandafter\gdef\csname valraw@s02:Ledger below BOBYQA at Q=1001 of 18\endcsname{3}
\expandafter\gdef\csname val@s02:Ledger below BOBYQA at Q=1101 of 18\endcsname{3}\expandafter\gdef\csname valraw@s02:Ledger below BOBYQA at Q=1101 of 18\endcsname{3}
\expandafter\gdef\csname val@s02:Ledger below BOBYQA at Q=1201 of 18\endcsname{3}\expandafter\gdef\csname valraw@s02:Ledger below BOBYQA at Q=1201 of 18\endcsname{3}
\expandafter\gdef\csname val@s02:Ledger below BOBYQA at Q=1301 of 18\endcsname{3}\expandafter\gdef\csname valraw@s02:Ledger below BOBYQA at Q=1301 of 18\endcsname{3}
\expandafter\gdef\csname val@s02:Ledger below BOBYQA at Q=1401 of 18\endcsname{3}\expandafter\gdef\csname valraw@s02:Ledger below BOBYQA at Q=1401 of 18\endcsname{3}
\expandafter\gdef\csname val@s02:A: starts at which Ledger is below BOBYQA at the end of 6\endcsname{0}\expandafter\gdef\csname valraw@s02:A: starts at which Ledger is below BOBYQA at the end of 6\endcsname{0}
\expandafter\gdef\csname val@s02:B: starts at which Ledger is below BOBYQA at the end of 6\endcsname{3}\expandafter\gdef\csname valraw@s02:B: starts at which Ledger is below BOBYQA at the end of 6\endcsname{3}
\expandafter\gdef\csname val@s02:C: starts at which Ledger is below BOBYQA at the end of 6\endcsname{0}\expandafter\gdef\csname valraw@s02:C: starts at which Ledger is below BOBYQA at the end of 6\endcsname{0}
\expandafter\gdef\csname val@s02:Ledger below Cyclic quadratic at Q=51 of 18\endcsname{16}\expandafter\gdef\csname valraw@s02:Ledger below Cyclic quadratic at Q=51 of 18\endcsname{16}
\expandafter\gdef\csname val@s02:Ledger below Cyclic quadratic at Q=101 of 18\endcsname{15}\expandafter\gdef\csname valraw@s02:Ledger below Cyclic quadratic at Q=101 of 18\endcsname{15}
\expandafter\gdef\csname val@s02:Ledger below Cyclic quadratic at Q=201 of 18\endcsname{16}\expandafter\gdef\csname valraw@s02:Ledger below Cyclic quadratic at Q=201 of 18\endcsname{16}
\expandafter\gdef\csname val@s02:Ledger below Cyclic quadratic at Q=301 of 18\endcsname{14}\expandafter\gdef\csname valraw@s02:Ledger below Cyclic quadratic at Q=301 of 18\endcsname{14}
\expandafter\gdef\csname val@s02:Ledger below Cyclic quadratic at Q=401 of 18\endcsname{11}\expandafter\gdef\csname valraw@s02:Ledger below Cyclic quadratic at Q=401 of 18\endcsname{11}
\expandafter\gdef\csname val@s02:Ledger below Cyclic quadratic at Q=501 of 18\endcsname{8}\expandafter\gdef\csname valraw@s02:Ledger below Cyclic quadratic at Q=501 of 18\endcsname{8}
\expandafter\gdef\csname val@s02:Ledger below Cyclic quadratic at Q=601 of 18\endcsname{7}\expandafter\gdef\csname valraw@s02:Ledger below Cyclic quadratic at Q=601 of 18\endcsname{7}
\expandafter\gdef\csname val@s02:Ledger below Cyclic quadratic at Q=701 of 18\endcsname{7}\expandafter\gdef\csname valraw@s02:Ledger below Cyclic quadratic at Q=701 of 18\endcsname{7}
\expandafter\gdef\csname val@s02:Ledger below Cyclic quadratic at Q=801 of 18\endcsname{7}\expandafter\gdef\csname valraw@s02:Ledger below Cyclic quadratic at Q=801 of 18\endcsname{7}
\expandafter\gdef\csname val@s02:Ledger below Cyclic quadratic at Q=901 of 18\endcsname{5}\expandafter\gdef\csname valraw@s02:Ledger below Cyclic quadratic at Q=901 of 18\endcsname{5}
\expandafter\gdef\csname val@s02:Ledger below Cyclic quadratic at Q=1001 of 18\endcsname{5}\expandafter\gdef\csname valraw@s02:Ledger below Cyclic quadratic at Q=1001 of 18\endcsname{5}
\expandafter\gdef\csname val@s02:Ledger below Cyclic quadratic at Q=1101 of 18\endcsname{5}\expandafter\gdef\csname valraw@s02:Ledger below Cyclic quadratic at Q=1101 of 18\endcsname{5}
\expandafter\gdef\csname val@s02:Ledger below Cyclic quadratic at Q=1201 of 18\endcsname{5}\expandafter\gdef\csname valraw@s02:Ledger below Cyclic quadratic at Q=1201 of 18\endcsname{5}
\expandafter\gdef\csname val@s02:Ledger below Cyclic quadratic at Q=1301 of 18\endcsname{7}\expandafter\gdef\csname valraw@s02:Ledger below Cyclic quadratic at Q=1301 of 18\endcsname{7}
\expandafter\gdef\csname val@s02:Ledger below Cyclic quadratic at Q=1401 of 18\endcsname{7}\expandafter\gdef\csname valraw@s02:Ledger below Cyclic quadratic at Q=1401 of 18\endcsname{7}
\expandafter\gdef\csname val@s02:A: starts at which Ledger is below Cyclic quadratic at the end of 6\endcsname{1}\expandafter\gdef\csname valraw@s02:A: starts at which Ledger is below Cyclic quadratic at the end of 6\endcsname{1}
\expandafter\gdef\csname val@s02:B: starts at which Ledger is below Cyclic quadratic at the end of 6\endcsname{6}\expandafter\gdef\csname valraw@s02:B: starts at which Ledger is below Cyclic quadratic at the end of 6\endcsname{6}
\expandafter\gdef\csname val@s02:C: starts at which Ledger is below Cyclic quadratic at the end of 6\endcsname{0}\expandafter\gdef\csname valraw@s02:C: starts at which Ledger is below Cyclic quadratic at the end of 6\endcsname{0}
\expandafter\gdef\csname val@s02:Ledger below Random quadratic at Q=51 of 18\endcsname{17}\expandafter\gdef\csname valraw@s02:Ledger below Random quadratic at Q=51 of 18\endcsname{17}
\expandafter\gdef\csname val@s02:Ledger below Random quadratic at Q=101 of 18\endcsname{15}\expandafter\gdef\csname valraw@s02:Ledger below Random quadratic at Q=101 of 18\endcsname{15}
\expandafter\gdef\csname val@s02:Ledger below Random quadratic at Q=201 of 18\endcsname{16}\expandafter\gdef\csname valraw@s02:Ledger below Random quadratic at Q=201 of 18\endcsname{16}
\expandafter\gdef\csname val@s02:Ledger below Random quadratic at Q=301 of 18\endcsname{14}\expandafter\gdef\csname valraw@s02:Ledger below Random quadratic at Q=301 of 18\endcsname{14}
\expandafter\gdef\csname val@s02:Ledger below Random quadratic at Q=401 of 18\endcsname{12}\expandafter\gdef\csname valraw@s02:Ledger below Random quadratic at Q=401 of 18\endcsname{12}
\expandafter\gdef\csname val@s02:Ledger below Random quadratic at Q=501 of 18\endcsname{10}\expandafter\gdef\csname valraw@s02:Ledger below Random quadratic at Q=501 of 18\endcsname{10}
\expandafter\gdef\csname val@s02:Ledger below Random quadratic at Q=601 of 18\endcsname{10}\expandafter\gdef\csname valraw@s02:Ledger below Random quadratic at Q=601 of 18\endcsname{10}
\expandafter\gdef\csname val@s02:Ledger below Random quadratic at Q=701 of 18\endcsname{9}\expandafter\gdef\csname valraw@s02:Ledger below Random quadratic at Q=701 of 18\endcsname{9}
\expandafter\gdef\csname val@s02:Ledger below Random quadratic at Q=801 of 18\endcsname{8}\expandafter\gdef\csname valraw@s02:Ledger below Random quadratic at Q=801 of 18\endcsname{8}
\expandafter\gdef\csname val@s02:Ledger below Random quadratic at Q=901 of 18\endcsname{7}\expandafter\gdef\csname valraw@s02:Ledger below Random quadratic at Q=901 of 18\endcsname{7}
\expandafter\gdef\csname val@s02:Ledger below Random quadratic at Q=1001 of 18\endcsname{7}\expandafter\gdef\csname valraw@s02:Ledger below Random quadratic at Q=1001 of 18\endcsname{7}
\expandafter\gdef\csname val@s02:Ledger below Random quadratic at Q=1101 of 18\endcsname{7}\expandafter\gdef\csname valraw@s02:Ledger below Random quadratic at Q=1101 of 18\endcsname{7}
\expandafter\gdef\csname val@s02:Ledger below Random quadratic at Q=1201 of 18\endcsname{7}\expandafter\gdef\csname valraw@s02:Ledger below Random quadratic at Q=1201 of 18\endcsname{7}
\expandafter\gdef\csname val@s02:Ledger below Random quadratic at Q=1301 of 18\endcsname{7}\expandafter\gdef\csname valraw@s02:Ledger below Random quadratic at Q=1301 of 18\endcsname{7}
\expandafter\gdef\csname val@s02:Ledger below Random quadratic at Q=1401 of 18\endcsname{7}\expandafter\gdef\csname valraw@s02:Ledger below Random quadratic at Q=1401 of 18\endcsname{7}
\expandafter\gdef\csname val@s02:A: starts at which Ledger is below Random quadratic at the end of 6\endcsname{2}\expandafter\gdef\csname valraw@s02:A: starts at which Ledger is below Random quadratic at the end of 6\endcsname{2}
\expandafter\gdef\csname val@s02:B: starts at which Ledger is below Random quadratic at the end of 6\endcsname{5}\expandafter\gdef\csname valraw@s02:B: starts at which Ledger is below Random quadratic at the end of 6\endcsname{5}
\expandafter\gdef\csname val@s02:C: starts at which Ledger is below Random quadratic at the end of 6\endcsname{0}\expandafter\gdef\csname valraw@s02:C: starts at which Ledger is below Random quadratic at the end of 6\endcsname{0}
\expandafter\gdef\csname val@s02:Ledger below Coordinate pattern at Q=51 of 18\endcsname{16}\expandafter\gdef\csname valraw@s02:Ledger below Coordinate pattern at Q=51 of 18\endcsname{16}
\expandafter\gdef\csname val@s02:Ledger below Coordinate pattern at Q=101 of 18\endcsname{15}\expandafter\gdef\csname valraw@s02:Ledger below Coordinate pattern at Q=101 of 18\endcsname{15}
\expandafter\gdef\csname val@s02:Ledger below Coordinate pattern at Q=201 of 18\endcsname{16}\expandafter\gdef\csname valraw@s02:Ledger below Coordinate pattern at Q=201 of 18\endcsname{16}
\expandafter\gdef\csname val@s02:Ledger below Coordinate pattern at Q=301 of 18\endcsname{12}\expandafter\gdef\csname valraw@s02:Ledger below Coordinate pattern at Q=301 of 18\endcsname{12}
\expandafter\gdef\csname val@s02:Ledger below Coordinate pattern at Q=401 of 18\endcsname{10}\expandafter\gdef\csname valraw@s02:Ledger below Coordinate pattern at Q=401 of 18\endcsname{10}
\expandafter\gdef\csname val@s02:Ledger below Coordinate pattern at Q=501 of 18\endcsname{8}\expandafter\gdef\csname valraw@s02:Ledger below Coordinate pattern at Q=501 of 18\endcsname{8}
\expandafter\gdef\csname val@s02:Ledger below Coordinate pattern at Q=601 of 18\endcsname{8}\expandafter\gdef\csname valraw@s02:Ledger below Coordinate pattern at Q=601 of 18\endcsname{8}
\expandafter\gdef\csname val@s02:Ledger below Coordinate pattern at Q=701 of 18\endcsname{8}\expandafter\gdef\csname valraw@s02:Ledger below Coordinate pattern at Q=701 of 18\endcsname{8}
\expandafter\gdef\csname val@s02:Ledger below Coordinate pattern at Q=801 of 18\endcsname{8}\expandafter\gdef\csname valraw@s02:Ledger below Coordinate pattern at Q=801 of 18\endcsname{8}
\expandafter\gdef\csname val@s02:Ledger below Coordinate pattern at Q=901 of 18\endcsname{6}\expandafter\gdef\csname valraw@s02:Ledger below Coordinate pattern at Q=901 of 18\endcsname{6}
\expandafter\gdef\csname val@s02:Ledger below Coordinate pattern at Q=1001 of 18\endcsname{5}\expandafter\gdef\csname valraw@s02:Ledger below Coordinate pattern at Q=1001 of 18\endcsname{5}
\expandafter\gdef\csname val@s02:Ledger below Coordinate pattern at Q=1101 of 18\endcsname{5}\expandafter\gdef\csname valraw@s02:Ledger below Coordinate pattern at Q=1101 of 18\endcsname{5}
\expandafter\gdef\csname val@s02:Ledger below Coordinate pattern at Q=1201 of 18\endcsname{5}\expandafter\gdef\csname valraw@s02:Ledger below Coordinate pattern at Q=1201 of 18\endcsname{5}
\expandafter\gdef\csname val@s02:Ledger below Coordinate pattern at Q=1301 of 18\endcsname{6}\expandafter\gdef\csname valraw@s02:Ledger below Coordinate pattern at Q=1301 of 18\endcsname{6}
\expandafter\gdef\csname val@s02:Ledger below Coordinate pattern at Q=1401 of 18\endcsname{6}\expandafter\gdef\csname valraw@s02:Ledger below Coordinate pattern at Q=1401 of 18\endcsname{6}
\expandafter\gdef\csname val@s02:A: starts at which Ledger is below Coordinate pattern at the end of 6\endcsname{0}\expandafter\gdef\csname valraw@s02:A: starts at which Ledger is below Coordinate pattern at the end of 6\endcsname{0}
\expandafter\gdef\csname val@s02:B: starts at which Ledger is below Coordinate pattern at the end of 6\endcsname{6}\expandafter\gdef\csname valraw@s02:B: starts at which Ledger is below Coordinate pattern at the end of 6\endcsname{6}
\expandafter\gdef\csname val@s02:C: starts at which Ledger is below Coordinate pattern at the end of 6\endcsname{0}\expandafter\gdef\csname valraw@s02:C: starts at which Ledger is below Coordinate pattern at the end of 6\endcsname{0}
\expandafter\gdef\csname val@s02:Ledger below NES at Q=51 of 18\endcsname{16}\expandafter\gdef\csname valraw@s02:Ledger below NES at Q=51 of 18\endcsname{16}
\expandafter\gdef\csname val@s02:Ledger below NES at Q=101 of 18\endcsname{17}\expandafter\gdef\csname valraw@s02:Ledger below NES at Q=101 of 18\endcsname{17}
\expandafter\gdef\csname val@s02:Ledger below NES at Q=201 of 18\endcsname{17}\expandafter\gdef\csname valraw@s02:Ledger below NES at Q=201 of 18\endcsname{17}
\expandafter\gdef\csname val@s02:Ledger below NES at Q=301 of 18\endcsname{16}\expandafter\gdef\csname valraw@s02:Ledger below NES at Q=301 of 18\endcsname{16}
\expandafter\gdef\csname val@s02:Ledger below NES at Q=401 of 18\endcsname{15}\expandafter\gdef\csname valraw@s02:Ledger below NES at Q=401 of 18\endcsname{15}
\expandafter\gdef\csname val@s02:Ledger below NES at Q=501 of 18\endcsname{18}\expandafter\gdef\csname valraw@s02:Ledger below NES at Q=501 of 18\endcsname{18}
\expandafter\gdef\csname val@s02:Ledger below NES at Q=601 of 18\endcsname{18}\expandafter\gdef\csname valraw@s02:Ledger below NES at Q=601 of 18\endcsname{18}
\expandafter\gdef\csname val@s02:Ledger below NES at Q=701 of 18\endcsname{17}\expandafter\gdef\csname valraw@s02:Ledger below NES at Q=701 of 18\endcsname{17}
\expandafter\gdef\csname val@s02:Ledger below NES at Q=801 of 18\endcsname{17}\expandafter\gdef\csname valraw@s02:Ledger below NES at Q=801 of 18\endcsname{17}
\expandafter\gdef\csname val@s02:Ledger below NES at Q=901 of 18\endcsname{17}\expandafter\gdef\csname valraw@s02:Ledger below NES at Q=901 of 18\endcsname{17}
\expandafter\gdef\csname val@s02:Ledger below NES at Q=1001 of 18\endcsname{17}\expandafter\gdef\csname valraw@s02:Ledger below NES at Q=1001 of 18\endcsname{17}
\expandafter\gdef\csname val@s02:Ledger below NES at Q=1101 of 18\endcsname{17}\expandafter\gdef\csname valraw@s02:Ledger below NES at Q=1101 of 18\endcsname{17}
\expandafter\gdef\csname val@s02:Ledger below NES at Q=1201 of 18\endcsname{16}\expandafter\gdef\csname valraw@s02:Ledger below NES at Q=1201 of 18\endcsname{16}
\expandafter\gdef\csname val@s02:Ledger below NES at Q=1301 of 18\endcsname{16}\expandafter\gdef\csname valraw@s02:Ledger below NES at Q=1301 of 18\endcsname{16}
\expandafter\gdef\csname val@s02:Ledger below NES at Q=1401 of 18\endcsname{16}\expandafter\gdef\csname valraw@s02:Ledger below NES at Q=1401 of 18\endcsname{16}
\expandafter\gdef\csname val@s02:A: starts at which Ledger is below NES at the end of 6\endcsname{6}\expandafter\gdef\csname valraw@s02:A: starts at which Ledger is below NES at the end of 6\endcsname{6}
\expandafter\gdef\csname val@s02:B: starts at which Ledger is below NES at the end of 6\endcsname{6}\expandafter\gdef\csname valraw@s02:B: starts at which Ledger is below NES at the end of 6\endcsname{6}
\expandafter\gdef\csname val@s02:C: starts at which Ledger is below NES at the end of 6\endcsname{4}\expandafter\gdef\csname valraw@s02:C: starts at which Ledger is below NES at the end of 6\endcsname{4}
\expandafter\gdef\csname val@s02:Ledger below SPSA at Q=51 of 18\endcsname{16}\expandafter\gdef\csname valraw@s02:Ledger below SPSA at Q=51 of 18\endcsname{16}
\expandafter\gdef\csname val@s02:Ledger below SPSA at Q=101 of 18\endcsname{17}\expandafter\gdef\csname valraw@s02:Ledger below SPSA at Q=101 of 18\endcsname{17}
\expandafter\gdef\csname val@s02:Ledger below SPSA at Q=201 of 18\endcsname{18}\expandafter\gdef\csname valraw@s02:Ledger below SPSA at Q=201 of 18\endcsname{18}
\expandafter\gdef\csname val@s02:Ledger below SPSA at Q=301 of 18\endcsname{18}\expandafter\gdef\csname valraw@s02:Ledger below SPSA at Q=301 of 18\endcsname{18}
\expandafter\gdef\csname val@s02:Ledger below SPSA at Q=401 of 18\endcsname{18}\expandafter\gdef\csname valraw@s02:Ledger below SPSA at Q=401 of 18\endcsname{18}
\expandafter\gdef\csname val@s02:Ledger below SPSA at Q=501 of 18\endcsname{18}\expandafter\gdef\csname valraw@s02:Ledger below SPSA at Q=501 of 18\endcsname{18}
\expandafter\gdef\csname val@s02:Ledger below SPSA at Q=601 of 18\endcsname{18}\expandafter\gdef\csname valraw@s02:Ledger below SPSA at Q=601 of 18\endcsname{18}
\expandafter\gdef\csname val@s02:Ledger below SPSA at Q=701 of 18\endcsname{18}\expandafter\gdef\csname valraw@s02:Ledger below SPSA at Q=701 of 18\endcsname{18}
\expandafter\gdef\csname val@s02:Ledger below SPSA at Q=801 of 18\endcsname{18}\expandafter\gdef\csname valraw@s02:Ledger below SPSA at Q=801 of 18\endcsname{18}
\expandafter\gdef\csname val@s02:Ledger below SPSA at Q=901 of 18\endcsname{18}\expandafter\gdef\csname valraw@s02:Ledger below SPSA at Q=901 of 18\endcsname{18}
\expandafter\gdef\csname val@s02:Ledger below SPSA at Q=1001 of 18\endcsname{18}\expandafter\gdef\csname valraw@s02:Ledger below SPSA at Q=1001 of 18\endcsname{18}
\expandafter\gdef\csname val@s02:Ledger below SPSA at Q=1101 of 18\endcsname{18}\expandafter\gdef\csname valraw@s02:Ledger below SPSA at Q=1101 of 18\endcsname{18}
\expandafter\gdef\csname val@s02:Ledger below SPSA at Q=1201 of 18\endcsname{18}\expandafter\gdef\csname valraw@s02:Ledger below SPSA at Q=1201 of 18\endcsname{18}
\expandafter\gdef\csname val@s02:Ledger below SPSA at Q=1301 of 18\endcsname{18}\expandafter\gdef\csname valraw@s02:Ledger below SPSA at Q=1301 of 18\endcsname{18}
\expandafter\gdef\csname val@s02:Ledger below SPSA at Q=1401 of 18\endcsname{18}\expandafter\gdef\csname valraw@s02:Ledger below SPSA at Q=1401 of 18\endcsname{18}
\expandafter\gdef\csname val@s02:A: starts at which Ledger is below SPSA at the end of 6\endcsname{6}\expandafter\gdef\csname valraw@s02:A: starts at which Ledger is below SPSA at the end of 6\endcsname{6}
\expandafter\gdef\csname val@s02:B: starts at which Ledger is below SPSA at the end of 6\endcsname{6}\expandafter\gdef\csname valraw@s02:B: starts at which Ledger is below SPSA at the end of 6\endcsname{6}
\expandafter\gdef\csname val@s02:C: starts at which Ledger is below SPSA at the end of 6\endcsname{6}\expandafter\gdef\csname valraw@s02:C: starts at which Ledger is below SPSA at the end of 6\endcsname{6}
\expandafter\gdef\csname val@s02:Ledger below CMA-ES at Q=51 of 18\endcsname{13}\expandafter\gdef\csname valraw@s02:Ledger below CMA-ES at Q=51 of 18\endcsname{13}
\expandafter\gdef\csname val@s02:Ledger below CMA-ES at Q=101 of 18\endcsname{16}\expandafter\gdef\csname valraw@s02:Ledger below CMA-ES at Q=101 of 18\endcsname{16}
\expandafter\gdef\csname val@s02:Ledger below CMA-ES at Q=201 of 18\endcsname{17}\expandafter\gdef\csname valraw@s02:Ledger below CMA-ES at Q=201 of 18\endcsname{17}
\expandafter\gdef\csname val@s02:Ledger below CMA-ES at Q=301 of 18\endcsname{17}\expandafter\gdef\csname valraw@s02:Ledger below CMA-ES at Q=301 of 18\endcsname{17}
\expandafter\gdef\csname val@s02:Ledger below CMA-ES at Q=401 of 18\endcsname{16}\expandafter\gdef\csname valraw@s02:Ledger below CMA-ES at Q=401 of 18\endcsname{16}
\expandafter\gdef\csname val@s02:Ledger below CMA-ES at Q=501 of 18\endcsname{15}\expandafter\gdef\csname valraw@s02:Ledger below CMA-ES at Q=501 of 18\endcsname{15}
\expandafter\gdef\csname val@s02:Ledger below CMA-ES at Q=601 of 18\endcsname{14}\expandafter\gdef\csname valraw@s02:Ledger below CMA-ES at Q=601 of 18\endcsname{14}
\expandafter\gdef\csname val@s02:Ledger below CMA-ES at Q=701 of 18\endcsname{14}\expandafter\gdef\csname valraw@s02:Ledger below CMA-ES at Q=701 of 18\endcsname{14}
\expandafter\gdef\csname val@s02:Ledger below CMA-ES at Q=801 of 18\endcsname{11}\expandafter\gdef\csname valraw@s02:Ledger below CMA-ES at Q=801 of 18\endcsname{11}
\expandafter\gdef\csname val@s02:Ledger below CMA-ES at Q=901 of 18\endcsname{10}\expandafter\gdef\csname valraw@s02:Ledger below CMA-ES at Q=901 of 18\endcsname{10}
\expandafter\gdef\csname val@s02:Ledger below CMA-ES at Q=1001 of 18\endcsname{11}\expandafter\gdef\csname valraw@s02:Ledger below CMA-ES at Q=1001 of 18\endcsname{11}
\expandafter\gdef\csname val@s02:Ledger below CMA-ES at Q=1101 of 18\endcsname{9}\expandafter\gdef\csname valraw@s02:Ledger below CMA-ES at Q=1101 of 18\endcsname{9}
\expandafter\gdef\csname val@s02:Ledger below CMA-ES at Q=1201 of 18\endcsname{10}\expandafter\gdef\csname valraw@s02:Ledger below CMA-ES at Q=1201 of 18\endcsname{10}
\expandafter\gdef\csname val@s02:Ledger below CMA-ES at Q=1301 of 18\endcsname{10}\expandafter\gdef\csname valraw@s02:Ledger below CMA-ES at Q=1301 of 18\endcsname{10}
\expandafter\gdef\csname val@s02:Ledger below CMA-ES at Q=1401 of 18\endcsname{10}\expandafter\gdef\csname valraw@s02:Ledger below CMA-ES at Q=1401 of 18\endcsname{10}
\expandafter\gdef\csname val@s02:A: starts at which Ledger is below CMA-ES at the end of 6\endcsname{4}\expandafter\gdef\csname valraw@s02:A: starts at which Ledger is below CMA-ES at the end of 6\endcsname{4}
\expandafter\gdef\csname val@s02:B: starts at which Ledger is below CMA-ES at the end of 6\endcsname{6}\expandafter\gdef\csname valraw@s02:B: starts at which Ledger is below CMA-ES at the end of 6\endcsname{6}
\expandafter\gdef\csname val@s02:C: starts at which Ledger is below CMA-ES at the end of 6\endcsname{0}\expandafter\gdef\csname valraw@s02:C: starts at which Ledger is below CMA-ES at the end of 6\endcsname{0}
\expandafter\gdef\csname val@s02:Ledger below Local random at Q=51 of 18\endcsname{10}\expandafter\gdef\csname valraw@s02:Ledger below Local random at Q=51 of 18\endcsname{10}
\expandafter\gdef\csname val@s02:Ledger below Local random at Q=101 of 18\endcsname{14}\expandafter\gdef\csname valraw@s02:Ledger below Local random at Q=101 of 18\endcsname{14}
\expandafter\gdef\csname val@s02:Ledger below Local random at Q=201 of 18\endcsname{11}\expandafter\gdef\csname valraw@s02:Ledger below Local random at Q=201 of 18\endcsname{11}
\expandafter\gdef\csname val@s02:Ledger below Local random at Q=301 of 18\endcsname{11}\expandafter\gdef\csname valraw@s02:Ledger below Local random at Q=301 of 18\endcsname{11}
\expandafter\gdef\csname val@s02:Ledger below Local random at Q=401 of 18\endcsname{8}\expandafter\gdef\csname valraw@s02:Ledger below Local random at Q=401 of 18\endcsname{8}
\expandafter\gdef\csname val@s02:Ledger below Local random at Q=501 of 18\endcsname{8}\expandafter\gdef\csname valraw@s02:Ledger below Local random at Q=501 of 18\endcsname{8}
\expandafter\gdef\csname val@s02:Ledger below Local random at Q=601 of 18\endcsname{9}\expandafter\gdef\csname valraw@s02:Ledger below Local random at Q=601 of 18\endcsname{9}
\expandafter\gdef\csname val@s02:Ledger below Local random at Q=701 of 18\endcsname{8}\expandafter\gdef\csname valraw@s02:Ledger below Local random at Q=701 of 18\endcsname{8}
\expandafter\gdef\csname val@s02:Ledger below Local random at Q=801 of 18\endcsname{7}\expandafter\gdef\csname valraw@s02:Ledger below Local random at Q=801 of 18\endcsname{7}
\expandafter\gdef\csname val@s02:Ledger below Local random at Q=901 of 18\endcsname{7}\expandafter\gdef\csname valraw@s02:Ledger below Local random at Q=901 of 18\endcsname{7}
\expandafter\gdef\csname val@s02:Ledger below Local random at Q=1001 of 18\endcsname{6}\expandafter\gdef\csname valraw@s02:Ledger below Local random at Q=1001 of 18\endcsname{6}
\expandafter\gdef\csname val@s02:Ledger below Local random at Q=1101 of 18\endcsname{7}\expandafter\gdef\csname valraw@s02:Ledger below Local random at Q=1101 of 18\endcsname{7}
\expandafter\gdef\csname val@s02:Ledger below Local random at Q=1201 of 18\endcsname{6}\expandafter\gdef\csname valraw@s02:Ledger below Local random at Q=1201 of 18\endcsname{6}
\expandafter\gdef\csname val@s02:Ledger below Local random at Q=1301 of 18\endcsname{8}\expandafter\gdef\csname valraw@s02:Ledger below Local random at Q=1301 of 18\endcsname{8}
\expandafter\gdef\csname val@s02:Ledger below Local random at Q=1401 of 18\endcsname{8}\expandafter\gdef\csname valraw@s02:Ledger below Local random at Q=1401 of 18\endcsname{8}
\expandafter\gdef\csname val@s02:A: starts at which Ledger is below Local random at the end of 6\endcsname{2}\expandafter\gdef\csname valraw@s02:A: starts at which Ledger is below Local random at the end of 6\endcsname{2}
\expandafter\gdef\csname val@s02:B: starts at which Ledger is below Local random at the end of 6\endcsname{6}\expandafter\gdef\csname valraw@s02:B: starts at which Ledger is below Local random at the end of 6\endcsname{6}
\expandafter\gdef\csname val@s02:C: starts at which Ledger is below Local random at the end of 6\endcsname{0}\expandafter\gdef\csname valraw@s02:C: starts at which Ledger is below Local random at the end of 6\endcsname{0}
\expandafter\gdef\csname val@s02:Ledger below TuRBO-1 at Q=51 of 18\endcsname{18}\expandafter\gdef\csname valraw@s02:Ledger below TuRBO-1 at Q=51 of 18\endcsname{18}
\expandafter\gdef\csname val@s02:Ledger below TuRBO-1 at Q=101 of 18\endcsname{18}\expandafter\gdef\csname valraw@s02:Ledger below TuRBO-1 at Q=101 of 18\endcsname{18}
\expandafter\gdef\csname val@s02:Ledger below TuRBO-1 at Q=201 of 18\endcsname{14}\expandafter\gdef\csname valraw@s02:Ledger below TuRBO-1 at Q=201 of 18\endcsname{14}
\expandafter\gdef\csname val@s02:Ledger below TuRBO-1 at Q=301 of 18\endcsname{9}\expandafter\gdef\csname valraw@s02:Ledger below TuRBO-1 at Q=301 of 18\endcsname{9}
\expandafter\gdef\csname val@s02:Ledger below TuRBO-1 at Q=401 of 18\endcsname{7}\expandafter\gdef\csname valraw@s02:Ledger below TuRBO-1 at Q=401 of 18\endcsname{7}
\expandafter\gdef\csname val@s02:Ledger below TuRBO-1 at Q=501 of 18\endcsname{7}\expandafter\gdef\csname valraw@s02:Ledger below TuRBO-1 at Q=501 of 18\endcsname{7}
\expandafter\gdef\csname val@s02:Ledger below TuRBO-1 at Q=601 of 18\endcsname{6}\expandafter\gdef\csname valraw@s02:Ledger below TuRBO-1 at Q=601 of 18\endcsname{6}
\expandafter\gdef\csname val@s02:Ledger below TuRBO-1 at Q=701 of 18\endcsname{7}\expandafter\gdef\csname valraw@s02:Ledger below TuRBO-1 at Q=701 of 18\endcsname{7}
\expandafter\gdef\csname val@s02:Ledger below TuRBO-1 at Q=801 of 18\endcsname{6}\expandafter\gdef\csname valraw@s02:Ledger below TuRBO-1 at Q=801 of 18\endcsname{6}
\expandafter\gdef\csname val@s02:Ledger below TuRBO-1 at Q=901 of 18\endcsname{7}\expandafter\gdef\csname valraw@s02:Ledger below TuRBO-1 at Q=901 of 18\endcsname{7}
\expandafter\gdef\csname val@s02:Ledger below TuRBO-1 at Q=1001 of 18\endcsname{7}\expandafter\gdef\csname valraw@s02:Ledger below TuRBO-1 at Q=1001 of 18\endcsname{7}
\expandafter\gdef\csname val@s02:Ledger below TuRBO-1 at Q=1101 of 18\endcsname{7}\expandafter\gdef\csname valraw@s02:Ledger below TuRBO-1 at Q=1101 of 18\endcsname{7}
\expandafter\gdef\csname val@s02:Ledger below TuRBO-1 at Q=1201 of 18\endcsname{7}\expandafter\gdef\csname valraw@s02:Ledger below TuRBO-1 at Q=1201 of 18\endcsname{7}
\expandafter\gdef\csname val@s02:Ledger below TuRBO-1 at Q=1301 of 18\endcsname{7}\expandafter\gdef\csname valraw@s02:Ledger below TuRBO-1 at Q=1301 of 18\endcsname{7}
\expandafter\gdef\csname val@s02:Ledger below TuRBO-1 at Q=1401 of 18\endcsname{10}\expandafter\gdef\csname valraw@s02:Ledger below TuRBO-1 at Q=1401 of 18\endcsname{10}
\expandafter\gdef\csname val@s02:A: starts at which Ledger is below TuRBO-1 at the end of 6\endcsname{3}\expandafter\gdef\csname valraw@s02:A: starts at which Ledger is below TuRBO-1 at the end of 6\endcsname{3}
\expandafter\gdef\csname val@s02:B: starts at which Ledger is below TuRBO-1 at the end of 6\endcsname{6}\expandafter\gdef\csname valraw@s02:B: starts at which Ledger is below TuRBO-1 at the end of 6\endcsname{6}
\expandafter\gdef\csname val@s02:C: starts at which Ledger is below TuRBO-1 at the end of 6\endcsname{1}\expandafter\gdef\csname valraw@s02:C: starts at which Ledger is below TuRBO-1 at the end of 6\endcsname{1}
\expandafter\gdef\csname val@s02:Ledger below Adam at Q=51 of 18\endcsname{10}\expandafter\gdef\csname valraw@s02:Ledger below Adam at Q=51 of 18\endcsname{10}
\expandafter\gdef\csname val@s02:Ledger below Adam at Q=101 of 18\endcsname{7}\expandafter\gdef\csname valraw@s02:Ledger below Adam at Q=101 of 18\endcsname{7}
\expandafter\gdef\csname val@s02:Ledger below Adam at Q=201 of 18\endcsname{5}\expandafter\gdef\csname valraw@s02:Ledger below Adam at Q=201 of 18\endcsname{5}
\expandafter\gdef\csname val@s02:Ledger below Adam at Q=301 of 18\endcsname{4}\expandafter\gdef\csname valraw@s02:Ledger below Adam at Q=301 of 18\endcsname{4}
\expandafter\gdef\csname val@s02:Ledger below Adam at Q=401 of 18\endcsname{4}\expandafter\gdef\csname valraw@s02:Ledger below Adam at Q=401 of 18\endcsname{4}
\expandafter\gdef\csname val@s02:Ledger below Adam at Q=501 of 18\endcsname{4}\expandafter\gdef\csname valraw@s02:Ledger below Adam at Q=501 of 18\endcsname{4}
\expandafter\gdef\csname val@s02:Ledger below Adam at Q=601 of 18\endcsname{3}\expandafter\gdef\csname valraw@s02:Ledger below Adam at Q=601 of 18\endcsname{3}
\expandafter\gdef\csname val@s02:Ledger below Adam at Q=701 of 18\endcsname{3}\expandafter\gdef\csname valraw@s02:Ledger below Adam at Q=701 of 18\endcsname{3}
\expandafter\gdef\csname val@s02:Ledger below Adam at Q=801 of 18\endcsname{4}\expandafter\gdef\csname valraw@s02:Ledger below Adam at Q=801 of 18\endcsname{4}
\expandafter\gdef\csname val@s02:Ledger below Adam at Q=901 of 18\endcsname{4}\expandafter\gdef\csname valraw@s02:Ledger below Adam at Q=901 of 18\endcsname{4}
\expandafter\gdef\csname val@s02:Ledger below Adam at Q=1001 of 18\endcsname{4}\expandafter\gdef\csname valraw@s02:Ledger below Adam at Q=1001 of 18\endcsname{4}
\expandafter\gdef\csname val@s02:Ledger below Adam at Q=1101 of 18\endcsname{5}\expandafter\gdef\csname valraw@s02:Ledger below Adam at Q=1101 of 18\endcsname{5}
\expandafter\gdef\csname val@s02:Ledger below Adam at Q=1201 of 18\endcsname{5}\expandafter\gdef\csname valraw@s02:Ledger below Adam at Q=1201 of 18\endcsname{5}
\expandafter\gdef\csname val@s02:Ledger below Adam at Q=1301 of 18\endcsname{5}\expandafter\gdef\csname valraw@s02:Ledger below Adam at Q=1301 of 18\endcsname{5}
\expandafter\gdef\csname val@s02:Ledger below Adam at Q=1401 of 18\endcsname{5}\expandafter\gdef\csname valraw@s02:Ledger below Adam at Q=1401 of 18\endcsname{5}
\expandafter\gdef\csname val@s02:A: starts at which Ledger is below Adam at the end of 6\endcsname{0}\expandafter\gdef\csname valraw@s02:A: starts at which Ledger is below Adam at the end of 6\endcsname{0}
\expandafter\gdef\csname val@s02:B: starts at which Ledger is below Adam at the end of 6\endcsname{5}\expandafter\gdef\csname valraw@s02:B: starts at which Ledger is below Adam at the end of 6\endcsname{5}
\expandafter\gdef\csname val@s02:C: starts at which Ledger is below Adam at the end of 6\endcsname{0}\expandafter\gdef\csname valraw@s02:C: starts at which Ledger is below Adam at the end of 6\endcsname{0}
\expandafter\gdef\csname val@s02:Ledger below L-BFGS at Q=51 of 18\endcsname{4}\expandafter\gdef\csname valraw@s02:Ledger below L-BFGS at Q=51 of 18\endcsname{4}
\expandafter\gdef\csname val@s02:Ledger below L-BFGS at Q=101 of 18\endcsname{3}\expandafter\gdef\csname valraw@s02:Ledger below L-BFGS at Q=101 of 18\endcsname{3}
\expandafter\gdef\csname val@s02:Ledger below L-BFGS at Q=201 of 18\endcsname{1}\expandafter\gdef\csname valraw@s02:Ledger below L-BFGS at Q=201 of 18\endcsname{1}
\expandafter\gdef\csname val@s02:Ledger below L-BFGS at Q=301 of 18\endcsname{0}\expandafter\gdef\csname valraw@s02:Ledger below L-BFGS at Q=301 of 18\endcsname{0}
\expandafter\gdef\csname val@s02:Ledger below L-BFGS at Q=401 of 18\endcsname{0}\expandafter\gdef\csname valraw@s02:Ledger below L-BFGS at Q=401 of 18\endcsname{0}
\expandafter\gdef\csname val@s02:Ledger below L-BFGS at Q=501 of 18\endcsname{0}\expandafter\gdef\csname valraw@s02:Ledger below L-BFGS at Q=501 of 18\endcsname{0}
\expandafter\gdef\csname val@s02:Ledger below L-BFGS at Q=601 of 18\endcsname{0}\expandafter\gdef\csname valraw@s02:Ledger below L-BFGS at Q=601 of 18\endcsname{0}
\expandafter\gdef\csname val@s02:Ledger below L-BFGS at Q=701 of 18\endcsname{0}\expandafter\gdef\csname valraw@s02:Ledger below L-BFGS at Q=701 of 18\endcsname{0}
\expandafter\gdef\csname val@s02:Ledger below L-BFGS at Q=801 of 18\endcsname{1}\expandafter\gdef\csname valraw@s02:Ledger below L-BFGS at Q=801 of 18\endcsname{1}
\expandafter\gdef\csname val@s02:Ledger below L-BFGS at Q=901 of 18\endcsname{1}\expandafter\gdef\csname valraw@s02:Ledger below L-BFGS at Q=901 of 18\endcsname{1}
\expandafter\gdef\csname val@s02:Ledger below L-BFGS at Q=1001 of 18\endcsname{1}\expandafter\gdef\csname valraw@s02:Ledger below L-BFGS at Q=1001 of 18\endcsname{1}
\expandafter\gdef\csname val@s02:Ledger below L-BFGS at Q=1101 of 18\endcsname{2}\expandafter\gdef\csname valraw@s02:Ledger below L-BFGS at Q=1101 of 18\endcsname{2}
\expandafter\gdef\csname val@s02:Ledger below L-BFGS at Q=1201 of 18\endcsname{2}\expandafter\gdef\csname valraw@s02:Ledger below L-BFGS at Q=1201 of 18\endcsname{2}
\expandafter\gdef\csname val@s02:Ledger below L-BFGS at Q=1301 of 18\endcsname{2}\expandafter\gdef\csname valraw@s02:Ledger below L-BFGS at Q=1301 of 18\endcsname{2}
\expandafter\gdef\csname val@s02:Ledger below L-BFGS at Q=1401 of 18\endcsname{2}\expandafter\gdef\csname valraw@s02:Ledger below L-BFGS at Q=1401 of 18\endcsname{2}
\expandafter\gdef\csname val@s02:A: starts at which Ledger is below L-BFGS at the end of 6\endcsname{0}\expandafter\gdef\csname valraw@s02:A: starts at which Ledger is below L-BFGS at the end of 6\endcsname{0}
\expandafter\gdef\csname val@s02:B: starts at which Ledger is below L-BFGS at the end of 6\endcsname{2}\expandafter\gdef\csname valraw@s02:B: starts at which Ledger is below L-BFGS at the end of 6\endcsname{2}
\expandafter\gdef\csname val@s02:C: starts at which Ledger is below L-BFGS at the end of 6\endcsname{0}\expandafter\gdef\csname valraw@s02:C: starts at which Ledger is below L-BFGS at the end of 6\endcsname{0}
\expandafter\gdef\csname val@s02:Ledger+5 below BOBYQA at Q=51 of 18\endcsname{18}\expandafter\gdef\csname valraw@s02:Ledger+5 below BOBYQA at Q=51 of 18\endcsname{18}
\expandafter\gdef\csname val@s02:Ledger+5 below BOBYQA at Q=101 of 18\endcsname{10}\expandafter\gdef\csname valraw@s02:Ledger+5 below BOBYQA at Q=101 of 18\endcsname{10}
\expandafter\gdef\csname val@s02:Ledger+5 below BOBYQA at Q=201 of 18\endcsname{6}\expandafter\gdef\csname valraw@s02:Ledger+5 below BOBYQA at Q=201 of 18\endcsname{6}
\expandafter\gdef\csname val@s02:Ledger+5 below BOBYQA at Q=301 of 18\endcsname{5}\expandafter\gdef\csname valraw@s02:Ledger+5 below BOBYQA at Q=301 of 18\endcsname{5}
\expandafter\gdef\csname val@s02:Ledger+5 below BOBYQA at Q=401 of 18\endcsname{4}\expandafter\gdef\csname valraw@s02:Ledger+5 below BOBYQA at Q=401 of 18\endcsname{4}
\expandafter\gdef\csname val@s02:Ledger+5 below BOBYQA at Q=501 of 18\endcsname{3}\expandafter\gdef\csname valraw@s02:Ledger+5 below BOBYQA at Q=501 of 18\endcsname{3}
\expandafter\gdef\csname val@s02:Ledger+5 below BOBYQA at Q=601 of 18\endcsname{2}\expandafter\gdef\csname valraw@s02:Ledger+5 below BOBYQA at Q=601 of 18\endcsname{2}
\expandafter\gdef\csname val@s02:Ledger+5 below BOBYQA at Q=701 of 18\endcsname{2}\expandafter\gdef\csname valraw@s02:Ledger+5 below BOBYQA at Q=701 of 18\endcsname{2}
\expandafter\gdef\csname val@s02:Ledger+5 below BOBYQA at Q=801 of 18\endcsname{2}\expandafter\gdef\csname valraw@s02:Ledger+5 below BOBYQA at Q=801 of 18\endcsname{2}
\expandafter\gdef\csname val@s02:Ledger+5 below BOBYQA at Q=901 of 18\endcsname{2}\expandafter\gdef\csname valraw@s02:Ledger+5 below BOBYQA at Q=901 of 18\endcsname{2}
\expandafter\gdef\csname val@s02:Ledger+5 below BOBYQA at Q=1001 of 18\endcsname{2}\expandafter\gdef\csname valraw@s02:Ledger+5 below BOBYQA at Q=1001 of 18\endcsname{2}
\expandafter\gdef\csname val@s02:Ledger+5 below BOBYQA at Q=1101 of 18\endcsname{2}\expandafter\gdef\csname valraw@s02:Ledger+5 below BOBYQA at Q=1101 of 18\endcsname{2}
\expandafter\gdef\csname val@s02:Ledger+5 below BOBYQA at Q=1201 of 18\endcsname{2}\expandafter\gdef\csname valraw@s02:Ledger+5 below BOBYQA at Q=1201 of 18\endcsname{2}
\expandafter\gdef\csname val@s02:Ledger+5 below BOBYQA at Q=1301 of 18\endcsname{2}\expandafter\gdef\csname valraw@s02:Ledger+5 below BOBYQA at Q=1301 of 18\endcsname{2}
\expandafter\gdef\csname val@s02:Ledger+5 below BOBYQA at Q=1401 of 18\endcsname{2}\expandafter\gdef\csname valraw@s02:Ledger+5 below BOBYQA at Q=1401 of 18\endcsname{2}
\expandafter\gdef\csname val@s02:A: starts at which Ledger+5 is below BOBYQA at the end of 6\endcsname{0}\expandafter\gdef\csname valraw@s02:A: starts at which Ledger+5 is below BOBYQA at the end of 6\endcsname{0}
\expandafter\gdef\csname val@s02:B: starts at which Ledger+5 is below BOBYQA at the end of 6\endcsname{2}\expandafter\gdef\csname valraw@s02:B: starts at which Ledger+5 is below BOBYQA at the end of 6\endcsname{2}
\expandafter\gdef\csname val@s02:C: starts at which Ledger+5 is below BOBYQA at the end of 6\endcsname{0}\expandafter\gdef\csname valraw@s02:C: starts at which Ledger+5 is below BOBYQA at the end of 6\endcsname{0}
\expandafter\gdef\csname val@s02:Ledger+5 below Cyclic quadratic at Q=51 of 18\endcsname{17}\expandafter\gdef\csname valraw@s02:Ledger+5 below Cyclic quadratic at Q=51 of 18\endcsname{17}
\expandafter\gdef\csname val@s02:Ledger+5 below Cyclic quadratic at Q=101 of 18\endcsname{17}\expandafter\gdef\csname valraw@s02:Ledger+5 below Cyclic quadratic at Q=101 of 18\endcsname{17}
\expandafter\gdef\csname val@s02:Ledger+5 below Cyclic quadratic at Q=201 of 18\endcsname{15}\expandafter\gdef\csname valraw@s02:Ledger+5 below Cyclic quadratic at Q=201 of 18\endcsname{15}
\expandafter\gdef\csname val@s02:Ledger+5 below Cyclic quadratic at Q=301 of 18\endcsname{11}\expandafter\gdef\csname valraw@s02:Ledger+5 below Cyclic quadratic at Q=301 of 18\endcsname{11}
\expandafter\gdef\csname val@s02:Ledger+5 below Cyclic quadratic at Q=401 of 18\endcsname{10}\expandafter\gdef\csname valraw@s02:Ledger+5 below Cyclic quadratic at Q=401 of 18\endcsname{10}
\expandafter\gdef\csname val@s02:Ledger+5 below Cyclic quadratic at Q=501 of 18\endcsname{9}\expandafter\gdef\csname valraw@s02:Ledger+5 below Cyclic quadratic at Q=501 of 18\endcsname{9}
\expandafter\gdef\csname val@s02:Ledger+5 below Cyclic quadratic at Q=601 of 18\endcsname{8}\expandafter\gdef\csname valraw@s02:Ledger+5 below Cyclic quadratic at Q=601 of 18\endcsname{8}
\expandafter\gdef\csname val@s02:Ledger+5 below Cyclic quadratic at Q=701 of 18\endcsname{8}\expandafter\gdef\csname valraw@s02:Ledger+5 below Cyclic quadratic at Q=701 of 18\endcsname{8}
\expandafter\gdef\csname val@s02:Ledger+5 below Cyclic quadratic at Q=801 of 18\endcsname{7}\expandafter\gdef\csname valraw@s02:Ledger+5 below Cyclic quadratic at Q=801 of 18\endcsname{7}
\expandafter\gdef\csname val@s02:Ledger+5 below Cyclic quadratic at Q=901 of 18\endcsname{6}\expandafter\gdef\csname valraw@s02:Ledger+5 below Cyclic quadratic at Q=901 of 18\endcsname{6}
\expandafter\gdef\csname val@s02:Ledger+5 below Cyclic quadratic at Q=1001 of 18\endcsname{5}\expandafter\gdef\csname valraw@s02:Ledger+5 below Cyclic quadratic at Q=1001 of 18\endcsname{5}
\expandafter\gdef\csname val@s02:Ledger+5 below Cyclic quadratic at Q=1101 of 18\endcsname{5}\expandafter\gdef\csname valraw@s02:Ledger+5 below Cyclic quadratic at Q=1101 of 18\endcsname{5}
\expandafter\gdef\csname val@s02:Ledger+5 below Cyclic quadratic at Q=1201 of 18\endcsname{6}\expandafter\gdef\csname valraw@s02:Ledger+5 below Cyclic quadratic at Q=1201 of 18\endcsname{6}
\expandafter\gdef\csname val@s02:Ledger+5 below Cyclic quadratic at Q=1301 of 18\endcsname{6}\expandafter\gdef\csname valraw@s02:Ledger+5 below Cyclic quadratic at Q=1301 of 18\endcsname{6}
\expandafter\gdef\csname val@s02:Ledger+5 below Cyclic quadratic at Q=1401 of 18\endcsname{6}\expandafter\gdef\csname valraw@s02:Ledger+5 below Cyclic quadratic at Q=1401 of 18\endcsname{6}
\expandafter\gdef\csname val@s02:A: starts at which Ledger+5 is below Cyclic quadratic at the end of 6\endcsname{2}\expandafter\gdef\csname valraw@s02:A: starts at which Ledger+5 is below Cyclic quadratic at the end of 6\endcsname{2}
\expandafter\gdef\csname val@s02:B: starts at which Ledger+5 is below Cyclic quadratic at the end of 6\endcsname{4}\expandafter\gdef\csname valraw@s02:B: starts at which Ledger+5 is below Cyclic quadratic at the end of 6\endcsname{4}
\expandafter\gdef\csname val@s02:C: starts at which Ledger+5 is below Cyclic quadratic at the end of 6\endcsname{0}\expandafter\gdef\csname valraw@s02:C: starts at which Ledger+5 is below Cyclic quadratic at the end of 6\endcsname{0}
\expandafter\gdef\csname val@s02:Ledger+5 below Random quadratic at Q=51 of 18\endcsname{16}\expandafter\gdef\csname valraw@s02:Ledger+5 below Random quadratic at Q=51 of 18\endcsname{16}
\expandafter\gdef\csname val@s02:Ledger+5 below Random quadratic at Q=101 of 18\endcsname{16}\expandafter\gdef\csname valraw@s02:Ledger+5 below Random quadratic at Q=101 of 18\endcsname{16}
\expandafter\gdef\csname val@s02:Ledger+5 below Random quadratic at Q=201 of 18\endcsname{13}\expandafter\gdef\csname valraw@s02:Ledger+5 below Random quadratic at Q=201 of 18\endcsname{13}
\expandafter\gdef\csname val@s02:Ledger+5 below Random quadratic at Q=301 of 18\endcsname{11}\expandafter\gdef\csname valraw@s02:Ledger+5 below Random quadratic at Q=301 of 18\endcsname{11}
\expandafter\gdef\csname val@s02:Ledger+5 below Random quadratic at Q=401 of 18\endcsname{11}\expandafter\gdef\csname valraw@s02:Ledger+5 below Random quadratic at Q=401 of 18\endcsname{11}
\expandafter\gdef\csname val@s02:Ledger+5 below Random quadratic at Q=501 of 18\endcsname{11}\expandafter\gdef\csname valraw@s02:Ledger+5 below Random quadratic at Q=501 of 18\endcsname{11}
\expandafter\gdef\csname val@s02:Ledger+5 below Random quadratic at Q=601 of 18\endcsname{10}\expandafter\gdef\csname valraw@s02:Ledger+5 below Random quadratic at Q=601 of 18\endcsname{10}
\expandafter\gdef\csname val@s02:Ledger+5 below Random quadratic at Q=701 of 18\endcsname{9}\expandafter\gdef\csname valraw@s02:Ledger+5 below Random quadratic at Q=701 of 18\endcsname{9}
\expandafter\gdef\csname val@s02:Ledger+5 below Random quadratic at Q=801 of 18\endcsname{8}\expandafter\gdef\csname valraw@s02:Ledger+5 below Random quadratic at Q=801 of 18\endcsname{8}
\expandafter\gdef\csname val@s02:Ledger+5 below Random quadratic at Q=901 of 18\endcsname{8}\expandafter\gdef\csname valraw@s02:Ledger+5 below Random quadratic at Q=901 of 18\endcsname{8}
\expandafter\gdef\csname val@s02:Ledger+5 below Random quadratic at Q=1001 of 18\endcsname{8}\expandafter\gdef\csname valraw@s02:Ledger+5 below Random quadratic at Q=1001 of 18\endcsname{8}
\expandafter\gdef\csname val@s02:Ledger+5 below Random quadratic at Q=1101 of 18\endcsname{8}\expandafter\gdef\csname valraw@s02:Ledger+5 below Random quadratic at Q=1101 of 18\endcsname{8}
\expandafter\gdef\csname val@s02:Ledger+5 below Random quadratic at Q=1201 of 18\endcsname{8}\expandafter\gdef\csname valraw@s02:Ledger+5 below Random quadratic at Q=1201 of 18\endcsname{8}
\expandafter\gdef\csname val@s02:Ledger+5 below Random quadratic at Q=1301 of 18\endcsname{7}\expandafter\gdef\csname valraw@s02:Ledger+5 below Random quadratic at Q=1301 of 18\endcsname{7}
\expandafter\gdef\csname val@s02:Ledger+5 below Random quadratic at Q=1401 of 18\endcsname{7}\expandafter\gdef\csname valraw@s02:Ledger+5 below Random quadratic at Q=1401 of 18\endcsname{7}
\expandafter\gdef\csname val@s02:A: starts at which Ledger+5 is below Random quadratic at the end of 6\endcsname{1}\expandafter\gdef\csname valraw@s02:A: starts at which Ledger+5 is below Random quadratic at the end of 6\endcsname{1}
\expandafter\gdef\csname val@s02:B: starts at which Ledger+5 is below Random quadratic at the end of 6\endcsname{5}\expandafter\gdef\csname valraw@s02:B: starts at which Ledger+5 is below Random quadratic at the end of 6\endcsname{5}
\expandafter\gdef\csname val@s02:C: starts at which Ledger+5 is below Random quadratic at the end of 6\endcsname{1}\expandafter\gdef\csname valraw@s02:C: starts at which Ledger+5 is below Random quadratic at the end of 6\endcsname{1}
\expandafter\gdef\csname val@s02:Ledger+5 below Coordinate pattern at Q=51 of 18\endcsname{16}\expandafter\gdef\csname valraw@s02:Ledger+5 below Coordinate pattern at Q=51 of 18\endcsname{16}
\expandafter\gdef\csname val@s02:Ledger+5 below Coordinate pattern at Q=101 of 18\endcsname{15}\expandafter\gdef\csname valraw@s02:Ledger+5 below Coordinate pattern at Q=101 of 18\endcsname{15}
\expandafter\gdef\csname val@s02:Ledger+5 below Coordinate pattern at Q=201 of 18\endcsname{11}\expandafter\gdef\csname valraw@s02:Ledger+5 below Coordinate pattern at Q=201 of 18\endcsname{11}
\expandafter\gdef\csname val@s02:Ledger+5 below Coordinate pattern at Q=301 of 18\endcsname{11}\expandafter\gdef\csname valraw@s02:Ledger+5 below Coordinate pattern at Q=301 of 18\endcsname{11}
\expandafter\gdef\csname val@s02:Ledger+5 below Coordinate pattern at Q=401 of 18\endcsname{9}\expandafter\gdef\csname valraw@s02:Ledger+5 below Coordinate pattern at Q=401 of 18\endcsname{9}
\expandafter\gdef\csname val@s02:Ledger+5 below Coordinate pattern at Q=501 of 18\endcsname{9}\expandafter\gdef\csname valraw@s02:Ledger+5 below Coordinate pattern at Q=501 of 18\endcsname{9}
\expandafter\gdef\csname val@s02:Ledger+5 below Coordinate pattern at Q=601 of 18\endcsname{8}\expandafter\gdef\csname valraw@s02:Ledger+5 below Coordinate pattern at Q=601 of 18\endcsname{8}
\expandafter\gdef\csname val@s02:Ledger+5 below Coordinate pattern at Q=701 of 18\endcsname{6}\expandafter\gdef\csname valraw@s02:Ledger+5 below Coordinate pattern at Q=701 of 18\endcsname{6}
\expandafter\gdef\csname val@s02:Ledger+5 below Coordinate pattern at Q=801 of 18\endcsname{6}\expandafter\gdef\csname valraw@s02:Ledger+5 below Coordinate pattern at Q=801 of 18\endcsname{6}
\expandafter\gdef\csname val@s02:Ledger+5 below Coordinate pattern at Q=901 of 18\endcsname{6}\expandafter\gdef\csname valraw@s02:Ledger+5 below Coordinate pattern at Q=901 of 18\endcsname{6}
\expandafter\gdef\csname val@s02:Ledger+5 below Coordinate pattern at Q=1001 of 18\endcsname{5}\expandafter\gdef\csname valraw@s02:Ledger+5 below Coordinate pattern at Q=1001 of 18\endcsname{5}
\expandafter\gdef\csname val@s02:Ledger+5 below Coordinate pattern at Q=1101 of 18\endcsname{6}\expandafter\gdef\csname valraw@s02:Ledger+5 below Coordinate pattern at Q=1101 of 18\endcsname{6}
\expandafter\gdef\csname val@s02:Ledger+5 below Coordinate pattern at Q=1201 of 18\endcsname{6}\expandafter\gdef\csname valraw@s02:Ledger+5 below Coordinate pattern at Q=1201 of 18\endcsname{6}
\expandafter\gdef\csname val@s02:Ledger+5 below Coordinate pattern at Q=1301 of 18\endcsname{6}\expandafter\gdef\csname valraw@s02:Ledger+5 below Coordinate pattern at Q=1301 of 18\endcsname{6}
\expandafter\gdef\csname val@s02:Ledger+5 below Coordinate pattern at Q=1401 of 18\endcsname{6}\expandafter\gdef\csname valraw@s02:Ledger+5 below Coordinate pattern at Q=1401 of 18\endcsname{6}
\expandafter\gdef\csname val@s02:A: starts at which Ledger+5 is below Coordinate pattern at the end of 6\endcsname{1}\expandafter\gdef\csname valraw@s02:A: starts at which Ledger+5 is below Coordinate pattern at the end of 6\endcsname{1}
\expandafter\gdef\csname val@s02:B: starts at which Ledger+5 is below Coordinate pattern at the end of 6\endcsname{5}\expandafter\gdef\csname valraw@s02:B: starts at which Ledger+5 is below Coordinate pattern at the end of 6\endcsname{5}
\expandafter\gdef\csname val@s02:C: starts at which Ledger+5 is below Coordinate pattern at the end of 6\endcsname{0}\expandafter\gdef\csname valraw@s02:C: starts at which Ledger+5 is below Coordinate pattern at the end of 6\endcsname{0}
\expandafter\gdef\csname val@s02:Ledger+5 below NES at Q=51 of 18\endcsname{16}\expandafter\gdef\csname valraw@s02:Ledger+5 below NES at Q=51 of 18\endcsname{16}
\expandafter\gdef\csname val@s02:Ledger+5 below NES at Q=101 of 18\endcsname{16}\expandafter\gdef\csname valraw@s02:Ledger+5 below NES at Q=101 of 18\endcsname{16}
\expandafter\gdef\csname val@s02:Ledger+5 below NES at Q=201 of 18\endcsname{17}\expandafter\gdef\csname valraw@s02:Ledger+5 below NES at Q=201 of 18\endcsname{17}
\expandafter\gdef\csname val@s02:Ledger+5 below NES at Q=301 of 18\endcsname{13}\expandafter\gdef\csname valraw@s02:Ledger+5 below NES at Q=301 of 18\endcsname{13}
\expandafter\gdef\csname val@s02:Ledger+5 below NES at Q=401 of 18\endcsname{13}\expandafter\gdef\csname valraw@s02:Ledger+5 below NES at Q=401 of 18\endcsname{13}
\expandafter\gdef\csname val@s02:Ledger+5 below NES at Q=501 of 18\endcsname{17}\expandafter\gdef\csname valraw@s02:Ledger+5 below NES at Q=501 of 18\endcsname{17}
\expandafter\gdef\csname val@s02:Ledger+5 below NES at Q=601 of 18\endcsname{17}\expandafter\gdef\csname valraw@s02:Ledger+5 below NES at Q=601 of 18\endcsname{17}
\expandafter\gdef\csname val@s02:Ledger+5 below NES at Q=701 of 18\endcsname{17}\expandafter\gdef\csname valraw@s02:Ledger+5 below NES at Q=701 of 18\endcsname{17}
\expandafter\gdef\csname val@s02:Ledger+5 below NES at Q=801 of 18\endcsname{17}\expandafter\gdef\csname valraw@s02:Ledger+5 below NES at Q=801 of 18\endcsname{17}
\expandafter\gdef\csname val@s02:Ledger+5 below NES at Q=901 of 18\endcsname{18}\expandafter\gdef\csname valraw@s02:Ledger+5 below NES at Q=901 of 18\endcsname{18}
\expandafter\gdef\csname val@s02:Ledger+5 below NES at Q=1001 of 18\endcsname{18}\expandafter\gdef\csname valraw@s02:Ledger+5 below NES at Q=1001 of 18\endcsname{18}
\expandafter\gdef\csname val@s02:Ledger+5 below NES at Q=1101 of 18\endcsname{17}\expandafter\gdef\csname valraw@s02:Ledger+5 below NES at Q=1101 of 18\endcsname{17}
\expandafter\gdef\csname val@s02:Ledger+5 below NES at Q=1201 of 18\endcsname{17}\expandafter\gdef\csname valraw@s02:Ledger+5 below NES at Q=1201 of 18\endcsname{17}
\expandafter\gdef\csname val@s02:Ledger+5 below NES at Q=1301 of 18\endcsname{17}\expandafter\gdef\csname valraw@s02:Ledger+5 below NES at Q=1301 of 18\endcsname{17}
\expandafter\gdef\csname val@s02:Ledger+5 below NES at Q=1401 of 18\endcsname{17}\expandafter\gdef\csname valraw@s02:Ledger+5 below NES at Q=1401 of 18\endcsname{17}
\expandafter\gdef\csname val@s02:A: starts at which Ledger+5 is below NES at the end of 6\endcsname{6}\expandafter\gdef\csname valraw@s02:A: starts at which Ledger+5 is below NES at the end of 6\endcsname{6}
\expandafter\gdef\csname val@s02:B: starts at which Ledger+5 is below NES at the end of 6\endcsname{6}\expandafter\gdef\csname valraw@s02:B: starts at which Ledger+5 is below NES at the end of 6\endcsname{6}
\expandafter\gdef\csname val@s02:C: starts at which Ledger+5 is below NES at the end of 6\endcsname{5}\expandafter\gdef\csname valraw@s02:C: starts at which Ledger+5 is below NES at the end of 6\endcsname{5}
\expandafter\gdef\csname val@s02:Ledger+5 below SPSA at Q=51 of 18\endcsname{17}\expandafter\gdef\csname valraw@s02:Ledger+5 below SPSA at Q=51 of 18\endcsname{17}
\expandafter\gdef\csname val@s02:Ledger+5 below SPSA at Q=101 of 18\endcsname{17}\expandafter\gdef\csname valraw@s02:Ledger+5 below SPSA at Q=101 of 18\endcsname{17}
\expandafter\gdef\csname val@s02:Ledger+5 below SPSA at Q=201 of 18\endcsname{18}\expandafter\gdef\csname valraw@s02:Ledger+5 below SPSA at Q=201 of 18\endcsname{18}
\expandafter\gdef\csname val@s02:Ledger+5 below SPSA at Q=301 of 18\endcsname{18}\expandafter\gdef\csname valraw@s02:Ledger+5 below SPSA at Q=301 of 18\endcsname{18}
\expandafter\gdef\csname val@s02:Ledger+5 below SPSA at Q=401 of 18\endcsname{18}\expandafter\gdef\csname valraw@s02:Ledger+5 below SPSA at Q=401 of 18\endcsname{18}
\expandafter\gdef\csname val@s02:Ledger+5 below SPSA at Q=501 of 18\endcsname{18}\expandafter\gdef\csname valraw@s02:Ledger+5 below SPSA at Q=501 of 18\endcsname{18}
\expandafter\gdef\csname val@s02:Ledger+5 below SPSA at Q=601 of 18\endcsname{18}\expandafter\gdef\csname valraw@s02:Ledger+5 below SPSA at Q=601 of 18\endcsname{18}
\expandafter\gdef\csname val@s02:Ledger+5 below SPSA at Q=701 of 18\endcsname{18}\expandafter\gdef\csname valraw@s02:Ledger+5 below SPSA at Q=701 of 18\endcsname{18}
\expandafter\gdef\csname val@s02:Ledger+5 below SPSA at Q=801 of 18\endcsname{18}\expandafter\gdef\csname valraw@s02:Ledger+5 below SPSA at Q=801 of 18\endcsname{18}
\expandafter\gdef\csname val@s02:Ledger+5 below SPSA at Q=901 of 18\endcsname{18}\expandafter\gdef\csname valraw@s02:Ledger+5 below SPSA at Q=901 of 18\endcsname{18}
\expandafter\gdef\csname val@s02:Ledger+5 below SPSA at Q=1001 of 18\endcsname{18}\expandafter\gdef\csname valraw@s02:Ledger+5 below SPSA at Q=1001 of 18\endcsname{18}
\expandafter\gdef\csname val@s02:Ledger+5 below SPSA at Q=1101 of 18\endcsname{18}\expandafter\gdef\csname valraw@s02:Ledger+5 below SPSA at Q=1101 of 18\endcsname{18}
\expandafter\gdef\csname val@s02:Ledger+5 below SPSA at Q=1201 of 18\endcsname{18}\expandafter\gdef\csname valraw@s02:Ledger+5 below SPSA at Q=1201 of 18\endcsname{18}
\expandafter\gdef\csname val@s02:Ledger+5 below SPSA at Q=1301 of 18\endcsname{18}\expandafter\gdef\csname valraw@s02:Ledger+5 below SPSA at Q=1301 of 18\endcsname{18}
\expandafter\gdef\csname val@s02:Ledger+5 below SPSA at Q=1401 of 18\endcsname{18}\expandafter\gdef\csname valraw@s02:Ledger+5 below SPSA at Q=1401 of 18\endcsname{18}
\expandafter\gdef\csname val@s02:A: starts at which Ledger+5 is below SPSA at the end of 6\endcsname{6}\expandafter\gdef\csname valraw@s02:A: starts at which Ledger+5 is below SPSA at the end of 6\endcsname{6}
\expandafter\gdef\csname val@s02:B: starts at which Ledger+5 is below SPSA at the end of 6\endcsname{6}\expandafter\gdef\csname valraw@s02:B: starts at which Ledger+5 is below SPSA at the end of 6\endcsname{6}
\expandafter\gdef\csname val@s02:C: starts at which Ledger+5 is below SPSA at the end of 6\endcsname{6}\expandafter\gdef\csname valraw@s02:C: starts at which Ledger+5 is below SPSA at the end of 6\endcsname{6}
\expandafter\gdef\csname val@s02:Ledger+5 below CMA-ES at Q=51 of 18\endcsname{17}\expandafter\gdef\csname valraw@s02:Ledger+5 below CMA-ES at Q=51 of 18\endcsname{17}
\expandafter\gdef\csname val@s02:Ledger+5 below CMA-ES at Q=101 of 18\endcsname{17}\expandafter\gdef\csname valraw@s02:Ledger+5 below CMA-ES at Q=101 of 18\endcsname{17}
\expandafter\gdef\csname val@s02:Ledger+5 below CMA-ES at Q=201 of 18\endcsname{14}\expandafter\gdef\csname valraw@s02:Ledger+5 below CMA-ES at Q=201 of 18\endcsname{14}
\expandafter\gdef\csname val@s02:Ledger+5 below CMA-ES at Q=301 of 18\endcsname{14}\expandafter\gdef\csname valraw@s02:Ledger+5 below CMA-ES at Q=301 of 18\endcsname{14}
\expandafter\gdef\csname val@s02:Ledger+5 below CMA-ES at Q=401 of 18\endcsname{12}\expandafter\gdef\csname valraw@s02:Ledger+5 below CMA-ES at Q=401 of 18\endcsname{12}
\expandafter\gdef\csname val@s02:Ledger+5 below CMA-ES at Q=501 of 18\endcsname{13}\expandafter\gdef\csname valraw@s02:Ledger+5 below CMA-ES at Q=501 of 18\endcsname{13}
\expandafter\gdef\csname val@s02:Ledger+5 below CMA-ES at Q=601 of 18\endcsname{12}\expandafter\gdef\csname valraw@s02:Ledger+5 below CMA-ES at Q=601 of 18\endcsname{12}
\expandafter\gdef\csname val@s02:Ledger+5 below CMA-ES at Q=701 of 18\endcsname{14}\expandafter\gdef\csname valraw@s02:Ledger+5 below CMA-ES at Q=701 of 18\endcsname{14}
\expandafter\gdef\csname val@s02:Ledger+5 below CMA-ES at Q=801 of 18\endcsname{13}\expandafter\gdef\csname valraw@s02:Ledger+5 below CMA-ES at Q=801 of 18\endcsname{13}
\expandafter\gdef\csname val@s02:Ledger+5 below CMA-ES at Q=901 of 18\endcsname{13}\expandafter\gdef\csname valraw@s02:Ledger+5 below CMA-ES at Q=901 of 18\endcsname{13}
\expandafter\gdef\csname val@s02:Ledger+5 below CMA-ES at Q=1001 of 18\endcsname{12}\expandafter\gdef\csname valraw@s02:Ledger+5 below CMA-ES at Q=1001 of 18\endcsname{12}
\expandafter\gdef\csname val@s02:Ledger+5 below CMA-ES at Q=1101 of 18\endcsname{10}\expandafter\gdef\csname valraw@s02:Ledger+5 below CMA-ES at Q=1101 of 18\endcsname{10}
\expandafter\gdef\csname val@s02:Ledger+5 below CMA-ES at Q=1201 of 18\endcsname{11}\expandafter\gdef\csname valraw@s02:Ledger+5 below CMA-ES at Q=1201 of 18\endcsname{11}
\expandafter\gdef\csname val@s02:Ledger+5 below CMA-ES at Q=1301 of 18\endcsname{10}\expandafter\gdef\csname valraw@s02:Ledger+5 below CMA-ES at Q=1301 of 18\endcsname{10}
\expandafter\gdef\csname val@s02:Ledger+5 below CMA-ES at Q=1401 of 18\endcsname{12}\expandafter\gdef\csname valraw@s02:Ledger+5 below CMA-ES at Q=1401 of 18\endcsname{12}
\expandafter\gdef\csname val@s02:A: starts at which Ledger+5 is below CMA-ES at the end of 6\endcsname{3}\expandafter\gdef\csname valraw@s02:A: starts at which Ledger+5 is below CMA-ES at the end of 6\endcsname{3}
\expandafter\gdef\csname val@s02:B: starts at which Ledger+5 is below CMA-ES at the end of 6\endcsname{5}\expandafter\gdef\csname valraw@s02:B: starts at which Ledger+5 is below CMA-ES at the end of 6\endcsname{5}
\expandafter\gdef\csname val@s02:C: starts at which Ledger+5 is below CMA-ES at the end of 6\endcsname{4}\expandafter\gdef\csname valraw@s02:C: starts at which Ledger+5 is below CMA-ES at the end of 6\endcsname{4}
\expandafter\gdef\csname val@s02:Ledger+5 below Local random at Q=51 of 18\endcsname{13}\expandafter\gdef\csname valraw@s02:Ledger+5 below Local random at Q=51 of 18\endcsname{13}
\expandafter\gdef\csname val@s02:Ledger+5 below Local random at Q=101 of 18\endcsname{12}\expandafter\gdef\csname valraw@s02:Ledger+5 below Local random at Q=101 of 18\endcsname{12}
\expandafter\gdef\csname val@s02:Ledger+5 below Local random at Q=201 of 18\endcsname{11}\expandafter\gdef\csname valraw@s02:Ledger+5 below Local random at Q=201 of 18\endcsname{11}
\expandafter\gdef\csname val@s02:Ledger+5 below Local random at Q=301 of 18\endcsname{9}\expandafter\gdef\csname valraw@s02:Ledger+5 below Local random at Q=301 of 18\endcsname{9}
\expandafter\gdef\csname val@s02:Ledger+5 below Local random at Q=401 of 18\endcsname{9}\expandafter\gdef\csname valraw@s02:Ledger+5 below Local random at Q=401 of 18\endcsname{9}
\expandafter\gdef\csname val@s02:Ledger+5 below Local random at Q=501 of 18\endcsname{8}\expandafter\gdef\csname valraw@s02:Ledger+5 below Local random at Q=501 of 18\endcsname{8}
\expandafter\gdef\csname val@s02:Ledger+5 below Local random at Q=601 of 18\endcsname{8}\expandafter\gdef\csname valraw@s02:Ledger+5 below Local random at Q=601 of 18\endcsname{8}
\expandafter\gdef\csname val@s02:Ledger+5 below Local random at Q=701 of 18\endcsname{7}\expandafter\gdef\csname valraw@s02:Ledger+5 below Local random at Q=701 of 18\endcsname{7}
\expandafter\gdef\csname val@s02:Ledger+5 below Local random at Q=801 of 18\endcsname{7}\expandafter\gdef\csname valraw@s02:Ledger+5 below Local random at Q=801 of 18\endcsname{7}
\expandafter\gdef\csname val@s02:Ledger+5 below Local random at Q=901 of 18\endcsname{6}\expandafter\gdef\csname valraw@s02:Ledger+5 below Local random at Q=901 of 18\endcsname{6}
\expandafter\gdef\csname val@s02:Ledger+5 below Local random at Q=1001 of 18\endcsname{6}\expandafter\gdef\csname valraw@s02:Ledger+5 below Local random at Q=1001 of 18\endcsname{6}
\expandafter\gdef\csname val@s02:Ledger+5 below Local random at Q=1101 of 18\endcsname{7}\expandafter\gdef\csname valraw@s02:Ledger+5 below Local random at Q=1101 of 18\endcsname{7}
\expandafter\gdef\csname val@s02:Ledger+5 below Local random at Q=1201 of 18\endcsname{7}\expandafter\gdef\csname valraw@s02:Ledger+5 below Local random at Q=1201 of 18\endcsname{7}
\expandafter\gdef\csname val@s02:Ledger+5 below Local random at Q=1301 of 18\endcsname{8}\expandafter\gdef\csname valraw@s02:Ledger+5 below Local random at Q=1301 of 18\endcsname{8}
\expandafter\gdef\csname val@s02:Ledger+5 below Local random at Q=1401 of 18\endcsname{8}\expandafter\gdef\csname valraw@s02:Ledger+5 below Local random at Q=1401 of 18\endcsname{8}
\expandafter\gdef\csname val@s02:A: starts at which Ledger+5 is below Local random at the end of 6\endcsname{1}\expandafter\gdef\csname valraw@s02:A: starts at which Ledger+5 is below Local random at the end of 6\endcsname{1}
\expandafter\gdef\csname val@s02:B: starts at which Ledger+5 is below Local random at the end of 6\endcsname{5}\expandafter\gdef\csname valraw@s02:B: starts at which Ledger+5 is below Local random at the end of 6\endcsname{5}
\expandafter\gdef\csname val@s02:C: starts at which Ledger+5 is below Local random at the end of 6\endcsname{2}\expandafter\gdef\csname valraw@s02:C: starts at which Ledger+5 is below Local random at the end of 6\endcsname{2}
\expandafter\gdef\csname val@s02:Ledger+5 below TuRBO-1 at Q=51 of 18\endcsname{18}\expandafter\gdef\csname valraw@s02:Ledger+5 below TuRBO-1 at Q=51 of 18\endcsname{18}
\expandafter\gdef\csname val@s02:Ledger+5 below TuRBO-1 at Q=101 of 18\endcsname{18}\expandafter\gdef\csname valraw@s02:Ledger+5 below TuRBO-1 at Q=101 of 18\endcsname{18}
\expandafter\gdef\csname val@s02:Ledger+5 below TuRBO-1 at Q=201 of 18\endcsname{14}\expandafter\gdef\csname valraw@s02:Ledger+5 below TuRBO-1 at Q=201 of 18\endcsname{14}
\expandafter\gdef\csname val@s02:Ledger+5 below TuRBO-1 at Q=301 of 18\endcsname{8}\expandafter\gdef\csname valraw@s02:Ledger+5 below TuRBO-1 at Q=301 of 18\endcsname{8}
\expandafter\gdef\csname val@s02:Ledger+5 below TuRBO-1 at Q=401 of 18\endcsname{7}\expandafter\gdef\csname valraw@s02:Ledger+5 below TuRBO-1 at Q=401 of 18\endcsname{7}
\expandafter\gdef\csname val@s02:Ledger+5 below TuRBO-1 at Q=501 of 18\endcsname{6}\expandafter\gdef\csname valraw@s02:Ledger+5 below TuRBO-1 at Q=501 of 18\endcsname{6}
\expandafter\gdef\csname val@s02:Ledger+5 below TuRBO-1 at Q=601 of 18\endcsname{6}\expandafter\gdef\csname valraw@s02:Ledger+5 below TuRBO-1 at Q=601 of 18\endcsname{6}
\expandafter\gdef\csname val@s02:Ledger+5 below TuRBO-1 at Q=701 of 18\endcsname{6}\expandafter\gdef\csname valraw@s02:Ledger+5 below TuRBO-1 at Q=701 of 18\endcsname{6}
\expandafter\gdef\csname val@s02:Ledger+5 below TuRBO-1 at Q=801 of 18\endcsname{6}\expandafter\gdef\csname valraw@s02:Ledger+5 below TuRBO-1 at Q=801 of 18\endcsname{6}
\expandafter\gdef\csname val@s02:Ledger+5 below TuRBO-1 at Q=901 of 18\endcsname{6}\expandafter\gdef\csname valraw@s02:Ledger+5 below TuRBO-1 at Q=901 of 18\endcsname{6}
\expandafter\gdef\csname val@s02:Ledger+5 below TuRBO-1 at Q=1001 of 18\endcsname{7}\expandafter\gdef\csname valraw@s02:Ledger+5 below TuRBO-1 at Q=1001 of 18\endcsname{7}
\expandafter\gdef\csname val@s02:Ledger+5 below TuRBO-1 at Q=1101 of 18\endcsname{7}\expandafter\gdef\csname valraw@s02:Ledger+5 below TuRBO-1 at Q=1101 of 18\endcsname{7}
\expandafter\gdef\csname val@s02:Ledger+5 below TuRBO-1 at Q=1201 of 18\endcsname{8}\expandafter\gdef\csname valraw@s02:Ledger+5 below TuRBO-1 at Q=1201 of 18\endcsname{8}
\expandafter\gdef\csname val@s02:Ledger+5 below TuRBO-1 at Q=1301 of 18\endcsname{9}\expandafter\gdef\csname valraw@s02:Ledger+5 below TuRBO-1 at Q=1301 of 18\endcsname{9}
\expandafter\gdef\csname val@s02:Ledger+5 below TuRBO-1 at Q=1401 of 18\endcsname{10}\expandafter\gdef\csname valraw@s02:Ledger+5 below TuRBO-1 at Q=1401 of 18\endcsname{10}
\expandafter\gdef\csname val@s02:A: starts at which Ledger+5 is below TuRBO-1 at the end of 6\endcsname{2}\expandafter\gdef\csname valraw@s02:A: starts at which Ledger+5 is below TuRBO-1 at the end of 6\endcsname{2}
\expandafter\gdef\csname val@s02:B: starts at which Ledger+5 is below TuRBO-1 at the end of 6\endcsname{5}\expandafter\gdef\csname valraw@s02:B: starts at which Ledger+5 is below TuRBO-1 at the end of 6\endcsname{5}
\expandafter\gdef\csname val@s02:C: starts at which Ledger+5 is below TuRBO-1 at the end of 6\endcsname{3}\expandafter\gdef\csname valraw@s02:C: starts at which Ledger+5 is below TuRBO-1 at the end of 6\endcsname{3}
\expandafter\gdef\csname val@s02:Ledger+5 below Adam at Q=51 of 18\endcsname{10}\expandafter\gdef\csname valraw@s02:Ledger+5 below Adam at Q=51 of 18\endcsname{10}
\expandafter\gdef\csname val@s02:Ledger+5 below Adam at Q=101 of 18\endcsname{6}\expandafter\gdef\csname valraw@s02:Ledger+5 below Adam at Q=101 of 18\endcsname{6}
\expandafter\gdef\csname val@s02:Ledger+5 below Adam at Q=201 of 18\endcsname{4}\expandafter\gdef\csname valraw@s02:Ledger+5 below Adam at Q=201 of 18\endcsname{4}
\expandafter\gdef\csname val@s02:Ledger+5 below Adam at Q=301 of 18\endcsname{4}\expandafter\gdef\csname valraw@s02:Ledger+5 below Adam at Q=301 of 18\endcsname{4}
\expandafter\gdef\csname val@s02:Ledger+5 below Adam at Q=401 of 18\endcsname{4}\expandafter\gdef\csname valraw@s02:Ledger+5 below Adam at Q=401 of 18\endcsname{4}
\expandafter\gdef\csname val@s02:Ledger+5 below Adam at Q=501 of 18\endcsname{4}\expandafter\gdef\csname valraw@s02:Ledger+5 below Adam at Q=501 of 18\endcsname{4}
\expandafter\gdef\csname val@s02:Ledger+5 below Adam at Q=601 of 18\endcsname{3}\expandafter\gdef\csname valraw@s02:Ledger+5 below Adam at Q=601 of 18\endcsname{3}
\expandafter\gdef\csname val@s02:Ledger+5 below Adam at Q=701 of 18\endcsname{4}\expandafter\gdef\csname valraw@s02:Ledger+5 below Adam at Q=701 of 18\endcsname{4}
\expandafter\gdef\csname val@s02:Ledger+5 below Adam at Q=801 of 18\endcsname{4}\expandafter\gdef\csname valraw@s02:Ledger+5 below Adam at Q=801 of 18\endcsname{4}
\expandafter\gdef\csname val@s02:Ledger+5 below Adam at Q=901 of 18\endcsname{4}\expandafter\gdef\csname valraw@s02:Ledger+5 below Adam at Q=901 of 18\endcsname{4}
\expandafter\gdef\csname val@s02:Ledger+5 below Adam at Q=1001 of 18\endcsname{4}\expandafter\gdef\csname valraw@s02:Ledger+5 below Adam at Q=1001 of 18\endcsname{4}
\expandafter\gdef\csname val@s02:Ledger+5 below Adam at Q=1101 of 18\endcsname{4}\expandafter\gdef\csname valraw@s02:Ledger+5 below Adam at Q=1101 of 18\endcsname{4}
\expandafter\gdef\csname val@s02:Ledger+5 below Adam at Q=1201 of 18\endcsname{4}\expandafter\gdef\csname valraw@s02:Ledger+5 below Adam at Q=1201 of 18\endcsname{4}
\expandafter\gdef\csname val@s02:Ledger+5 below Adam at Q=1301 of 18\endcsname{4}\expandafter\gdef\csname valraw@s02:Ledger+5 below Adam at Q=1301 of 18\endcsname{4}
\expandafter\gdef\csname val@s02:Ledger+5 below Adam at Q=1401 of 18\endcsname{4}\expandafter\gdef\csname valraw@s02:Ledger+5 below Adam at Q=1401 of 18\endcsname{4}
\expandafter\gdef\csname val@s02:A: starts at which Ledger+5 is below Adam at the end of 6\endcsname{0}\expandafter\gdef\csname valraw@s02:A: starts at which Ledger+5 is below Adam at the end of 6\endcsname{0}
\expandafter\gdef\csname val@s02:B: starts at which Ledger+5 is below Adam at the end of 6\endcsname{4}\expandafter\gdef\csname valraw@s02:B: starts at which Ledger+5 is below Adam at the end of 6\endcsname{4}
\expandafter\gdef\csname val@s02:C: starts at which Ledger+5 is below Adam at the end of 6\endcsname{0}\expandafter\gdef\csname valraw@s02:C: starts at which Ledger+5 is below Adam at the end of 6\endcsname{0}
\expandafter\gdef\csname val@s02:Ledger+5 below L-BFGS at Q=51 of 18\endcsname{4}\expandafter\gdef\csname valraw@s02:Ledger+5 below L-BFGS at Q=51 of 18\endcsname{4}
\expandafter\gdef\csname val@s02:Ledger+5 below L-BFGS at Q=101 of 18\endcsname{4}\expandafter\gdef\csname valraw@s02:Ledger+5 below L-BFGS at Q=101 of 18\endcsname{4}
\expandafter\gdef\csname val@s02:Ledger+5 below L-BFGS at Q=201 of 18\endcsname{0}\expandafter\gdef\csname valraw@s02:Ledger+5 below L-BFGS at Q=201 of 18\endcsname{0}
\expandafter\gdef\csname val@s02:Ledger+5 below L-BFGS at Q=301 of 18\endcsname{0}\expandafter\gdef\csname valraw@s02:Ledger+5 below L-BFGS at Q=301 of 18\endcsname{0}
\expandafter\gdef\csname val@s02:Ledger+5 below L-BFGS at Q=401 of 18\endcsname{0}\expandafter\gdef\csname valraw@s02:Ledger+5 below L-BFGS at Q=401 of 18\endcsname{0}
\expandafter\gdef\csname val@s02:Ledger+5 below L-BFGS at Q=501 of 18\endcsname{0}\expandafter\gdef\csname valraw@s02:Ledger+5 below L-BFGS at Q=501 of 18\endcsname{0}
\expandafter\gdef\csname val@s02:Ledger+5 below L-BFGS at Q=601 of 18\endcsname{0}\expandafter\gdef\csname valraw@s02:Ledger+5 below L-BFGS at Q=601 of 18\endcsname{0}
\expandafter\gdef\csname val@s02:Ledger+5 below L-BFGS at Q=701 of 18\endcsname{0}\expandafter\gdef\csname valraw@s02:Ledger+5 below L-BFGS at Q=701 of 18\endcsname{0}
\expandafter\gdef\csname val@s02:Ledger+5 below L-BFGS at Q=801 of 18\endcsname{0}\expandafter\gdef\csname valraw@s02:Ledger+5 below L-BFGS at Q=801 of 18\endcsname{0}
\expandafter\gdef\csname val@s02:Ledger+5 below L-BFGS at Q=901 of 18\endcsname{0}\expandafter\gdef\csname valraw@s02:Ledger+5 below L-BFGS at Q=901 of 18\endcsname{0}
\expandafter\gdef\csname val@s02:Ledger+5 below L-BFGS at Q=1001 of 18\endcsname{0}\expandafter\gdef\csname valraw@s02:Ledger+5 below L-BFGS at Q=1001 of 18\endcsname{0}
\expandafter\gdef\csname val@s02:Ledger+5 below L-BFGS at Q=1101 of 18\endcsname{0}\expandafter\gdef\csname valraw@s02:Ledger+5 below L-BFGS at Q=1101 of 18\endcsname{0}
\expandafter\gdef\csname val@s02:Ledger+5 below L-BFGS at Q=1201 of 18\endcsname{0}\expandafter\gdef\csname valraw@s02:Ledger+5 below L-BFGS at Q=1201 of 18\endcsname{0}
\expandafter\gdef\csname val@s02:Ledger+5 below L-BFGS at Q=1301 of 18\endcsname{0}\expandafter\gdef\csname valraw@s02:Ledger+5 below L-BFGS at Q=1301 of 18\endcsname{0}
\expandafter\gdef\csname val@s02:Ledger+5 below L-BFGS at Q=1401 of 18\endcsname{0}\expandafter\gdef\csname valraw@s02:Ledger+5 below L-BFGS at Q=1401 of 18\endcsname{0}
\expandafter\gdef\csname val@s02:A: starts at which Ledger+5 is below L-BFGS at the end of 6\endcsname{0}\expandafter\gdef\csname valraw@s02:A: starts at which Ledger+5 is below L-BFGS at the end of 6\endcsname{0}
\expandafter\gdef\csname val@s02:B: starts at which Ledger+5 is below L-BFGS at the end of 6\endcsname{0}\expandafter\gdef\csname valraw@s02:B: starts at which Ledger+5 is below L-BFGS at the end of 6\endcsname{0}
\expandafter\gdef\csname val@s02:C: starts at which Ledger+5 is below L-BFGS at the end of 6\endcsname{0}\expandafter\gdef\csname valraw@s02:C: starts at which Ledger+5 is below L-BFGS at the end of 6\endcsname{0}
\expandafter\gdef\csname val@s02:B: derivative-free methods other than BOBYQA that Ledger is below at all 6 starts of 8\endcsname{7}\expandafter\gdef\csname valraw@s02:B: derivative-free methods other than BOBYQA that Ledger is below at all 6 starts of 8\endcsname{7}
\expandafter\gdef\csname val@s02:A: numerical methods with a lower mean best loss than both LLM conditions of 11\endcsname{7}\expandafter\gdef\csname valraw@s02:A: numerical methods with a lower mean best loss than both LLM conditions of 11\endcsname{7}
\expandafter\gdef\csname val@s02:B: numerical methods with a lower mean best loss than both LLM conditions of 11\endcsname{2}\expandafter\gdef\csname valraw@s02:B: numerical methods with a lower mean best loss than both LLM conditions of 11\endcsname{2}
\expandafter\gdef\csname val@s02:C: numerical methods with a lower mean best loss than both LLM conditions of 11\endcsname{9}\expandafter\gdef\csname valraw@s02:C: numerical methods with a lower mean best loss than both LLM conditions of 11\endcsname{9}
\expandafter\gdef\csname val@s02:B: lowest best loss of any of the 234 runs within the window\endcsname{0.366}\expandafter\gdef\csname valraw@s02:B: lowest best loss of any of the 234 runs within the window\endcsname{0.366}
\expandafter\gdef\csname val@s02:Ledger at Q=51: fewest starts at which it is below one derivative-free method of 18\endcsname{10}\expandafter\gdef\csname valraw@s02:Ledger at Q=51: fewest starts at which it is below one derivative-free method of 18\endcsname{10}
\expandafter\gdef\csname val@s02:Ledger at Q=51: derivative-free methods it is below at a majority of starts of 9\endcsname{9}\expandafter\gdef\csname valraw@s02:Ledger at Q=51: derivative-free methods it is below at a majority of starts of 9\endcsname{9}
\expandafter\gdef\csname val@s02:Ledger at Q=51: paired comparisons with derivative-free methods won of 162\endcsname{140}\expandafter\gdef\csname valraw@s02:Ledger at Q=51: paired comparisons with derivative-free methods won of 162\endcsname{140}
\expandafter\gdef\csname val@s02:Ledger at the end: fewest starts at which it is below one derivative-free method of 18\endcsname{3}\expandafter\gdef\csname valraw@s02:Ledger at the end: fewest starts at which it is below one derivative-free method of 18\endcsname{3}
\expandafter\gdef\csname val@s02:Ledger at the end: derivative-free methods it is below at a majority of starts of 9\endcsname{4}\expandafter\gdef\csname valraw@s02:Ledger at the end: derivative-free methods it is below at a majority of starts of 9\endcsname{4}
\expandafter\gdef\csname val@s02:Ledger at the end: paired comparisons with derivative-free methods won of 162\endcsname{85}\expandafter\gdef\csname valraw@s02:Ledger at the end: paired comparisons with derivative-free methods won of 162\endcsname{85}
\expandafter\gdef\csname val@s02:Ledger+5 at Q=51: fewest starts at which it is below one derivative-free method of 18\endcsname{13}\expandafter\gdef\csname valraw@s02:Ledger+5 at Q=51: fewest starts at which it is below one derivative-free method of 18\endcsname{13}
\expandafter\gdef\csname val@s02:Ledger+5 at Q=51: derivative-free methods it is below at a majority of starts of 9\endcsname{9}\expandafter\gdef\csname valraw@s02:Ledger+5 at Q=51: derivative-free methods it is below at a majority of starts of 9\endcsname{9}
\expandafter\gdef\csname val@s02:Ledger+5 at Q=51: paired comparisons with derivative-free methods won of 162\endcsname{148}\expandafter\gdef\csname valraw@s02:Ledger+5 at Q=51: paired comparisons with derivative-free methods won of 162\endcsname{148}
\expandafter\gdef\csname val@s02:Ledger+5 at the end: fewest starts at which it is below one derivative-free method of 18\endcsname{2}\expandafter\gdef\csname valraw@s02:Ledger+5 at the end: fewest starts at which it is below one derivative-free method of 18\endcsname{2}
\expandafter\gdef\csname val@s02:Ledger+5 at the end: derivative-free methods it is below at a majority of starts of 9\endcsname{4}\expandafter\gdef\csname valraw@s02:Ledger+5 at the end: derivative-free methods it is below at a majority of starts of 9\endcsname{4}
\expandafter\gdef\csname val@s02:Ledger+5 at the end: paired comparisons with derivative-free methods won of 162\endcsname{86}\expandafter\gdef\csname valraw@s02:Ledger+5 at the end: paired comparisons with derivative-free methods won of 162\endcsname{86}
\expandafter\gdef\csname val@s02:LLM trajectories whose executed network at the end is the best evaluated one of 36\endcsname{26}\expandafter\gdef\csname valraw@s02:LLM trajectories whose executed network at the end is the best evaluated one of 36\endcsname{26}
\expandafter\gdef\csname val@s02:LLM trajectories whose executed loss at the end is within 1 percent of the best evaluated loss of 36\endcsname{35}\expandafter\gdef\csname valraw@s02:LLM trajectories whose executed loss at the end is within 1 percent of the best evaluated loss of 36\endcsname{35}
\expandafter\gdef\csname val@s02:largest excess of the executed loss at the end over the best evaluated loss\endcsname{1.7}\expandafter\gdef\csname valraw@s02:largest excess of the executed loss at the end over the best evaluated loss\endcsname{1.7}
\expandafter\gdef\csname val@s02:evaluations at which the executed loss is within 1 percent of the best loss so far\endcsname{97.1}\expandafter\gdef\csname valraw@s02:evaluations at which the executed loss is within 1 percent of the best loss so far\endcsname{97.1}
\expandafter\gdef\csname val@s02:the same share in the trajectory where it is smallest\endcsname{93.9}\expandafter\gdef\csname valraw@s02:the same share in the trajectory where it is smallest\endcsname{93.9}
\expandafter\gdef\csname val@s02:A, Ledger: mean executed loss at the end\endcsname{0.0340}\expandafter\gdef\csname valraw@s02:A, Ledger: mean executed loss at the end\endcsname{0.0340}
\expandafter\gdef\csname val@s02:A, Ledger+5: mean executed loss at the end\endcsname{0.0389}\expandafter\gdef\csname valraw@s02:A, Ledger+5: mean executed loss at the end\endcsname{0.0389}
\expandafter\gdef\csname val@s02:B, Ledger: mean executed loss at the end\endcsname{0.7711}\expandafter\gdef\csname valraw@s02:B, Ledger: mean executed loss at the end\endcsname{0.7711}
\expandafter\gdef\csname val@s02:B, Ledger+5: mean executed loss at the end\endcsname{0.8189}\expandafter\gdef\csname valraw@s02:B, Ledger+5: mean executed loss at the end\endcsname{0.8189}
\expandafter\gdef\csname val@s02:C, Ledger: mean executed loss at the end\endcsname{0.0541}\expandafter\gdef\csname valraw@s02:C, Ledger: mean executed loss at the end\endcsname{0.0541}
\expandafter\gdef\csname val@s02:C, Ledger+5: mean executed loss at the end\endcsname{0.0251}\expandafter\gdef\csname valraw@s02:C, Ledger+5: mean executed loss at the end\endcsname{0.0251}
\expandafter\gdef\csname val@s02:A, Ledger: multi-coordinate share of improvement\endcsname{80.82}\expandafter\gdef\csname valraw@s02:A, Ledger: multi-coordinate share of improvement\endcsname{80.82}
\expandafter\gdef\csname val@s02:A, Ledger: first-proposal share\endcsname{41.79}\expandafter\gdef\csname valraw@s02:A, Ledger: first-proposal share\endcsname{41.79}
\expandafter\gdef\csname val@s02:A, Ledger: multi-coordinate share without the first proposal\endcsname{67.06}\expandafter\gdef\csname valraw@s02:A, Ledger: multi-coordinate share without the first proposal\endcsname{67.06}
\expandafter\gdef\csname val@s02:A, Ledger: multi-coordinate share after 50 updates\endcsname{57.11}\expandafter\gdef\csname valraw@s02:A, Ledger: multi-coordinate share after 50 updates\endcsname{57.11}
\expandafter\gdef\csname val@s02:A, Ledger: largest share of pooled improvement from one start\endcsname{38.55}\expandafter\gdef\csname valraw@s02:A, Ledger: largest share of pooled improvement from one start\endcsname{38.55}
\expandafter\gdef\csname val@s02:A, Ledger+5: multi-coordinate share of improvement\endcsname{69.64}\expandafter\gdef\csname valraw@s02:A, Ledger+5: multi-coordinate share of improvement\endcsname{69.64}
\expandafter\gdef\csname val@s02:A, Ledger+5: first-proposal share\endcsname{41.90}\expandafter\gdef\csname valraw@s02:A, Ledger+5: first-proposal share\endcsname{41.90}
\expandafter\gdef\csname val@s02:A, Ledger+5: multi-coordinate share without the first proposal\endcsname{47.75}\expandafter\gdef\csname valraw@s02:A, Ledger+5: multi-coordinate share without the first proposal\endcsname{47.75}
\expandafter\gdef\csname val@s02:A, Ledger+5: multi-coordinate share after 50 updates\endcsname{31.90}\expandafter\gdef\csname valraw@s02:A, Ledger+5: multi-coordinate share after 50 updates\endcsname{31.90}
\expandafter\gdef\csname val@s02:A, Ledger+5: largest share of pooled improvement from one start\endcsname{38.43}\expandafter\gdef\csname valraw@s02:A, Ledger+5: largest share of pooled improvement from one start\endcsname{38.43}
\expandafter\gdef\csname val@s02:B, Ledger: multi-coordinate share of improvement\endcsname{85.42}\expandafter\gdef\csname valraw@s02:B, Ledger: multi-coordinate share of improvement\endcsname{85.42}
\expandafter\gdef\csname val@s02:B, Ledger: first-proposal share\endcsname{59.70}\expandafter\gdef\csname valraw@s02:B, Ledger: first-proposal share\endcsname{59.70}
\expandafter\gdef\csname val@s02:B, Ledger: multi-coordinate share without the first proposal\endcsname{63.82}\expandafter\gdef\csname valraw@s02:B, Ledger: multi-coordinate share without the first proposal\endcsname{63.82}
\expandafter\gdef\csname val@s02:B, Ledger: multi-coordinate share after 50 updates\endcsname{49.17}\expandafter\gdef\csname valraw@s02:B, Ledger: multi-coordinate share after 50 updates\endcsname{49.17}
\expandafter\gdef\csname val@s02:B, Ledger: largest share of pooled improvement from one start\endcsname{49.47}\expandafter\gdef\csname valraw@s02:B, Ledger: largest share of pooled improvement from one start\endcsname{49.47}
\expandafter\gdef\csname val@s02:B, Ledger+5: multi-coordinate share of improvement\endcsname{86.28}\expandafter\gdef\csname valraw@s02:B, Ledger+5: multi-coordinate share of improvement\endcsname{86.28}
\expandafter\gdef\csname val@s02:B, Ledger+5: first-proposal share\endcsname{63.32}\expandafter\gdef\csname valraw@s02:B, Ledger+5: first-proposal share\endcsname{63.32}
\expandafter\gdef\csname val@s02:B, Ledger+5: multi-coordinate share without the first proposal\endcsname{62.60}\expandafter\gdef\csname valraw@s02:B, Ledger+5: multi-coordinate share without the first proposal\endcsname{62.60}
\expandafter\gdef\csname val@s02:B, Ledger+5: multi-coordinate share after 50 updates\endcsname{40.77}\expandafter\gdef\csname valraw@s02:B, Ledger+5: multi-coordinate share after 50 updates\endcsname{40.77}
\expandafter\gdef\csname val@s02:B, Ledger+5: largest share of pooled improvement from one start\endcsname{52.90}\expandafter\gdef\csname valraw@s02:B, Ledger+5: largest share of pooled improvement from one start\endcsname{52.90}
\expandafter\gdef\csname val@s02:C, Ledger: multi-coordinate share of improvement\endcsname{88.74}\expandafter\gdef\csname valraw@s02:C, Ledger: multi-coordinate share of improvement\endcsname{88.74}
\expandafter\gdef\csname val@s02:C, Ledger: first-proposal share\endcsname{46.35}\expandafter\gdef\csname valraw@s02:C, Ledger: first-proposal share\endcsname{46.35}
\expandafter\gdef\csname val@s02:C, Ledger: multi-coordinate share without the first proposal\endcsname{79.00}\expandafter\gdef\csname valraw@s02:C, Ledger: multi-coordinate share without the first proposal\endcsname{79.00}
\expandafter\gdef\csname val@s02:C, Ledger: multi-coordinate share after 50 updates\endcsname{40.41}\expandafter\gdef\csname valraw@s02:C, Ledger: multi-coordinate share after 50 updates\endcsname{40.41}
\expandafter\gdef\csname val@s02:C, Ledger: largest share of pooled improvement from one start\endcsname{27.93}\expandafter\gdef\csname valraw@s02:C, Ledger: largest share of pooled improvement from one start\endcsname{27.93}
\expandafter\gdef\csname val@s02:C, Ledger+5: multi-coordinate share of improvement\endcsname{85.14}\expandafter\gdef\csname valraw@s02:C, Ledger+5: multi-coordinate share of improvement\endcsname{85.14}
\expandafter\gdef\csname val@s02:C, Ledger+5: first-proposal share\endcsname{45.69}\expandafter\gdef\csname valraw@s02:C, Ledger+5: first-proposal share\endcsname{45.69}
\expandafter\gdef\csname val@s02:C, Ledger+5: multi-coordinate share without the first proposal\endcsname{72.64}\expandafter\gdef\csname valraw@s02:C, Ledger+5: multi-coordinate share without the first proposal\endcsname{72.64}
\expandafter\gdef\csname val@s02:C, Ledger+5: multi-coordinate share after 50 updates\endcsname{23.37}\expandafter\gdef\csname valraw@s02:C, Ledger+5: multi-coordinate share after 50 updates\endcsname{23.37}
\expandafter\gdef\csname val@s02:C, Ledger+5: largest share of pooled improvement from one start\endcsname{28.27}\expandafter\gdef\csname valraw@s02:C, Ledger+5: largest share of pooled improvement from one start\endcsname{28.27}
\expandafter\gdef\csname val@s02:smallest first-proposal share over targets and history conditions\endcsname{42}\expandafter\gdef\csname valraw@s02:smallest first-proposal share over targets and history conditions\endcsname{42}
\expandafter\gdef\csname val@s02:largest first-proposal share over targets and history conditions\endcsname{63}\expandafter\gdef\csname valraw@s02:largest first-proposal share over targets and history conditions\endcsname{63}
\expandafter\gdef\csname val@s02:A: first proposals that zero all output weights of 6\endcsname{2}\expandafter\gdef\csname valraw@s02:A: first proposals that zero all output weights of 6\endcsname{2}
\expandafter\gdef\csname val@s02:A: mean loss after the first proposal\endcsname{1.55}\expandafter\gdef\csname valraw@s02:A: mean loss after the first proposal\endcsname{1.55}
\expandafter\gdef\csname val@s02:B: first proposals that zero all output weights of 6\endcsname{4}\expandafter\gdef\csname valraw@s02:B: first proposals that zero all output weights of 6\endcsname{4}
\expandafter\gdef\csname val@s02:B: mean loss after the first proposal\endcsname{1.19}\expandafter\gdef\csname valraw@s02:B: mean loss after the first proposal\endcsname{1.19}
\expandafter\gdef\csname val@s02:C: first proposals that zero all output weights of 6\endcsname{3}\expandafter\gdef\csname valraw@s02:C: first proposals that zero all output weights of 6\endcsname{3}
\expandafter\gdef\csname val@s02:C: mean loss after the first proposal\endcsname{1.44}\expandafter\gdef\csname valraw@s02:C: mean loss after the first proposal\endcsname{1.44}
\expandafter\gdef\csname val@s02:trajectories that improve their Q=2 incumbent before Q=51\endcsname{36}\expandafter\gdef\csname valraw@s02:trajectories that improve their Q=2 incumbent before Q=51\endcsname{36}
\expandafter\gdef\csname val@s02:initial loss over the 18 starts, smallest\endcsname{0.92}\expandafter\gdef\csname valraw@s02:initial loss over the 18 starts, smallest\endcsname{0.92}
\expandafter\gdef\csname val@s02:initial loss over the 18 starts, largest\endcsname{4.10}\expandafter\gdef\csname valraw@s02:initial loss over the 18 starts, largest\endcsname{4.10}
\expandafter\gdef\csname val@s02:largest ratio of an initial loss to the constant-predictor MSE of its target\endcsname{3.9}\expandafter\gdef\csname valraw@s02:largest ratio of an initial loss to the constant-predictor MSE of its target\endcsname{3.9}
\expandafter\gdef\csname val@s02:starts at which the loss after the first proposal is at or above the constant-predictor MSE of 18\endcsname{17}\expandafter\gdef\csname valraw@s02:starts at which the loss after the first proposal is at or above the constant-predictor MSE of 18\endcsname{17}
\expandafter\gdef\csname val@s02:lowest loss after a first proposal relative to the constant-predictor MSE of its target\endcsname{0.92}\expandafter\gdef\csname valraw@s02:lowest loss after a first proposal relative to the constant-predictor MSE of its target\endcsname{0.92}
\expandafter\gdef\csname val@s02:Ledger: single-coordinate update fraction\endcsname{56.13}\expandafter\gdef\csname valraw@s02:Ledger: single-coordinate update fraction\endcsname{56.13}
\expandafter\gdef\csname val@s02:Ledger: record-setting fraction\endcsname{54.59}\expandafter\gdef\csname valraw@s02:Ledger: record-setting fraction\endcsname{54.59}
\expandafter\gdef\csname val@s02:Ledger+5: single-coordinate update fraction\endcsname{67.97}\expandafter\gdef\csname valraw@s02:Ledger+5: single-coordinate update fraction\endcsname{67.97}
\expandafter\gdef\csname val@s02:Ledger+5: record-setting fraction\endcsname{53.45}\expandafter\gdef\csname valraw@s02:Ledger+5: record-setting fraction\endcsname{53.45}
\expandafter\gdef\csname val@s02:Ledger: distinct parameter states over 18 runs\endcsname{22,301}\expandafter\gdef\csname valraw@s02:Ledger: distinct parameter states over 18 runs\endcsname{22301}
\expandafter\gdef\csname val@s02:Ledger+5: distinct parameter states over 18 runs\endcsname{22,499}\expandafter\gdef\csname valraw@s02:Ledger+5: distinct parameter states over 18 runs\endcsname{22499}
\expandafter\gdef\csname val@s02:BOBYQA: distinct parameter states over 18 runs\endcsname{25,218}\expandafter\gdef\csname valraw@s02:BOBYQA: distinct parameter states over 18 runs\endcsname{25218}
\expandafter\gdef\csname val@s02:Cyclic quadratic: distinct parameter states over 18 runs\endcsname{25,177}\expandafter\gdef\csname valraw@s02:Cyclic quadratic: distinct parameter states over 18 runs\endcsname{25177}
\expandafter\gdef\csname val@s02:Random quadratic: distinct parameter states over 18 runs\endcsname{25,196}\expandafter\gdef\csname valraw@s02:Random quadratic: distinct parameter states over 18 runs\endcsname{25196}
\expandafter\gdef\csname val@s02:Coordinate pattern: distinct parameter states over 18 runs\endcsname{25,218}\expandafter\gdef\csname valraw@s02:Coordinate pattern: distinct parameter states over 18 runs\endcsname{25218}
\expandafter\gdef\csname val@s02:NES: distinct parameter states over 18 runs\endcsname{25,218}\expandafter\gdef\csname valraw@s02:NES: distinct parameter states over 18 runs\endcsname{25218}
\expandafter\gdef\csname val@s02:SPSA: distinct parameter states over 18 runs\endcsname{25,218}\expandafter\gdef\csname valraw@s02:SPSA: distinct parameter states over 18 runs\endcsname{25218}
\expandafter\gdef\csname val@s02:CMA-ES: distinct parameter states over 18 runs\endcsname{25,218}\expandafter\gdef\csname valraw@s02:CMA-ES: distinct parameter states over 18 runs\endcsname{25218}
\expandafter\gdef\csname val@s02:Local random: distinct parameter states over 18 runs\endcsname{25,218}\expandafter\gdef\csname valraw@s02:Local random: distinct parameter states over 18 runs\endcsname{25218}
\expandafter\gdef\csname val@s02:TuRBO-1: distinct parameter states over 18 runs\endcsname{25,218}\expandafter\gdef\csname valraw@s02:TuRBO-1: distinct parameter states over 18 runs\endcsname{25218}
\expandafter\gdef\csname val@s02:Adam: distinct parameter states over 18 runs\endcsname{25,218}\expandafter\gdef\csname valraw@s02:Adam: distinct parameter states over 18 runs\endcsname{25218}
\expandafter\gdef\csname val@s02:L-BFGS: distinct parameter states over 18 runs\endcsname{2,660}\expandafter\gdef\csname valraw@s02:L-BFGS: distinct parameter states over 18 runs\endcsname{2660}
\expandafter\gdef\csname val@s02:Adam: backward calls over 18 runs\endcsname{25,200}\expandafter\gdef\csname valraw@s02:Adam: backward calls over 18 runs\endcsname{25200}
\expandafter\gdef\csname val@s02:L-BFGS: backward calls over 18 runs\endcsname{20,886}\expandafter\gdef\csname valraw@s02:L-BFGS: backward calls over 18 runs\endcsname{20886}
\expandafter\gdef\csname val@s02:Ledger: runs reaching a 10 percent reduction of 18\endcsname{18}\expandafter\gdef\csname valraw@s02:Ledger: runs reaching a 10 percent reduction of 18\endcsname{18}
\expandafter\gdef\csname val@s02:Ledger: runs reaching a 50 percent reduction of 18\endcsname{14}\expandafter\gdef\csname valraw@s02:Ledger: runs reaching a 50 percent reduction of 18\endcsname{14}
\expandafter\gdef\csname val@s02:Ledger: median updates to a 50 percent reduction, successful runs\endcsname{6.5}\expandafter\gdef\csname valraw@s02:Ledger: median updates to a 50 percent reduction, successful runs\endcsname{6.5}
\expandafter\gdef\csname val@s02:Ledger: mean updates to a 50 percent reduction, capped at the window\endcsname{363.2}\expandafter\gdef\csname valraw@s02:Ledger: mean updates to a 50 percent reduction, capped at the window\endcsname{363.2}
\expandafter\gdef\csname val@s02:Ledger+5: runs reaching a 10 percent reduction of 18\endcsname{18}\expandafter\gdef\csname valraw@s02:Ledger+5: runs reaching a 10 percent reduction of 18\endcsname{18}
\expandafter\gdef\csname val@s02:Ledger+5: runs reaching a 50 percent reduction of 18\endcsname{13}\expandafter\gdef\csname valraw@s02:Ledger+5: runs reaching a 50 percent reduction of 18\endcsname{13}
\expandafter\gdef\csname val@s02:Ledger+5: median updates to a 50 percent reduction, successful runs\endcsname{4.0}\expandafter\gdef\csname valraw@s02:Ledger+5: median updates to a 50 percent reduction, successful runs\endcsname{4.0}
\expandafter\gdef\csname val@s02:Ledger+5: mean updates to a 50 percent reduction, capped at the window\endcsname{431.6}\expandafter\gdef\csname valraw@s02:Ledger+5: mean updates to a 50 percent reduction, capped at the window\endcsname{431.6}
\expandafter\gdef\csname val@s02:BOBYQA: runs reaching a 10 percent reduction of 18\endcsname{18}\expandafter\gdef\csname valraw@s02:BOBYQA: runs reaching a 10 percent reduction of 18\endcsname{18}
\expandafter\gdef\csname val@s02:BOBYQA: runs reaching a 50 percent reduction of 18\endcsname{15}\expandafter\gdef\csname valraw@s02:BOBYQA: runs reaching a 50 percent reduction of 18\endcsname{15}
\expandafter\gdef\csname val@s02:BOBYQA: median updates to a 50 percent reduction, successful runs\endcsname{53.0}\expandafter\gdef\csname valraw@s02:BOBYQA: median updates to a 50 percent reduction, successful runs\endcsname{53.0}
\expandafter\gdef\csname val@s02:BOBYQA: mean updates to a 50 percent reduction, capped at the window\endcsname{342.6}\expandafter\gdef\csname valraw@s02:BOBYQA: mean updates to a 50 percent reduction, capped at the window\endcsname{342.6}
\expandafter\gdef\csname val@s02:Cyclic quadratic: runs reaching a 10 percent reduction of 18\endcsname{17}\expandafter\gdef\csname valraw@s02:Cyclic quadratic: runs reaching a 10 percent reduction of 18\endcsname{17}
\expandafter\gdef\csname val@s02:Cyclic quadratic: runs reaching a 50 percent reduction of 18\endcsname{13}\expandafter\gdef\csname valraw@s02:Cyclic quadratic: runs reaching a 50 percent reduction of 18\endcsname{13}
\expandafter\gdef\csname val@s02:Cyclic quadratic: median updates to a 50 percent reduction, successful runs\endcsname{62.0}\expandafter\gdef\csname valraw@s02:Cyclic quadratic: median updates to a 50 percent reduction, successful runs\endcsname{62.0}
\expandafter\gdef\csname val@s02:Cyclic quadratic: mean updates to a 50 percent reduction, capped at the window\endcsname{466.9}\expandafter\gdef\csname valraw@s02:Cyclic quadratic: mean updates to a 50 percent reduction, capped at the window\endcsname{466.9}
\expandafter\gdef\csname val@s02:Random quadratic: runs reaching a 10 percent reduction of 18\endcsname{17}\expandafter\gdef\csname valraw@s02:Random quadratic: runs reaching a 10 percent reduction of 18\endcsname{17}
\expandafter\gdef\csname val@s02:Random quadratic: runs reaching a 50 percent reduction of 18\endcsname{13}\expandafter\gdef\csname valraw@s02:Random quadratic: runs reaching a 50 percent reduction of 18\endcsname{13}
\expandafter\gdef\csname val@s02:Random quadratic: median updates to a 50 percent reduction, successful runs\endcsname{55.0}\expandafter\gdef\csname valraw@s02:Random quadratic: median updates to a 50 percent reduction, successful runs\endcsname{55.0}
\expandafter\gdef\csname val@s02:Random quadratic: mean updates to a 50 percent reduction, capped at the window\endcsname{465.4}\expandafter\gdef\csname valraw@s02:Random quadratic: mean updates to a 50 percent reduction, capped at the window\endcsname{465.4}
\expandafter\gdef\csname val@s02:Coordinate pattern: runs reaching a 10 percent reduction of 18\endcsname{17}\expandafter\gdef\csname valraw@s02:Coordinate pattern: runs reaching a 10 percent reduction of 18\endcsname{17}
\expandafter\gdef\csname val@s02:Coordinate pattern: runs reaching a 50 percent reduction of 18\endcsname{13}\expandafter\gdef\csname valraw@s02:Coordinate pattern: runs reaching a 50 percent reduction of 18\endcsname{13}
\expandafter\gdef\csname val@s02:Coordinate pattern: median updates to a 50 percent reduction, successful runs\endcsname{83.0}\expandafter\gdef\csname valraw@s02:Coordinate pattern: median updates to a 50 percent reduction, successful runs\endcsname{83.0}
\expandafter\gdef\csname val@s02:Coordinate pattern: mean updates to a 50 percent reduction, capped at the window\endcsname{464.9}\expandafter\gdef\csname valraw@s02:Coordinate pattern: mean updates to a 50 percent reduction, capped at the window\endcsname{464.9}
\expandafter\gdef\csname val@s02:NES: runs reaching a 10 percent reduction of 18\endcsname{16}\expandafter\gdef\csname valraw@s02:NES: runs reaching a 10 percent reduction of 18\endcsname{16}
\expandafter\gdef\csname val@s02:NES: runs reaching a 50 percent reduction of 18\endcsname{13}\expandafter\gdef\csname valraw@s02:NES: runs reaching a 50 percent reduction of 18\endcsname{13}
\expandafter\gdef\csname val@s02:NES: median updates to a 50 percent reduction, successful runs\endcsname{39.0}\expandafter\gdef\csname valraw@s02:NES: median updates to a 50 percent reduction, successful runs\endcsname{39.0}
\expandafter\gdef\csname val@s02:NES: mean updates to a 50 percent reduction, capped at the window\endcsname{467.3}\expandafter\gdef\csname valraw@s02:NES: mean updates to a 50 percent reduction, capped at the window\endcsname{467.3}
\expandafter\gdef\csname val@s02:SPSA: runs reaching a 10 percent reduction of 18\endcsname{15}\expandafter\gdef\csname valraw@s02:SPSA: runs reaching a 10 percent reduction of 18\endcsname{15}
\expandafter\gdef\csname val@s02:SPSA: runs reaching a 50 percent reduction of 18\endcsname{9}\expandafter\gdef\csname valraw@s02:SPSA: runs reaching a 50 percent reduction of 18\endcsname{9}
\expandafter\gdef\csname val@s02:SPSA: median updates to a 50 percent reduction, successful runs\endcsname{11.0}\expandafter\gdef\csname valraw@s02:SPSA: median updates to a 50 percent reduction, successful runs\endcsname{11.0}
\expandafter\gdef\csname val@s02:SPSA: mean updates to a 50 percent reduction, capped at the window\endcsname{708.9}\expandafter\gdef\csname valraw@s02:SPSA: mean updates to a 50 percent reduction, capped at the window\endcsname{708.9}
\expandafter\gdef\csname val@s02:CMA-ES: runs reaching a 10 percent reduction of 18\endcsname{17}\expandafter\gdef\csname valraw@s02:CMA-ES: runs reaching a 10 percent reduction of 18\endcsname{17}
\expandafter\gdef\csname val@s02:CMA-ES: runs reaching a 50 percent reduction of 18\endcsname{13}\expandafter\gdef\csname valraw@s02:CMA-ES: runs reaching a 50 percent reduction of 18\endcsname{13}
\expandafter\gdef\csname val@s02:CMA-ES: median updates to a 50 percent reduction, successful runs\endcsname{53.0}\expandafter\gdef\csname valraw@s02:CMA-ES: median updates to a 50 percent reduction, successful runs\endcsname{53.0}
\expandafter\gdef\csname val@s02:CMA-ES: mean updates to a 50 percent reduction, capped at the window\endcsname{452.6}\expandafter\gdef\csname valraw@s02:CMA-ES: mean updates to a 50 percent reduction, capped at the window\endcsname{452.6}
\expandafter\gdef\csname val@s02:Local random: runs reaching a 10 percent reduction of 18\endcsname{17}\expandafter\gdef\csname valraw@s02:Local random: runs reaching a 10 percent reduction of 18\endcsname{17}
\expandafter\gdef\csname val@s02:Local random: runs reaching a 50 percent reduction of 18\endcsname{13}\expandafter\gdef\csname valraw@s02:Local random: runs reaching a 50 percent reduction of 18\endcsname{13}
\expandafter\gdef\csname val@s02:Local random: median updates to a 50 percent reduction, successful runs\endcsname{34.0}\expandafter\gdef\csname valraw@s02:Local random: median updates to a 50 percent reduction, successful runs\endcsname{34.0}
\expandafter\gdef\csname val@s02:Local random: mean updates to a 50 percent reduction, capped at the window\endcsname{423.3}\expandafter\gdef\csname valraw@s02:Local random: mean updates to a 50 percent reduction, capped at the window\endcsname{423.3}
\expandafter\gdef\csname val@s02:TuRBO-1: runs reaching a 10 percent reduction of 18\endcsname{18}\expandafter\gdef\csname valraw@s02:TuRBO-1: runs reaching a 10 percent reduction of 18\endcsname{18}
\expandafter\gdef\csname val@s02:TuRBO-1: runs reaching a 50 percent reduction of 18\endcsname{13}\expandafter\gdef\csname valraw@s02:TuRBO-1: runs reaching a 50 percent reduction of 18\endcsname{13}
\expandafter\gdef\csname val@s02:TuRBO-1: median updates to a 50 percent reduction, successful runs\endcsname{97.0}\expandafter\gdef\csname valraw@s02:TuRBO-1: median updates to a 50 percent reduction, successful runs\endcsname{97.0}
\expandafter\gdef\csname val@s02:TuRBO-1: mean updates to a 50 percent reduction, capped at the window\endcsname{465.5}\expandafter\gdef\csname valraw@s02:TuRBO-1: mean updates to a 50 percent reduction, capped at the window\endcsname{465.5}
\expandafter\gdef\csname val@s02:Adam: runs reaching a 10 percent reduction of 18\endcsname{17}\expandafter\gdef\csname valraw@s02:Adam: runs reaching a 10 percent reduction of 18\endcsname{17}
\expandafter\gdef\csname val@s02:Adam: runs reaching a 50 percent reduction of 18\endcsname{15}\expandafter\gdef\csname valraw@s02:Adam: runs reaching a 50 percent reduction of 18\endcsname{15}
\expandafter\gdef\csname val@s02:Adam: median updates to a 50 percent reduction, successful runs\endcsname{19.0}\expandafter\gdef\csname valraw@s02:Adam: median updates to a 50 percent reduction, successful runs\endcsname{19.0}
\expandafter\gdef\csname val@s02:Adam: mean updates to a 50 percent reduction, capped at the window\endcsname{312.6}\expandafter\gdef\csname valraw@s02:Adam: mean updates to a 50 percent reduction, capped at the window\endcsname{312.6}
\expandafter\gdef\csname val@s02:L-BFGS: runs reaching a 10 percent reduction of 18\endcsname{18}\expandafter\gdef\csname valraw@s02:L-BFGS: runs reaching a 10 percent reduction of 18\endcsname{18}
\expandafter\gdef\csname val@s02:L-BFGS: runs reaching a 50 percent reduction of 18\endcsname{16}\expandafter\gdef\csname valraw@s02:L-BFGS: runs reaching a 50 percent reduction of 18\endcsname{16}
\expandafter\gdef\csname val@s02:L-BFGS: median updates to a 50 percent reduction, successful runs\endcsname{5.0}\expandafter\gdef\csname valraw@s02:L-BFGS: median updates to a 50 percent reduction, successful runs\endcsname{5.0}
\expandafter\gdef\csname val@s02:L-BFGS: mean updates to a 50 percent reduction, capped at the window\endcsname{194.9}\expandafter\gdef\csname valraw@s02:L-BFGS: mean updates to a 50 percent reduction, capped at the window\endcsname{194.9}
\expandafter\gdef\csname val@s02:Ledger: mean incumbent reduction per update, updates 1-50 points of L1\endcsname{1.032}\expandafter\gdef\csname valraw@s02:Ledger: mean incumbent reduction per update, updates 1-50 points of L1\endcsname{1.032}
\expandafter\gdef\csname val@s02:Ledger: mean incumbent reduction per update, updates after the 200th\endcsname{0.009}\expandafter\gdef\csname valraw@s02:Ledger: mean incumbent reduction per update, updates after the 200th\endcsname{0.009}
\expandafter\gdef\csname val@s02:reply records in the 36 windows\endcsname{50,694}\expandafter\gdef\csname valraw@s02:reply records in the 36 windows\endcsname{50694}
\expandafter\gdef\csname val@s02:valid replies\endcsname{50,400}\expandafter\gdef\csname valraw@s02:valid replies\endcsname{50400}
\expandafter\gdef\csname val@s02:invalid replies\endcsname{294}\expandafter\gdef\csname valraw@s02:invalid replies\endcsname{294}
\expandafter\gdef\csname val@s02:invalid replies of kind length\endcsname{276}\expandafter\gdef\csname valraw@s02:invalid replies of kind length\endcsname{276}
\expandafter\gdef\csname val@s02:invalid replies of kind shape\endcsname{10}\expandafter\gdef\csname valraw@s02:invalid replies of kind shape\endcsname{10}
\expandafter\gdef\csname val@s02:invalid replies of kind json\endcsname{7}\expandafter\gdef\csname valraw@s02:invalid replies of kind json\endcsname{7}
\expandafter\gdef\csname val@s02:invalid replies of kind type\endcsname{1}\expandafter\gdef\csname valraw@s02:invalid replies of kind type\endcsname{1}
\expandafter\gdef\csname val@s02:invalid replies of any other kind\endcsname{0}\expandafter\gdef\csname valraw@s02:invalid replies of any other kind\endcsname{0}
\expandafter\gdef\csname val@s02:Ledger: invalid replies\endcsname{0.64}\expandafter\gdef\csname valraw@s02:Ledger: invalid replies\endcsname{0.64}
\expandafter\gdef\csname val@s02:Ledger+5: invalid replies\endcsname{0.52}\expandafter\gdef\csname valraw@s02:Ledger+5: invalid replies\endcsname{0.52}
\expandafter\gdef\csname val@s02:Ledger: input tokens per valid update\endcsname{176,466.32}\expandafter\gdef\csname valraw@s02:Ledger: input tokens per valid update\endcsname{176466.32}
\expandafter\gdef\csname val@s02:Ledger: output tokens per valid update\endcsname{9,431.30}\expandafter\gdef\csname valraw@s02:Ledger: output tokens per valid update\endcsname{9431.30}
\expandafter\gdef\csname val@s02:Ledger: total tokens per valid update\endcsname{185,897.62}\expandafter\gdef\csname valraw@s02:Ledger: total tokens per valid update\endcsname{185897.62}
\expandafter\gdef\csname val@s02:Ledger+5: input tokens per valid update\endcsname{174,755.75}\expandafter\gdef\csname valraw@s02:Ledger+5: input tokens per valid update\endcsname{174755.75}
\expandafter\gdef\csname val@s02:Ledger+5: output tokens per valid update\endcsname{6,290.97}\expandafter\gdef\csname valraw@s02:Ledger+5: output tokens per valid update\endcsname{6290.97}
\expandafter\gdef\csname val@s02:Ledger+5: total tokens per valid update\endcsname{181,046.71}\expandafter\gdef\csname valraw@s02:Ledger+5: total tokens per valid update\endcsname{181046.71}
\expandafter\gdef\csname val@s02:combined: input tokens per valid update\endcsname{175,611.04}\expandafter\gdef\csname valraw@s02:combined: input tokens per valid update\endcsname{175611.04}
\expandafter\gdef\csname val@s02:combined: output tokens per valid update\endcsname{7,861.13}\expandafter\gdef\csname valraw@s02:combined: output tokens per valid update\endcsname{7861.13}
\expandafter\gdef\csname val@s02:combined: total tokens per valid update\endcsname{183,472.17}\expandafter\gdef\csname valraw@s02:combined: total tokens per valid update\endcsname{183472.17}
\expandafter\gdef\csname val@s02:total tokens of all valid updates, in billions\endcsname{9.2}\expandafter\gdef\csname valraw@s02:total tokens of all valid updates, in billions\endcsname{9.2}
\expandafter\gdef\csname val@s02:combined: total tokens per valid update, in thousands\endcsname{183}\expandafter\gdef\csname valraw@s02:combined: total tokens per valid update, in thousands\endcsname{183}
\expandafter\gdef\csname val@s02:combined: input tokens per valid update, in thousands\endcsname{176}\expandafter\gdef\csname valraw@s02:combined: input tokens per valid update, in thousands\endcsname{176}
\expandafter\gdef\csname val@s02:combined: output tokens per valid update, in thousands\endcsname{7.9}\expandafter\gdef\csname valraw@s02:combined: output tokens per valid update, in thousands\endcsname{7.9}
\expandafter\gdef\csname val@s02:Ledger: mean of per-trajectory median reply length tokens\endcsname{6,612}\expandafter\gdef\csname valraw@s02:Ledger: mean of per-trajectory median reply length tokens\endcsname{6612}
\expandafter\gdef\csname val@s02:Ledger+5: mean of per-trajectory median reply length tokens\endcsname{3,407}\expandafter\gdef\csname valraw@s02:Ledger+5: mean of per-trajectory median reply length tokens\endcsname{3407}
\expandafter\gdef\csname val@s02:shared first replies: mean input tokens\endcsname{1,151}\expandafter\gdef\csname valraw@s02:shared first replies: mean input tokens\endcsname{1151}
\expandafter\gdef\csname val@s02:shared first replies: mean output tokens\endcsname{10,791}\expandafter\gdef\csname valraw@s02:shared first replies: mean output tokens\endcsname{10791}
\expandafter\gdef\csname val@s02:Ledger: mean tokens of a 50-update prefix, in thousands\endcsname{838}\expandafter\gdef\csname valraw@s02:Ledger: mean tokens of a 50-update prefix, in thousands\endcsname{838}
\expandafter\gdef\csname val@s02:that prefix as a share of full-run usage\endcsname{0.32}\expandafter\gdef\csname valraw@s02:that prefix as a share of full-run usage\endcsname{0.32}
\expandafter\gdef\csname val@s02:Ledger: mean tokens per update, updates 1-50\endcsname{16,767}\expandafter\gdef\csname valraw@s02:Ledger: mean tokens per update, updates 1-50\endcsname{16767}
\expandafter\gdef\csname val@s02:Ledger: mean tokens per update, updates after the 200th\endcsname{211,389}\expandafter\gdef\csname valraw@s02:Ledger: mean tokens per update, updates after the 200th\endcsname{211389}
\expandafter\gdef\csname val@s02:Ledger at Q=51: paired comparisons won with the derivative-free methods other than BOBYQA and TuRBO-1 of 126\endcsname{104}\expandafter\gdef\csname valraw@s02:Ledger at Q=51: paired comparisons won with the derivative-free methods other than BOBYQA and TuRBO-1 of 126\endcsname{104}
\expandafter\gdef\csname val@s02:Ledger+5 at Q=51: paired comparisons won with the derivative-free methods other than BOBYQA and TuRBO-1 of 126\endcsname{112}\expandafter\gdef\csname valraw@s02:Ledger+5 at Q=51: paired comparisons won with the derivative-free methods other than BOBYQA and TuRBO-1 of 126\endcsname{112}
\expandafter\gdef\csname val@s03:A, Ledger minus BOBYQA: mean difference\endcsname{+0.0227}\expandafter\gdef\csname valraw@s03:A, Ledger minus BOBYQA: mean difference\endcsname{+0.0227}
\expandafter\gdef\csname val@s03:A, Ledger minus BOBYQA: interval, lower\endcsname{+0.0158}\expandafter\gdef\csname valraw@s03:A, Ledger minus BOBYQA: interval, lower\endcsname{+0.0158}
\expandafter\gdef\csname val@s03:A, Ledger minus BOBYQA: interval, upper\endcsname{+0.0300}\expandafter\gdef\csname valraw@s03:A, Ledger minus BOBYQA: interval, upper\endcsname{+0.0300}
\expandafter\gdef\csname val@s03:A, Ledger minus BOBYQA: LLM wins of 6\endcsname{0}\expandafter\gdef\csname valraw@s03:A, Ledger minus BOBYQA: LLM wins of 6\endcsname{0}
\expandafter\gdef\csname val@s03:A, Ledger minus BOBYQA: exact p in 64ths\endcsname{2}\expandafter\gdef\csname valraw@s03:A, Ledger minus BOBYQA: exact p in 64ths\endcsname{2}
\expandafter\gdef\csname val@s03:A, Ledger minus Cyclic quadratic: mean difference\endcsname{+0.0120}\expandafter\gdef\csname valraw@s03:A, Ledger minus Cyclic quadratic: mean difference\endcsname{+0.0120}
\expandafter\gdef\csname val@s03:A, Ledger minus Cyclic quadratic: interval, lower\endcsname{+0.0046}\expandafter\gdef\csname valraw@s03:A, Ledger minus Cyclic quadratic: interval, lower\endcsname{+0.0046}
\expandafter\gdef\csname val@s03:A, Ledger minus Cyclic quadratic: interval, upper\endcsname{+0.0201}\expandafter\gdef\csname valraw@s03:A, Ledger minus Cyclic quadratic: interval, upper\endcsname{+0.0201}
\expandafter\gdef\csname val@s03:A, Ledger minus Cyclic quadratic: LLM wins of 6\endcsname{1}\expandafter\gdef\csname valraw@s03:A, Ledger minus Cyclic quadratic: LLM wins of 6\endcsname{1}
\expandafter\gdef\csname val@s03:A, Ledger minus Cyclic quadratic: exact p in 64ths\endcsname{4}\expandafter\gdef\csname valraw@s03:A, Ledger minus Cyclic quadratic: exact p in 64ths\endcsname{4}
\expandafter\gdef\csname val@s03:A, Ledger minus Random quadratic: mean difference\endcsname{+0.0051}\expandafter\gdef\csname valraw@s03:A, Ledger minus Random quadratic: mean difference\endcsname{+0.0051}
\expandafter\gdef\csname val@s03:A, Ledger minus Random quadratic: interval, lower\endcsname{-0.0026}\expandafter\gdef\csname valraw@s03:A, Ledger minus Random quadratic: interval, lower\endcsname{-0.0026}
\expandafter\gdef\csname val@s03:A, Ledger minus Random quadratic: interval, upper\endcsname{+0.0128}\expandafter\gdef\csname valraw@s03:A, Ledger minus Random quadratic: interval, upper\endcsname{+0.0128}
\expandafter\gdef\csname val@s03:A, Ledger minus Random quadratic: LLM wins of 6\endcsname{2}\expandafter\gdef\csname valraw@s03:A, Ledger minus Random quadratic: LLM wins of 6\endcsname{2}
\expandafter\gdef\csname val@s03:A, Ledger minus Random quadratic: exact p in 64ths\endcsname{22}\expandafter\gdef\csname valraw@s03:A, Ledger minus Random quadratic: exact p in 64ths\endcsname{22}
\expandafter\gdef\csname val@s03:A, Ledger minus Coordinate pattern: mean difference\endcsname{+0.0126}\expandafter\gdef\csname valraw@s03:A, Ledger minus Coordinate pattern: mean difference\endcsname{+0.0126}
\expandafter\gdef\csname val@s03:A, Ledger minus Coordinate pattern: interval, lower\endcsname{+0.0071}\expandafter\gdef\csname valraw@s03:A, Ledger minus Coordinate pattern: interval, lower\endcsname{+0.0071}
\expandafter\gdef\csname val@s03:A, Ledger minus Coordinate pattern: interval, upper\endcsname{+0.0209}\expandafter\gdef\csname valraw@s03:A, Ledger minus Coordinate pattern: interval, upper\endcsname{+0.0209}
\expandafter\gdef\csname val@s03:A, Ledger minus Coordinate pattern: LLM wins of 6\endcsname{0}\expandafter\gdef\csname valraw@s03:A, Ledger minus Coordinate pattern: LLM wins of 6\endcsname{0}
\expandafter\gdef\csname val@s03:A, Ledger minus Coordinate pattern: exact p in 64ths\endcsname{2}\expandafter\gdef\csname valraw@s03:A, Ledger minus Coordinate pattern: exact p in 64ths\endcsname{2}
\expandafter\gdef\csname val@s03:A, Ledger minus NES: mean difference\endcsname{-0.0858}\expandafter\gdef\csname valraw@s03:A, Ledger minus NES: mean difference\endcsname{-0.0858}
\expandafter\gdef\csname val@s03:A, Ledger minus NES: interval, lower\endcsname{-0.1006}\expandafter\gdef\csname valraw@s03:A, Ledger minus NES: interval, lower\endcsname{-0.1006}
\expandafter\gdef\csname val@s03:A, Ledger minus NES: interval, upper\endcsname{-0.0710}\expandafter\gdef\csname valraw@s03:A, Ledger minus NES: interval, upper\endcsname{-0.0710}
\expandafter\gdef\csname val@s03:A, Ledger minus NES: LLM wins of 6\endcsname{6}\expandafter\gdef\csname valraw@s03:A, Ledger minus NES: LLM wins of 6\endcsname{6}
\expandafter\gdef\csname val@s03:A, Ledger minus NES: exact p in 64ths\endcsname{2}\expandafter\gdef\csname valraw@s03:A, Ledger minus NES: exact p in 64ths\endcsname{2}
\expandafter\gdef\csname val@s03:A, Ledger minus SPSA: mean difference\endcsname{-0.6055}\expandafter\gdef\csname valraw@s03:A, Ledger minus SPSA: mean difference\endcsname{-0.6055}
\expandafter\gdef\csname val@s03:A, Ledger minus SPSA: interval, lower\endcsname{-0.7010}\expandafter\gdef\csname valraw@s03:A, Ledger minus SPSA: interval, lower\endcsname{-0.7010}
\expandafter\gdef\csname val@s03:A, Ledger minus SPSA: interval, upper\endcsname{-0.5302}\expandafter\gdef\csname valraw@s03:A, Ledger minus SPSA: interval, upper\endcsname{-0.5302}
\expandafter\gdef\csname val@s03:A, Ledger minus SPSA: LLM wins of 6\endcsname{6}\expandafter\gdef\csname valraw@s03:A, Ledger minus SPSA: LLM wins of 6\endcsname{6}
\expandafter\gdef\csname val@s03:A, Ledger minus SPSA: exact p in 64ths\endcsname{2}\expandafter\gdef\csname valraw@s03:A, Ledger minus SPSA: exact p in 64ths\endcsname{2}
\expandafter\gdef\csname val@s03:A, Ledger minus CMA-ES: mean difference\endcsname{-0.0049}\expandafter\gdef\csname valraw@s03:A, Ledger minus CMA-ES: mean difference\endcsname{-0.0049}
\expandafter\gdef\csname val@s03:A, Ledger minus CMA-ES: interval, lower\endcsname{-0.0192}\expandafter\gdef\csname valraw@s03:A, Ledger minus CMA-ES: interval, lower\endcsname{-0.0192}
\expandafter\gdef\csname val@s03:A, Ledger minus CMA-ES: interval, upper\endcsname{+0.0098}\expandafter\gdef\csname valraw@s03:A, Ledger minus CMA-ES: interval, upper\endcsname{+0.0098}
\expandafter\gdef\csname val@s03:A, Ledger minus CMA-ES: LLM wins of 6\endcsname{4}\expandafter\gdef\csname valraw@s03:A, Ledger minus CMA-ES: LLM wins of 6\endcsname{4}
\expandafter\gdef\csname val@s03:A, Ledger minus CMA-ES: exact p in 64ths\endcsname{36}\expandafter\gdef\csname valraw@s03:A, Ledger minus CMA-ES: exact p in 64ths\endcsname{36}
\expandafter\gdef\csname val@s03:A, Ledger minus Local random: mean difference\endcsname{+0.0048}\expandafter\gdef\csname valraw@s03:A, Ledger minus Local random: mean difference\endcsname{+0.0048}
\expandafter\gdef\csname val@s03:A, Ledger minus Local random: interval, lower\endcsname{-0.0013}\expandafter\gdef\csname valraw@s03:A, Ledger minus Local random: interval, lower\endcsname{-0.0013}
\expandafter\gdef\csname val@s03:A, Ledger minus Local random: interval, upper\endcsname{+0.0139}\expandafter\gdef\csname valraw@s03:A, Ledger minus Local random: interval, upper\endcsname{+0.0139}
\expandafter\gdef\csname val@s03:A, Ledger minus Local random: LLM wins of 6\endcsname{2}\expandafter\gdef\csname valraw@s03:A, Ledger minus Local random: LLM wins of 6\endcsname{2}
\expandafter\gdef\csname val@s03:A, Ledger minus Local random: exact p in 64ths\endcsname{22}\expandafter\gdef\csname valraw@s03:A, Ledger minus Local random: exact p in 64ths\endcsname{22}
\expandafter\gdef\csname val@s03:A, Ledger minus TuRBO-1: mean difference\endcsname{-0.0019}\expandafter\gdef\csname valraw@s03:A, Ledger minus TuRBO-1: mean difference\endcsname{-0.0019}
\expandafter\gdef\csname val@s03:A, Ledger minus TuRBO-1: interval, lower\endcsname{-0.0235}\expandafter\gdef\csname valraw@s03:A, Ledger minus TuRBO-1: interval, lower\endcsname{-0.0235}
\expandafter\gdef\csname val@s03:A, Ledger minus TuRBO-1: interval, upper\endcsname{+0.0146}\expandafter\gdef\csname valraw@s03:A, Ledger minus TuRBO-1: interval, upper\endcsname{+0.0146}
\expandafter\gdef\csname val@s03:A, Ledger minus TuRBO-1: LLM wins of 6\endcsname{3}\expandafter\gdef\csname valraw@s03:A, Ledger minus TuRBO-1: LLM wins of 6\endcsname{3}
\expandafter\gdef\csname val@s03:A, Ledger minus TuRBO-1: exact p in 64ths\endcsname{58}\expandafter\gdef\csname valraw@s03:A, Ledger minus TuRBO-1: exact p in 64ths\endcsname{58}
\expandafter\gdef\csname val@s03:A, Ledger minus Adam: mean difference\endcsname{+0.0228}\expandafter\gdef\csname valraw@s03:A, Ledger minus Adam: mean difference\endcsname{+0.0228}
\expandafter\gdef\csname val@s03:A, Ledger minus Adam: interval, lower\endcsname{+0.0163}\expandafter\gdef\csname valraw@s03:A, Ledger minus Adam: interval, lower\endcsname{+0.0163}
\expandafter\gdef\csname val@s03:A, Ledger minus Adam: interval, upper\endcsname{+0.0301}\expandafter\gdef\csname valraw@s03:A, Ledger minus Adam: interval, upper\endcsname{+0.0301}
\expandafter\gdef\csname val@s03:A, Ledger minus Adam: LLM wins of 6\endcsname{0}\expandafter\gdef\csname valraw@s03:A, Ledger minus Adam: LLM wins of 6\endcsname{0}
\expandafter\gdef\csname val@s03:A, Ledger minus Adam: exact p in 64ths\endcsname{2}\expandafter\gdef\csname valraw@s03:A, Ledger minus Adam: exact p in 64ths\endcsname{2}
\expandafter\gdef\csname val@s03:A, Ledger minus L-BFGS: mean difference\endcsname{+0.0187}\expandafter\gdef\csname valraw@s03:A, Ledger minus L-BFGS: mean difference\endcsname{+0.0187}
\expandafter\gdef\csname val@s03:A, Ledger minus L-BFGS: interval, lower\endcsname{+0.0128}\expandafter\gdef\csname valraw@s03:A, Ledger minus L-BFGS: interval, lower\endcsname{+0.0128}
\expandafter\gdef\csname val@s03:A, Ledger minus L-BFGS: interval, upper\endcsname{+0.0269}\expandafter\gdef\csname valraw@s03:A, Ledger minus L-BFGS: interval, upper\endcsname{+0.0269}
\expandafter\gdef\csname val@s03:A, Ledger minus L-BFGS: LLM wins of 6\endcsname{0}\expandafter\gdef\csname valraw@s03:A, Ledger minus L-BFGS: LLM wins of 6\endcsname{0}
\expandafter\gdef\csname val@s03:A, Ledger minus L-BFGS: exact p in 64ths\endcsname{2}\expandafter\gdef\csname valraw@s03:A, Ledger minus L-BFGS: exact p in 64ths\endcsname{2}
\expandafter\gdef\csname val@s03:A, Ledger+5 minus BOBYQA: mean difference\endcsname{+0.0276}\expandafter\gdef\csname valraw@s03:A, Ledger+5 minus BOBYQA: mean difference\endcsname{+0.0276}
\expandafter\gdef\csname val@s03:A, Ledger+5 minus BOBYQA: interval, lower\endcsname{+0.0176}\expandafter\gdef\csname valraw@s03:A, Ledger+5 minus BOBYQA: interval, lower\endcsname{+0.0176}
\expandafter\gdef\csname val@s03:A, Ledger+5 minus BOBYQA: interval, upper\endcsname{+0.0397}\expandafter\gdef\csname valraw@s03:A, Ledger+5 minus BOBYQA: interval, upper\endcsname{+0.0397}
\expandafter\gdef\csname val@s03:A, Ledger+5 minus BOBYQA: LLM wins of 6\endcsname{0}\expandafter\gdef\csname valraw@s03:A, Ledger+5 minus BOBYQA: LLM wins of 6\endcsname{0}
\expandafter\gdef\csname val@s03:A, Ledger+5 minus BOBYQA: exact p in 64ths\endcsname{2}\expandafter\gdef\csname valraw@s03:A, Ledger+5 minus BOBYQA: exact p in 64ths\endcsname{2}
\expandafter\gdef\csname val@s03:A, Ledger+5 minus Cyclic quadratic: mean difference\endcsname{+0.0169}\expandafter\gdef\csname valraw@s03:A, Ledger+5 minus Cyclic quadratic: mean difference\endcsname{+0.0169}
\expandafter\gdef\csname val@s03:A, Ledger+5 minus Cyclic quadratic: interval, lower\endcsname{+0.0041}\expandafter\gdef\csname valraw@s03:A, Ledger+5 minus Cyclic quadratic: interval, lower\endcsname{+0.0041}
\expandafter\gdef\csname val@s03:A, Ledger+5 minus Cyclic quadratic: interval, upper\endcsname{+0.0296}\expandafter\gdef\csname valraw@s03:A, Ledger+5 minus Cyclic quadratic: interval, upper\endcsname{+0.0296}
\expandafter\gdef\csname val@s03:A, Ledger+5 minus Cyclic quadratic: LLM wins of 6\endcsname{2}\expandafter\gdef\csname valraw@s03:A, Ledger+5 minus Cyclic quadratic: LLM wins of 6\endcsname{2}
\expandafter\gdef\csname val@s03:A, Ledger+5 minus Cyclic quadratic: exact p in 64ths\endcsname{8}\expandafter\gdef\csname valraw@s03:A, Ledger+5 minus Cyclic quadratic: exact p in 64ths\endcsname{8}
\expandafter\gdef\csname val@s03:A, Ledger+5 minus Random quadratic: mean difference\endcsname{+0.0099}\expandafter\gdef\csname valraw@s03:A, Ledger+5 minus Random quadratic: mean difference\endcsname{+0.0099}
\expandafter\gdef\csname val@s03:A, Ledger+5 minus Random quadratic: interval, lower\endcsname{+0.0014}\expandafter\gdef\csname valraw@s03:A, Ledger+5 minus Random quadratic: interval, lower\endcsname{+0.0014}
\expandafter\gdef\csname val@s03:A, Ledger+5 minus Random quadratic: interval, upper\endcsname{+0.0193}\expandafter\gdef\csname valraw@s03:A, Ledger+5 minus Random quadratic: interval, upper\endcsname{+0.0193}
\expandafter\gdef\csname val@s03:A, Ledger+5 minus Random quadratic: LLM wins of 6\endcsname{1}\expandafter\gdef\csname valraw@s03:A, Ledger+5 minus Random quadratic: LLM wins of 6\endcsname{1}
\expandafter\gdef\csname val@s03:A, Ledger+5 minus Random quadratic: exact p in 64ths\endcsname{6}\expandafter\gdef\csname valraw@s03:A, Ledger+5 minus Random quadratic: exact p in 64ths\endcsname{6}
\expandafter\gdef\csname val@s03:A, Ledger+5 minus Coordinate pattern: mean difference\endcsname{+0.0174}\expandafter\gdef\csname valraw@s03:A, Ledger+5 minus Coordinate pattern: mean difference\endcsname{+0.0174}
\expandafter\gdef\csname val@s03:A, Ledger+5 minus Coordinate pattern: interval, lower\endcsname{+0.0064}\expandafter\gdef\csname valraw@s03:A, Ledger+5 minus Coordinate pattern: interval, lower\endcsname{+0.0064}
\expandafter\gdef\csname val@s03:A, Ledger+5 minus Coordinate pattern: interval, upper\endcsname{+0.0287}\expandafter\gdef\csname valraw@s03:A, Ledger+5 minus Coordinate pattern: interval, upper\endcsname{+0.0287}
\expandafter\gdef\csname val@s03:A, Ledger+5 minus Coordinate pattern: LLM wins of 6\endcsname{1}\expandafter\gdef\csname valraw@s03:A, Ledger+5 minus Coordinate pattern: LLM wins of 6\endcsname{1}
\expandafter\gdef\csname val@s03:A, Ledger+5 minus Coordinate pattern: exact p in 64ths\endcsname{4}\expandafter\gdef\csname valraw@s03:A, Ledger+5 minus Coordinate pattern: exact p in 64ths\endcsname{4}
\expandafter\gdef\csname val@s03:A, Ledger+5 minus NES: mean difference\endcsname{-0.0809}\expandafter\gdef\csname valraw@s03:A, Ledger+5 minus NES: mean difference\endcsname{-0.0809}
\expandafter\gdef\csname val@s03:A, Ledger+5 minus NES: interval, lower\endcsname{-0.0918}\expandafter\gdef\csname valraw@s03:A, Ledger+5 minus NES: interval, lower\endcsname{-0.0918}
\expandafter\gdef\csname val@s03:A, Ledger+5 minus NES: interval, upper\endcsname{-0.0710}\expandafter\gdef\csname valraw@s03:A, Ledger+5 minus NES: interval, upper\endcsname{-0.0710}
\expandafter\gdef\csname val@s03:A, Ledger+5 minus NES: LLM wins of 6\endcsname{6}\expandafter\gdef\csname valraw@s03:A, Ledger+5 minus NES: LLM wins of 6\endcsname{6}
\expandafter\gdef\csname val@s03:A, Ledger+5 minus NES: exact p in 64ths\endcsname{2}\expandafter\gdef\csname valraw@s03:A, Ledger+5 minus NES: exact p in 64ths\endcsname{2}
\expandafter\gdef\csname val@s03:A, Ledger+5 minus SPSA: mean difference\endcsname{-0.6006}\expandafter\gdef\csname valraw@s03:A, Ledger+5 minus SPSA: mean difference\endcsname{-0.6006}
\expandafter\gdef\csname val@s03:A, Ledger+5 minus SPSA: interval, lower\endcsname{-0.6881}\expandafter\gdef\csname valraw@s03:A, Ledger+5 minus SPSA: interval, lower\endcsname{-0.6881}
\expandafter\gdef\csname val@s03:A, Ledger+5 minus SPSA: interval, upper\endcsname{-0.5284}\expandafter\gdef\csname valraw@s03:A, Ledger+5 minus SPSA: interval, upper\endcsname{-0.5284}
\expandafter\gdef\csname val@s03:A, Ledger+5 minus SPSA: LLM wins of 6\endcsname{6}\expandafter\gdef\csname valraw@s03:A, Ledger+5 minus SPSA: LLM wins of 6\endcsname{6}
\expandafter\gdef\csname val@s03:A, Ledger+5 minus SPSA: exact p in 64ths\endcsname{2}\expandafter\gdef\csname valraw@s03:A, Ledger+5 minus SPSA: exact p in 64ths\endcsname{2}
\expandafter\gdef\csname val@s03:A, Ledger+5 minus CMA-ES: mean difference\endcsname{-0.0000}\expandafter\gdef\csname valraw@s03:A, Ledger+5 minus CMA-ES: mean difference\endcsname{-0.0000}
\expandafter\gdef\csname val@s03:A, Ledger+5 minus CMA-ES: interval, lower\endcsname{-0.0122}\expandafter\gdef\csname valraw@s03:A, Ledger+5 minus CMA-ES: interval, lower\endcsname{-0.0122}
\expandafter\gdef\csname val@s03:A, Ledger+5 minus CMA-ES: interval, upper\endcsname{+0.0136}\expandafter\gdef\csname valraw@s03:A, Ledger+5 minus CMA-ES: interval, upper\endcsname{+0.0136}
\expandafter\gdef\csname val@s03:A, Ledger+5 minus CMA-ES: LLM wins of 6\endcsname{3}\expandafter\gdef\csname valraw@s03:A, Ledger+5 minus CMA-ES: LLM wins of 6\endcsname{3}
\expandafter\gdef\csname val@s03:A, Ledger+5 minus CMA-ES: exact p in 64ths\endcsname{64}\expandafter\gdef\csname valraw@s03:A, Ledger+5 minus CMA-ES: exact p in 64ths\endcsname{64}
\expandafter\gdef\csname val@s03:A, Ledger+5 minus Local random: mean difference\endcsname{+0.0097}\expandafter\gdef\csname valraw@s03:A, Ledger+5 minus Local random: mean difference\endcsname{+0.0097}
\expandafter\gdef\csname val@s03:A, Ledger+5 minus Local random: interval, lower\endcsname{+0.0006}\expandafter\gdef\csname valraw@s03:A, Ledger+5 minus Local random: interval, lower\endcsname{+0.0006}
\expandafter\gdef\csname val@s03:A, Ledger+5 minus Local random: interval, upper\endcsname{+0.0192}\expandafter\gdef\csname valraw@s03:A, Ledger+5 minus Local random: interval, upper\endcsname{+0.0192}
\expandafter\gdef\csname val@s03:A, Ledger+5 minus Local random: LLM wins of 6\endcsname{1}\expandafter\gdef\csname valraw@s03:A, Ledger+5 minus Local random: LLM wins of 6\endcsname{1}
\expandafter\gdef\csname val@s03:A, Ledger+5 minus Local random: exact p in 64ths\endcsname{10}\expandafter\gdef\csname valraw@s03:A, Ledger+5 minus Local random: exact p in 64ths\endcsname{10}
\expandafter\gdef\csname val@s03:A, Ledger+5 minus TuRBO-1: mean difference\endcsname{+0.0030}\expandafter\gdef\csname valraw@s03:A, Ledger+5 minus TuRBO-1: mean difference\endcsname{+0.0030}
\expandafter\gdef\csname val@s03:A, Ledger+5 minus TuRBO-1: interval, lower\endcsname{-0.0238}\expandafter\gdef\csname valraw@s03:A, Ledger+5 minus TuRBO-1: interval, lower\endcsname{-0.0238}
\expandafter\gdef\csname val@s03:A, Ledger+5 minus TuRBO-1: interval, upper\endcsname{+0.0215}\expandafter\gdef\csname valraw@s03:A, Ledger+5 minus TuRBO-1: interval, upper\endcsname{+0.0215}
\expandafter\gdef\csname val@s03:A, Ledger+5 minus TuRBO-1: LLM wins of 6\endcsname{2}\expandafter\gdef\csname valraw@s03:A, Ledger+5 minus TuRBO-1: LLM wins of 6\endcsname{2}
\expandafter\gdef\csname val@s03:A, Ledger+5 minus TuRBO-1: exact p in 64ths\endcsname{52}\expandafter\gdef\csname valraw@s03:A, Ledger+5 minus TuRBO-1: exact p in 64ths\endcsname{52}
\expandafter\gdef\csname val@s03:A, Ledger+5 minus Adam: mean difference\endcsname{+0.0277}\expandafter\gdef\csname valraw@s03:A, Ledger+5 minus Adam: mean difference\endcsname{+0.0277}
\expandafter\gdef\csname val@s03:A, Ledger+5 minus Adam: interval, lower\endcsname{+0.0142}\expandafter\gdef\csname valraw@s03:A, Ledger+5 minus Adam: interval, lower\endcsname{+0.0142}
\expandafter\gdef\csname val@s03:A, Ledger+5 minus Adam: interval, upper\endcsname{+0.0423}\expandafter\gdef\csname valraw@s03:A, Ledger+5 minus Adam: interval, upper\endcsname{+0.0423}
\expandafter\gdef\csname val@s03:A, Ledger+5 minus Adam: LLM wins of 6\endcsname{0}\expandafter\gdef\csname valraw@s03:A, Ledger+5 minus Adam: LLM wins of 6\endcsname{0}
\expandafter\gdef\csname val@s03:A, Ledger+5 minus Adam: exact p in 64ths\endcsname{2}\expandafter\gdef\csname valraw@s03:A, Ledger+5 minus Adam: exact p in 64ths\endcsname{2}
\expandafter\gdef\csname val@s03:A, Ledger+5 minus L-BFGS: mean difference\endcsname{+0.0236}\expandafter\gdef\csname valraw@s03:A, Ledger+5 minus L-BFGS: mean difference\endcsname{+0.0236}
\expandafter\gdef\csname val@s03:A, Ledger+5 minus L-BFGS: interval, lower\endcsname{+0.0144}\expandafter\gdef\csname valraw@s03:A, Ledger+5 minus L-BFGS: interval, lower\endcsname{+0.0144}
\expandafter\gdef\csname val@s03:A, Ledger+5 minus L-BFGS: interval, upper\endcsname{+0.0338}\expandafter\gdef\csname valraw@s03:A, Ledger+5 minus L-BFGS: interval, upper\endcsname{+0.0338}
\expandafter\gdef\csname val@s03:A, Ledger+5 minus L-BFGS: LLM wins of 6\endcsname{0}\expandafter\gdef\csname valraw@s03:A, Ledger+5 minus L-BFGS: LLM wins of 6\endcsname{0}
\expandafter\gdef\csname val@s03:A, Ledger+5 minus L-BFGS: exact p in 64ths\endcsname{2}\expandafter\gdef\csname valraw@s03:A, Ledger+5 minus L-BFGS: exact p in 64ths\endcsname{2}
\expandafter\gdef\csname val@s03:B, Ledger minus BOBYQA: mean difference\endcsname{+0.1018}\expandafter\gdef\csname valraw@s03:B, Ledger minus BOBYQA: mean difference\endcsname{+0.1018}
\expandafter\gdef\csname val@s03:B, Ledger minus BOBYQA: interval, lower\endcsname{+0.0027}\expandafter\gdef\csname valraw@s03:B, Ledger minus BOBYQA: interval, lower\endcsname{+0.0027}
\expandafter\gdef\csname val@s03:B, Ledger minus BOBYQA: interval, upper\endcsname{+0.2093}\expandafter\gdef\csname valraw@s03:B, Ledger minus BOBYQA: interval, upper\endcsname{+0.2093}
\expandafter\gdef\csname val@s03:B, Ledger minus BOBYQA: LLM wins of 6\endcsname{3}\expandafter\gdef\csname valraw@s03:B, Ledger minus BOBYQA: LLM wins of 6\endcsname{3}
\expandafter\gdef\csname val@s03:B, Ledger minus BOBYQA: exact p in 64ths\endcsname{16}\expandafter\gdef\csname valraw@s03:B, Ledger minus BOBYQA: exact p in 64ths\endcsname{16}
\expandafter\gdef\csname val@s03:B, Ledger minus Cyclic quadratic: mean difference\endcsname{-0.0908}\expandafter\gdef\csname valraw@s03:B, Ledger minus Cyclic quadratic: mean difference\endcsname{-0.0908}
\expandafter\gdef\csname val@s03:B, Ledger minus Cyclic quadratic: interval, lower\endcsname{-0.1285}\expandafter\gdef\csname valraw@s03:B, Ledger minus Cyclic quadratic: interval, lower\endcsname{-0.1285}
\expandafter\gdef\csname val@s03:B, Ledger minus Cyclic quadratic: interval, upper\endcsname{-0.0494}\expandafter\gdef\csname valraw@s03:B, Ledger minus Cyclic quadratic: interval, upper\endcsname{-0.0494}
\expandafter\gdef\csname val@s03:B, Ledger minus Cyclic quadratic: LLM wins of 6\endcsname{6}\expandafter\gdef\csname valraw@s03:B, Ledger minus Cyclic quadratic: LLM wins of 6\endcsname{6}
\expandafter\gdef\csname val@s03:B, Ledger minus Cyclic quadratic: exact p in 64ths\endcsname{2}\expandafter\gdef\csname valraw@s03:B, Ledger minus Cyclic quadratic: exact p in 64ths\endcsname{2}
\expandafter\gdef\csname val@s03:B, Ledger minus Random quadratic: mean difference\endcsname{-0.1042}\expandafter\gdef\csname valraw@s03:B, Ledger minus Random quadratic: mean difference\endcsname{-0.1042}
\expandafter\gdef\csname val@s03:B, Ledger minus Random quadratic: interval, lower\endcsname{-0.1639}\expandafter\gdef\csname valraw@s03:B, Ledger minus Random quadratic: interval, lower\endcsname{-0.1639}
\expandafter\gdef\csname val@s03:B, Ledger minus Random quadratic: interval, upper\endcsname{-0.0447}\expandafter\gdef\csname valraw@s03:B, Ledger minus Random quadratic: interval, upper\endcsname{-0.0447}
\expandafter\gdef\csname val@s03:B, Ledger minus Random quadratic: LLM wins of 6\endcsname{5}\expandafter\gdef\csname valraw@s03:B, Ledger minus Random quadratic: LLM wins of 6\endcsname{5}
\expandafter\gdef\csname val@s03:B, Ledger minus Random quadratic: exact p in 64ths\endcsname{4}\expandafter\gdef\csname valraw@s03:B, Ledger minus Random quadratic: exact p in 64ths\endcsname{4}
\expandafter\gdef\csname val@s03:B, Ledger minus Coordinate pattern: mean difference\endcsname{-0.0985}\expandafter\gdef\csname valraw@s03:B, Ledger minus Coordinate pattern: mean difference\endcsname{-0.0985}
\expandafter\gdef\csname val@s03:B, Ledger minus Coordinate pattern: interval, lower\endcsname{-0.1479}\expandafter\gdef\csname valraw@s03:B, Ledger minus Coordinate pattern: interval, lower\endcsname{-0.1479}
\expandafter\gdef\csname val@s03:B, Ledger minus Coordinate pattern: interval, upper\endcsname{-0.0471}\expandafter\gdef\csname valraw@s03:B, Ledger minus Coordinate pattern: interval, upper\endcsname{-0.0471}
\expandafter\gdef\csname val@s03:B, Ledger minus Coordinate pattern: LLM wins of 6\endcsname{6}\expandafter\gdef\csname valraw@s03:B, Ledger minus Coordinate pattern: LLM wins of 6\endcsname{6}
\expandafter\gdef\csname val@s03:B, Ledger minus Coordinate pattern: exact p in 64ths\endcsname{2}\expandafter\gdef\csname valraw@s03:B, Ledger minus Coordinate pattern: exact p in 64ths\endcsname{2}
\expandafter\gdef\csname val@s03:B, Ledger minus NES: mean difference\endcsname{-0.2222}\expandafter\gdef\csname valraw@s03:B, Ledger minus NES: mean difference\endcsname{-0.2222}
\expandafter\gdef\csname val@s03:B, Ledger minus NES: interval, lower\endcsname{-0.2630}\expandafter\gdef\csname valraw@s03:B, Ledger minus NES: interval, lower\endcsname{-0.2630}
\expandafter\gdef\csname val@s03:B, Ledger minus NES: interval, upper\endcsname{-0.1866}\expandafter\gdef\csname valraw@s03:B, Ledger minus NES: interval, upper\endcsname{-0.1866}
\expandafter\gdef\csname val@s03:B, Ledger minus NES: LLM wins of 6\endcsname{6}\expandafter\gdef\csname valraw@s03:B, Ledger minus NES: LLM wins of 6\endcsname{6}
\expandafter\gdef\csname val@s03:B, Ledger minus NES: exact p in 64ths\endcsname{2}\expandafter\gdef\csname valraw@s03:B, Ledger minus NES: exact p in 64ths\endcsname{2}
\expandafter\gdef\csname val@s03:B, Ledger minus SPSA: mean difference\endcsname{-0.2294}\expandafter\gdef\csname valraw@s03:B, Ledger minus SPSA: mean difference\endcsname{-0.2294}
\expandafter\gdef\csname val@s03:B, Ledger minus SPSA: interval, lower\endcsname{-0.2689}\expandafter\gdef\csname valraw@s03:B, Ledger minus SPSA: interval, lower\endcsname{-0.2689}
\expandafter\gdef\csname val@s03:B, Ledger minus SPSA: interval, upper\endcsname{-0.1978}\expandafter\gdef\csname valraw@s03:B, Ledger minus SPSA: interval, upper\endcsname{-0.1978}
\expandafter\gdef\csname val@s03:B, Ledger minus SPSA: LLM wins of 6\endcsname{6}\expandafter\gdef\csname valraw@s03:B, Ledger minus SPSA: LLM wins of 6\endcsname{6}
\expandafter\gdef\csname val@s03:B, Ledger minus SPSA: exact p in 64ths\endcsname{2}\expandafter\gdef\csname valraw@s03:B, Ledger minus SPSA: exact p in 64ths\endcsname{2}
\expandafter\gdef\csname val@s03:B, Ledger minus CMA-ES: mean difference\endcsname{-0.1066}\expandafter\gdef\csname valraw@s03:B, Ledger minus CMA-ES: mean difference\endcsname{-0.1066}
\expandafter\gdef\csname val@s03:B, Ledger minus CMA-ES: interval, lower\endcsname{-0.1503}\expandafter\gdef\csname valraw@s03:B, Ledger minus CMA-ES: interval, lower\endcsname{-0.1503}
\expandafter\gdef\csname val@s03:B, Ledger minus CMA-ES: interval, upper\endcsname{-0.0662}\expandafter\gdef\csname valraw@s03:B, Ledger minus CMA-ES: interval, upper\endcsname{-0.0662}
\expandafter\gdef\csname val@s03:B, Ledger minus CMA-ES: LLM wins of 6\endcsname{6}\expandafter\gdef\csname valraw@s03:B, Ledger minus CMA-ES: LLM wins of 6\endcsname{6}
\expandafter\gdef\csname val@s03:B, Ledger minus CMA-ES: exact p in 64ths\endcsname{2}\expandafter\gdef\csname valraw@s03:B, Ledger minus CMA-ES: exact p in 64ths\endcsname{2}
\expandafter\gdef\csname val@s03:B, Ledger minus Local random: mean difference\endcsname{-0.1226}\expandafter\gdef\csname valraw@s03:B, Ledger minus Local random: mean difference\endcsname{-0.1226}
\expandafter\gdef\csname val@s03:B, Ledger minus Local random: interval, lower\endcsname{-0.1661}\expandafter\gdef\csname valraw@s03:B, Ledger minus Local random: interval, lower\endcsname{-0.1661}
\expandafter\gdef\csname val@s03:B, Ledger minus Local random: interval, upper\endcsname{-0.0796}\expandafter\gdef\csname valraw@s03:B, Ledger minus Local random: interval, upper\endcsname{-0.0796}
\expandafter\gdef\csname val@s03:B, Ledger minus Local random: LLM wins of 6\endcsname{6}\expandafter\gdef\csname valraw@s03:B, Ledger minus Local random: LLM wins of 6\endcsname{6}
\expandafter\gdef\csname val@s03:B, Ledger minus Local random: exact p in 64ths\endcsname{2}\expandafter\gdef\csname valraw@s03:B, Ledger minus Local random: exact p in 64ths\endcsname{2}
\expandafter\gdef\csname val@s03:B, Ledger minus TuRBO-1: mean difference\endcsname{-0.0643}\expandafter\gdef\csname valraw@s03:B, Ledger minus TuRBO-1: mean difference\endcsname{-0.0643}
\expandafter\gdef\csname val@s03:B, Ledger minus TuRBO-1: interval, lower\endcsname{-0.1194}\expandafter\gdef\csname valraw@s03:B, Ledger minus TuRBO-1: interval, lower\endcsname{-0.1194}
\expandafter\gdef\csname val@s03:B, Ledger minus TuRBO-1: interval, upper\endcsname{-0.0203}\expandafter\gdef\csname valraw@s03:B, Ledger minus TuRBO-1: interval, upper\endcsname{-0.0203}
\expandafter\gdef\csname val@s03:B, Ledger minus TuRBO-1: LLM wins of 6\endcsname{6}\expandafter\gdef\csname valraw@s03:B, Ledger minus TuRBO-1: LLM wins of 6\endcsname{6}
\expandafter\gdef\csname val@s03:B, Ledger minus TuRBO-1: exact p in 64ths\endcsname{2}\expandafter\gdef\csname valraw@s03:B, Ledger minus TuRBO-1: exact p in 64ths\endcsname{2}
\expandafter\gdef\csname val@s03:B, Ledger minus Adam: mean difference\endcsname{-0.0472}\expandafter\gdef\csname valraw@s03:B, Ledger minus Adam: mean difference\endcsname{-0.0472}
\expandafter\gdef\csname val@s03:B, Ledger minus Adam: interval, lower\endcsname{-0.1947}\expandafter\gdef\csname valraw@s03:B, Ledger minus Adam: interval, lower\endcsname{-0.1947}
\expandafter\gdef\csname val@s03:B, Ledger minus Adam: interval, upper\endcsname{+0.1123}\expandafter\gdef\csname valraw@s03:B, Ledger minus Adam: interval, upper\endcsname{+0.1123}
\expandafter\gdef\csname val@s03:B, Ledger minus Adam: LLM wins of 6\endcsname{5}\expandafter\gdef\csname valraw@s03:B, Ledger minus Adam: LLM wins of 6\endcsname{5}
\expandafter\gdef\csname val@s03:B, Ledger minus Adam: exact p in 64ths\endcsname{42}\expandafter\gdef\csname valraw@s03:B, Ledger minus Adam: exact p in 64ths\endcsname{42}
\expandafter\gdef\csname val@s03:B, Ledger minus L-BFGS: mean difference\endcsname{+0.1689}\expandafter\gdef\csname valraw@s03:B, Ledger minus L-BFGS: mean difference\endcsname{+0.1689}
\expandafter\gdef\csname val@s03:B, Ledger minus L-BFGS: interval, lower\endcsname{+0.0319}\expandafter\gdef\csname valraw@s03:B, Ledger minus L-BFGS: interval, lower\endcsname{+0.0319}
\expandafter\gdef\csname val@s03:B, Ledger minus L-BFGS: interval, upper\endcsname{+0.3061}\expandafter\gdef\csname valraw@s03:B, Ledger minus L-BFGS: interval, upper\endcsname{+0.3061}
\expandafter\gdef\csname val@s03:B, Ledger minus L-BFGS: LLM wins of 6\endcsname{2}\expandafter\gdef\csname valraw@s03:B, Ledger minus L-BFGS: LLM wins of 6\endcsname{2}
\expandafter\gdef\csname val@s03:B, Ledger minus L-BFGS: exact p in 64ths\endcsname{8}\expandafter\gdef\csname valraw@s03:B, Ledger minus L-BFGS: exact p in 64ths\endcsname{8}
\expandafter\gdef\csname val@s03:B, Ledger+5 minus BOBYQA: mean difference\endcsname{+0.1499}\expandafter\gdef\csname valraw@s03:B, Ledger+5 minus BOBYQA: mean difference\endcsname{+0.1499}
\expandafter\gdef\csname val@s03:B, Ledger+5 minus BOBYQA: interval, lower\endcsname{+0.0132}\expandafter\gdef\csname valraw@s03:B, Ledger+5 minus BOBYQA: interval, lower\endcsname{+0.0132}
\expandafter\gdef\csname val@s03:B, Ledger+5 minus BOBYQA: interval, upper\endcsname{+0.2973}\expandafter\gdef\csname valraw@s03:B, Ledger+5 minus BOBYQA: interval, upper\endcsname{+0.2973}
\expandafter\gdef\csname val@s03:B, Ledger+5 minus BOBYQA: LLM wins of 6\endcsname{2}\expandafter\gdef\csname valraw@s03:B, Ledger+5 minus BOBYQA: LLM wins of 6\endcsname{2}
\expandafter\gdef\csname val@s03:B, Ledger+5 minus BOBYQA: exact p in 64ths\endcsname{14}\expandafter\gdef\csname valraw@s03:B, Ledger+5 minus BOBYQA: exact p in 64ths\endcsname{14}
\expandafter\gdef\csname val@s03:B, Ledger+5 minus Cyclic quadratic: mean difference\endcsname{-0.0427}\expandafter\gdef\csname valraw@s03:B, Ledger+5 minus Cyclic quadratic: mean difference\endcsname{-0.0427}
\expandafter\gdef\csname val@s03:B, Ledger+5 minus Cyclic quadratic: interval, lower\endcsname{-0.1299}\expandafter\gdef\csname valraw@s03:B, Ledger+5 minus Cyclic quadratic: interval, lower\endcsname{-0.1299}
\expandafter\gdef\csname val@s03:B, Ledger+5 minus Cyclic quadratic: interval, upper\endcsname{+0.0576}\expandafter\gdef\csname valraw@s03:B, Ledger+5 minus Cyclic quadratic: interval, upper\endcsname{+0.0576}
\expandafter\gdef\csname val@s03:B, Ledger+5 minus Cyclic quadratic: LLM wins of 6\endcsname{4}\expandafter\gdef\csname valraw@s03:B, Ledger+5 minus Cyclic quadratic: LLM wins of 6\endcsname{4}
\expandafter\gdef\csname val@s03:B, Ledger+5 minus Cyclic quadratic: exact p in 64ths\endcsname{26}\expandafter\gdef\csname valraw@s03:B, Ledger+5 minus Cyclic quadratic: exact p in 64ths\endcsname{26}
\expandafter\gdef\csname val@s03:B, Ledger+5 minus Random quadratic: mean difference\endcsname{-0.0561}\expandafter\gdef\csname valraw@s03:B, Ledger+5 minus Random quadratic: mean difference\endcsname{-0.0561}
\expandafter\gdef\csname val@s03:B, Ledger+5 minus Random quadratic: interval, lower\endcsname{-0.1327}\expandafter\gdef\csname valraw@s03:B, Ledger+5 minus Random quadratic: interval, lower\endcsname{-0.1327}
\expandafter\gdef\csname val@s03:B, Ledger+5 minus Random quadratic: interval, upper\endcsname{+0.0523}\expandafter\gdef\csname valraw@s03:B, Ledger+5 minus Random quadratic: interval, upper\endcsname{+0.0523}
\expandafter\gdef\csname val@s03:B, Ledger+5 minus Random quadratic: LLM wins of 6\endcsname{5}\expandafter\gdef\csname valraw@s03:B, Ledger+5 minus Random quadratic: LLM wins of 6\endcsname{5}
\expandafter\gdef\csname val@s03:B, Ledger+5 minus Random quadratic: exact p in 64ths\endcsname{20}\expandafter\gdef\csname valraw@s03:B, Ledger+5 minus Random quadratic: exact p in 64ths\endcsname{20}
\expandafter\gdef\csname val@s03:B, Ledger+5 minus Coordinate pattern: mean difference\endcsname{-0.0504}\expandafter\gdef\csname valraw@s03:B, Ledger+5 minus Coordinate pattern: mean difference\endcsname{-0.0504}
\expandafter\gdef\csname val@s03:B, Ledger+5 minus Coordinate pattern: interval, lower\endcsname{-0.1427}\expandafter\gdef\csname valraw@s03:B, Ledger+5 minus Coordinate pattern: interval, lower\endcsname{-0.1427}
\expandafter\gdef\csname val@s03:B, Ledger+5 minus Coordinate pattern: interval, upper\endcsname{+0.0509}\expandafter\gdef\csname valraw@s03:B, Ledger+5 minus Coordinate pattern: interval, upper\endcsname{+0.0509}
\expandafter\gdef\csname val@s03:B, Ledger+5 minus Coordinate pattern: LLM wins of 6\endcsname{5}\expandafter\gdef\csname valraw@s03:B, Ledger+5 minus Coordinate pattern: LLM wins of 6\endcsname{5}
\expandafter\gdef\csname val@s03:B, Ledger+5 minus Coordinate pattern: exact p in 64ths\endcsname{18}\expandafter\gdef\csname valraw@s03:B, Ledger+5 minus Coordinate pattern: exact p in 64ths\endcsname{18}
\expandafter\gdef\csname val@s03:B, Ledger+5 minus NES: mean difference\endcsname{-0.1741}\expandafter\gdef\csname valraw@s03:B, Ledger+5 minus NES: mean difference\endcsname{-0.1741}
\expandafter\gdef\csname val@s03:B, Ledger+5 minus NES: interval, lower\endcsname{-0.2280}\expandafter\gdef\csname valraw@s03:B, Ledger+5 minus NES: interval, lower\endcsname{-0.2280}
\expandafter\gdef\csname val@s03:B, Ledger+5 minus NES: interval, upper\endcsname{-0.1118}\expandafter\gdef\csname valraw@s03:B, Ledger+5 minus NES: interval, upper\endcsname{-0.1118}
\expandafter\gdef\csname val@s03:B, Ledger+5 minus NES: LLM wins of 6\endcsname{6}\expandafter\gdef\csname valraw@s03:B, Ledger+5 minus NES: LLM wins of 6\endcsname{6}
\expandafter\gdef\csname val@s03:B, Ledger+5 minus NES: exact p in 64ths\endcsname{2}\expandafter\gdef\csname valraw@s03:B, Ledger+5 minus NES: exact p in 64ths\endcsname{2}
\expandafter\gdef\csname val@s03:B, Ledger+5 minus SPSA: mean difference\endcsname{-0.1813}\expandafter\gdef\csname valraw@s03:B, Ledger+5 minus SPSA: mean difference\endcsname{-0.1813}
\expandafter\gdef\csname val@s03:B, Ledger+5 minus SPSA: interval, lower\endcsname{-0.2376}\expandafter\gdef\csname valraw@s03:B, Ledger+5 minus SPSA: interval, lower\endcsname{-0.2376}
\expandafter\gdef\csname val@s03:B, Ledger+5 minus SPSA: interval, upper\endcsname{-0.1121}\expandafter\gdef\csname valraw@s03:B, Ledger+5 minus SPSA: interval, upper\endcsname{-0.1121}
\expandafter\gdef\csname val@s03:B, Ledger+5 minus SPSA: LLM wins of 6\endcsname{6}\expandafter\gdef\csname valraw@s03:B, Ledger+5 minus SPSA: LLM wins of 6\endcsname{6}
\expandafter\gdef\csname val@s03:B, Ledger+5 minus SPSA: exact p in 64ths\endcsname{2}\expandafter\gdef\csname valraw@s03:B, Ledger+5 minus SPSA: exact p in 64ths\endcsname{2}
\expandafter\gdef\csname val@s03:B, Ledger+5 minus CMA-ES: mean difference\endcsname{-0.0585}\expandafter\gdef\csname valraw@s03:B, Ledger+5 minus CMA-ES: mean difference\endcsname{-0.0585}
\expandafter\gdef\csname val@s03:B, Ledger+5 minus CMA-ES: interval, lower\endcsname{-0.1458}\expandafter\gdef\csname valraw@s03:B, Ledger+5 minus CMA-ES: interval, lower\endcsname{-0.1458}
\expandafter\gdef\csname val@s03:B, Ledger+5 minus CMA-ES: interval, upper\endcsname{+0.0410}\expandafter\gdef\csname valraw@s03:B, Ledger+5 minus CMA-ES: interval, upper\endcsname{+0.0410}
\expandafter\gdef\csname val@s03:B, Ledger+5 minus CMA-ES: LLM wins of 6\endcsname{5}\expandafter\gdef\csname valraw@s03:B, Ledger+5 minus CMA-ES: LLM wins of 6\endcsname{5}
\expandafter\gdef\csname val@s03:B, Ledger+5 minus CMA-ES: exact p in 64ths\endcsname{24}\expandafter\gdef\csname valraw@s03:B, Ledger+5 minus CMA-ES: exact p in 64ths\endcsname{24}
\expandafter\gdef\csname val@s03:B, Ledger+5 minus Local random: mean difference\endcsname{-0.0745}\expandafter\gdef\csname valraw@s03:B, Ledger+5 minus Local random: mean difference\endcsname{-0.0745}
\expandafter\gdef\csname val@s03:B, Ledger+5 minus Local random: interval, lower\endcsname{-0.1538}\expandafter\gdef\csname valraw@s03:B, Ledger+5 minus Local random: interval, lower\endcsname{-0.1538}
\expandafter\gdef\csname val@s03:B, Ledger+5 minus Local random: interval, upper\endcsname{+0.0199}\expandafter\gdef\csname valraw@s03:B, Ledger+5 minus Local random: interval, upper\endcsname{+0.0199}
\expandafter\gdef\csname val@s03:B, Ledger+5 minus Local random: LLM wins of 6\endcsname{5}\expandafter\gdef\csname valraw@s03:B, Ledger+5 minus Local random: LLM wins of 6\endcsname{5}
\expandafter\gdef\csname val@s03:B, Ledger+5 minus Local random: exact p in 64ths\endcsname{10}\expandafter\gdef\csname valraw@s03:B, Ledger+5 minus Local random: exact p in 64ths\endcsname{10}
\expandafter\gdef\csname val@s03:B, Ledger+5 minus TuRBO-1: mean difference\endcsname{-0.0162}\expandafter\gdef\csname valraw@s03:B, Ledger+5 minus TuRBO-1: mean difference\endcsname{-0.0162}
\expandafter\gdef\csname val@s03:B, Ledger+5 minus TuRBO-1: interval, lower\endcsname{-0.0443}\expandafter\gdef\csname valraw@s03:B, Ledger+5 minus TuRBO-1: interval, lower\endcsname{-0.0443}
\expandafter\gdef\csname val@s03:B, Ledger+5 minus TuRBO-1: interval, upper\endcsname{+0.0295}\expandafter\gdef\csname valraw@s03:B, Ledger+5 minus TuRBO-1: interval, upper\endcsname{+0.0295}
\expandafter\gdef\csname val@s03:B, Ledger+5 minus TuRBO-1: LLM wins of 6\endcsname{5}\expandafter\gdef\csname valraw@s03:B, Ledger+5 minus TuRBO-1: LLM wins of 6\endcsname{5}
\expandafter\gdef\csname val@s03:B, Ledger+5 minus TuRBO-1: exact p in 64ths\endcsname{34}\expandafter\gdef\csname valraw@s03:B, Ledger+5 minus TuRBO-1: exact p in 64ths\endcsname{34}
\expandafter\gdef\csname val@s03:B, Ledger+5 minus Adam: mean difference\endcsname{+0.0009}\expandafter\gdef\csname valraw@s03:B, Ledger+5 minus Adam: mean difference\endcsname{+0.0009}
\expandafter\gdef\csname val@s03:B, Ledger+5 minus Adam: interval, lower\endcsname{-0.1639}\expandafter\gdef\csname valraw@s03:B, Ledger+5 minus Adam: interval, lower\endcsname{-0.1639}
\expandafter\gdef\csname val@s03:B, Ledger+5 minus Adam: interval, upper\endcsname{+0.2228}\expandafter\gdef\csname valraw@s03:B, Ledger+5 minus Adam: interval, upper\endcsname{+0.2228}
\expandafter\gdef\csname val@s03:B, Ledger+5 minus Adam: LLM wins of 6\endcsname{4}\expandafter\gdef\csname valraw@s03:B, Ledger+5 minus Adam: LLM wins of 6\endcsname{4}
\expandafter\gdef\csname val@s03:B, Ledger+5 minus Adam: exact p in 64ths\endcsname{64}\expandafter\gdef\csname valraw@s03:B, Ledger+5 minus Adam: exact p in 64ths\endcsname{64}
\expandafter\gdef\csname val@s03:B, Ledger+5 minus L-BFGS: mean difference\endcsname{+0.2170}\expandafter\gdef\csname valraw@s03:B, Ledger+5 minus L-BFGS: mean difference\endcsname{+0.2170}
\expandafter\gdef\csname val@s03:B, Ledger+5 minus L-BFGS: interval, lower\endcsname{+0.0933}\expandafter\gdef\csname valraw@s03:B, Ledger+5 minus L-BFGS: interval, lower\endcsname{+0.0933}
\expandafter\gdef\csname val@s03:B, Ledger+5 minus L-BFGS: interval, upper\endcsname{+0.3430}\expandafter\gdef\csname valraw@s03:B, Ledger+5 minus L-BFGS: interval, upper\endcsname{+0.3430}
\expandafter\gdef\csname val@s03:B, Ledger+5 minus L-BFGS: LLM wins of 6\endcsname{0}\expandafter\gdef\csname valraw@s03:B, Ledger+5 minus L-BFGS: LLM wins of 6\endcsname{0}
\expandafter\gdef\csname val@s03:B, Ledger+5 minus L-BFGS: exact p in 64ths\endcsname{2}\expandafter\gdef\csname valraw@s03:B, Ledger+5 minus L-BFGS: exact p in 64ths\endcsname{2}
\expandafter\gdef\csname val@s03:C, Ledger minus BOBYQA: mean difference\endcsname{+0.0507}\expandafter\gdef\csname valraw@s03:C, Ledger minus BOBYQA: mean difference\endcsname{+0.0507}
\expandafter\gdef\csname val@s03:C, Ledger minus BOBYQA: interval, lower\endcsname{+0.0227}\expandafter\gdef\csname valraw@s03:C, Ledger minus BOBYQA: interval, lower\endcsname{+0.0227}
\expandafter\gdef\csname val@s03:C, Ledger minus BOBYQA: interval, upper\endcsname{+0.0792}\expandafter\gdef\csname valraw@s03:C, Ledger minus BOBYQA: interval, upper\endcsname{+0.0792}
\expandafter\gdef\csname val@s03:C, Ledger minus BOBYQA: LLM wins of 6\endcsname{0}\expandafter\gdef\csname valraw@s03:C, Ledger minus BOBYQA: LLM wins of 6\endcsname{0}
\expandafter\gdef\csname val@s03:C, Ledger minus BOBYQA: exact p in 64ths\endcsname{2}\expandafter\gdef\csname valraw@s03:C, Ledger minus BOBYQA: exact p in 64ths\endcsname{2}
\expandafter\gdef\csname val@s03:C, Ledger minus Cyclic quadratic: mean difference\endcsname{+0.0502}\expandafter\gdef\csname valraw@s03:C, Ledger minus Cyclic quadratic: mean difference\endcsname{+0.0502}
\expandafter\gdef\csname val@s03:C, Ledger minus Cyclic quadratic: interval, lower\endcsname{+0.0232}\expandafter\gdef\csname valraw@s03:C, Ledger minus Cyclic quadratic: interval, lower\endcsname{+0.0232}
\expandafter\gdef\csname val@s03:C, Ledger minus Cyclic quadratic: interval, upper\endcsname{+0.0776}\expandafter\gdef\csname valraw@s03:C, Ledger minus Cyclic quadratic: interval, upper\endcsname{+0.0776}
\expandafter\gdef\csname val@s03:C, Ledger minus Cyclic quadratic: LLM wins of 6\endcsname{0}\expandafter\gdef\csname valraw@s03:C, Ledger minus Cyclic quadratic: LLM wins of 6\endcsname{0}
\expandafter\gdef\csname val@s03:C, Ledger minus Cyclic quadratic: exact p in 64ths\endcsname{2}\expandafter\gdef\csname valraw@s03:C, Ledger minus Cyclic quadratic: exact p in 64ths\endcsname{2}
\expandafter\gdef\csname val@s03:C, Ledger minus Random quadratic: mean difference\endcsname{+0.0467}\expandafter\gdef\csname valraw@s03:C, Ledger minus Random quadratic: mean difference\endcsname{+0.0467}
\expandafter\gdef\csname val@s03:C, Ledger minus Random quadratic: interval, lower\endcsname{+0.0228}\expandafter\gdef\csname valraw@s03:C, Ledger minus Random quadratic: interval, lower\endcsname{+0.0228}
\expandafter\gdef\csname val@s03:C, Ledger minus Random quadratic: interval, upper\endcsname{+0.0707}\expandafter\gdef\csname valraw@s03:C, Ledger minus Random quadratic: interval, upper\endcsname{+0.0707}
\expandafter\gdef\csname val@s03:C, Ledger minus Random quadratic: LLM wins of 6\endcsname{0}\expandafter\gdef\csname valraw@s03:C, Ledger minus Random quadratic: LLM wins of 6\endcsname{0}
\expandafter\gdef\csname val@s03:C, Ledger minus Random quadratic: exact p in 64ths\endcsname{2}\expandafter\gdef\csname valraw@s03:C, Ledger minus Random quadratic: exact p in 64ths\endcsname{2}
\expandafter\gdef\csname val@s03:C, Ledger minus Coordinate pattern: mean difference\endcsname{+0.0503}\expandafter\gdef\csname valraw@s03:C, Ledger minus Coordinate pattern: mean difference\endcsname{+0.0503}
\expandafter\gdef\csname val@s03:C, Ledger minus Coordinate pattern: interval, lower\endcsname{+0.0234}\expandafter\gdef\csname valraw@s03:C, Ledger minus Coordinate pattern: interval, lower\endcsname{+0.0234}
\expandafter\gdef\csname val@s03:C, Ledger minus Coordinate pattern: interval, upper\endcsname{+0.0777}\expandafter\gdef\csname valraw@s03:C, Ledger minus Coordinate pattern: interval, upper\endcsname{+0.0777}
\expandafter\gdef\csname val@s03:C, Ledger minus Coordinate pattern: LLM wins of 6\endcsname{0}\expandafter\gdef\csname valraw@s03:C, Ledger minus Coordinate pattern: LLM wins of 6\endcsname{0}
\expandafter\gdef\csname val@s03:C, Ledger minus Coordinate pattern: exact p in 64ths\endcsname{2}\expandafter\gdef\csname valraw@s03:C, Ledger minus Coordinate pattern: exact p in 64ths\endcsname{2}
\expandafter\gdef\csname val@s03:C, Ledger minus NES: mean difference\endcsname{-0.0028}\expandafter\gdef\csname valraw@s03:C, Ledger minus NES: mean difference\endcsname{-0.0028}
\expandafter\gdef\csname val@s03:C, Ledger minus NES: interval, lower\endcsname{-0.0321}\expandafter\gdef\csname valraw@s03:C, Ledger minus NES: interval, lower\endcsname{-0.0321}
\expandafter\gdef\csname val@s03:C, Ledger minus NES: interval, upper\endcsname{+0.0230}\expandafter\gdef\csname valraw@s03:C, Ledger minus NES: interval, upper\endcsname{+0.0230}
\expandafter\gdef\csname val@s03:C, Ledger minus NES: LLM wins of 6\endcsname{4}\expandafter\gdef\csname valraw@s03:C, Ledger minus NES: LLM wins of 6\endcsname{4}
\expandafter\gdef\csname val@s03:C, Ledger minus NES: exact p in 64ths\endcsname{52}\expandafter\gdef\csname valraw@s03:C, Ledger minus NES: exact p in 64ths\endcsname{52}
\expandafter\gdef\csname val@s03:C, Ledger minus SPSA: mean difference\endcsname{-0.2033}\expandafter\gdef\csname valraw@s03:C, Ledger minus SPSA: mean difference\endcsname{-0.2033}
\expandafter\gdef\csname val@s03:C, Ledger minus SPSA: interval, lower\endcsname{-0.2276}\expandafter\gdef\csname valraw@s03:C, Ledger minus SPSA: interval, lower\endcsname{-0.2276}
\expandafter\gdef\csname val@s03:C, Ledger minus SPSA: interval, upper\endcsname{-0.1806}\expandafter\gdef\csname valraw@s03:C, Ledger minus SPSA: interval, upper\endcsname{-0.1806}
\expandafter\gdef\csname val@s03:C, Ledger minus SPSA: LLM wins of 6\endcsname{6}\expandafter\gdef\csname valraw@s03:C, Ledger minus SPSA: LLM wins of 6\endcsname{6}
\expandafter\gdef\csname val@s03:C, Ledger minus SPSA: exact p in 64ths\endcsname{2}\expandafter\gdef\csname valraw@s03:C, Ledger minus SPSA: exact p in 64ths\endcsname{2}
\expandafter\gdef\csname val@s03:C, Ledger minus CMA-ES: mean difference\endcsname{+0.0401}\expandafter\gdef\csname valraw@s03:C, Ledger minus CMA-ES: mean difference\endcsname{+0.0401}
\expandafter\gdef\csname val@s03:C, Ledger minus CMA-ES: interval, lower\endcsname{+0.0166}\expandafter\gdef\csname valraw@s03:C, Ledger minus CMA-ES: interval, lower\endcsname{+0.0166}
\expandafter\gdef\csname val@s03:C, Ledger minus CMA-ES: interval, upper\endcsname{+0.0639}\expandafter\gdef\csname valraw@s03:C, Ledger minus CMA-ES: interval, upper\endcsname{+0.0639}
\expandafter\gdef\csname val@s03:C, Ledger minus CMA-ES: LLM wins of 6\endcsname{0}\expandafter\gdef\csname valraw@s03:C, Ledger minus CMA-ES: LLM wins of 6\endcsname{0}
\expandafter\gdef\csname val@s03:C, Ledger minus CMA-ES: exact p in 64ths\endcsname{2}\expandafter\gdef\csname valraw@s03:C, Ledger minus CMA-ES: exact p in 64ths\endcsname{2}
\expandafter\gdef\csname val@s03:C, Ledger minus Local random: mean difference\endcsname{+0.0348}\expandafter\gdef\csname valraw@s03:C, Ledger minus Local random: mean difference\endcsname{+0.0348}
\expandafter\gdef\csname val@s03:C, Ledger minus Local random: interval, lower\endcsname{+0.0127}\expandafter\gdef\csname valraw@s03:C, Ledger minus Local random: interval, lower\endcsname{+0.0127}
\expandafter\gdef\csname val@s03:C, Ledger minus Local random: interval, upper\endcsname{+0.0621}\expandafter\gdef\csname valraw@s03:C, Ledger minus Local random: interval, upper\endcsname{+0.0621}
\expandafter\gdef\csname val@s03:C, Ledger minus Local random: LLM wins of 6\endcsname{0}\expandafter\gdef\csname valraw@s03:C, Ledger minus Local random: LLM wins of 6\endcsname{0}
\expandafter\gdef\csname val@s03:C, Ledger minus Local random: exact p in 64ths\endcsname{2}\expandafter\gdef\csname valraw@s03:C, Ledger minus Local random: exact p in 64ths\endcsname{2}
\expandafter\gdef\csname val@s03:C, Ledger minus TuRBO-1: mean difference\endcsname{+0.0444}\expandafter\gdef\csname valraw@s03:C, Ledger minus TuRBO-1: mean difference\endcsname{+0.0444}
\expandafter\gdef\csname val@s03:C, Ledger minus TuRBO-1: interval, lower\endcsname{+0.0167}\expandafter\gdef\csname valraw@s03:C, Ledger minus TuRBO-1: interval, lower\endcsname{+0.0167}
\expandafter\gdef\csname val@s03:C, Ledger minus TuRBO-1: interval, upper\endcsname{+0.0721}\expandafter\gdef\csname valraw@s03:C, Ledger minus TuRBO-1: interval, upper\endcsname{+0.0721}
\expandafter\gdef\csname val@s03:C, Ledger minus TuRBO-1: LLM wins of 6\endcsname{1}\expandafter\gdef\csname valraw@s03:C, Ledger minus TuRBO-1: LLM wins of 6\endcsname{1}
\expandafter\gdef\csname val@s03:C, Ledger minus TuRBO-1: exact p in 64ths\endcsname{4}\expandafter\gdef\csname valraw@s03:C, Ledger minus TuRBO-1: exact p in 64ths\endcsname{4}
\expandafter\gdef\csname val@s03:C, Ledger minus Adam: mean difference\endcsname{+0.0514}\expandafter\gdef\csname valraw@s03:C, Ledger minus Adam: mean difference\endcsname{+0.0514}
\expandafter\gdef\csname val@s03:C, Ledger minus Adam: interval, lower\endcsname{+0.0240}\expandafter\gdef\csname valraw@s03:C, Ledger minus Adam: interval, lower\endcsname{+0.0240}
\expandafter\gdef\csname val@s03:C, Ledger minus Adam: interval, upper\endcsname{+0.0790}\expandafter\gdef\csname valraw@s03:C, Ledger minus Adam: interval, upper\endcsname{+0.0790}
\expandafter\gdef\csname val@s03:C, Ledger minus Adam: LLM wins of 6\endcsname{0}\expandafter\gdef\csname valraw@s03:C, Ledger minus Adam: LLM wins of 6\endcsname{0}
\expandafter\gdef\csname val@s03:C, Ledger minus Adam: exact p in 64ths\endcsname{2}\expandafter\gdef\csname valraw@s03:C, Ledger minus Adam: exact p in 64ths\endcsname{2}
\expandafter\gdef\csname val@s03:C, Ledger minus L-BFGS: mean difference\endcsname{+0.0525}\expandafter\gdef\csname valraw@s03:C, Ledger minus L-BFGS: mean difference\endcsname{+0.0525}
\expandafter\gdef\csname val@s03:C, Ledger minus L-BFGS: interval, lower\endcsname{+0.0251}\expandafter\gdef\csname valraw@s03:C, Ledger minus L-BFGS: interval, lower\endcsname{+0.0251}
\expandafter\gdef\csname val@s03:C, Ledger minus L-BFGS: interval, upper\endcsname{+0.0800}\expandafter\gdef\csname valraw@s03:C, Ledger minus L-BFGS: interval, upper\endcsname{+0.0800}
\expandafter\gdef\csname val@s03:C, Ledger minus L-BFGS: LLM wins of 6\endcsname{0}\expandafter\gdef\csname valraw@s03:C, Ledger minus L-BFGS: LLM wins of 6\endcsname{0}
\expandafter\gdef\csname val@s03:C, Ledger minus L-BFGS: exact p in 64ths\endcsname{2}\expandafter\gdef\csname valraw@s03:C, Ledger minus L-BFGS: exact p in 64ths\endcsname{2}
\expandafter\gdef\csname val@s03:C, Ledger+5 minus BOBYQA: mean difference\endcsname{+0.0216}\expandafter\gdef\csname valraw@s03:C, Ledger+5 minus BOBYQA: mean difference\endcsname{+0.0216}
\expandafter\gdef\csname val@s03:C, Ledger+5 minus BOBYQA: interval, lower\endcsname{+0.0046}\expandafter\gdef\csname valraw@s03:C, Ledger+5 minus BOBYQA: interval, lower\endcsname{+0.0046}
\expandafter\gdef\csname val@s03:C, Ledger+5 minus BOBYQA: interval, upper\endcsname{+0.0407}\expandafter\gdef\csname valraw@s03:C, Ledger+5 minus BOBYQA: interval, upper\endcsname{+0.0407}
\expandafter\gdef\csname val@s03:C, Ledger+5 minus BOBYQA: LLM wins of 6\endcsname{0}\expandafter\gdef\csname valraw@s03:C, Ledger+5 minus BOBYQA: LLM wins of 6\endcsname{0}
\expandafter\gdef\csname val@s03:C, Ledger+5 minus BOBYQA: exact p in 64ths\endcsname{2}\expandafter\gdef\csname valraw@s03:C, Ledger+5 minus BOBYQA: exact p in 64ths\endcsname{2}
\expandafter\gdef\csname val@s03:C, Ledger+5 minus Cyclic quadratic: mean difference\endcsname{+0.0212}\expandafter\gdef\csname valraw@s03:C, Ledger+5 minus Cyclic quadratic: mean difference\endcsname{+0.0212}
\expandafter\gdef\csname val@s03:C, Ledger+5 minus Cyclic quadratic: interval, lower\endcsname{+0.0043}\expandafter\gdef\csname valraw@s03:C, Ledger+5 minus Cyclic quadratic: interval, lower\endcsname{+0.0043}
\expandafter\gdef\csname val@s03:C, Ledger+5 minus Cyclic quadratic: interval, upper\endcsname{+0.0404}\expandafter\gdef\csname valraw@s03:C, Ledger+5 minus Cyclic quadratic: interval, upper\endcsname{+0.0404}
\expandafter\gdef\csname val@s03:C, Ledger+5 minus Cyclic quadratic: LLM wins of 6\endcsname{0}\expandafter\gdef\csname valraw@s03:C, Ledger+5 minus Cyclic quadratic: LLM wins of 6\endcsname{0}
\expandafter\gdef\csname val@s03:C, Ledger+5 minus Cyclic quadratic: exact p in 64ths\endcsname{2}\expandafter\gdef\csname valraw@s03:C, Ledger+5 minus Cyclic quadratic: exact p in 64ths\endcsname{2}
\expandafter\gdef\csname val@s03:C, Ledger+5 minus Random quadratic: mean difference\endcsname{+0.0177}\expandafter\gdef\csname valraw@s03:C, Ledger+5 minus Random quadratic: mean difference\endcsname{+0.0177}
\expandafter\gdef\csname val@s03:C, Ledger+5 minus Random quadratic: interval, lower\endcsname{-0.0035}\expandafter\gdef\csname valraw@s03:C, Ledger+5 minus Random quadratic: interval, lower\endcsname{-0.0035}
\expandafter\gdef\csname val@s03:C, Ledger+5 minus Random quadratic: interval, upper\endcsname{+0.0409}\expandafter\gdef\csname valraw@s03:C, Ledger+5 minus Random quadratic: interval, upper\endcsname{+0.0409}
\expandafter\gdef\csname val@s03:C, Ledger+5 minus Random quadratic: LLM wins of 6\endcsname{1}\expandafter\gdef\csname valraw@s03:C, Ledger+5 minus Random quadratic: LLM wins of 6\endcsname{1}
\expandafter\gdef\csname val@s03:C, Ledger+5 minus Random quadratic: exact p in 64ths\endcsname{18}\expandafter\gdef\csname valraw@s03:C, Ledger+5 minus Random quadratic: exact p in 64ths\endcsname{18}
\expandafter\gdef\csname val@s03:C, Ledger+5 minus Coordinate pattern: mean difference\endcsname{+0.0213}\expandafter\gdef\csname valraw@s03:C, Ledger+5 minus Coordinate pattern: mean difference\endcsname{+0.0213}
\expandafter\gdef\csname val@s03:C, Ledger+5 minus Coordinate pattern: interval, lower\endcsname{+0.0042}\expandafter\gdef\csname valraw@s03:C, Ledger+5 minus Coordinate pattern: interval, lower\endcsname{+0.0042}
\expandafter\gdef\csname val@s03:C, Ledger+5 minus Coordinate pattern: interval, upper\endcsname{+0.0410}\expandafter\gdef\csname valraw@s03:C, Ledger+5 minus Coordinate pattern: interval, upper\endcsname{+0.0410}
\expandafter\gdef\csname val@s03:C, Ledger+5 minus Coordinate pattern: LLM wins of 6\endcsname{0}\expandafter\gdef\csname valraw@s03:C, Ledger+5 minus Coordinate pattern: LLM wins of 6\endcsname{0}
\expandafter\gdef\csname val@s03:C, Ledger+5 minus Coordinate pattern: exact p in 64ths\endcsname{2}\expandafter\gdef\csname valraw@s03:C, Ledger+5 minus Coordinate pattern: exact p in 64ths\endcsname{2}
\expandafter\gdef\csname val@s03:C, Ledger+5 minus NES: mean difference\endcsname{-0.0318}\expandafter\gdef\csname valraw@s03:C, Ledger+5 minus NES: mean difference\endcsname{-0.0318}
\expandafter\gdef\csname val@s03:C, Ledger+5 minus NES: interval, lower\endcsname{-0.0502}\expandafter\gdef\csname valraw@s03:C, Ledger+5 minus NES: interval, lower\endcsname{-0.0502}
\expandafter\gdef\csname val@s03:C, Ledger+5 minus NES: interval, upper\endcsname{-0.0106}\expandafter\gdef\csname valraw@s03:C, Ledger+5 minus NES: interval, upper\endcsname{-0.0106}
\expandafter\gdef\csname val@s03:C, Ledger+5 minus NES: LLM wins of 6\endcsname{5}\expandafter\gdef\csname valraw@s03:C, Ledger+5 minus NES: LLM wins of 6\endcsname{5}
\expandafter\gdef\csname val@s03:C, Ledger+5 minus NES: exact p in 64ths\endcsname{4}\expandafter\gdef\csname valraw@s03:C, Ledger+5 minus NES: exact p in 64ths\endcsname{4}
\expandafter\gdef\csname val@s03:C, Ledger+5 minus SPSA: mean difference\endcsname{-0.2323}\expandafter\gdef\csname valraw@s03:C, Ledger+5 minus SPSA: mean difference\endcsname{-0.2323}
\expandafter\gdef\csname val@s03:C, Ledger+5 minus SPSA: interval, lower\endcsname{-0.2713}\expandafter\gdef\csname valraw@s03:C, Ledger+5 minus SPSA: interval, lower\endcsname{-0.2713}
\expandafter\gdef\csname val@s03:C, Ledger+5 minus SPSA: interval, upper\endcsname{-0.1961}\expandafter\gdef\csname valraw@s03:C, Ledger+5 minus SPSA: interval, upper\endcsname{-0.1961}
\expandafter\gdef\csname val@s03:C, Ledger+5 minus SPSA: LLM wins of 6\endcsname{6}\expandafter\gdef\csname valraw@s03:C, Ledger+5 minus SPSA: LLM wins of 6\endcsname{6}
\expandafter\gdef\csname val@s03:C, Ledger+5 minus SPSA: exact p in 64ths\endcsname{2}\expandafter\gdef\csname valraw@s03:C, Ledger+5 minus SPSA: exact p in 64ths\endcsname{2}
\expandafter\gdef\csname val@s03:C, Ledger+5 minus CMA-ES: mean difference\endcsname{+0.0111}\expandafter\gdef\csname valraw@s03:C, Ledger+5 minus CMA-ES: mean difference\endcsname{+0.0111}
\expandafter\gdef\csname val@s03:C, Ledger+5 minus CMA-ES: interval, lower\endcsname{-0.0111}\expandafter\gdef\csname valraw@s03:C, Ledger+5 minus CMA-ES: interval, lower\endcsname{-0.0111}
\expandafter\gdef\csname val@s03:C, Ledger+5 minus CMA-ES: interval, upper\endcsname{+0.0354}\expandafter\gdef\csname valraw@s03:C, Ledger+5 minus CMA-ES: interval, upper\endcsname{+0.0354}
\expandafter\gdef\csname val@s03:C, Ledger+5 minus CMA-ES: LLM wins of 6\endcsname{4}\expandafter\gdef\csname valraw@s03:C, Ledger+5 minus CMA-ES: LLM wins of 6\endcsname{4}
\expandafter\gdef\csname val@s03:C, Ledger+5 minus CMA-ES: exact p in 64ths\endcsname{32}\expandafter\gdef\csname valraw@s03:C, Ledger+5 minus CMA-ES: exact p in 64ths\endcsname{32}
\expandafter\gdef\csname val@s03:C, Ledger+5 minus Local random: mean difference\endcsname{+0.0057}\expandafter\gdef\csname valraw@s03:C, Ledger+5 minus Local random: mean difference\endcsname{+0.0057}
\expandafter\gdef\csname val@s03:C, Ledger+5 minus Local random: interval, lower\endcsname{-0.0139}\expandafter\gdef\csname valraw@s03:C, Ledger+5 minus Local random: interval, lower\endcsname{-0.0139}
\expandafter\gdef\csname val@s03:C, Ledger+5 minus Local random: interval, upper\endcsname{+0.0265}\expandafter\gdef\csname valraw@s03:C, Ledger+5 minus Local random: interval, upper\endcsname{+0.0265}
\expandafter\gdef\csname val@s03:C, Ledger+5 minus Local random: LLM wins of 6\endcsname{2}\expandafter\gdef\csname valraw@s03:C, Ledger+5 minus Local random: LLM wins of 6\endcsname{2}
\expandafter\gdef\csname val@s03:C, Ledger+5 minus Local random: exact p in 64ths\endcsname{38}\expandafter\gdef\csname valraw@s03:C, Ledger+5 minus Local random: exact p in 64ths\endcsname{38}
\expandafter\gdef\csname val@s03:C, Ledger+5 minus TuRBO-1: mean difference\endcsname{+0.0154}\expandafter\gdef\csname valraw@s03:C, Ledger+5 minus TuRBO-1: mean difference\endcsname{+0.0154}
\expandafter\gdef\csname val@s03:C, Ledger+5 minus TuRBO-1: interval, lower\endcsname{-0.0026}\expandafter\gdef\csname valraw@s03:C, Ledger+5 minus TuRBO-1: interval, lower\endcsname{-0.0026}
\expandafter\gdef\csname val@s03:C, Ledger+5 minus TuRBO-1: interval, upper\endcsname{+0.0367}\expandafter\gdef\csname valraw@s03:C, Ledger+5 minus TuRBO-1: interval, upper\endcsname{+0.0367}
\expandafter\gdef\csname val@s03:C, Ledger+5 minus TuRBO-1: LLM wins of 6\endcsname{3}\expandafter\gdef\csname valraw@s03:C, Ledger+5 minus TuRBO-1: LLM wins of 6\endcsname{3}
\expandafter\gdef\csname val@s03:C, Ledger+5 minus TuRBO-1: exact p in 64ths\endcsname{28}\expandafter\gdef\csname valraw@s03:C, Ledger+5 minus TuRBO-1: exact p in 64ths\endcsname{28}
\expandafter\gdef\csname val@s03:C, Ledger+5 minus Adam: mean difference\endcsname{+0.0224}\expandafter\gdef\csname valraw@s03:C, Ledger+5 minus Adam: mean difference\endcsname{+0.0224}
\expandafter\gdef\csname val@s03:C, Ledger+5 minus Adam: interval, lower\endcsname{+0.0046}\expandafter\gdef\csname valraw@s03:C, Ledger+5 minus Adam: interval, lower\endcsname{+0.0046}
\expandafter\gdef\csname val@s03:C, Ledger+5 minus Adam: interval, upper\endcsname{+0.0425}\expandafter\gdef\csname valraw@s03:C, Ledger+5 minus Adam: interval, upper\endcsname{+0.0425}
\expandafter\gdef\csname val@s03:C, Ledger+5 minus Adam: LLM wins of 6\endcsname{0}\expandafter\gdef\csname valraw@s03:C, Ledger+5 minus Adam: LLM wins of 6\endcsname{0}
\expandafter\gdef\csname val@s03:C, Ledger+5 minus Adam: exact p in 64ths\endcsname{2}\expandafter\gdef\csname valraw@s03:C, Ledger+5 minus Adam: exact p in 64ths\endcsname{2}
\expandafter\gdef\csname val@s03:C, Ledger+5 minus L-BFGS: mean difference\endcsname{+0.0235}\expandafter\gdef\csname valraw@s03:C, Ledger+5 minus L-BFGS: mean difference\endcsname{+0.0235}
\expandafter\gdef\csname val@s03:C, Ledger+5 minus L-BFGS: interval, lower\endcsname{+0.0058}\expandafter\gdef\csname valraw@s03:C, Ledger+5 minus L-BFGS: interval, lower\endcsname{+0.0058}
\expandafter\gdef\csname val@s03:C, Ledger+5 minus L-BFGS: interval, upper\endcsname{+0.0434}\expandafter\gdef\csname valraw@s03:C, Ledger+5 minus L-BFGS: interval, upper\endcsname{+0.0434}
\expandafter\gdef\csname val@s03:C, Ledger+5 minus L-BFGS: LLM wins of 6\endcsname{0}\expandafter\gdef\csname valraw@s03:C, Ledger+5 minus L-BFGS: LLM wins of 6\endcsname{0}
\expandafter\gdef\csname val@s03:C, Ledger+5 minus L-BFGS: exact p in 64ths\endcsname{2}\expandafter\gdef\csname valraw@s03:C, Ledger+5 minus L-BFGS: exact p in 64ths\endcsname{2}
\expandafter\gdef\csname val@s03:comparisons of 66 at the unadjusted minimum 2/64\endcsname{36}\expandafter\gdef\csname valraw@s03:comparisons of 66 at the unadjusted minimum 2/64\endcsname{36}
\expandafter\gdef\csname val@s03:comparisons of 66 whose bootstrap interval excludes zero\endcsname{47}\expandafter\gdef\csname valraw@s03:comparisons of 66 whose bootstrap interval excludes zero\endcsname{47}
\expandafter\gdef\csname val@s03:of these, comparisons in which the LLM condition has the lower mean\endcsname{17}\expandafter\gdef\csname valraw@s03:of these, comparisons in which the LLM condition has the lower mean\endcsname{17}
\expandafter\gdef\csname val@s03:A, Ledger+5 minus Ledger: mean difference\endcsname{+0.0049}\expandafter\gdef\csname valraw@s03:A, Ledger+5 minus Ledger: mean difference\endcsname{+0.0049}
\expandafter\gdef\csname val@s03:A: interval, lower\endcsname{-0.0093}\expandafter\gdef\csname valraw@s03:A: interval, lower\endcsname{-0.0093}
\expandafter\gdef\csname val@s03:A: interval, upper\endcsname{+0.0185}\expandafter\gdef\csname valraw@s03:A: interval, upper\endcsname{+0.0185}
\expandafter\gdef\csname val@s03:A: Ledger+5 wins of 6\endcsname{2}\expandafter\gdef\csname valraw@s03:A: Ledger+5 wins of 6\endcsname{2}
\expandafter\gdef\csname val@s03:A: exact p in 64ths\endcsname{32}\expandafter\gdef\csname valraw@s03:A: exact p in 64ths\endcsname{32}
\expandafter\gdef\csname val@s03:B, Ledger+5 minus Ledger: mean difference\endcsname{+0.0481}\expandafter\gdef\csname valraw@s03:B, Ledger+5 minus Ledger: mean difference\endcsname{+0.0481}
\expandafter\gdef\csname val@s03:B: interval, lower\endcsname{-0.0139}\expandafter\gdef\csname valraw@s03:B: interval, lower\endcsname{-0.0139}
\expandafter\gdef\csname val@s03:B: interval, upper\endcsname{+0.1182}\expandafter\gdef\csname valraw@s03:B: interval, upper\endcsname{+0.1182}
\expandafter\gdef\csname val@s03:B: Ledger+5 wins of 6\endcsname{3}\expandafter\gdef\csname valraw@s03:B: Ledger+5 wins of 6\endcsname{3}
\expandafter\gdef\csname val@s03:B: exact p in 64ths\endcsname{20}\expandafter\gdef\csname valraw@s03:B: exact p in 64ths\endcsname{20}
\expandafter\gdef\csname val@s03:C, Ledger+5 minus Ledger: mean difference\endcsname{-0.0290}\expandafter\gdef\csname valraw@s03:C, Ledger+5 minus Ledger: mean difference\endcsname{-0.0290}
\expandafter\gdef\csname val@s03:C: interval, lower\endcsname{-0.0686}\expandafter\gdef\csname valraw@s03:C: interval, lower\endcsname{-0.0686}
\expandafter\gdef\csname val@s03:C: interval, upper\endcsname{+0.0108}\expandafter\gdef\csname valraw@s03:C: interval, upper\endcsname{+0.0108}
\expandafter\gdef\csname val@s03:C: Ledger+5 wins of 6\endcsname{4}\expandafter\gdef\csname valraw@s03:C: Ledger+5 wins of 6\endcsname{4}
\expandafter\gdef\csname val@s03:C: exact p in 64ths\endcsname{18}\expandafter\gdef\csname valraw@s03:C: exact p in 64ths\endcsname{18}
\expandafter\gdef\csname val@s03:across targets: mean difference\endcsname{+0.0080}\expandafter\gdef\csname valraw@s03:across targets: mean difference\endcsname{+0.0080}
\expandafter\gdef\csname val@s03:across targets: interval, lower\endcsname{-0.0139}\expandafter\gdef\csname valraw@s03:across targets: interval, lower\endcsname{-0.0139}
\expandafter\gdef\csname val@s03:across targets: interval, upper\endcsname{+0.0348}\expandafter\gdef\csname valraw@s03:across targets: interval, upper\endcsname{+0.0348}
\expandafter\gdef\csname val@s03:across targets: Ledger+5 wins of 6\endcsname{3}\expandafter\gdef\csname valraw@s03:across targets: Ledger+5 wins of 6\endcsname{3}
\expandafter\gdef\csname val@s03:across targets: exact p in 64ths\endcsname{44}\expandafter\gdef\csname valraw@s03:across targets: exact p in 64ths\endcsname{44}
\expandafter\gdef\csname val@s04:stored risk readouts\endcsname{7,956}\expandafter\gdef\csname valraw@s04:stored risk readouts\endcsname{7956}
\expandafter\gdef\csname val@s04:distinct task-weight states among the readouts\endcsname{5,519}\expandafter\gdef\csname valraw@s04:distinct task-weight states among the readouts\endcsname{5519}
\expandafter\gdef\csname val@s04:evaluation counts with a readout\endcsname{17}\expandafter\gdef\csname valraw@s04:evaluation counts with a readout\endcsname{17}
\expandafter\gdef\csname val@s04:LLM trajectories with R end < R mid < R 1\endcsname{35}\expandafter\gdef\csname valraw@s04:LLM trajectories with R end < R mid < R 1\endcsname{35}
\expandafter\gdef\csname val@s04:LLM trajectories with R end < R 1\endcsname{36}\expandafter\gdef\csname valraw@s04:LLM trajectories with R end < R 1\endcsname{36}
\expandafter\gdef\csname val@s04:LLM trajectories whose held-out MSE at the end is below that at the middle\endcsname{35}\expandafter\gdef\csname valraw@s04:LLM trajectories whose held-out MSE at the end is below that at the middle\endcsname{35}
\expandafter\gdef\csname val@s04:B/234/Ledger+5: adaptation loss at the middle\endcsname{0.8594}\expandafter\gdef\csname valraw@s04:B/234/Ledger+5: adaptation loss at the middle\endcsname{0.8594}
\expandafter\gdef\csname val@s04:B/234/Ledger+5: adaptation loss at the end\endcsname{0.8586}\expandafter\gdef\csname valraw@s04:B/234/Ledger+5: adaptation loss at the end\endcsname{0.8586}
\expandafter\gdef\csname val@s04:B/234/Ledger+5: integrated error at the middle\endcsname{0.8687}\expandafter\gdef\csname valraw@s04:B/234/Ledger+5: integrated error at the middle\endcsname{0.8687}
\expandafter\gdef\csname val@s04:B/234/Ledger+5: integrated error at the end\endcsname{0.8691}\expandafter\gdef\csname valraw@s04:B/234/Ledger+5: integrated error at the end\endcsname{0.8691}
\expandafter\gdef\csname val@s04:A, Ledger: mean integrated error of the current network at the start\endcsname{1.6342}\expandafter\gdef\csname valraw@s04:A, Ledger: mean integrated error of the current network at the start\endcsname{1.6342}
\expandafter\gdef\csname val@s04:A, Ledger: mean held-out MSE of the current network at the start\endcsname{1.6859}\expandafter\gdef\csname valraw@s04:A, Ledger: mean held-out MSE of the current network at the start\endcsname{1.6859}
\expandafter\gdef\csname val@s04:A, Ledger: mean integrated error of the current network at the middle\endcsname{0.0644}\expandafter\gdef\csname valraw@s04:A, Ledger: mean integrated error of the current network at the middle\endcsname{0.0644}
\expandafter\gdef\csname val@s04:A, Ledger: mean held-out MSE of the current network at the middle\endcsname{0.0630}\expandafter\gdef\csname valraw@s04:A, Ledger: mean held-out MSE of the current network at the middle\endcsname{0.0630}
\expandafter\gdef\csname val@s04:A, Ledger: mean integrated error of the current network at the end\endcsname{0.0339}\expandafter\gdef\csname valraw@s04:A, Ledger: mean integrated error of the current network at the end\endcsname{0.0339}
\expandafter\gdef\csname val@s04:A, Ledger: mean held-out MSE of the current network at the end\endcsname{0.0338}\expandafter\gdef\csname valraw@s04:A, Ledger: mean held-out MSE of the current network at the end\endcsname{0.0338}
\expandafter\gdef\csname val@s04:A, Ledger+5: mean integrated error of the current network at the start\endcsname{1.6342}\expandafter\gdef\csname valraw@s04:A, Ledger+5: mean integrated error of the current network at the start\endcsname{1.6342}
\expandafter\gdef\csname val@s04:A, Ledger+5: mean held-out MSE of the current network at the start\endcsname{1.6859}\expandafter\gdef\csname valraw@s04:A, Ledger+5: mean held-out MSE of the current network at the start\endcsname{1.6859}
\expandafter\gdef\csname val@s04:A, Ledger+5: mean integrated error of the current network at the middle\endcsname{0.1353}\expandafter\gdef\csname valraw@s04:A, Ledger+5: mean integrated error of the current network at the middle\endcsname{0.1353}
\expandafter\gdef\csname val@s04:A, Ledger+5: mean held-out MSE of the current network at the middle\endcsname{0.1391}\expandafter\gdef\csname valraw@s04:A, Ledger+5: mean held-out MSE of the current network at the middle\endcsname{0.1391}
\expandafter\gdef\csname val@s04:A, Ledger+5: mean integrated error of the current network at the end\endcsname{0.0386}\expandafter\gdef\csname valraw@s04:A, Ledger+5: mean integrated error of the current network at the end\endcsname{0.0386}
\expandafter\gdef\csname val@s04:A, Ledger+5: mean held-out MSE of the current network at the end\endcsname{0.0384}\expandafter\gdef\csname valraw@s04:A, Ledger+5: mean held-out MSE of the current network at the end\endcsname{0.0384}
\expandafter\gdef\csname val@s04:B, Ledger: mean integrated error of the current network at the start\endcsname{1.5925}\expandafter\gdef\csname valraw@s04:B, Ledger: mean integrated error of the current network at the start\endcsname{1.5925}
\expandafter\gdef\csname val@s04:B, Ledger: mean held-out MSE of the current network at the start\endcsname{1.6373}\expandafter\gdef\csname valraw@s04:B, Ledger: mean held-out MSE of the current network at the start\endcsname{1.6373}
\expandafter\gdef\csname val@s04:B, Ledger: mean integrated error of the current network at the middle\endcsname{0.8236}\expandafter\gdef\csname valraw@s04:B, Ledger: mean integrated error of the current network at the middle\endcsname{0.8236}
\expandafter\gdef\csname val@s04:B, Ledger: mean held-out MSE of the current network at the middle\endcsname{0.8600}\expandafter\gdef\csname valraw@s04:B, Ledger: mean held-out MSE of the current network at the middle\endcsname{0.8600}
\expandafter\gdef\csname val@s04:B, Ledger: mean integrated error of the current network at the end\endcsname{0.7678}\expandafter\gdef\csname valraw@s04:B, Ledger: mean integrated error of the current network at the end\endcsname{0.7678}
\expandafter\gdef\csname val@s04:B, Ledger: mean held-out MSE of the current network at the end\endcsname{0.7949}\expandafter\gdef\csname valraw@s04:B, Ledger: mean held-out MSE of the current network at the end\endcsname{0.7949}
\expandafter\gdef\csname val@s04:B, Ledger+5: mean integrated error of the current network at the start\endcsname{1.5925}\expandafter\gdef\csname valraw@s04:B, Ledger+5: mean integrated error of the current network at the start\endcsname{1.5925}
\expandafter\gdef\csname val@s04:B, Ledger+5: mean held-out MSE of the current network at the start\endcsname{1.6373}\expandafter\gdef\csname valraw@s04:B, Ledger+5: mean held-out MSE of the current network at the start\endcsname{1.6373}
\expandafter\gdef\csname val@s04:B, Ledger+5: mean integrated error of the current network at the middle\endcsname{0.8468}\expandafter\gdef\csname valraw@s04:B, Ledger+5: mean integrated error of the current network at the middle\endcsname{0.8468}
\expandafter\gdef\csname val@s04:B, Ledger+5: mean held-out MSE of the current network at the middle\endcsname{0.8836}\expandafter\gdef\csname valraw@s04:B, Ledger+5: mean held-out MSE of the current network at the middle\endcsname{0.8836}
\expandafter\gdef\csname val@s04:B, Ledger+5: mean integrated error of the current network at the end\endcsname{0.8230}\expandafter\gdef\csname valraw@s04:B, Ledger+5: mean integrated error of the current network at the end\endcsname{0.8230}
\expandafter\gdef\csname val@s04:B, Ledger+5: mean held-out MSE of the current network at the end\endcsname{0.8576}\expandafter\gdef\csname valraw@s04:B, Ledger+5: mean held-out MSE of the current network at the end\endcsname{0.8576}
\expandafter\gdef\csname val@s04:C, Ledger: mean integrated error of the current network at the start\endcsname{1.9902}\expandafter\gdef\csname valraw@s04:C, Ledger: mean integrated error of the current network at the start\endcsname{1.9902}
\expandafter\gdef\csname val@s04:C, Ledger: mean held-out MSE of the current network at the start\endcsname{1.9637}\expandafter\gdef\csname valraw@s04:C, Ledger: mean held-out MSE of the current network at the start\endcsname{1.9637}
\expandafter\gdef\csname val@s04:C, Ledger: mean integrated error of the current network at the middle\endcsname{0.0643}\expandafter\gdef\csname valraw@s04:C, Ledger: mean integrated error of the current network at the middle\endcsname{0.0643}
\expandafter\gdef\csname val@s04:C, Ledger: mean held-out MSE of the current network at the middle\endcsname{0.0624}\expandafter\gdef\csname valraw@s04:C, Ledger: mean held-out MSE of the current network at the middle\endcsname{0.0624}
\expandafter\gdef\csname val@s04:C, Ledger: mean integrated error of the current network at the end\endcsname{0.0499}\expandafter\gdef\csname valraw@s04:C, Ledger: mean integrated error of the current network at the end\endcsname{0.0499}
\expandafter\gdef\csname val@s04:C, Ledger: mean held-out MSE of the current network at the end\endcsname{0.0485}\expandafter\gdef\csname valraw@s04:C, Ledger: mean held-out MSE of the current network at the end\endcsname{0.0485}
\expandafter\gdef\csname val@s04:C, Ledger+5: mean integrated error of the current network at the start\endcsname{1.9902}\expandafter\gdef\csname valraw@s04:C, Ledger+5: mean integrated error of the current network at the start\endcsname{1.9902}
\expandafter\gdef\csname val@s04:C, Ledger+5: mean held-out MSE of the current network at the start\endcsname{1.9637}\expandafter\gdef\csname valraw@s04:C, Ledger+5: mean held-out MSE of the current network at the start\endcsname{1.9637}
\expandafter\gdef\csname val@s04:C, Ledger+5: mean integrated error of the current network at the middle\endcsname{0.0456}\expandafter\gdef\csname valraw@s04:C, Ledger+5: mean integrated error of the current network at the middle\endcsname{0.0456}
\expandafter\gdef\csname val@s04:C, Ledger+5: mean held-out MSE of the current network at the middle\endcsname{0.0443}\expandafter\gdef\csname valraw@s04:C, Ledger+5: mean held-out MSE of the current network at the middle\endcsname{0.0443}
\expandafter\gdef\csname val@s04:C, Ledger+5: mean integrated error of the current network at the end\endcsname{0.0228}\expandafter\gdef\csname valraw@s04:C, Ledger+5: mean integrated error of the current network at the end\endcsname{0.0228}
\expandafter\gdef\csname val@s04:C, Ledger+5: mean held-out MSE of the current network at the end\endcsname{0.0224}\expandafter\gdef\csname valraw@s04:C, Ledger+5: mean held-out MSE of the current network at the end\endcsname{0.0224}
\expandafter\gdef\csname val@s04:A, seed 42, Ledger, start\endcsname{1.262322}\expandafter\gdef\csname valraw@s04:A, seed 42, Ledger, start\endcsname{1.262322}
\expandafter\gdef\csname val@s04:A, seed 42, Ledger, middle\endcsname{0.080339}\expandafter\gdef\csname valraw@s04:A, seed 42, Ledger, middle\endcsname{0.080339}
\expandafter\gdef\csname val@s04:A, seed 42, Ledger, end\endcsname{0.032082}\expandafter\gdef\csname valraw@s04:A, seed 42, Ledger, end\endcsname{0.032082}
\expandafter\gdef\csname val@s04:A, seed 42, Ledger+5, start\endcsname{1.262322}\expandafter\gdef\csname valraw@s04:A, seed 42, Ledger+5, start\endcsname{1.262322}
\expandafter\gdef\csname val@s04:A, seed 42, Ledger+5, middle\endcsname{0.492608}\expandafter\gdef\csname valraw@s04:A, seed 42, Ledger+5, middle\endcsname{0.492608}
\expandafter\gdef\csname val@s04:A, seed 42, Ledger+5, end\endcsname{0.051457}\expandafter\gdef\csname valraw@s04:A, seed 42, Ledger+5, end\endcsname{0.051457}
\expandafter\gdef\csname val@s04:A, seed 235, Ledger, start\endcsname{3.731167}\expandafter\gdef\csname valraw@s04:A, seed 235, Ledger, start\endcsname{3.731167}
\expandafter\gdef\csname val@s04:A, seed 235, Ledger, middle\endcsname{0.056145}\expandafter\gdef\csname valraw@s04:A, seed 235, Ledger, middle\endcsname{0.056145}
\expandafter\gdef\csname val@s04:A, seed 235, Ledger, end\endcsname{0.033241}\expandafter\gdef\csname valraw@s04:A, seed 235, Ledger, end\endcsname{0.033241}
\expandafter\gdef\csname val@s04:A, seed 235, Ledger+5, start\endcsname{3.731167}\expandafter\gdef\csname valraw@s04:A, seed 235, Ledger+5, start\endcsname{3.731167}
\expandafter\gdef\csname val@s04:A, seed 235, Ledger+5, middle\endcsname{0.086720}\expandafter\gdef\csname valraw@s04:A, seed 235, Ledger+5, middle\endcsname{0.086720}
\expandafter\gdef\csname val@s04:A, seed 235, Ledger+5, end\endcsname{0.056917}\expandafter\gdef\csname valraw@s04:A, seed 235, Ledger+5, end\endcsname{0.056917}
\expandafter\gdef\csname val@s04:B, seed 42, Ledger, start\endcsname{1.549679}\expandafter\gdef\csname valraw@s04:B, seed 42, Ledger, start\endcsname{1.549679}
\expandafter\gdef\csname val@s04:B, seed 42, Ledger, middle\endcsname{0.852653}\expandafter\gdef\csname valraw@s04:B, seed 42, Ledger, middle\endcsname{0.852653}
\expandafter\gdef\csname val@s04:B, seed 42, Ledger, end\endcsname{0.768053}\expandafter\gdef\csname valraw@s04:B, seed 42, Ledger, end\endcsname{0.768053}
\expandafter\gdef\csname val@s04:B, seed 42, Ledger+5, start\endcsname{1.549679}\expandafter\gdef\csname valraw@s04:B, seed 42, Ledger+5, start\endcsname{1.549679}
\expandafter\gdef\csname val@s04:B, seed 42, Ledger+5, middle\endcsname{0.969058}\expandafter\gdef\csname valraw@s04:B, seed 42, Ledger+5, middle\endcsname{0.969058}
\expandafter\gdef\csname val@s04:B, seed 42, Ledger+5, end\endcsname{0.944945}\expandafter\gdef\csname valraw@s04:B, seed 42, Ledger+5, end\endcsname{0.944945}
\expandafter\gdef\csname val@s04:B, seed 235, Ledger, start\endcsname{3.201459}\expandafter\gdef\csname valraw@s04:B, seed 235, Ledger, start\endcsname{3.201459}
\expandafter\gdef\csname val@s04:B, seed 235, Ledger, middle\endcsname{0.768181}\expandafter\gdef\csname valraw@s04:B, seed 235, Ledger, middle\endcsname{0.768181}
\expandafter\gdef\csname val@s04:B, seed 235, Ledger, end\endcsname{0.744763}\expandafter\gdef\csname valraw@s04:B, seed 235, Ledger, end\endcsname{0.744763}
\expandafter\gdef\csname val@s04:B, seed 235, Ledger+5, start\endcsname{3.201459}\expandafter\gdef\csname valraw@s04:B, seed 235, Ledger+5, start\endcsname{3.201459}
\expandafter\gdef\csname val@s04:B, seed 235, Ledger+5, middle\endcsname{0.758214}\expandafter\gdef\csname valraw@s04:B, seed 235, Ledger+5, middle\endcsname{0.758214}
\expandafter\gdef\csname val@s04:B, seed 235, Ledger+5, end\endcsname{0.746816}\expandafter\gdef\csname valraw@s04:B, seed 235, Ledger+5, end\endcsname{0.746816}
\expandafter\gdef\csname val@s04:C, seed 42, Ledger, start\endcsname{2.761434}\expandafter\gdef\csname valraw@s04:C, seed 42, Ledger, start\endcsname{2.761434}
\expandafter\gdef\csname val@s04:C, seed 42, Ledger, middle\endcsname{0.029920}\expandafter\gdef\csname valraw@s04:C, seed 42, Ledger, middle\endcsname{0.029920}
\expandafter\gdef\csname val@s04:C, seed 42, Ledger, end\endcsname{0.018408}\expandafter\gdef\csname valraw@s04:C, seed 42, Ledger, end\endcsname{0.018408}
\expandafter\gdef\csname val@s04:C, seed 42, Ledger+5, start\endcsname{2.761434}\expandafter\gdef\csname valraw@s04:C, seed 42, Ledger+5, start\endcsname{2.761434}
\expandafter\gdef\csname val@s04:C, seed 42, Ledger+5, middle\endcsname{0.026330}\expandafter\gdef\csname valraw@s04:C, seed 42, Ledger+5, middle\endcsname{0.026330}
\expandafter\gdef\csname val@s04:C, seed 42, Ledger+5, end\endcsname{0.011824}\expandafter\gdef\csname valraw@s04:C, seed 42, Ledger+5, end\endcsname{0.011824}
\expandafter\gdef\csname val@s04:C, seed 235, Ledger, start\endcsname{3.327505}\expandafter\gdef\csname valraw@s04:C, seed 235, Ledger, start\endcsname{3.327505}
\expandafter\gdef\csname val@s04:C, seed 235, Ledger, middle\endcsname{0.096144}\expandafter\gdef\csname valraw@s04:C, seed 235, Ledger, middle\endcsname{0.096144}
\expandafter\gdef\csname val@s04:C, seed 235, Ledger, end\endcsname{0.090199}\expandafter\gdef\csname valraw@s04:C, seed 235, Ledger, end\endcsname{0.090199}
\expandafter\gdef\csname val@s04:C, seed 235, Ledger+5, start\endcsname{3.327505}\expandafter\gdef\csname valraw@s04:C, seed 235, Ledger+5, start\endcsname{3.327505}
\expandafter\gdef\csname val@s04:C, seed 235, Ledger+5, middle\endcsname{0.013328}\expandafter\gdef\csname valraw@s04:C, seed 235, Ledger+5, middle\endcsname{0.013328}
\expandafter\gdef\csname val@s04:C, seed 235, Ledger+5, end\endcsname{0.006809}\expandafter\gdef\csname valraw@s04:C, seed 235, Ledger+5, end\endcsname{0.006809}
\expandafter\gdef\csname val@s04:A, seed 42, Cyclic quadratic: last probe\endcsname{0.018405}\expandafter\gdef\csname valraw@s04:A, seed 42, Cyclic quadratic: last probe\endcsname{0.018405}
\expandafter\gdef\csname val@s04:A, seed 42, Cyclic quadratic: selected\endcsname{0.018405}\expandafter\gdef\csname valraw@s04:A, seed 42, Cyclic quadratic: selected\endcsname{0.018405}
\expandafter\gdef\csname val@s04:A, seed 42, Random quadratic: last probe\endcsname{0.037583}\expandafter\gdef\csname valraw@s04:A, seed 42, Random quadratic: last probe\endcsname{0.037583}
\expandafter\gdef\csname val@s04:A, seed 42, Random quadratic: selected\endcsname{0.030897}\expandafter\gdef\csname valraw@s04:A, seed 42, Random quadratic: selected\endcsname{0.030897}
\expandafter\gdef\csname val@s04:A, seed 42, Coordinate pattern: last probe\endcsname{0.019402}\expandafter\gdef\csname valraw@s04:A, seed 42, Coordinate pattern: last probe\endcsname{0.019402}
\expandafter\gdef\csname val@s04:A, seed 42, Coordinate pattern: selected\endcsname{0.018706}\expandafter\gdef\csname valraw@s04:A, seed 42, Coordinate pattern: selected\endcsname{0.018706}
\expandafter\gdef\csname val@s04:B, seed 233, Cyclic quadratic: last probe\endcsname{0.953155}\expandafter\gdef\csname valraw@s04:B, seed 233, Cyclic quadratic: last probe\endcsname{0.953155}
\expandafter\gdef\csname val@s04:B, seed 233, Cyclic quadratic: selected\endcsname{0.953155}\expandafter\gdef\csname valraw@s04:B, seed 233, Cyclic quadratic: selected\endcsname{0.953155}
\expandafter\gdef\csname val@s04:B, seed 233, Random quadratic: last probe\endcsname{0.926468}\expandafter\gdef\csname valraw@s04:B, seed 233, Random quadratic: last probe\endcsname{0.926468}
\expandafter\gdef\csname val@s04:B, seed 233, Random quadratic: selected\endcsname{0.922663}\expandafter\gdef\csname valraw@s04:B, seed 233, Random quadratic: selected\endcsname{0.922663}
\expandafter\gdef\csname val@s04:B, seed 233, Coordinate pattern: last probe\endcsname{0.949766}\expandafter\gdef\csname valraw@s04:B, seed 233, Coordinate pattern: last probe\endcsname{0.949766}
\expandafter\gdef\csname val@s04:B, seed 233, Coordinate pattern: selected\endcsname{0.945705}\expandafter\gdef\csname valraw@s04:B, seed 233, Coordinate pattern: selected\endcsname{0.945705}
\expandafter\gdef\csname val@s04:C, seed 235, Cyclic quadratic: last probe\endcsname{0.003390}\expandafter\gdef\csname valraw@s04:C, seed 235, Cyclic quadratic: last probe\endcsname{0.003390}
\expandafter\gdef\csname val@s04:C, seed 235, Cyclic quadratic: selected\endcsname{0.003390}\expandafter\gdef\csname valraw@s04:C, seed 235, Cyclic quadratic: selected\endcsname{0.003390}
\expandafter\gdef\csname val@s04:C, seed 235, Random quadratic: last probe\endcsname{0.025322}\expandafter\gdef\csname valraw@s04:C, seed 235, Random quadratic: last probe\endcsname{0.025322}
\expandafter\gdef\csname val@s04:C, seed 235, Random quadratic: selected\endcsname{0.025130}\expandafter\gdef\csname valraw@s04:C, seed 235, Random quadratic: selected\endcsname{0.025130}
\expandafter\gdef\csname val@s04:C, seed 235, Coordinate pattern: last probe\endcsname{0.005472}\expandafter\gdef\csname valraw@s04:C, seed 235, Coordinate pattern: last probe\endcsname{0.005472}
\expandafter\gdef\csname val@s04:C, seed 235, Coordinate pattern: selected\endcsname{0.005452}\expandafter\gdef\csname valraw@s04:C, seed 235, Coordinate pattern: selected\endcsname{0.005452}
\expandafter\gdef\csname val@s04:A, Ledger: mean integrated error of the selected network at the end\endcsname{0.0339}\expandafter\gdef\csname valraw@s04:A, Ledger: mean integrated error of the selected network at the end\endcsname{0.0339}
\expandafter\gdef\csname val@s04:A, Ledger+5: mean integrated error of the selected network at the end\endcsname{0.0386}\expandafter\gdef\csname valraw@s04:A, Ledger+5: mean integrated error of the selected network at the end\endcsname{0.0386}
\expandafter\gdef\csname val@s04:A, BOBYQA: mean integrated error of the selected network at the end\endcsname{0.0102}\expandafter\gdef\csname valraw@s04:A, BOBYQA: mean integrated error of the selected network at the end\endcsname{0.0102}
\expandafter\gdef\csname val@s04:A, Cyclic quadratic: mean integrated error of the selected network at the end\endcsname{0.0201}\expandafter\gdef\csname valraw@s04:A, Cyclic quadratic: mean integrated error of the selected network at the end\endcsname{0.0201}
\expandafter\gdef\csname val@s04:A, Random quadratic: mean integrated error of the selected network at the end\endcsname{0.0269}\expandafter\gdef\csname valraw@s04:A, Random quadratic: mean integrated error of the selected network at the end\endcsname{0.0269}
\expandafter\gdef\csname val@s04:A, Coordinate pattern: mean integrated error of the selected network at the end\endcsname{0.0192}\expandafter\gdef\csname valraw@s04:A, Coordinate pattern: mean integrated error of the selected network at the end\endcsname{0.0192}
\expandafter\gdef\csname val@s04:A, NES: mean integrated error of the selected network at the end\endcsname{0.1110}\expandafter\gdef\csname valraw@s04:A, NES: mean integrated error of the selected network at the end\endcsname{0.1110}
\expandafter\gdef\csname val@s04:A, SPSA: mean integrated error of the selected network at the end\endcsname{0.6076}\expandafter\gdef\csname valraw@s04:A, SPSA: mean integrated error of the selected network at the end\endcsname{0.6076}
\expandafter\gdef\csname val@s04:A, CMA-ES: mean integrated error of the selected network at the end\endcsname{0.0368}\expandafter\gdef\csname valraw@s04:A, CMA-ES: mean integrated error of the selected network at the end\endcsname{0.0368}
\expandafter\gdef\csname val@s04:A, Local random: mean integrated error of the selected network at the end\endcsname{0.0270}\expandafter\gdef\csname valraw@s04:A, Local random: mean integrated error of the selected network at the end\endcsname{0.0270}
\expandafter\gdef\csname val@s04:A, TuRBO-1: mean integrated error of the selected network at the end\endcsname{0.0348}\expandafter\gdef\csname valraw@s04:A, TuRBO-1: mean integrated error of the selected network at the end\endcsname{0.0348}
\expandafter\gdef\csname val@s04:A, Adam: mean integrated error of the selected network at the end\endcsname{0.0094}\expandafter\gdef\csname valraw@s04:A, Adam: mean integrated error of the selected network at the end\endcsname{0.0094}
\expandafter\gdef\csname val@s04:A, L-BFGS: mean integrated error of the selected network at the end\endcsname{0.0133}\expandafter\gdef\csname valraw@s04:A, L-BFGS: mean integrated error of the selected network at the end\endcsname{0.0133}
\expandafter\gdef\csname val@s04:B, Ledger: mean integrated error of the selected network at the end\endcsname{0.7678}\expandafter\gdef\csname valraw@s04:B, Ledger: mean integrated error of the selected network at the end\endcsname{0.7678}
\expandafter\gdef\csname val@s04:B, Ledger+5: mean integrated error of the selected network at the end\endcsname{0.8230}\expandafter\gdef\csname valraw@s04:B, Ledger+5: mean integrated error of the selected network at the end\endcsname{0.8230}
\expandafter\gdef\csname val@s04:B, BOBYQA: mean integrated error of the selected network at the end\endcsname{0.6574}\expandafter\gdef\csname valraw@s04:B, BOBYQA: mean integrated error of the selected network at the end\endcsname{0.6574}
\expandafter\gdef\csname val@s04:B, Cyclic quadratic: mean integrated error of the selected network at the end\endcsname{0.8494}\expandafter\gdef\csname valraw@s04:B, Cyclic quadratic: mean integrated error of the selected network at the end\endcsname{0.8494}
\expandafter\gdef\csname val@s04:B, Random quadratic: mean integrated error of the selected network at the end\endcsname{0.8641}\expandafter\gdef\csname valraw@s04:B, Random quadratic: mean integrated error of the selected network at the end\endcsname{0.8641}
\expandafter\gdef\csname val@s04:B, Coordinate pattern: mean integrated error of the selected network at the end\endcsname{0.8598}\expandafter\gdef\csname valraw@s04:B, Coordinate pattern: mean integrated error of the selected network at the end\endcsname{0.8598}
\expandafter\gdef\csname val@s04:B, NES: mean integrated error of the selected network at the end\endcsname{0.9821}\expandafter\gdef\csname valraw@s04:B, NES: mean integrated error of the selected network at the end\endcsname{0.9821}
\expandafter\gdef\csname val@s04:B, SPSA: mean integrated error of the selected network at the end\endcsname{0.9932}\expandafter\gdef\csname valraw@s04:B, SPSA: mean integrated error of the selected network at the end\endcsname{0.9932}
\expandafter\gdef\csname val@s04:B, CMA-ES: mean integrated error of the selected network at the end\endcsname{0.8751}\expandafter\gdef\csname valraw@s04:B, CMA-ES: mean integrated error of the selected network at the end\endcsname{0.8751}
\expandafter\gdef\csname val@s04:B, Local random: mean integrated error of the selected network at the end\endcsname{0.8796}\expandafter\gdef\csname valraw@s04:B, Local random: mean integrated error of the selected network at the end\endcsname{0.8796}
\expandafter\gdef\csname val@s04:B, TuRBO-1: mean integrated error of the selected network at the end\endcsname{0.8312}\expandafter\gdef\csname valraw@s04:B, TuRBO-1: mean integrated error of the selected network at the end\endcsname{0.8312}
\expandafter\gdef\csname val@s04:B, Adam: mean integrated error of the selected network at the end\endcsname{0.8105}\expandafter\gdef\csname valraw@s04:B, Adam: mean integrated error of the selected network at the end\endcsname{0.8105}
\expandafter\gdef\csname val@s04:B, L-BFGS: mean integrated error of the selected network at the end\endcsname{0.5868}\expandafter\gdef\csname valraw@s04:B, L-BFGS: mean integrated error of the selected network at the end\endcsname{0.5868}
\expandafter\gdef\csname val@s04:C, Ledger: mean integrated error of the selected network at the end\endcsname{0.0499}\expandafter\gdef\csname valraw@s04:C, Ledger: mean integrated error of the selected network at the end\endcsname{0.0499}
\expandafter\gdef\csname val@s04:C, Ledger+5: mean integrated error of the selected network at the end\endcsname{0.0228}\expandafter\gdef\csname valraw@s04:C, Ledger+5: mean integrated error of the selected network at the end\endcsname{0.0228}
\expandafter\gdef\csname val@s04:C, BOBYQA: mean integrated error of the selected network at the end\endcsname{0.0025}\expandafter\gdef\csname valraw@s04:C, BOBYQA: mean integrated error of the selected network at the end\endcsname{0.0025}
\expandafter\gdef\csname val@s04:C, Cyclic quadratic: mean integrated error of the selected network at the end\endcsname{0.0030}\expandafter\gdef\csname valraw@s04:C, Cyclic quadratic: mean integrated error of the selected network at the end\endcsname{0.0030}
\expandafter\gdef\csname val@s04:C, Random quadratic: mean integrated error of the selected network at the end\endcsname{0.0062}\expandafter\gdef\csname valraw@s04:C, Random quadratic: mean integrated error of the selected network at the end\endcsname{0.0062}
\expandafter\gdef\csname val@s04:C, Coordinate pattern: mean integrated error of the selected network at the end\endcsname{0.0029}\expandafter\gdef\csname valraw@s04:C, Coordinate pattern: mean integrated error of the selected network at the end\endcsname{0.0029}
\expandafter\gdef\csname val@s04:C, NES: mean integrated error of the selected network at the end\endcsname{0.0533}\expandafter\gdef\csname valraw@s04:C, NES: mean integrated error of the selected network at the end\endcsname{0.0533}
\expandafter\gdef\csname val@s04:C, SPSA: mean integrated error of the selected network at the end\endcsname{0.2551}\expandafter\gdef\csname valraw@s04:C, SPSA: mean integrated error of the selected network at the end\endcsname{0.2551}
\expandafter\gdef\csname val@s04:C, CMA-ES: mean integrated error of the selected network at the end\endcsname{0.0125}\expandafter\gdef\csname valraw@s04:C, CMA-ES: mean integrated error of the selected network at the end\endcsname{0.0125}
\expandafter\gdef\csname val@s04:C, Local random: mean integrated error of the selected network at the end\endcsname{0.0174}\expandafter\gdef\csname valraw@s04:C, Local random: mean integrated error of the selected network at the end\endcsname{0.0174}
\expandafter\gdef\csname val@s04:C, TuRBO-1: mean integrated error of the selected network at the end\endcsname{0.0086}\expandafter\gdef\csname valraw@s04:C, TuRBO-1: mean integrated error of the selected network at the end\endcsname{0.0086}
\expandafter\gdef\csname val@s04:C, Adam: mean integrated error of the selected network at the end\endcsname{0.0018}\expandafter\gdef\csname valraw@s04:C, Adam: mean integrated error of the selected network at the end\endcsname{0.0018}
\expandafter\gdef\csname val@s04:C, L-BFGS: mean integrated error of the selected network at the end\endcsname{0.0009}\expandafter\gdef\csname valraw@s04:C, L-BFGS: mean integrated error of the selected network at the end\endcsname{0.0009}
\expandafter\gdef\csname val@s04:A: largest slope of the standardized target on -1, 1\endcsname{14.2}\expandafter\gdef\csname valraw@s04:A: largest slope of the standardized target on -1, 1\endcsname{14.2}
\expandafter\gdef\csname val@s04:B: largest slope of the standardized target on -1, 1\endcsname{38.6}\expandafter\gdef\csname valraw@s04:B: largest slope of the standardized target on -1, 1\endcsname{38.6}
\expandafter\gdef\csname val@s04:C: largest slope of the standardized target on -1, 1\endcsname{4.8}\expandafter\gdef\csname valraw@s04:C: largest slope of the standardized target on -1, 1\endcsname{4.8}
\expandafter\gdef\csname val@s04:largest slope of an initial network on -1, 1\endcsname{2.8}\expandafter\gdef\csname valraw@s04:largest slope of an initial network on -1, 1\endcsname{2.8}
\expandafter\gdef\csname val@s04:A: smallest median steepness of the selected network among the 11 conditions other than NES and SPSA\endcsname{11.2}\expandafter\gdef\csname valraw@s04:A: smallest median steepness of the selected network among the 11 conditions other than NES and SPSA\endcsname{11.2}
\expandafter\gdef\csname val@s04:A: largest median steepness of the selected network among the 11 conditions other than NES and SPSA\endcsname{14.6}\expandafter\gdef\csname valraw@s04:A: largest median steepness of the selected network among the 11 conditions other than NES and SPSA\endcsname{14.6}
\expandafter\gdef\csname val@s04:A, NES: median steepness of the selected network\endcsname{7.4}\expandafter\gdef\csname valraw@s04:A, NES: median steepness of the selected network\endcsname{7.4}
\expandafter\gdef\csname val@s04:A, SPSA: median steepness of the selected network\endcsname{1.9}\expandafter\gdef\csname valraw@s04:A, SPSA: median steepness of the selected network\endcsname{1.9}
\expandafter\gdef\csname val@s04:C: smallest median steepness of the selected network among the 13 conditions\endcsname{2.6}\expandafter\gdef\csname valraw@s04:C: smallest median steepness of the selected network among the 13 conditions\endcsname{2.6}
\expandafter\gdef\csname val@s04:C: largest median steepness of the selected network among the 13 conditions\endcsname{4.5}\expandafter\gdef\csname valraw@s04:C: largest median steepness of the selected network among the 13 conditions\endcsname{4.5}
\expandafter\gdef\csname val@s04:B, Ledger: median steepness of the selected network\endcsname{20.9}\expandafter\gdef\csname valraw@s04:B, Ledger: median steepness of the selected network\endcsname{20.9}
\expandafter\gdef\csname val@s04:B, Ledger+5: median steepness of the selected network\endcsname{26.2}\expandafter\gdef\csname valraw@s04:B, Ledger+5: median steepness of the selected network\endcsname{26.2}
\expandafter\gdef\csname val@s04:B, BOBYQA: median steepness of the selected network\endcsname{19.3}\expandafter\gdef\csname valraw@s04:B, BOBYQA: median steepness of the selected network\endcsname{19.3}
\expandafter\gdef\csname val@s04:B, Adam: median steepness of the selected network\endcsname{18.0}\expandafter\gdef\csname valraw@s04:B, Adam: median steepness of the selected network\endcsname{18.0}
\expandafter\gdef\csname val@s04:B, L-BFGS: median steepness of the selected network\endcsname{50.0}\expandafter\gdef\csname valraw@s04:B, L-BFGS: median steepness of the selected network\endcsname{50.0}
\expandafter\gdef\csname val@s04:B: smallest median steepness of the selected network among the other eight derivative-free methods\endcsname{0.9}\expandafter\gdef\csname valraw@s04:B: smallest median steepness of the selected network among the other eight derivative-free methods\endcsname{0.9}
\expandafter\gdef\csname val@s04:B: largest median steepness of the selected network among the other eight derivative-free methods\endcsname{5.0}\expandafter\gdef\csname valraw@s04:B: largest median steepness of the selected network among the other eight derivative-free methods\endcsname{5.0}
\expandafter\gdef\csname val@s04:A: rank correlation between the steepness of the selected network and its loss over the 78 runs\endcsname{-0.73}\expandafter\gdef\csname valraw@s04:A: rank correlation between the steepness of the selected network and its loss over the 78 runs\endcsname{-0.73}
\expandafter\gdef\csname val@s04:B: rank correlation between the steepness of the selected network and its loss over the 78 runs\endcsname{-0.83}\expandafter\gdef\csname valraw@s04:B: rank correlation between the steepness of the selected network and its loss over the 78 runs\endcsname{-0.83}
\expandafter\gdef\csname val@s04:C: rank correlation between the steepness of the selected network and its loss over the 78 runs\endcsname{-0.56}\expandafter\gdef\csname valraw@s04:C: rank correlation between the steepness of the selected network and its loss over the 78 runs\endcsname{-0.56}
\expandafter\gdef\csname val@s05:rows of the candidate table\endcsname{15,886}\expandafter\gdef\csname valraw@s05:rows of the candidate table\endcsname{15886}
\expandafter\gdef\csname val@s05:single-coordinate updates with an eligible three-point history\endcsname{17,248}\expandafter\gdef\csname valraw@s05:single-coordinate updates with an eligible three-point history\endcsname{17248}
\expandafter\gdef\csname val@s05:of these, proposals that revisit an earlier complete vector\endcsname{1,362}\expandafter\gdef\csname valraw@s05:of these, proposals that revisit an earlier complete vector\endcsname{1362}
\expandafter\gdef\csname val@s05:previously unevaluated proposals\endcsname{15,886}\expandafter\gdef\csname valraw@s05:previously unevaluated proposals\endcsname{15886}
\expandafter\gdef\csname val@s05:recomputed quadratic and reverse candidate values that differ from the table\endcsname{0}\expandafter\gdef\csname valraw@s05:recomputed quadratic and reverse candidate values that differ from the table\endcsname{0}
\expandafter\gdef\csname val@s05:activation-stable proposals\endcsname{10,557}\expandafter\gdef\csname valraw@s05:activation-stable proposals\endcsname{10557}
\expandafter\gdef\csname val@s05:activation-crossing proposals\endcsname{5,329}\expandafter\gdef\csname valraw@s05:activation-crossing proposals\endcsname{5329}
\expandafter\gdef\csname val@s05:median share of updates where the quadratic predicts better than the line\endcsname{96.43}\expandafter\gdef\csname valraw@s05:median share of updates where the quadratic predicts better than the line\endcsname{96.43}
\expandafter\gdef\csname val@s05:linear fit: median normalized prediction error 1e-4\endcsname{0.31}\expandafter\gdef\csname valraw@s05:linear fit: median normalized prediction error 1e-4\endcsname{0.31}
\expandafter\gdef\csname val@s05:quadratic fit: median normalized prediction error 1e-7\endcsname{0.50}\expandafter\gdef\csname valraw@s05:quadratic fit: median normalized prediction error 1e-7\endcsname{0.50}
\expandafter\gdef\csname val@s05:quadratic error with fixed activations 1e-8\endcsname{1.37}\expandafter\gdef\csname valraw@s05:quadratic error with fixed activations 1e-8\endcsname{1.37}
\expandafter\gdef\csname val@s05:quadratic error across an activation boundary 1e-6\endcsname{2.62}\expandafter\gdef\csname valraw@s05:quadratic error across an activation boundary 1e-6\endcsname{2.62}
\expandafter\gdef\csname val@s05:proposals where the linear and positive-curvature quadratic models disagree in direction\endcsname{3,965}\expandafter\gdef\csname valraw@s05:proposals where the linear and positive-curvature quadratic models disagree in direction\endcsname{3965}
\expandafter\gdef\csname val@s05:of these, the actual direction agrees with the quadratic\endcsname{2,760}\expandafter\gdef\csname valraw@s05:of these, the actual direction agrees with the quadratic\endcsname{2760}
\expandafter\gdef\csname val@s05:share\endcsname{69.61}\expandafter\gdef\csname valraw@s05:share\endcsname{69.61}
\expandafter\gdef\csname val@s05:T=608 changes hidden bias b 1 flat index 9\endcsname{9}\expandafter\gdef\csname valraw@s05:T=608 changes hidden bias b 1 flat index 9\endcsname{9}
\expandafter\gdef\csname val@s05:history bias 0.310\endcsname{0.310}\expandafter\gdef\csname valraw@s05:history bias 0.310\endcsname{0.310}
\expandafter\gdef\csname val@s05:its loss\endcsname{0.07953294}\expandafter\gdef\csname valraw@s05:its loss\endcsname{0.07953294}
\expandafter\gdef\csname val@s05:history bias 0.312\endcsname{0.312}\expandafter\gdef\csname valraw@s05:history bias 0.312\endcsname{0.312}
\expandafter\gdef\csname val@s05:its loss 2\endcsname{0.07951236}\expandafter\gdef\csname valraw@s05:its loss 2\endcsname{0.07951236}
\expandafter\gdef\csname val@s05:history bias 0.314\endcsname{0.314}\expandafter\gdef\csname valraw@s05:history bias 0.314\endcsname{0.314}
\expandafter\gdef\csname val@s05:its loss 3\endcsname{0.07949804}\expandafter\gdef\csname valraw@s05:its loss 3\endcsname{0.07949804}
\expandafter\gdef\csname val@s05:submitted bias\endcsname{0.317}\expandafter\gdef\csname valraw@s05:submitted bias\endcsname{0.317}
\expandafter\gdef\csname val@s05:measured loss\endcsname{0.07948618}\expandafter\gdef\csname valraw@s05:measured loss\endcsname{0.07948618}
\expandafter\gdef\csname val@s05:post hoc quadratic prediction error 1e-6\endcsname{2.11}\expandafter\gdef\csname valraw@s05:post hoc quadratic prediction error 1e-6\endcsname{2.11}
\expandafter\gdef\csname val@s05:states with identical history losses, where the slope-sign rule is undefined\endcsname{3}\expandafter\gdef\csname valraw@s05:states with identical history losses, where the slope-sign rule is undefined\endcsname{3}
\expandafter\gdef\csname val@s05:states where the rule is defined\endcsname{15,883}\expandafter\gdef\csname valraw@s05:states where the rule is defined\endcsname{15883}
\expandafter\gdef\csname val@s05:Actual LLM / reverse step, strict wins\endcsname{13,929}\expandafter\gdef\csname valraw@s05:Actual LLM / reverse step, strict wins\endcsname{13929}
\expandafter\gdef\csname val@s05:Actual LLM / reverse step, strict ties\endcsname{302}\expandafter\gdef\csname valraw@s05:Actual LLM / reverse step, strict ties\endcsname{302}
\expandafter\gdef\csname val@s05:Actual LLM / reverse step, strict losses\endcsname{1,655}\expandafter\gdef\csname valraw@s05:Actual LLM / reverse step, strict losses\endcsname{1655}
\expandafter\gdef\csname val@s05:Actual LLM / reverse step, tolerance wins\endcsname{13,072}\expandafter\gdef\csname valraw@s05:Actual LLM / reverse step, tolerance wins\endcsname{13072}
\expandafter\gdef\csname val@s05:Actual LLM / reverse step, tolerance ties\endcsname{1,531}\expandafter\gdef\csname valraw@s05:Actual LLM / reverse step, tolerance ties\endcsname{1531}
\expandafter\gdef\csname val@s05:Actual LLM / reverse step, tolerance losses\endcsname{1,283}\expandafter\gdef\csname valraw@s05:Actual LLM / reverse step, tolerance losses\endcsname{1283}
\expandafter\gdef\csname val@s05:Slope-sign rule / its reverse step, strict wins\endcsname{15,155}\expandafter\gdef\csname valraw@s05:Slope-sign rule / its reverse step, strict wins\endcsname{15155}
\expandafter\gdef\csname val@s05:Slope-sign rule / its reverse step, strict ties\endcsname{301}\expandafter\gdef\csname valraw@s05:Slope-sign rule / its reverse step, strict ties\endcsname{301}
\expandafter\gdef\csname val@s05:Slope-sign rule / its reverse step, strict losses\endcsname{427}\expandafter\gdef\csname valraw@s05:Slope-sign rule / its reverse step, strict losses\endcsname{427}
\expandafter\gdef\csname val@s05:Slope-sign rule / its reverse step, tolerance wins\endcsname{14,149}\expandafter\gdef\csname valraw@s05:Slope-sign rule / its reverse step, tolerance wins\endcsname{14149}
\expandafter\gdef\csname val@s05:Slope-sign rule / its reverse step, tolerance ties\endcsname{1,530}\expandafter\gdef\csname valraw@s05:Slope-sign rule / its reverse step, tolerance ties\endcsname{1530}
\expandafter\gdef\csname val@s05:Slope-sign rule / its reverse step, tolerance losses\endcsname{204}\expandafter\gdef\csname valraw@s05:Slope-sign rule / its reverse step, tolerance losses\endcsname{204}
\expandafter\gdef\csname val@s05:Actual LLM / current state, strict wins\endcsname{12,154}\expandafter\gdef\csname valraw@s05:Actual LLM / current state, strict wins\endcsname{12154}
\expandafter\gdef\csname val@s05:Actual LLM / current state, strict ties\endcsname{356}\expandafter\gdef\csname valraw@s05:Actual LLM / current state, strict ties\endcsname{356}
\expandafter\gdef\csname val@s05:Actual LLM / current state, strict losses\endcsname{3,376}\expandafter\gdef\csname valraw@s05:Actual LLM / current state, strict losses\endcsname{3376}
\expandafter\gdef\csname val@s05:Actual LLM / current state, tolerance wins\endcsname{11,238}\expandafter\gdef\csname valraw@s05:Actual LLM / current state, tolerance wins\endcsname{11238}
\expandafter\gdef\csname val@s05:Actual LLM / current state, tolerance ties\endcsname{1,822}\expandafter\gdef\csname valraw@s05:Actual LLM / current state, tolerance ties\endcsname{1822}
\expandafter\gdef\csname val@s05:Actual LLM / current state, tolerance losses\endcsname{2,826}\expandafter\gdef\csname valraw@s05:Actual LLM / current state, tolerance losses\endcsname{2826}
\expandafter\gdef\csname val@s05:Three-point / actual LLM, strict wins\endcsname{11,012}\expandafter\gdef\csname valraw@s05:Three-point / actual LLM, strict wins\endcsname{11012}
\expandafter\gdef\csname val@s05:Three-point / actual LLM, strict ties\endcsname{1,898}\expandafter\gdef\csname valraw@s05:Three-point / actual LLM, strict ties\endcsname{1898}
\expandafter\gdef\csname val@s05:Three-point / actual LLM, strict losses\endcsname{2,976}\expandafter\gdef\csname valraw@s05:Three-point / actual LLM, strict losses\endcsname{2976}
\expandafter\gdef\csname val@s05:Three-point / actual LLM, tolerance wins\endcsname{8,922}\expandafter\gdef\csname valraw@s05:Three-point / actual LLM, tolerance wins\endcsname{8922}
\expandafter\gdef\csname val@s05:Three-point / actual LLM, tolerance ties\endcsname{5,132}\expandafter\gdef\csname valraw@s05:Three-point / actual LLM, tolerance ties\endcsname{5132}
\expandafter\gdef\csname val@s05:Three-point / actual LLM, tolerance losses\endcsname{1,832}\expandafter\gdef\csname valraw@s05:Three-point / actual LLM, tolerance losses\endcsname{1832}
\expandafter\gdef\csname val@s05:Three-point / current state, strict wins\endcsname{14,292}\expandafter\gdef\csname valraw@s05:Three-point / current state, strict wins\endcsname{14292}
\expandafter\gdef\csname val@s05:Three-point / current state, strict ties\endcsname{650}\expandafter\gdef\csname valraw@s05:Three-point / current state, strict ties\endcsname{650}
\expandafter\gdef\csname val@s05:Three-point / current state, strict losses\endcsname{944}\expandafter\gdef\csname valraw@s05:Three-point / current state, strict losses\endcsname{944}
\expandafter\gdef\csname val@s05:Three-point / current state, tolerance wins\endcsname{12,896}\expandafter\gdef\csname valraw@s05:Three-point / current state, tolerance wins\endcsname{12896}
\expandafter\gdef\csname val@s05:Three-point / current state, tolerance ties\endcsname{2,539}\expandafter\gdef\csname valraw@s05:Three-point / current state, tolerance ties\endcsname{2539}
\expandafter\gdef\csname val@s05:Three-point / current state, tolerance losses\endcsname{451}\expandafter\gdef\csname valraw@s05:Three-point / current state, tolerance losses\endcsname{451}
\expandafter\gdef\csname val@s05:Prior best / actual LLM, strict wins\endcsname{3,946}\expandafter\gdef\csname valraw@s05:Prior best / actual LLM, strict wins\endcsname{3946}
\expandafter\gdef\csname val@s05:Prior best / actual LLM, strict ties\endcsname{511}\expandafter\gdef\csname valraw@s05:Prior best / actual LLM, strict ties\endcsname{511}
\expandafter\gdef\csname val@s05:Prior best / actual LLM, strict losses\endcsname{11,429}\expandafter\gdef\csname valraw@s05:Prior best / actual LLM, strict losses\endcsname{11429}
\expandafter\gdef\csname val@s05:Prior best / actual LLM, tolerance wins\endcsname{3,221}\expandafter\gdef\csname valraw@s05:Prior best / actual LLM, tolerance wins\endcsname{3221}
\expandafter\gdef\csname val@s05:Prior best / actual LLM, tolerance ties\endcsname{2,384}\expandafter\gdef\csname valraw@s05:Prior best / actual LLM, tolerance ties\endcsname{2384}
\expandafter\gdef\csname val@s05:Prior best / actual LLM, tolerance losses\endcsname{10,281}\expandafter\gdef\csname valraw@s05:Prior best / actual LLM, tolerance losses\endcsname{10281}
\expandafter\gdef\csname val@s05:Clipped LLM / actual LLM, strict wins\endcsname{274}\expandafter\gdef\csname valraw@s05:Clipped LLM / actual LLM, strict wins\endcsname{274}
\expandafter\gdef\csname val@s05:Clipped LLM / actual LLM, strict ties\endcsname{14,427}\expandafter\gdef\csname valraw@s05:Clipped LLM / actual LLM, strict ties\endcsname{14427}
\expandafter\gdef\csname val@s05:Clipped LLM / actual LLM, strict losses\endcsname{1,185}\expandafter\gdef\csname valraw@s05:Clipped LLM / actual LLM, strict losses\endcsname{1185}
\expandafter\gdef\csname val@s05:Clipped LLM / actual LLM, tolerance wins\endcsname{260}\expandafter\gdef\csname valraw@s05:Clipped LLM / actual LLM, tolerance wins\endcsname{260}
\expandafter\gdef\csname val@s05:Clipped LLM / actual LLM, tolerance ties\endcsname{14,498}\expandafter\gdef\csname valraw@s05:Clipped LLM / actual LLM, tolerance ties\endcsname{14498}
\expandafter\gdef\csname val@s05:Clipped LLM / actual LLM, tolerance losses\endcsname{1,128}\expandafter\gdef\csname valraw@s05:Clipped LLM / actual LLM, tolerance losses\endcsname{1128}
\expandafter\gdef\csname val@s05:Three-point / clipped LLM, strict wins\endcsname{10,909}\expandafter\gdef\csname valraw@s05:Three-point / clipped LLM, strict wins\endcsname{10909}
\expandafter\gdef\csname val@s05:Three-point / clipped LLM, strict ties\endcsname{3,171}\expandafter\gdef\csname valraw@s05:Three-point / clipped LLM, strict ties\endcsname{3171}
\expandafter\gdef\csname val@s05:Three-point / clipped LLM, strict losses\endcsname{1,806}\expandafter\gdef\csname valraw@s05:Three-point / clipped LLM, strict losses\endcsname{1806}
\expandafter\gdef\csname val@s05:Three-point / clipped LLM, tolerance wins\endcsname{8,821}\expandafter\gdef\csname valraw@s05:Three-point / clipped LLM, tolerance wins\endcsname{8821}
\expandafter\gdef\csname val@s05:Three-point / clipped LLM, tolerance ties\endcsname{6,356}\expandafter\gdef\csname valraw@s05:Three-point / clipped LLM, tolerance ties\endcsname{6356}
\expandafter\gdef\csname val@s05:Three-point / clipped LLM, tolerance losses\endcsname{709}\expandafter\gdef\csname valraw@s05:Three-point / clipped LLM, tolerance losses\endcsname{709}
\expandafter\gdef\csname val@s05:joint record, strict\endcsname{10,069}\expandafter\gdef\csname valraw@s05:joint record, strict\endcsname{10069}
\expandafter\gdef\csname val@s05:joint record, tolerance\endcsname{7,738}\expandafter\gdef\csname valraw@s05:joint record, tolerance\endcsname{7738}
\expandafter\gdef\csname val@s05:actual beats reversal\endcsname{87.68}\expandafter\gdef\csname valraw@s05:actual beats reversal\endcsname{87.68}
\expandafter\gdef\csname val@s05:rule beats its reversal\endcsname{95.40}\expandafter\gdef\csname valraw@s05:rule beats its reversal\endcsname{95.40}
\expandafter\gdef\csname val@s05:actual lowers the current loss\endcsname{76.51}\expandafter\gdef\csname valraw@s05:actual lowers the current loss\endcsname{76.51}
\expandafter\gdef\csname val@s05:three-point beats actual\endcsname{69.32}\expandafter\gdef\csname valraw@s05:three-point beats actual\endcsname{69.32}
\expandafter\gdef\csname val@s05:Section 5.2 joint record, strict\endcsname{63.38}\expandafter\gdef\csname valraw@s05:Section 5.2 joint record, strict\endcsname{63.38}
\expandafter\gdef\csname val@s05:Section 5.2 joint record, tolerance\endcsname{48.71}\expandafter\gdef\csname valraw@s05:Section 5.2 joint record, tolerance\endcsname{48.71}
\expandafter\gdef\csname val@s05:share of all valid updates covered\endcsname{31.5}\expandafter\gdef\csname valraw@s05:share of all valid updates covered\endcsname{31.5}
\expandafter\gdef\csname val@s05:single-coordinate updates outside the comparison\endcsname{15,387}\expandafter\gdef\csname valraw@s05:single-coordinate updates outside the comparison\endcsname{15387}
\expandafter\gdef\csname val@s05:LLM direction agrees with the slope-sign rule\endcsname{14,261}\expandafter\gdef\csname valraw@s05:LLM direction agrees with the slope-sign rule\endcsname{14261}
\expandafter\gdef\csname val@s05:share of the states where the rule is defined\endcsname{89.79}\expandafter\gdef\csname valraw@s05:share of the states where the rule is defined\endcsname{89.79}
\expandafter\gdef\csname val@s05:departures from the rule\endcsname{1,622}\expandafter\gdef\csname valraw@s05:departures from the rule\endcsname{1622}
\expandafter\gdef\csname val@s05:departures where the LLM direction is better\endcsname{157}\expandafter\gdef\csname valraw@s05:departures where the LLM direction is better\endcsname{157}
\expandafter\gdef\csname val@s05:departures where it is worse\endcsname{1,383}\expandafter\gdef\csname valraw@s05:departures where it is worse\endcsname{1383}
\expandafter\gdef\csname val@s05:departures that tie\endcsname{82}\expandafter\gdef\csname valraw@s05:departures that tie\endcsname{82}
\expandafter\gdef\csname val@s05:per-trajectory rate of beating the reversal: minimum\endcsname{82.13}\expandafter\gdef\csname valraw@s05:per-trajectory rate of beating the reversal: minimum\endcsname{82.13}
\expandafter\gdef\csname val@s05:maximum\endcsname{93.33}\expandafter\gdef\csname valraw@s05:maximum\endcsname{93.33}
\expandafter\gdef\csname val@s05:median\endcsname{87.36}\expandafter\gdef\csname valraw@s05:median\endcsname{87.36}
\expandafter\gdef\csname val@s05:material joint records: median relative improvement over the prior best\endcsname{0.04551}\expandafter\gdef\csname valraw@s05:material joint records: median relative improvement over the prior best\endcsname{0.04551}
\expandafter\gdef\csname val@s05:first quartile\endcsname{0.0057}\expandafter\gdef\csname valraw@s05:first quartile\endcsname{0.0057}
\expandafter\gdef\csname val@s05:third quartile\endcsname{0.2802}\expandafter\gdef\csname valraw@s05:third quartile\endcsname{0.2802}
\expandafter\gdef\csname val@s05:five largest advantages over the actual action: share of all positive advantage\endcsname{74.41}\expandafter\gdef\csname valraw@s05:five largest advantages over the actual action: share of all positive advantage\endcsname{74.41}
\expandafter\gdef\csname val@s05:largest advantage alone\endcsname{46.50}\expandafter\gdef\csname valraw@s05:largest advantage alone\endcsname{46.50}
\expandafter\gdef\csname val@s05:extreme case: actual loss\endcsname{8.972872}\expandafter\gdef\csname valraw@s05:extreme case: actual loss\endcsname{8.972872}
\expandafter\gdef\csname val@s05:extreme case: current loss\endcsname{0.860642}\expandafter\gdef\csname valraw@s05:extreme case: current loss\endcsname{0.860642}
\expandafter\gdef\csname val@s05:extreme case: three-point loss\endcsname{0.860630}\expandafter\gdef\csname valraw@s05:extreme case: three-point loss\endcsname{0.860630}
\expandafter\gdef\csname val@s05:joint records: largest gain over the prior best, share\endcsname{1.59}\expandafter\gdef\csname valraw@s05:joint records: largest gain over the prior best, share\endcsname{1.59}
\expandafter\gdef\csname val@s05:joint records: ten largest gains, share\endcsname{8.75}\expandafter\gdef\csname valraw@s05:joint records: ten largest gains, share\endcsname{8.75}
\expandafter\gdef\csname val@s05:actual proposals outside the bounded interval\endcsname{1,534}\expandafter\gdef\csname valraw@s05:actual proposals outside the bounded interval\endcsname{1534}
\expandafter\gdef\csname val@s05:clipping those proposals: improvements\endcsname{274}\expandafter\gdef\csname valraw@s05:clipping those proposals: improvements\endcsname{274}
\expandafter\gdef\csname val@s05:clipping those proposals: ties\endcsname{75}\expandafter\gdef\csname valraw@s05:clipping those proposals: ties\endcsname{75}
\expandafter\gdef\csname val@s05:clipping those proposals: deteriorations\endcsname{1,185}\expandafter\gdef\csname valraw@s05:clipping those proposals: deteriorations\endcsname{1185}
\expandafter\gdef\csname val@s05:updates that change several coordinates or none, outside the comparison\endcsname{19,127}\expandafter\gdef\csname valraw@s05:updates that change several coordinates or none, outside the comparison\endcsname{19127}
\expandafter\gdef\csname val@s06:same-coordinate pairs after a rise: reversals\endcsname{5,522}\expandafter\gdef\csname valraw@s06:same-coordinate pairs after a rise: reversals\endcsname{5522}
\expandafter\gdef\csname val@s06:same-coordinate pairs after a rise: pairs\endcsname{5,546}\expandafter\gdef\csname valraw@s06:same-coordinate pairs after a rise: pairs\endcsname{5546}
\expandafter\gdef\csname val@s06:reversal rate after a rise\endcsname{99.57}\expandafter\gdef\csname valraw@s06:reversal rate after a rise\endcsname{99.57}
\expandafter\gdef\csname val@s06:same-coordinate pairs after a fall: reversals\endcsname{1,755}\expandafter\gdef\csname valraw@s06:same-coordinate pairs after a fall: reversals\endcsname{1755}
\expandafter\gdef\csname val@s06:same-coordinate pairs after a fall: pairs\endcsname{15,679}\expandafter\gdef\csname valraw@s06:same-coordinate pairs after a fall: pairs\endcsname{15679}
\expandafter\gdef\csname val@s06:reversal rate after a fall\endcsname{11.19}\expandafter\gdef\csname valraw@s06:reversal rate after a fall\endcsname{11.19}
\expandafter\gdef\csname val@s06:reversal rate after a rise, one decimal\endcsname{99.6}\expandafter\gdef\csname valraw@s06:reversal rate after a rise, one decimal\endcsname{99.6}
\expandafter\gdef\csname val@s06:reversal rate after a fall, one decimal\endcsname{11.2}\expandafter\gdef\csname valraw@s06:reversal rate after a fall, one decimal\endcsname{11.2}
\expandafter\gdef\csname val@s06:per-trajectory median reversal rate after a rise\endcsname{100.00}\expandafter\gdef\csname valraw@s06:per-trajectory median reversal rate after a rise\endcsname{100.00}
\expandafter\gdef\csname val@s06:per-trajectory median reversal rate after a fall\endcsname{10.90}\expandafter\gdef\csname valraw@s06:per-trajectory median reversal rate after a fall\endcsname{10.90}
\expandafter\gdef\csname val@s06:per-trajectory minimum reversal rate after a rise\endcsname{97.16}\expandafter\gdef\csname valraw@s06:per-trajectory minimum reversal rate after a rise\endcsname{97.16}
\expandafter\gdef\csname val@s06:per-trajectory maximum reversal rate after a fall\endcsname{15.97}\expandafter\gdef\csname valraw@s06:per-trajectory maximum reversal rate after a fall\endcsname{15.97}
\expandafter\gdef\csname val@s06:trajectories with at least five pairs after a rise\endcsname{36}\expandafter\gdef\csname valraw@s06:trajectories with at least five pairs after a rise\endcsname{36}
\expandafter\gdef\csname val@s06:trajectories with at least five pairs after a fall\endcsname{36}\expandafter\gdef\csname valraw@s06:trajectories with at least five pairs after a fall\endcsname{36}
\expandafter\gdef\csname val@s06:updates after a rise: exact returns to the preceding vector\endcsname{3,585}\expandafter\gdef\csname valraw@s06:updates after a rise: exact returns to the preceding vector\endcsname{3585}
\expandafter\gdef\csname val@s06:updates after a rise: cases\endcsname{12,038}\expandafter\gdef\csname valraw@s06:updates after a rise: cases\endcsname{12038}
\expandafter\gdef\csname val@s06:return rate after a rise\endcsname{29.78}\expandafter\gdef\csname valraw@s06:return rate after a rise\endcsname{29.78}
\expandafter\gdef\csname val@s06:updates after a fall: exact returns to the preceding vector\endcsname{46}\expandafter\gdef\csname valraw@s06:updates after a fall: exact returns to the preceding vector\endcsname{46}
\expandafter\gdef\csname val@s06:updates after a fall: cases\endcsname{36,818}\expandafter\gdef\csname valraw@s06:updates after a fall: cases\endcsname{36818}
\expandafter\gdef\csname val@s06:return rate after a fall\endcsname{0.12}\expandafter\gdef\csname valraw@s06:return rate after a fall\endcsname{0.12}
\expandafter\gdef\csname val@s06:Ledger: reversal rate after a rise\endcsname{99.28}\expandafter\gdef\csname valraw@s06:Ledger: reversal rate after a rise\endcsname{99.28}
\expandafter\gdef\csname val@s06:Ledger: reversal rate after a fall\endcsname{11.70}\expandafter\gdef\csname valraw@s06:Ledger: reversal rate after a fall\endcsname{11.70}
\expandafter\gdef\csname val@s06:Ledger+5: reversal rate after a rise\endcsname{99.78}\expandafter\gdef\csname valraw@s06:Ledger+5: reversal rate after a rise\endcsname{99.78}
\expandafter\gdef\csname val@s06:Ledger+5: reversal rate after a fall\endcsname{10.83}\expandafter\gdef\csname valraw@s06:Ledger+5: reversal rate after a fall\endcsname{10.83}
\expandafter\gdef\csname val@s07:single-coordinate states in the diagnostic\endcsname{31,273}\expandafter\gdef\csname valraw@s07:single-coordinate states in the diagnostic\endcsname{31273}
\expandafter\gdef\csname val@s07:coordinate component of the cumulative gap\endcsname{1.25}\expandafter\gdef\csname valraw@s07:coordinate component of the cumulative gap\endcsname{1.25}
\expandafter\gdef\csname val@s07:within-coordinate component\endcsname{98.75}\expandafter\gdef\csname valraw@s07:within-coordinate component\endcsname{98.75}
\expandafter\gdef\csname val@s07:states with a positive total gap, RMS range\endcsname{30,114}\expandafter\gdef\csname valraw@s07:states with a positive total gap, RMS range\endcsname{30114}
\expandafter\gdef\csname val@s07:median of within-run median coordinate fractions\endcsname{100}\expandafter\gdef\csname valraw@s07:median of within-run median coordinate fractions\endcsname{100}
\expandafter\gdef\csname val@s07:number of states in the largest 1 percent\endcsname{313}\expandafter\gdef\csname valraw@s07:number of states in the largest 1 percent\endcsname{313}
\expandafter\gdef\csname val@s07:share of the within-coordinate gap from the largest 1 percent of states\endcsname{99.92}\expandafter\gdef\csname valraw@s07:share of the within-coordinate gap from the largest 1 percent of states\endcsname{99.92}
\expandafter\gdef\csname val@s07:states whose actual action has zero output RMS\endcsname{125}\expandafter\gdef\csname valraw@s07:states whose actual action has zero output RMS\endcsname{125}
\expandafter\gdef\csname val@s07:states with a positive total gap, common-radius range\endcsname{31,164}\expandafter\gdef\csname valraw@s07:states with a positive total gap, common-radius range\endcsname{31164}
\expandafter\gdef\csname val@s07:worsening single-coordinate actions\endcsname{7,558}\expandafter\gdef\csname valraw@s07:worsening single-coordinate actions\endcsname{7558}
\expandafter\gdef\csname val@s07:their share of the within-coordinate gap\endcsname{99.99}\expandafter\gdef\csname valraw@s07:their share of the within-coordinate gap\endcsname{99.99}
\expandafter\gdef\csname val@s07:other actions\endcsname{23,715}\expandafter\gdef\csname valraw@s07:other actions\endcsname{23715}
\expandafter\gdef\csname val@s07:coordinate share among the other actions\endcsname{98.70}\expandafter\gdef\csname valraw@s07:coordinate share among the other actions\endcsname{98.70}
\expandafter\gdef\csname val@s07:within-coordinate share among the other actions\endcsname{1.30}\expandafter\gdef\csname valraw@s07:within-coordinate share among the other actions\endcsname{1.30}
\expandafter\gdef\csname val@s07:three largest severe single-coordinate events: share of the within-coordinate gap\endcsname{98.13}\expandafter\gdef\csname valraw@s07:three largest severe single-coordinate events: share of the within-coordinate gap\endcsname{98.13}
\expandafter\gdef\csname val@s07:severe single-coordinate event 1: share of the within-coordinate gap\endcsname{63.49}\expandafter\gdef\csname valraw@s07:severe single-coordinate event 1: share of the within-coordinate gap\endcsname{63.49}
\expandafter\gdef\csname val@s07:severe single-coordinate event 2: share of the within-coordinate gap\endcsname{33.69}\expandafter\gdef\csname valraw@s07:severe single-coordinate event 2: share of the within-coordinate gap\endcsname{33.69}
\expandafter\gdef\csname val@s07:severe single-coordinate event 3: share of the within-coordinate gap\endcsname{0.95}\expandafter\gdef\csname valraw@s07:severe single-coordinate event 3: share of the within-coordinate gap\endcsname{0.95}
\expandafter\gdef\csname val@s07:all other states\endcsname{1.87}\expandafter\gdef\csname valraw@s07:all other states\endcsname{1.87}
\expandafter\gdef\csname val@s07:coordinate share excluding the three severe events\endcsname{40.37}\expandafter\gdef\csname valraw@s07:coordinate share excluding the three severe events\endcsname{40.37}
\expandafter\gdef\csname val@s07:within-coordinate share excluding them\endcsname{59.63}\expandafter\gdef\csname valraw@s07:within-coordinate share excluding them\endcsname{59.63}
\expandafter\gdef\csname val@s07:single-coordinate steps that lower the float64 loss\endcsname{23,374}\expandafter\gdef\csname valraw@s07:single-coordinate steps that lower the float64 loss\endcsname{23374}
\expandafter\gdef\csname val@s07:of these, twice the step gives the lowest loss of half, executed and double\endcsname{56.9}\expandafter\gdef\csname valraw@s07:of these, twice the step gives the lowest loss of half, executed and double\endcsname{56.9}
\expandafter\gdef\csname val@s07:of these, the executed step gives the lowest loss\endcsname{36.7}\expandafter\gdef\csname valraw@s07:of these, the executed step gives the lowest loss\endcsname{36.7}
\expandafter\gdef\csname val@s07:of these, half the step gives the lowest loss\endcsname{6.5}\expandafter\gdef\csname valraw@s07:of these, half the step gives the lowest loss\endcsname{6.5}
\expandafter\gdef\csname val@s07:loss-lowering steps for which four times the step is better still\endcsname{43.1}\expandafter\gdef\csname valraw@s07:loss-lowering steps for which four times the step is better still\endcsname{43.1}
\expandafter\gdef\csname val@s07:single-coordinate steps that raise the float64 loss\endcsname{7,774}\expandafter\gdef\csname valraw@s07:single-coordinate steps that raise the float64 loss\endcsname{7774}
\expandafter\gdef\csname val@s07:of these, half the step lowers the loss below its starting value\endcsname{14.2}\expandafter\gdef\csname valraw@s07:of these, half the step lowers the loss below its starting value\endcsname{14.2}
\expandafter\gdef\csname val@s07:coordinate opportunities checked\endcsname{781,825}\expandafter\gdef\csname valraw@s07:coordinate opportunities checked\endcsname{781825}
\expandafter\gdef\csname val@s07:grid points with a lower feasible loss than the stored minimum 1564 states, 201 points per coordinate\endcsname{0}\expandafter\gdef\csname valraw@s07:grid points with a lower feasible loss than the stored minimum 1564 states, 201 points per coordinate\endcsname{0}
\expandafter\gdef\csname val@s07:single-coordinate steps that leave the recorded float32 loss unchanged\endcsname{608}\expandafter\gdef\csname valraw@s07:single-coordinate steps that leave the recorded float32 loss unchanged\endcsname{608}
\expandafter\gdef\csname val@s07:single-coordinate steps that leave the float64 loss unchanged\endcsname{125}\expandafter\gdef\csname valraw@s07:single-coordinate steps that leave the float64 loss unchanged\endcsname{125}
\expandafter\gdef\csname val@s08:updates with L q > 10 L q-1\endcsname{31}\expandafter\gdef\csname valraw@s08:updates with L q > 10 L q-1\endcsname{31}
\expandafter\gdef\csname val@s08:trajectories containing them\endcsname{16}\expandafter\gdef\csname valraw@s08:trajectories containing them\endcsname{16}
\expandafter\gdef\csname val@s08:share of all valid updates\endcsname{0.062}\expandafter\gdef\csname valraw@s08:share of all valid updates\endcsname{0.062}
\expandafter\gdef\csname val@s08:recoveries at the next evaluation\endcsname{26}\expandafter\gdef\csname valraw@s08:recoveries at the next evaluation\endcsname{26}
\expandafter\gdef\csname val@s08:longest wait for a recovery, in evaluations\endcsname{3}\expandafter\gdef\csname valraw@s08:longest wait for a recovery, in evaluations\endcsname{3}
\expandafter\gdef\csname val@s08:first recoveries that reach a previous vector\endcsname{10}\expandafter\gdef\csname valraw@s08:first recoveries that reach a previous vector\endcsname{10}
\expandafter\gdef\csname val@s08:first recoveries that reach a older vector\endcsname{7}\expandafter\gdef\csname valraw@s08:first recoveries that reach a older vector\endcsname{7}
\expandafter\gdef\csname val@s08:first recoveries that reach a new vector\endcsname{14}\expandafter\gdef\csname valraw@s08:first recoveries that reach a new vector\endcsname{14}
\expandafter\gdef\csname val@s08:longest wait for a new record after an event\endcsname{17}\expandafter\gdef\csname valraw@s08:longest wait for a new record after an event\endcsname{17}
\expandafter\gdef\csname val@s08:largest spike loss\endcsname{2,368.68}\expandafter\gdef\csname valraw@s08:largest spike loss\endcsname{2368.68}
\expandafter\gdef\csname val@s08:evaluations to a new record after an event, median\endcsname{2.0}\expandafter\gdef\csname valraw@s08:evaluations to a new record after an event, median\endcsname{2.0}
\expandafter\gdef\csname val@s08:events followed by a new record within 8 evaluations\endcsname{30}\expandafter\gdef\csname valraw@s08:events followed by a new record within 8 evaluations\endcsname{30}
\expandafter\gdef\csname val@s08:events whose first recovery already sets a new record\endcsname{12}\expandafter\gdef\csname valraw@s08:events whose first recovery already sets a new record\endcsname{12}
\expandafter\gdef\csname val@s08:events that recover within 3 evaluations\endcsname{31}\expandafter\gdef\csname valraw@s08:events that recover within 3 evaluations\endcsname{31}
\expandafter\gdef\csname val@s08:factor of the loss increase, median\endcsname{51}\expandafter\gdef\csname valraw@s08:factor of the loss increase, median\endcsname{51}
\expandafter\gdef\csname val@s08:factor of the loss increase, largest\endcsname{14,959}\expandafter\gdef\csname valraw@s08:factor of the loss increase, largest\endcsname{14959}
\expandafter\gdef\csname val@s08:events that change a single coordinate\endcsname{9}\expandafter\gdef\csname valraw@s08:events that change a single coordinate\endcsname{9}
\expandafter\gdef\csname val@s08:events in which one weight is set to the exact negative of its value in the preceding or in one of the 30 earlier states\endcsname{9}\expandafter\gdef\csname valraw@s08:events in which one weight is set to the exact negative of its value in the preceding or in one of the 30 earlier states\endcsname{9}
\expandafter\gdef\csname val@s08:events proposed from the best network so far\endcsname{21}\expandafter\gdef\csname valraw@s08:events proposed from the best network so far\endcsname{21}
\expandafter\gdef\csname val@s08:events in the first half of the window\endcsname{13}\expandafter\gdef\csname valraw@s08:events in the first half of the window\endcsname{13}
\expandafter\gdef\csname val@s08:A/42/Ledger T=838: evaluation number\endcsname{838}\expandafter\gdef\csname valraw@s08:A/42/Ledger T=838: evaluation number\endcsname{838}
\expandafter\gdef\csname val@s08:A/42/Ledger T=838: previous loss\endcsname{0.058326}\expandafter\gdef\csname valraw@s08:A/42/Ledger T=838: previous loss\endcsname{0.058326}
\expandafter\gdef\csname val@s08:A/42/Ledger T=838: spike loss\endcsname{3.785652}\expandafter\gdef\csname valraw@s08:A/42/Ledger T=838: spike loss\endcsname{3.785652}
\expandafter\gdef\csname val@s08:A/42/Ledger T=838: evaluations to recovery\endcsname{1}\expandafter\gdef\csname valraw@s08:A/42/Ledger T=838: evaluations to recovery\endcsname{1}
\expandafter\gdef\csname val@s08:A/42/Ledger T=838: evaluations to a new record\endcsname{1}\expandafter\gdef\csname valraw@s08:A/42/Ledger T=838: evaluations to a new record\endcsname{1}
\expandafter\gdef\csname val@s08:A/231/Ledger T=203: evaluation number\endcsname{204}\expandafter\gdef\csname valraw@s08:A/231/Ledger T=203: evaluation number\endcsname{204}
\expandafter\gdef\csname val@s08:A/231/Ledger T=203: previous loss\endcsname{0.109457}\expandafter\gdef\csname valraw@s08:A/231/Ledger T=203: previous loss\endcsname{0.109457}
\expandafter\gdef\csname val@s08:A/231/Ledger T=203: spike loss\endcsname{1.736871}\expandafter\gdef\csname valraw@s08:A/231/Ledger T=203: spike loss\endcsname{1.736871}
\expandafter\gdef\csname val@s08:A/231/Ledger T=203: evaluations to recovery\endcsname{1}\expandafter\gdef\csname valraw@s08:A/231/Ledger T=203: evaluations to recovery\endcsname{1}
\expandafter\gdef\csname val@s08:A/231/Ledger T=203: evaluations to a new record\endcsname{1}\expandafter\gdef\csname valraw@s08:A/231/Ledger T=203: evaluations to a new record\endcsname{1}
\expandafter\gdef\csname val@s08:A/231/Ledger T=528: evaluation number\endcsname{527}\expandafter\gdef\csname valraw@s08:A/231/Ledger T=528: evaluation number\endcsname{527}
\expandafter\gdef\csname val@s08:A/231/Ledger T=528: previous loss\endcsname{0.087082}\expandafter\gdef\csname valraw@s08:A/231/Ledger T=528: previous loss\endcsname{0.087082}
\expandafter\gdef\csname val@s08:A/231/Ledger T=528: spike loss\endcsname{6.747170}\expandafter\gdef\csname valraw@s08:A/231/Ledger T=528: spike loss\endcsname{6.747170}
\expandafter\gdef\csname val@s08:A/231/Ledger T=528: evaluations to recovery\endcsname{1}\expandafter\gdef\csname valraw@s08:A/231/Ledger T=528: evaluations to recovery\endcsname{1}
\expandafter\gdef\csname val@s08:A/231/Ledger T=528: evaluations to a new record\endcsname{4}\expandafter\gdef\csname valraw@s08:A/231/Ledger T=528: evaluations to a new record\endcsname{4}
\expandafter\gdef\csname val@s08:A/231/Ledger T=1300: evaluation number\endcsname{1,295}\expandafter\gdef\csname valraw@s08:A/231/Ledger T=1300: evaluation number\endcsname{1295}
\expandafter\gdef\csname val@s08:A/231/Ledger T=1300: previous loss\endcsname{0.057238}\expandafter\gdef\csname valraw@s08:A/231/Ledger T=1300: previous loss\endcsname{0.057238}
\expandafter\gdef\csname val@s08:A/231/Ledger T=1300: spike loss\endcsname{6.735798}\expandafter\gdef\csname valraw@s08:A/231/Ledger T=1300: spike loss\endcsname{6.735798}
\expandafter\gdef\csname val@s08:A/231/Ledger T=1300: evaluations to recovery\endcsname{1}\expandafter\gdef\csname valraw@s08:A/231/Ledger T=1300: evaluations to recovery\endcsname{1}
\expandafter\gdef\csname val@s08:A/231/Ledger T=1300: evaluations to a new record\endcsname{2}\expandafter\gdef\csname valraw@s08:A/231/Ledger T=1300: evaluations to a new record\endcsname{2}
\expandafter\gdef\csname val@s08:A/231/Ledger+5 T=817: evaluation number\endcsname{815}\expandafter\gdef\csname valraw@s08:A/231/Ledger+5 T=817: evaluation number\endcsname{815}
\expandafter\gdef\csname val@s08:A/231/Ledger+5 T=817: previous loss\endcsname{0.043661}\expandafter\gdef\csname valraw@s08:A/231/Ledger+5 T=817: previous loss\endcsname{0.043661}
\expandafter\gdef\csname val@s08:A/231/Ledger+5 T=817: spike loss\endcsname{6.271120}\expandafter\gdef\csname valraw@s08:A/231/Ledger+5 T=817: spike loss\endcsname{6.271120}
\expandafter\gdef\csname val@s08:A/231/Ledger+5 T=817: evaluations to recovery\endcsname{1}\expandafter\gdef\csname valraw@s08:A/231/Ledger+5 T=817: evaluations to recovery\endcsname{1}
\expandafter\gdef\csname val@s08:A/231/Ledger+5 T=817: evaluations to a new record\endcsname{1}\expandafter\gdef\csname valraw@s08:A/231/Ledger+5 T=817: evaluations to a new record\endcsname{1}
\expandafter\gdef\csname val@s08:A/232/Ledger T=571: evaluation number\endcsname{571}\expandafter\gdef\csname valraw@s08:A/232/Ledger T=571: evaluation number\endcsname{571}
\expandafter\gdef\csname val@s08:A/232/Ledger T=571: previous loss\endcsname{0.089401}\expandafter\gdef\csname valraw@s08:A/232/Ledger T=571: previous loss\endcsname{0.089401}
\expandafter\gdef\csname val@s08:A/232/Ledger T=571: spike loss\endcsname{0.986422}\expandafter\gdef\csname valraw@s08:A/232/Ledger T=571: spike loss\endcsname{0.986422}
\expandafter\gdef\csname val@s08:A/232/Ledger T=571: evaluations to recovery\endcsname{1}\expandafter\gdef\csname valraw@s08:A/232/Ledger T=571: evaluations to recovery\endcsname{1}
\expandafter\gdef\csname val@s08:A/232/Ledger T=571: evaluations to a new record\endcsname{4}\expandafter\gdef\csname valraw@s08:A/232/Ledger T=571: evaluations to a new record\endcsname{4}
\expandafter\gdef\csname val@s08:A/233/Ledger T=1298: evaluation number\endcsname{1,284}\expandafter\gdef\csname valraw@s08:A/233/Ledger T=1298: evaluation number\endcsname{1284}
\expandafter\gdef\csname val@s08:A/233/Ledger T=1298: previous loss\endcsname{0.028682}\expandafter\gdef\csname valraw@s08:A/233/Ledger T=1298: previous loss\endcsname{0.028682}
\expandafter\gdef\csname val@s08:A/233/Ledger T=1298: spike loss\endcsname{11.081276}\expandafter\gdef\csname valraw@s08:A/233/Ledger T=1298: spike loss\endcsname{11.081276}
\expandafter\gdef\csname val@s08:A/233/Ledger T=1298: evaluations to recovery\endcsname{1}\expandafter\gdef\csname valraw@s08:A/233/Ledger T=1298: evaluations to recovery\endcsname{1}
\expandafter\gdef\csname val@s08:A/233/Ledger T=1298: evaluations to a new record\endcsname{1}\expandafter\gdef\csname valraw@s08:A/233/Ledger T=1298: evaluations to a new record\endcsname{1}
\expandafter\gdef\csname val@s08:A/233/Ledger T=1302: evaluation number\endcsname{1,288}\expandafter\gdef\csname valraw@s08:A/233/Ledger T=1302: evaluation number\endcsname{1288}
\expandafter\gdef\csname val@s08:A/233/Ledger T=1302: previous loss\endcsname{0.028372}\expandafter\gdef\csname valraw@s08:A/233/Ledger T=1302: previous loss\endcsname{0.028372}
\expandafter\gdef\csname val@s08:A/233/Ledger T=1302: spike loss\endcsname{424.412292}\expandafter\gdef\csname valraw@s08:A/233/Ledger T=1302: spike loss\endcsname{424.412292}
\expandafter\gdef\csname val@s08:A/233/Ledger T=1302: evaluations to recovery\endcsname{2}\expandafter\gdef\csname valraw@s08:A/233/Ledger T=1302: evaluations to recovery\endcsname{2}
\expandafter\gdef\csname val@s08:A/233/Ledger T=1302: evaluations to a new record\endcsname{5}\expandafter\gdef\csname valraw@s08:A/233/Ledger T=1302: evaluations to a new record\endcsname{5}
\expandafter\gdef\csname val@s08:A/235/Ledger T=1159: evaluation number\endcsname{1,157}\expandafter\gdef\csname valraw@s08:A/235/Ledger T=1159: evaluation number\endcsname{1157}
\expandafter\gdef\csname val@s08:A/235/Ledger T=1159: previous loss\endcsname{0.038513}\expandafter\gdef\csname valraw@s08:A/235/Ledger T=1159: previous loss\endcsname{0.038513}
\expandafter\gdef\csname val@s08:A/235/Ledger T=1159: spike loss\endcsname{1.387111}\expandafter\gdef\csname valraw@s08:A/235/Ledger T=1159: spike loss\endcsname{1.387111}
\expandafter\gdef\csname val@s08:A/235/Ledger T=1159: evaluations to recovery\endcsname{2}\expandafter\gdef\csname valraw@s08:A/235/Ledger T=1159: evaluations to recovery\endcsname{2}
\expandafter\gdef\csname val@s08:A/235/Ledger T=1159: evaluations to a new record\endcsname{3}\expandafter\gdef\csname valraw@s08:A/235/Ledger T=1159: evaluations to a new record\endcsname{3}
\expandafter\gdef\csname val@s08:A/235/Ledger+5 T=780: evaluation number\endcsname{778}\expandafter\gdef\csname valraw@s08:A/235/Ledger+5 T=780: evaluation number\endcsname{778}
\expandafter\gdef\csname val@s08:A/235/Ledger+5 T=780: previous loss\endcsname{0.144648}\expandafter\gdef\csname valraw@s08:A/235/Ledger+5 T=780: previous loss\endcsname{0.144648}
\expandafter\gdef\csname val@s08:A/235/Ledger+5 T=780: spike loss\endcsname{49.220673}\expandafter\gdef\csname valraw@s08:A/235/Ledger+5 T=780: spike loss\endcsname{49.220673}
\expandafter\gdef\csname val@s08:A/235/Ledger+5 T=780: evaluations to recovery\endcsname{1}\expandafter\gdef\csname valraw@s08:A/235/Ledger+5 T=780: evaluations to recovery\endcsname{1}
\expandafter\gdef\csname val@s08:A/235/Ledger+5 T=780: evaluations to a new record\endcsname{2}\expandafter\gdef\csname valraw@s08:A/235/Ledger+5 T=780: evaluations to a new record\endcsname{2}
\expandafter\gdef\csname val@s08:B/232/Ledger+5 T=747: evaluation number\endcsname{745}\expandafter\gdef\csname valraw@s08:B/232/Ledger+5 T=747: evaluation number\endcsname{745}
\expandafter\gdef\csname val@s08:B/232/Ledger+5 T=747: previous loss\endcsname{0.796667}\expandafter\gdef\csname valraw@s08:B/232/Ledger+5 T=747: previous loss\endcsname{0.796667}
\expandafter\gdef\csname val@s08:B/232/Ledger+5 T=747: spike loss\endcsname{2,368.683594}\expandafter\gdef\csname valraw@s08:B/232/Ledger+5 T=747: spike loss\endcsname{2368.683594}
\expandafter\gdef\csname val@s08:B/232/Ledger+5 T=747: evaluations to recovery\endcsname{1}\expandafter\gdef\csname valraw@s08:B/232/Ledger+5 T=747: evaluations to recovery\endcsname{1}
\expandafter\gdef\csname val@s08:B/232/Ledger+5 T=747: evaluations to a new record\endcsname{2}\expandafter\gdef\csname valraw@s08:B/232/Ledger+5 T=747: evaluations to a new record\endcsname{2}
\expandafter\gdef\csname val@s08:B/233/Ledger T=873: evaluation number\endcsname{870}\expandafter\gdef\csname valraw@s08:B/233/Ledger T=873: evaluation number\endcsname{870}
\expandafter\gdef\csname val@s08:B/233/Ledger T=873: previous loss\endcsname{0.838160}\expandafter\gdef\csname valraw@s08:B/233/Ledger T=873: previous loss\endcsname{0.838160}
\expandafter\gdef\csname val@s08:B/233/Ledger T=873: spike loss\endcsname{25.141489}\expandafter\gdef\csname valraw@s08:B/233/Ledger T=873: spike loss\endcsname{25.141489}
\expandafter\gdef\csname val@s08:B/233/Ledger T=873: evaluations to recovery\endcsname{1}\expandafter\gdef\csname valraw@s08:B/233/Ledger T=873: evaluations to recovery\endcsname{1}
\expandafter\gdef\csname val@s08:B/233/Ledger T=873: evaluations to a new record\endcsname{4}\expandafter\gdef\csname valraw@s08:B/233/Ledger T=873: evaluations to a new record\endcsname{4}
\expandafter\gdef\csname val@s08:B/234/Ledger+5 T=405: evaluation number\endcsname{405}\expandafter\gdef\csname valraw@s08:B/234/Ledger+5 T=405: evaluation number\endcsname{405}
\expandafter\gdef\csname val@s08:B/234/Ledger+5 T=405: previous loss\endcsname{0.860642}\expandafter\gdef\csname valraw@s08:B/234/Ledger+5 T=405: previous loss\endcsname{0.860642}
\expandafter\gdef\csname val@s08:B/234/Ledger+5 T=405: spike loss\endcsname{8.972872}\expandafter\gdef\csname valraw@s08:B/234/Ledger+5 T=405: spike loss\endcsname{8.972872}
\expandafter\gdef\csname val@s08:B/234/Ledger+5 T=405: evaluations to recovery\endcsname{1}\expandafter\gdef\csname valraw@s08:B/234/Ledger+5 T=405: evaluations to recovery\endcsname{1}
\expandafter\gdef\csname val@s08:B/234/Ledger+5 T=405: evaluations to a new record\endcsname{1}\expandafter\gdef\csname valraw@s08:B/234/Ledger+5 T=405: evaluations to a new record\endcsname{1}
\expandafter\gdef\csname val@s08:B/234/Ledger+5 T=423: evaluation number\endcsname{423}\expandafter\gdef\csname valraw@s08:B/234/Ledger+5 T=423: evaluation number\endcsname{423}
\expandafter\gdef\csname val@s08:B/234/Ledger+5 T=423: previous loss\endcsname{0.860252}\expandafter\gdef\csname valraw@s08:B/234/Ledger+5 T=423: previous loss\endcsname{0.860252}
\expandafter\gdef\csname val@s08:B/234/Ledger+5 T=423: spike loss\endcsname{1,396.988281}\expandafter\gdef\csname valraw@s08:B/234/Ledger+5 T=423: spike loss\endcsname{1396.988281}
\expandafter\gdef\csname val@s08:B/234/Ledger+5 T=423: evaluations to recovery\endcsname{1}\expandafter\gdef\csname valraw@s08:B/234/Ledger+5 T=423: evaluations to recovery\endcsname{1}
\expandafter\gdef\csname val@s08:B/234/Ledger+5 T=423: evaluations to a new record\endcsname{4}\expandafter\gdef\csname valraw@s08:B/234/Ledger+5 T=423: evaluations to a new record\endcsname{4}
\expandafter\gdef\csname val@s08:B/234/Ledger+5 T=1227: evaluation number\endcsname{1,223}\expandafter\gdef\csname valraw@s08:B/234/Ledger+5 T=1227: evaluation number\endcsname{1223}
\expandafter\gdef\csname val@s08:B/234/Ledger+5 T=1227: previous loss\endcsname{0.858681}\expandafter\gdef\csname valraw@s08:B/234/Ledger+5 T=1227: previous loss\endcsname{0.858681}
\expandafter\gdef\csname val@s08:B/234/Ledger+5 T=1227: spike loss\endcsname{1,257.371216}\expandafter\gdef\csname valraw@s08:B/234/Ledger+5 T=1227: spike loss\endcsname{1257.371216}
\expandafter\gdef\csname val@s08:B/234/Ledger+5 T=1227: evaluations to recovery\endcsname{1}\expandafter\gdef\csname valraw@s08:B/234/Ledger+5 T=1227: evaluations to recovery\endcsname{1}
\expandafter\gdef\csname val@s08:B/234/Ledger+5 T=1227: evaluations to a new record\endcsname{4}\expandafter\gdef\csname valraw@s08:B/234/Ledger+5 T=1227: evaluations to a new record\endcsname{4}
\expandafter\gdef\csname val@s08:B/234/Ledger+5 T=1270: evaluation number\endcsname{1,266}\expandafter\gdef\csname valraw@s08:B/234/Ledger+5 T=1270: evaluation number\endcsname{1266}
\expandafter\gdef\csname val@s08:B/234/Ledger+5 T=1270: previous loss\endcsname{0.858660}\expandafter\gdef\csname valraw@s08:B/234/Ledger+5 T=1270: previous loss\endcsname{0.858660}
\expandafter\gdef\csname val@s08:B/234/Ledger+5 T=1270: spike loss\endcsname{9.834162}\expandafter\gdef\csname valraw@s08:B/234/Ledger+5 T=1270: spike loss\endcsname{9.834162}
\expandafter\gdef\csname val@s08:B/234/Ledger+5 T=1270: evaluations to recovery\endcsname{1}\expandafter\gdef\csname valraw@s08:B/234/Ledger+5 T=1270: evaluations to recovery\endcsname{1}
\expandafter\gdef\csname val@s08:B/234/Ledger+5 T=1270: evaluations to a new record\endcsname{17}\expandafter\gdef\csname valraw@s08:B/234/Ledger+5 T=1270: evaluations to a new record\endcsname{17}
\expandafter\gdef\csname val@s08:B/235/Ledger+5 T=488: evaluation number\endcsname{489}\expandafter\gdef\csname valraw@s08:B/235/Ledger+5 T=488: evaluation number\endcsname{489}
\expandafter\gdef\csname val@s08:B/235/Ledger+5 T=488: previous loss\endcsname{0.772248}\expandafter\gdef\csname valraw@s08:B/235/Ledger+5 T=488: previous loss\endcsname{0.772248}
\expandafter\gdef\csname val@s08:B/235/Ledger+5 T=488: spike loss\endcsname{260.300873}\expandafter\gdef\csname valraw@s08:B/235/Ledger+5 T=488: spike loss\endcsname{260.300873}
\expandafter\gdef\csname val@s08:B/235/Ledger+5 T=488: evaluations to recovery\endcsname{2}\expandafter\gdef\csname valraw@s08:B/235/Ledger+5 T=488: evaluations to recovery\endcsname{2}
\expandafter\gdef\csname val@s08:B/235/Ledger+5 T=488: evaluations to a new record\endcsname{5}\expandafter\gdef\csname valraw@s08:B/235/Ledger+5 T=488: evaluations to a new record\endcsname{5}
\expandafter\gdef\csname val@s08:B/235/Ledger+5 T=1154: evaluation number\endcsname{1,151}\expandafter\gdef\csname valraw@s08:B/235/Ledger+5 T=1154: evaluation number\endcsname{1151}
\expandafter\gdef\csname val@s08:B/235/Ledger+5 T=1154: previous loss\endcsname{0.731783}\expandafter\gdef\csname valraw@s08:B/235/Ledger+5 T=1154: previous loss\endcsname{0.731783}
\expandafter\gdef\csname val@s08:B/235/Ledger+5 T=1154: spike loss\endcsname{8.025689}\expandafter\gdef\csname valraw@s08:B/235/Ledger+5 T=1154: spike loss\endcsname{8.025689}
\expandafter\gdef\csname val@s08:B/235/Ledger+5 T=1154: evaluations to recovery\endcsname{1}\expandafter\gdef\csname valraw@s08:B/235/Ledger+5 T=1154: evaluations to recovery\endcsname{1}
\expandafter\gdef\csname val@s08:B/235/Ledger+5 T=1154: evaluations to a new record\endcsname{1}\expandafter\gdef\csname valraw@s08:B/235/Ledger+5 T=1154: evaluations to a new record\endcsname{1}
\expandafter\gdef\csname val@s08:C/42/Ledger T=36: evaluation number\endcsname{37}\expandafter\gdef\csname valraw@s08:C/42/Ledger T=36: evaluation number\endcsname{37}
\expandafter\gdef\csname val@s08:C/42/Ledger T=36: previous loss\endcsname{0.212040}\expandafter\gdef\csname valraw@s08:C/42/Ledger T=36: previous loss\endcsname{0.212040}
\expandafter\gdef\csname val@s08:C/42/Ledger T=36: spike loss\endcsname{4.271721}\expandafter\gdef\csname valraw@s08:C/42/Ledger T=36: spike loss\endcsname{4.271721}
\expandafter\gdef\csname val@s08:C/42/Ledger T=36: evaluations to recovery\endcsname{3}\expandafter\gdef\csname valraw@s08:C/42/Ledger T=36: evaluations to recovery\endcsname{3}
\expandafter\gdef\csname val@s08:C/42/Ledger T=36: evaluations to a new record\endcsname{3}\expandafter\gdef\csname valraw@s08:C/42/Ledger T=36: evaluations to a new record\endcsname{3}
\expandafter\gdef\csname val@s08:C/42/Ledger T=339: evaluation number\endcsname{338}\expandafter\gdef\csname valraw@s08:C/42/Ledger T=339: evaluation number\endcsname{338}
\expandafter\gdef\csname val@s08:C/42/Ledger T=339: previous loss\endcsname{0.081316}\expandafter\gdef\csname valraw@s08:C/42/Ledger T=339: previous loss\endcsname{0.081316}
\expandafter\gdef\csname val@s08:C/42/Ledger T=339: spike loss\endcsname{0.921796}\expandafter\gdef\csname valraw@s08:C/42/Ledger T=339: spike loss\endcsname{0.921796}
\expandafter\gdef\csname val@s08:C/42/Ledger T=339: evaluations to recovery\endcsname{1}\expandafter\gdef\csname valraw@s08:C/42/Ledger T=339: evaluations to recovery\endcsname{1}
\expandafter\gdef\csname val@s08:C/42/Ledger T=339: evaluations to a new record\endcsname{1}\expandafter\gdef\csname valraw@s08:C/42/Ledger T=339: evaluations to a new record\endcsname{1}
\expandafter\gdef\csname val@s08:C/42/Ledger T=423: evaluation number\endcsname{422}\expandafter\gdef\csname valraw@s08:C/42/Ledger T=423: evaluation number\endcsname{422}
\expandafter\gdef\csname val@s08:C/42/Ledger T=423: previous loss\endcsname{0.068304}\expandafter\gdef\csname valraw@s08:C/42/Ledger T=423: previous loss\endcsname{0.068304}
\expandafter\gdef\csname val@s08:C/42/Ledger T=423: spike loss\endcsname{3.455293}\expandafter\gdef\csname valraw@s08:C/42/Ledger T=423: spike loss\endcsname{3.455293}
\expandafter\gdef\csname val@s08:C/42/Ledger T=423: evaluations to recovery\endcsname{1}\expandafter\gdef\csname valraw@s08:C/42/Ledger T=423: evaluations to recovery\endcsname{1}
\expandafter\gdef\csname val@s08:C/42/Ledger T=423: evaluations to a new record\endcsname{1}\expandafter\gdef\csname valraw@s08:C/42/Ledger T=423: evaluations to a new record\endcsname{1}
\expandafter\gdef\csname val@s08:C/42/Ledger T=506: evaluation number\endcsname{504}\expandafter\gdef\csname valraw@s08:C/42/Ledger T=506: evaluation number\endcsname{504}
\expandafter\gdef\csname val@s08:C/42/Ledger T=506: previous loss\endcsname{0.048380}\expandafter\gdef\csname valraw@s08:C/42/Ledger T=506: previous loss\endcsname{0.048380}
\expandafter\gdef\csname val@s08:C/42/Ledger T=506: spike loss\endcsname{35.508110}\expandafter\gdef\csname valraw@s08:C/42/Ledger T=506: spike loss\endcsname{35.508110}
\expandafter\gdef\csname val@s08:C/42/Ledger T=506: evaluations to recovery\endcsname{1}\expandafter\gdef\csname valraw@s08:C/42/Ledger T=506: evaluations to recovery\endcsname{1}
\expandafter\gdef\csname val@s08:C/42/Ledger T=506: evaluations to a new record\endcsname{7}\expandafter\gdef\csname valraw@s08:C/42/Ledger T=506: evaluations to a new record\endcsname{7}
\expandafter\gdef\csname val@s08:C/42/Ledger T=758: evaluation number\endcsname{755}\expandafter\gdef\csname valraw@s08:C/42/Ledger T=758: evaluation number\endcsname{755}
\expandafter\gdef\csname val@s08:C/42/Ledger T=758: previous loss\endcsname{0.028900}\expandafter\gdef\csname valraw@s08:C/42/Ledger T=758: previous loss\endcsname{0.028900}
\expandafter\gdef\csname val@s08:C/42/Ledger T=758: spike loss\endcsname{0.836233}\expandafter\gdef\csname valraw@s08:C/42/Ledger T=758: spike loss\endcsname{0.836233}
\expandafter\gdef\csname val@s08:C/42/Ledger T=758: evaluations to recovery\endcsname{2}\expandafter\gdef\csname valraw@s08:C/42/Ledger T=758: evaluations to recovery\endcsname{2}
\expandafter\gdef\csname val@s08:C/42/Ledger T=758: evaluations to a new record\endcsname{3}\expandafter\gdef\csname valraw@s08:C/42/Ledger T=758: evaluations to a new record\endcsname{3}
\expandafter\gdef\csname val@s08:C/42/Ledger T=1332: evaluation number\endcsname{1,317}\expandafter\gdef\csname valraw@s08:C/42/Ledger T=1332: evaluation number\endcsname{1317}
\expandafter\gdef\csname val@s08:C/42/Ledger T=1332: previous loss\endcsname{0.019113}\expandafter\gdef\csname valraw@s08:C/42/Ledger T=1332: previous loss\endcsname{0.019113}
\expandafter\gdef\csname val@s08:C/42/Ledger T=1332: spike loss\endcsname{3.831037}\expandafter\gdef\csname valraw@s08:C/42/Ledger T=1332: spike loss\endcsname{3.831037}
\expandafter\gdef\csname val@s08:C/42/Ledger T=1332: evaluations to recovery\endcsname{1}\expandafter\gdef\csname valraw@s08:C/42/Ledger T=1332: evaluations to recovery\endcsname{1}
\expandafter\gdef\csname val@s08:C/42/Ledger T=1332: evaluations to a new record\endcsname{1}\expandafter\gdef\csname valraw@s08:C/42/Ledger T=1332: evaluations to a new record\endcsname{1}
\expandafter\gdef\csname val@s08:C/42/Ledger T=1390: evaluation number\endcsname{1,374}\expandafter\gdef\csname valraw@s08:C/42/Ledger T=1390: evaluation number\endcsname{1374}
\expandafter\gdef\csname val@s08:C/42/Ledger T=1390: previous loss\endcsname{0.018824}\expandafter\gdef\csname valraw@s08:C/42/Ledger T=1390: previous loss\endcsname{0.018824}
\expandafter\gdef\csname val@s08:C/42/Ledger T=1390: spike loss\endcsname{1.449813}\expandafter\gdef\csname valraw@s08:C/42/Ledger T=1390: spike loss\endcsname{1.449813}
\expandafter\gdef\csname val@s08:C/42/Ledger T=1390: evaluations to recovery\endcsname{1}\expandafter\gdef\csname valraw@s08:C/42/Ledger T=1390: evaluations to recovery\endcsname{1}
\expandafter\gdef\csname val@s08:C/42/Ledger T=1390: evaluations to a new record\endcsname{7}\expandafter\gdef\csname valraw@s08:C/42/Ledger T=1390: evaluations to a new record\endcsname{7}
\expandafter\gdef\csname val@s08:C/42/Ledger+5 T=777: evaluation number\endcsname{773}\expandafter\gdef\csname valraw@s08:C/42/Ledger+5 T=777: evaluation number\endcsname{773}
\expandafter\gdef\csname val@s08:C/42/Ledger+5 T=777: previous loss\endcsname{0.023207}\expandafter\gdef\csname valraw@s08:C/42/Ledger+5 T=777: previous loss\endcsname{0.023207}
\expandafter\gdef\csname val@s08:C/42/Ledger+5 T=777: spike loss\endcsname{0.757536}\expandafter\gdef\csname valraw@s08:C/42/Ledger+5 T=777: spike loss\endcsname{0.757536}
\expandafter\gdef\csname val@s08:C/42/Ledger+5 T=777: evaluations to recovery\endcsname{1}\expandafter\gdef\csname valraw@s08:C/42/Ledger+5 T=777: evaluations to recovery\endcsname{1}
\expandafter\gdef\csname val@s08:C/42/Ledger+5 T=777: evaluations to a new record\endcsname{3}\expandafter\gdef\csname valraw@s08:C/42/Ledger+5 T=777: evaluations to a new record\endcsname{3}
\expandafter\gdef\csname val@s08:C/42/Ledger+5 T=1225: evaluation number\endcsname{1,221}\expandafter\gdef\csname valraw@s08:C/42/Ledger+5 T=1225: evaluation number\endcsname{1221}
\expandafter\gdef\csname val@s08:C/42/Ledger+5 T=1225: previous loss\endcsname{0.014622}\expandafter\gdef\csname valraw@s08:C/42/Ledger+5 T=1225: previous loss\endcsname{0.014622}
\expandafter\gdef\csname val@s08:C/42/Ledger+5 T=1225: spike loss\endcsname{0.991418}\expandafter\gdef\csname valraw@s08:C/42/Ledger+5 T=1225: spike loss\endcsname{0.991418}
\expandafter\gdef\csname val@s08:C/42/Ledger+5 T=1225: evaluations to recovery\endcsname{1}\expandafter\gdef\csname valraw@s08:C/42/Ledger+5 T=1225: evaluations to recovery\endcsname{1}
\expandafter\gdef\csname val@s08:C/42/Ledger+5 T=1225: evaluations to a new record\endcsname{2}\expandafter\gdef\csname valraw@s08:C/42/Ledger+5 T=1225: evaluations to a new record\endcsname{2}
\expandafter\gdef\csname val@s08:C/231/Ledger T=535: evaluation number\endcsname{532}\expandafter\gdef\csname valraw@s08:C/231/Ledger T=535: evaluation number\endcsname{532}
\expandafter\gdef\csname val@s08:C/231/Ledger T=535: previous loss\endcsname{0.083155}\expandafter\gdef\csname valraw@s08:C/231/Ledger T=535: previous loss\endcsname{0.083155}
\expandafter\gdef\csname val@s08:C/231/Ledger T=535: spike loss\endcsname{3.108306}\expandafter\gdef\csname valraw@s08:C/231/Ledger T=535: spike loss\endcsname{3.108306}
\expandafter\gdef\csname val@s08:C/231/Ledger T=535: evaluations to recovery\endcsname{1}\expandafter\gdef\csname valraw@s08:C/231/Ledger T=535: evaluations to recovery\endcsname{1}
\expandafter\gdef\csname val@s08:C/231/Ledger T=535: evaluations to a new record\endcsname{8}\expandafter\gdef\csname valraw@s08:C/231/Ledger T=535: evaluations to a new record\endcsname{8}
\expandafter\gdef\csname val@s08:C/233/Ledger T=9: evaluation number\endcsname{10}\expandafter\gdef\csname valraw@s08:C/233/Ledger T=9: evaluation number\endcsname{10}
\expandafter\gdef\csname val@s08:C/233/Ledger T=9: previous loss\endcsname{0.540124}\expandafter\gdef\csname valraw@s08:C/233/Ledger T=9: previous loss\endcsname{0.540124}
\expandafter\gdef\csname val@s08:C/233/Ledger T=9: spike loss\endcsname{21.270699}\expandafter\gdef\csname valraw@s08:C/233/Ledger T=9: spike loss\endcsname{21.270699}
\expandafter\gdef\csname val@s08:C/233/Ledger T=9: evaluations to recovery\endcsname{1}\expandafter\gdef\csname valraw@s08:C/233/Ledger T=9: evaluations to recovery\endcsname{1}
\expandafter\gdef\csname val@s08:C/233/Ledger T=9: evaluations to a new record\endcsname{1}\expandafter\gdef\csname valraw@s08:C/233/Ledger T=9: evaluations to a new record\endcsname{1}
\expandafter\gdef\csname val@s08:C/233/Ledger T=1317: evaluation number\endcsname{1,314}\expandafter\gdef\csname valraw@s08:C/233/Ledger T=1317: evaluation number\endcsname{1314}
\expandafter\gdef\csname val@s08:C/233/Ledger T=1317: previous loss\endcsname{0.011021}\expandafter\gdef\csname valraw@s08:C/233/Ledger T=1317: previous loss\endcsname{0.011021}
\expandafter\gdef\csname val@s08:C/233/Ledger T=1317: spike loss\endcsname{0.313974}\expandafter\gdef\csname valraw@s08:C/233/Ledger T=1317: spike loss\endcsname{0.313974}
\expandafter\gdef\csname val@s08:C/233/Ledger T=1317: evaluations to recovery\endcsname{1}\expandafter\gdef\csname valraw@s08:C/233/Ledger T=1317: evaluations to recovery\endcsname{1}
\expandafter\gdef\csname val@s08:C/233/Ledger T=1317: evaluations to a new record\endcsname{2}\expandafter\gdef\csname valraw@s08:C/233/Ledger T=1317: evaluations to a new record\endcsname{2}
\expandafter\gdef\csname val@s08:C/235/Ledger T=68: evaluation number\endcsname{69}\expandafter\gdef\csname valraw@s08:C/235/Ledger T=68: evaluation number\endcsname{69}
\expandafter\gdef\csname val@s08:C/235/Ledger T=68: previous loss\endcsname{0.181626}\expandafter\gdef\csname valraw@s08:C/235/Ledger T=68: previous loss\endcsname{0.181626}
\expandafter\gdef\csname val@s08:C/235/Ledger T=68: spike loss\endcsname{2.722922}\expandafter\gdef\csname valraw@s08:C/235/Ledger T=68: spike loss\endcsname{2.722922}
\expandafter\gdef\csname val@s08:C/235/Ledger T=68: evaluations to recovery\endcsname{1}\expandafter\gdef\csname valraw@s08:C/235/Ledger T=68: evaluations to recovery\endcsname{1}
\expandafter\gdef\csname val@s08:C/235/Ledger T=68: evaluations to a new record\endcsname{1}\expandafter\gdef\csname valraw@s08:C/235/Ledger T=68: evaluations to a new record\endcsname{1}
\expandafter\gdef\csname val@s08:B/232/Ledger+5 T=747: b 6 submitted\endcsname{0.94965}\expandafter\gdef\csname valraw@s08:B/232/Ledger+5 T=747: b 6 submitted\endcsname{0.94965}
\expandafter\gdef\csname val@s08:B/232/Ledger+5 T=747: b 6 restored by the next reply\endcsname{-0.94965}\expandafter\gdef\csname valraw@s08:B/232/Ledger+5 T=747: b 6 restored by the next reply\endcsname{-0.94965}
\expandafter\gdef\csname val@s08:B/232/Ledger+5 T=747: loss before\endcsname{0.7967}\expandafter\gdef\csname valraw@s08:B/232/Ledger+5 T=747: loss before\endcsname{0.7967}
\expandafter\gdef\csname val@s08:B/232/Ledger+5 T=747: loss after\endcsname{2,368.68}\expandafter\gdef\csname valraw@s08:B/232/Ledger+5 T=747: loss after\endcsname{2368.68}
\expandafter\gdef\csname val@s08:B/232/Ledger+5 T=747: loss after the repair\endcsname{0.7956}\expandafter\gdef\csname valraw@s08:B/232/Ledger+5 T=747: loss after the repair\endcsname{0.7956}
\expandafter\gdef\csname val@s08:Appendix H.2 B/232/Ledger+5 T=747: evaluation number\endcsname{745}\expandafter\gdef\csname valraw@s08:Appendix H.2 B/232/Ledger+5 T=747: evaluation number\endcsname{745}
\expandafter\gdef\csname val@s08:B/234/Ledger+5 T=1227: b 3 before\endcsname{-0.94063}\expandafter\gdef\csname valraw@s08:B/234/Ledger+5 T=1227: b 3 before\endcsname{-0.94063}
\expandafter\gdef\csname val@s08:B/234/Ledger+5 T=1227: b 3 submitted\endcsname{0.94}\expandafter\gdef\csname valraw@s08:B/234/Ledger+5 T=1227: b 3 submitted\endcsname{0.94}
\expandafter\gdef\csname val@s08:B/234/Ledger+5 T=1227: loss before\endcsname{0.8587}\expandafter\gdef\csname valraw@s08:B/234/Ledger+5 T=1227: loss before\endcsname{0.8587}
\expandafter\gdef\csname val@s08:B/234/Ledger+5 T=1227: loss after\endcsname{1,257.37}\expandafter\gdef\csname valraw@s08:B/234/Ledger+5 T=1227: loss after\endcsname{1257.37}
\expandafter\gdef\csname val@s08:b 4 before\endcsname{-0.58405}\expandafter\gdef\csname valraw@s08:b 4 before\endcsname{-0.58405}
\expandafter\gdef\csname val@s08:b 4 submitted\endcsname{1.11024}\expandafter\gdef\csname valraw@s08:b 4 submitted\endcsname{1.11024}
\expandafter\gdef\csname val@s08:loss before\endcsname{0.04838}\expandafter\gdef\csname valraw@s08:loss before\endcsname{0.04838}
\expandafter\gdef\csname val@s08:loss after\endcsname{35.50811}\expandafter\gdef\csname valraw@s08:loss after\endcsname{35.50811}
\expandafter\gdef\csname val@s08:loss after the repair\endcsname{0.04838}\expandafter\gdef\csname valraw@s08:loss after the repair\endcsname{0.04838}
\expandafter\gdef\csname val@s08:A/235/Ledger+5 reply 780: evaluation number\endcsname{778}\expandafter\gdef\csname valraw@s08:A/235/Ledger+5 reply 780: evaluation number\endcsname{778}
\expandafter\gdef\csname val@s08:A/235/Ledger+5 reply 780: loss before\endcsname{0.14465}\expandafter\gdef\csname valraw@s08:A/235/Ledger+5 reply 780: loss before\endcsname{0.14465}
\expandafter\gdef\csname val@s08:A/235/Ledger+5 reply 780: loss after\endcsname{49.22067}\expandafter\gdef\csname valraw@s08:A/235/Ledger+5 reply 780: loss after\endcsname{49.22067}
\expandafter\gdef\csname val@s08:A/235/Ledger+5 reply 780: loss after the repair\endcsname{0.07804}\expandafter\gdef\csname valraw@s08:A/235/Ledger+5 reply 780: loss after the repair\endcsname{0.07804}
\expandafter\gdef\csname val@s08:planned b 6\endcsname{0.4633}\expandafter\gdef\csname valraw@s08:planned b 6\endcsname{0.4633}
\expandafter\gdef\csname val@s08:planned v 6\endcsname{0.053}\expandafter\gdef\csname valraw@s08:planned v 6\endcsname{0.053}
\expandafter\gdef\csname val@s08:planned v 3\endcsname{16.28}\expandafter\gdef\csname valraw@s08:planned v 3\endcsname{16.28}
\expandafter\gdef\csname val@s08:value written into v 2\endcsname{16.28}\expandafter\gdef\csname valraw@s08:value written into v 2\endcsname{16.28}
\expandafter\gdef\csname val@s08:before the update: integrated risk\endcsname{0.15635253}\expandafter\gdef\csname valraw@s08:before the update: integrated risk\endcsname{0.15635253}
\expandafter\gdef\csname val@s08:complete stated plan: integrated risk\endcsname{0.08272926}\expandafter\gdef\csname valraw@s08:complete stated plan: integrated risk\endcsname{0.08272926}
\expandafter\gdef\csname val@s08:actual misplaced submission: integrated risk\endcsname{49.30955008}\expandafter\gdef\csname valraw@s08:actual misplaced submission: integrated risk\endcsname{49.30955008}
\expandafter\gdef\csname val@s08:next observed repair: integrated risk\endcsname{0.08272733}\expandafter\gdef\csname valraw@s08:next observed repair: integrated risk\endcsname{0.08272733}
\expandafter\gdef\csname val@s08:risk reduction of the complete plan\endcsname{47.09}\expandafter\gdef\csname valraw@s08:risk reduction of the complete plan\endcsname{47.09}
\expandafter\gdef\csname val@s08:risk of the submission relative to the plan\endcsname{596}\expandafter\gdef\csname valraw@s08:risk of the submission relative to the plan\endcsname{596}
\expandafter\gdef\csname val@s08:events removed by restoring the weights whose sign flipped\endcsname{13}\expandafter\gdef\csname valraw@s08:events removed by restoring the weights whose sign flipped\endcsname{13}
\expandafter\gdef\csname val@s08:events removed by restoring weights that took the value of another weight\endcsname{4}\expandafter\gdef\csname valraw@s08:events removed by restoring weights that took the value of another weight\endcsname{4}
\expandafter\gdef\csname val@s08:events removed by one of the two restorations\endcsname{17}\expandafter\gdef\csname valraw@s08:events removed by one of the two restorations\endcsname{17}
\expandafter\gdef\csname val@s08:weights changed at an event, median\endcsname{3}\expandafter\gdef\csname valraw@s08:weights changed at an event, median\endcsname{3}
\expandafter\gdef\csname val@s09:sampled replies\endcsname{216}\expandafter\gdef\csname valraw@s09:sampled replies\endcsname{216}
\expandafter\gdef\csname val@s09:share of all valid updates in the window\endcsname{0.43}\expandafter\gdef\csname valraw@s09:share of all valid updates in the window\endcsname{0.43}
\expandafter\gdef\csname val@s09:samples of 216 where the submitted JSON equals the executed weights bitwise\endcsname{216}\expandafter\gdef\csname valraw@s09:samples of 216 where the submitted JSON equals the executed weights bitwise\endcsname{216}
\expandafter\gdef\csname val@s09:samples of 216 where the recorded current parameters and loss equal the preceding state\endcsname{216}\expandafter\gdef\csname valraw@s09:samples of 216 where the recorded current parameters and loss equal the preceding state\endcsname{216}
\expandafter\gdef\csname val@s09:samples of 216 where the reply number matches the trajectory index\endcsname{216}\expandafter\gdef\csname valraw@s09:samples of 216 where the reply number matches the trajectory index\endcsname{216}
\expandafter\gdef\csname val@s09:reviewed final plans equal to the submitted vector after float32 conversion\endcsname{209}\expandafter\gdef\csname valraw@s09:reviewed final plans equal to the submitted vector after float32 conversion\endcsname{209}
\expandafter\gdef\csname val@s09:reviewed final plans that differ from the submission in one coordinate by one float32 unit\endcsname{6}\expandafter\gdef\csname valraw@s09:reviewed final plans that differ from the submission in one coordinate by one float32 unit\endcsname{6}
\expandafter\gdef\csname val@s09:reviewed final plans that differ from the submission otherwise\endcsname{1}\expandafter\gdef\csname valraw@s09:reviewed final plans that differ from the submission otherwise\endcsname{1}
\expandafter\gdef\csname val@s09:samples whose plan names an earlier evaluated point as its baseline\endcsname{33}\expandafter\gdef\csname valraw@s09:samples whose plan names an earlier evaluated point as its baseline\endcsname{33}
\expandafter\gdef\csname val@s09:samples with an archived request file\endcsname{108}\expandafter\gdef\csname valraw@s09:samples with an archived request file\endcsname{108}
\expandafter\gdef\csname val@s09:archived requests of 108 where the request file matches its recorded SHA-256\endcsname{108}\expandafter\gdef\csname valraw@s09:archived requests of 108 where the request file matches its recorded SHA-256\endcsname{108}
\expandafter\gdef\csname val@s09:archived requests of 108 where the request carries the stated model, temperature, reasoning option, seed, and no output cap or top-p\endcsname{108}\expandafter\gdef\csname valraw@s09:archived requests of 108 where the request carries the stated model, temperature, reasoning option, seed, and no output cap or top-p\endcsname{108}
\expandafter\gdef\csname val@s09:archived requests of 108 where the system message begins as printed in Appendix B.1\endcsname{108}\expandafter\gdef\csname valraw@s09:archived requests of 108 where the system message begins as printed in Appendix B.1\endcsname{108}
\expandafter\gdef\csname val@s09:sampled updates that lower the preceding loss\endcsname{166}\expandafter\gdef\csname valraw@s09:sampled updates that lower the preceding loss\endcsname{166}
\expandafter\gdef\csname val@s09:sampled updates that tie it\endcsname{8}\expandafter\gdef\csname valraw@s09:sampled updates that tie it\endcsname{8}
\expandafter\gdef\csname val@s09:sampled updates that raise it\endcsname{42}\expandafter\gdef\csname valraw@s09:sampled updates that raise it\endcsname{42}
\expandafter\gdef\csname val@s09:sampled updates that set a record beyond tolerance\endcsname{120}\expandafter\gdef\csname valraw@s09:sampled updates that set a record beyond tolerance\endcsname{120}
\expandafter\gdef\csname val@s09:updates 1-700: sampled updates that lower the preceding loss\endcsname{86}\expandafter\gdef\csname valraw@s09:updates 1-700: sampled updates that lower the preceding loss\endcsname{86}
\expandafter\gdef\csname val@s09:updates 1-700: sampled updates that tie it\endcsname{2}\expandafter\gdef\csname valraw@s09:updates 1-700: sampled updates that tie it\endcsname{2}
\expandafter\gdef\csname val@s09:updates 1-700: sampled updates that raise it\endcsname{20}\expandafter\gdef\csname valraw@s09:updates 1-700: sampled updates that raise it\endcsname{20}
\expandafter\gdef\csname val@s09:updates 1-700: sampled updates that set a record beyond tolerance\endcsname{59}\expandafter\gdef\csname valraw@s09:updates 1-700: sampled updates that set a record beyond tolerance\endcsname{59}
\expandafter\gdef\csname val@s09:updates 701-1,400: sampled updates that lower the preceding loss\endcsname{80}\expandafter\gdef\csname valraw@s09:updates 701-1,400: sampled updates that lower the preceding loss\endcsname{80}
\expandafter\gdef\csname val@s09:updates 701-1,400: sampled updates that tie it\endcsname{6}\expandafter\gdef\csname valraw@s09:updates 701-1,400: sampled updates that tie it\endcsname{6}
\expandafter\gdef\csname val@s09:updates 701-1,400: sampled updates that raise it\endcsname{22}\expandafter\gdef\csname valraw@s09:updates 701-1,400: sampled updates that raise it\endcsname{22}
\expandafter\gdef\csname val@s09:updates 701-1,400: sampled updates that set a record beyond tolerance\endcsname{61}\expandafter\gdef\csname valraw@s09:updates 701-1,400: sampled updates that set a record beyond tolerance\endcsname{61}
\expandafter\gdef\csname val@s10:sample-size runs\endcsname{576}\expandafter\gdef\csname valraw@s10:sample-size runs\endcsname{576}
\expandafter\gdef\csname val@s10:runs that reached the evaluation budget\endcsname{556}\expandafter\gdef\csname valraw@s10:runs that reached the evaluation budget\endcsname{556}
\expandafter\gdef\csname val@s10:runs stopped earlier by rounding error\endcsname{20}\expandafter\gdef\csname valraw@s10:runs stopped earlier by rounding error\endcsname{20}
\expandafter\gdef\csname val@s10:BOBYQA runs stopped early with 8 samples\endcsname{18}\expandafter\gdef\csname valraw@s10:BOBYQA runs stopped early with 8 samples\endcsname{18}
\expandafter\gdef\csname val@s10:BOBYQA runs stopped early with 32 samples\endcsname{1}\expandafter\gdef\csname valraw@s10:BOBYQA runs stopped early with 32 samples\endcsname{1}
\expandafter\gdef\csname val@s10:BOBYQA runs stopped early with 128 samples\endcsname{1}\expandafter\gdef\csname valraw@s10:BOBYQA runs stopped early with 128 samples\endcsname{1}
\expandafter\gdef\csname val@s10:BOBYQA runs stopped early with 512 samples\endcsname{0}\expandafter\gdef\csname valraw@s10:BOBYQA runs stopped early with 512 samples\endcsname{0}
\expandafter\gdef\csname val@s10:smallest number of evaluations of any run\endcsname{576}\expandafter\gdef\csname valraw@s10:smallest number of evaluations of any run\endcsname{576}
\expandafter\gdef\csname val@s10:A, BOBYQA, 8 samples: mean test MSE\endcsname{0.3968}\expandafter\gdef\csname valraw@s10:A, BOBYQA, 8 samples: mean test MSE\endcsname{0.3968}
\expandafter\gdef\csname val@s10:A, BOBYQA, 32 samples: mean test MSE\endcsname{0.0242}\expandafter\gdef\csname valraw@s10:A, BOBYQA, 32 samples: mean test MSE\endcsname{0.0242}
\expandafter\gdef\csname val@s10:A, BOBYQA, 128 samples: mean test MSE\endcsname{0.0156}\expandafter\gdef\csname valraw@s10:A, BOBYQA, 128 samples: mean test MSE\endcsname{0.0156}
\expandafter\gdef\csname val@s10:A, BOBYQA, 512 samples: mean test MSE\endcsname{0.0104}\expandafter\gdef\csname valraw@s10:A, BOBYQA, 512 samples: mean test MSE\endcsname{0.0104}
\expandafter\gdef\csname val@s10:A, BOBYQA: eight-minus-512 difference\endcsname{+0.386}\expandafter\gdef\csname valraw@s10:A, BOBYQA: eight-minus-512 difference\endcsname{+0.386}
\expandafter\gdef\csname val@s10:A, BOBYQA: eight-minus-512 difference, interval, lower\endcsname{0.139}\expandafter\gdef\csname valraw@s10:A, BOBYQA: eight-minus-512 difference, interval, lower\endcsname{0.139}
\expandafter\gdef\csname val@s10:A, BOBYQA: eight-minus-512 difference, interval, upper\endcsname{0.704}\expandafter\gdef\csname valraw@s10:A, BOBYQA: eight-minus-512 difference, interval, upper\endcsname{0.704}
\expandafter\gdef\csname val@s10:A, Adam, 8 samples: mean test MSE\endcsname{0.4412}\expandafter\gdef\csname valraw@s10:A, Adam, 8 samples: mean test MSE\endcsname{0.4412}
\expandafter\gdef\csname val@s10:A, Adam, 32 samples: mean test MSE\endcsname{0.0203}\expandafter\gdef\csname valraw@s10:A, Adam, 32 samples: mean test MSE\endcsname{0.0203}
\expandafter\gdef\csname val@s10:A, Adam, 128 samples: mean test MSE\endcsname{0.0130}\expandafter\gdef\csname valraw@s10:A, Adam, 128 samples: mean test MSE\endcsname{0.0130}
\expandafter\gdef\csname val@s10:A, Adam, 512 samples: mean test MSE\endcsname{0.0104}\expandafter\gdef\csname valraw@s10:A, Adam, 512 samples: mean test MSE\endcsname{0.0104}
\expandafter\gdef\csname val@s10:A, Adam: eight-minus-512 difference\endcsname{+0.431}\expandafter\gdef\csname valraw@s10:A, Adam: eight-minus-512 difference\endcsname{+0.431}
\expandafter\gdef\csname val@s10:A, Adam: eight-minus-512 difference, interval, lower\endcsname{0.137}\expandafter\gdef\csname valraw@s10:A, Adam: eight-minus-512 difference, interval, lower\endcsname{0.137}
\expandafter\gdef\csname val@s10:A, Adam: eight-minus-512 difference, interval, upper\endcsname{0.768}\expandafter\gdef\csname valraw@s10:A, Adam: eight-minus-512 difference, interval, upper\endcsname{0.768}
\expandafter\gdef\csname val@s10:B, BOBYQA, 8 samples: mean test MSE\endcsname{3.3632}\expandafter\gdef\csname valraw@s10:B, BOBYQA, 8 samples: mean test MSE\endcsname{3.3632}
\expandafter\gdef\csname val@s10:B, BOBYQA, 32 samples: mean test MSE\endcsname{0.9390}\expandafter\gdef\csname valraw@s10:B, BOBYQA, 32 samples: mean test MSE\endcsname{0.9390}
\expandafter\gdef\csname val@s10:B, BOBYQA, 128 samples: mean test MSE\endcsname{0.6877}\expandafter\gdef\csname valraw@s10:B, BOBYQA, 128 samples: mean test MSE\endcsname{0.6877}
\expandafter\gdef\csname val@s10:B, BOBYQA, 512 samples: mean test MSE\endcsname{0.6610}\expandafter\gdef\csname valraw@s10:B, BOBYQA, 512 samples: mean test MSE\endcsname{0.6610}
\expandafter\gdef\csname val@s10:B, BOBYQA: eight-minus-512 difference\endcsname{+2.702}\expandafter\gdef\csname valraw@s10:B, BOBYQA: eight-minus-512 difference\endcsname{+2.702}
\expandafter\gdef\csname val@s10:B, BOBYQA: eight-minus-512 difference, interval, lower\endcsname{0.534}\expandafter\gdef\csname valraw@s10:B, BOBYQA: eight-minus-512 difference, interval, lower\endcsname{0.534}
\expandafter\gdef\csname val@s10:B, BOBYQA: eight-minus-512 difference, interval, upper\endcsname{6.210}\expandafter\gdef\csname valraw@s10:B, BOBYQA: eight-minus-512 difference, interval, upper\endcsname{6.210}
\expandafter\gdef\csname val@s10:B, Adam, 8 samples: mean test MSE\endcsname{3.7862}\expandafter\gdef\csname valraw@s10:B, Adam, 8 samples: mean test MSE\endcsname{3.7862}
\expandafter\gdef\csname val@s10:B, Adam, 32 samples: mean test MSE\endcsname{0.9777}\expandafter\gdef\csname valraw@s10:B, Adam, 32 samples: mean test MSE\endcsname{0.9777}
\expandafter\gdef\csname val@s10:B, Adam, 128 samples: mean test MSE\endcsname{0.7827}\expandafter\gdef\csname valraw@s10:B, Adam, 128 samples: mean test MSE\endcsname{0.7827}
\expandafter\gdef\csname val@s10:B, Adam, 512 samples: mean test MSE\endcsname{0.8297}\expandafter\gdef\csname valraw@s10:B, Adam, 512 samples: mean test MSE\endcsname{0.8297}
\expandafter\gdef\csname val@s10:B, Adam: eight-minus-512 difference\endcsname{+2.957}\expandafter\gdef\csname valraw@s10:B, Adam: eight-minus-512 difference\endcsname{+2.957}
\expandafter\gdef\csname val@s10:B, Adam: eight-minus-512 difference, interval, lower\endcsname{0.543}\expandafter\gdef\csname valraw@s10:B, Adam: eight-minus-512 difference, interval, lower\endcsname{0.543}
\expandafter\gdef\csname val@s10:B, Adam: eight-minus-512 difference, interval, upper\endcsname{7.008}\expandafter\gdef\csname valraw@s10:B, Adam: eight-minus-512 difference, interval, upper\endcsname{7.008}
\expandafter\gdef\csname val@s10:C, BOBYQA, 8 samples: mean test MSE\endcsname{0.0845}\expandafter\gdef\csname valraw@s10:C, BOBYQA, 8 samples: mean test MSE\endcsname{0.0845}
\expandafter\gdef\csname val@s10:C, BOBYQA, 32 samples: mean test MSE\endcsname{0.0145}\expandafter\gdef\csname valraw@s10:C, BOBYQA, 32 samples: mean test MSE\endcsname{0.0145}
\expandafter\gdef\csname val@s10:C, BOBYQA, 128 samples: mean test MSE\endcsname{0.0040}\expandafter\gdef\csname valraw@s10:C, BOBYQA, 128 samples: mean test MSE\endcsname{0.0040}
\expandafter\gdef\csname val@s10:C, BOBYQA, 512 samples: mean test MSE\endcsname{0.0036}\expandafter\gdef\csname valraw@s10:C, BOBYQA, 512 samples: mean test MSE\endcsname{0.0036}
\expandafter\gdef\csname val@s10:C, BOBYQA: eight-minus-512 difference\endcsname{+0.081}\expandafter\gdef\csname valraw@s10:C, BOBYQA: eight-minus-512 difference\endcsname{+0.081}
\expandafter\gdef\csname val@s10:C, BOBYQA: eight-minus-512 difference, interval, lower\endcsname{0.017}\expandafter\gdef\csname valraw@s10:C, BOBYQA: eight-minus-512 difference, interval, lower\endcsname{0.017}
\expandafter\gdef\csname val@s10:C, BOBYQA: eight-minus-512 difference, interval, upper\endcsname{0.164}\expandafter\gdef\csname valraw@s10:C, BOBYQA: eight-minus-512 difference, interval, upper\endcsname{0.164}
\expandafter\gdef\csname val@s10:C, Adam, 8 samples: mean test MSE\endcsname{0.0976}\expandafter\gdef\csname valraw@s10:C, Adam, 8 samples: mean test MSE\endcsname{0.0976}
\expandafter\gdef\csname val@s10:C, Adam, 32 samples: mean test MSE\endcsname{0.0072}\expandafter\gdef\csname valraw@s10:C, Adam, 32 samples: mean test MSE\endcsname{0.0072}
\expandafter\gdef\csname val@s10:C, Adam, 128 samples: mean test MSE\endcsname{0.0031}\expandafter\gdef\csname valraw@s10:C, Adam, 128 samples: mean test MSE\endcsname{0.0031}
\expandafter\gdef\csname val@s10:C, Adam, 512 samples: mean test MSE\endcsname{0.0026}\expandafter\gdef\csname valraw@s10:C, Adam, 512 samples: mean test MSE\endcsname{0.0026}
\expandafter\gdef\csname val@s10:C, Adam: eight-minus-512 difference\endcsname{+0.095}\expandafter\gdef\csname valraw@s10:C, Adam: eight-minus-512 difference\endcsname{+0.095}
\expandafter\gdef\csname val@s10:C, Adam: eight-minus-512 difference, interval, lower\endcsname{0.029}\expandafter\gdef\csname valraw@s10:C, Adam: eight-minus-512 difference, interval, lower\endcsname{0.029}
\expandafter\gdef\csname val@s10:C, Adam: eight-minus-512 difference, interval, upper\endcsname{0.171}\expandafter\gdef\csname valraw@s10:C, Adam: eight-minus-512 difference, interval, upper\endcsname{0.171}
\expandafter\gdef\csname val@s10:Ledger below BOBYQA started from the first LLM proposal after 50 evaluations of 18\endcsname{18}\expandafter\gdef\csname valraw@s10:Ledger below BOBYQA started from the first LLM proposal after 50 evaluations of 18\endcsname{18}
\expandafter\gdef\csname val@s10:Ledger below BOBYQA started from the first LLM proposal at the end of the budget of 18\endcsname{8}\expandafter\gdef\csname valraw@s10:Ledger below BOBYQA started from the first LLM proposal at the end of the budget of 18\endcsname{8}
\expandafter\gdef\csname val@s10:Ledger below BOBYQA started with the output layer zeroed after 50 evaluations of 18\endcsname{18}\expandafter\gdef\csname valraw@s10:Ledger below BOBYQA started with the output layer zeroed after 50 evaluations of 18\endcsname{18}
\expandafter\gdef\csname val@s10:Ledger below BOBYQA started with the output layer zeroed at the end of the budget of 18\endcsname{6}\expandafter\gdef\csname valraw@s10:Ledger below BOBYQA started with the output layer zeroed at the end of the budget of 18\endcsname{6}
\expandafter\gdef\csname val@s10:Ledger+5 below BOBYQA started from the first LLM proposal after 50 evaluations of 18\endcsname{18}\expandafter\gdef\csname valraw@s10:Ledger+5 below BOBYQA started from the first LLM proposal after 50 evaluations of 18\endcsname{18}
\expandafter\gdef\csname val@s10:Ledger+5 below BOBYQA started from the first LLM proposal at the end of the budget of 18\endcsname{8}\expandafter\gdef\csname valraw@s10:Ledger+5 below BOBYQA started from the first LLM proposal at the end of the budget of 18\endcsname{8}
\expandafter\gdef\csname val@s10:Ledger+5 below BOBYQA started with the output layer zeroed after 50 evaluations of 18\endcsname{18}\expandafter\gdef\csname valraw@s10:Ledger+5 below BOBYQA started with the output layer zeroed after 50 evaluations of 18\endcsname{18}
\expandafter\gdef\csname val@s10:Ledger+5 below BOBYQA started with the output layer zeroed at the end of the budget of 18\endcsname{6}\expandafter\gdef\csname valraw@s10:Ledger+5 below BOBYQA started with the output layer zeroed at the end of the budget of 18\endcsname{6}
\expandafter\gdef\csname val@s10:Ledger below BOBYQA started from the first LLM proposal after 100 evaluations of 18\endcsname{14}\expandafter\gdef\csname valraw@s10:Ledger below BOBYQA started from the first LLM proposal after 100 evaluations of 18\endcsname{14}
\expandafter\gdef\csname val@s10:Ledger below BOBYQA started from the first LLM proposal after 200 evaluations of 18\endcsname{9}\expandafter\gdef\csname valraw@s10:Ledger below BOBYQA started from the first LLM proposal after 200 evaluations of 18\endcsname{9}
\expandafter\gdef\csname val@s10:Ledger below BOBYQA started with the output layer zeroed after 100 evaluations of 18\endcsname{17}\expandafter\gdef\csname valraw@s10:Ledger below BOBYQA started with the output layer zeroed after 100 evaluations of 18\endcsname{17}
\expandafter\gdef\csname val@s10:Ledger below BOBYQA started with the output layer zeroed after 200 evaluations of 18\endcsname{8}\expandafter\gdef\csname valraw@s10:Ledger below BOBYQA started with the output layer zeroed after 200 evaluations of 18\endcsname{8}
\expandafter\gdef\csname val@s10:Ledger+5 below BOBYQA started from the first LLM proposal after 100 evaluations of 18\endcsname{13}\expandafter\gdef\csname valraw@s10:Ledger+5 below BOBYQA started from the first LLM proposal after 100 evaluations of 18\endcsname{13}
\expandafter\gdef\csname val@s10:Ledger+5 below BOBYQA started from the first LLM proposal after 200 evaluations of 18\endcsname{8}\expandafter\gdef\csname valraw@s10:Ledger+5 below BOBYQA started from the first LLM proposal after 200 evaluations of 18\endcsname{8}
\expandafter\gdef\csname val@s10:Ledger+5 below BOBYQA started with the output layer zeroed after 100 evaluations of 18\endcsname{17}\expandafter\gdef\csname valraw@s10:Ledger+5 below BOBYQA started with the output layer zeroed after 100 evaluations of 18\endcsname{17}
\expandafter\gdef\csname val@s10:Ledger+5 below BOBYQA started with the output layer zeroed after 200 evaluations of 18\endcsname{9}\expandafter\gdef\csname valraw@s10:Ledger+5 below BOBYQA started with the output layer zeroed after 200 evaluations of 18\endcsname{9}
\expandafter\gdef\csname val@s10:BOBYQA started from the first LLM proposal: below the standard BOBYQA run at the end of the budget of 18\endcsname{5}\expandafter\gdef\csname valraw@s10:BOBYQA started from the first LLM proposal: below the standard BOBYQA run at the end of the budget of 18\endcsname{5}
\expandafter\gdef\csname val@s10:BOBYQA started from the first LLM proposal: below the standard BOBYQA run after 100 evaluations of 18\endcsname{5}\expandafter\gdef\csname valraw@s10:BOBYQA started from the first LLM proposal: below the standard BOBYQA run after 100 evaluations of 18\endcsname{5}
\expandafter\gdef\csname val@s10:BOBYQA started with the output layer zeroed: below the standard BOBYQA run at the end of the budget of 18\endcsname{8}\expandafter\gdef\csname valraw@s10:BOBYQA started with the output layer zeroed: below the standard BOBYQA run at the end of the budget of 18\endcsname{8}
\expandafter\gdef\csname val@s10:BOBYQA started with the output layer zeroed: below the standard BOBYQA run after 100 evaluations of 18\endcsname{2}\expandafter\gdef\csname valraw@s10:BOBYQA started with the output layer zeroed: below the standard BOBYQA run after 100 evaluations of 18\endcsname{2}
\expandafter\gdef\csname val@s10:start controls that pass 100 updates\endcsname{36}\expandafter\gdef\csname valraw@s10:start controls that pass 100 updates\endcsname{36}
\expandafter\gdef\csname val@s10:start controls that stop numerically before the budget\endcsname{6}\expandafter\gdef\csname valraw@s10:start controls that stop numerically before the budget\endcsname{6}
\expandafter\gdef\csname val@s10:earliest stop of a start control, total evaluations\endcsname{487}\expandafter\gdef\csname valraw@s10:earliest stop of a start control, total evaluations\endcsname{487}
\expandafter\gdef\csname val@s10:latest stop of a start control, total evaluations\endcsname{1,266}\expandafter\gdef\csname valraw@s10:latest stop of a start control, total evaluations\endcsname{1266}
\expandafter\gdef\csname val@s10:radius and handoff runs three radii and three prefixes at 18 starts\endcsname{108}\expandafter\gdef\csname valraw@s10:radius and handoff runs three radii and three prefixes at 18 starts\endcsname{108}
\expandafter\gdef\csname val@s10:evaluations that remain after a 50-update prefix\endcsname{1,350}\expandafter\gdef\csname valraw@s10:evaluations that remain after a 50-update prefix\endcsname{1350}
\expandafter\gdef\csname val@s10:Ledger below BOBYQA with radius 0.01 after 50 updates of 18\endcsname{18}\expandafter\gdef\csname valraw@s10:Ledger below BOBYQA with radius 0.01 after 50 updates of 18\endcsname{18}
\expandafter\gdef\csname val@s10:Ledger below BOBYQA with radius 1.0 after 50 updates of 18\endcsname{16}\expandafter\gdef\csname valraw@s10:Ledger below BOBYQA with radius 1.0 after 50 updates of 18\endcsname{16}
\expandafter\gdef\csname val@s10:Ledger+5 below BOBYQA with radius 0.01 after 50 updates of 18\endcsname{18}\expandafter\gdef\csname valraw@s10:Ledger+5 below BOBYQA with radius 0.01 after 50 updates of 18\endcsname{18}
\expandafter\gdef\csname val@s10:Ledger+5 below BOBYQA with radius 1.0 after 50 updates of 18\endcsname{18}\expandafter\gdef\csname valraw@s10:Ledger+5 below BOBYQA with radius 1.0 after 50 updates of 18\endcsname{18}
\expandafter\gdef\csname val@s10:BOBYQA with radius 0.01, A: mean best loss at the end of the budget\endcsname{0.0146}\expandafter\gdef\csname valraw@s10:BOBYQA with radius 0.01, A: mean best loss at the end of the budget\endcsname{0.0146}
\expandafter\gdef\csname val@s10:BOBYQA with radius 0.01, B: mean best loss at the end of the budget\endcsname{0.7560}\expandafter\gdef\csname valraw@s10:BOBYQA with radius 0.01, B: mean best loss at the end of the budget\endcsname{0.7560}
\expandafter\gdef\csname val@s10:BOBYQA with radius 0.01, C: mean best loss at the end of the budget\endcsname{0.0024}\expandafter\gdef\csname valraw@s10:BOBYQA with radius 0.01, C: mean best loss at the end of the budget\endcsname{0.0024}
\expandafter\gdef\csname val@s10:BOBYQA with radius 0.1, A: mean best loss at the end of the budget\endcsname{0.0113}\expandafter\gdef\csname valraw@s10:BOBYQA with radius 0.1, A: mean best loss at the end of the budget\endcsname{0.0113}
\expandafter\gdef\csname val@s10:BOBYQA with radius 0.1, B: mean best loss at the end of the budget\endcsname{0.6690}\expandafter\gdef\csname valraw@s10:BOBYQA with radius 0.1, B: mean best loss at the end of the budget\endcsname{0.6690}
\expandafter\gdef\csname val@s10:BOBYQA with radius 0.1, C: mean best loss at the end of the budget\endcsname{0.0034}\expandafter\gdef\csname valraw@s10:BOBYQA with radius 0.1, C: mean best loss at the end of the budget\endcsname{0.0034}
\expandafter\gdef\csname val@s10:BOBYQA with radius 1.0, A: mean best loss at the end of the budget\endcsname{0.0146}\expandafter\gdef\csname valraw@s10:BOBYQA with radius 1.0, A: mean best loss at the end of the budget\endcsname{0.0146}
\expandafter\gdef\csname val@s10:BOBYQA with radius 1.0, B: mean best loss at the end of the budget\endcsname{0.6994}\expandafter\gdef\csname valraw@s10:BOBYQA with radius 1.0, B: mean best loss at the end of the budget\endcsname{0.6994}
\expandafter\gdef\csname val@s10:BOBYQA with radius 1.0, C: mean best loss at the end of the budget\endcsname{0.0023}\expandafter\gdef\csname valraw@s10:BOBYQA with radius 1.0, C: mean best loss at the end of the budget\endcsname{0.0023}
\expandafter\gdef\csname val@s10:Ledger prefix, A: mean best loss at the end of the budget\endcsname{0.0222}\expandafter\gdef\csname valraw@s10:Ledger prefix, A: mean best loss at the end of the budget\endcsname{0.0222}
\expandafter\gdef\csname val@s10:Ledger prefix, B: mean best loss at the end of the budget\endcsname{0.6510}\expandafter\gdef\csname valraw@s10:Ledger prefix, B: mean best loss at the end of the budget\endcsname{0.6510}
\expandafter\gdef\csname val@s10:Ledger prefix, C: mean best loss at the end of the budget\endcsname{0.0128}\expandafter\gdef\csname valraw@s10:Ledger prefix, C: mean best loss at the end of the budget\endcsname{0.0128}
\expandafter\gdef\csname val@s10:Ledger prefix: wins against the full run of the prefix method of 18\endcsname{15}\expandafter\gdef\csname valraw@s10:Ledger prefix: wins against the full run of the prefix method of 18\endcsname{15}
\expandafter\gdef\csname val@s10:Ledger prefix: wins against the full BOBYQA run of 18\endcsname{8}\expandafter\gdef\csname valraw@s10:Ledger prefix: wins against the full BOBYQA run of 18\endcsname{8}
\expandafter\gdef\csname val@s10:Ledger+5 prefix, A: mean best loss at the end of the budget\endcsname{0.0172}\expandafter\gdef\csname valraw@s10:Ledger+5 prefix, A: mean best loss at the end of the budget\endcsname{0.0172}
\expandafter\gdef\csname val@s10:Ledger+5 prefix, B: mean best loss at the end of the budget\endcsname{0.6742}\expandafter\gdef\csname valraw@s10:Ledger+5 prefix, B: mean best loss at the end of the budget\endcsname{0.6742}
\expandafter\gdef\csname val@s10:Ledger+5 prefix, C: mean best loss at the end of the budget\endcsname{0.0029}\expandafter\gdef\csname valraw@s10:Ledger+5 prefix, C: mean best loss at the end of the budget\endcsname{0.0029}
\expandafter\gdef\csname val@s10:Ledger+5 prefix: wins against the full run of the prefix method of 18\endcsname{16}\expandafter\gdef\csname valraw@s10:Ledger+5 prefix: wins against the full run of the prefix method of 18\endcsname{16}
\expandafter\gdef\csname val@s10:Ledger+5 prefix: wins against the full BOBYQA run of 18\endcsname{9}\expandafter\gdef\csname valraw@s10:Ledger+5 prefix: wins against the full BOBYQA run of 18\endcsname{9}
\expandafter\gdef\csname val@s10:BOBYQA prefix, A: mean best loss at the end of the budget\endcsname{0.0155}\expandafter\gdef\csname valraw@s10:BOBYQA prefix, A: mean best loss at the end of the budget\endcsname{0.0155}
\expandafter\gdef\csname val@s10:BOBYQA prefix, B: mean best loss at the end of the budget\endcsname{0.7625}\expandafter\gdef\csname valraw@s10:BOBYQA prefix, B: mean best loss at the end of the budget\endcsname{0.7625}
\expandafter\gdef\csname val@s10:BOBYQA prefix, C: mean best loss at the end of the budget\endcsname{0.0027}\expandafter\gdef\csname valraw@s10:BOBYQA prefix, C: mean best loss at the end of the budget\endcsname{0.0027}
\expandafter\gdef\csname val@s10:BOBYQA prefix: wins against the full run of the prefix method of 18\endcsname{7}\expandafter\gdef\csname valraw@s10:BOBYQA prefix: wins against the full run of the prefix method of 18\endcsname{7}
\expandafter\gdef\csname val@s10:BOBYQA prefix: wins against the full BOBYQA run of 18\endcsname{7}\expandafter\gdef\csname valraw@s10:BOBYQA prefix: wins against the full BOBYQA run of 18\endcsname{7}
\expandafter\gdef\csname val@s10:adaptive handoff runs\endcsname{72}\expandafter\gdef\csname valraw@s10:adaptive handoff runs\endcsname{72}
\expandafter\gdef\csname val@s10:plateau rule: trajectories that hand off at the limit of 200 updates of 36\endcsname{33}\expandafter\gdef\csname valraw@s10:plateau rule: trajectories that hand off at the limit of 200 updates of 36\endcsname{33}
\expandafter\gdef\csname val@s10:plateau rule: trajectories in which the rule fires before update 200 of 36\endcsname{3}\expandafter\gdef\csname valraw@s10:plateau rule: trajectories in which the rule fires before update 200 of 36\endcsname{3}
\expandafter\gdef\csname val@s10:fixed handoff after 25, 50, 100 or 200 evaluations, Ledger: fewest wins against the full LLM run of 18\endcsname{14}\expandafter\gdef\csname valraw@s10:fixed handoff after 25, 50, 100 or 200 evaluations, Ledger: fewest wins against the full LLM run of 18\endcsname{14}
\expandafter\gdef\csname val@s10:fixed handoff after 25, 50, 100 or 200 evaluations, Ledger: most wins against the full LLM run of 18\endcsname{15}\expandafter\gdef\csname valraw@s10:fixed handoff after 25, 50, 100 or 200 evaluations, Ledger: most wins against the full LLM run of 18\endcsname{15}
\expandafter\gdef\csname val@s10:fixed handoff after 25, 50, 100 or 200 evaluations, Ledger: fewest wins against the full BOBYQA run of 18\endcsname{6}\expandafter\gdef\csname valraw@s10:fixed handoff after 25, 50, 100 or 200 evaluations, Ledger: fewest wins against the full BOBYQA run of 18\endcsname{6}
\expandafter\gdef\csname val@s10:fixed handoff after 25, 50, 100 or 200 evaluations, Ledger: most wins against the full BOBYQA run of 18\endcsname{10}\expandafter\gdef\csname valraw@s10:fixed handoff after 25, 50, 100 or 200 evaluations, Ledger: most wins against the full BOBYQA run of 18\endcsname{10}
\expandafter\gdef\csname val@s10:fixed handoff after 25, 50, 100 or 200 evaluations, Ledger+5: fewest wins against the full LLM run of 18\endcsname{15}\expandafter\gdef\csname valraw@s10:fixed handoff after 25, 50, 100 or 200 evaluations, Ledger+5: fewest wins against the full LLM run of 18\endcsname{15}
\expandafter\gdef\csname val@s10:fixed handoff after 25, 50, 100 or 200 evaluations, Ledger+5: most wins against the full LLM run of 18\endcsname{17}\expandafter\gdef\csname valraw@s10:fixed handoff after 25, 50, 100 or 200 evaluations, Ledger+5: most wins against the full LLM run of 18\endcsname{17}
\expandafter\gdef\csname val@s10:fixed handoff after 25, 50, 100 or 200 evaluations, Ledger+5: fewest wins against the full BOBYQA run of 18\endcsname{7}\expandafter\gdef\csname valraw@s10:fixed handoff after 25, 50, 100 or 200 evaluations, Ledger+5: fewest wins against the full BOBYQA run of 18\endcsname{7}
\expandafter\gdef\csname val@s10:fixed handoff after 25, 50, 100 or 200 evaluations, Ledger+5: most wins against the full BOBYQA run of 18\endcsname{9}\expandafter\gdef\csname valraw@s10:fixed handoff after 25, 50, 100 or 200 evaluations, Ledger+5: most wins against the full BOBYQA run of 18\endcsname{9}
\expandafter\gdef\csname val@s10:adaptive handoff, Ledger, budget 701: lower best loss than the full LLM run of 18\endcsname{17}\expandafter\gdef\csname valraw@s10:adaptive handoff, Ledger, budget 701: lower best loss than the full LLM run of 18\endcsname{17}
\expandafter\gdef\csname val@s10:adaptive handoff, Ledger, budget 701: lower best loss than the full BOBYQA run of 18\endcsname{9}\expandafter\gdef\csname valraw@s10:adaptive handoff, Ledger, budget 701: lower best loss than the full BOBYQA run of 18\endcsname{9}
\expandafter\gdef\csname val@s10:adaptive handoff, Ledger, budget 701: lower best loss than BOBYQA restarted at the same evaluation of 18\endcsname{11}\expandafter\gdef\csname valraw@s10:adaptive handoff, Ledger, budget 701: lower best loss than BOBYQA restarted at the same evaluation of 18\endcsname{11}
\expandafter\gdef\csname val@s10:adaptive handoff, Ledger, budget 701: earliest handoff, evaluations\endcsname{68}\expandafter\gdef\csname valraw@s10:adaptive handoff, Ledger, budget 701: earliest handoff, evaluations\endcsname{68}
\expandafter\gdef\csname val@s10:adaptive handoff, Ledger, budget 701: latest handoff, evaluations\endcsname{201}\expandafter\gdef\csname valraw@s10:adaptive handoff, Ledger, budget 701: latest handoff, evaluations\endcsname{201}
\expandafter\gdef\csname val@s10:adaptive handoff, Ledger, budget 701: median handoff, evaluations\endcsname{201}\expandafter\gdef\csname valraw@s10:adaptive handoff, Ledger, budget 701: median handoff, evaluations\endcsname{201}
\expandafter\gdef\csname val@s10:adaptive handoff, Ledger, budget 701: tokens of the prefix as a share of the full LLM run\endcsname{9.1}\expandafter\gdef\csname valraw@s10:adaptive handoff, Ledger, budget 701: tokens of the prefix as a share of the full LLM run\endcsname{9.1}
\expandafter\gdef\csname val@s10:adaptive handoff, Ledger, budget 701, A: mean best loss, handoff\endcsname{0.0296}\expandafter\gdef\csname valraw@s10:adaptive handoff, Ledger, budget 701, A: mean best loss, handoff\endcsname{0.0296}
\expandafter\gdef\csname val@s10:adaptive handoff, Ledger, budget 701, A: mean best loss, full LLM run\endcsname{0.0648}\expandafter\gdef\csname valraw@s10:adaptive handoff, Ledger, budget 701, A: mean best loss, full LLM run\endcsname{0.0648}
\expandafter\gdef\csname val@s10:adaptive handoff, Ledger, budget 701, A: mean best loss, full BOBYQA run\endcsname{0.0166}\expandafter\gdef\csname valraw@s10:adaptive handoff, Ledger, budget 701, A: mean best loss, full BOBYQA run\endcsname{0.0166}
\expandafter\gdef\csname val@s10:adaptive handoff, Ledger, budget 701, B: mean best loss, handoff\endcsname{0.7406}\expandafter\gdef\csname valraw@s10:adaptive handoff, Ledger, budget 701, B: mean best loss, handoff\endcsname{0.7406}
\expandafter\gdef\csname val@s10:adaptive handoff, Ledger, budget 701, B: mean best loss, full LLM run\endcsname{0.8218}\expandafter\gdef\csname valraw@s10:adaptive handoff, Ledger, budget 701, B: mean best loss, full LLM run\endcsname{0.8218}
\expandafter\gdef\csname val@s10:adaptive handoff, Ledger, budget 701, B: mean best loss, full BOBYQA run\endcsname{0.8090}\expandafter\gdef\csname valraw@s10:adaptive handoff, Ledger, budget 701, B: mean best loss, full BOBYQA run\endcsname{0.8090}
\expandafter\gdef\csname val@s10:adaptive handoff, Ledger, budget 701, C: mean best loss, handoff\endcsname{0.0112}\expandafter\gdef\csname valraw@s10:adaptive handoff, Ledger, budget 701, C: mean best loss, handoff\endcsname{0.0112}
\expandafter\gdef\csname val@s10:adaptive handoff, Ledger, budget 701, C: mean best loss, full LLM run\endcsname{0.0690}\expandafter\gdef\csname valraw@s10:adaptive handoff, Ledger, budget 701, C: mean best loss, full LLM run\endcsname{0.0690}
\expandafter\gdef\csname val@s10:adaptive handoff, Ledger, budget 701, C: mean best loss, full BOBYQA run\endcsname{0.0040}\expandafter\gdef\csname valraw@s10:adaptive handoff, Ledger, budget 701, C: mean best loss, full BOBYQA run\endcsname{0.0040}
\expandafter\gdef\csname val@s10:adaptive handoff, Ledger+5, budget 701: lower best loss than the full LLM run of 18\endcsname{15}\expandafter\gdef\csname valraw@s10:adaptive handoff, Ledger+5, budget 701: lower best loss than the full LLM run of 18\endcsname{15}
\expandafter\gdef\csname val@s10:adaptive handoff, Ledger+5, budget 701: lower best loss than the full BOBYQA run of 18\endcsname{8}\expandafter\gdef\csname valraw@s10:adaptive handoff, Ledger+5, budget 701: lower best loss than the full BOBYQA run of 18\endcsname{8}
\expandafter\gdef\csname val@s10:adaptive handoff, Ledger+5, budget 701: lower best loss than BOBYQA restarted at the same evaluation of 18\endcsname{9}\expandafter\gdef\csname valraw@s10:adaptive handoff, Ledger+5, budget 701: lower best loss than BOBYQA restarted at the same evaluation of 18\endcsname{9}
\expandafter\gdef\csname val@s10:adaptive handoff, Ledger+5, budget 701: earliest handoff, evaluations\endcsname{50}\expandafter\gdef\csname valraw@s10:adaptive handoff, Ledger+5, budget 701: earliest handoff, evaluations\endcsname{50}
\expandafter\gdef\csname val@s10:adaptive handoff, Ledger+5, budget 701: latest handoff, evaluations\endcsname{201}\expandafter\gdef\csname valraw@s10:adaptive handoff, Ledger+5, budget 701: latest handoff, evaluations\endcsname{201}
\expandafter\gdef\csname val@s10:adaptive handoff, Ledger+5, budget 701: median handoff, evaluations\endcsname{201}\expandafter\gdef\csname valraw@s10:adaptive handoff, Ledger+5, budget 701: median handoff, evaluations\endcsname{201}
\expandafter\gdef\csname val@s10:adaptive handoff, Ledger+5, budget 701: tokens of the prefix as a share of the full LLM run\endcsname{10.3}\expandafter\gdef\csname valraw@s10:adaptive handoff, Ledger+5, budget 701: tokens of the prefix as a share of the full LLM run\endcsname{10.3}
\expandafter\gdef\csname val@s10:adaptive handoff, Ledger+5, budget 701, A: mean best loss, handoff\endcsname{0.0212}\expandafter\gdef\csname valraw@s10:adaptive handoff, Ledger+5, budget 701, A: mean best loss, handoff\endcsname{0.0212}
\expandafter\gdef\csname val@s10:adaptive handoff, Ledger+5, budget 701, A: mean best loss, full LLM run\endcsname{0.1429}\expandafter\gdef\csname valraw@s10:adaptive handoff, Ledger+5, budget 701, A: mean best loss, full LLM run\endcsname{0.1429}
\expandafter\gdef\csname val@s10:adaptive handoff, Ledger+5, budget 701, A: mean best loss, full BOBYQA run\endcsname{0.0166}\expandafter\gdef\csname valraw@s10:adaptive handoff, Ledger+5, budget 701, A: mean best loss, full BOBYQA run\endcsname{0.0166}
\expandafter\gdef\csname val@s10:adaptive handoff, Ledger+5, budget 701, B: mean best loss, handoff\endcsname{0.8413}\expandafter\gdef\csname valraw@s10:adaptive handoff, Ledger+5, budget 701, B: mean best loss, handoff\endcsname{0.8413}
\expandafter\gdef\csname val@s10:adaptive handoff, Ledger+5, budget 701, B: mean best loss, full LLM run\endcsname{0.8426}\expandafter\gdef\csname valraw@s10:adaptive handoff, Ledger+5, budget 701, B: mean best loss, full LLM run\endcsname{0.8426}
\expandafter\gdef\csname val@s10:adaptive handoff, Ledger+5, budget 701, B: mean best loss, full BOBYQA run\endcsname{0.8090}\expandafter\gdef\csname valraw@s10:adaptive handoff, Ledger+5, budget 701, B: mean best loss, full BOBYQA run\endcsname{0.8090}
\expandafter\gdef\csname val@s10:adaptive handoff, Ledger+5, budget 701, C: mean best loss, handoff\endcsname{0.0067}\expandafter\gdef\csname valraw@s10:adaptive handoff, Ledger+5, budget 701, C: mean best loss, handoff\endcsname{0.0067}
\expandafter\gdef\csname val@s10:adaptive handoff, Ledger+5, budget 701, C: mean best loss, full LLM run\endcsname{0.0491}\expandafter\gdef\csname valraw@s10:adaptive handoff, Ledger+5, budget 701, C: mean best loss, full LLM run\endcsname{0.0491}
\expandafter\gdef\csname val@s10:adaptive handoff, Ledger+5, budget 701, C: mean best loss, full BOBYQA run\endcsname{0.0040}\expandafter\gdef\csname valraw@s10:adaptive handoff, Ledger+5, budget 701, C: mean best loss, full BOBYQA run\endcsname{0.0040}
\expandafter\gdef\csname val@s10:adaptive handoff, Ledger, full budget: lower best loss than the full LLM run of 18\endcsname{16}\expandafter\gdef\csname valraw@s10:adaptive handoff, Ledger, full budget: lower best loss than the full LLM run of 18\endcsname{16}
\expandafter\gdef\csname val@s10:adaptive handoff, Ledger, full budget: lower best loss than the full BOBYQA run of 18\endcsname{7}\expandafter\gdef\csname valraw@s10:adaptive handoff, Ledger, full budget: lower best loss than the full BOBYQA run of 18\endcsname{7}
\expandafter\gdef\csname val@s10:adaptive handoff, Ledger, full budget: lower best loss than BOBYQA restarted at the same evaluation of 18\endcsname{8}\expandafter\gdef\csname valraw@s10:adaptive handoff, Ledger, full budget: lower best loss than BOBYQA restarted at the same evaluation of 18\endcsname{8}
\expandafter\gdef\csname val@s10:adaptive handoff, Ledger, full budget: earliest handoff, evaluations\endcsname{68}\expandafter\gdef\csname valraw@s10:adaptive handoff, Ledger, full budget: earliest handoff, evaluations\endcsname{68}
\expandafter\gdef\csname val@s10:adaptive handoff, Ledger, full budget: latest handoff, evaluations\endcsname{201}\expandafter\gdef\csname valraw@s10:adaptive handoff, Ledger, full budget: latest handoff, evaluations\endcsname{201}
\expandafter\gdef\csname val@s10:adaptive handoff, Ledger, full budget: median handoff, evaluations\endcsname{201}\expandafter\gdef\csname valraw@s10:adaptive handoff, Ledger, full budget: median handoff, evaluations\endcsname{201}
\expandafter\gdef\csname val@s10:adaptive handoff, Ledger, full budget: tokens of the prefix as a share of the full LLM run\endcsname{2.3}\expandafter\gdef\csname valraw@s10:adaptive handoff, Ledger, full budget: tokens of the prefix as a share of the full LLM run\endcsname{2.3}
\expandafter\gdef\csname val@s10:adaptive handoff, Ledger, full budget, A: mean best loss, handoff\endcsname{0.0240}\expandafter\gdef\csname valraw@s10:adaptive handoff, Ledger, full budget, A: mean best loss, handoff\endcsname{0.0240}
\expandafter\gdef\csname val@s10:adaptive handoff, Ledger, full budget, A: mean best loss, full LLM run\endcsname{0.0340}\expandafter\gdef\csname valraw@s10:adaptive handoff, Ledger, full budget, A: mean best loss, full LLM run\endcsname{0.0340}
\expandafter\gdef\csname val@s10:adaptive handoff, Ledger, full budget, A: mean best loss, full BOBYQA run\endcsname{0.0113}\expandafter\gdef\csname valraw@s10:adaptive handoff, Ledger, full budget, A: mean best loss, full BOBYQA run\endcsname{0.0113}
\expandafter\gdef\csname val@s10:adaptive handoff, Ledger, full budget, B: mean best loss, handoff\endcsname{0.6069}\expandafter\gdef\csname valraw@s10:adaptive handoff, Ledger, full budget, B: mean best loss, handoff\endcsname{0.6069}
\expandafter\gdef\csname val@s10:adaptive handoff, Ledger, full budget, B: mean best loss, full LLM run\endcsname{0.7708}\expandafter\gdef\csname valraw@s10:adaptive handoff, Ledger, full budget, B: mean best loss, full LLM run\endcsname{0.7708}
\expandafter\gdef\csname val@s10:adaptive handoff, Ledger, full budget, B: mean best loss, full BOBYQA run\endcsname{0.6690}\expandafter\gdef\csname valraw@s10:adaptive handoff, Ledger, full budget, B: mean best loss, full BOBYQA run\endcsname{0.6690}
\expandafter\gdef\csname val@s10:adaptive handoff, Ledger, full budget, C: mean best loss, handoff\endcsname{0.0067}\expandafter\gdef\csname valraw@s10:adaptive handoff, Ledger, full budget, C: mean best loss, handoff\endcsname{0.0067}
\expandafter\gdef\csname val@s10:adaptive handoff, Ledger, full budget, C: mean best loss, full LLM run\endcsname{0.0541}\expandafter\gdef\csname valraw@s10:adaptive handoff, Ledger, full budget, C: mean best loss, full LLM run\endcsname{0.0541}
\expandafter\gdef\csname val@s10:adaptive handoff, Ledger, full budget, C: mean best loss, full BOBYQA run\endcsname{0.0034}\expandafter\gdef\csname valraw@s10:adaptive handoff, Ledger, full budget, C: mean best loss, full BOBYQA run\endcsname{0.0034}
\expandafter\gdef\csname val@s10:adaptive handoff, Ledger+5, full budget: lower best loss than the full LLM run of 18\endcsname{16}\expandafter\gdef\csname valraw@s10:adaptive handoff, Ledger+5, full budget: lower best loss than the full LLM run of 18\endcsname{16}
\expandafter\gdef\csname val@s10:adaptive handoff, Ledger+5, full budget: lower best loss than the full BOBYQA run of 18\endcsname{8}\expandafter\gdef\csname valraw@s10:adaptive handoff, Ledger+5, full budget: lower best loss than the full BOBYQA run of 18\endcsname{8}
\expandafter\gdef\csname val@s10:adaptive handoff, Ledger+5, full budget: lower best loss than BOBYQA restarted at the same evaluation of 18\endcsname{8}\expandafter\gdef\csname valraw@s10:adaptive handoff, Ledger+5, full budget: lower best loss than BOBYQA restarted at the same evaluation of 18\endcsname{8}
\expandafter\gdef\csname val@s10:adaptive handoff, Ledger+5, full budget: earliest handoff, evaluations\endcsname{50}\expandafter\gdef\csname valraw@s10:adaptive handoff, Ledger+5, full budget: earliest handoff, evaluations\endcsname{50}
\expandafter\gdef\csname val@s10:adaptive handoff, Ledger+5, full budget: latest handoff, evaluations\endcsname{201}\expandafter\gdef\csname valraw@s10:adaptive handoff, Ledger+5, full budget: latest handoff, evaluations\endcsname{201}
\expandafter\gdef\csname val@s10:adaptive handoff, Ledger+5, full budget: median handoff, evaluations\endcsname{201}\expandafter\gdef\csname valraw@s10:adaptive handoff, Ledger+5, full budget: median handoff, evaluations\endcsname{201}
\expandafter\gdef\csname val@s10:adaptive handoff, Ledger+5, full budget: tokens of the prefix as a share of the full LLM run\endcsname{2.7}\expandafter\gdef\csname valraw@s10:adaptive handoff, Ledger+5, full budget: tokens of the prefix as a share of the full LLM run\endcsname{2.7}
\expandafter\gdef\csname val@s10:adaptive handoff, Ledger+5, full budget, A: mean best loss, handoff\endcsname{0.0153}\expandafter\gdef\csname valraw@s10:adaptive handoff, Ledger+5, full budget, A: mean best loss, handoff\endcsname{0.0153}
\expandafter\gdef\csname val@s10:adaptive handoff, Ledger+5, full budget, A: mean best loss, full LLM run\endcsname{0.0389}\expandafter\gdef\csname valraw@s10:adaptive handoff, Ledger+5, full budget, A: mean best loss, full LLM run\endcsname{0.0389}
\expandafter\gdef\csname val@s10:adaptive handoff, Ledger+5, full budget, A: mean best loss, full BOBYQA run\endcsname{0.0113}\expandafter\gdef\csname valraw@s10:adaptive handoff, Ledger+5, full budget, A: mean best loss, full BOBYQA run\endcsname{0.0113}
\expandafter\gdef\csname val@s10:adaptive handoff, Ledger+5, full budget, B: mean best loss, handoff\endcsname{0.7940}\expandafter\gdef\csname valraw@s10:adaptive handoff, Ledger+5, full budget, B: mean best loss, handoff\endcsname{0.7940}
\expandafter\gdef\csname val@s10:adaptive handoff, Ledger+5, full budget, B: mean best loss, full LLM run\endcsname{0.8189}\expandafter\gdef\csname valraw@s10:adaptive handoff, Ledger+5, full budget, B: mean best loss, full LLM run\endcsname{0.8189}
\expandafter\gdef\csname val@s10:adaptive handoff, Ledger+5, full budget, B: mean best loss, full BOBYQA run\endcsname{0.6690}\expandafter\gdef\csname valraw@s10:adaptive handoff, Ledger+5, full budget, B: mean best loss, full BOBYQA run\endcsname{0.6690}
\expandafter\gdef\csname val@s10:adaptive handoff, Ledger+5, full budget, C: mean best loss, handoff\endcsname{0.0029}\expandafter\gdef\csname valraw@s10:adaptive handoff, Ledger+5, full budget, C: mean best loss, handoff\endcsname{0.0029}
\expandafter\gdef\csname val@s10:adaptive handoff, Ledger+5, full budget, C: mean best loss, full LLM run\endcsname{0.0251}\expandafter\gdef\csname valraw@s10:adaptive handoff, Ledger+5, full budget, C: mean best loss, full LLM run\endcsname{0.0251}
\expandafter\gdef\csname val@s10:adaptive handoff, Ledger+5, full budget, C: mean best loss, full BOBYQA run\endcsname{0.0034}\expandafter\gdef\csname valraw@s10:adaptive handoff, Ledger+5, full budget, C: mean best loss, full BOBYQA run\endcsname{0.0034}
\expandafter\gdef\csname val@s11:evaluation 312: output weight v5\endcsname{0.725}\expandafter\gdef\csname valraw@s11:evaluation 312: output weight v5\endcsname{0.725}
\expandafter\gdef\csname val@s11:evaluation 312: loss\endcsname{0.203698}\expandafter\gdef\csname valraw@s11:evaluation 312: loss\endcsname{0.203698}
\expandafter\gdef\csname val@s11:evaluation 313: output weight v5\endcsname{0.800}\expandafter\gdef\csname valraw@s11:evaluation 313: output weight v5\endcsname{0.800}
\expandafter\gdef\csname val@s11:evaluation 313: loss\endcsname{0.197163}\expandafter\gdef\csname valraw@s11:evaluation 313: loss\endcsname{0.197163}
\expandafter\gdef\csname val@s11:evaluation 314: output weight v5\endcsname{0.780}\expandafter\gdef\csname valraw@s11:evaluation 314: output weight v5\endcsname{0.780}
\expandafter\gdef\csname val@s11:evaluation 314: loss\endcsname{0.198800}\expandafter\gdef\csname valraw@s11:evaluation 314: loss\endcsname{0.198800}
\expandafter\gdef\csname val@s11:evaluation 315: output weight v5\endcsname{0.900}\expandafter\gdef\csname valraw@s11:evaluation 315: output weight v5\endcsname{0.900}
\expandafter\gdef\csname val@s11:evaluation 315: loss\endcsname{0.190134}\expandafter\gdef\csname valraw@s11:evaluation 315: loss\endcsname{0.190134}
\expandafter\gdef\csname val@s11:rise at evaluation 314 relative to evaluation 313\endcsname{0.8}\expandafter\gdef\csname valraw@s11:rise at evaluation 314 relative to evaluation 313\endcsname{0.8}
\expandafter\gdef\csname val@s11:evaluation 315 below evaluation 313\endcsname{3.6}\expandafter\gdef\csname valraw@s11:evaluation 315 below evaluation 313\endcsname{3.6}
\expandafter\gdef\csname val@s11:loss at the first evaluation\endcsname{0.92}\expandafter\gdef\csname valraw@s11:loss at the first evaluation\endcsname{0.92}
\expandafter\gdef\csname val@s11:loss at the last evaluation of the window\endcsname{0.050}\expandafter\gdef\csname valraw@s11:loss at the last evaluation of the window\endcsname{0.050}
\expandafter\gdef\csname val@s12:updates 1-100: records per trajectory, median\endcsname{58.5}\expandafter\gdef\csname valraw@s12:updates 1-100: records per trajectory, median\endcsname{58.5}
\expandafter\gdef\csname val@s12:updates 1-100: records per trajectory, minimum\endcsname{43}\expandafter\gdef\csname valraw@s12:updates 1-100: records per trajectory, minimum\endcsname{43}
\expandafter\gdef\csname val@s12:updates 1-100: updates that lower the current loss\endcsname{72.1}\expandafter\gdef\csname valraw@s12:updates 1-100: updates that lower the current loss\endcsname{72.1}
\expandafter\gdef\csname val@s12:updates 1-100: mean decline of the best loss per update percent of L1\endcsname{0.6017}\expandafter\gdef\csname valraw@s12:updates 1-100: mean decline of the best loss per update percent of L1\endcsname{0.6017}
\expandafter\gdef\csname val@s12:updates 1-100: median relative decline of the best loss over the block\endcsname{67.78}\expandafter\gdef\csname valraw@s12:updates 1-100: median relative decline of the best loss over the block\endcsname{67.78}
\expandafter\gdef\csname val@s12:updates 1-100: reversal after a rise\endcsname{100.0}\expandafter\gdef\csname valraw@s12:updates 1-100: reversal after a rise\endcsname{100.0}
\expandafter\gdef\csname val@s12:updates 1-100: reversal after a fall\endcsname{9.4}\expandafter\gdef\csname valraw@s12:updates 1-100: reversal after a fall\endcsname{9.4}
\expandafter\gdef\csname val@s12:updates 1-100: exact return after a rise\endcsname{8.9}\expandafter\gdef\csname valraw@s12:updates 1-100: exact return after a rise\endcsname{8.9}
\expandafter\gdef\csname val@s12:updates 1-100: single-coordinate updates\endcsname{32.2}\expandafter\gdef\csname valraw@s12:updates 1-100: single-coordinate updates\endcsname{32.2}
\expandafter\gdef\csname val@s12:updates 1-100: same-state comparisons\endcsname{527}\expandafter\gdef\csname valraw@s12:updates 1-100: same-state comparisons\endcsname{527}
\expandafter\gdef\csname val@s12:updates 1-100: actual direction beats the reverse step\endcsname{90.5}\expandafter\gdef\csname valraw@s12:updates 1-100: actual direction beats the reverse step\endcsname{90.5}
\expandafter\gdef\csname val@s12:updates 1-100: three-point candidate beats the actual proposal\endcsname{77.4}\expandafter\gdef\csname valraw@s12:updates 1-100: three-point candidate beats the actual proposal\endcsname{77.4}
\expandafter\gdef\csname val@s12:updates 1-100: tokens per valid update thousands\endcsname{23}\expandafter\gdef\csname valraw@s12:updates 1-100: tokens per valid update thousands\endcsname{23}
\expandafter\gdef\csname val@s12:updates 1-100: invalid replies\endcsname{0.19}\expandafter\gdef\csname valraw@s12:updates 1-100: invalid replies\endcsname{0.19}
\expandafter\gdef\csname val@s12:updates 1-100: severe regressions\endcsname{3}\expandafter\gdef\csname valraw@s12:updates 1-100: severe regressions\endcsname{3}
\expandafter\gdef\csname val@s12:updates 101-200: records per trajectory, median\endcsname{62.5}\expandafter\gdef\csname valraw@s12:updates 101-200: records per trajectory, median\endcsname{62.5}
\expandafter\gdef\csname val@s12:updates 101-200: records per trajectory, minimum\endcsname{46}\expandafter\gdef\csname valraw@s12:updates 101-200: records per trajectory, minimum\endcsname{46}
\expandafter\gdef\csname val@s12:updates 101-200: updates that lower the current loss\endcsname{75.1}\expandafter\gdef\csname valraw@s12:updates 101-200: updates that lower the current loss\endcsname{75.1}
\expandafter\gdef\csname val@s12:updates 101-200: mean decline of the best loss per update percent of L1\endcsname{0.0650}\expandafter\gdef\csname valraw@s12:updates 101-200: mean decline of the best loss per update percent of L1\endcsname{0.0650}
\expandafter\gdef\csname val@s12:updates 101-200: median relative decline of the best loss over the block\endcsname{22.89}\expandafter\gdef\csname valraw@s12:updates 101-200: median relative decline of the best loss over the block\endcsname{22.89}
\expandafter\gdef\csname val@s12:updates 101-200: reversal after a rise\endcsname{99.3}\expandafter\gdef\csname valraw@s12:updates 101-200: reversal after a rise\endcsname{99.3}
\expandafter\gdef\csname val@s12:updates 101-200: reversal after a fall\endcsname{10.6}\expandafter\gdef\csname valraw@s12:updates 101-200: reversal after a fall\endcsname{10.6}
\expandafter\gdef\csname val@s12:updates 101-200: exact return after a rise\endcsname{16.1}\expandafter\gdef\csname valraw@s12:updates 101-200: exact return after a rise\endcsname{16.1}
\expandafter\gdef\csname val@s12:updates 101-200: single-coordinate updates\endcsname{52.1}\expandafter\gdef\csname valraw@s12:updates 101-200: single-coordinate updates\endcsname{52.1}
\expandafter\gdef\csname val@s12:updates 101-200: same-state comparisons\endcsname{929}\expandafter\gdef\csname valraw@s12:updates 101-200: same-state comparisons\endcsname{929}
\expandafter\gdef\csname val@s12:updates 101-200: actual direction beats the reverse step\endcsname{90.6}\expandafter\gdef\csname valraw@s12:updates 101-200: actual direction beats the reverse step\endcsname{90.6}
\expandafter\gdef\csname val@s12:updates 101-200: three-point candidate beats the actual proposal\endcsname{72.2}\expandafter\gdef\csname valraw@s12:updates 101-200: three-point candidate beats the actual proposal\endcsname{72.2}
\expandafter\gdef\csname val@s12:updates 101-200: tokens per valid update thousands\endcsname{46}\expandafter\gdef\csname valraw@s12:updates 101-200: tokens per valid update thousands\endcsname{46}
\expandafter\gdef\csname val@s12:updates 101-200: invalid replies\endcsname{0.08}\expandafter\gdef\csname valraw@s12:updates 101-200: invalid replies\endcsname{0.08}
\expandafter\gdef\csname val@s12:updates 101-200: severe regressions\endcsname{0}\expandafter\gdef\csname valraw@s12:updates 101-200: severe regressions\endcsname{0}
\expandafter\gdef\csname val@s12:updates 201-300: records per trajectory, median\endcsname{58.5}\expandafter\gdef\csname valraw@s12:updates 201-300: records per trajectory, median\endcsname{58.5}
\expandafter\gdef\csname val@s12:updates 201-300: records per trajectory, minimum\endcsname{31}\expandafter\gdef\csname valraw@s12:updates 201-300: records per trajectory, minimum\endcsname{31}
\expandafter\gdef\csname val@s12:updates 201-300: updates that lower the current loss\endcsname{73.8}\expandafter\gdef\csname valraw@s12:updates 201-300: updates that lower the current loss\endcsname{73.8}
\expandafter\gdef\csname val@s12:updates 201-300: mean decline of the best loss per update percent of L1\endcsname{0.0258}\expandafter\gdef\csname valraw@s12:updates 201-300: mean decline of the best loss per update percent of L1\endcsname{0.0258}
\expandafter\gdef\csname val@s12:updates 201-300: median relative decline of the best loss over the block\endcsname{9.84}\expandafter\gdef\csname valraw@s12:updates 201-300: median relative decline of the best loss over the block\endcsname{9.84}
\expandafter\gdef\csname val@s12:updates 201-300: reversal after a rise\endcsname{99.1}\expandafter\gdef\csname valraw@s12:updates 201-300: reversal after a rise\endcsname{99.1}
\expandafter\gdef\csname val@s12:updates 201-300: reversal after a fall\endcsname{10.8}\expandafter\gdef\csname valraw@s12:updates 201-300: reversal after a fall\endcsname{10.8}
\expandafter\gdef\csname val@s12:updates 201-300: exact return after a rise\endcsname{22.1}\expandafter\gdef\csname valraw@s12:updates 201-300: exact return after a rise\endcsname{22.1}
\expandafter\gdef\csname val@s12:updates 201-300: single-coordinate updates\endcsname{58.4}\expandafter\gdef\csname valraw@s12:updates 201-300: single-coordinate updates\endcsname{58.4}
\expandafter\gdef\csname val@s12:updates 201-300: same-state comparisons\endcsname{1,070}\expandafter\gdef\csname valraw@s12:updates 201-300: same-state comparisons\endcsname{1070}
\expandafter\gdef\csname val@s12:updates 201-300: actual direction beats the reverse step\endcsname{89.1}\expandafter\gdef\csname valraw@s12:updates 201-300: actual direction beats the reverse step\endcsname{89.1}
\expandafter\gdef\csname val@s12:updates 201-300: three-point candidate beats the actual proposal\endcsname{70.4}\expandafter\gdef\csname valraw@s12:updates 201-300: three-point candidate beats the actual proposal\endcsname{70.4}
\expandafter\gdef\csname val@s12:updates 201-300: tokens per valid update thousands\endcsname{71}\expandafter\gdef\csname valraw@s12:updates 201-300: tokens per valid update thousands\endcsname{71}
\expandafter\gdef\csname val@s12:updates 201-300: invalid replies\endcsname{0.53}\expandafter\gdef\csname valraw@s12:updates 201-300: invalid replies\endcsname{0.53}
\expandafter\gdef\csname val@s12:updates 201-300: severe regressions\endcsname{1}\expandafter\gdef\csname valraw@s12:updates 201-300: severe regressions\endcsname{1}
\expandafter\gdef\csname val@s12:updates 301-400: records per trajectory, median\endcsname{59.0}\expandafter\gdef\csname valraw@s12:updates 301-400: records per trajectory, median\endcsname{59.0}
\expandafter\gdef\csname val@s12:updates 301-400: records per trajectory, minimum\endcsname{36}\expandafter\gdef\csname valraw@s12:updates 301-400: records per trajectory, minimum\endcsname{36}
\expandafter\gdef\csname val@s12:updates 301-400: updates that lower the current loss\endcsname{74.4}\expandafter\gdef\csname valraw@s12:updates 301-400: updates that lower the current loss\endcsname{74.4}
\expandafter\gdef\csname val@s12:updates 301-400: mean decline of the best loss per update percent of L1\endcsname{0.0207}\expandafter\gdef\csname valraw@s12:updates 301-400: mean decline of the best loss per update percent of L1\endcsname{0.0207}
\expandafter\gdef\csname val@s12:updates 301-400: median relative decline of the best loss over the block\endcsname{9.59}\expandafter\gdef\csname valraw@s12:updates 301-400: median relative decline of the best loss over the block\endcsname{9.59}
\expandafter\gdef\csname val@s12:updates 301-400: reversal after a rise\endcsname{100.0}\expandafter\gdef\csname valraw@s12:updates 301-400: reversal after a rise\endcsname{100.0}
\expandafter\gdef\csname val@s12:updates 301-400: reversal after a fall\endcsname{9.3}\expandafter\gdef\csname valraw@s12:updates 301-400: reversal after a fall\endcsname{9.3}
\expandafter\gdef\csname val@s12:updates 301-400: exact return after a rise\endcsname{23.4}\expandafter\gdef\csname valraw@s12:updates 301-400: exact return after a rise\endcsname{23.4}
\expandafter\gdef\csname val@s12:updates 301-400: single-coordinate updates\endcsname{60.9}\expandafter\gdef\csname valraw@s12:updates 301-400: single-coordinate updates\endcsname{60.9}
\expandafter\gdef\csname val@s12:updates 301-400: same-state comparisons\endcsname{1,138}\expandafter\gdef\csname valraw@s12:updates 301-400: same-state comparisons\endcsname{1138}
\expandafter\gdef\csname val@s12:updates 301-400: actual direction beats the reverse step\endcsname{89.3}\expandafter\gdef\csname valraw@s12:updates 301-400: actual direction beats the reverse step\endcsname{89.3}
\expandafter\gdef\csname val@s12:updates 301-400: three-point candidate beats the actual proposal\endcsname{69.9}\expandafter\gdef\csname valraw@s12:updates 301-400: three-point candidate beats the actual proposal\endcsname{69.9}
\expandafter\gdef\csname val@s12:updates 301-400: tokens per valid update thousands\endcsname{94}\expandafter\gdef\csname valraw@s12:updates 301-400: tokens per valid update thousands\endcsname{94}
\expandafter\gdef\csname val@s12:updates 301-400: invalid replies\endcsname{0.36}\expandafter\gdef\csname valraw@s12:updates 301-400: invalid replies\endcsname{0.36}
\expandafter\gdef\csname val@s12:updates 301-400: severe regressions\endcsname{1}\expandafter\gdef\csname valraw@s12:updates 301-400: severe regressions\endcsname{1}
\expandafter\gdef\csname val@s12:updates 401-500: records per trajectory, median\endcsname{56.5}\expandafter\gdef\csname valraw@s12:updates 401-500: records per trajectory, median\endcsname{56.5}
\expandafter\gdef\csname val@s12:updates 401-500: records per trajectory, minimum\endcsname{24}\expandafter\gdef\csname valraw@s12:updates 401-500: records per trajectory, minimum\endcsname{24}
\expandafter\gdef\csname val@s12:updates 401-500: updates that lower the current loss\endcsname{73.5}\expandafter\gdef\csname valraw@s12:updates 401-500: updates that lower the current loss\endcsname{73.5}
\expandafter\gdef\csname val@s12:updates 401-500: mean decline of the best loss per update percent of L1\endcsname{0.0241}\expandafter\gdef\csname valraw@s12:updates 401-500: mean decline of the best loss per update percent of L1\endcsname{0.0241}
\expandafter\gdef\csname val@s12:updates 401-500: median relative decline of the best loss over the block\endcsname{11.63}\expandafter\gdef\csname valraw@s12:updates 401-500: median relative decline of the best loss over the block\endcsname{11.63}
\expandafter\gdef\csname val@s12:updates 401-500: reversal after a rise\endcsname{99.7}\expandafter\gdef\csname valraw@s12:updates 401-500: reversal after a rise\endcsname{99.7}
\expandafter\gdef\csname val@s12:updates 401-500: reversal after a fall\endcsname{11.8}\expandafter\gdef\csname valraw@s12:updates 401-500: reversal after a fall\endcsname{11.8}
\expandafter\gdef\csname val@s12:updates 401-500: exact return after a rise\endcsname{27.3}\expandafter\gdef\csname valraw@s12:updates 401-500: exact return after a rise\endcsname{27.3}
\expandafter\gdef\csname val@s12:updates 401-500: single-coordinate updates\endcsname{61.2}\expandafter\gdef\csname valraw@s12:updates 401-500: single-coordinate updates\endcsname{61.2}
\expandafter\gdef\csname val@s12:updates 401-500: same-state comparisons\endcsname{1,123}\expandafter\gdef\csname valraw@s12:updates 401-500: same-state comparisons\endcsname{1123}
\expandafter\gdef\csname val@s12:updates 401-500: actual direction beats the reverse step\endcsname{88.1}\expandafter\gdef\csname valraw@s12:updates 401-500: actual direction beats the reverse step\endcsname{88.1}
\expandafter\gdef\csname val@s12:updates 401-500: three-point candidate beats the actual proposal\endcsname{69.3}\expandafter\gdef\csname valraw@s12:updates 401-500: three-point candidate beats the actual proposal\endcsname{69.3}
\expandafter\gdef\csname val@s12:updates 401-500: tokens per valid update thousands\endcsname{119}\expandafter\gdef\csname valraw@s12:updates 401-500: tokens per valid update thousands\endcsname{119}
\expandafter\gdef\csname val@s12:updates 401-500: invalid replies\endcsname{0.53}\expandafter\gdef\csname valraw@s12:updates 401-500: invalid replies\endcsname{0.53}
\expandafter\gdef\csname val@s12:updates 401-500: severe regressions\endcsname{4}\expandafter\gdef\csname valraw@s12:updates 401-500: severe regressions\endcsname{4}
\expandafter\gdef\csname val@s12:updates 501-600: records per trajectory, median\endcsname{55.5}\expandafter\gdef\csname valraw@s12:updates 501-600: records per trajectory, median\endcsname{55.5}
\expandafter\gdef\csname val@s12:updates 501-600: records per trajectory, minimum\endcsname{24}\expandafter\gdef\csname valraw@s12:updates 501-600: records per trajectory, minimum\endcsname{24}
\expandafter\gdef\csname val@s12:updates 501-600: updates that lower the current loss\endcsname{72.8}\expandafter\gdef\csname valraw@s12:updates 501-600: updates that lower the current loss\endcsname{72.8}
\expandafter\gdef\csname val@s12:updates 501-600: mean decline of the best loss per update percent of L1\endcsname{0.0135}\expandafter\gdef\csname valraw@s12:updates 501-600: mean decline of the best loss per update percent of L1\endcsname{0.0135}
\expandafter\gdef\csname val@s12:updates 501-600: median relative decline of the best loss over the block\endcsname{8.46}\expandafter\gdef\csname valraw@s12:updates 501-600: median relative decline of the best loss over the block\endcsname{8.46}
\expandafter\gdef\csname val@s12:updates 501-600: reversal after a rise\endcsname{99.8}\expandafter\gdef\csname valraw@s12:updates 501-600: reversal after a rise\endcsname{99.8}
\expandafter\gdef\csname val@s12:updates 501-600: reversal after a fall\endcsname{12.1}\expandafter\gdef\csname valraw@s12:updates 501-600: reversal after a fall\endcsname{12.1}
\expandafter\gdef\csname val@s12:updates 501-600: exact return after a rise\endcsname{29.4}\expandafter\gdef\csname valraw@s12:updates 501-600: exact return after a rise\endcsname{29.4}
\expandafter\gdef\csname val@s12:updates 501-600: single-coordinate updates\endcsname{65.6}\expandafter\gdef\csname valraw@s12:updates 501-600: single-coordinate updates\endcsname{65.6}
\expandafter\gdef\csname val@s12:updates 501-600: same-state comparisons\endcsname{1,217}\expandafter\gdef\csname valraw@s12:updates 501-600: same-state comparisons\endcsname{1217}
\expandafter\gdef\csname val@s12:updates 501-600: actual direction beats the reverse step\endcsname{87.9}\expandafter\gdef\csname valraw@s12:updates 501-600: actual direction beats the reverse step\endcsname{87.9}
\expandafter\gdef\csname val@s12:updates 501-600: three-point candidate beats the actual proposal\endcsname{70.0}\expandafter\gdef\csname valraw@s12:updates 501-600: three-point candidate beats the actual proposal\endcsname{70.0}
\expandafter\gdef\csname val@s12:updates 501-600: tokens per valid update thousands\endcsname{144}\expandafter\gdef\csname valraw@s12:updates 501-600: tokens per valid update thousands\endcsname{144}
\expandafter\gdef\csname val@s12:updates 501-600: invalid replies\endcsname{0.61}\expandafter\gdef\csname valraw@s12:updates 501-600: invalid replies\endcsname{0.61}
\expandafter\gdef\csname val@s12:updates 501-600: severe regressions\endcsname{4}\expandafter\gdef\csname valraw@s12:updates 501-600: severe regressions\endcsname{4}
\expandafter\gdef\csname val@s12:updates 601-700: records per trajectory, median\endcsname{56.5}\expandafter\gdef\csname valraw@s12:updates 601-700: records per trajectory, median\endcsname{56.5}
\expandafter\gdef\csname val@s12:updates 601-700: records per trajectory, minimum\endcsname{32}\expandafter\gdef\csname valraw@s12:updates 601-700: records per trajectory, minimum\endcsname{32}
\expandafter\gdef\csname val@s12:updates 601-700: updates that lower the current loss\endcsname{74.1}\expandafter\gdef\csname valraw@s12:updates 601-700: updates that lower the current loss\endcsname{74.1}
\expandafter\gdef\csname val@s12:updates 601-700: mean decline of the best loss per update percent of L1\endcsname{0.0074}\expandafter\gdef\csname valraw@s12:updates 601-700: mean decline of the best loss per update percent of L1\endcsname{0.0074}
\expandafter\gdef\csname val@s12:updates 601-700: median relative decline of the best loss over the block\endcsname{7.13}\expandafter\gdef\csname valraw@s12:updates 601-700: median relative decline of the best loss over the block\endcsname{7.13}
\expandafter\gdef\csname val@s12:updates 601-700: reversal after a rise\endcsname{99.8}\expandafter\gdef\csname valraw@s12:updates 601-700: reversal after a rise\endcsname{99.8}
\expandafter\gdef\csname val@s12:updates 601-700: reversal after a fall\endcsname{11.7}\expandafter\gdef\csname valraw@s12:updates 601-700: reversal after a fall\endcsname{11.7}
\expandafter\gdef\csname val@s12:updates 601-700: exact return after a rise\endcsname{33.1}\expandafter\gdef\csname valraw@s12:updates 601-700: exact return after a rise\endcsname{33.1}
\expandafter\gdef\csname val@s12:updates 601-700: single-coordinate updates\endcsname{65.2}\expandafter\gdef\csname valraw@s12:updates 601-700: single-coordinate updates\endcsname{65.2}
\expandafter\gdef\csname val@s12:updates 601-700: same-state comparisons\endcsname{1,206}\expandafter\gdef\csname valraw@s12:updates 601-700: same-state comparisons\endcsname{1206}
\expandafter\gdef\csname val@s12:updates 601-700: actual direction beats the reverse step\endcsname{87.6}\expandafter\gdef\csname valraw@s12:updates 601-700: actual direction beats the reverse step\endcsname{87.6}
\expandafter\gdef\csname val@s12:updates 601-700: three-point candidate beats the actual proposal\endcsname{68.6}\expandafter\gdef\csname valraw@s12:updates 601-700: three-point candidate beats the actual proposal\endcsname{68.6}
\expandafter\gdef\csname val@s12:updates 601-700: tokens per valid update thousands\endcsname{169}\expandafter\gdef\csname valraw@s12:updates 601-700: tokens per valid update thousands\endcsname{169}
\expandafter\gdef\csname val@s12:updates 601-700: invalid replies\endcsname{0.58}\expandafter\gdef\csname valraw@s12:updates 601-700: invalid replies\endcsname{0.58}
\expandafter\gdef\csname val@s12:updates 601-700: severe regressions\endcsname{0}\expandafter\gdef\csname valraw@s12:updates 601-700: severe regressions\endcsname{0}
\expandafter\gdef\csname val@s12:updates 701-800: records per trajectory, median\endcsname{54.0}\expandafter\gdef\csname valraw@s12:updates 701-800: records per trajectory, median\endcsname{54.0}
\expandafter\gdef\csname val@s12:updates 701-800: records per trajectory, minimum\endcsname{20}\expandafter\gdef\csname valraw@s12:updates 701-800: records per trajectory, minimum\endcsname{20}
\expandafter\gdef\csname val@s12:updates 701-800: updates that lower the current loss\endcsname{72.9}\expandafter\gdef\csname valraw@s12:updates 701-800: updates that lower the current loss\endcsname{72.9}
\expandafter\gdef\csname val@s12:updates 701-800: mean decline of the best loss per update percent of L1\endcsname{0.0103}\expandafter\gdef\csname valraw@s12:updates 701-800: mean decline of the best loss per update percent of L1\endcsname{0.0103}
\expandafter\gdef\csname val@s12:updates 701-800: median relative decline of the best loss over the block\endcsname{4.92}\expandafter\gdef\csname valraw@s12:updates 701-800: median relative decline of the best loss over the block\endcsname{4.92}
\expandafter\gdef\csname val@s12:updates 701-800: reversal after a rise\endcsname{99.4}\expandafter\gdef\csname valraw@s12:updates 701-800: reversal after a rise\endcsname{99.4}
\expandafter\gdef\csname val@s12:updates 701-800: reversal after a fall\endcsname{10.8}\expandafter\gdef\csname valraw@s12:updates 701-800: reversal after a fall\endcsname{10.8}
\expandafter\gdef\csname val@s12:updates 701-800: exact return after a rise\endcsname{34.3}\expandafter\gdef\csname valraw@s12:updates 701-800: exact return after a rise\endcsname{34.3}
\expandafter\gdef\csname val@s12:updates 701-800: single-coordinate updates\endcsname{70.3}\expandafter\gdef\csname valraw@s12:updates 701-800: single-coordinate updates\endcsname{70.3}
\expandafter\gdef\csname val@s12:updates 701-800: same-state comparisons\endcsname{1,319}\expandafter\gdef\csname valraw@s12:updates 701-800: same-state comparisons\endcsname{1319}
\expandafter\gdef\csname val@s12:updates 701-800: actual direction beats the reverse step\endcsname{86.2}\expandafter\gdef\csname valraw@s12:updates 701-800: actual direction beats the reverse step\endcsname{86.2}
\expandafter\gdef\csname val@s12:updates 701-800: three-point candidate beats the actual proposal\endcsname{68.5}\expandafter\gdef\csname valraw@s12:updates 701-800: three-point candidate beats the actual proposal\endcsname{68.5}
\expandafter\gdef\csname val@s12:updates 701-800: tokens per valid update thousands\endcsname{194}\expandafter\gdef\csname valraw@s12:updates 701-800: tokens per valid update thousands\endcsname{194}
\expandafter\gdef\csname val@s12:updates 701-800: invalid replies\endcsname{0.50}\expandafter\gdef\csname valraw@s12:updates 701-800: invalid replies\endcsname{0.50}
\expandafter\gdef\csname val@s12:updates 701-800: severe regressions\endcsname{4}\expandafter\gdef\csname valraw@s12:updates 701-800: severe regressions\endcsname{4}
\expandafter\gdef\csname val@s12:updates 801-900: records per trajectory, median\endcsname{53.5}\expandafter\gdef\csname valraw@s12:updates 801-900: records per trajectory, median\endcsname{53.5}
\expandafter\gdef\csname val@s12:updates 801-900: records per trajectory, minimum\endcsname{16}\expandafter\gdef\csname valraw@s12:updates 801-900: records per trajectory, minimum\endcsname{16}
\expandafter\gdef\csname val@s12:updates 801-900: updates that lower the current loss\endcsname{72.4}\expandafter\gdef\csname valraw@s12:updates 801-900: updates that lower the current loss\endcsname{72.4}
\expandafter\gdef\csname val@s12:updates 801-900: mean decline of the best loss per update percent of L1\endcsname{0.0062}\expandafter\gdef\csname valraw@s12:updates 801-900: mean decline of the best loss per update percent of L1\endcsname{0.0062}
\expandafter\gdef\csname val@s12:updates 801-900: median relative decline of the best loss over the block\endcsname{3.21}\expandafter\gdef\csname valraw@s12:updates 801-900: median relative decline of the best loss over the block\endcsname{3.21}
\expandafter\gdef\csname val@s12:updates 801-900: reversal after a rise\endcsname{99.8}\expandafter\gdef\csname valraw@s12:updates 801-900: reversal after a rise\endcsname{99.8}
\expandafter\gdef\csname val@s12:updates 801-900: reversal after a fall\endcsname{11.7}\expandafter\gdef\csname valraw@s12:updates 801-900: reversal after a fall\endcsname{11.7}
\expandafter\gdef\csname val@s12:updates 801-900: exact return after a rise\endcsname{33.3}\expandafter\gdef\csname valraw@s12:updates 801-900: exact return after a rise\endcsname{33.3}
\expandafter\gdef\csname val@s12:updates 801-900: single-coordinate updates\endcsname{69.9}\expandafter\gdef\csname valraw@s12:updates 801-900: single-coordinate updates\endcsname{69.9}
\expandafter\gdef\csname val@s12:updates 801-900: same-state comparisons\endcsname{1,310}\expandafter\gdef\csname valraw@s12:updates 801-900: same-state comparisons\endcsname{1310}
\expandafter\gdef\csname val@s12:updates 801-900: actual direction beats the reverse step\endcsname{87.0}\expandafter\gdef\csname valraw@s12:updates 801-900: actual direction beats the reverse step\endcsname{87.0}
\expandafter\gdef\csname val@s12:updates 801-900: three-point candidate beats the actual proposal\endcsname{68.6}\expandafter\gdef\csname valraw@s12:updates 801-900: three-point candidate beats the actual proposal\endcsname{68.6}
\expandafter\gdef\csname val@s12:updates 801-900: tokens per valid update thousands\endcsname{220}\expandafter\gdef\csname valraw@s12:updates 801-900: tokens per valid update thousands\endcsname{220}
\expandafter\gdef\csname val@s12:updates 801-900: invalid replies\endcsname{0.53}\expandafter\gdef\csname valraw@s12:updates 801-900: invalid replies\endcsname{0.53}
\expandafter\gdef\csname val@s12:updates 801-900: severe regressions\endcsname{3}\expandafter\gdef\csname valraw@s12:updates 801-900: severe regressions\endcsname{3}
\expandafter\gdef\csname val@s12:updates 901-1000: records per trajectory, median\endcsname{53.5}\expandafter\gdef\csname valraw@s12:updates 901-1000: records per trajectory, median\endcsname{53.5}
\expandafter\gdef\csname val@s12:updates 901-1000: records per trajectory, minimum\endcsname{21}\expandafter\gdef\csname valraw@s12:updates 901-1000: records per trajectory, minimum\endcsname{21}
\expandafter\gdef\csname val@s12:updates 901-1000: updates that lower the current loss\endcsname{72.3}\expandafter\gdef\csname valraw@s12:updates 901-1000: updates that lower the current loss\endcsname{72.3}
\expandafter\gdef\csname val@s12:updates 901-1000: mean decline of the best loss per update percent of L1\endcsname{0.0036}\expandafter\gdef\csname valraw@s12:updates 901-1000: mean decline of the best loss per update percent of L1\endcsname{0.0036}
\expandafter\gdef\csname val@s12:updates 901-1000: median relative decline of the best loss over the block\endcsname{3.01}\expandafter\gdef\csname valraw@s12:updates 901-1000: median relative decline of the best loss over the block\endcsname{3.01}
\expandafter\gdef\csname val@s12:updates 901-1000: reversal after a rise\endcsname{99.3}\expandafter\gdef\csname valraw@s12:updates 901-1000: reversal after a rise\endcsname{99.3}
\expandafter\gdef\csname val@s12:updates 901-1000: reversal after a fall\endcsname{10.4}\expandafter\gdef\csname valraw@s12:updates 901-1000: reversal after a fall\endcsname{10.4}
\expandafter\gdef\csname val@s12:updates 901-1000: exact return after a rise\endcsname{39.7}\expandafter\gdef\csname valraw@s12:updates 901-1000: exact return after a rise\endcsname{39.7}
\expandafter\gdef\csname val@s12:updates 901-1000: single-coordinate updates\endcsname{65.2}\expandafter\gdef\csname valraw@s12:updates 901-1000: single-coordinate updates\endcsname{65.2}
\expandafter\gdef\csname val@s12:updates 901-1000: same-state comparisons\endcsname{1,160}\expandafter\gdef\csname valraw@s12:updates 901-1000: same-state comparisons\endcsname{1160}
\expandafter\gdef\csname val@s12:updates 901-1000: actual direction beats the reverse step\endcsname{87.2}\expandafter\gdef\csname valraw@s12:updates 901-1000: actual direction beats the reverse step\endcsname{87.2}
\expandafter\gdef\csname val@s12:updates 901-1000: three-point candidate beats the actual proposal\endcsname{70.3}\expandafter\gdef\csname valraw@s12:updates 901-1000: three-point candidate beats the actual proposal\endcsname{70.3}
\expandafter\gdef\csname val@s12:updates 901-1000: tokens per valid update thousands\endcsname{245}\expandafter\gdef\csname valraw@s12:updates 901-1000: tokens per valid update thousands\endcsname{245}
\expandafter\gdef\csname val@s12:updates 901-1000: invalid replies\endcsname{0.50}\expandafter\gdef\csname valraw@s12:updates 901-1000: invalid replies\endcsname{0.50}
\expandafter\gdef\csname val@s12:updates 901-1000: severe regressions\endcsname{0}\expandafter\gdef\csname valraw@s12:updates 901-1000: severe regressions\endcsname{0}
\expandafter\gdef\csname val@s12:updates 1001-1100: records per trajectory, median\endcsname{53.0}\expandafter\gdef\csname valraw@s12:updates 1001-1100: records per trajectory, median\endcsname{53.0}
\expandafter\gdef\csname val@s12:updates 1001-1100: records per trajectory, minimum\endcsname{12}\expandafter\gdef\csname valraw@s12:updates 1001-1100: records per trajectory, minimum\endcsname{12}
\expandafter\gdef\csname val@s12:updates 1001-1100: updates that lower the current loss\endcsname{72.6}\expandafter\gdef\csname valraw@s12:updates 1001-1100: updates that lower the current loss\endcsname{72.6}
\expandafter\gdef\csname val@s12:updates 1001-1100: mean decline of the best loss per update percent of L1\endcsname{0.0034}\expandafter\gdef\csname valraw@s12:updates 1001-1100: mean decline of the best loss per update percent of L1\endcsname{0.0034}
\expandafter\gdef\csname val@s12:updates 1001-1100: median relative decline of the best loss over the block\endcsname{3.16}\expandafter\gdef\csname valraw@s12:updates 1001-1100: median relative decline of the best loss over the block\endcsname{3.16}
\expandafter\gdef\csname val@s12:updates 1001-1100: reversal after a rise\endcsname{99.8}\expandafter\gdef\csname valraw@s12:updates 1001-1100: reversal after a rise\endcsname{99.8}
\expandafter\gdef\csname val@s12:updates 1001-1100: reversal after a fall\endcsname{11.4}\expandafter\gdef\csname valraw@s12:updates 1001-1100: reversal after a fall\endcsname{11.4}
\expandafter\gdef\csname val@s12:updates 1001-1100: exact return after a rise\endcsname{36.9}\expandafter\gdef\csname valraw@s12:updates 1001-1100: exact return after a rise\endcsname{36.9}
\expandafter\gdef\csname val@s12:updates 1001-1100: single-coordinate updates\endcsname{67.8}\expandafter\gdef\csname valraw@s12:updates 1001-1100: single-coordinate updates\endcsname{67.8}
\expandafter\gdef\csname val@s12:updates 1001-1100: same-state comparisons\endcsname{1,231}\expandafter\gdef\csname valraw@s12:updates 1001-1100: same-state comparisons\endcsname{1231}
\expandafter\gdef\csname val@s12:updates 1001-1100: actual direction beats the reverse step\endcsname{86.8}\expandafter\gdef\csname valraw@s12:updates 1001-1100: actual direction beats the reverse step\endcsname{86.8}
\expandafter\gdef\csname val@s12:updates 1001-1100: three-point candidate beats the actual proposal\endcsname{66.9}\expandafter\gdef\csname valraw@s12:updates 1001-1100: three-point candidate beats the actual proposal\endcsname{66.9}
\expandafter\gdef\csname val@s12:updates 1001-1100: tokens per valid update thousands\endcsname{272}\expandafter\gdef\csname valraw@s12:updates 1001-1100: tokens per valid update thousands\endcsname{272}
\expandafter\gdef\csname val@s12:updates 1001-1100: invalid replies\endcsname{0.83}\expandafter\gdef\csname valraw@s12:updates 1001-1100: invalid replies\endcsname{0.83}
\expandafter\gdef\csname val@s12:updates 1001-1100: severe regressions\endcsname{0}\expandafter\gdef\csname valraw@s12:updates 1001-1100: severe regressions\endcsname{0}
\expandafter\gdef\csname val@s12:updates 1101-1200: records per trajectory, median\endcsname{51.0}\expandafter\gdef\csname valraw@s12:updates 1101-1200: records per trajectory, median\endcsname{51.0}
\expandafter\gdef\csname val@s12:updates 1101-1200: records per trajectory, minimum\endcsname{6}\expandafter\gdef\csname valraw@s12:updates 1101-1200: records per trajectory, minimum\endcsname{6}
\expandafter\gdef\csname val@s12:updates 1101-1200: updates that lower the current loss\endcsname{71.5}\expandafter\gdef\csname valraw@s12:updates 1101-1200: updates that lower the current loss\endcsname{71.5}
\expandafter\gdef\csname val@s12:updates 1101-1200: mean decline of the best loss per update percent of L1\endcsname{0.0029}\expandafter\gdef\csname valraw@s12:updates 1101-1200: mean decline of the best loss per update percent of L1\endcsname{0.0029}
\expandafter\gdef\csname val@s12:updates 1101-1200: median relative decline of the best loss over the block\endcsname{3.24}\expandafter\gdef\csname valraw@s12:updates 1101-1200: median relative decline of the best loss over the block\endcsname{3.24}
\expandafter\gdef\csname val@s12:updates 1101-1200: reversal after a rise\endcsname{99.4}\expandafter\gdef\csname valraw@s12:updates 1101-1200: reversal after a rise\endcsname{99.4}
\expandafter\gdef\csname val@s12:updates 1101-1200: reversal after a fall\endcsname{12.5}\expandafter\gdef\csname valraw@s12:updates 1101-1200: reversal after a fall\endcsname{12.5}
\expandafter\gdef\csname val@s12:updates 1101-1200: exact return after a rise\endcsname{36.9}\expandafter\gdef\csname valraw@s12:updates 1101-1200: exact return after a rise\endcsname{36.9}
\expandafter\gdef\csname val@s12:updates 1101-1200: single-coordinate updates\endcsname{64.5}\expandafter\gdef\csname valraw@s12:updates 1101-1200: single-coordinate updates\endcsname{64.5}
\expandafter\gdef\csname val@s12:updates 1101-1200: same-state comparisons\endcsname{1,157}\expandafter\gdef\csname valraw@s12:updates 1101-1200: same-state comparisons\endcsname{1157}
\expandafter\gdef\csname val@s12:updates 1101-1200: actual direction beats the reverse step\endcsname{85.7}\expandafter\gdef\csname valraw@s12:updates 1101-1200: actual direction beats the reverse step\endcsname{85.7}
\expandafter\gdef\csname val@s12:updates 1101-1200: three-point candidate beats the actual proposal\endcsname{68.2}\expandafter\gdef\csname valraw@s12:updates 1101-1200: three-point candidate beats the actual proposal\endcsname{68.2}
\expandafter\gdef\csname val@s12:updates 1101-1200: tokens per valid update thousands\endcsname{297}\expandafter\gdef\csname valraw@s12:updates 1101-1200: tokens per valid update thousands\endcsname{297}
\expandafter\gdef\csname val@s12:updates 1101-1200: invalid replies\endcsname{0.63}\expandafter\gdef\csname valraw@s12:updates 1101-1200: invalid replies\endcsname{0.63}
\expandafter\gdef\csname val@s12:updates 1101-1200: severe regressions\endcsname{2}\expandafter\gdef\csname valraw@s12:updates 1101-1200: severe regressions\endcsname{2}
\expandafter\gdef\csname val@s12:updates 1201-1300: records per trajectory, median\endcsname{55.0}\expandafter\gdef\csname valraw@s12:updates 1201-1300: records per trajectory, median\endcsname{55.0}
\expandafter\gdef\csname val@s12:updates 1201-1300: records per trajectory, minimum\endcsname{16}\expandafter\gdef\csname valraw@s12:updates 1201-1300: records per trajectory, minimum\endcsname{16}
\expandafter\gdef\csname val@s12:updates 1201-1300: updates that lower the current loss\endcsname{73.7}\expandafter\gdef\csname valraw@s12:updates 1201-1300: updates that lower the current loss\endcsname{73.7}
\expandafter\gdef\csname val@s12:updates 1201-1300: mean decline of the best loss per update percent of L1\endcsname{0.0031}\expandafter\gdef\csname valraw@s12:updates 1201-1300: mean decline of the best loss per update percent of L1\endcsname{0.0031}
\expandafter\gdef\csname val@s12:updates 1201-1300: median relative decline of the best loss over the block\endcsname{2.96}\expandafter\gdef\csname valraw@s12:updates 1201-1300: median relative decline of the best loss over the block\endcsname{2.96}
\expandafter\gdef\csname val@s12:updates 1201-1300: reversal after a rise\endcsname{99.5}\expandafter\gdef\csname valraw@s12:updates 1201-1300: reversal after a rise\endcsname{99.5}
\expandafter\gdef\csname val@s12:updates 1201-1300: reversal after a fall\endcsname{11.6}\expandafter\gdef\csname valraw@s12:updates 1201-1300: reversal after a fall\endcsname{11.6}
\expandafter\gdef\csname val@s12:updates 1201-1300: exact return after a rise\endcsname{38.3}\expandafter\gdef\csname valraw@s12:updates 1201-1300: exact return after a rise\endcsname{38.3}
\expandafter\gdef\csname val@s12:updates 1201-1300: single-coordinate updates\endcsname{67.5}\expandafter\gdef\csname valraw@s12:updates 1201-1300: single-coordinate updates\endcsname{67.5}
\expandafter\gdef\csname val@s12:updates 1201-1300: same-state comparisons\endcsname{1,266}\expandafter\gdef\csname valraw@s12:updates 1201-1300: same-state comparisons\endcsname{1266}
\expandafter\gdef\csname val@s12:updates 1201-1300: actual direction beats the reverse step\endcsname{87.1}\expandafter\gdef\csname valraw@s12:updates 1201-1300: actual direction beats the reverse step\endcsname{87.1}
\expandafter\gdef\csname val@s12:updates 1201-1300: three-point candidate beats the actual proposal\endcsname{67.7}\expandafter\gdef\csname valraw@s12:updates 1201-1300: three-point candidate beats the actual proposal\endcsname{67.7}
\expandafter\gdef\csname val@s12:updates 1201-1300: tokens per valid update thousands\endcsname{325}\expandafter\gdef\csname valraw@s12:updates 1201-1300: tokens per valid update thousands\endcsname{325}
\expandafter\gdef\csname val@s12:updates 1201-1300: invalid replies\endcsname{1.15}\expandafter\gdef\csname valraw@s12:updates 1201-1300: invalid replies\endcsname{1.15}
\expandafter\gdef\csname val@s12:updates 1201-1300: severe regressions\endcsname{6}\expandafter\gdef\csname valraw@s12:updates 1201-1300: severe regressions\endcsname{6}
\expandafter\gdef\csname val@s12:updates 1301-1400: records per trajectory, median\endcsname{52.0}\expandafter\gdef\csname valraw@s12:updates 1301-1400: records per trajectory, median\endcsname{52.0}
\expandafter\gdef\csname val@s12:updates 1301-1400: records per trajectory, minimum\endcsname{11}\expandafter\gdef\csname valraw@s12:updates 1301-1400: records per trajectory, minimum\endcsname{11}
\expandafter\gdef\csname val@s12:updates 1301-1400: updates that lower the current loss\endcsname{72.3}\expandafter\gdef\csname valraw@s12:updates 1301-1400: updates that lower the current loss\endcsname{72.3}
\expandafter\gdef\csname val@s12:updates 1301-1400: mean decline of the best loss per update percent of L1\endcsname{0.0021}\expandafter\gdef\csname valraw@s12:updates 1301-1400: mean decline of the best loss per update percent of L1\endcsname{0.0021}
\expandafter\gdef\csname val@s12:updates 1301-1400: median relative decline of the best loss over the block\endcsname{2.31}\expandafter\gdef\csname valraw@s12:updates 1301-1400: median relative decline of the best loss over the block\endcsname{2.31}
\expandafter\gdef\csname val@s12:updates 1301-1400: reversal after a rise\endcsname{99.3}\expandafter\gdef\csname valraw@s12:updates 1301-1400: reversal after a rise\endcsname{99.3}
\expandafter\gdef\csname val@s12:updates 1301-1400: reversal after a fall\endcsname{11.4}\expandafter\gdef\csname valraw@s12:updates 1301-1400: reversal after a fall\endcsname{11.4}
\expandafter\gdef\csname val@s12:updates 1301-1400: exact return after a rise\endcsname{38.1}\expandafter\gdef\csname valraw@s12:updates 1301-1400: exact return after a rise\endcsname{38.1}
\expandafter\gdef\csname val@s12:updates 1301-1400: single-coordinate updates\endcsname{68.0}\expandafter\gdef\csname valraw@s12:updates 1301-1400: single-coordinate updates\endcsname{68.0}
\expandafter\gdef\csname val@s12:updates 1301-1400: same-state comparisons\endcsname{1,233}\expandafter\gdef\csname valraw@s12:updates 1301-1400: same-state comparisons\endcsname{1233}
\expandafter\gdef\csname val@s12:updates 1301-1400: actual direction beats the reverse step\endcsname{87.1}\expandafter\gdef\csname valraw@s12:updates 1301-1400: actual direction beats the reverse step\endcsname{87.1}
\expandafter\gdef\csname val@s12:updates 1301-1400: three-point candidate beats the actual proposal\endcsname{68.0}\expandafter\gdef\csname valraw@s12:updates 1301-1400: three-point candidate beats the actual proposal\endcsname{68.0}
\expandafter\gdef\csname val@s12:updates 1301-1400: tokens per valid update thousands\endcsname{350}\expandafter\gdef\csname valraw@s12:updates 1301-1400: tokens per valid update thousands\endcsname{350}
\expandafter\gdef\csname val@s12:updates 1301-1400: invalid replies\endcsname{1.10}\expandafter\gdef\csname valraw@s12:updates 1301-1400: invalid replies\endcsname{1.10}
\expandafter\gdef\csname val@s12:updates 1301-1400: severe regressions\endcsname{3}\expandafter\gdef\csname valraw@s12:updates 1301-1400: severe regressions\endcsname{3}
\expandafter\gdef\csname val@s12:blocks of 100 updates in the window\endcsname{14}\expandafter\gdef\csname valraw@s12:blocks of 100 updates in the window\endcsname{14}
\expandafter\gdef\csname val@s12:fewest records set by one trajectory in one block\endcsname{6}\expandafter\gdef\csname valraw@s12:fewest records set by one trajectory in one block\endcsname{6}
\expandafter\gdef\csname val@s12:smallest block median of records per trajectory\endcsname{51.0}\expandafter\gdef\csname valraw@s12:smallest block median of records per trajectory\endcsname{51.0}
\expandafter\gdef\csname val@s12:largest block median of records per trajectory\endcsname{62.5}\expandafter\gdef\csname valraw@s12:largest block median of records per trajectory\endcsname{62.5}
\expandafter\gdef\csname val@s12:across blocks, smallest share of updates that lower the current loss\endcsname{71.5}\expandafter\gdef\csname valraw@s12:across blocks, smallest share of updates that lower the current loss\endcsname{71.5}
\expandafter\gdef\csname val@s12:across blocks, largest share of updates that lower the current loss\endcsname{75.1}\expandafter\gdef\csname valraw@s12:across blocks, largest share of updates that lower the current loss\endcsname{75.1}
\expandafter\gdef\csname val@s12:across blocks, smallest share of reversal after a rise\endcsname{99.1}\expandafter\gdef\csname valraw@s12:across blocks, smallest share of reversal after a rise\endcsname{99.1}
\expandafter\gdef\csname val@s12:across blocks, largest share of reversal after a rise\endcsname{100.0}\expandafter\gdef\csname valraw@s12:across blocks, largest share of reversal after a rise\endcsname{100.0}
\expandafter\gdef\csname val@s12:across blocks, smallest share of reversal after a fall\endcsname{9.3}\expandafter\gdef\csname valraw@s12:across blocks, smallest share of reversal after a fall\endcsname{9.3}
\expandafter\gdef\csname val@s12:across blocks, largest share of reversal after a fall\endcsname{12.5}\expandafter\gdef\csname valraw@s12:across blocks, largest share of reversal after a fall\endcsname{12.5}
\expandafter\gdef\csname val@s12:across blocks, smallest share of actual direction beats the reverse step\endcsname{85.7}\expandafter\gdef\csname valraw@s12:across blocks, smallest share of actual direction beats the reverse step\endcsname{85.7}
\expandafter\gdef\csname val@s12:across blocks, largest share of actual direction beats the reverse step\endcsname{90.6}\expandafter\gdef\csname valraw@s12:across blocks, largest share of actual direction beats the reverse step\endcsname{90.6}
\expandafter\gdef\csname val@s12:first block: mean decline of the best loss per update percent of L1\endcsname{0.6017}\expandafter\gdef\csname valraw@s12:first block: mean decline of the best loss per update percent of L1\endcsname{0.6017}
\expandafter\gdef\csname val@s12:last block: mean decline of the best loss per update percent of L1\endcsname{0.0021}\expandafter\gdef\csname valraw@s12:last block: mean decline of the best loss per update percent of L1\endcsname{0.0021}
\expandafter\gdef\csname val@s12:first block: exact return after a rise\endcsname{8.9}\expandafter\gdef\csname valraw@s12:first block: exact return after a rise\endcsname{8.9}
\expandafter\gdef\csname val@s12:last block: exact return after a rise\endcsname{38.1}\expandafter\gdef\csname valraw@s12:last block: exact return after a rise\endcsname{38.1}
\expandafter\gdef\csname val@s12:first block: single-coordinate updates\endcsname{32.2}\expandafter\gdef\csname valraw@s12:first block: single-coordinate updates\endcsname{32.2}
\expandafter\gdef\csname val@s12:last block: single-coordinate updates\endcsname{68.0}\expandafter\gdef\csname valraw@s12:last block: single-coordinate updates\endcsname{68.0}
\expandafter\gdef\csname val@s12:first block: tokens per valid update thousands\endcsname{23}\expandafter\gdef\csname valraw@s12:first block: tokens per valid update thousands\endcsname{23}
\expandafter\gdef\csname val@s12:last block: tokens per valid update thousands\endcsname{350}\expandafter\gdef\csname valraw@s12:last block: tokens per valid update thousands\endcsname{350}
\expandafter\gdef\csname val@s12:Q=101: trajectories whose current loss is below that at Q=1 of 36\endcsname{36}\expandafter\gdef\csname valraw@s12:Q=101: trajectories whose current loss is below that at Q=1 of 36\endcsname{36}
\expandafter\gdef\csname val@s12:Q=101: trajectories whose best loss is below that at Q=1 of 36\endcsname{36}\expandafter\gdef\csname valraw@s12:Q=101: trajectories whose best loss is below that at Q=1 of 36\endcsname{36}
\expandafter\gdef\csname val@s12:Q=101: trajectories whose integrated error is below that at Q=1 of 36\endcsname{36}\expandafter\gdef\csname valraw@s12:Q=101: trajectories whose integrated error is below that at Q=1 of 36\endcsname{36}
\expandafter\gdef\csname val@s12:A, Ledger: mean best loss at Q=101\endcsname{0.4171}\expandafter\gdef\csname valraw@s12:A, Ledger: mean best loss at Q=101\endcsname{0.4171}
\expandafter\gdef\csname val@s12:A, Ledger+5: mean best loss at Q=101\endcsname{0.5091}\expandafter\gdef\csname valraw@s12:A, Ledger+5: mean best loss at Q=101\endcsname{0.5091}
\expandafter\gdef\csname val@s12:B, Ledger: mean best loss at Q=101\endcsname{0.9811}\expandafter\gdef\csname valraw@s12:B, Ledger: mean best loss at Q=101\endcsname{0.9811}
\expandafter\gdef\csname val@s12:B, Ledger+5: mean best loss at Q=101\endcsname{0.9334}\expandafter\gdef\csname valraw@s12:B, Ledger+5: mean best loss at Q=101\endcsname{0.9334}
\expandafter\gdef\csname val@s12:C, Ledger: mean best loss at Q=101\endcsname{0.2312}\expandafter\gdef\csname valraw@s12:C, Ledger: mean best loss at Q=101\endcsname{0.2312}
\expandafter\gdef\csname val@s12:C, Ledger+5: mean best loss at Q=101\endcsname{0.2461}\expandafter\gdef\csname valraw@s12:C, Ledger+5: mean best loss at Q=101\endcsname{0.2461}
\expandafter\gdef\csname val@s12:Q=101: Ledger+5 minus Ledger across targets, mean difference\endcsname{+0.0197}\expandafter\gdef\csname valraw@s12:Q=101: Ledger+5 minus Ledger across targets, mean difference\endcsname{+0.0197}
\expandafter\gdef\csname val@s12:Q=101: interval, lower\endcsname{-0.0326}\expandafter\gdef\csname valraw@s12:Q=101: interval, lower\endcsname{-0.0326}
\expandafter\gdef\csname val@s12:Q=101: interval, upper\endcsname{+0.0738}\expandafter\gdef\csname valraw@s12:Q=101: interval, upper\endcsname{+0.0738}
\expandafter\gdef\csname val@s12:Q=201: trajectories whose current loss is below that at Q=101 of 36\endcsname{36}\expandafter\gdef\csname valraw@s12:Q=201: trajectories whose current loss is below that at Q=101 of 36\endcsname{36}
\expandafter\gdef\csname val@s12:Q=201: trajectories whose best loss is below that at Q=101 of 36\endcsname{36}\expandafter\gdef\csname valraw@s12:Q=201: trajectories whose best loss is below that at Q=101 of 36\endcsname{36}
\expandafter\gdef\csname val@s12:Q=201: trajectories whose integrated error is below that at Q=101 of 36\endcsname{36}\expandafter\gdef\csname valraw@s12:Q=201: trajectories whose integrated error is below that at Q=101 of 36\endcsname{36}
\expandafter\gdef\csname val@s12:A, Ledger: mean best loss at Q=201\endcsname{0.2545}\expandafter\gdef\csname valraw@s12:A, Ledger: mean best loss at Q=201\endcsname{0.2545}
\expandafter\gdef\csname val@s12:A, Ledger+5: mean best loss at Q=201\endcsname{0.3556}\expandafter\gdef\csname valraw@s12:A, Ledger+5: mean best loss at Q=201\endcsname{0.3556}
\expandafter\gdef\csname val@s12:B, Ledger: mean best loss at Q=201\endcsname{0.9159}\expandafter\gdef\csname valraw@s12:B, Ledger: mean best loss at Q=201\endcsname{0.9159}
\expandafter\gdef\csname val@s12:B, Ledger+5: mean best loss at Q=201\endcsname{0.9023}\expandafter\gdef\csname valraw@s12:B, Ledger+5: mean best loss at Q=201\endcsname{0.9023}
\expandafter\gdef\csname val@s12:C, Ledger: mean best loss at Q=201\endcsname{0.1498}\expandafter\gdef\csname valraw@s12:C, Ledger: mean best loss at Q=201\endcsname{0.1498}
\expandafter\gdef\csname val@s12:C, Ledger+5: mean best loss at Q=201\endcsname{0.1704}\expandafter\gdef\csname valraw@s12:C, Ledger+5: mean best loss at Q=201\endcsname{0.1704}
\expandafter\gdef\csname val@s12:Q=201: Ledger+5 minus Ledger across targets, mean difference\endcsname{+0.0360}\expandafter\gdef\csname valraw@s12:Q=201: Ledger+5 minus Ledger across targets, mean difference\endcsname{+0.0360}
\expandafter\gdef\csname val@s12:Q=201: interval, lower\endcsname{-0.0432}\expandafter\gdef\csname valraw@s12:Q=201: interval, lower\endcsname{-0.0432}
\expandafter\gdef\csname val@s12:Q=201: interval, upper\endcsname{+0.1170}\expandafter\gdef\csname valraw@s12:Q=201: interval, upper\endcsname{+0.1170}
\expandafter\gdef\csname val@s12:Q=301: trajectories whose current loss is below that at Q=201 of 36\endcsname{35}\expandafter\gdef\csname valraw@s12:Q=301: trajectories whose current loss is below that at Q=201 of 36\endcsname{35}
\expandafter\gdef\csname val@s12:Q=301: trajectories whose best loss is below that at Q=201 of 36\endcsname{36}\expandafter\gdef\csname valraw@s12:Q=301: trajectories whose best loss is below that at Q=201 of 36\endcsname{36}
\expandafter\gdef\csname val@s12:Q=301: trajectories whose integrated error is below that at Q=201 of 36\endcsname{35}\expandafter\gdef\csname valraw@s12:Q=301: trajectories whose integrated error is below that at Q=201 of 36\endcsname{35}
\expandafter\gdef\csname val@s12:A, Ledger: mean best loss at Q=301\endcsname{0.1770}\expandafter\gdef\csname valraw@s12:A, Ledger: mean best loss at Q=301\endcsname{0.1770}
\expandafter\gdef\csname val@s12:A, Ledger+5: mean best loss at Q=301\endcsname{0.3056}\expandafter\gdef\csname valraw@s12:A, Ledger+5: mean best loss at Q=301\endcsname{0.3056}
\expandafter\gdef\csname val@s12:B, Ledger: mean best loss at Q=301\endcsname{0.8841}\expandafter\gdef\csname valraw@s12:B, Ledger: mean best loss at Q=301\endcsname{0.8841}
\expandafter\gdef\csname val@s12:B, Ledger+5: mean best loss at Q=301\endcsname{0.8821}\expandafter\gdef\csname valraw@s12:B, Ledger+5: mean best loss at Q=301\endcsname{0.8821}
\expandafter\gdef\csname val@s12:C, Ledger: mean best loss at Q=301\endcsname{0.1230}\expandafter\gdef\csname valraw@s12:C, Ledger: mean best loss at Q=301\endcsname{0.1230}
\expandafter\gdef\csname val@s12:C, Ledger+5: mean best loss at Q=301\endcsname{0.1431}\expandafter\gdef\csname valraw@s12:C, Ledger+5: mean best loss at Q=301\endcsname{0.1431}
\expandafter\gdef\csname val@s12:Q=301: Ledger+5 minus Ledger across targets, mean difference\endcsname{+0.0489}\expandafter\gdef\csname valraw@s12:Q=301: Ledger+5 minus Ledger across targets, mean difference\endcsname{+0.0489}
\expandafter\gdef\csname val@s12:Q=301: interval, lower\endcsname{-0.0154}\expandafter\gdef\csname valraw@s12:Q=301: interval, lower\endcsname{-0.0154}
\expandafter\gdef\csname val@s12:Q=301: interval, upper\endcsname{+0.1248}\expandafter\gdef\csname valraw@s12:Q=301: interval, upper\endcsname{+0.1248}
\expandafter\gdef\csname val@s12:Q=401: trajectories whose current loss is below that at Q=301 of 36\endcsname{36}\expandafter\gdef\csname valraw@s12:Q=401: trajectories whose current loss is below that at Q=301 of 36\endcsname{36}
\expandafter\gdef\csname val@s12:Q=401: trajectories whose best loss is below that at Q=301 of 36\endcsname{36}\expandafter\gdef\csname valraw@s12:Q=401: trajectories whose best loss is below that at Q=301 of 36\endcsname{36}
\expandafter\gdef\csname val@s12:Q=401: trajectories whose integrated error is below that at Q=301 of 36\endcsname{36}\expandafter\gdef\csname valraw@s12:Q=401: trajectories whose integrated error is below that at Q=301 of 36\endcsname{36}
\expandafter\gdef\csname val@s12:A, Ledger: mean best loss at Q=401\endcsname{0.1381}\expandafter\gdef\csname valraw@s12:A, Ledger: mean best loss at Q=401\endcsname{0.1381}
\expandafter\gdef\csname val@s12:A, Ledger+5: mean best loss at Q=401\endcsname{0.2680}\expandafter\gdef\csname valraw@s12:A, Ledger+5: mean best loss at Q=401\endcsname{0.2680}
\expandafter\gdef\csname val@s12:B, Ledger: mean best loss at Q=401\endcsname{0.8641}\expandafter\gdef\csname valraw@s12:B, Ledger: mean best loss at Q=401\endcsname{0.8641}
\expandafter\gdef\csname val@s12:B, Ledger+5: mean best loss at Q=401\endcsname{0.8653}\expandafter\gdef\csname valraw@s12:B, Ledger+5: mean best loss at Q=401\endcsname{0.8653}
\expandafter\gdef\csname val@s12:C, Ledger: mean best loss at Q=401\endcsname{0.1046}\expandafter\gdef\csname valraw@s12:C, Ledger: mean best loss at Q=401\endcsname{0.1046}
\expandafter\gdef\csname val@s12:C, Ledger+5: mean best loss at Q=401\endcsname{0.0928}\expandafter\gdef\csname valraw@s12:C, Ledger+5: mean best loss at Q=401\endcsname{0.0928}
\expandafter\gdef\csname val@s12:Q=401: Ledger+5 minus Ledger across targets, mean difference\endcsname{+0.0398}\expandafter\gdef\csname valraw@s12:Q=401: Ledger+5 minus Ledger across targets, mean difference\endcsname{+0.0398}
\expandafter\gdef\csname val@s12:Q=401: interval, lower\endcsname{-0.0211}\expandafter\gdef\csname valraw@s12:Q=401: interval, lower\endcsname{-0.0211}
\expandafter\gdef\csname val@s12:Q=401: interval, upper\endcsname{+0.1167}\expandafter\gdef\csname valraw@s12:Q=401: interval, upper\endcsname{+0.1167}
\expandafter\gdef\csname val@s12:Q=501: trajectories whose current loss is below that at Q=401 of 36\endcsname{36}\expandafter\gdef\csname valraw@s12:Q=501: trajectories whose current loss is below that at Q=401 of 36\endcsname{36}
\expandafter\gdef\csname val@s12:Q=501: trajectories whose best loss is below that at Q=401 of 36\endcsname{36}\expandafter\gdef\csname valraw@s12:Q=501: trajectories whose best loss is below that at Q=401 of 36\endcsname{36}
\expandafter\gdef\csname val@s12:Q=501: trajectories whose integrated error is below that at Q=401 of 36\endcsname{35}\expandafter\gdef\csname valraw@s12:Q=501: trajectories whose integrated error is below that at Q=401 of 36\endcsname{35}
\expandafter\gdef\csname val@s12:A, Ledger: mean best loss at Q=501\endcsname{0.1110}\expandafter\gdef\csname valraw@s12:A, Ledger: mean best loss at Q=501\endcsname{0.1110}
\expandafter\gdef\csname val@s12:A, Ledger+5: mean best loss at Q=501\endcsname{0.1897}\expandafter\gdef\csname valraw@s12:A, Ledger+5: mean best loss at Q=501\endcsname{0.1897}
\expandafter\gdef\csname val@s12:B, Ledger: mean best loss at Q=501\endcsname{0.8517}\expandafter\gdef\csname valraw@s12:B, Ledger: mean best loss at Q=501\endcsname{0.8517}
\expandafter\gdef\csname val@s12:B, Ledger+5: mean best loss at Q=501\endcsname{0.8521}\expandafter\gdef\csname valraw@s12:B, Ledger+5: mean best loss at Q=501\endcsname{0.8521}
\expandafter\gdef\csname val@s12:C, Ledger: mean best loss at Q=501\endcsname{0.0859}\expandafter\gdef\csname valraw@s12:C, Ledger: mean best loss at Q=501\endcsname{0.0859}
\expandafter\gdef\csname val@s12:C, Ledger+5: mean best loss at Q=501\endcsname{0.0662}\expandafter\gdef\csname valraw@s12:C, Ledger+5: mean best loss at Q=501\endcsname{0.0662}
\expandafter\gdef\csname val@s12:Q=501: Ledger+5 minus Ledger across targets, mean difference\endcsname{+0.0198}\expandafter\gdef\csname valraw@s12:Q=501: Ledger+5 minus Ledger across targets, mean difference\endcsname{+0.0198}
\expandafter\gdef\csname val@s12:Q=501: interval, lower\endcsname{-0.0306}\expandafter\gdef\csname valraw@s12:Q=501: interval, lower\endcsname{-0.0306}
\expandafter\gdef\csname val@s12:Q=501: interval, upper\endcsname{+0.1010}\expandafter\gdef\csname valraw@s12:Q=501: interval, upper\endcsname{+0.1010}
\expandafter\gdef\csname val@s12:Q=601: trajectories whose current loss is below that at Q=501 of 36\endcsname{36}\expandafter\gdef\csname valraw@s12:Q=601: trajectories whose current loss is below that at Q=501 of 36\endcsname{36}
\expandafter\gdef\csname val@s12:Q=601: trajectories whose best loss is below that at Q=501 of 36\endcsname{36}\expandafter\gdef\csname valraw@s12:Q=601: trajectories whose best loss is below that at Q=501 of 36\endcsname{36}
\expandafter\gdef\csname val@s12:Q=601: trajectories whose integrated error is below that at Q=501 of 36\endcsname{35}\expandafter\gdef\csname valraw@s12:Q=601: trajectories whose integrated error is below that at Q=501 of 36\endcsname{35}
\expandafter\gdef\csname val@s12:A, Ledger: mean best loss at Q=601\endcsname{0.0754}\expandafter\gdef\csname valraw@s12:A, Ledger: mean best loss at Q=601\endcsname{0.0754}
\expandafter\gdef\csname val@s12:A, Ledger+5: mean best loss at Q=601\endcsname{0.1658}\expandafter\gdef\csname valraw@s12:A, Ledger+5: mean best loss at Q=601\endcsname{0.1658}
\expandafter\gdef\csname val@s12:B, Ledger: mean best loss at Q=601\endcsname{0.8320}\expandafter\gdef\csname valraw@s12:B, Ledger: mean best loss at Q=601\endcsname{0.8320}
\expandafter\gdef\csname val@s12:B, Ledger+5: mean best loss at Q=601\endcsname{0.8483}\expandafter\gdef\csname valraw@s12:B, Ledger+5: mean best loss at Q=601\endcsname{0.8483}
\expandafter\gdef\csname val@s12:C, Ledger: mean best loss at Q=601\endcsname{0.0741}\expandafter\gdef\csname valraw@s12:C, Ledger: mean best loss at Q=601\endcsname{0.0741}
\expandafter\gdef\csname val@s12:C, Ledger+5: mean best loss at Q=601\endcsname{0.0571}\expandafter\gdef\csname valraw@s12:C, Ledger+5: mean best loss at Q=601\endcsname{0.0571}
\expandafter\gdef\csname val@s12:Q=601: Ledger+5 minus Ledger across targets, mean difference\endcsname{+0.0299}\expandafter\gdef\csname valraw@s12:Q=601: Ledger+5 minus Ledger across targets, mean difference\endcsname{+0.0299}
\expandafter\gdef\csname val@s12:Q=601: interval, lower\endcsname{-0.0153}\expandafter\gdef\csname valraw@s12:Q=601: interval, lower\endcsname{-0.0153}
\expandafter\gdef\csname val@s12:Q=601: interval, upper\endcsname{+0.1072}\expandafter\gdef\csname valraw@s12:Q=601: interval, upper\endcsname{+0.1072}
\expandafter\gdef\csname val@s12:Q=701: trajectories whose current loss is below that at Q=601 of 36\endcsname{36}\expandafter\gdef\csname valraw@s12:Q=701: trajectories whose current loss is below that at Q=601 of 36\endcsname{36}
\expandafter\gdef\csname val@s12:Q=701: trajectories whose best loss is below that at Q=601 of 36\endcsname{36}\expandafter\gdef\csname valraw@s12:Q=701: trajectories whose best loss is below that at Q=601 of 36\endcsname{36}
\expandafter\gdef\csname val@s12:Q=701: trajectories whose integrated error is below that at Q=601 of 36\endcsname{36}\expandafter\gdef\csname valraw@s12:Q=701: trajectories whose integrated error is below that at Q=601 of 36\endcsname{36}
\expandafter\gdef\csname val@s12:A, Ledger: mean best loss at Q=701\endcsname{0.0648}\expandafter\gdef\csname valraw@s12:A, Ledger: mean best loss at Q=701\endcsname{0.0648}
\expandafter\gdef\csname val@s12:A, Ledger+5: mean best loss at Q=701\endcsname{0.1429}\expandafter\gdef\csname valraw@s12:A, Ledger+5: mean best loss at Q=701\endcsname{0.1429}
\expandafter\gdef\csname val@s12:B, Ledger: mean best loss at Q=701\endcsname{0.8218}\expandafter\gdef\csname valraw@s12:B, Ledger: mean best loss at Q=701\endcsname{0.8218}
\expandafter\gdef\csname val@s12:B, Ledger+5: mean best loss at Q=701\endcsname{0.8426}\expandafter\gdef\csname valraw@s12:B, Ledger+5: mean best loss at Q=701\endcsname{0.8426}
\expandafter\gdef\csname val@s12:C, Ledger: mean best loss at Q=701\endcsname{0.0690}\expandafter\gdef\csname valraw@s12:C, Ledger: mean best loss at Q=701\endcsname{0.0690}
\expandafter\gdef\csname val@s12:C, Ledger+5: mean best loss at Q=701\endcsname{0.0491}\expandafter\gdef\csname valraw@s12:C, Ledger+5: mean best loss at Q=701\endcsname{0.0491}
\expandafter\gdef\csname val@s12:Q=701: Ledger+5 minus Ledger across targets, mean difference\endcsname{+0.0263}\expandafter\gdef\csname valraw@s12:Q=701: Ledger+5 minus Ledger across targets, mean difference\endcsname{+0.0263}
\expandafter\gdef\csname val@s12:Q=701: interval, lower\endcsname{-0.0159}\expandafter\gdef\csname valraw@s12:Q=701: interval, lower\endcsname{-0.0159}
\expandafter\gdef\csname val@s12:Q=701: interval, upper\endcsname{+0.0961}\expandafter\gdef\csname valraw@s12:Q=701: interval, upper\endcsname{+0.0961}
\expandafter\gdef\csname val@s12:Q=801: trajectories whose current loss is below that at Q=701 of 36\endcsname{35}\expandafter\gdef\csname valraw@s12:Q=801: trajectories whose current loss is below that at Q=701 of 36\endcsname{35}
\expandafter\gdef\csname val@s12:Q=801: trajectories whose best loss is below that at Q=701 of 36\endcsname{36}\expandafter\gdef\csname valraw@s12:Q=801: trajectories whose best loss is below that at Q=701 of 36\endcsname{36}
\expandafter\gdef\csname val@s12:Q=801: trajectories whose integrated error is below that at Q=701 of 36\endcsname{34}\expandafter\gdef\csname valraw@s12:Q=801: trajectories whose integrated error is below that at Q=701 of 36\endcsname{34}
\expandafter\gdef\csname val@s12:A, Ledger: mean best loss at Q=801\endcsname{0.0577}\expandafter\gdef\csname valraw@s12:A, Ledger: mean best loss at Q=801\endcsname{0.0577}
\expandafter\gdef\csname val@s12:A, Ledger+5: mean best loss at Q=801\endcsname{0.0975}\expandafter\gdef\csname valraw@s12:A, Ledger+5: mean best loss at Q=801\endcsname{0.0975}
\expandafter\gdef\csname val@s12:B, Ledger: mean best loss at Q=801\endcsname{0.8109}\expandafter\gdef\csname valraw@s12:B, Ledger: mean best loss at Q=801\endcsname{0.8109}
\expandafter\gdef\csname val@s12:B, Ledger+5: mean best loss at Q=801\endcsname{0.8360}\expandafter\gdef\csname valraw@s12:B, Ledger+5: mean best loss at Q=801\endcsname{0.8360}
\expandafter\gdef\csname val@s12:C, Ledger: mean best loss at Q=801\endcsname{0.0650}\expandafter\gdef\csname valraw@s12:C, Ledger: mean best loss at Q=801\endcsname{0.0650}
\expandafter\gdef\csname val@s12:C, Ledger+5: mean best loss at Q=801\endcsname{0.0407}\expandafter\gdef\csname valraw@s12:C, Ledger+5: mean best loss at Q=801\endcsname{0.0407}
\expandafter\gdef\csname val@s12:Q=801: Ledger+5 minus Ledger across targets, mean difference\endcsname{+0.0135}\expandafter\gdef\csname valraw@s12:Q=801: Ledger+5 minus Ledger across targets, mean difference\endcsname{+0.0135}
\expandafter\gdef\csname val@s12:Q=801: interval, lower\endcsname{-0.0134}\expandafter\gdef\csname valraw@s12:Q=801: interval, lower\endcsname{-0.0134}
\expandafter\gdef\csname val@s12:Q=801: interval, upper\endcsname{+0.0564}\expandafter\gdef\csname valraw@s12:Q=801: interval, upper\endcsname{+0.0564}
\expandafter\gdef\csname val@s12:Q=901: trajectories whose current loss is below that at Q=801 of 36\endcsname{35}\expandafter\gdef\csname valraw@s12:Q=901: trajectories whose current loss is below that at Q=801 of 36\endcsname{35}
\expandafter\gdef\csname val@s12:Q=901: trajectories whose best loss is below that at Q=801 of 36\endcsname{36}\expandafter\gdef\csname valraw@s12:Q=901: trajectories whose best loss is below that at Q=801 of 36\endcsname{36}
\expandafter\gdef\csname val@s12:Q=901: trajectories whose integrated error is below that at Q=801 of 36\endcsname{32}\expandafter\gdef\csname valraw@s12:Q=901: trajectories whose integrated error is below that at Q=801 of 36\endcsname{32}
\expandafter\gdef\csname val@s12:A, Ledger: mean best loss at Q=901\endcsname{0.0525}\expandafter\gdef\csname valraw@s12:A, Ledger: mean best loss at Q=901\endcsname{0.0525}
\expandafter\gdef\csname val@s12:A, Ledger+5: mean best loss at Q=901\endcsname{0.0685}\expandafter\gdef\csname valraw@s12:A, Ledger+5: mean best loss at Q=901\endcsname{0.0685}
\expandafter\gdef\csname val@s12:B, Ledger: mean best loss at Q=901\endcsname{0.8035}\expandafter\gdef\csname valraw@s12:B, Ledger: mean best loss at Q=901\endcsname{0.8035}
\expandafter\gdef\csname val@s12:B, Ledger+5: mean best loss at Q=901\endcsname{0.8332}\expandafter\gdef\csname valraw@s12:B, Ledger+5: mean best loss at Q=901\endcsname{0.8332}
\expandafter\gdef\csname val@s12:C, Ledger: mean best loss at Q=901\endcsname{0.0629}\expandafter\gdef\csname valraw@s12:C, Ledger: mean best loss at Q=901\endcsname{0.0629}
\expandafter\gdef\csname val@s12:C, Ledger+5: mean best loss at Q=901\endcsname{0.0374}\expandafter\gdef\csname valraw@s12:C, Ledger+5: mean best loss at Q=901\endcsname{0.0374}
\expandafter\gdef\csname val@s12:Q=901: Ledger+5 minus Ledger across targets, mean difference\endcsname{+0.0068}\expandafter\gdef\csname valraw@s12:Q=901: Ledger+5 minus Ledger across targets, mean difference\endcsname{+0.0068}
\expandafter\gdef\csname val@s12:Q=901: interval, lower\endcsname{-0.0131}\expandafter\gdef\csname valraw@s12:Q=901: interval, lower\endcsname{-0.0131}
\expandafter\gdef\csname val@s12:Q=901: interval, upper\endcsname{+0.0337}\expandafter\gdef\csname valraw@s12:Q=901: interval, upper\endcsname{+0.0337}
\expandafter\gdef\csname val@s12:Q=1001: trajectories whose current loss is below that at Q=901 of 36\endcsname{36}\expandafter\gdef\csname valraw@s12:Q=1001: trajectories whose current loss is below that at Q=901 of 36\endcsname{36}
\expandafter\gdef\csname val@s12:Q=1001: trajectories whose best loss is below that at Q=901 of 36\endcsname{36}\expandafter\gdef\csname valraw@s12:Q=1001: trajectories whose best loss is below that at Q=901 of 36\endcsname{36}
\expandafter\gdef\csname val@s12:Q=1001: trajectories whose integrated error is below that at Q=901 of 36\endcsname{33}\expandafter\gdef\csname valraw@s12:Q=1001: trajectories whose integrated error is below that at Q=901 of 36\endcsname{33}
\expandafter\gdef\csname val@s12:A, Ledger: mean best loss at Q=1001\endcsname{0.0480}\expandafter\gdef\csname valraw@s12:A, Ledger: mean best loss at Q=1001\endcsname{0.0480}
\expandafter\gdef\csname val@s12:A, Ledger+5: mean best loss at Q=1001\endcsname{0.0633}\expandafter\gdef\csname valraw@s12:A, Ledger+5: mean best loss at Q=1001\endcsname{0.0633}
\expandafter\gdef\csname val@s12:B, Ledger: mean best loss at Q=1001\endcsname{0.7988}\expandafter\gdef\csname valraw@s12:B, Ledger: mean best loss at Q=1001\endcsname{0.7988}
\expandafter\gdef\csname val@s12:B, Ledger+5: mean best loss at Q=1001\endcsname{0.8293}\expandafter\gdef\csname valraw@s12:B, Ledger+5: mean best loss at Q=1001\endcsname{0.8293}
\expandafter\gdef\csname val@s12:C, Ledger: mean best loss at Q=1001\endcsname{0.0597}\expandafter\gdef\csname valraw@s12:C, Ledger: mean best loss at Q=1001\endcsname{0.0597}
\expandafter\gdef\csname val@s12:C, Ledger+5: mean best loss at Q=1001\endcsname{0.0319}\expandafter\gdef\csname valraw@s12:C, Ledger+5: mean best loss at Q=1001\endcsname{0.0319}
\expandafter\gdef\csname val@s12:Q=1001: Ledger+5 minus Ledger across targets, mean difference\endcsname{+0.0060}\expandafter\gdef\csname valraw@s12:Q=1001: Ledger+5 minus Ledger across targets, mean difference\endcsname{+0.0060}
\expandafter\gdef\csname val@s12:Q=1001: interval, lower\endcsname{-0.0134}\expandafter\gdef\csname valraw@s12:Q=1001: interval, lower\endcsname{-0.0134}
\expandafter\gdef\csname val@s12:Q=1001: interval, upper\endcsname{+0.0329}\expandafter\gdef\csname valraw@s12:Q=1001: interval, upper\endcsname{+0.0329}
\expandafter\gdef\csname val@s12:Q=1101: trajectories whose current loss is below that at Q=1001 of 36\endcsname{36}\expandafter\gdef\csname valraw@s12:Q=1101: trajectories whose current loss is below that at Q=1001 of 36\endcsname{36}
\expandafter\gdef\csname val@s12:Q=1101: trajectories whose best loss is below that at Q=1001 of 36\endcsname{36}\expandafter\gdef\csname valraw@s12:Q=1101: trajectories whose best loss is below that at Q=1001 of 36\endcsname{36}
\expandafter\gdef\csname val@s12:Q=1101: trajectories whose integrated error is below that at Q=1001 of 36\endcsname{34}\expandafter\gdef\csname valraw@s12:Q=1101: trajectories whose integrated error is below that at Q=1001 of 36\endcsname{34}
\expandafter\gdef\csname val@s12:A, Ledger: mean best loss at Q=1101\endcsname{0.0438}\expandafter\gdef\csname valraw@s12:A, Ledger: mean best loss at Q=1101\endcsname{0.0438}
\expandafter\gdef\csname val@s12:A, Ledger+5: mean best loss at Q=1101\endcsname{0.0545}\expandafter\gdef\csname valraw@s12:A, Ledger+5: mean best loss at Q=1101\endcsname{0.0545}
\expandafter\gdef\csname val@s12:B, Ledger: mean best loss at Q=1101\endcsname{0.7907}\expandafter\gdef\csname valraw@s12:B, Ledger: mean best loss at Q=1101\endcsname{0.7907}
\expandafter\gdef\csname val@s12:B, Ledger+5: mean best loss at Q=1101\endcsname{0.8270}\expandafter\gdef\csname valraw@s12:B, Ledger+5: mean best loss at Q=1101\endcsname{0.8270}
\expandafter\gdef\csname val@s12:C, Ledger: mean best loss at Q=1101\endcsname{0.0584}\expandafter\gdef\csname valraw@s12:C, Ledger: mean best loss at Q=1101\endcsname{0.0584}
\expandafter\gdef\csname val@s12:C, Ledger+5: mean best loss at Q=1101\endcsname{0.0297}\expandafter\gdef\csname valraw@s12:C, Ledger+5: mean best loss at Q=1101\endcsname{0.0297}
\expandafter\gdef\csname val@s12:Q=1101: Ledger+5 minus Ledger across targets, mean difference\endcsname{+0.0061}\expandafter\gdef\csname valraw@s12:Q=1101: Ledger+5 minus Ledger across targets, mean difference\endcsname{+0.0061}
\expandafter\gdef\csname val@s12:Q=1101: interval, lower\endcsname{-0.0133}\expandafter\gdef\csname valraw@s12:Q=1101: interval, lower\endcsname{-0.0133}
\expandafter\gdef\csname val@s12:Q=1101: interval, upper\endcsname{+0.0326}\expandafter\gdef\csname valraw@s12:Q=1101: interval, upper\endcsname{+0.0326}
\expandafter\gdef\csname val@s12:Q=1201: trajectories whose current loss is below that at Q=1101 of 36\endcsname{36}\expandafter\gdef\csname valraw@s12:Q=1201: trajectories whose current loss is below that at Q=1101 of 36\endcsname{36}
\expandafter\gdef\csname val@s12:Q=1201: trajectories whose best loss is below that at Q=1101 of 36\endcsname{36}\expandafter\gdef\csname valraw@s12:Q=1201: trajectories whose best loss is below that at Q=1101 of 36\endcsname{36}
\expandafter\gdef\csname val@s12:Q=1201: trajectories whose integrated error is below that at Q=1101 of 36\endcsname{35}\expandafter\gdef\csname valraw@s12:Q=1201: trajectories whose integrated error is below that at Q=1101 of 36\endcsname{35}
\expandafter\gdef\csname val@s12:A, Ledger: mean best loss at Q=1201\endcsname{0.0412}\expandafter\gdef\csname valraw@s12:A, Ledger: mean best loss at Q=1201\endcsname{0.0412}
\expandafter\gdef\csname val@s12:A, Ledger+5: mean best loss at Q=1201\endcsname{0.0454}\expandafter\gdef\csname valraw@s12:A, Ledger+5: mean best loss at Q=1201\endcsname{0.0454}
\expandafter\gdef\csname val@s12:B, Ledger: mean best loss at Q=1201\endcsname{0.7860}\expandafter\gdef\csname valraw@s12:B, Ledger: mean best loss at Q=1201\endcsname{0.7860}
\expandafter\gdef\csname val@s12:B, Ledger+5: mean best loss at Q=1201\endcsname{0.8251}\expandafter\gdef\csname valraw@s12:B, Ledger+5: mean best loss at Q=1201\endcsname{0.8251}
\expandafter\gdef\csname val@s12:C, Ledger: mean best loss at Q=1201\endcsname{0.0565}\expandafter\gdef\csname valraw@s12:C, Ledger: mean best loss at Q=1201\endcsname{0.0565}
\expandafter\gdef\csname val@s12:C, Ledger+5: mean best loss at Q=1201\endcsname{0.0274}\expandafter\gdef\csname valraw@s12:C, Ledger+5: mean best loss at Q=1201\endcsname{0.0274}
\expandafter\gdef\csname val@s12:Q=1201: Ledger+5 minus Ledger across targets, mean difference\endcsname{+0.0047}\expandafter\gdef\csname valraw@s12:Q=1201: Ledger+5 minus Ledger across targets, mean difference\endcsname{+0.0047}
\expandafter\gdef\csname val@s12:Q=1201: interval, lower\endcsname{-0.0144}\expandafter\gdef\csname valraw@s12:Q=1201: interval, lower\endcsname{-0.0144}
\expandafter\gdef\csname val@s12:Q=1201: interval, upper\endcsname{+0.0294}\expandafter\gdef\csname valraw@s12:Q=1201: interval, upper\endcsname{+0.0294}
\expandafter\gdef\csname val@s12:Q=1301: trajectories whose current loss is below that at Q=1201 of 36\endcsname{36}\expandafter\gdef\csname valraw@s12:Q=1301: trajectories whose current loss is below that at Q=1201 of 36\endcsname{36}
\expandafter\gdef\csname val@s12:Q=1301: trajectories whose best loss is below that at Q=1201 of 36\endcsname{36}\expandafter\gdef\csname valraw@s12:Q=1301: trajectories whose best loss is below that at Q=1201 of 36\endcsname{36}
\expandafter\gdef\csname val@s12:Q=1301: trajectories whose integrated error is below that at Q=1201 of 36\endcsname{35}\expandafter\gdef\csname valraw@s12:Q=1301: trajectories whose integrated error is below that at Q=1201 of 36\endcsname{35}
\expandafter\gdef\csname val@s12:A, Ledger: mean best loss at Q=1301\endcsname{0.0361}\expandafter\gdef\csname valraw@s12:A, Ledger: mean best loss at Q=1301\endcsname{0.0361}
\expandafter\gdef\csname val@s12:A, Ledger+5: mean best loss at Q=1301\endcsname{0.0425}\expandafter\gdef\csname valraw@s12:A, Ledger+5: mean best loss at Q=1301\endcsname{0.0425}
\expandafter\gdef\csname val@s12:B, Ledger: mean best loss at Q=1301\endcsname{0.7764}\expandafter\gdef\csname valraw@s12:B, Ledger: mean best loss at Q=1301\endcsname{0.7764}
\expandafter\gdef\csname val@s12:B, Ledger+5: mean best loss at Q=1301\endcsname{0.8223}\expandafter\gdef\csname valraw@s12:B, Ledger+5: mean best loss at Q=1301\endcsname{0.8223}
\expandafter\gdef\csname val@s12:C, Ledger: mean best loss at Q=1301\endcsname{0.0550}\expandafter\gdef\csname valraw@s12:C, Ledger: mean best loss at Q=1301\endcsname{0.0550}
\expandafter\gdef\csname val@s12:C, Ledger+5: mean best loss at Q=1301\endcsname{0.0259}\expandafter\gdef\csname valraw@s12:C, Ledger+5: mean best loss at Q=1301\endcsname{0.0259}
\expandafter\gdef\csname val@s12:Q=1301: Ledger+5 minus Ledger across targets, mean difference\endcsname{+0.0078}\expandafter\gdef\csname valraw@s12:Q=1301: Ledger+5 minus Ledger across targets, mean difference\endcsname{+0.0078}
\expandafter\gdef\csname val@s12:Q=1301: interval, lower\endcsname{-0.0137}\expandafter\gdef\csname valraw@s12:Q=1301: interval, lower\endcsname{-0.0137}
\expandafter\gdef\csname val@s12:Q=1301: interval, upper\endcsname{+0.0344}\expandafter\gdef\csname valraw@s12:Q=1301: interval, upper\endcsname{+0.0344}
\expandafter\gdef\csname val@s12:Q=1401: trajectories whose current loss is below that at Q=1301 of 36\endcsname{36}\expandafter\gdef\csname valraw@s12:Q=1401: trajectories whose current loss is below that at Q=1301 of 36\endcsname{36}
\expandafter\gdef\csname val@s12:Q=1401: trajectories whose best loss is below that at Q=1301 of 36\endcsname{36}\expandafter\gdef\csname valraw@s12:Q=1401: trajectories whose best loss is below that at Q=1301 of 36\endcsname{36}
\expandafter\gdef\csname val@s12:Q=1401: trajectories whose integrated error is below that at Q=1301 of 36\endcsname{35}\expandafter\gdef\csname valraw@s12:Q=1401: trajectories whose integrated error is below that at Q=1301 of 36\endcsname{35}
\expandafter\gdef\csname val@s12:A, Ledger: mean best loss at Q=1401\endcsname{0.0340}\expandafter\gdef\csname valraw@s12:A, Ledger: mean best loss at Q=1401\endcsname{0.0340}
\expandafter\gdef\csname val@s12:A, Ledger+5: mean best loss at Q=1401\endcsname{0.0389}\expandafter\gdef\csname valraw@s12:A, Ledger+5: mean best loss at Q=1401\endcsname{0.0389}
\expandafter\gdef\csname val@s12:B, Ledger: mean best loss at Q=1401\endcsname{0.7708}\expandafter\gdef\csname valraw@s12:B, Ledger: mean best loss at Q=1401\endcsname{0.7708}
\expandafter\gdef\csname val@s12:B, Ledger+5: mean best loss at Q=1401\endcsname{0.8189}\expandafter\gdef\csname valraw@s12:B, Ledger+5: mean best loss at Q=1401\endcsname{0.8189}
\expandafter\gdef\csname val@s12:C, Ledger: mean best loss at Q=1401\endcsname{0.0541}\expandafter\gdef\csname valraw@s12:C, Ledger: mean best loss at Q=1401\endcsname{0.0541}
\expandafter\gdef\csname val@s12:C, Ledger+5: mean best loss at Q=1401\endcsname{0.0251}\expandafter\gdef\csname valraw@s12:C, Ledger+5: mean best loss at Q=1401\endcsname{0.0251}
\expandafter\gdef\csname val@s12:Q=1401: Ledger+5 minus Ledger across targets, mean difference\endcsname{+0.0080}\expandafter\gdef\csname valraw@s12:Q=1401: Ledger+5 minus Ledger across targets, mean difference\endcsname{+0.0080}
\expandafter\gdef\csname val@s12:Q=1401: interval, lower\endcsname{-0.0139}\expandafter\gdef\csname valraw@s12:Q=1401: interval, lower\endcsname{-0.0139}
\expandafter\gdef\csname val@s12:Q=1401: interval, upper\endcsname{+0.0348}\expandafter\gdef\csname valraw@s12:Q=1401: interval, upper\endcsname{+0.0348}
\expandafter\gdef\csname val@s12:block ends at which all 36 current losses are below the previous block end\endcsname{11}\expandafter\gdef\csname valraw@s12:block ends at which all 36 current losses are below the previous block end\endcsname{11}
\expandafter\gdef\csname val@s12:fewest trajectories with a lower current loss than at the previous block end of 36\endcsname{35}\expandafter\gdef\csname valraw@s12:fewest trajectories with a lower current loss than at the previous block end of 36\endcsname{35}
\expandafter\gdef\csname val@s12:fewest trajectories with a lower integrated error than at the previous block end of 36\endcsname{32}\expandafter\gdef\csname valraw@s12:fewest trajectories with a lower integrated error than at the previous block end of 36\endcsname{32}
\expandafter\gdef\csname val@s12:trajectory-blocks with a lower current loss at the end than at the start\endcsname{501}\expandafter\gdef\csname valraw@s12:trajectory-blocks with a lower current loss at the end than at the start\endcsname{501}
\expandafter\gdef\csname val@s12:trajectory-blocks with a lower integrated error at the end than at the start\endcsname{487}\expandafter\gdef\csname valraw@s12:trajectory-blocks with a lower integrated error at the end than at the start\endcsname{487}
\expandafter\gdef\csname val@s12:trajectory-blocks\endcsname{504}\expandafter\gdef\csname valraw@s12:trajectory-blocks\endcsname{504}
\expandafter\gdef\csname val@s12:block ends at which the interval of the history difference includes zero\endcsname{14}\expandafter\gdef\csname valraw@s12:block ends at which the interval of the history difference includes zero\endcsname{14}
\expandafter\gdef\csname val@s13:updates after the 50th that lower the best loss\endcsname{28,521}\expandafter\gdef\csname valraw@s13:updates after the 50th that lower the best loss\endcsname{28521}
\expandafter\gdef\csname val@s13:drops of at least 1 percent of the best loss: count\endcsname{1,638}\expandafter\gdef\csname valraw@s13:drops of at least 1 percent of the best loss: count\endcsname{1638}
\expandafter\gdef\csname val@s13:drops of at least 1 percent of the best loss: share of the improving updates\endcsname{5.74}\expandafter\gdef\csname valraw@s13:drops of at least 1 percent of the best loss: share of the improving updates\endcsname{5.74}
\expandafter\gdef\csname val@s13:drops of at least 1 percent of the best loss: share of the improvement they carry\endcsname{62.6}\expandafter\gdef\csname valraw@s13:drops of at least 1 percent of the best loss: share of the improvement they carry\endcsname{62.6}
\expandafter\gdef\csname val@s13:drops of at least 1 percent of the best loss: trajectories with at least one\endcsname{34}\expandafter\gdef\csname valraw@s13:drops of at least 1 percent of the best loss: trajectories with at least one\endcsname{34}
\expandafter\gdef\csname val@s13:drops of at least 5 percent of the best loss: count\endcsname{142}\expandafter\gdef\csname valraw@s13:drops of at least 5 percent of the best loss: count\endcsname{142}
\expandafter\gdef\csname val@s13:drops of at least 5 percent of the best loss: share of the improving updates\endcsname{0.50}\expandafter\gdef\csname valraw@s13:drops of at least 5 percent of the best loss: share of the improving updates\endcsname{0.50}
\expandafter\gdef\csname val@s13:drops of at least 5 percent of the best loss: share of the improvement they carry\endcsname{18.8}\expandafter\gdef\csname valraw@s13:drops of at least 5 percent of the best loss: share of the improvement they carry\endcsname{18.8}
\expandafter\gdef\csname val@s13:drops of at least 5 percent of the best loss: trajectories with at least one\endcsname{23}\expandafter\gdef\csname valraw@s13:drops of at least 5 percent of the best loss: trajectories with at least one\endcsname{23}
\expandafter\gdef\csname val@s13:drops of at least 5 percent on target A\endcsname{87}\expandafter\gdef\csname valraw@s13:drops of at least 5 percent on target A\endcsname{87}
\expandafter\gdef\csname val@s13:drops of at least 5 percent on target B\endcsname{0}\expandafter\gdef\csname valraw@s13:drops of at least 5 percent on target B\endcsname{0}
\expandafter\gdef\csname val@s13:drops of at least 5 percent on target C\endcsname{55}\expandafter\gdef\csname valraw@s13:drops of at least 5 percent on target C\endcsname{55}
\expandafter\gdef\csname val@s13:drops of at least 5 percent: multi-coordinate updates\endcsname{47.9}\expandafter\gdef\csname valraw@s13:drops of at least 5 percent: multi-coordinate updates\endcsname{47.9}
\expandafter\gdef\csname val@s13:drops of at least 5 percent: updates that change an activation pattern\endcsname{40.8}\expandafter\gdef\csname valraw@s13:drops of at least 5 percent: updates that change an activation pattern\endcsname{40.8}
\expandafter\gdef\csname val@s13:other improving updates: updates that change an activation pattern\endcsname{22.9}\expandafter\gdef\csname valraw@s13:other improving updates: updates that change an activation pattern\endcsname{22.9}
\expandafter\gdef\csname val@s13:drops of at least 5 percent: proposed from the best network so far\endcsname{91.5}\expandafter\gdef\csname valraw@s13:drops of at least 5 percent: proposed from the best network so far\endcsname{91.5}
\expandafter\gdef\csname val@s13:streaks of any length\endcsname{12,425}\expandafter\gdef\csname valraw@s13:streaks of any length\endcsname{12425}
\expandafter\gdef\csname val@s13:longest streak, in updates\endcsname{20}\expandafter\gdef\csname valraw@s13:longest streak, in updates\endcsname{20}
\expandafter\gdef\csname val@s13:streaks of at least 2 updates after the opening phase: count\endcsname{4,092}\expandafter\gdef\csname valraw@s13:streaks of at least 2 updates after the opening phase: count\endcsname{4092}
\expandafter\gdef\csname val@s13:streaks of at least 2 updates: share of the updates\endcsname{30.1}\expandafter\gdef\csname valraw@s13:streaks of at least 2 updates: share of the updates\endcsname{30.1}
\expandafter\gdef\csname val@s13:streaks of at least 2 updates: share of the improvement\endcsname{49.9}\expandafter\gdef\csname valraw@s13:streaks of at least 2 updates: share of the improvement\endcsname{49.9}
\expandafter\gdef\csname val@s13:streaks of at least 3 updates after the opening phase: count\endcsname{2,527}\expandafter\gdef\csname valraw@s13:streaks of at least 3 updates after the opening phase: count\endcsname{2527}
\expandafter\gdef\csname val@s13:streaks of at least 3 updates: share of the updates\endcsname{23.7}\expandafter\gdef\csname valraw@s13:streaks of at least 3 updates: share of the updates\endcsname{23.7}
\expandafter\gdef\csname val@s13:streaks of at least 3 updates: share of the improvement\endcsname{43.5}\expandafter\gdef\csname valraw@s13:streaks of at least 3 updates: share of the improvement\endcsname{43.5}
\expandafter\gdef\csname val@s13:streaks of at least 5 updates after the opening phase: count\endcsname{988}\expandafter\gdef\csname valraw@s13:streaks of at least 5 updates after the opening phase: count\endcsname{988}
\expandafter\gdef\csname val@s13:streaks of at least 5 updates: share of the updates\endcsname{12.9}\expandafter\gdef\csname valraw@s13:streaks of at least 5 updates: share of the updates\endcsname{12.9}
\expandafter\gdef\csname val@s13:streaks of at least 5 updates: share of the improvement\endcsname{24.4}\expandafter\gdef\csname valraw@s13:streaks of at least 5 updates: share of the improvement\endcsname{24.4}
\expandafter\gdef\csname val@s13:per-trajectory share of the improvement in streaks of at least 3: median\endcsname{45.0}\expandafter\gdef\csname valraw@s13:per-trajectory share of the improvement in streaks of at least 3: median\endcsname{45.0}
\expandafter\gdef\csname val@s13:per-trajectory share: minimum\endcsname{11.6}\expandafter\gdef\csname valraw@s13:per-trajectory share: minimum\endcsname{11.6}
\expandafter\gdef\csname val@s13:per-trajectory share: maximum\endcsname{74.7}\expandafter\gdef\csname valraw@s13:per-trajectory share: maximum\endcsname{74.7}
\expandafter\gdef\csname val@s13:consecutive steps inside streaks\endcsname{10,682}\expandafter\gdef\csname valraw@s13:consecutive steps inside streaks\endcsname{10682}
\expandafter\gdef\csname val@s13:median ratio of a step to the preceding step\endcsname{1.18}\expandafter\gdef\csname valraw@s13:median ratio of a step to the preceding step\endcsname{1.18}
\expandafter\gdef\csname val@s13:steps larger than the preceding step\endcsname{59.5}\expandafter\gdef\csname valraw@s13:steps larger than the preceding step\endcsname{59.5}
\expandafter\gdef\csname val@s13:steps equal to the preceding step\endcsname{11.9}\expandafter\gdef\csname valraw@s13:steps equal to the preceding step\endcsname{11.9}
\expandafter\gdef\csname val@s13:steps smaller than the preceding step\endcsname{28.6}\expandafter\gdef\csname valraw@s13:steps smaller than the preceding step\endcsname{28.6}
\expandafter\gdef\csname val@s13:streaks of at least 5 updates, whole window\endcsname{1,001}\expandafter\gdef\csname valraw@s13:streaks of at least 5 updates, whole window\endcsname{1001}
\expandafter\gdef\csname val@s13:streaks of at least 5 updates that end with a further step in the same direction that raises the loss\endcsname{64.7}\expandafter\gdef\csname valraw@s13:streaks of at least 5 updates that end with a further step in the same direction that raises the loss\endcsname{64.7}
\expandafter\gdef\csname val@s13:streaks of at least 5 updates that are followed by a step back on the same coordinate\endcsname{14.5}\expandafter\gdef\csname valraw@s13:streaks of at least 5 updates that are followed by a step back on the same coordinate\endcsname{14.5}
\expandafter\gdef\csname val@s13:streaks of at least 5 updates that are followed by a change of other coordinates\endcsname{20.1}\expandafter\gdef\csname valraw@s13:streaks of at least 5 updates that are followed by a change of other coordinates\endcsname{20.1}
\expandafter\gdef\csname val@s13:streaks of at least 3 updates on a output weight: share of their improvement\endcsname{61.4}\expandafter\gdef\csname valraw@s13:streaks of at least 3 updates on a output weight: share of their improvement\endcsname{61.4}
\expandafter\gdef\csname val@s13:streaks of at least 3 updates on a hidden bias: share of their improvement\endcsname{27.4}\expandafter\gdef\csname valraw@s13:streaks of at least 3 updates on a hidden bias: share of their improvement\endcsname{27.4}
\expandafter\gdef\csname val@s13:streaks of at least 3 updates on a output bias: share of their improvement\endcsname{7.9}\expandafter\gdef\csname valraw@s13:streaks of at least 3 updates on a output bias: share of their improvement\endcsname{7.9}
\expandafter\gdef\csname val@s13:streaks of at least 3 updates on a hidden weight: share of their improvement\endcsname{3.4}\expandafter\gdef\csname valraw@s13:streaks of at least 3 updates on a hidden weight: share of their improvement\endcsname{3.4}
\expandafter\gdef\csname val@s13:streaks of at least 3 updates on any fixed coordinate set after the opening phase: count\endcsname{3,357}\expandafter\gdef\csname valraw@s13:streaks of at least 3 updates on any fixed coordinate set after the opening phase: count\endcsname{3357}
\expandafter\gdef\csname val@s13:any fixed coordinate set: share of the updates\endcsname{33.1}\expandafter\gdef\csname valraw@s13:any fixed coordinate set: share of the updates\endcsname{33.1}
\expandafter\gdef\csname val@s13:any fixed coordinate set: share of the improvement\endcsname{68.1}\expandafter\gdef\csname valraw@s13:any fixed coordinate set: share of the improvement\endcsname{68.1}
\expandafter\gdef\csname val@s13:streaks of at least 3 updates that move two or more coordinates together: count\endcsname{830}\expandafter\gdef\csname valraw@s13:streaks of at least 3 updates that move two or more coordinates together: count\endcsname{830}
\expandafter\gdef\csname val@s13:streaks on two or more coordinates: share of the improvement\endcsname{24.6}\expandafter\gdef\csname valraw@s13:streaks on two or more coordinates: share of the improvement\endcsname{24.6}
\expandafter\gdef\csname val@s13:streaks on two or more coordinates that end by overshooting\endcsname{54.8}\expandafter\gdef\csname valraw@s13:streaks on two or more coordinates that end by overshooting\endcsname{54.8}
\expandafter\gdef\csname val@s13:A/42/Ledger two-coordinate streak: b 3 before\endcsname{-0.176}\expandafter\gdef\csname valraw@s13:A/42/Ledger two-coordinate streak: b 3 before\endcsname{-0.176}
\expandafter\gdef\csname val@s13:A/42/Ledger two-coordinate streak: b 3 after\endcsname{-1.2}\expandafter\gdef\csname valraw@s13:A/42/Ledger two-coordinate streak: b 3 after\endcsname{-1.2}
\expandafter\gdef\csname val@s13:A/42/Ledger two-coordinate streak: b 6 before\endcsname{-0.079}\expandafter\gdef\csname valraw@s13:A/42/Ledger two-coordinate streak: b 6 before\endcsname{-0.079}
\expandafter\gdef\csname val@s13:A/42/Ledger two-coordinate streak: b 6 after\endcsname{0.14}\expandafter\gdef\csname valraw@s13:A/42/Ledger two-coordinate streak: b 6 after\endcsname{0.14}
\expandafter\gdef\csname val@s13:A/42/Ledger two-coordinate streak: first step of b 3\endcsname{0.09}\expandafter\gdef\csname valraw@s13:A/42/Ledger two-coordinate streak: first step of b 3\endcsname{0.09}
\expandafter\gdef\csname val@s13:A/42/Ledger two-coordinate streak: last step of b 3\endcsname{0.20}\expandafter\gdef\csname valraw@s13:A/42/Ledger two-coordinate streak: last step of b 3\endcsname{0.20}
\expandafter\gdef\csname val@s13:A/42/Ledger reply 50: vertex of the quadratic through the last three evaluations of v 5\endcsname{1.04}\expandafter\gdef\csname valraw@s13:A/42/Ledger reply 50: vertex of the quadratic through the last three evaluations of v 5\endcsname{1.04}
\expandafter\gdef\csname val@s13:A/42/Ledger reply 50: submitted v 5\endcsname{1.03}\expandafter\gdef\csname valraw@s13:A/42/Ledger reply 50: submitted v 5\endcsname{1.03}
\expandafter\gdef\csname val@s13:A/42/Ledger reply 50: submitted c\endcsname{-0.567}\expandafter\gdef\csname valraw@s13:A/42/Ledger reply 50: submitted c\endcsname{-0.567}
\expandafter\gdef\csname val@s13:largest streak: weight value before\endcsname{1.572}\expandafter\gdef\csname valraw@s13:largest streak: weight value before\endcsname{1.572}
\expandafter\gdef\csname val@s13:largest streak: weight value after\endcsname{2.8}\expandafter\gdef\csname valraw@s13:largest streak: weight value after\endcsname{2.8}
\expandafter\gdef\csname val@s13:largest streak: weight value of the overshoot\endcsname{3.0}\expandafter\gdef\csname valraw@s13:largest streak: weight value of the overshoot\endcsname{3.0}
\expandafter\gdef\csname val@s13:largest streak: loss at the overshoot\endcsname{0.113189}\expandafter\gdef\csname valraw@s13:largest streak: loss at the overshoot\endcsname{0.113189}
\expandafter\gdef\csname val@s13:largest streak: weight value after the step back\endcsname{2.7}\expandafter\gdef\csname valraw@s13:largest streak: weight value after the step back\endcsname{2.7}
\expandafter\gdef\csname val@s13:largest streak: loss after the step back\endcsname{0.110760}\expandafter\gdef\csname valraw@s13:largest streak: loss after the step back\endcsname{0.110760}
\expandafter\gdef\csname val@s13:largest streak: loss at its end, six decimals\endcsname{0.110987}\expandafter\gdef\csname valraw@s13:largest streak: loss at its end, six decimals\endcsname{0.110987}
\expandafter\gdef\csname val@s13:largest streak: number of updates\endcsname{7}\expandafter\gdef\csname valraw@s13:largest streak: number of updates\endcsname{7}
\expandafter\gdef\csname val@s13:largest streak: relative drop of the loss\endcsname{25.3}\expandafter\gdef\csname valraw@s13:largest streak: relative drop of the loss\endcsname{25.3}
\expandafter\gdef\csname val@s13:largest streak: loss before\endcsname{0.1485}\expandafter\gdef\csname valraw@s13:largest streak: loss before\endcsname{0.1485}
\expandafter\gdef\csname val@s13:largest streak: loss after\endcsname{0.1110}\expandafter\gdef\csname valraw@s13:largest streak: loss after\endcsname{0.1110}
\expandafter\gdef\csname val@s13:largest streak: step 1\endcsname{0.028}\expandafter\gdef\csname valraw@s13:largest streak: step 1\endcsname{0.028}
\expandafter\gdef\csname val@s13:largest streak: step 2\endcsname{0.050}\expandafter\gdef\csname valraw@s13:largest streak: step 2\endcsname{0.050}
\expandafter\gdef\csname val@s13:largest streak: step 3\endcsname{0.050}\expandafter\gdef\csname valraw@s13:largest streak: step 3\endcsname{0.050}
\expandafter\gdef\csname val@s13:largest streak: step 4\endcsname{0.100}\expandafter\gdef\csname valraw@s13:largest streak: step 4\endcsname{0.100}
\expandafter\gdef\csname val@s13:largest streak: step 5\endcsname{0.200}\expandafter\gdef\csname valraw@s13:largest streak: step 5\endcsname{0.200}
\expandafter\gdef\csname val@s13:largest streak: step 6\endcsname{0.300}\expandafter\gdef\csname valraw@s13:largest streak: step 6\endcsname{0.300}
\expandafter\gdef\csname val@s13:largest streak: step 7\endcsname{0.500}\expandafter\gdef\csname valraw@s13:largest streak: step 7\endcsname{0.500}
\expandafter\gdef\csname val@s13:A/42/Ledger two-coordinate streak: smallest step of b 3\endcsname{0.03}\expandafter\gdef\csname valraw@s13:A/42/Ledger two-coordinate streak: smallest step of b 3\endcsname{0.03}
\expandafter\gdef\csname val@s14:reasoning on: trajectories with L 501 < L 251 < L 1 of 36\endcsname{36}\expandafter\gdef\csname valraw@s14:reasoning on: trajectories with L 501 < L 251 < L 1 of 36\endcsname{36}
\expandafter\gdef\csname val@s14:reasoning on: trajectories with L 501 < L 1 of 36\endcsname{36}\expandafter\gdef\csname valraw@s14:reasoning on: trajectories with L 501 < L 1 of 36\endcsname{36}
\expandafter\gdef\csname val@s14:reasoning on: updates that lower the loss\endcsname{73.8}\expandafter\gdef\csname valraw@s14:reasoning on: updates that lower the loss\endcsname{73.8}
\expandafter\gdef\csname val@s14:reasoning on: updates that set a record\endcsname{58.2}\expandafter\gdef\csname valraw@s14:reasoning on: updates that set a record\endcsname{58.2}
\expandafter\gdef\csname val@s14:reasoning on: single-coordinate updates\endcsname{53.0}\expandafter\gdef\csname valraw@s14:reasoning on: single-coordinate updates\endcsname{53.0}
\expandafter\gdef\csname val@s14:reasoning on: proposals identical to the current weights\endcsname{0.8}\expandafter\gdef\csname valraw@s14:reasoning on: proposals identical to the current weights\endcsname{0.8}
\expandafter\gdef\csname val@s14:reasoning on: proposals that revisit an earlier vector\endcsname{6.9}\expandafter\gdef\csname valraw@s14:reasoning on: proposals that revisit an earlier vector\endcsname{6.9}
\expandafter\gdef\csname val@s14:reasoning on: same-coordinate pairs after a rise\endcsname{1,471}\expandafter\gdef\csname valraw@s14:reasoning on: same-coordinate pairs after a rise\endcsname{1471}
\expandafter\gdef\csname val@s14:reasoning on: reversal after a rise\endcsname{99.6}\expandafter\gdef\csname valraw@s14:reasoning on: reversal after a rise\endcsname{99.6}
\expandafter\gdef\csname val@s14:reasoning on: same-coordinate pairs after a fall\endcsname{4,708}\expandafter\gdef\csname valraw@s14:reasoning on: same-coordinate pairs after a fall\endcsname{4708}
\expandafter\gdef\csname val@s14:reasoning on: reversal after a fall\endcsname{10.5}\expandafter\gdef\csname valraw@s14:reasoning on: reversal after a fall\endcsname{10.5}
\expandafter\gdef\csname val@s14:reasoning on: exact return after a rise\endcsname{19.5}\expandafter\gdef\csname valraw@s14:reasoning on: exact return after a rise\endcsname{19.5}
\expandafter\gdef\csname val@s14:reasoning on: share of the improvement after update 50 in streaks of at least 3 on any fixed coordinate set\endcsname{67.0}\expandafter\gdef\csname valraw@s14:reasoning on: share of the improvement after update 50 in streaks of at least 3 on any fixed coordinate set\endcsname{67.0}
\expandafter\gdef\csname val@s14:reasoning on: share of the improvement after update 50 in single-weight streaks of at least 3\endcsname{40.6}\expandafter\gdef\csname valraw@s14:reasoning on: share of the improvement after update 50 in single-weight streaks of at least 3\endcsname{40.6}
\expandafter\gdef\csname val@s14:reasoning on: median ratio of a step to the preceding step in single-weight streaks\endcsname{1.25}\expandafter\gdef\csname valraw@s14:reasoning on: median ratio of a step to the preceding step in single-weight streaks\endcsname{1.25}
\expandafter\gdef\csname val@s14:reasoning on: severe regressions\endcsname{9}\expandafter\gdef\csname valraw@s14:reasoning on: severe regressions\endcsname{9}
\expandafter\gdef\csname val@s14:reasoning on, A: median L 501/L 1\endcsname{0.089}\expandafter\gdef\csname valraw@s14:reasoning on, A: median L 501/L 1\endcsname{0.089}
\expandafter\gdef\csname val@s14:reasoning on, A, Ledger: mean best loss after 500 updates\endcsname{0.1110}\expandafter\gdef\csname valraw@s14:reasoning on, A, Ledger: mean best loss after 500 updates\endcsname{0.1110}
\expandafter\gdef\csname val@s14:reasoning on, A, Ledger+5: mean best loss after 500 updates\endcsname{0.1897}\expandafter\gdef\csname valraw@s14:reasoning on, A, Ledger+5: mean best loss after 500 updates\endcsname{0.1897}
\expandafter\gdef\csname val@s14:reasoning on, B: median L 501/L 1\endcsname{0.686}\expandafter\gdef\csname valraw@s14:reasoning on, B: median L 501/L 1\endcsname{0.686}
\expandafter\gdef\csname val@s14:reasoning on, B, Ledger: mean best loss after 500 updates\endcsname{0.8517}\expandafter\gdef\csname valraw@s14:reasoning on, B, Ledger: mean best loss after 500 updates\endcsname{0.8517}
\expandafter\gdef\csname val@s14:reasoning on, B, Ledger+5: mean best loss after 500 updates\endcsname{0.8521}\expandafter\gdef\csname valraw@s14:reasoning on, B, Ledger+5: mean best loss after 500 updates\endcsname{0.8521}
\expandafter\gdef\csname val@s14:reasoning on, C: median L 501/L 1\endcsname{0.046}\expandafter\gdef\csname valraw@s14:reasoning on, C: median L 501/L 1\endcsname{0.046}
\expandafter\gdef\csname val@s14:reasoning on, C, Ledger: mean best loss after 500 updates\endcsname{0.0859}\expandafter\gdef\csname valraw@s14:reasoning on, C, Ledger: mean best loss after 500 updates\endcsname{0.0859}
\expandafter\gdef\csname val@s14:reasoning on, C, Ledger+5: mean best loss after 500 updates\endcsname{0.0662}\expandafter\gdef\csname valraw@s14:reasoning on, C, Ledger+5: mean best loss after 500 updates\endcsname{0.0662}
\expandafter\gdef\csname val@s14:reasoning off: trajectories with L 501 < L 251 < L 1 of 36\endcsname{31}\expandafter\gdef\csname valraw@s14:reasoning off: trajectories with L 501 < L 251 < L 1 of 36\endcsname{31}
\expandafter\gdef\csname val@s14:reasoning off: trajectories with L 501 < L 1 of 36\endcsname{36}\expandafter\gdef\csname valraw@s14:reasoning off: trajectories with L 501 < L 1 of 36\endcsname{36}
\expandafter\gdef\csname val@s14:reasoning off: updates that lower the loss\endcsname{22.8}\expandafter\gdef\csname valraw@s14:reasoning off: updates that lower the loss\endcsname{22.8}
\expandafter\gdef\csname val@s14:reasoning off: updates that set a record\endcsname{8.8}\expandafter\gdef\csname valraw@s14:reasoning off: updates that set a record\endcsname{8.8}
\expandafter\gdef\csname val@s14:reasoning off: single-coordinate updates\endcsname{25.6}\expandafter\gdef\csname valraw@s14:reasoning off: single-coordinate updates\endcsname{25.6}
\expandafter\gdef\csname val@s14:reasoning off: proposals identical to the current weights\endcsname{61.9}\expandafter\gdef\csname valraw@s14:reasoning off: proposals identical to the current weights\endcsname{61.9}
\expandafter\gdef\csname val@s14:reasoning off: proposals that revisit an earlier vector\endcsname{20.2}\expandafter\gdef\csname valraw@s14:reasoning off: proposals that revisit an earlier vector\endcsname{20.2}
\expandafter\gdef\csname val@s14:reasoning off: same-coordinate pairs after a rise\endcsname{1,561}\expandafter\gdef\csname valraw@s14:reasoning off: same-coordinate pairs after a rise\endcsname{1561}
\expandafter\gdef\csname val@s14:reasoning off: reversal after a rise\endcsname{97.6}\expandafter\gdef\csname valraw@s14:reasoning off: reversal after a rise\endcsname{97.6}
\expandafter\gdef\csname val@s14:reasoning off: same-coordinate pairs after a fall\endcsname{1,548}\expandafter\gdef\csname valraw@s14:reasoning off: same-coordinate pairs after a fall\endcsname{1548}
\expandafter\gdef\csname val@s14:reasoning off: reversal after a fall\endcsname{39.1}\expandafter\gdef\csname valraw@s14:reasoning off: reversal after a fall\endcsname{39.1}
\expandafter\gdef\csname val@s14:reasoning off: exact return after a rise\endcsname{64.7}\expandafter\gdef\csname valraw@s14:reasoning off: exact return after a rise\endcsname{64.7}
\expandafter\gdef\csname val@s14:reasoning off: share of the improvement after update 50 in streaks of at least 3 on any fixed coordinate set\endcsname{35.4}\expandafter\gdef\csname valraw@s14:reasoning off: share of the improvement after update 50 in streaks of at least 3 on any fixed coordinate set\endcsname{35.4}
\expandafter\gdef\csname val@s14:reasoning off: share of the improvement after update 50 in single-weight streaks of at least 3\endcsname{20.9}\expandafter\gdef\csname valraw@s14:reasoning off: share of the improvement after update 50 in single-weight streaks of at least 3\endcsname{20.9}
\expandafter\gdef\csname val@s14:reasoning off: median ratio of a step to the preceding step in single-weight streaks\endcsname{1.00}\expandafter\gdef\csname valraw@s14:reasoning off: median ratio of a step to the preceding step in single-weight streaks\endcsname{1.00}
\expandafter\gdef\csname val@s14:reasoning off: severe regressions\endcsname{0}\expandafter\gdef\csname valraw@s14:reasoning off: severe regressions\endcsname{0}
\expandafter\gdef\csname val@s14:reasoning off, A: median L 501/L 1\endcsname{0.760}\expandafter\gdef\csname valraw@s14:reasoning off, A: median L 501/L 1\endcsname{0.760}
\expandafter\gdef\csname val@s14:reasoning off, A, Ledger: mean best loss after 500 updates\endcsname{1.0593}\expandafter\gdef\csname valraw@s14:reasoning off, A, Ledger: mean best loss after 500 updates\endcsname{1.0593}
\expandafter\gdef\csname val@s14:reasoning off, A, Ledger+5: mean best loss after 500 updates\endcsname{0.9212}\expandafter\gdef\csname valraw@s14:reasoning off, A, Ledger+5: mean best loss after 500 updates\endcsname{0.9212}
\expandafter\gdef\csname val@s14:reasoning off, B: median L 501/L 1\endcsname{0.831}\expandafter\gdef\csname valraw@s14:reasoning off, B: median L 501/L 1\endcsname{0.831}
\expandafter\gdef\csname val@s14:reasoning off, B, Ledger: mean best loss after 500 updates\endcsname{1.0607}\expandafter\gdef\csname valraw@s14:reasoning off, B, Ledger: mean best loss after 500 updates\endcsname{1.0607}
\expandafter\gdef\csname val@s14:reasoning off, B, Ledger+5: mean best loss after 500 updates\endcsname{1.0959}\expandafter\gdef\csname valraw@s14:reasoning off, B, Ledger+5: mean best loss after 500 updates\endcsname{1.0959}
\expandafter\gdef\csname val@s14:reasoning off, C: median L 501/L 1\endcsname{0.510}\expandafter\gdef\csname valraw@s14:reasoning off, C: median L 501/L 1\endcsname{0.510}
\expandafter\gdef\csname val@s14:reasoning off, C, Ledger: mean best loss after 500 updates\endcsname{1.1155}\expandafter\gdef\csname valraw@s14:reasoning off, C, Ledger: mean best loss after 500 updates\endcsname{1.1155}
\expandafter\gdef\csname val@s14:reasoning off, C, Ledger+5: mean best loss after 500 updates\endcsname{0.7819}\expandafter\gdef\csname valraw@s14:reasoning off, C, Ledger+5: mean best loss after 500 updates\endcsname{0.7819}
\expandafter\gdef\csname val@s14:A: starts at which reasoning off reaches the lower best loss of 12\endcsname{0}\expandafter\gdef\csname valraw@s14:A: starts at which reasoning off reaches the lower best loss of 12\endcsname{0}
\expandafter\gdef\csname val@s14:B: starts at which reasoning off reaches the lower best loss of 12\endcsname{0}\expandafter\gdef\csname valraw@s14:B: starts at which reasoning off reaches the lower best loss of 12\endcsname{0}
\expandafter\gdef\csname val@s14:C: starts at which reasoning off reaches the lower best loss of 12\endcsname{0}\expandafter\gdef\csname valraw@s14:C: starts at which reasoning off reaches the lower best loss of 12\endcsname{0}
\expandafter\gdef\csname val@s14:starts at which reasoning off reaches the lower best loss of 36\endcsname{0}\expandafter\gdef\csname valraw@s14:starts at which reasoning off reaches the lower best loss of 36\endcsname{0}
\expandafter\gdef\csname val@s14:geometric mean ratio of best loss, reasoning off over reasoning on\endcsname{5.03}\expandafter\gdef\csname valraw@s14:geometric mean ratio of best loss, reasoning off over reasoning on\endcsname{5.03}
\expandafter\gdef\csname val@s14:ratio interval, lower\endcsname{3.78}\expandafter\gdef\csname valraw@s14:ratio interval, lower\endcsname{3.78}
\expandafter\gdef\csname val@s14:ratio interval, upper\endcsname{6.68}\expandafter\gdef\csname valraw@s14:ratio interval, upper\endcsname{6.68}
\expandafter\gdef\csname val@s14:A: geometric mean ratio of best loss, reasoning off over reasoning on\endcsname{7.87}\expandafter\gdef\csname valraw@s14:A: geometric mean ratio of best loss, reasoning off over reasoning on\endcsname{7.87}
\expandafter\gdef\csname val@s14:B: geometric mean ratio of best loss, reasoning off over reasoning on\endcsname{1.26}\expandafter\gdef\csname valraw@s14:B: geometric mean ratio of best loss, reasoning off over reasoning on\endcsname{1.26}
\expandafter\gdef\csname val@s14:C: geometric mean ratio of best loss, reasoning off over reasoning on\endcsname{12.82}\expandafter\gdef\csname valraw@s14:C: geometric mean ratio of best loss, reasoning off over reasoning on\endcsname{12.82}
\expandafter\gdef\csname val@s14:reasoning off: replies in the 500-update windows\endcsname{18,027}\expandafter\gdef\csname valraw@s14:reasoning off: replies in the 500-update windows\endcsname{18027}
\expandafter\gdef\csname val@s14:reasoning off: invalid replies\endcsname{27}\expandafter\gdef\csname valraw@s14:reasoning off: invalid replies\endcsname{27}
\expandafter\gdef\csname val@s14:reasoning on: input tokens per valid update, thousands\endcsname{64}\expandafter\gdef\csname valraw@s14:reasoning on: input tokens per valid update, thousands\endcsname{64}
\expandafter\gdef\csname val@s14:reasoning on: output tokens per valid update\endcsname{7,167}\expandafter\gdef\csname valraw@s14:reasoning on: output tokens per valid update\endcsname{7167}
\expandafter\gdef\csname val@s14:reasoning off: input tokens per valid update, thousands\endcsname{68}\expandafter\gdef\csname valraw@s14:reasoning off: input tokens per valid update, thousands\endcsname{68}
\expandafter\gdef\csname val@s14:reasoning off: output tokens per valid update\endcsname{239}\expandafter\gdef\csname valraw@s14:reasoning off: output tokens per valid update\endcsname{239}
\expandafter\gdef\csname val@s14:reasoning on: updates that change the weights\endcsname{17,855}\expandafter\gdef\csname valraw@s14:reasoning on: updates that change the weights\endcsname{17855}
\expandafter\gdef\csname val@s14:reasoning on: weight-changing updates that lower the loss\endcsname{74.4}\expandafter\gdef\csname valraw@s14:reasoning on: weight-changing updates that lower the loss\endcsname{74.4}
\expandafter\gdef\csname val@s14:reasoning on: weight-changing updates that raise the loss\endcsname{24.3}\expandafter\gdef\csname valraw@s14:reasoning on: weight-changing updates that raise the loss\endcsname{24.3}
\expandafter\gdef\csname val@s14:reasoning on: median length of a weight-changing update\endcsname{0.020}\expandafter\gdef\csname valraw@s14:reasoning on: median length of a weight-changing update\endcsname{0.020}
\expandafter\gdef\csname val@s14:reasoning on: weight-changing updates that change the output layer only\endcsname{52.8}\expandafter\gdef\csname valraw@s14:reasoning on: weight-changing updates that change the output layer only\endcsname{52.8}
\expandafter\gdef\csname val@s14:reasoning on: median relative gain of a loss-lowering update\endcsname{0.07}\expandafter\gdef\csname valraw@s14:reasoning on: median relative gain of a loss-lowering update\endcsname{0.07}
\expandafter\gdef\csname val@s14:reasoning off: updates that change the weights\endcsname{6,852}\expandafter\gdef\csname valraw@s14:reasoning off: updates that change the weights\endcsname{6852}
\expandafter\gdef\csname val@s14:reasoning off: weight-changing updates that lower the loss\endcsname{59.9}\expandafter\gdef\csname valraw@s14:reasoning off: weight-changing updates that lower the loss\endcsname{59.9}
\expandafter\gdef\csname val@s14:reasoning off: weight-changing updates that raise the loss\endcsname{39.1}\expandafter\gdef\csname valraw@s14:reasoning off: weight-changing updates that raise the loss\endcsname{39.1}
\expandafter\gdef\csname val@s14:reasoning off: median length of a weight-changing update\endcsname{0.025}\expandafter\gdef\csname valraw@s14:reasoning off: median length of a weight-changing update\endcsname{0.025}
\expandafter\gdef\csname val@s14:reasoning off: weight-changing updates that change the output layer only\endcsname{73.5}\expandafter\gdef\csname valraw@s14:reasoning off: weight-changing updates that change the output layer only\endcsname{73.5}
\expandafter\gdef\csname val@s14:reasoning off: median relative gain of a loss-lowering update\endcsname{0.08}\expandafter\gdef\csname valraw@s14:reasoning off: median relative gain of a loss-lowering update\endcsname{0.08}
\expandafter\gdef\csname val@s14:reasoning on: improvement after update 50, share of the initial loss\endcsname{20.9}\expandafter\gdef\csname valraw@s14:reasoning on: improvement after update 50, share of the initial loss\endcsname{20.9}
\expandafter\gdef\csname val@s14:reasoning on: improvement after update 50 from updates that change the hidden layer, share of the initial loss\endcsname{8.5}\expandafter\gdef\csname valraw@s14:reasoning on: improvement after update 50 from updates that change the hidden layer, share of the initial loss\endcsname{8.5}
\expandafter\gdef\csname val@s14:reasoning off: improvement after update 50, share of the initial loss\endcsname{11.4}\expandafter\gdef\csname valraw@s14:reasoning off: improvement after update 50, share of the initial loss\endcsname{11.4}
\expandafter\gdef\csname val@s14:reasoning off: improvement after update 50 from updates that change the hidden layer, share of the initial loss\endcsname{5.1}\expandafter\gdef\csname valraw@s14:reasoning off: improvement after update 50 from updates that change the hidden layer, share of the initial loss\endcsname{5.1}
\expandafter\gdef\csname val@s15:Full interface: trajectories with L 201 < L 101 < L 1 of 36\endcsname{36}\expandafter\gdef\csname valraw@s15:Full interface: trajectories with L 201 < L 101 < L 1 of 36\endcsname{36}
\expandafter\gdef\csname val@s15:Full interface: trajectories with L 201 < L 1 of 36\endcsname{36}\expandafter\gdef\csname valraw@s15:Full interface: trajectories with L 201 < L 1 of 36\endcsname{36}
\expandafter\gdef\csname val@s15:Full interface: median L 201/L 1\endcsname{0.240}\expandafter\gdef\csname valraw@s15:Full interface: median L 201/L 1\endcsname{0.240}
\expandafter\gdef\csname val@s15:Full interface: median loss after the first proposal relative to L 1\endcsname{0.890}\expandafter\gdef\csname valraw@s15:Full interface: median loss after the first proposal relative to L 1\endcsname{0.890}
\expandafter\gdef\csname val@s15:Full interface: updates that lower the loss\endcsname{73.6}\expandafter\gdef\csname valraw@s15:Full interface: updates that lower the loss\endcsname{73.6}
\expandafter\gdef\csname val@s15:Full interface: updates that set a record\endcsname{60.0}\expandafter\gdef\csname valraw@s15:Full interface: updates that set a record\endcsname{60.0}
\expandafter\gdef\csname val@s15:Full interface: proposals identical to the current weights\endcsname{0.6}\expandafter\gdef\csname valraw@s15:Full interface: proposals identical to the current weights\endcsname{0.6}
\expandafter\gdef\csname val@s15:Full interface: proposals that revisit an earlier vector\endcsname{4.9}\expandafter\gdef\csname valraw@s15:Full interface: proposals that revisit an earlier vector\endcsname{4.9}
\expandafter\gdef\csname val@s15:Full interface: single-coordinate updates\endcsname{42.1}\expandafter\gdef\csname valraw@s15:Full interface: single-coordinate updates\endcsname{42.1}
\expandafter\gdef\csname val@s15:Full interface: same-coordinate pairs after a rise\endcsname{410}\expandafter\gdef\csname valraw@s15:Full interface: same-coordinate pairs after a rise\endcsname{410}
\expandafter\gdef\csname val@s15:Full interface: reversal after a rise\endcsname{99.5}\expandafter\gdef\csname valraw@s15:Full interface: reversal after a rise\endcsname{99.5}
\expandafter\gdef\csname val@s15:Full interface: same-coordinate pairs after a fall\endcsname{1,447}\expandafter\gdef\csname valraw@s15:Full interface: same-coordinate pairs after a fall\endcsname{1447}
\expandafter\gdef\csname val@s15:Full interface: reversal after a fall\endcsname{10.2}\expandafter\gdef\csname valraw@s15:Full interface: reversal after a fall\endcsname{10.2}
\expandafter\gdef\csname val@s15:Full interface: median ratio of a step to the preceding step in single-weight streaks\endcsname{1.25}\expandafter\gdef\csname valraw@s15:Full interface: median ratio of a step to the preceding step in single-weight streaks\endcsname{1.25}
\expandafter\gdef\csname val@s15:No structural description: trajectories with L 201 < L 101 < L 1 of 36\endcsname{36}\expandafter\gdef\csname valraw@s15:No structural description: trajectories with L 201 < L 101 < L 1 of 36\endcsname{36}
\expandafter\gdef\csname val@s15:No structural description: trajectories with L 201 < L 1 of 36\endcsname{36}\expandafter\gdef\csname valraw@s15:No structural description: trajectories with L 201 < L 1 of 36\endcsname{36}
\expandafter\gdef\csname val@s15:No structural description: median L 201/L 1\endcsname{0.187}\expandafter\gdef\csname valraw@s15:No structural description: median L 201/L 1\endcsname{0.187}
\expandafter\gdef\csname val@s15:No structural description: median loss after the first proposal relative to L 1\endcsname{0.798}\expandafter\gdef\csname valraw@s15:No structural description: median loss after the first proposal relative to L 1\endcsname{0.798}
\expandafter\gdef\csname val@s15:No structural description: updates that lower the loss\endcsname{72.7}\expandafter\gdef\csname valraw@s15:No structural description: updates that lower the loss\endcsname{72.7}
\expandafter\gdef\csname val@s15:No structural description: updates that set a record\endcsname{57.2}\expandafter\gdef\csname valraw@s15:No structural description: updates that set a record\endcsname{57.2}
\expandafter\gdef\csname val@s15:No structural description: proposals identical to the current weights\endcsname{0.9}\expandafter\gdef\csname valraw@s15:No structural description: proposals identical to the current weights\endcsname{0.9}
\expandafter\gdef\csname val@s15:No structural description: proposals that revisit an earlier vector\endcsname{5.6}\expandafter\gdef\csname valraw@s15:No structural description: proposals that revisit an earlier vector\endcsname{5.6}
\expandafter\gdef\csname val@s15:No structural description: single-coordinate updates\endcsname{42.4}\expandafter\gdef\csname valraw@s15:No structural description: single-coordinate updates\endcsname{42.4}
\expandafter\gdef\csname val@s15:No structural description: same-coordinate pairs after a rise\endcsname{458}\expandafter\gdef\csname valraw@s15:No structural description: same-coordinate pairs after a rise\endcsname{458}
\expandafter\gdef\csname val@s15:No structural description: reversal after a rise\endcsname{99.6}\expandafter\gdef\csname valraw@s15:No structural description: reversal after a rise\endcsname{99.6}
\expandafter\gdef\csname val@s15:No structural description: same-coordinate pairs after a fall\endcsname{1,445}\expandafter\gdef\csname valraw@s15:No structural description: same-coordinate pairs after a fall\endcsname{1445}
\expandafter\gdef\csname val@s15:No structural description: reversal after a fall\endcsname{11.0}\expandafter\gdef\csname valraw@s15:No structural description: reversal after a fall\endcsname{11.0}
\expandafter\gdef\csname val@s15:No structural description: median ratio of a step to the preceding step in single-weight streaks\endcsname{1.33}\expandafter\gdef\csname valraw@s15:No structural description: median ratio of a step to the preceding step in single-weight streaks\endcsname{1.33}
\expandafter\gdef\csname val@s15:No structural description, both histories: geometric mean ratio of best loss to the full interface\endcsname{0.93}\expandafter\gdef\csname valraw@s15:No structural description, both histories: geometric mean ratio of best loss to the full interface\endcsname{0.93}
\expandafter\gdef\csname val@s15:No structural description, both histories: ratio interval, lower\endcsname{0.78}\expandafter\gdef\csname valraw@s15:No structural description, both histories: ratio interval, lower\endcsname{0.78}
\expandafter\gdef\csname val@s15:No structural description, both histories: ratio interval, upper\endcsname{1.10}\expandafter\gdef\csname valraw@s15:No structural description, both histories: ratio interval, upper\endcsname{1.10}
\expandafter\gdef\csname val@s15:No structural description, both histories: trajectories with a lower best loss than the full interface of 36\endcsname{17}\expandafter\gdef\csname valraw@s15:No structural description, both histories: trajectories with a lower best loss than the full interface of 36\endcsname{17}
\expandafter\gdef\csname val@s15:No structural description, Ledger: geometric mean ratio of best loss to the full interface\endcsname{1.10}\expandafter\gdef\csname valraw@s15:No structural description, Ledger: geometric mean ratio of best loss to the full interface\endcsname{1.10}
\expandafter\gdef\csname val@s15:No structural description, Ledger: ratio interval, lower\endcsname{0.97}\expandafter\gdef\csname valraw@s15:No structural description, Ledger: ratio interval, lower\endcsname{0.97}
\expandafter\gdef\csname val@s15:No structural description, Ledger: ratio interval, upper\endcsname{1.28}\expandafter\gdef\csname valraw@s15:No structural description, Ledger: ratio interval, upper\endcsname{1.28}
\expandafter\gdef\csname val@s15:No structural description, Ledger: trajectories with a lower best loss than the full interface of 18\endcsname{6}\expandafter\gdef\csname valraw@s15:No structural description, Ledger: trajectories with a lower best loss than the full interface of 18\endcsname{6}
\expandafter\gdef\csname val@s15:No structural description, Ledger+5: geometric mean ratio of best loss to the full interface\endcsname{0.79}\expandafter\gdef\csname valraw@s15:No structural description, Ledger+5: geometric mean ratio of best loss to the full interface\endcsname{0.79}
\expandafter\gdef\csname val@s15:No structural description, Ledger+5: ratio interval, lower\endcsname{0.57}\expandafter\gdef\csname valraw@s15:No structural description, Ledger+5: ratio interval, lower\endcsname{0.57}
\expandafter\gdef\csname val@s15:No structural description, Ledger+5: ratio interval, upper\endcsname{1.11}\expandafter\gdef\csname valraw@s15:No structural description, Ledger+5: ratio interval, upper\endcsname{1.11}
\expandafter\gdef\csname val@s15:No structural description, Ledger+5: trajectories with a lower best loss than the full interface of 18\endcsname{11}\expandafter\gdef\csname valraw@s15:No structural description, Ledger+5: trajectories with a lower best loss than the full interface of 18\endcsname{11}
\expandafter\gdef\csname val@s15:No structural description, A: geometric mean ratio of best loss to the full interface\endcsname{1.03}\expandafter\gdef\csname valraw@s15:No structural description, A: geometric mean ratio of best loss to the full interface\endcsname{1.03}
\expandafter\gdef\csname val@s15:No structural description, B: geometric mean ratio of best loss to the full interface\endcsname{1.04}\expandafter\gdef\csname valraw@s15:No structural description, B: geometric mean ratio of best loss to the full interface\endcsname{1.04}
\expandafter\gdef\csname val@s15:No structural description, C: geometric mean ratio of best loss to the full interface\endcsname{0.75}\expandafter\gdef\csname valraw@s15:No structural description, C: geometric mean ratio of best loss to the full interface\endcsname{0.75}
\expandafter\gdef\csname val@s15:Minimal prompt: trajectories with L 201 < L 101 < L 1 of 36\endcsname{32}\expandafter\gdef\csname valraw@s15:Minimal prompt: trajectories with L 201 < L 101 < L 1 of 36\endcsname{32}
\expandafter\gdef\csname val@s15:Minimal prompt: trajectories with L 201 < L 1 of 36\endcsname{36}\expandafter\gdef\csname valraw@s15:Minimal prompt: trajectories with L 201 < L 1 of 36\endcsname{36}
\expandafter\gdef\csname val@s15:Minimal prompt: median L 201/L 1\endcsname{0.326}\expandafter\gdef\csname valraw@s15:Minimal prompt: median L 201/L 1\endcsname{0.326}
\expandafter\gdef\csname val@s15:Minimal prompt: median loss after the first proposal relative to L 1\endcsname{0.984}\expandafter\gdef\csname valraw@s15:Minimal prompt: median loss after the first proposal relative to L 1\endcsname{0.984}
\expandafter\gdef\csname val@s15:Minimal prompt: updates that lower the loss\endcsname{35.2}\expandafter\gdef\csname valraw@s15:Minimal prompt: updates that lower the loss\endcsname{35.2}
\expandafter\gdef\csname val@s15:Minimal prompt: updates that set a record\endcsname{21.3}\expandafter\gdef\csname valraw@s15:Minimal prompt: updates that set a record\endcsname{21.3}
\expandafter\gdef\csname val@s15:Minimal prompt: proposals identical to the current weights\endcsname{46.2}\expandafter\gdef\csname valraw@s15:Minimal prompt: proposals identical to the current weights\endcsname{46.2}
\expandafter\gdef\csname val@s15:Minimal prompt: proposals that revisit an earlier vector\endcsname{9.1}\expandafter\gdef\csname valraw@s15:Minimal prompt: proposals that revisit an earlier vector\endcsname{9.1}
\expandafter\gdef\csname val@s15:Minimal prompt: single-coordinate updates\endcsname{10.2}\expandafter\gdef\csname valraw@s15:Minimal prompt: single-coordinate updates\endcsname{10.2}
\expandafter\gdef\csname val@s15:Minimal prompt: same-coordinate pairs after a rise\endcsname{155}\expandafter\gdef\csname valraw@s15:Minimal prompt: same-coordinate pairs after a rise\endcsname{155}
\expandafter\gdef\csname val@s15:Minimal prompt: reversal after a rise\endcsname{98.1}\expandafter\gdef\csname valraw@s15:Minimal prompt: reversal after a rise\endcsname{98.1}
\expandafter\gdef\csname val@s15:Minimal prompt: same-coordinate pairs after a fall\endcsname{264}\expandafter\gdef\csname valraw@s15:Minimal prompt: same-coordinate pairs after a fall\endcsname{264}
\expandafter\gdef\csname val@s15:Minimal prompt: reversal after a fall\endcsname{20.8}\expandafter\gdef\csname valraw@s15:Minimal prompt: reversal after a fall\endcsname{20.8}
\expandafter\gdef\csname val@s15:Minimal prompt: median ratio of a step to the preceding step in single-weight streaks\endcsname{1.00}\expandafter\gdef\csname valraw@s15:Minimal prompt: median ratio of a step to the preceding step in single-weight streaks\endcsname{1.00}
\expandafter\gdef\csname val@s15:Minimal prompt, both histories: geometric mean ratio of best loss to the full interface\endcsname{1.16}\expandafter\gdef\csname valraw@s15:Minimal prompt, both histories: geometric mean ratio of best loss to the full interface\endcsname{1.16}
\expandafter\gdef\csname val@s15:Minimal prompt, both histories: ratio interval, lower\endcsname{1.05}\expandafter\gdef\csname valraw@s15:Minimal prompt, both histories: ratio interval, lower\endcsname{1.05}
\expandafter\gdef\csname val@s15:Minimal prompt, both histories: ratio interval, upper\endcsname{1.35}\expandafter\gdef\csname valraw@s15:Minimal prompt, both histories: ratio interval, upper\endcsname{1.35}
\expandafter\gdef\csname val@s15:Minimal prompt, both histories: trajectories with a lower best loss than the full interface of 36\endcsname{10}\expandafter\gdef\csname valraw@s15:Minimal prompt, both histories: trajectories with a lower best loss than the full interface of 36\endcsname{10}
\expandafter\gdef\csname val@s15:Minimal prompt, Ledger: geometric mean ratio of best loss to the full interface\endcsname{1.20}\expandafter\gdef\csname valraw@s15:Minimal prompt, Ledger: geometric mean ratio of best loss to the full interface\endcsname{1.20}
\expandafter\gdef\csname val@s15:Minimal prompt, Ledger: ratio interval, lower\endcsname{0.79}\expandafter\gdef\csname valraw@s15:Minimal prompt, Ledger: ratio interval, lower\endcsname{0.79}
\expandafter\gdef\csname val@s15:Minimal prompt, Ledger: ratio interval, upper\endcsname{1.84}\expandafter\gdef\csname valraw@s15:Minimal prompt, Ledger: ratio interval, upper\endcsname{1.84}
\expandafter\gdef\csname val@s15:Minimal prompt, Ledger: trajectories with a lower best loss than the full interface of 18\endcsname{5}\expandafter\gdef\csname valraw@s15:Minimal prompt, Ledger: trajectories with a lower best loss than the full interface of 18\endcsname{5}
\expandafter\gdef\csname val@s15:Minimal prompt, Ledger+5: geometric mean ratio of best loss to the full interface\endcsname{1.13}\expandafter\gdef\csname valraw@s15:Minimal prompt, Ledger+5: geometric mean ratio of best loss to the full interface\endcsname{1.13}
\expandafter\gdef\csname val@s15:Minimal prompt, Ledger+5: ratio interval, lower\endcsname{0.82}\expandafter\gdef\csname valraw@s15:Minimal prompt, Ledger+5: ratio interval, lower\endcsname{0.82}
\expandafter\gdef\csname val@s15:Minimal prompt, Ledger+5: ratio interval, upper\endcsname{1.52}\expandafter\gdef\csname valraw@s15:Minimal prompt, Ledger+5: ratio interval, upper\endcsname{1.52}
\expandafter\gdef\csname val@s15:Minimal prompt, Ledger+5: trajectories with a lower best loss than the full interface of 18\endcsname{5}\expandafter\gdef\csname valraw@s15:Minimal prompt, Ledger+5: trajectories with a lower best loss than the full interface of 18\endcsname{5}
\expandafter\gdef\csname val@s15:Minimal prompt, A: geometric mean ratio of best loss to the full interface\endcsname{1.55}\expandafter\gdef\csname valraw@s15:Minimal prompt, A: geometric mean ratio of best loss to the full interface\endcsname{1.55}
\expandafter\gdef\csname val@s15:Minimal prompt, B: geometric mean ratio of best loss to the full interface\endcsname{1.06}\expandafter\gdef\csname valraw@s15:Minimal prompt, B: geometric mean ratio of best loss to the full interface\endcsname{1.06}
\expandafter\gdef\csname val@s15:Minimal prompt, C: geometric mean ratio of best loss to the full interface\endcsname{0.95}\expandafter\gdef\csname valraw@s15:Minimal prompt, C: geometric mean ratio of best loss to the full interface\endcsname{0.95}
\expandafter\gdef\csname val@s15:Both removed: trajectories with L 201 < L 101 < L 1 of 36\endcsname{25}\expandafter\gdef\csname valraw@s15:Both removed: trajectories with L 201 < L 101 < L 1 of 36\endcsname{25}
\expandafter\gdef\csname val@s15:Both removed: trajectories with L 201 < L 1 of 36\endcsname{36}\expandafter\gdef\csname valraw@s15:Both removed: trajectories with L 201 < L 1 of 36\endcsname{36}
\expandafter\gdef\csname val@s15:Both removed: median L 201/L 1\endcsname{0.328}\expandafter\gdef\csname valraw@s15:Both removed: median L 201/L 1\endcsname{0.328}
\expandafter\gdef\csname val@s15:Both removed: median loss after the first proposal relative to L 1\endcsname{0.824}\expandafter\gdef\csname valraw@s15:Both removed: median loss after the first proposal relative to L 1\endcsname{0.824}
\expandafter\gdef\csname val@s15:Both removed: updates that lower the loss\endcsname{24.2}\expandafter\gdef\csname valraw@s15:Both removed: updates that lower the loss\endcsname{24.2}
\expandafter\gdef\csname val@s15:Both removed: updates that set a record\endcsname{13.9}\expandafter\gdef\csname valraw@s15:Both removed: updates that set a record\endcsname{13.9}
\expandafter\gdef\csname val@s15:Both removed: proposals identical to the current weights\endcsname{61.7}\expandafter\gdef\csname valraw@s15:Both removed: proposals identical to the current weights\endcsname{61.7}
\expandafter\gdef\csname val@s15:Both removed: proposals that revisit an earlier vector\endcsname{7.2}\expandafter\gdef\csname valraw@s15:Both removed: proposals that revisit an earlier vector\endcsname{7.2}
\expandafter\gdef\csname val@s15:Both removed: single-coordinate updates\endcsname{5.1}\expandafter\gdef\csname valraw@s15:Both removed: single-coordinate updates\endcsname{5.1}
\expandafter\gdef\csname val@s15:Both removed: same-coordinate pairs after a rise\endcsname{82}\expandafter\gdef\csname valraw@s15:Both removed: same-coordinate pairs after a rise\endcsname{82}
\expandafter\gdef\csname val@s15:Both removed: reversal after a rise\endcsname{98.8}\expandafter\gdef\csname valraw@s15:Both removed: reversal after a rise\endcsname{98.8}
\expandafter\gdef\csname val@s15:Both removed: same-coordinate pairs after a fall\endcsname{100}\expandafter\gdef\csname valraw@s15:Both removed: same-coordinate pairs after a fall\endcsname{100}
\expandafter\gdef\csname val@s15:Both removed: reversal after a fall\endcsname{27.0}\expandafter\gdef\csname valraw@s15:Both removed: reversal after a fall\endcsname{27.0}
\expandafter\gdef\csname val@s15:Both removed: median ratio of a step to the preceding step in single-weight streaks\endcsname{1.18}\expandafter\gdef\csname valraw@s15:Both removed: median ratio of a step to the preceding step in single-weight streaks\endcsname{1.18}
\expandafter\gdef\csname val@s15:Both removed, both histories: geometric mean ratio of best loss to the full interface\endcsname{1.28}\expandafter\gdef\csname valraw@s15:Both removed, both histories: geometric mean ratio of best loss to the full interface\endcsname{1.28}
\expandafter\gdef\csname val@s15:Both removed, both histories: ratio interval, lower\endcsname{0.98}\expandafter\gdef\csname valraw@s15:Both removed, both histories: ratio interval, lower\endcsname{0.98}
\expandafter\gdef\csname val@s15:Both removed, both histories: ratio interval, upper\endcsname{1.64}\expandafter\gdef\csname valraw@s15:Both removed, both histories: ratio interval, upper\endcsname{1.64}
\expandafter\gdef\csname val@s15:Both removed, both histories: trajectories with a lower best loss than the full interface of 36\endcsname{7}\expandafter\gdef\csname valraw@s15:Both removed, both histories: trajectories with a lower best loss than the full interface of 36\endcsname{7}
\expandafter\gdef\csname val@s15:Both removed, Ledger: geometric mean ratio of best loss to the full interface\endcsname{1.56}\expandafter\gdef\csname valraw@s15:Both removed, Ledger: geometric mean ratio of best loss to the full interface\endcsname{1.56}
\expandafter\gdef\csname val@s15:Both removed, Ledger: ratio interval, lower\endcsname{1.21}\expandafter\gdef\csname valraw@s15:Both removed, Ledger: ratio interval, lower\endcsname{1.21}
\expandafter\gdef\csname val@s15:Both removed, Ledger: ratio interval, upper\endcsname{2.15}\expandafter\gdef\csname valraw@s15:Both removed, Ledger: ratio interval, upper\endcsname{2.15}
\expandafter\gdef\csname val@s15:Both removed, Ledger: trajectories with a lower best loss than the full interface of 18\endcsname{2}\expandafter\gdef\csname valraw@s15:Both removed, Ledger: trajectories with a lower best loss than the full interface of 18\endcsname{2}
\expandafter\gdef\csname val@s15:Both removed, Ledger+5: geometric mean ratio of best loss to the full interface\endcsname{1.04}\expandafter\gdef\csname valraw@s15:Both removed, Ledger+5: geometric mean ratio of best loss to the full interface\endcsname{1.04}
\expandafter\gdef\csname val@s15:Both removed, Ledger+5: ratio interval, lower\endcsname{0.77}\expandafter\gdef\csname valraw@s15:Both removed, Ledger+5: ratio interval, lower\endcsname{0.77}
\expandafter\gdef\csname val@s15:Both removed, Ledger+5: ratio interval, upper\endcsname{1.37}\expandafter\gdef\csname valraw@s15:Both removed, Ledger+5: ratio interval, upper\endcsname{1.37}
\expandafter\gdef\csname val@s15:Both removed, Ledger+5: trajectories with a lower best loss than the full interface of 18\endcsname{5}\expandafter\gdef\csname valraw@s15:Both removed, Ledger+5: trajectories with a lower best loss than the full interface of 18\endcsname{5}
\expandafter\gdef\csname val@s15:Both removed, A: geometric mean ratio of best loss to the full interface\endcsname{1.32}\expandafter\gdef\csname valraw@s15:Both removed, A: geometric mean ratio of best loss to the full interface\endcsname{1.32}
\expandafter\gdef\csname val@s15:Both removed, B: geometric mean ratio of best loss to the full interface\endcsname{1.08}\expandafter\gdef\csname valraw@s15:Both removed, B: geometric mean ratio of best loss to the full interface\endcsname{1.08}
\expandafter\gdef\csname val@s15:Both removed, C: geometric mean ratio of best loss to the full interface\endcsname{1.47}\expandafter\gdef\csname valraw@s15:Both removed, C: geometric mean ratio of best loss to the full interface\endcsname{1.47}
\expandafter\gdef\csname val@s15:ablation runs: replies\endcsname{21,628}\expandafter\gdef\csname valraw@s15:ablation runs: replies\endcsname{21628}
\expandafter\gdef\csname val@s15:ablation runs: valid updates\endcsname{21,600}\expandafter\gdef\csname valraw@s15:ablation runs: valid updates\endcsname{21600}
\expandafter\gdef\csname val@s15:ablation runs: invalid replies\endcsname{28}\expandafter\gdef\csname valraw@s15:ablation runs: invalid replies\endcsname{28}
\expandafter\gdef\csname val@s15:system message of the full interface, characters\endcsname{1,422}\expandafter\gdef\csname valraw@s15:system message of the full interface, characters\endcsname{1422}
\expandafter\gdef\csname val@s15:system message of the minimal prompt, characters\endcsname{360}\expandafter\gdef\csname valraw@s15:system message of the minimal prompt, characters\endcsname{360}
\expandafter\gdef\csname val@s15:Full interface: updates that change the weights\endcsname{7,154}\expandafter\gdef\csname valraw@s15:Full interface: updates that change the weights\endcsname{7154}
\expandafter\gdef\csname val@s15:Full interface: weight-changing updates that lower the loss\endcsname{74.0}\expandafter\gdef\csname valraw@s15:Full interface: weight-changing updates that lower the loss\endcsname{74.0}
\expandafter\gdef\csname val@s15:Full interface: weight-changing updates that raise the loss\endcsname{24.1}\expandafter\gdef\csname valraw@s15:Full interface: weight-changing updates that raise the loss\endcsname{24.1}
\expandafter\gdef\csname val@s15:Full interface: median length of a weight-changing update\endcsname{0.050}\expandafter\gdef\csname valraw@s15:Full interface: median length of a weight-changing update\endcsname{0.050}
\expandafter\gdef\csname val@s15:Full interface: weight-changing updates that change the output layer only\endcsname{55.9}\expandafter\gdef\csname valraw@s15:Full interface: weight-changing updates that change the output layer only\endcsname{55.9}
\expandafter\gdef\csname val@s15:Full interface: median relative gain of a loss-lowering update\endcsname{0.17}\expandafter\gdef\csname valraw@s15:Full interface: median relative gain of a loss-lowering update\endcsname{0.17}
\expandafter\gdef\csname val@s15:No structural description: updates that change the weights\endcsname{7,138}\expandafter\gdef\csname valraw@s15:No structural description: updates that change the weights\endcsname{7138}
\expandafter\gdef\csname val@s15:No structural description: weight-changing updates that lower the loss\endcsname{73.3}\expandafter\gdef\csname valraw@s15:No structural description: weight-changing updates that lower the loss\endcsname{73.3}
\expandafter\gdef\csname val@s15:No structural description: weight-changing updates that raise the loss\endcsname{25.2}\expandafter\gdef\csname valraw@s15:No structural description: weight-changing updates that raise the loss\endcsname{25.2}
\expandafter\gdef\csname val@s15:No structural description: median length of a weight-changing update\endcsname{0.041}\expandafter\gdef\csname valraw@s15:No structural description: median length of a weight-changing update\endcsname{0.041}
\expandafter\gdef\csname val@s15:No structural description: weight-changing updates that change the output layer only\endcsname{52.5}\expandafter\gdef\csname valraw@s15:No structural description: weight-changing updates that change the output layer only\endcsname{52.5}
\expandafter\gdef\csname val@s15:No structural description: median relative gain of a loss-lowering update\endcsname{0.12}\expandafter\gdef\csname valraw@s15:No structural description: median relative gain of a loss-lowering update\endcsname{0.12}
\expandafter\gdef\csname val@s15:Minimal prompt: updates that change the weights\endcsname{3,871}\expandafter\gdef\csname valraw@s15:Minimal prompt: updates that change the weights\endcsname{3871}
\expandafter\gdef\csname val@s15:Minimal prompt: weight-changing updates that lower the loss\endcsname{65.4}\expandafter\gdef\csname valraw@s15:Minimal prompt: weight-changing updates that lower the loss\endcsname{65.4}
\expandafter\gdef\csname val@s15:Minimal prompt: weight-changing updates that raise the loss\endcsname{26.9}\expandafter\gdef\csname valraw@s15:Minimal prompt: weight-changing updates that raise the loss\endcsname{26.9}
\expandafter\gdef\csname val@s15:Minimal prompt: median length of a weight-changing update\endcsname{0.028}\expandafter\gdef\csname valraw@s15:Minimal prompt: median length of a weight-changing update\endcsname{0.028}
\expandafter\gdef\csname val@s15:Minimal prompt: weight-changing updates that change the output layer only\endcsname{73.4}\expandafter\gdef\csname valraw@s15:Minimal prompt: weight-changing updates that change the output layer only\endcsname{73.4}
\expandafter\gdef\csname val@s15:Minimal prompt: median relative gain of a loss-lowering update\endcsname{0.06}\expandafter\gdef\csname valraw@s15:Minimal prompt: median relative gain of a loss-lowering update\endcsname{0.06}
\expandafter\gdef\csname val@s15:Both removed: updates that change the weights\endcsname{2,756}\expandafter\gdef\csname valraw@s15:Both removed: updates that change the weights\endcsname{2756}
\expandafter\gdef\csname val@s15:Both removed: weight-changing updates that lower the loss\endcsname{63.4}\expandafter\gdef\csname valraw@s15:Both removed: weight-changing updates that lower the loss\endcsname{63.4}
\expandafter\gdef\csname val@s15:Both removed: weight-changing updates that raise the loss\endcsname{28.6}\expandafter\gdef\csname valraw@s15:Both removed: weight-changing updates that raise the loss\endcsname{28.6}
\expandafter\gdef\csname val@s15:Both removed: median length of a weight-changing update\endcsname{0.029}\expandafter\gdef\csname valraw@s15:Both removed: median length of a weight-changing update\endcsname{0.029}
\expandafter\gdef\csname val@s15:Both removed: weight-changing updates that change the output layer only\endcsname{73.5}\expandafter\gdef\csname valraw@s15:Both removed: weight-changing updates that change the output layer only\endcsname{73.5}
\expandafter\gdef\csname val@s15:Both removed: median relative gain of a loss-lowering update\endcsname{0.05}\expandafter\gdef\csname valraw@s15:Both removed: median relative gain of a loss-lowering update\endcsname{0.05}
\expandafter\gdef\csname val@s15:Full interface: improvement after update 50, share of the initial loss\endcsname{13.8}\expandafter\gdef\csname valraw@s15:Full interface: improvement after update 50, share of the initial loss\endcsname{13.8}
\expandafter\gdef\csname val@s15:Full interface: improvement after update 50 from updates that change the hidden layer, share of the initial loss\endcsname{5.3}\expandafter\gdef\csname valraw@s15:Full interface: improvement after update 50 from updates that change the hidden layer, share of the initial loss\endcsname{5.3}
\expandafter\gdef\csname val@s15:Full interface: single-weight steps that lower the float64 loss\endcsname{2,250}\expandafter\gdef\csname valraw@s15:Full interface: single-weight steps that lower the float64 loss\endcsname{2250}
\expandafter\gdef\csname val@s15:Full interface: of these, twice the step gives the lowest loss of half, executed and double\endcsname{53.8}\expandafter\gdef\csname valraw@s15:Full interface: of these, twice the step gives the lowest loss of half, executed and double\endcsname{53.8}
\expandafter\gdef\csname val@s15:Full interface: of these, the executed step gives the lowest loss\endcsname{39.2}\expandafter\gdef\csname valraw@s15:Full interface: of these, the executed step gives the lowest loss\endcsname{39.2}
\expandafter\gdef\csname val@s15:Full interface: of these, half the step gives the lowest loss\endcsname{7.0}\expandafter\gdef\csname valraw@s15:Full interface: of these, half the step gives the lowest loss\endcsname{7.0}
\expandafter\gdef\csname val@s15:Full interface: loss-lowering steps for which four times the step is better still\endcsname{39.5}\expandafter\gdef\csname valraw@s15:Full interface: loss-lowering steps for which four times the step is better still\endcsname{39.5}
\expandafter\gdef\csname val@s15:Full interface: single-weight steps that raise the float64 loss\endcsname{727}\expandafter\gdef\csname valraw@s15:Full interface: single-weight steps that raise the float64 loss\endcsname{727}
\expandafter\gdef\csname val@s15:Full interface: of these, half the step lowers the loss below its starting value\endcsname{15.5}\expandafter\gdef\csname valraw@s15:Full interface: of these, half the step lowers the loss below its starting value\endcsname{15.5}
\expandafter\gdef\csname val@s15:No structural description: improvement after update 50, share of the initial loss\endcsname{12.1}\expandafter\gdef\csname valraw@s15:No structural description: improvement after update 50, share of the initial loss\endcsname{12.1}
\expandafter\gdef\csname val@s15:No structural description: improvement after update 50 from updates that change the hidden layer, share of the initial loss\endcsname{5.1}\expandafter\gdef\csname valraw@s15:No structural description: improvement after update 50 from updates that change the hidden layer, share of the initial loss\endcsname{5.1}
\expandafter\gdef\csname val@s15:Minimal prompt: improvement after update 50, share of the initial loss\endcsname{7.2}\expandafter\gdef\csname valraw@s15:Minimal prompt: improvement after update 50, share of the initial loss\endcsname{7.2}
\expandafter\gdef\csname val@s15:Minimal prompt: improvement after update 50 from updates that change the hidden layer, share of the initial loss\endcsname{1.2}\expandafter\gdef\csname valraw@s15:Minimal prompt: improvement after update 50 from updates that change the hidden layer, share of the initial loss\endcsname{1.2}
\expandafter\gdef\csname val@s15:Minimal prompt: single-weight steps that lower the float64 loss\endcsname{515}\expandafter\gdef\csname valraw@s15:Minimal prompt: single-weight steps that lower the float64 loss\endcsname{515}
\expandafter\gdef\csname val@s15:Minimal prompt: of these, twice the step gives the lowest loss of half, executed and double\endcsname{41.7}\expandafter\gdef\csname valraw@s15:Minimal prompt: of these, twice the step gives the lowest loss of half, executed and double\endcsname{41.7}
\expandafter\gdef\csname val@s15:Minimal prompt: of these, the executed step gives the lowest loss\endcsname{51.7}\expandafter\gdef\csname valraw@s15:Minimal prompt: of these, the executed step gives the lowest loss\endcsname{51.7}
\expandafter\gdef\csname val@s15:Minimal prompt: of these, half the step gives the lowest loss\endcsname{6.6}\expandafter\gdef\csname valraw@s15:Minimal prompt: of these, half the step gives the lowest loss\endcsname{6.6}
\expandafter\gdef\csname val@s15:Minimal prompt: loss-lowering steps for which four times the step is better still\endcsname{29.5}\expandafter\gdef\csname valraw@s15:Minimal prompt: loss-lowering steps for which four times the step is better still\endcsname{29.5}
\expandafter\gdef\csname val@s15:Minimal prompt: single-weight steps that raise the float64 loss\endcsname{217}\expandafter\gdef\csname valraw@s15:Minimal prompt: single-weight steps that raise the float64 loss\endcsname{217}
\expandafter\gdef\csname val@s15:Minimal prompt: of these, half the step lowers the loss below its starting value\endcsname{8.8}\expandafter\gdef\csname valraw@s15:Minimal prompt: of these, half the step lowers the loss below its starting value\endcsname{8.8}
\expandafter\gdef\csname val@s15:Both removed: improvement after update 50, share of the initial loss\endcsname{7.9}\expandafter\gdef\csname valraw@s15:Both removed: improvement after update 50, share of the initial loss\endcsname{7.9}
\expandafter\gdef\csname val@s15:Both removed: improvement after update 50 from updates that change the hidden layer, share of the initial loss\endcsname{1.0}\expandafter\gdef\csname valraw@s15:Both removed: improvement after update 50 from updates that change the hidden layer, share of the initial loss\endcsname{1.0}
\expandafter\gdef\csname val@s16:sampled states\endcsname{200}\expandafter\gdef\csname valraw@s16:sampled states\endcsname{200}
\expandafter\gdef\csname val@s16:largest relative loss change among the sampled states\endcsname{0.99}\expandafter\gdef\csname valraw@s16:largest relative loss change among the sampled states\endcsname{0.99}
\expandafter\gdef\csname val@s16:states whose recorded change is a rise\endcsname{100}\expandafter\gdef\csname valraw@s16:states whose recorded change is a rise\endcsname{100}
\expandafter\gdef\csname val@s16:trajectories from which the states are drawn\endcsname{18}\expandafter\gdef\csname valraw@s16:trajectories from which the states are drawn\endcsname{18}
\expandafter\gdef\csname val@s16:shown a rise: requests\endcsname{200}\expandafter\gdef\csname valraw@s16:shown a rise: requests\endcsname{200}
\expandafter\gdef\csname val@s16:shown a rise: valid replies\endcsname{198}\expandafter\gdef\csname valraw@s16:shown a rise: valid replies\endcsname{198}
\expandafter\gdef\csname val@s16:shown a rise: replies that change only the same coordinate\endcsname{143}\expandafter\gdef\csname valraw@s16:shown a rise: replies that change only the same coordinate\endcsname{143}
\expandafter\gdef\csname val@s16:shown a rise: reversals\endcsname{134}\expandafter\gdef\csname valraw@s16:shown a rise: reversals\endcsname{134}
\expandafter\gdef\csname val@s16:shown a rise: reversals among all requests\endcsname{67.0}\expandafter\gdef\csname valraw@s16:shown a rise: reversals among all requests\endcsname{67.0}
\expandafter\gdef\csname val@s16:shown a rise: reversals among same-coordinate replies\endcsname{93.7}\expandafter\gdef\csname valraw@s16:shown a rise: reversals among same-coordinate replies\endcsname{93.7}
\expandafter\gdef\csname val@s16:recorded loss, shown a rise: reversals among same-coordinate replies\endcsname{95.8}\expandafter\gdef\csname valraw@s16:recorded loss, shown a rise: reversals among same-coordinate replies\endcsname{95.8}
\expandafter\gdef\csname val@s16:recorded loss, shown a rise: reversals\endcsname{69}\expandafter\gdef\csname valraw@s16:recorded loss, shown a rise: reversals\endcsname{69}
\expandafter\gdef\csname val@s16:flipped loss, shown a rise: reversals among same-coordinate replies\endcsname{91.5}\expandafter\gdef\csname valraw@s16:flipped loss, shown a rise: reversals among same-coordinate replies\endcsname{91.5}
\expandafter\gdef\csname val@s16:flipped loss, shown a rise: reversals\endcsname{65}\expandafter\gdef\csname valraw@s16:flipped loss, shown a rise: reversals\endcsname{65}
\expandafter\gdef\csname val@s16:shown a fall: requests\endcsname{200}\expandafter\gdef\csname valraw@s16:shown a fall: requests\endcsname{200}
\expandafter\gdef\csname val@s16:shown a fall: valid replies\endcsname{198}\expandafter\gdef\csname valraw@s16:shown a fall: valid replies\endcsname{198}
\expandafter\gdef\csname val@s16:shown a fall: replies that change only the same coordinate\endcsname{131}\expandafter\gdef\csname valraw@s16:shown a fall: replies that change only the same coordinate\endcsname{131}
\expandafter\gdef\csname val@s16:shown a fall: reversals\endcsname{15}\expandafter\gdef\csname valraw@s16:shown a fall: reversals\endcsname{15}
\expandafter\gdef\csname val@s16:shown a fall: reversals among all requests\endcsname{7.5}\expandafter\gdef\csname valraw@s16:shown a fall: reversals among all requests\endcsname{7.5}
\expandafter\gdef\csname val@s16:shown a fall: reversals among same-coordinate replies\endcsname{11.5}\expandafter\gdef\csname valraw@s16:shown a fall: reversals among same-coordinate replies\endcsname{11.5}
\expandafter\gdef\csname val@s16:recorded loss, shown a fall: reversals among same-coordinate replies\endcsname{9.4}\expandafter\gdef\csname valraw@s16:recorded loss, shown a fall: reversals among same-coordinate replies\endcsname{9.4}
\expandafter\gdef\csname val@s16:recorded loss, shown a fall: reversals\endcsname{6}\expandafter\gdef\csname valraw@s16:recorded loss, shown a fall: reversals\endcsname{6}
\expandafter\gdef\csname val@s16:flipped loss, shown a fall: reversals among same-coordinate replies\endcsname{13.4}\expandafter\gdef\csname valraw@s16:flipped loss, shown a fall: reversals among same-coordinate replies\endcsname{13.4}
\expandafter\gdef\csname val@s16:flipped loss, shown a fall: reversals\endcsname{9}\expandafter\gdef\csname valraw@s16:flipped loss, shown a fall: reversals\endcsname{9}
\expandafter\gdef\csname val@s16:states that reverse only when shown a rise\endcsname{123}\expandafter\gdef\csname valraw@s16:states that reverse only when shown a rise\endcsname{123}
\expandafter\gdef\csname val@s16:states that reverse only when shown a fall\endcsname{4}\expandafter\gdef\csname valraw@s16:states that reverse only when shown a fall\endcsname{4}
\expandafter\gdef\csname val@s16:states that reverse under both shown values\endcsname{11}\expandafter\gdef\csname valraw@s16:states that reverse under both shown values\endcsname{11}
\expandafter\gdef\csname val@s16:states that reverse under neither\endcsname{62}\expandafter\gdef\csname valraw@s16:states that reverse under neither\endcsname{62}
\expandafter\gdef\csname val@s16:difference in reversal rate, shown rise minus shown fall, mean over the six initializations points\endcsname{59.6}\expandafter\gdef\csname valraw@s16:difference in reversal rate, shown rise minus shown fall, mean over the six initializations points\endcsname{59.6}
\expandafter\gdef\csname val@s16:interval of the difference, lower points\endcsname{54.1}\expandafter\gdef\csname valraw@s16:interval of the difference, lower points\endcsname{54.1}
\expandafter\gdef\csname val@s16:interval of the difference, upper points\endcsname{65.4}\expandafter\gdef\csname valraw@s16:interval of the difference, upper points\endcsname{65.4}
\expandafter\gdef\csname val@s16:smallest per-initialization difference points\endcsname{50.0}\expandafter\gdef\csname valraw@s16:smallest per-initialization difference points\endcsname{50.0}
\expandafter\gdef\csname val@s16:pooled difference in reversal rate, shown rise minus shown fall points\endcsname{59.5}\expandafter\gdef\csname valraw@s16:pooled difference in reversal rate, shown rise minus shown fall points\endcsname{59.5}
\expandafter\gdef\csname val@s16:shown a rise: reversals among valid replies\endcsname{67.7}\expandafter\gdef\csname valraw@s16:shown a rise: reversals among valid replies\endcsname{67.7}
\expandafter\gdef\csname val@s16:shown a rise: replies that move the coordinate of the preceding step\endcsname{192}\expandafter\gdef\csname valraw@s16:shown a rise: replies that move the coordinate of the preceding step\endcsname{192}
\expandafter\gdef\csname val@s16:shown a rise: replies that move it against the preceding step\endcsname{178}\expandafter\gdef\csname valraw@s16:shown a rise: replies that move it against the preceding step\endcsname{178}
\expandafter\gdef\csname val@s16:shown a rise: replies that move it against the preceding step, among all requests\endcsname{89.0}\expandafter\gdef\csname valraw@s16:shown a rise: replies that move it against the preceding step, among all requests\endcsname{89.0}
\expandafter\gdef\csname val@s16:shown a rise: mean number of coordinates changed by a valid reply\endcsname{1.30}\expandafter\gdef\csname valraw@s16:shown a rise: mean number of coordinates changed by a valid reply\endcsname{1.30}
\expandafter\gdef\csname val@s16:shown a fall: reversals among valid replies\endcsname{7.6}\expandafter\gdef\csname valraw@s16:shown a fall: reversals among valid replies\endcsname{7.6}
\expandafter\gdef\csname val@s16:shown a fall: replies that move the coordinate of the preceding step\endcsname{162}\expandafter\gdef\csname valraw@s16:shown a fall: replies that move the coordinate of the preceding step\endcsname{162}
\expandafter\gdef\csname val@s16:shown a fall: replies that move it against the preceding step\endcsname{31}\expandafter\gdef\csname valraw@s16:shown a fall: replies that move it against the preceding step\endcsname{31}
\expandafter\gdef\csname val@s16:shown a fall: replies that move it against the preceding step, among all requests\endcsname{15.5}\expandafter\gdef\csname valraw@s16:shown a fall: replies that move it against the preceding step, among all requests\endcsname{15.5}
\expandafter\gdef\csname val@s16:shown a fall: mean number of coordinates changed by a valid reply\endcsname{1.22}\expandafter\gdef\csname valraw@s16:shown a fall: mean number of coordinates changed by a valid reply\endcsname{1.22}
\expandafter\gdef\csname val@s16:wider count: difference in rate, shown rise minus shown fall, mean over the six initializations points\endcsname{73.6}\expandafter\gdef\csname valraw@s16:wider count: difference in rate, shown rise minus shown fall, mean over the six initializations points\endcsname{73.6}
\expandafter\gdef\csname val@s16:wider count: interval of the difference, lower points\endcsname{69.5}\expandafter\gdef\csname valraw@s16:wider count: interval of the difference, lower points\endcsname{69.5}
\expandafter\gdef\csname val@s16:wider count: interval of the difference, upper points\endcsname{77.3}\expandafter\gdef\csname valraw@s16:wider count: interval of the difference, upper points\endcsname{77.3}
\expandafter\gdef\csname val@s16:states per initialization, smallest\endcsname{32}\expandafter\gdef\csname valraw@s16:states per initialization, smallest\endcsname{32}
\expandafter\gdef\csname val@s16:states per initialization, largest\endcsname{34}\expandafter\gdef\csname valraw@s16:states per initialization, largest\endcsname{34}
\expandafter\gdef\csname val@s16:intervention states with earlier points along the changed coordinate\endcsname{136}\expandafter\gdef\csname valraw@s16:intervention states with earlier points along the changed coordinate\endcsname{136}
\expandafter\gdef\csname val@s16:states with earlier points, shown a rise: reversals among all requests\endcsname{75.7}\expandafter\gdef\csname valraw@s16:states with earlier points, shown a rise: reversals among all requests\endcsname{75.7}
\expandafter\gdef\csname val@s16:states with earlier points, shown a rise: replies that move it against the preceding step, among all requests\endcsname{88.2}\expandafter\gdef\csname valraw@s16:states with earlier points, shown a rise: replies that move it against the preceding step, among all requests\endcsname{88.2}
\expandafter\gdef\csname val@s16:states with earlier points, shown a fall: reversals among all requests\endcsname{11.0}\expandafter\gdef\csname valraw@s16:states with earlier points, shown a fall: reversals among all requests\endcsname{11.0}
\expandafter\gdef\csname val@s16:states with earlier points, shown a fall: replies that move it against the preceding step, among all requests\endcsname{17.6}\expandafter\gdef\csname valraw@s16:states with earlier points, shown a fall: replies that move it against the preceding step, among all requests\endcsname{17.6}
\expandafter\gdef\csname val@s16:intervention states without earlier points along the changed coordinate\endcsname{64}\expandafter\gdef\csname valraw@s16:intervention states without earlier points along the changed coordinate\endcsname{64}
\expandafter\gdef\csname val@s16:states without earlier points, shown a rise: reversals among all requests\endcsname{48.4}\expandafter\gdef\csname valraw@s16:states without earlier points, shown a rise: reversals among all requests\endcsname{48.4}
\expandafter\gdef\csname val@s16:states without earlier points, shown a rise: replies that move it against the preceding step, among all requests\endcsname{90.6}\expandafter\gdef\csname valraw@s16:states without earlier points, shown a rise: replies that move it against the preceding step, among all requests\endcsname{90.6}
\expandafter\gdef\csname val@s16:states without earlier points, shown a fall: reversals among all requests\endcsname{0.0}\expandafter\gdef\csname valraw@s16:states without earlier points, shown a fall: reversals among all requests\endcsname{0.0}
\expandafter\gdef\csname val@s16:states without earlier points, shown a fall: replies that move it against the preceding step, among all requests\endcsname{10.9}\expandafter\gdef\csname valraw@s16:states without earlier points, shown a fall: replies that move it against the preceding step, among all requests\endcsname{10.9}
\expandafter\gdef\csname val@s17:updates classified\endcsname{50,400}\expandafter\gdef\csname valraw@s17:updates classified\endcsname{50400}
\expandafter\gdef\csname val@s17:multi-coordinate updates\endcsname{18,429}\expandafter\gdef\csname valraw@s17:multi-coordinate updates\endcsname{18429}
\expandafter\gdef\csname val@s17:multi-coordinate updates: share of all updates\endcsname{36.6}\expandafter\gdef\csname valraw@s17:multi-coordinate updates: share of all updates\endcsname{36.6}
\expandafter\gdef\csname val@s17:single-coordinate updates\endcsname{31,273}\expandafter\gdef\csname valraw@s17:single-coordinate updates\endcsname{31273}
\expandafter\gdef\csname val@s17:single-coordinate updates: share of all updates\endcsname{62.0}\expandafter\gdef\csname valraw@s17:single-coordinate updates: share of all updates\endcsname{62.0}
\expandafter\gdef\csname val@s17:unchanged updates\endcsname{698}\expandafter\gdef\csname valraw@s17:unchanged updates\endcsname{698}
\expandafter\gdef\csname val@s17:unchanged updates: share of all updates\endcsname{1.4}\expandafter\gdef\csname valraw@s17:unchanged updates: share of all updates\endcsname{1.4}
\expandafter\gdef\csname val@s17:multi-coordinate updates: share that lower the loss\endcsname{74.5}\expandafter\gdef\csname valraw@s17:multi-coordinate updates: share that lower the loss\endcsname{74.5}
\expandafter\gdef\csname val@s17:multi-coordinate updates: share of the best-loss improvement, both conditions pooled\endcsname{75.3}\expandafter\gdef\csname valraw@s17:multi-coordinate updates: share of the best-loss improvement, both conditions pooled\endcsname{75.3}
\expandafter\gdef\csname val@s17:multi-coordinate updates: share of the best-loss improvement after update 50\endcsname{40.5}\expandafter\gdef\csname valraw@s17:multi-coordinate updates: share of the best-loss improvement after update 50\endcsname{40.5}
\expandafter\gdef\csname val@s17:single-coordinate updates: share that lower the loss\endcsname{73.9}\expandafter\gdef\csname valraw@s17:single-coordinate updates: share that lower the loss\endcsname{73.9}
\expandafter\gdef\csname val@s17:single-coordinate updates: share of the best-loss improvement, both conditions pooled\endcsname{24.7}\expandafter\gdef\csname valraw@s17:single-coordinate updates: share of the best-loss improvement, both conditions pooled\endcsname{24.7}
\expandafter\gdef\csname val@s17:single-coordinate updates: share of the best-loss improvement after update 50\endcsname{59.5}\expandafter\gdef\csname valraw@s17:single-coordinate updates: share of the best-loss improvement after update 50\endcsname{59.5}
\expandafter\gdef\csname val@s17:multi-coordinate updates: median number of weights changed\endcsname{2}\expandafter\gdef\csname valraw@s17:multi-coordinate updates: median number of weights changed\endcsname{2}
\expandafter\gdef\csname val@s17:multi-coordinate updates that change exactly two weights\endcsname{67.4}\expandafter\gdef\csname valraw@s17:multi-coordinate updates that change exactly two weights\endcsname{67.4}
\expandafter\gdef\csname val@s17:multi-coordinate updates that change three to five weights\endcsname{27.4}\expandafter\gdef\csname valraw@s17:multi-coordinate updates that change three to five weights\endcsname{27.4}
\expandafter\gdef\csname val@s17:multi-coordinate updates that change six or more weights\endcsname{5.3}\expandafter\gdef\csname valraw@s17:multi-coordinate updates that change six or more weights\endcsname{5.3}
\expandafter\gdef\csname val@s17:largest number of weights changed by one update\endcsname{25}\expandafter\gdef\csname valraw@s17:largest number of weights changed by one update\endcsname{25}
\expandafter\gdef\csname val@s17:multi-coordinate updates on several weights of the output layer\endcsname{28.5}\expandafter\gdef\csname valraw@s17:multi-coordinate updates on several weights of the output layer\endcsname{28.5}
\expandafter\gdef\csname val@s17:multi-coordinate updates on one output weight with the output bias\endcsname{12.7}\expandafter\gdef\csname valraw@s17:multi-coordinate updates on one output weight with the output bias\endcsname{12.7}
\expandafter\gdef\csname val@s17:multi-coordinate updates on hidden biases only\endcsname{16.5}\expandafter\gdef\csname valraw@s17:multi-coordinate updates on hidden biases only\endcsname{16.5}
\expandafter\gdef\csname val@s17:multi-coordinate updates on weights of one hidden unit\endcsname{19.7}\expandafter\gdef\csname valraw@s17:multi-coordinate updates on weights of one hidden unit\endcsname{19.7}
\expandafter\gdef\csname val@s17:multi-coordinate updates on hidden and output layers together\endcsname{20.6}\expandafter\gdef\csname valraw@s17:multi-coordinate updates on hidden and output layers together\endcsname{20.6}
\expandafter\gdef\csname val@s17:multi-coordinate updates on input weights and hidden biases of several units\endcsname{1.9}\expandafter\gdef\csname valraw@s17:multi-coordinate updates on input weights and hidden biases of several units\endcsname{1.9}
\expandafter\gdef\csname val@s17:the six kinds cover every multi-coordinate update\endcsname{18,429}\expandafter\gdef\csname valraw@s17:the six kinds cover every multi-coordinate update\endcsname{18429}
\expandafter\gdef\csname val@s17:after a multi-coordinate step with a loss rise: pairs\endcsname{4,485}\expandafter\gdef\csname valraw@s17:after a multi-coordinate step with a loss rise: pairs\endcsname{4485}
\expandafter\gdef\csname val@s17:after a multi-coordinate step with a loss rise: next step against it\endcsname{95.8}\expandafter\gdef\csname valraw@s17:after a multi-coordinate step with a loss rise: next step against it\endcsname{95.8}
\expandafter\gdef\csname val@s17:after a multi-coordinate step with a loss fall: pairs\endcsname{13,726}\expandafter\gdef\csname valraw@s17:after a multi-coordinate step with a loss fall: pairs\endcsname{13726}
\expandafter\gdef\csname val@s17:after a multi-coordinate step with a loss fall: next step against it\endcsname{17.1}\expandafter\gdef\csname valraw@s17:after a multi-coordinate step with a loss fall: next step against it\endcsname{17.1}
\expandafter\gdef\csname val@s17:after a single-coordinate step with a loss rise: pairs\endcsname{7,553}\expandafter\gdef\csname valraw@s17:after a single-coordinate step with a loss rise: pairs\endcsname{7553}
\expandafter\gdef\csname val@s17:after a single-coordinate step with a loss rise: next step against it\endcsname{97.0}\expandafter\gdef\csname valraw@s17:after a single-coordinate step with a loss rise: next step against it\endcsname{97.0}
\expandafter\gdef\csname val@s17:after a single-coordinate step with a loss fall: pairs\endcsname{23,092}\expandafter\gdef\csname valraw@s17:after a single-coordinate step with a loss fall: pairs\endcsname{23092}
\expandafter\gdef\csname val@s17:after a single-coordinate step with a loss fall: next step against it\endcsname{10.5}\expandafter\gdef\csname valraw@s17:after a single-coordinate step with a loss fall: next step against it\endcsname{10.5}
\expandafter\gdef\csname val@s17:after any step with a loss rise: pairs\endcsname{12,038}\expandafter\gdef\csname valraw@s17:after any step with a loss rise: pairs\endcsname{12038}
\expandafter\gdef\csname val@s17:after any step with a loss rise: next step against it\endcsname{96.5}\expandafter\gdef\csname valraw@s17:after any step with a loss rise: next step against it\endcsname{96.5}
\expandafter\gdef\csname val@s17:after any step with a loss fall: pairs\endcsname{36,818}\expandafter\gdef\csname valraw@s17:after any step with a loss fall: pairs\endcsname{36818}
\expandafter\gdef\csname val@s17:after any step with a loss fall: next step against it\endcsname{13.0}\expandafter\gdef\csname valraw@s17:after any step with a loss fall: next step against it\endcsname{13.0}
\expandafter\gdef\csname val@s17:per-trajectory minimum, next step against a multi-coordinate step after a rise\endcsname{88.8}\expandafter\gdef\csname valraw@s17:per-trajectory minimum, next step against a multi-coordinate step after a rise\endcsname{88.8}
\expandafter\gdef\csname val@s17:per-trajectory maximum, next step against a multi-coordinate step after a fall\endcsname{25.4}\expandafter\gdef\csname valraw@s17:per-trajectory maximum, next step against a multi-coordinate step after a fall\endcsname{25.4}
\expandafter\gdef\csname val@s17:exact return to the preceding vector after a multi-coordinate step with a loss rise\endcsname{24.4}\expandafter\gdef\csname valraw@s17:exact return to the preceding vector after a multi-coordinate step with a loss rise\endcsname{24.4}
\expandafter\gdef\csname val@s17:the same set of weights is moved again after a loss rise: pairs\endcsname{2,864}\expandafter\gdef\csname valraw@s17:the same set of weights is moved again after a loss rise: pairs\endcsname{2864}
\expandafter\gdef\csname val@s17:the same set of weights is moved again after a loss rise: every weight reversed\endcsname{91.5}\expandafter\gdef\csname valraw@s17:the same set of weights is moved again after a loss rise: every weight reversed\endcsname{91.5}
\expandafter\gdef\csname val@s17:the same set of weights is moved again after a loss rise: every weight continued\endcsname{0.7}\expandafter\gdef\csname valraw@s17:the same set of weights is moved again after a loss rise: every weight continued\endcsname{0.7}
\expandafter\gdef\csname val@s17:exact return to the preceding vector after a multi-coordinate step with a loss fall\endcsname{0.0}\expandafter\gdef\csname valraw@s17:exact return to the preceding vector after a multi-coordinate step with a loss fall\endcsname{0.0}
\expandafter\gdef\csname val@s17:the same set of weights is moved again after a loss fall: pairs\endcsname{6,968}\expandafter\gdef\csname valraw@s17:the same set of weights is moved again after a loss fall: pairs\endcsname{6968}
\expandafter\gdef\csname val@s17:the same set of weights is moved again after a loss fall: every weight reversed\endcsname{8.1}\expandafter\gdef\csname valraw@s17:the same set of weights is moved again after a loss fall: every weight reversed\endcsname{8.1}
\expandafter\gdef\csname val@s17:the same set of weights is moved again after a loss fall: every weight continued\endcsname{81.9}\expandafter\gdef\csname valraw@s17:the same set of weights is moved again after a loss fall: every weight continued\endcsname{81.9}
\expandafter\gdef\csname val@s17:multi-weight streaks of at least 3 updates after the opening phase\endcsname{830}\expandafter\gdef\csname valraw@s17:multi-weight streaks of at least 3 updates after the opening phase\endcsname{830}
\expandafter\gdef\csname val@s17:multi-weight streaks: share of the improvement after update 50\endcsname{24.6}\expandafter\gdef\csname valraw@s17:multi-weight streaks: share of the improvement after update 50\endcsname{24.6}
\expandafter\gdef\csname val@s17:multi-weight streaks: median length\endcsname{5}\expandafter\gdef\csname valraw@s17:multi-weight streaks: median length\endcsname{5}
\expandafter\gdef\csname val@s17:multi-weight streaks: longest\endcsname{22}\expandafter\gdef\csname valraw@s17:multi-weight streaks: longest\endcsname{22}
\expandafter\gdef\csname val@s17:multi-weight streaks: consecutive steps\endcsname{4,588}\expandafter\gdef\csname valraw@s17:multi-weight streaks: consecutive steps\endcsname{4588}
\expandafter\gdef\csname val@s17:multi-weight streaks: median ratio of a step length to the preceding one\endcsname{1.00}\expandafter\gdef\csname valraw@s17:multi-weight streaks: median ratio of a step length to the preceding one\endcsname{1.00}
\expandafter\gdef\csname val@s17:multi-weight streaks: steps longer than the preceding step\endcsname{54.0}\expandafter\gdef\csname valraw@s17:multi-weight streaks: steps longer than the preceding step\endcsname{54.0}
\expandafter\gdef\csname val@s18:replies\endcsname{928}\expandafter\gdef\csname valraw@s18:replies\endcsname{928}
\expandafter\gdef\csname val@s18:valid updates\endcsname{912}\expandafter\gdef\csname valraw@s18:valid updates\endcsname{912}
\expandafter\gdef\csname val@s18:evaluated states initial network and one per valid update\endcsname{913}\expandafter\gdef\csname valraw@s18:evaluated states initial network and one per valid update\endcsname{913}
\expandafter\gdef\csname val@s18:adaptation examples\endcsname{512}\expandafter\gdef\csname valraw@s18:adaptation examples\endcsname{512}
\expandafter\gdef\csname val@s18:residual s.d. of a nine-knot piecewise-linear fit to the adaptation labels noise s.d. 0.03\endcsname{0.03}\expandafter\gdef\csname valraw@s18:residual s.d. of a nine-knot piecewise-linear fit to the adaptation labels noise s.d. 0.03\endcsname{0.03}
\expandafter\gdef\csname val@s18:constant-predictor MSE\endcsname{1.010}\expandafter\gdef\csname valraw@s18:constant-predictor MSE\endcsname{1.010}
\expandafter\gdef\csname val@s18:initial loss\endcsname{1.540}\expandafter\gdef\csname valraw@s18:initial loss\endcsname{1.540}
\expandafter\gdef\csname val@s18:loss after 912 valid updates\endcsname{0.218}\expandafter\gdef\csname valraw@s18:loss after 912 valid updates\endcsname{0.218}
\expandafter\gdef\csname val@s18:reduction of the initial loss\endcsname{85.8}\expandafter\gdef\csname valraw@s18:reduction of the initial loss\endcsname{85.8}
\expandafter\gdef\csname val@s18:variance removed relative to the constant predictor\endcsname{78.4}\expandafter\gdef\csname valraw@s18:variance removed relative to the constant predictor\endcsname{78.4}
\expandafter\gdef\csname val@s18:loss after 500 valid updates\endcsname{0.299}\expandafter\gdef\csname valraw@s18:loss after 500 valid updates\endcsname{0.299}
\expandafter\gdef\csname val@s18:loss after 700 valid updates\endcsname{0.271}\expandafter\gdef\csname valraw@s18:loss after 700 valid updates\endcsname{0.271}
\expandafter\gdef\csname val@s18:updates that lower the loss\endcsname{520}\expandafter\gdef\csname valraw@s18:updates that lower the loss\endcsname{520}
\expandafter\gdef\csname val@s18:updates that raise the loss\endcsname{316}\expandafter\gdef\csname valraw@s18:updates that raise the loss\endcsname{316}
\expandafter\gdef\csname val@s18:updates that leave the loss unchanged\endcsname{76}\expandafter\gdef\csname valraw@s18:updates that leave the loss unchanged\endcsname{76}
\expandafter\gdef\csname val@s18:updates that set a new record\endcsname{270}\expandafter\gdef\csname valraw@s18:updates that set a new record\endcsname{270}
\expandafter\gdef\csname val@s18:share of updates that set a new record\endcsname{29.6}\expandafter\gdef\csname valraw@s18:share of updates that set a new record\endcsname{29.6}
\expandafter\gdef\csname val@s18:new records in updates 457-912\endcsname{112}\expandafter\gdef\csname valraw@s18:new records in updates 457-912\endcsname{112}
\expandafter\gdef\csname val@s18:new records after update 700\endcsname{52}\expandafter\gdef\csname valraw@s18:new records after update 700\endcsname{52}
\expandafter\gdef\csname val@s18:last new record is the last update\endcsname{912}\expandafter\gdef\csname valraw@s18:last new record is the last update\endcsname{912}
\expandafter\gdef\csname val@s18:single-coordinate updates\endcsname{385}\expandafter\gdef\csname valraw@s18:single-coordinate updates\endcsname{385}
\expandafter\gdef\csname val@s18:share of single-coordinate updates\endcsname{42.2}\expandafter\gdef\csname valraw@s18:share of single-coordinate updates\endcsname{42.2}
\expandafter\gdef\csname val@s18:invalid replies\endcsname{16}\expandafter\gdef\csname valraw@s18:invalid replies\endcsname{16}
\expandafter\gdef\csname val@s18:invalid replies that reached the output limit\endcsname{15}\expandafter\gdef\csname valraw@s18:invalid replies that reached the output limit\endcsname{15}
\expandafter\gdef\csname val@s18:invalid replies with a malformed submission\endcsname{1}\expandafter\gdef\csname valraw@s18:invalid replies with a malformed submission\endcsname{1}
\expandafter\gdef\csname val@s18:length-truncated replies at 16,383 or 16,384 generated tokens\endcsname{15}\expandafter\gdef\csname valraw@s18:length-truncated replies at 16,383 or 16,384 generated tokens\endcsname{15}
\expandafter\gdef\csname val@s18:input tokens of the last request\endcsname{241,562}\expandafter\gdef\csname valraw@s18:input tokens of the last request\endcsname{241562}
\expandafter\gdef\csname val@s18:total tokens millions\endcsname{118}\expandafter\gdef\csname valraw@s18:total tokens millions\endcsname{118}
\expandafter\gdef\csname val@s18:mean input tokens per valid update thousands\endcsname{123}\expandafter\gdef\csname valraw@s18:mean input tokens per valid update thousands\endcsname{123}
\expandafter\gdef\csname val@s18:mean output tokens per valid update thousands\endcsname{7.1}\expandafter\gdef\csname valraw@s18:mean output tokens per valid update thousands\endcsname{7.1}
\expandafter\gdef\csname val@s18:same-coordinate pairs after a rise: reversals\endcsname{33}\expandafter\gdef\csname valraw@s18:same-coordinate pairs after a rise: reversals\endcsname{33}
\expandafter\gdef\csname val@s18:same-coordinate pairs after a rise: pairs\endcsname{35}\expandafter\gdef\csname valraw@s18:same-coordinate pairs after a rise: pairs\endcsname{35}
\expandafter\gdef\csname val@s18:reversal rate after a rise\endcsname{94.3}\expandafter\gdef\csname valraw@s18:reversal rate after a rise\endcsname{94.3}
\expandafter\gdef\csname val@s18:same-coordinate pairs after a fall: reversals\endcsname{14}\expandafter\gdef\csname valraw@s18:same-coordinate pairs after a fall: reversals\endcsname{14}
\expandafter\gdef\csname val@s18:same-coordinate pairs after a fall: pairs\endcsname{120}\expandafter\gdef\csname valraw@s18:same-coordinate pairs after a fall: pairs\endcsname{120}
\expandafter\gdef\csname val@s18:reversal rate after a fall\endcsname{11.7}\expandafter\gdef\csname valraw@s18:reversal rate after a fall\endcsname{11.7}
\expandafter\gdef\csname val@s18:updates after a rise: exact returns to the preceding vector\endcsname{13}\expandafter\gdef\csname valraw@s18:updates after a rise: exact returns to the preceding vector\endcsname{13}
\expandafter\gdef\csname val@s18:updates after a rise: cases\endcsname{316}\expandafter\gdef\csname valraw@s18:updates after a rise: cases\endcsname{316}
\expandafter\gdef\csname val@s18:return rate after a rise\endcsname{4.1}\expandafter\gdef\csname valraw@s18:return rate after a rise\endcsname{4.1}
\expandafter\gdef\csname val@s18:updates after a fall: exact returns to the preceding vector\endcsname{1}\expandafter\gdef\csname valraw@s18:updates after a fall: exact returns to the preceding vector\endcsname{1}
\expandafter\gdef\csname val@s18:updates after a fall: cases\endcsname{519}\expandafter\gdef\csname valraw@s18:updates after a fall: cases\endcsname{519}
\expandafter\gdef\csname val@s18:return rate after a fall\endcsname{0.2}\expandafter\gdef\csname valraw@s18:return rate after a fall\endcsname{0.2}
\expandafter\gdef\csname val@s18:Adam, learning rate 0.03, after 500 steps\endcsname{0.0147}\expandafter\gdef\csname valraw@s18:Adam, learning rate 0.03, after 500 steps\endcsname{0.0147}
\expandafter\gdef\csname val@s18:Adam, learning rate 0.1, after 500 steps\endcsname{0.0173}\expandafter\gdef\csname valraw@s18:Adam, learning rate 0.1, after 500 steps\endcsname{0.0173}
\expandafter\gdef\csname val@s18:step ratios inside single-weight streaks\endcsname{65}\expandafter\gdef\csname valraw@s18:step ratios inside single-weight streaks\endcsname{65}
\expandafter\gdef\csname val@s18:median ratio of a step to the preceding step inside single-weight streaks\endcsname{1.00}\expandafter\gdef\csname valraw@s18:median ratio of a step to the preceding step inside single-weight streaks\endcsname{1.00}
\expandafter\gdef\csname val@s18:step ratios that equal one\endcsname{48}\expandafter\gdef\csname valraw@s18:step ratios that equal one\endcsname{48}
\expandafter\gdef\csname val@s18:step ratios above one\endcsname{7}\expandafter\gdef\csname valraw@s18:step ratios above one\endcsname{7}
\expandafter\gdef\csname val@s19:trajectories of the second controller\endcsname{180}\expandafter\gdef\csname valraw@s19:trajectories of the second controller\endcsname{180}
\expandafter\gdef\csname val@s19:main controller: trajectories with L 501 < L 251 < L 1 of 36\endcsname{36}\expandafter\gdef\csname valraw@s19:main controller: trajectories with L 501 < L 251 < L 1 of 36\endcsname{36}
\expandafter\gdef\csname val@s19:main controller: trajectories with L 501 < L 1 of 36\endcsname{36}\expandafter\gdef\csname valraw@s19:main controller: trajectories with L 501 < L 1 of 36\endcsname{36}
\expandafter\gdef\csname val@s19:main controller: updates that lower the loss\endcsname{73.8}\expandafter\gdef\csname valraw@s19:main controller: updates that lower the loss\endcsname{73.8}
\expandafter\gdef\csname val@s19:main controller: updates that set a record\endcsname{58.2}\expandafter\gdef\csname valraw@s19:main controller: updates that set a record\endcsname{58.2}
\expandafter\gdef\csname val@s19:main controller: single-coordinate updates\endcsname{53.0}\expandafter\gdef\csname valraw@s19:main controller: single-coordinate updates\endcsname{53.0}
\expandafter\gdef\csname val@s19:main controller: proposals identical to the current weights\endcsname{0.8}\expandafter\gdef\csname valraw@s19:main controller: proposals identical to the current weights\endcsname{0.8}
\expandafter\gdef\csname val@s19:main controller: proposals that revisit an earlier vector\endcsname{6.9}\expandafter\gdef\csname valraw@s19:main controller: proposals that revisit an earlier vector\endcsname{6.9}
\expandafter\gdef\csname val@s19:main controller: same-coordinate pairs after a rise\endcsname{1,471}\expandafter\gdef\csname valraw@s19:main controller: same-coordinate pairs after a rise\endcsname{1471}
\expandafter\gdef\csname val@s19:main controller: reversals after a rise\endcsname{1,465}\expandafter\gdef\csname valraw@s19:main controller: reversals after a rise\endcsname{1465}
\expandafter\gdef\csname val@s19:main controller: reversal after a rise\endcsname{99.6}\expandafter\gdef\csname valraw@s19:main controller: reversal after a rise\endcsname{99.6}
\expandafter\gdef\csname val@s19:main controller: same-coordinate pairs after a fall\endcsname{4,708}\expandafter\gdef\csname valraw@s19:main controller: same-coordinate pairs after a fall\endcsname{4708}
\expandafter\gdef\csname val@s19:main controller: reversals after a fall\endcsname{493}\expandafter\gdef\csname valraw@s19:main controller: reversals after a fall\endcsname{493}
\expandafter\gdef\csname val@s19:main controller: reversal after a fall\endcsname{10.5}\expandafter\gdef\csname valraw@s19:main controller: reversal after a fall\endcsname{10.5}
\expandafter\gdef\csname val@s19:main controller: exact return after a rise\endcsname{19.5}\expandafter\gdef\csname valraw@s19:main controller: exact return after a rise\endcsname{19.5}
\expandafter\gdef\csname val@s19:main controller: share of the improvement after update 50 in streaks of at least 3 on any fixed coordinate set\endcsname{67.0}\expandafter\gdef\csname valraw@s19:main controller: share of the improvement after update 50 in streaks of at least 3 on any fixed coordinate set\endcsname{67.0}
\expandafter\gdef\csname val@s19:main controller: share of the improvement after update 50 in single-weight streaks of at least 3\endcsname{40.6}\expandafter\gdef\csname valraw@s19:main controller: share of the improvement after update 50 in single-weight streaks of at least 3\endcsname{40.6}
\expandafter\gdef\csname val@s19:main controller: share of the updates after update 50 in single-weight streaks of at least 3\endcsname{21.2}\expandafter\gdef\csname valraw@s19:main controller: share of the updates after update 50 in single-weight streaks of at least 3\endcsname{21.2}
\expandafter\gdef\csname val@s19:main controller: median ratio of a step to the preceding step in single-weight streaks\endcsname{1.25}\expandafter\gdef\csname valraw@s19:main controller: median ratio of a step to the preceding step in single-weight streaks\endcsname{1.25}
\expandafter\gdef\csname val@s19:main controller: step ratios in single-weight streaks\endcsname{3,275}\expandafter\gdef\csname valraw@s19:main controller: step ratios in single-weight streaks\endcsname{3275}
\expandafter\gdef\csname val@s19:main controller, Ledger: reversal after a rise\endcsname{99.2}\expandafter\gdef\csname valraw@s19:main controller, Ledger: reversal after a rise\endcsname{99.2}
\expandafter\gdef\csname val@s19:main controller, Ledger: reversal after a fall\endcsname{11.5}\expandafter\gdef\csname valraw@s19:main controller, Ledger: reversal after a fall\endcsname{11.5}
\expandafter\gdef\csname val@s19:main controller, Ledger+5: reversal after a rise\endcsname{99.9}\expandafter\gdef\csname valraw@s19:main controller, Ledger+5: reversal after a rise\endcsname{99.9}
\expandafter\gdef\csname val@s19:main controller, Ledger+5: reversal after a fall\endcsname{9.7}\expandafter\gdef\csname valraw@s19:main controller, Ledger+5: reversal after a fall\endcsname{9.7}
\expandafter\gdef\csname val@s19:main controller: updates with L q > 10 L q-1\endcsname{9}\expandafter\gdef\csname valraw@s19:main controller: updates with L q > 10 L q-1\endcsname{9}
\expandafter\gdef\csname val@s19:main controller: trajectories containing them\endcsname{6}\expandafter\gdef\csname valraw@s19:main controller: trajectories containing them\endcsname{6}
\expandafter\gdef\csname val@s19:main controller: repaired at the next evaluation\endcsname{7}\expandafter\gdef\csname valraw@s19:main controller: repaired at the next evaluation\endcsname{7}
\expandafter\gdef\csname val@s19:main controller: repaired within 3 evaluations\endcsname{9}\expandafter\gdef\csname valraw@s19:main controller: repaired within 3 evaluations\endcsname{9}
\expandafter\gdef\csname val@s19:main controller: longest wait for a repair, in evaluations\endcsname{3}\expandafter\gdef\csname valraw@s19:main controller: longest wait for a repair, in evaluations\endcsname{3}
\expandafter\gdef\csname val@s19:main controller: factor of the loss increase, largest\endcsname{1,624}\expandafter\gdef\csname valraw@s19:main controller: factor of the loss increase, largest\endcsname{1624}
\expandafter\gdef\csname val@s19:main controller: events that are the first proposal\endcsname{0}\expandafter\gdef\csname valraw@s19:main controller: events that are the first proposal\endcsname{0}
\expandafter\gdef\csname val@s19:main controller: events that change a single weight\endcsname{1}\expandafter\gdef\csname valraw@s19:main controller: events that change a single weight\endcsname{1}
\expandafter\gdef\csname val@s19:main controller: weights changed at an event, median\endcsname{4}\expandafter\gdef\csname valraw@s19:main controller: weights changed at an event, median\endcsname{4}
\expandafter\gdef\csname val@s19:main controller: events removed by restoring the weights whose sign flipped\endcsname{4}\expandafter\gdef\csname valraw@s19:main controller: events removed by restoring the weights whose sign flipped\endcsname{4}
\expandafter\gdef\csname val@s19:main controller: events removed by restoring weights that took the value of another weight\endcsname{0}\expandafter\gdef\csname valraw@s19:main controller: events removed by restoring weights that took the value of another weight\endcsname{0}
\expandafter\gdef\csname val@s19:main controller: trajectories with a new record in every block of 100 updates of 36\endcsname{36}\expandafter\gdef\csname valraw@s19:main controller: trajectories with a new record in every block of 100 updates of 36\endcsname{36}
\expandafter\gdef\csname val@s19:main controller, updates 1-100: records per trajectory, median\endcsname{58.5}\expandafter\gdef\csname valraw@s19:main controller, updates 1-100: records per trajectory, median\endcsname{58.5}
\expandafter\gdef\csname val@s19:main controller, updates 1-100: records per trajectory, minimum\endcsname{43}\expandafter\gdef\csname valraw@s19:main controller, updates 1-100: records per trajectory, minimum\endcsname{43}
\expandafter\gdef\csname val@s19:main controller, updates 101-200: records per trajectory, median\endcsname{62.5}\expandafter\gdef\csname valraw@s19:main controller, updates 101-200: records per trajectory, median\endcsname{62.5}
\expandafter\gdef\csname val@s19:main controller, updates 101-200: records per trajectory, minimum\endcsname{46}\expandafter\gdef\csname valraw@s19:main controller, updates 101-200: records per trajectory, minimum\endcsname{46}
\expandafter\gdef\csname val@s19:main controller, updates 201-300: records per trajectory, median\endcsname{58.5}\expandafter\gdef\csname valraw@s19:main controller, updates 201-300: records per trajectory, median\endcsname{58.5}
\expandafter\gdef\csname val@s19:main controller, updates 201-300: records per trajectory, minimum\endcsname{31}\expandafter\gdef\csname valraw@s19:main controller, updates 201-300: records per trajectory, minimum\endcsname{31}
\expandafter\gdef\csname val@s19:main controller, updates 301-400: records per trajectory, median\endcsname{59.0}\expandafter\gdef\csname valraw@s19:main controller, updates 301-400: records per trajectory, median\endcsname{59.0}
\expandafter\gdef\csname val@s19:main controller, updates 301-400: records per trajectory, minimum\endcsname{36}\expandafter\gdef\csname valraw@s19:main controller, updates 301-400: records per trajectory, minimum\endcsname{36}
\expandafter\gdef\csname val@s19:main controller, updates 401-500: records per trajectory, median\endcsname{56.5}\expandafter\gdef\csname valraw@s19:main controller, updates 401-500: records per trajectory, median\endcsname{56.5}
\expandafter\gdef\csname val@s19:main controller, updates 401-500: records per trajectory, minimum\endcsname{24}\expandafter\gdef\csname valraw@s19:main controller, updates 401-500: records per trajectory, minimum\endcsname{24}
\expandafter\gdef\csname val@s19:main controller, A: median L 501/L 1\endcsname{0.089}\expandafter\gdef\csname valraw@s19:main controller, A: median L 501/L 1\endcsname{0.089}
\expandafter\gdef\csname val@s19:main controller, A, Ledger: mean best loss after 500 updates\endcsname{0.1110}\expandafter\gdef\csname valraw@s19:main controller, A, Ledger: mean best loss after 500 updates\endcsname{0.1110}
\expandafter\gdef\csname val@s19:main controller, A, Ledger+5: mean best loss after 500 updates\endcsname{0.1897}\expandafter\gdef\csname valraw@s19:main controller, A, Ledger+5: mean best loss after 500 updates\endcsname{0.1897}
\expandafter\gdef\csname val@s19:main controller, B: median L 501/L 1\endcsname{0.686}\expandafter\gdef\csname valraw@s19:main controller, B: median L 501/L 1\endcsname{0.686}
\expandafter\gdef\csname val@s19:main controller, B, Ledger: mean best loss after 500 updates\endcsname{0.8517}\expandafter\gdef\csname valraw@s19:main controller, B, Ledger: mean best loss after 500 updates\endcsname{0.8517}
\expandafter\gdef\csname val@s19:main controller, B, Ledger+5: mean best loss after 500 updates\endcsname{0.8521}\expandafter\gdef\csname valraw@s19:main controller, B, Ledger+5: mean best loss after 500 updates\endcsname{0.8521}
\expandafter\gdef\csname val@s19:main controller, C: median L 501/L 1\endcsname{0.046}\expandafter\gdef\csname valraw@s19:main controller, C: median L 501/L 1\endcsname{0.046}
\expandafter\gdef\csname val@s19:main controller, C, Ledger: mean best loss after 500 updates\endcsname{0.0859}\expandafter\gdef\csname valraw@s19:main controller, C, Ledger: mean best loss after 500 updates\endcsname{0.0859}
\expandafter\gdef\csname val@s19:main controller, C, Ledger+5: mean best loss after 500 updates\endcsname{0.0662}\expandafter\gdef\csname valraw@s19:main controller, C, Ledger+5: mean best loss after 500 updates\endcsname{0.0662}
\expandafter\gdef\csname val@s19:main controller: median loss after the first proposal relative to L 1\endcsname{0.890}\expandafter\gdef\csname valraw@s19:main controller: median loss after the first proposal relative to L 1\endcsname{0.890}
\expandafter\gdef\csname val@s19:main controller, Ledger at Q=51: paired comparisons with derivative-free methods won of 162\endcsname{140}\expandafter\gdef\csname valraw@s19:main controller, Ledger at Q=51: paired comparisons with derivative-free methods won of 162\endcsname{140}
\expandafter\gdef\csname val@s19:main controller, Ledger+5 at Q=51: paired comparisons with derivative-free methods won of 162\endcsname{148}\expandafter\gdef\csname valraw@s19:main controller, Ledger+5 at Q=51: paired comparisons with derivative-free methods won of 162\endcsname{148}
\expandafter\gdef\csname val@s19:main controller, Ledger at Q=201: paired comparisons with derivative-free methods won of 162\endcsname{130}\expandafter\gdef\csname valraw@s19:main controller, Ledger at Q=201: paired comparisons with derivative-free methods won of 162\endcsname{130}
\expandafter\gdef\csname val@s19:main controller, Ledger+5 at Q=201: paired comparisons with derivative-free methods won of 162\endcsname{119}\expandafter\gdef\csname valraw@s19:main controller, Ledger+5 at Q=201: paired comparisons with derivative-free methods won of 162\endcsname{119}
\expandafter\gdef\csname val@s19:main controller, Ledger at Q=501: paired comparisons with derivative-free methods won of 162\endcsname{95}\expandafter\gdef\csname valraw@s19:main controller, Ledger at Q=501: paired comparisons with derivative-free methods won of 162\endcsname{95}
\expandafter\gdef\csname val@s19:main controller, Ledger+5 at Q=501: paired comparisons with derivative-free methods won of 162\endcsname{94}\expandafter\gdef\csname valraw@s19:main controller, Ledger+5 at Q=501: paired comparisons with derivative-free methods won of 162\endcsname{94}
\expandafter\gdef\csname val@s19:second controller: trajectories with L 501 < L 251 < L 1 of 36\endcsname{35}\expandafter\gdef\csname valraw@s19:second controller: trajectories with L 501 < L 251 < L 1 of 36\endcsname{35}
\expandafter\gdef\csname val@s19:second controller: trajectories with L 501 < L 1 of 36\endcsname{36}\expandafter\gdef\csname valraw@s19:second controller: trajectories with L 501 < L 1 of 36\endcsname{36}
\expandafter\gdef\csname val@s19:second controller: updates that lower the loss\endcsname{64.3}\expandafter\gdef\csname valraw@s19:second controller: updates that lower the loss\endcsname{64.3}
\expandafter\gdef\csname val@s19:second controller: updates that set a record\endcsname{44.5}\expandafter\gdef\csname valraw@s19:second controller: updates that set a record\endcsname{44.5}
\expandafter\gdef\csname val@s19:second controller: single-coordinate updates\endcsname{53.4}\expandafter\gdef\csname valraw@s19:second controller: single-coordinate updates\endcsname{53.4}
\expandafter\gdef\csname val@s19:second controller: proposals identical to the current weights\endcsname{0.2}\expandafter\gdef\csname valraw@s19:second controller: proposals identical to the current weights\endcsname{0.2}
\expandafter\gdef\csname val@s19:second controller: proposals that revisit an earlier vector\endcsname{2.7}\expandafter\gdef\csname valraw@s19:second controller: proposals that revisit an earlier vector\endcsname{2.7}
\expandafter\gdef\csname val@s19:second controller: same-coordinate pairs after a rise\endcsname{595}\expandafter\gdef\csname valraw@s19:second controller: same-coordinate pairs after a rise\endcsname{595}
\expandafter\gdef\csname val@s19:second controller: reversals after a rise\endcsname{579}\expandafter\gdef\csname valraw@s19:second controller: reversals after a rise\endcsname{579}
\expandafter\gdef\csname val@s19:second controller: reversal after a rise\endcsname{97.3}\expandafter\gdef\csname valraw@s19:second controller: reversal after a rise\endcsname{97.3}
\expandafter\gdef\csname val@s19:second controller: same-coordinate pairs after a fall\endcsname{4,979}\expandafter\gdef\csname valraw@s19:second controller: same-coordinate pairs after a fall\endcsname{4979}
\expandafter\gdef\csname val@s19:second controller: reversals after a fall\endcsname{102}\expandafter\gdef\csname valraw@s19:second controller: reversals after a fall\endcsname{102}
\expandafter\gdef\csname val@s19:second controller: reversal after a fall\endcsname{2.0}\expandafter\gdef\csname valraw@s19:second controller: reversal after a fall\endcsname{2.0}
\expandafter\gdef\csname val@s19:second controller: exact return after a rise\endcsname{1.4}\expandafter\gdef\csname valraw@s19:second controller: exact return after a rise\endcsname{1.4}
\expandafter\gdef\csname val@s19:second controller: share of the improvement after update 50 in streaks of at least 3 on any fixed coordinate set\endcsname{48.5}\expandafter\gdef\csname valraw@s19:second controller: share of the improvement after update 50 in streaks of at least 3 on any fixed coordinate set\endcsname{48.5}
\expandafter\gdef\csname val@s19:second controller: share of the improvement after update 50 in single-weight streaks of at least 3\endcsname{41.9}\expandafter\gdef\csname valraw@s19:second controller: share of the improvement after update 50 in single-weight streaks of at least 3\endcsname{41.9}
\expandafter\gdef\csname val@s19:second controller: share of the updates after update 50 in single-weight streaks of at least 3\endcsname{22.0}\expandafter\gdef\csname valraw@s19:second controller: share of the updates after update 50 in single-weight streaks of at least 3\endcsname{22.0}
\expandafter\gdef\csname val@s19:second controller: median ratio of a step to the preceding step in single-weight streaks\endcsname{1.00}\expandafter\gdef\csname valraw@s19:second controller: median ratio of a step to the preceding step in single-weight streaks\endcsname{1.00}
\expandafter\gdef\csname val@s19:second controller: step ratios in single-weight streaks\endcsname{3,686}\expandafter\gdef\csname valraw@s19:second controller: step ratios in single-weight streaks\endcsname{3686}
\expandafter\gdef\csname val@s19:second controller, Ledger: reversal after a rise\endcsname{95.8}\expandafter\gdef\csname valraw@s19:second controller, Ledger: reversal after a rise\endcsname{95.8}
\expandafter\gdef\csname val@s19:second controller, Ledger: reversal after a fall\endcsname{2.8}\expandafter\gdef\csname valraw@s19:second controller, Ledger: reversal after a fall\endcsname{2.8}
\expandafter\gdef\csname val@s19:second controller, Ledger+5: reversal after a rise\endcsname{99.6}\expandafter\gdef\csname valraw@s19:second controller, Ledger+5: reversal after a rise\endcsname{99.6}
\expandafter\gdef\csname val@s19:second controller, Ledger+5: reversal after a fall\endcsname{1.3}\expandafter\gdef\csname valraw@s19:second controller, Ledger+5: reversal after a fall\endcsname{1.3}
\expandafter\gdef\csname val@s19:second controller: updates with L q > 10 L q-1\endcsname{21}\expandafter\gdef\csname valraw@s19:second controller: updates with L q > 10 L q-1\endcsname{21}
\expandafter\gdef\csname val@s19:second controller: trajectories containing them\endcsname{12}\expandafter\gdef\csname valraw@s19:second controller: trajectories containing them\endcsname{12}
\expandafter\gdef\csname val@s19:second controller: repaired at the next evaluation\endcsname{10}\expandafter\gdef\csname valraw@s19:second controller: repaired at the next evaluation\endcsname{10}
\expandafter\gdef\csname val@s19:second controller: repaired within 3 evaluations\endcsname{18}\expandafter\gdef\csname valraw@s19:second controller: repaired within 3 evaluations\endcsname{18}
\expandafter\gdef\csname val@s19:second controller: longest wait for a repair, in evaluations\endcsname{7}\expandafter\gdef\csname valraw@s19:second controller: longest wait for a repair, in evaluations\endcsname{7}
\expandafter\gdef\csname val@s19:second controller: factor of the loss increase, largest\endcsname{382}\expandafter\gdef\csname valraw@s19:second controller: factor of the loss increase, largest\endcsname{382}
\expandafter\gdef\csname val@s19:second controller: events that are the first proposal\endcsname{6}\expandafter\gdef\csname valraw@s19:second controller: events that are the first proposal\endcsname{6}
\expandafter\gdef\csname val@s19:second controller: events that change a single weight\endcsname{1}\expandafter\gdef\csname valraw@s19:second controller: events that change a single weight\endcsname{1}
\expandafter\gdef\csname val@s19:second controller: weights changed at an event, median\endcsname{12}\expandafter\gdef\csname valraw@s19:second controller: weights changed at an event, median\endcsname{12}
\expandafter\gdef\csname val@s19:second controller: events removed by restoring the weights whose sign flipped\endcsname{4}\expandafter\gdef\csname valraw@s19:second controller: events removed by restoring the weights whose sign flipped\endcsname{4}
\expandafter\gdef\csname val@s19:second controller: events removed by restoring weights that took the value of another weight\endcsname{0}\expandafter\gdef\csname valraw@s19:second controller: events removed by restoring weights that took the value of another weight\endcsname{0}
\expandafter\gdef\csname val@s19:second controller: trajectories with a new record in every block of 100 updates of 36\endcsname{36}\expandafter\gdef\csname valraw@s19:second controller: trajectories with a new record in every block of 100 updates of 36\endcsname{36}
\expandafter\gdef\csname val@s19:second controller, updates 1-100: records per trajectory, median\endcsname{52.5}\expandafter\gdef\csname valraw@s19:second controller, updates 1-100: records per trajectory, median\endcsname{52.5}
\expandafter\gdef\csname val@s19:second controller, updates 1-100: records per trajectory, minimum\endcsname{15}\expandafter\gdef\csname valraw@s19:second controller, updates 1-100: records per trajectory, minimum\endcsname{15}
\expandafter\gdef\csname val@s19:second controller, updates 101-200: records per trajectory, median\endcsname{49.0}\expandafter\gdef\csname valraw@s19:second controller, updates 101-200: records per trajectory, median\endcsname{49.0}
\expandafter\gdef\csname val@s19:second controller, updates 101-200: records per trajectory, minimum\endcsname{13}\expandafter\gdef\csname valraw@s19:second controller, updates 101-200: records per trajectory, minimum\endcsname{13}
\expandafter\gdef\csname val@s19:second controller, updates 201-300: records per trajectory, median\endcsname{49.0}\expandafter\gdef\csname valraw@s19:second controller, updates 201-300: records per trajectory, median\endcsname{49.0}
\expandafter\gdef\csname val@s19:second controller, updates 201-300: records per trajectory, minimum\endcsname{9}\expandafter\gdef\csname valraw@s19:second controller, updates 201-300: records per trajectory, minimum\endcsname{9}
\expandafter\gdef\csname val@s19:second controller, updates 301-400: records per trajectory, median\endcsname{40.0}\expandafter\gdef\csname valraw@s19:second controller, updates 301-400: records per trajectory, median\endcsname{40.0}
\expandafter\gdef\csname val@s19:second controller, updates 301-400: records per trajectory, minimum\endcsname{4}\expandafter\gdef\csname valraw@s19:second controller, updates 301-400: records per trajectory, minimum\endcsname{4}
\expandafter\gdef\csname val@s19:second controller, updates 401-500: records per trajectory, median\endcsname{39.0}\expandafter\gdef\csname valraw@s19:second controller, updates 401-500: records per trajectory, median\endcsname{39.0}
\expandafter\gdef\csname val@s19:second controller, updates 401-500: records per trajectory, minimum\endcsname{3}\expandafter\gdef\csname valraw@s19:second controller, updates 401-500: records per trajectory, minimum\endcsname{3}
\expandafter\gdef\csname val@s19:second controller, A: median L 501/L 1\endcsname{0.166}\expandafter\gdef\csname valraw@s19:second controller, A: median L 501/L 1\endcsname{0.166}
\expandafter\gdef\csname val@s19:second controller, A, Ledger: mean best loss after 500 updates\endcsname{0.3679}\expandafter\gdef\csname valraw@s19:second controller, A, Ledger: mean best loss after 500 updates\endcsname{0.3679}
\expandafter\gdef\csname val@s19:second controller, A, Ledger+5: mean best loss after 500 updates\endcsname{0.2207}\expandafter\gdef\csname valraw@s19:second controller, A, Ledger+5: mean best loss after 500 updates\endcsname{0.2207}
\expandafter\gdef\csname val@s19:second controller, B: median L 501/L 1\endcsname{0.721}\expandafter\gdef\csname valraw@s19:second controller, B: median L 501/L 1\endcsname{0.721}
\expandafter\gdef\csname val@s19:second controller, B, Ledger: mean best loss after 500 updates\endcsname{0.8861}\expandafter\gdef\csname valraw@s19:second controller, B, Ledger: mean best loss after 500 updates\endcsname{0.8861}
\expandafter\gdef\csname val@s19:second controller, B, Ledger+5: mean best loss after 500 updates\endcsname{0.9157}\expandafter\gdef\csname valraw@s19:second controller, B, Ledger+5: mean best loss after 500 updates\endcsname{0.9157}
\expandafter\gdef\csname val@s19:second controller, C: median L 501/L 1\endcsname{0.055}\expandafter\gdef\csname valraw@s19:second controller, C: median L 501/L 1\endcsname{0.055}
\expandafter\gdef\csname val@s19:second controller, C, Ledger: mean best loss after 500 updates\endcsname{0.1585}\expandafter\gdef\csname valraw@s19:second controller, C, Ledger: mean best loss after 500 updates\endcsname{0.1585}
\expandafter\gdef\csname val@s19:second controller, C, Ledger+5: mean best loss after 500 updates\endcsname{0.0914}\expandafter\gdef\csname valraw@s19:second controller, C, Ledger+5: mean best loss after 500 updates\endcsname{0.0914}
\expandafter\gdef\csname val@s19:second controller: median loss after the first proposal relative to L 1\endcsname{1.270}\expandafter\gdef\csname valraw@s19:second controller: median loss after the first proposal relative to L 1\endcsname{1.270}
\expandafter\gdef\csname val@s19:second controller, Ledger at Q=51: paired comparisons with derivative-free methods won of 162\endcsname{125}\expandafter\gdef\csname valraw@s19:second controller, Ledger at Q=51: paired comparisons with derivative-free methods won of 162\endcsname{125}
\expandafter\gdef\csname val@s19:second controller, Ledger+5 at Q=51: paired comparisons with derivative-free methods won of 162\endcsname{136}\expandafter\gdef\csname valraw@s19:second controller, Ledger+5 at Q=51: paired comparisons with derivative-free methods won of 162\endcsname{136}
\expandafter\gdef\csname val@s19:second controller, Ledger at Q=201: paired comparisons with derivative-free methods won of 162\endcsname{80}\expandafter\gdef\csname valraw@s19:second controller, Ledger at Q=201: paired comparisons with derivative-free methods won of 162\endcsname{80}
\expandafter\gdef\csname val@s19:second controller, Ledger+5 at Q=201: paired comparisons with derivative-free methods won of 162\endcsname{98}\expandafter\gdef\csname valraw@s19:second controller, Ledger+5 at Q=201: paired comparisons with derivative-free methods won of 162\endcsname{98}
\expandafter\gdef\csname val@s19:second controller, Ledger at Q=501: paired comparisons with derivative-free methods won of 162\endcsname{74}\expandafter\gdef\csname valraw@s19:second controller, Ledger at Q=501: paired comparisons with derivative-free methods won of 162\endcsname{74}
\expandafter\gdef\csname val@s19:second controller, Ledger+5 at Q=501: paired comparisons with derivative-free methods won of 162\endcsname{75}\expandafter\gdef\csname valraw@s19:second controller, Ledger+5 at Q=501: paired comparisons with derivative-free methods won of 162\endcsname{75}
\expandafter\gdef\csname val@s19:geometric mean ratio of best loss after 500 updates, second controller over main controller\endcsname{1.38}\expandafter\gdef\csname valraw@s19:geometric mean ratio of best loss after 500 updates, second controller over main controller\endcsname{1.38}
\expandafter\gdef\csname val@s19:second over main: ratio interval, lower\endcsname{0.94}\expandafter\gdef\csname valraw@s19:second over main: ratio interval, lower\endcsname{0.94}
\expandafter\gdef\csname val@s19:second over main: ratio interval, upper\endcsname{1.91}\expandafter\gdef\csname valraw@s19:second over main: ratio interval, upper\endcsname{1.91}
\expandafter\gdef\csname val@s19:starts at which the second controller reaches the lower best loss of 36\endcsname{10}\expandafter\gdef\csname valraw@s19:starts at which the second controller reaches the lower best loss of 36\endcsname{10}
\expandafter\gdef\csname val@s19:A: geometric mean ratio of best loss, second controller over main controller\endcsname{1.50}\expandafter\gdef\csname valraw@s19:A: geometric mean ratio of best loss, second controller over main controller\endcsname{1.50}
\expandafter\gdef\csname val@s19:B: geometric mean ratio of best loss, second controller over main controller\endcsname{1.06}\expandafter\gdef\csname valraw@s19:B: geometric mean ratio of best loss, second controller over main controller\endcsname{1.06}
\expandafter\gdef\csname val@s19:C: geometric mean ratio of best loss, second controller over main controller\endcsname{1.64}\expandafter\gdef\csname valraw@s19:C: geometric mean ratio of best loss, second controller over main controller\endcsname{1.64}
\expandafter\gdef\csname val@s19:main controller: trajectories with R 501 < R 1 of 36\endcsname{36}\expandafter\gdef\csname valraw@s19:main controller: trajectories with R 501 < R 1 of 36\endcsname{36}
\expandafter\gdef\csname val@s19:main controller: trajectories with R 501 < R 251 < R 1 of 36\endcsname{36}\expandafter\gdef\csname valraw@s19:main controller: trajectories with R 501 < R 251 < R 1 of 36\endcsname{36}
\expandafter\gdef\csname val@s19:main controller: trajectories with R 501 < R 251 < R 1 at the states of lowest adaptation loss of 36\endcsname{36}\expandafter\gdef\csname valraw@s19:main controller: trajectories with R 501 < R 251 < R 1 at the states of lowest adaptation loss of 36\endcsname{36}
\expandafter\gdef\csname val@s19:main controller: trajectories with held-out error after 500 updates below that of the initial network of 36\endcsname{36}\expandafter\gdef\csname valraw@s19:main controller: trajectories with held-out error after 500 updates below that of the initial network of 36\endcsname{36}
\expandafter\gdef\csname val@s19:main controller: median ratio of held-out error to adaptation loss after 500 updates\endcsname{1.01}\expandafter\gdef\csname valraw@s19:main controller: median ratio of held-out error to adaptation loss after 500 updates\endcsname{1.01}
\expandafter\gdef\csname val@s19:main controller, A: median R 501/R 1\endcsname{0.096}\expandafter\gdef\csname valraw@s19:main controller, A: median R 501/R 1\endcsname{0.096}
\expandafter\gdef\csname val@s19:main controller, B: median R 501/R 1\endcsname{0.701}\expandafter\gdef\csname valraw@s19:main controller, B: median R 501/R 1\endcsname{0.701}
\expandafter\gdef\csname val@s19:main controller, C: median R 501/R 1\endcsname{0.044}\expandafter\gdef\csname valraw@s19:main controller, C: median R 501/R 1\endcsname{0.044}
\expandafter\gdef\csname val@s19:second controller: trajectories with R 501 < R 1 of 36\endcsname{36}\expandafter\gdef\csname valraw@s19:second controller: trajectories with R 501 < R 1 of 36\endcsname{36}
\expandafter\gdef\csname val@s19:second controller: trajectories with R 501 < R 251 < R 1 of 36\endcsname{35}\expandafter\gdef\csname valraw@s19:second controller: trajectories with R 501 < R 251 < R 1 of 36\endcsname{35}
\expandafter\gdef\csname val@s19:second controller: trajectories with R 501 < R 251 < R 1 at the states of lowest adaptation loss of 36\endcsname{36}\expandafter\gdef\csname valraw@s19:second controller: trajectories with R 501 < R 251 < R 1 at the states of lowest adaptation loss of 36\endcsname{36}
\expandafter\gdef\csname val@s19:second controller: trajectories with held-out error after 500 updates below that of the initial network of 36\endcsname{36}\expandafter\gdef\csname valraw@s19:second controller: trajectories with held-out error after 500 updates below that of the initial network of 36\endcsname{36}
\expandafter\gdef\csname val@s19:second controller: median ratio of held-out error to adaptation loss after 500 updates\endcsname{0.97}\expandafter\gdef\csname valraw@s19:second controller: median ratio of held-out error to adaptation loss after 500 updates\endcsname{0.97}
\expandafter\gdef\csname val@s19:second controller, A: median R 501/R 1\endcsname{0.170}\expandafter\gdef\csname valraw@s19:second controller, A: median R 501/R 1\endcsname{0.170}
\expandafter\gdef\csname val@s19:second controller, B: median R 501/R 1\endcsname{0.719}\expandafter\gdef\csname valraw@s19:second controller, B: median R 501/R 1\endcsname{0.719}
\expandafter\gdef\csname val@s19:second controller, C: median R 501/R 1\endcsname{0.053}\expandafter\gdef\csname valraw@s19:second controller, C: median R 501/R 1\endcsname{0.053}
\expandafter\gdef\csname val@s19:main controller: starts at which the first proposal raises the loss of 36\endcsname{12}\expandafter\gdef\csname valraw@s19:main controller: starts at which the first proposal raises the loss of 36\endcsname{12}
\expandafter\gdef\csname val@s19:main controller: paired comparisons with derivative-free methods at Q=51 at these starts\endcsname{108}\expandafter\gdef\csname valraw@s19:main controller: paired comparisons with derivative-free methods at Q=51 at these starts\endcsname{108}
\expandafter\gdef\csname val@s19:main controller: paired comparisons with derivative-free methods at Q=51 won at these starts\endcsname{89}\expandafter\gdef\csname valraw@s19:main controller: paired comparisons with derivative-free methods at Q=51 won at these starts\endcsname{89}
\expandafter\gdef\csname val@s19:main controller: first update below the initial loss and below the loss with a zeroed output layer, median\endcsname{3.0}\expandafter\gdef\csname valraw@s19:main controller: first update below the initial loss and below the loss with a zeroed output layer, median\endcsname{3.0}
\expandafter\gdef\csname val@s19:second controller: starts at which the first proposal raises the loss of 36\endcsname{24}\expandafter\gdef\csname valraw@s19:second controller: starts at which the first proposal raises the loss of 36\endcsname{24}
\expandafter\gdef\csname val@s19:second controller: paired comparisons with derivative-free methods at Q=51 at these starts\endcsname{216}\expandafter\gdef\csname valraw@s19:second controller: paired comparisons with derivative-free methods at Q=51 at these starts\endcsname{216}
\expandafter\gdef\csname val@s19:second controller: paired comparisons with derivative-free methods at Q=51 won at these starts\endcsname{166}\expandafter\gdef\csname valraw@s19:second controller: paired comparisons with derivative-free methods at Q=51 won at these starts\endcsname{166}
\expandafter\gdef\csname val@s19:second controller: first update below the initial loss and below the loss with a zeroed output layer, median\endcsname{6.0}\expandafter\gdef\csname valraw@s19:second controller: first update below the initial loss and below the loss with a zeroed output layer, median\endcsname{6.0}
\expandafter\gdef\csname val@s19:second controller, Ledger: below BOBYQA started with the output layer zeroed after 50 evaluations of 18\endcsname{14}\expandafter\gdef\csname valraw@s19:second controller, Ledger: below BOBYQA started with the output layer zeroed after 50 evaluations of 18\endcsname{14}
\expandafter\gdef\csname val@s19:second controller, Ledger: below BOBYQA started with the output layer zeroed after 100 evaluations of 18\endcsname{8}\expandafter\gdef\csname valraw@s19:second controller, Ledger: below BOBYQA started with the output layer zeroed after 100 evaluations of 18\endcsname{8}
\expandafter\gdef\csname val@s19:second controller, Ledger+5: below BOBYQA started with the output layer zeroed after 50 evaluations of 18\endcsname{17}\expandafter\gdef\csname valraw@s19:second controller, Ledger+5: below BOBYQA started with the output layer zeroed after 50 evaluations of 18\endcsname{17}
\expandafter\gdef\csname val@s19:second controller, Ledger+5: below BOBYQA started with the output layer zeroed after 100 evaluations of 18\endcsname{11}\expandafter\gdef\csname valraw@s19:second controller, Ledger+5: below BOBYQA started with the output layer zeroed after 100 evaluations of 18\endcsname{11}
\expandafter\gdef\csname val@s19:main controller: step ratios in single-weight streaks that equal one\endcsname{24.5}\expandafter\gdef\csname valraw@s19:main controller: step ratios in single-weight streaks that equal one\endcsname{24.5}
\expandafter\gdef\csname val@s19:main controller: step ratios in single-weight streaks above one\endcsname{54.3}\expandafter\gdef\csname valraw@s19:main controller: step ratios in single-weight streaks above one\endcsname{54.3}
\expandafter\gdef\csname val@s19:second controller: step ratios in single-weight streaks that equal one\endcsname{81.5}\expandafter\gdef\csname valraw@s19:second controller: step ratios in single-weight streaks that equal one\endcsname{81.5}
\expandafter\gdef\csname val@s19:second controller: step ratios in single-weight streaks above one\endcsname{10.4}\expandafter\gdef\csname valraw@s19:second controller: step ratios in single-weight streaks above one\endcsname{10.4}
\expandafter\gdef\csname val@s19:second controller, reasoning off: trajectories with L 501 < L 251 < L 1 of 36\endcsname{34}\expandafter\gdef\csname valraw@s19:second controller, reasoning off: trajectories with L 501 < L 251 < L 1 of 36\endcsname{34}
\expandafter\gdef\csname val@s19:second controller, reasoning off: trajectories with L 501 < L 1 of 36\endcsname{35}\expandafter\gdef\csname valraw@s19:second controller, reasoning off: trajectories with L 501 < L 1 of 36\endcsname{35}
\expandafter\gdef\csname val@s19:second controller, reasoning off: updates that lower the loss\endcsname{55.9}\expandafter\gdef\csname valraw@s19:second controller, reasoning off: updates that lower the loss\endcsname{55.9}
\expandafter\gdef\csname val@s19:second controller, reasoning off: updates that set a record\endcsname{33.9}\expandafter\gdef\csname valraw@s19:second controller, reasoning off: updates that set a record\endcsname{33.9}
\expandafter\gdef\csname val@s19:second controller, reasoning off: single-coordinate updates\endcsname{70.4}\expandafter\gdef\csname valraw@s19:second controller, reasoning off: single-coordinate updates\endcsname{70.4}
\expandafter\gdef\csname val@s19:second controller, reasoning off: proposals identical to the current weights\endcsname{25.5}\expandafter\gdef\csname valraw@s19:second controller, reasoning off: proposals identical to the current weights\endcsname{25.5}
\expandafter\gdef\csname val@s19:second controller, reasoning off: proposals that revisit an earlier vector\endcsname{12.8}\expandafter\gdef\csname valraw@s19:second controller, reasoning off: proposals that revisit an earlier vector\endcsname{12.8}
\expandafter\gdef\csname val@s19:second controller, reasoning off: same-coordinate pairs after a rise\endcsname{1,526}\expandafter\gdef\csname valraw@s19:second controller, reasoning off: same-coordinate pairs after a rise\endcsname{1526}
\expandafter\gdef\csname val@s19:second controller, reasoning off: reversal after a rise\endcsname{76.1}\expandafter\gdef\csname valraw@s19:second controller, reasoning off: reversal after a rise\endcsname{76.1}
\expandafter\gdef\csname val@s19:second controller, reasoning off: same-coordinate pairs after a fall\endcsname{7,147}\expandafter\gdef\csname valraw@s19:second controller, reasoning off: same-coordinate pairs after a fall\endcsname{7147}
\expandafter\gdef\csname val@s19:second controller, reasoning off: reversal after a fall\endcsname{5.9}\expandafter\gdef\csname valraw@s19:second controller, reasoning off: reversal after a fall\endcsname{5.9}
\expandafter\gdef\csname val@s19:second controller, reasoning off: share of the improvement after update 50 in streaks of at least 3 on any fixed coordinate set\endcsname{49.0}\expandafter\gdef\csname valraw@s19:second controller, reasoning off: share of the improvement after update 50 in streaks of at least 3 on any fixed coordinate set\endcsname{49.0}
\expandafter\gdef\csname val@s19:second controller, reasoning off: median ratio of a step to the preceding step in single-weight streaks\endcsname{1.00}\expandafter\gdef\csname valraw@s19:second controller, reasoning off: median ratio of a step to the preceding step in single-weight streaks\endcsname{1.00}
\expandafter\gdef\csname val@s19:second controller: geometric mean ratio of best loss, reasoning off over reasoning on\endcsname{3.63}\expandafter\gdef\csname valraw@s19:second controller: geometric mean ratio of best loss, reasoning off over reasoning on\endcsname{3.63}
\expandafter\gdef\csname val@s19:second controller, off over on: ratio interval, lower\endcsname{2.79}\expandafter\gdef\csname valraw@s19:second controller, off over on: ratio interval, lower\endcsname{2.79}
\expandafter\gdef\csname val@s19:second controller, off over on: ratio interval, upper\endcsname{4.78}\expandafter\gdef\csname valraw@s19:second controller, off over on: ratio interval, upper\endcsname{4.78}
\expandafter\gdef\csname val@s19:second controller: starts at which reasoning off reaches the lower best loss of 36\endcsname{0}\expandafter\gdef\csname valraw@s19:second controller: starts at which reasoning off reaches the lower best loss of 36\endcsname{0}
\expandafter\gdef\csname val@s19:second controller, A: geometric mean ratio of best loss, reasoning off over reasoning on\endcsname{5.41}\expandafter\gdef\csname valraw@s19:second controller, A: geometric mean ratio of best loss, reasoning off over reasoning on\endcsname{5.41}
\expandafter\gdef\csname val@s19:second controller, B: geometric mean ratio of best loss, reasoning off over reasoning on\endcsname{1.19}\expandafter\gdef\csname valraw@s19:second controller, B: geometric mean ratio of best loss, reasoning off over reasoning on\endcsname{1.19}
\expandafter\gdef\csname val@s19:second controller, C: geometric mean ratio of best loss, reasoning off over reasoning on\endcsname{7.48}\expandafter\gdef\csname valraw@s19:second controller, C: geometric mean ratio of best loss, reasoning off over reasoning on\endcsname{7.48}
\expandafter\gdef\csname val@s19:second controller, full interface: trajectories with L 201 < L 101 < L 1 of 36\endcsname{36}\expandafter\gdef\csname valraw@s19:second controller, full interface: trajectories with L 201 < L 101 < L 1 of 36\endcsname{36}
\expandafter\gdef\csname val@s19:second controller, full interface: trajectories with L 201 < L 1 of 36\endcsname{36}\expandafter\gdef\csname valraw@s19:second controller, full interface: trajectories with L 201 < L 1 of 36\endcsname{36}
\expandafter\gdef\csname val@s19:second controller, full interface: updates that lower the loss\endcsname{66.6}\expandafter\gdef\csname valraw@s19:second controller, full interface: updates that lower the loss\endcsname{66.6}
\expandafter\gdef\csname val@s19:second controller, full interface: proposals identical to the current weights\endcsname{0.2}\expandafter\gdef\csname valraw@s19:second controller, full interface: proposals identical to the current weights\endcsname{0.2}
\expandafter\gdef\csname val@s19:second controller, full interface: reversal after a rise\endcsname{99.1}\expandafter\gdef\csname valraw@s19:second controller, full interface: reversal after a rise\endcsname{99.1}
\expandafter\gdef\csname val@s19:second controller, full interface: reversal after a fall\endcsname{1.8}\expandafter\gdef\csname valraw@s19:second controller, full interface: reversal after a fall\endcsname{1.8}
\expandafter\gdef\csname val@s19:second controller, full interface: median loss after the first proposal relative to L 1\endcsname{1.270}\expandafter\gdef\csname valraw@s19:second controller, full interface: median loss after the first proposal relative to L 1\endcsname{1.270}
\expandafter\gdef\csname val@s19:second controller, no structural description: trajectories with L 201 < L 101 < L 1 of 36\endcsname{36}\expandafter\gdef\csname valraw@s19:second controller, no structural description: trajectories with L 201 < L 101 < L 1 of 36\endcsname{36}
\expandafter\gdef\csname val@s19:second controller, no structural description: trajectories with L 201 < L 1 of 36\endcsname{36}\expandafter\gdef\csname valraw@s19:second controller, no structural description: trajectories with L 201 < L 1 of 36\endcsname{36}
\expandafter\gdef\csname val@s19:second controller, no structural description: updates that lower the loss\endcsname{71.6}\expandafter\gdef\csname valraw@s19:second controller, no structural description: updates that lower the loss\endcsname{71.6}
\expandafter\gdef\csname val@s19:second controller, no structural description: proposals identical to the current weights\endcsname{0.2}\expandafter\gdef\csname valraw@s19:second controller, no structural description: proposals identical to the current weights\endcsname{0.2}
\expandafter\gdef\csname val@s19:second controller, no structural description: reversal after a rise\endcsname{98.1}\expandafter\gdef\csname valraw@s19:second controller, no structural description: reversal after a rise\endcsname{98.1}
\expandafter\gdef\csname val@s19:second controller, no structural description: reversal after a fall\endcsname{1.4}\expandafter\gdef\csname valraw@s19:second controller, no structural description: reversal after a fall\endcsname{1.4}
\expandafter\gdef\csname val@s19:second controller, no structural description: median loss after the first proposal relative to L 1\endcsname{1.750}\expandafter\gdef\csname valraw@s19:second controller, no structural description: median loss after the first proposal relative to L 1\endcsname{1.750}
\expandafter\gdef\csname val@s19:second controller, no structural description: geometric mean ratio of best loss to the full interface\endcsname{1.16}\expandafter\gdef\csname valraw@s19:second controller, no structural description: geometric mean ratio of best loss to the full interface\endcsname{1.16}
\expandafter\gdef\csname val@s19:second controller, no structural description: ratio interval, lower\endcsname{0.92}\expandafter\gdef\csname valraw@s19:second controller, no structural description: ratio interval, lower\endcsname{0.92}
\expandafter\gdef\csname val@s19:second controller, no structural description: ratio interval, upper\endcsname{1.50}\expandafter\gdef\csname valraw@s19:second controller, no structural description: ratio interval, upper\endcsname{1.50}
\expandafter\gdef\csname val@s19:second controller, minimal prompt: trajectories with L 201 < L 101 < L 1 of 36\endcsname{36}\expandafter\gdef\csname valraw@s19:second controller, minimal prompt: trajectories with L 201 < L 101 < L 1 of 36\endcsname{36}
\expandafter\gdef\csname val@s19:second controller, minimal prompt: trajectories with L 201 < L 1 of 36\endcsname{36}\expandafter\gdef\csname valraw@s19:second controller, minimal prompt: trajectories with L 201 < L 1 of 36\endcsname{36}
\expandafter\gdef\csname val@s19:second controller, minimal prompt: updates that lower the loss\endcsname{81.0}\expandafter\gdef\csname valraw@s19:second controller, minimal prompt: updates that lower the loss\endcsname{81.0}
\expandafter\gdef\csname val@s19:second controller, minimal prompt: proposals identical to the current weights\endcsname{0.7}\expandafter\gdef\csname valraw@s19:second controller, minimal prompt: proposals identical to the current weights\endcsname{0.7}
\expandafter\gdef\csname val@s19:second controller, minimal prompt: reversal after a rise\endcsname{97.7}\expandafter\gdef\csname valraw@s19:second controller, minimal prompt: reversal after a rise\endcsname{97.7}
\expandafter\gdef\csname val@s19:second controller, minimal prompt: reversal after a fall\endcsname{1.7}\expandafter\gdef\csname valraw@s19:second controller, minimal prompt: reversal after a fall\endcsname{1.7}
\expandafter\gdef\csname val@s19:second controller, minimal prompt: median loss after the first proposal relative to L 1\endcsname{1.010}\expandafter\gdef\csname valraw@s19:second controller, minimal prompt: median loss after the first proposal relative to L 1\endcsname{1.010}
\expandafter\gdef\csname val@s19:second controller, minimal prompt: geometric mean ratio of best loss to the full interface\endcsname{1.48}\expandafter\gdef\csname valraw@s19:second controller, minimal prompt: geometric mean ratio of best loss to the full interface\endcsname{1.48}
\expandafter\gdef\csname val@s19:second controller, minimal prompt: ratio interval, lower\endcsname{1.24}\expandafter\gdef\csname valraw@s19:second controller, minimal prompt: ratio interval, lower\endcsname{1.24}
\expandafter\gdef\csname val@s19:second controller, minimal prompt: ratio interval, upper\endcsname{1.84}\expandafter\gdef\csname valraw@s19:second controller, minimal prompt: ratio interval, upper\endcsname{1.84}
\expandafter\gdef\csname val@s19:second controller, both removed: trajectories with L 201 < L 101 < L 1 of 36\endcsname{36}\expandafter\gdef\csname valraw@s19:second controller, both removed: trajectories with L 201 < L 101 < L 1 of 36\endcsname{36}
\expandafter\gdef\csname val@s19:second controller, both removed: trajectories with L 201 < L 1 of 36\endcsname{36}\expandafter\gdef\csname valraw@s19:second controller, both removed: trajectories with L 201 < L 1 of 36\endcsname{36}
\expandafter\gdef\csname val@s19:second controller, both removed: updates that lower the loss\endcsname{78.2}\expandafter\gdef\csname valraw@s19:second controller, both removed: updates that lower the loss\endcsname{78.2}
\expandafter\gdef\csname val@s19:second controller, both removed: proposals identical to the current weights\endcsname{2.3}\expandafter\gdef\csname valraw@s19:second controller, both removed: proposals identical to the current weights\endcsname{2.3}
\expandafter\gdef\csname val@s19:second controller, both removed: reversal after a rise\endcsname{98.7}\expandafter\gdef\csname valraw@s19:second controller, both removed: reversal after a rise\endcsname{98.7}
\expandafter\gdef\csname val@s19:second controller, both removed: reversal after a fall\endcsname{2.1}\expandafter\gdef\csname valraw@s19:second controller, both removed: reversal after a fall\endcsname{2.1}
\expandafter\gdef\csname val@s19:second controller, both removed: median loss after the first proposal relative to L 1\endcsname{1.005}\expandafter\gdef\csname valraw@s19:second controller, both removed: median loss after the first proposal relative to L 1\endcsname{1.005}
\expandafter\gdef\csname val@s19:second controller, both removed: geometric mean ratio of best loss to the full interface\endcsname{1.38}\expandafter\gdef\csname valraw@s19:second controller, both removed: geometric mean ratio of best loss to the full interface\endcsname{1.38}
\expandafter\gdef\csname val@s19:second controller, both removed: ratio interval, lower\endcsname{1.13}\expandafter\gdef\csname valraw@s19:second controller, both removed: ratio interval, lower\endcsname{1.13}
\expandafter\gdef\csname val@s19:second controller, both removed: ratio interval, upper\endcsname{1.66}\expandafter\gdef\csname valraw@s19:second controller, both removed: ratio interval, upper\endcsname{1.66}
\expandafter\gdef\csname val@s19:intervention, shown a rise: requests\endcsname{200}\expandafter\gdef\csname valraw@s19:intervention, shown a rise: requests\endcsname{200}
\expandafter\gdef\csname val@s19:intervention, shown a rise: valid replies\endcsname{196}\expandafter\gdef\csname valraw@s19:intervention, shown a rise: valid replies\endcsname{196}
\expandafter\gdef\csname val@s19:intervention, shown a rise: replies that change only the same coordinate\endcsname{49}\expandafter\gdef\csname valraw@s19:intervention, shown a rise: replies that change only the same coordinate\endcsname{49}
\expandafter\gdef\csname val@s19:intervention, shown a rise: reversals\endcsname{45}\expandafter\gdef\csname valraw@s19:intervention, shown a rise: reversals\endcsname{45}
\expandafter\gdef\csname val@s19:intervention, shown a rise: reversals among all requests\endcsname{22.5}\expandafter\gdef\csname valraw@s19:intervention, shown a rise: reversals among all requests\endcsname{22.5}
\expandafter\gdef\csname val@s19:intervention, shown a rise: reversals among same-coordinate replies\endcsname{91.8}\expandafter\gdef\csname valraw@s19:intervention, shown a rise: reversals among same-coordinate replies\endcsname{91.8}
\expandafter\gdef\csname val@s19:intervention, shown a rise, requests within 262,144 tokens\endcsname{96}\expandafter\gdef\csname valraw@s19:intervention, shown a rise, requests within 262,144 tokens\endcsname{96}
\expandafter\gdef\csname val@s19:intervention, shown a rise, requests within 262,144 tokens: reversals\endcsname{19.8}\expandafter\gdef\csname valraw@s19:intervention, shown a rise, requests within 262,144 tokens: reversals\endcsname{19.8}
\expandafter\gdef\csname val@s19:intervention, shown a rise, requests beyond 262,144 tokens\endcsname{104}\expandafter\gdef\csname valraw@s19:intervention, shown a rise, requests beyond 262,144 tokens\endcsname{104}
\expandafter\gdef\csname val@s19:intervention, shown a rise, requests beyond 262,144 tokens: reversals\endcsname{25.0}\expandafter\gdef\csname valraw@s19:intervention, shown a rise, requests beyond 262,144 tokens: reversals\endcsname{25.0}
\expandafter\gdef\csname val@s19:intervention, shown a fall: requests\endcsname{200}\expandafter\gdef\csname valraw@s19:intervention, shown a fall: requests\endcsname{200}
\expandafter\gdef\csname val@s19:intervention, shown a fall: valid replies\endcsname{194}\expandafter\gdef\csname valraw@s19:intervention, shown a fall: valid replies\endcsname{194}
\expandafter\gdef\csname val@s19:intervention, shown a fall: replies that change only the same coordinate\endcsname{98}\expandafter\gdef\csname valraw@s19:intervention, shown a fall: replies that change only the same coordinate\endcsname{98}
\expandafter\gdef\csname val@s19:intervention, shown a fall: reversals\endcsname{8}\expandafter\gdef\csname valraw@s19:intervention, shown a fall: reversals\endcsname{8}
\expandafter\gdef\csname val@s19:intervention, shown a fall: reversals among all requests\endcsname{4.0}\expandafter\gdef\csname valraw@s19:intervention, shown a fall: reversals among all requests\endcsname{4.0}
\expandafter\gdef\csname val@s19:intervention, shown a fall: reversals among same-coordinate replies\endcsname{8.2}\expandafter\gdef\csname valraw@s19:intervention, shown a fall: reversals among same-coordinate replies\endcsname{8.2}
\expandafter\gdef\csname val@s19:intervention, shown a fall, requests within 262,144 tokens\endcsname{96}\expandafter\gdef\csname valraw@s19:intervention, shown a fall, requests within 262,144 tokens\endcsname{96}
\expandafter\gdef\csname val@s19:intervention, shown a fall, requests within 262,144 tokens: reversals\endcsname{2.1}\expandafter\gdef\csname valraw@s19:intervention, shown a fall, requests within 262,144 tokens: reversals\endcsname{2.1}
\expandafter\gdef\csname val@s19:intervention, shown a fall, requests beyond 262,144 tokens\endcsname{104}\expandafter\gdef\csname valraw@s19:intervention, shown a fall, requests beyond 262,144 tokens\endcsname{104}
\expandafter\gdef\csname val@s19:intervention, shown a fall, requests beyond 262,144 tokens: reversals\endcsname{5.8}\expandafter\gdef\csname valraw@s19:intervention, shown a fall, requests beyond 262,144 tokens: reversals\endcsname{5.8}
\expandafter\gdef\csname val@s19:intervention: states that reverse only when shown a rise\endcsname{41}\expandafter\gdef\csname valraw@s19:intervention: states that reverse only when shown a rise\endcsname{41}
\expandafter\gdef\csname val@s19:intervention: states that reverse only when shown a fall\endcsname{4}\expandafter\gdef\csname valraw@s19:intervention: states that reverse only when shown a fall\endcsname{4}
\expandafter\gdef\csname val@s19:intervention: states that reverse under both shown values\endcsname{4}\expandafter\gdef\csname valraw@s19:intervention: states that reverse under both shown values\endcsname{4}
\expandafter\gdef\csname val@s19:intervention: pooled difference in reversal rate, shown rise minus shown fall points\endcsname{18.5}\expandafter\gdef\csname valraw@s19:intervention: pooled difference in reversal rate, shown rise minus shown fall points\endcsname{18.5}
\expandafter\gdef\csname val@s19:intervention: difference in reversal rate, mean over the six initializations points\endcsname{18.5}\expandafter\gdef\csname valraw@s19:intervention: difference in reversal rate, mean over the six initializations points\endcsname{18.5}
\expandafter\gdef\csname val@s19:intervention: interval of the difference, lower points\endcsname{14.1}\expandafter\gdef\csname valraw@s19:intervention: interval of the difference, lower points\endcsname{14.1}
\expandafter\gdef\csname val@s19:intervention: interval of the difference, upper points\endcsname{21.9}\expandafter\gdef\csname valraw@s19:intervention: interval of the difference, upper points\endcsname{21.9}
\expandafter\gdef\csname val@s19:intervention: smallest per-initialization difference points\endcsname{8.8}\expandafter\gdef\csname valraw@s19:intervention: smallest per-initialization difference points\endcsname{8.8}
\expandafter\gdef\csname val@s19:intervention: invalid replies of 400\endcsname{10}\expandafter\gdef\csname valraw@s19:intervention: invalid replies of 400\endcsname{10}
\expandafter\gdef\csname val@s19:intervention, shown a rise: reversals among valid replies\endcsname{23.0}\expandafter\gdef\csname valraw@s19:intervention, shown a rise: reversals among valid replies\endcsname{23.0}
\expandafter\gdef\csname val@s19:intervention, shown a rise: replies that move the coordinate of the preceding step\endcsname{173}\expandafter\gdef\csname valraw@s19:intervention, shown a rise: replies that move the coordinate of the preceding step\endcsname{173}
\expandafter\gdef\csname val@s19:intervention, shown a rise: replies that move it against the preceding step\endcsname{161}\expandafter\gdef\csname valraw@s19:intervention, shown a rise: replies that move it against the preceding step\endcsname{161}
\expandafter\gdef\csname val@s19:intervention, shown a rise: replies that move it against the preceding step, among all requests\endcsname{80.5}\expandafter\gdef\csname valraw@s19:intervention, shown a rise: replies that move it against the preceding step, among all requests\endcsname{80.5}
\expandafter\gdef\csname val@s19:intervention, shown a rise: mean number of coordinates changed by a valid reply\endcsname{1.76}\expandafter\gdef\csname valraw@s19:intervention, shown a rise: mean number of coordinates changed by a valid reply\endcsname{1.76}
\expandafter\gdef\csname val@s19:intervention, shown a fall: reversals among valid replies\endcsname{4.1}\expandafter\gdef\csname valraw@s19:intervention, shown a fall: reversals among valid replies\endcsname{4.1}
\expandafter\gdef\csname val@s19:intervention, shown a fall: replies that move the coordinate of the preceding step\endcsname{132}\expandafter\gdef\csname valraw@s19:intervention, shown a fall: replies that move the coordinate of the preceding step\endcsname{132}
\expandafter\gdef\csname val@s19:intervention, shown a fall: replies that move it against the preceding step\endcsname{34}\expandafter\gdef\csname valraw@s19:intervention, shown a fall: replies that move it against the preceding step\endcsname{34}
\expandafter\gdef\csname val@s19:intervention, shown a fall: replies that move it against the preceding step, among all requests\endcsname{17.0}\expandafter\gdef\csname valraw@s19:intervention, shown a fall: replies that move it against the preceding step, among all requests\endcsname{17.0}
\expandafter\gdef\csname val@s19:intervention, shown a fall: mean number of coordinates changed by a valid reply\endcsname{1.29}\expandafter\gdef\csname valraw@s19:intervention, shown a fall: mean number of coordinates changed by a valid reply\endcsname{1.29}
\expandafter\gdef\csname val@s19:intervention, wider count: difference in rate, shown rise minus shown fall, mean over the six initializations points\endcsname{63.7}\expandafter\gdef\csname valraw@s19:intervention, wider count: difference in rate, shown rise minus shown fall, mean over the six initializations points\endcsname{63.7}
\expandafter\gdef\csname val@s19:intervention, wider count: interval of the difference, lower points\endcsname{50.2}\expandafter\gdef\csname valraw@s19:intervention, wider count: interval of the difference, lower points\endcsname{50.2}
\expandafter\gdef\csname val@s19:intervention, wider count: interval of the difference, upper points\endcsname{75.3}\expandafter\gdef\csname valraw@s19:intervention, wider count: interval of the difference, upper points\endcsname{75.3}
\expandafter\gdef\csname val@s19:intervention: requests longer than 262,144 tokens of 400\endcsname{208}\expandafter\gdef\csname valraw@s19:intervention: requests longer than 262,144 tokens of 400\endcsname{208}
\expandafter\gdef\csname val@s19:intervention: longest request, thousands of tokens\endcsname{636}\expandafter\gdef\csname valraw@s19:intervention: longest request, thousands of tokens\endcsname{636}
\expandafter\gdef\csname val@s19:replies of the second controller in the windows\endcsname{62,678}\expandafter\gdef\csname valraw@s19:replies of the second controller in the windows\endcsname{62678}
\expandafter\gdef\csname val@s19:valid updates of the second controller in the windows\endcsname{57,600}\expandafter\gdef\csname valraw@s19:valid updates of the second controller in the windows\endcsname{57600}
\expandafter\gdef\csname val@s19:second controller, reasoning on: valid updates\endcsname{18,000}\expandafter\gdef\csname valraw@s19:second controller, reasoning on: valid updates\endcsname{18000}
\expandafter\gdef\csname val@s19:second controller, reasoning on: replies\endcsname{20,434}\expandafter\gdef\csname valraw@s19:second controller, reasoning on: replies\endcsname{20434}
\expandafter\gdef\csname val@s19:second controller, reasoning on: invalid replies\endcsname{11.9}\expandafter\gdef\csname valraw@s19:second controller, reasoning on: invalid replies\endcsname{11.9}
\expandafter\gdef\csname val@s19:second controller, reasoning on: invalid replies that are malformed JSON\endcsname{86}\expandafter\gdef\csname valraw@s19:second controller, reasoning on: invalid replies that are malformed JSON\endcsname{86}
\expandafter\gdef\csname val@s19:second controller, reasoning on: input tokens per valid update, thousands\endcsname{115}\expandafter\gdef\csname valraw@s19:second controller, reasoning on: input tokens per valid update, thousands\endcsname{115}
\expandafter\gdef\csname val@s19:second controller, reasoning on: output tokens per valid update\endcsname{5,359}\expandafter\gdef\csname valraw@s19:second controller, reasoning on: output tokens per valid update\endcsname{5359}
\expandafter\gdef\csname val@s19:second controller, reasoning on: longest request, thousands of tokens\endcsname{264}\expandafter\gdef\csname valraw@s19:second controller, reasoning on: longest request, thousands of tokens\endcsname{264}
\expandafter\gdef\csname val@s19:second controller, reasoning off: valid updates\endcsname{18,000}\expandafter\gdef\csname valraw@s19:second controller, reasoning off: valid updates\endcsname{18000}
\expandafter\gdef\csname val@s19:second controller, reasoning off: replies\endcsname{19,350}\expandafter\gdef\csname valraw@s19:second controller, reasoning off: replies\endcsname{19350}
\expandafter\gdef\csname val@s19:second controller, reasoning off: invalid replies\endcsname{7.0}\expandafter\gdef\csname valraw@s19:second controller, reasoning off: invalid replies\endcsname{7.0}
\expandafter\gdef\csname val@s19:second controller, reasoning off: invalid replies that are malformed JSON\endcsname{98}\expandafter\gdef\csname valraw@s19:second controller, reasoning off: invalid replies that are malformed JSON\endcsname{98}
\expandafter\gdef\csname val@s19:second controller, reasoning off: input tokens per valid update, thousands\endcsname{108}\expandafter\gdef\csname valraw@s19:second controller, reasoning off: input tokens per valid update, thousands\endcsname{108}
\expandafter\gdef\csname val@s19:second controller, reasoning off: output tokens per valid update\endcsname{464}\expandafter\gdef\csname valraw@s19:second controller, reasoning off: output tokens per valid update\endcsname{464}
\expandafter\gdef\csname val@s19:second controller, reasoning off: longest request, thousands of tokens\endcsname{257}\expandafter\gdef\csname valraw@s19:second controller, reasoning off: longest request, thousands of tokens\endcsname{257}
\expandafter\gdef\csname val@s19:second controller, no structural description: valid updates\endcsname{7,200}\expandafter\gdef\csname valraw@s19:second controller, no structural description: valid updates\endcsname{7200}
\expandafter\gdef\csname val@s19:second controller, no structural description: replies\endcsname{7,814}\expandafter\gdef\csname valraw@s19:second controller, no structural description: replies\endcsname{7814}
\expandafter\gdef\csname val@s19:second controller, no structural description: invalid replies\endcsname{7.9}\expandafter\gdef\csname valraw@s19:second controller, no structural description: invalid replies\endcsname{7.9}
\expandafter\gdef\csname val@s19:second controller, no structural description: invalid replies that are malformed JSON\endcsname{98}\expandafter\gdef\csname valraw@s19:second controller, no structural description: invalid replies that are malformed JSON\endcsname{98}
\expandafter\gdef\csname val@s19:second controller, no structural description: input tokens per valid update, thousands\endcsname{46}\expandafter\gdef\csname valraw@s19:second controller, no structural description: input tokens per valid update, thousands\endcsname{46}
\expandafter\gdef\csname val@s19:second controller, no structural description: output tokens per valid update\endcsname{3,911}\expandafter\gdef\csname valraw@s19:second controller, no structural description: output tokens per valid update\endcsname{3911}
\expandafter\gdef\csname val@s19:second controller, no structural description: longest request, thousands of tokens\endcsname{107}\expandafter\gdef\csname valraw@s19:second controller, no structural description: longest request, thousands of tokens\endcsname{107}
\expandafter\gdef\csname val@s19:second controller, minimal prompt: valid updates\endcsname{7,200}\expandafter\gdef\csname valraw@s19:second controller, minimal prompt: valid updates\endcsname{7200}
\expandafter\gdef\csname val@s19:second controller, minimal prompt: replies\endcsname{7,658}\expandafter\gdef\csname valraw@s19:second controller, minimal prompt: replies\endcsname{7658}
\expandafter\gdef\csname val@s19:second controller, minimal prompt: invalid replies\endcsname{6.0}\expandafter\gdef\csname valraw@s19:second controller, minimal prompt: invalid replies\endcsname{6.0}
\expandafter\gdef\csname val@s19:second controller, minimal prompt: invalid replies that are malformed JSON\endcsname{87}\expandafter\gdef\csname valraw@s19:second controller, minimal prompt: invalid replies that are malformed JSON\endcsname{87}
\expandafter\gdef\csname val@s19:second controller, minimal prompt: input tokens per valid update, thousands\endcsname{42}\expandafter\gdef\csname valraw@s19:second controller, minimal prompt: input tokens per valid update, thousands\endcsname{42}
\expandafter\gdef\csname val@s19:second controller, minimal prompt: output tokens per valid update\endcsname{6,771}\expandafter\gdef\csname valraw@s19:second controller, minimal prompt: output tokens per valid update\endcsname{6771}
\expandafter\gdef\csname val@s19:second controller, minimal prompt: longest request, thousands of tokens\endcsname{109}\expandafter\gdef\csname valraw@s19:second controller, minimal prompt: longest request, thousands of tokens\endcsname{109}
\expandafter\gdef\csname val@s19:second controller, both removed: valid updates\endcsname{7,200}\expandafter\gdef\csname valraw@s19:second controller, both removed: valid updates\endcsname{7200}
\expandafter\gdef\csname val@s19:second controller, both removed: replies\endcsname{7,422}\expandafter\gdef\csname valraw@s19:second controller, both removed: replies\endcsname{7422}
\expandafter\gdef\csname val@s19:second controller, both removed: invalid replies\endcsname{3.0}\expandafter\gdef\csname valraw@s19:second controller, both removed: invalid replies\endcsname{3.0}
\expandafter\gdef\csname val@s19:second controller, both removed: invalid replies that are malformed JSON\endcsname{78}\expandafter\gdef\csname valraw@s19:second controller, both removed: invalid replies that are malformed JSON\endcsname{78}
\expandafter\gdef\csname val@s19:second controller, both removed: input tokens per valid update, thousands\endcsname{40}\expandafter\gdef\csname valraw@s19:second controller, both removed: input tokens per valid update, thousands\endcsname{40}
\expandafter\gdef\csname val@s19:second controller, both removed: output tokens per valid update\endcsname{4,961}\expandafter\gdef\csname valraw@s19:second controller, both removed: output tokens per valid update\endcsname{4961}
\expandafter\gdef\csname val@s19:second controller, both removed: longest request, thousands of tokens\endcsname{118}\expandafter\gdef\csname valraw@s19:second controller, both removed: longest request, thousands of tokens\endcsname{118}
\expandafter\gdef\csname val@s19:second controller, reasoning on: requests longer than 262,144 tokens\endcsname{4}\expandafter\gdef\csname valraw@s19:second controller, reasoning on: requests longer than 262,144 tokens\endcsname{4}
\expandafter\gdef\csname val@s19:second controller, reasoning on, Ledger: invalid replies\endcsname{20.3}\expandafter\gdef\csname valraw@s19:second controller, reasoning on, Ledger: invalid replies\endcsname{20.3}
\expandafter\gdef\csname val@s19:second controller, reasoning on, Ledger+5: invalid replies\endcsname{1.5}\expandafter\gdef\csname valraw@s19:second controller, reasoning on, Ledger+5: invalid replies\endcsname{1.5}
\expandafter\gdef\csname val@s19:second controller, reasoning on: invalid replies after an update that raised the loss\endcsname{11.8}\expandafter\gdef\csname valraw@s19:second controller, reasoning on: invalid replies after an update that raised the loss\endcsname{11.8}
\expandafter\gdef\csname val@s19:second controller, reasoning on: invalid replies after an update that lowered the loss\endcsname{12.0}\expandafter\gdef\csname valraw@s19:second controller, reasoning on: invalid replies after an update that lowered the loss\endcsname{12.0}
\expandafter\gdef\csname val@s19:second controller, reasoning on: valid updates directly after an invalid reply\endcsname{1,690}\expandafter\gdef\csname valraw@s19:second controller, reasoning on: valid updates directly after an invalid reply\endcsname{1690}
\expandafter\gdef\csname val@s19:second controller, reasoning on: valid updates directly after an invalid reply that lower the loss\endcsname{63.0}\expandafter\gdef\csname valraw@s19:second controller, reasoning on: valid updates directly after an invalid reply that lower the loss\endcsname{63.0}
\expandafter\gdef\csname val@s19:second controller, reasoning on: other valid updates that lower the loss\endcsname{64.4}\expandafter\gdef\csname valraw@s19:second controller, reasoning on: other valid updates that lower the loss\endcsname{64.4}
\expandafter\gdef\csname val@s19:second controller, Ledger, after 50 replies: paired comparisons with derivative-free methods won of 162\endcsname{117}\expandafter\gdef\csname valraw@s19:second controller, Ledger, after 50 replies: paired comparisons with derivative-free methods won of 162\endcsname{117}
\expandafter\gdef\csname val@s19:second controller, Ledger+5, after 50 replies: paired comparisons with derivative-free methods won of 162\endcsname{136}\expandafter\gdef\csname valraw@s19:second controller, Ledger+5, after 50 replies: paired comparisons with derivative-free methods won of 162\endcsname{136}
\expandafter\gdef\csname val@s19:second controller, Ledger, after 500 replies: paired comparisons with derivative-free methods won of 162\endcsname{64}\expandafter\gdef\csname valraw@s19:second controller, Ledger, after 500 replies: paired comparisons with derivative-free methods won of 162\endcsname{64}
\expandafter\gdef\csname val@s19:second controller, Ledger+5, after 500 replies: paired comparisons with derivative-free methods won of 162\endcsname{73}\expandafter\gdef\csname valraw@s19:second controller, Ledger+5, after 500 replies: paired comparisons with derivative-free methods won of 162\endcsname{73}
\expandafter\gdef\csname val@s19:geometric mean ratio of best loss after 500 replies, second controller over main controller\endcsname{1.46}\expandafter\gdef\csname valraw@s19:geometric mean ratio of best loss after 500 replies, second controller over main controller\endcsname{1.46}
\expandafter\gdef\csname val@s19:second controller, reasoning on: replies used for 500 valid updates, median\endcsname{544}\expandafter\gdef\csname valraw@s19:second controller, reasoning on: replies used for 500 valid updates, median\endcsname{544}
\expandafter\gdef\csname val@s19:second controller, reasoning on: replies used for 500 valid updates, largest\endcsname{695}\expandafter\gdef\csname valraw@s19:second controller, reasoning on: replies used for 500 valid updates, largest\endcsname{695}
\expandafter\gdef\csname val@s19:main controller: valid updates in the windows of 500\endcsname{18,000}\expandafter\gdef\csname valraw@s19:main controller: valid updates in the windows of 500\endcsname{18000}
\expandafter\gdef\csname val@s19:main controller: replies in the windows of 500 valid updates\endcsname{18,061}\expandafter\gdef\csname valraw@s19:main controller: replies in the windows of 500 valid updates\endcsname{18061}
\expandafter\gdef\csname val@s19:main controller: invalid replies in the windows of 500 valid updates\endcsname{0.3}\expandafter\gdef\csname valraw@s19:main controller: invalid replies in the windows of 500 valid updates\endcsname{0.3}
\expandafter\gdef\csname val@s19:B/231/Ledger+5 reply 427: factor of the loss increase\endcsname{19}\expandafter\gdef\csname valraw@s19:B/231/Ledger+5 reply 427: factor of the loss increase\endcsname{19}
\expandafter\gdef\csname val@s19:B/231/Ledger+5 reply 427: weights changed\endcsname{20}\expandafter\gdef\csname valraw@s19:B/231/Ledger+5 reply 427: weights changed\endcsname{20}
\expandafter\gdef\csname val@s19:second controller, reasoning on: first reply with the history before the current point, earliest\endcsname{24}\expandafter\gdef\csname valraw@s19:second controller, reasoning on: first reply with the history before the current point, earliest\endcsname{24}
\expandafter\gdef\csname val@s19:second controller, reasoning on: first reply with the history before the current point, latest\endcsname{59}\expandafter\gdef\csname valraw@s19:second controller, reasoning on: first reply with the history before the current point, latest\endcsname{59}
\expandafter\gdef\csname val@s19:second controller: updates produced by requests in the original order\endcsname{1,282}\expandafter\gdef\csname valraw@s19:second controller: updates produced by requests in the original order\endcsname{1282}
\expandafter\gdef\csname val@s19:second controller, opening updates in the original order: rises\endcsname{407}\expandafter\gdef\csname valraw@s19:second controller, opening updates in the original order: rises\endcsname{407}
\expandafter\gdef\csname val@s19:second controller, opening updates in the original order: exact returns after a rise\endcsname{3}\expandafter\gdef\csname valraw@s19:second controller, opening updates in the original order: exact returns after a rise\endcsname{3}
\expandafter\gdef\csname val@s19:second controller, opening updates in the original order: exact return after a rise\endcsname{0.7}\expandafter\gdef\csname valraw@s19:second controller, opening updates in the original order: exact return after a rise\endcsname{0.7}
\expandafter\gdef\csname val@s19:main controller, opening updates in the original order: rises\endcsname{329}\expandafter\gdef\csname valraw@s19:main controller, opening updates in the original order: rises\endcsname{329}
\expandafter\gdef\csname val@s19:main controller, opening updates in the original order: exact returns after a rise\endcsname{13}\expandafter\gdef\csname valraw@s19:main controller, opening updates in the original order: exact returns after a rise\endcsname{13}
\expandafter\gdef\csname val@s19:main controller, opening updates in the original order: exact return after a rise\endcsname{4.0}\expandafter\gdef\csname valraw@s19:main controller, opening updates in the original order: exact return after a rise\endcsname{4.0}
\expandafter\gdef\csname val@s19:second controller, reasoning on: updates that change the weights\endcsname{17,963}\expandafter\gdef\csname valraw@s19:second controller, reasoning on: updates that change the weights\endcsname{17963}
\expandafter\gdef\csname val@s19:second controller, reasoning on: weight-changing updates that lower the loss\endcsname{64.4}\expandafter\gdef\csname valraw@s19:second controller, reasoning on: weight-changing updates that lower the loss\endcsname{64.4}
\expandafter\gdef\csname val@s19:second controller, reasoning on: weight-changing updates that raise the loss\endcsname{33.7}\expandafter\gdef\csname valraw@s19:second controller, reasoning on: weight-changing updates that raise the loss\endcsname{33.7}
\expandafter\gdef\csname val@s19:second controller, reasoning on: median length of a weight-changing update\endcsname{0.070}\expandafter\gdef\csname valraw@s19:second controller, reasoning on: median length of a weight-changing update\endcsname{0.070}
\expandafter\gdef\csname val@s19:second controller, reasoning on: weight-changing updates that change the output layer only\endcsname{61.9}\expandafter\gdef\csname valraw@s19:second controller, reasoning on: weight-changing updates that change the output layer only\endcsname{61.9}
\expandafter\gdef\csname val@s19:second controller, reasoning on: median relative gain of a loss-lowering update\endcsname{0.19}\expandafter\gdef\csname valraw@s19:second controller, reasoning on: median relative gain of a loss-lowering update\endcsname{0.19}
\expandafter\gdef\csname val@s19:second controller, reasoning on: improvement after update 50, share of the initial loss\endcsname{21.5}\expandafter\gdef\csname valraw@s19:second controller, reasoning on: improvement after update 50, share of the initial loss\endcsname{21.5}
\expandafter\gdef\csname val@s19:second controller, reasoning on: improvement after update 50 from updates that change the hidden layer, share of the initial loss\endcsname{6.6}\expandafter\gdef\csname valraw@s19:second controller, reasoning on: improvement after update 50 from updates that change the hidden layer, share of the initial loss\endcsname{6.6}
\expandafter\gdef\csname val@s19:second controller, reasoning off: updates that change the weights\endcsname{13,414}\expandafter\gdef\csname valraw@s19:second controller, reasoning off: updates that change the weights\endcsname{13414}
\expandafter\gdef\csname val@s19:second controller, reasoning off: weight-changing updates that lower the loss\endcsname{75.0}\expandafter\gdef\csname valraw@s19:second controller, reasoning off: weight-changing updates that lower the loss\endcsname{75.0}
\expandafter\gdef\csname val@s19:second controller, reasoning off: weight-changing updates that raise the loss\endcsname{19.2}\expandafter\gdef\csname valraw@s19:second controller, reasoning off: weight-changing updates that raise the loss\endcsname{19.2}
\expandafter\gdef\csname val@s19:second controller, reasoning off: median length of a weight-changing update\endcsname{0.001}\expandafter\gdef\csname valraw@s19:second controller, reasoning off: median length of a weight-changing update\endcsname{0.001}
\expandafter\gdef\csname val@s19:second controller, reasoning off: weight-changing updates that change the output layer only\endcsname{89.6}\expandafter\gdef\csname valraw@s19:second controller, reasoning off: weight-changing updates that change the output layer only\endcsname{89.6}
\expandafter\gdef\csname val@s19:second controller, reasoning off: median relative gain of a loss-lowering update\endcsname{0.01}\expandafter\gdef\csname valraw@s19:second controller, reasoning off: median relative gain of a loss-lowering update\endcsname{0.01}
\expandafter\gdef\csname val@s19:second controller, reasoning off: improvement after update 50, share of the initial loss\endcsname{9.9}\expandafter\gdef\csname valraw@s19:second controller, reasoning off: improvement after update 50, share of the initial loss\endcsname{9.9}
\expandafter\gdef\csname val@s19:second controller, reasoning off: improvement after update 50 from updates that change the hidden layer, share of the initial loss\endcsname{1.9}\expandafter\gdef\csname valraw@s19:second controller, reasoning off: improvement after update 50 from updates that change the hidden layer, share of the initial loss\endcsname{1.9}
\expandafter\gdef\csname val@s19:second controller, full interface: updates that change the weights\endcsname{7,188}\expandafter\gdef\csname valraw@s19:second controller, full interface: updates that change the weights\endcsname{7188}
\expandafter\gdef\csname val@s19:second controller, full interface: weight-changing updates that lower the loss\endcsname{66.7}\expandafter\gdef\csname valraw@s19:second controller, full interface: weight-changing updates that lower the loss\endcsname{66.7}
\expandafter\gdef\csname val@s19:second controller, full interface: weight-changing updates that raise the loss\endcsname{31.5}\expandafter\gdef\csname valraw@s19:second controller, full interface: weight-changing updates that raise the loss\endcsname{31.5}
\expandafter\gdef\csname val@s19:second controller, full interface: median length of a weight-changing update\endcsname{0.100}\expandafter\gdef\csname valraw@s19:second controller, full interface: median length of a weight-changing update\endcsname{0.100}
\expandafter\gdef\csname val@s19:second controller, full interface: weight-changing updates that change the output layer only\endcsname{62.7}\expandafter\gdef\csname valraw@s19:second controller, full interface: weight-changing updates that change the output layer only\endcsname{62.7}
\expandafter\gdef\csname val@s19:second controller, full interface: median relative gain of a loss-lowering update\endcsname{0.36}\expandafter\gdef\csname valraw@s19:second controller, full interface: median relative gain of a loss-lowering update\endcsname{0.36}
\expandafter\gdef\csname val@s19:second controller, full interface: improvement after update 50, share of the initial loss\endcsname{13.4}\expandafter\gdef\csname valraw@s19:second controller, full interface: improvement after update 50, share of the initial loss\endcsname{13.4}
\expandafter\gdef\csname val@s19:second controller, full interface: improvement after update 50 from updates that change the hidden layer, share of the initial loss\endcsname{4.4}\expandafter\gdef\csname valraw@s19:second controller, full interface: improvement after update 50 from updates that change the hidden layer, share of the initial loss\endcsname{4.4}
\expandafter\gdef\csname val@s19:second controller, no structural description: updates that change the weights\endcsname{7,187}\expandafter\gdef\csname valraw@s19:second controller, no structural description: updates that change the weights\endcsname{7187}
\expandafter\gdef\csname val@s19:second controller, no structural description: weight-changing updates that lower the loss\endcsname{71.7}\expandafter\gdef\csname valraw@s19:second controller, no structural description: weight-changing updates that lower the loss\endcsname{71.7}
\expandafter\gdef\csname val@s19:second controller, no structural description: weight-changing updates that raise the loss\endcsname{27.3}\expandafter\gdef\csname valraw@s19:second controller, no structural description: weight-changing updates that raise the loss\endcsname{27.3}
\expandafter\gdef\csname val@s19:second controller, no structural description: median length of a weight-changing update\endcsname{0.071}\expandafter\gdef\csname valraw@s19:second controller, no structural description: median length of a weight-changing update\endcsname{0.071}
\expandafter\gdef\csname val@s19:second controller, no structural description: weight-changing updates that change the output layer only\endcsname{69.8}\expandafter\gdef\csname valraw@s19:second controller, no structural description: weight-changing updates that change the output layer only\endcsname{69.8}
\expandafter\gdef\csname val@s19:second controller, no structural description: median relative gain of a loss-lowering update\endcsname{0.23}\expandafter\gdef\csname valraw@s19:second controller, no structural description: median relative gain of a loss-lowering update\endcsname{0.23}
\expandafter\gdef\csname val@s19:second controller, no structural description: improvement after update 50, share of the initial loss\endcsname{12.3}\expandafter\gdef\csname valraw@s19:second controller, no structural description: improvement after update 50, share of the initial loss\endcsname{12.3}
\expandafter\gdef\csname val@s19:second controller, no structural description: improvement after update 50 from updates that change the hidden layer, share of the initial loss\endcsname{2.8}\expandafter\gdef\csname valraw@s19:second controller, no structural description: improvement after update 50 from updates that change the hidden layer, share of the initial loss\endcsname{2.8}
\expandafter\gdef\csname val@s19:second controller, minimal prompt: updates that change the weights\endcsname{7,153}\expandafter\gdef\csname valraw@s19:second controller, minimal prompt: updates that change the weights\endcsname{7153}
\expandafter\gdef\csname val@s19:second controller, minimal prompt: weight-changing updates that lower the loss\endcsname{81.5}\expandafter\gdef\csname valraw@s19:second controller, minimal prompt: weight-changing updates that lower the loss\endcsname{81.5}
\expandafter\gdef\csname val@s19:second controller, minimal prompt: weight-changing updates that raise the loss\endcsname{16.8}\expandafter\gdef\csname valraw@s19:second controller, minimal prompt: weight-changing updates that raise the loss\endcsname{16.8}
\expandafter\gdef\csname val@s19:second controller, minimal prompt: median length of a weight-changing update\endcsname{0.010}\expandafter\gdef\csname valraw@s19:second controller, minimal prompt: median length of a weight-changing update\endcsname{0.010}
\expandafter\gdef\csname val@s19:second controller, minimal prompt: weight-changing updates that change the output layer only\endcsname{79.8}\expandafter\gdef\csname valraw@s19:second controller, minimal prompt: weight-changing updates that change the output layer only\endcsname{79.8}
\expandafter\gdef\csname val@s19:second controller, minimal prompt: median relative gain of a loss-lowering update\endcsname{0.05}\expandafter\gdef\csname valraw@s19:second controller, minimal prompt: median relative gain of a loss-lowering update\endcsname{0.05}
\expandafter\gdef\csname val@s19:second controller, minimal prompt: improvement after update 50, share of the initial loss\endcsname{10.2}\expandafter\gdef\csname valraw@s19:second controller, minimal prompt: improvement after update 50, share of the initial loss\endcsname{10.2}
\expandafter\gdef\csname val@s19:second controller, minimal prompt: improvement after update 50 from updates that change the hidden layer, share of the initial loss\endcsname{1.5}\expandafter\gdef\csname valraw@s19:second controller, minimal prompt: improvement after update 50 from updates that change the hidden layer, share of the initial loss\endcsname{1.5}
\expandafter\gdef\csname val@s19:second controller, both removed: updates that change the weights\endcsname{7,031}\expandafter\gdef\csname valraw@s19:second controller, both removed: updates that change the weights\endcsname{7031}
\expandafter\gdef\csname val@s19:second controller, both removed: weight-changing updates that lower the loss\endcsname{80.1}\expandafter\gdef\csname valraw@s19:second controller, both removed: weight-changing updates that lower the loss\endcsname{80.1}
\expandafter\gdef\csname val@s19:second controller, both removed: weight-changing updates that raise the loss\endcsname{17.8}\expandafter\gdef\csname valraw@s19:second controller, both removed: weight-changing updates that raise the loss\endcsname{17.8}
\expandafter\gdef\csname val@s19:second controller, both removed: median length of a weight-changing update\endcsname{0.010}\expandafter\gdef\csname valraw@s19:second controller, both removed: median length of a weight-changing update\endcsname{0.010}
\expandafter\gdef\csname val@s19:second controller, both removed: weight-changing updates that change the output layer only\endcsname{80.9}\expandafter\gdef\csname valraw@s19:second controller, both removed: weight-changing updates that change the output layer only\endcsname{80.9}
\expandafter\gdef\csname val@s19:second controller, both removed: median relative gain of a loss-lowering update\endcsname{0.04}\expandafter\gdef\csname valraw@s19:second controller, both removed: median relative gain of a loss-lowering update\endcsname{0.04}
\expandafter\gdef\csname val@s19:second controller, both removed: improvement after update 50, share of the initial loss\endcsname{8.3}\expandafter\gdef\csname valraw@s19:second controller, both removed: improvement after update 50, share of the initial loss\endcsname{8.3}
\expandafter\gdef\csname val@s19:second controller, both removed: improvement after update 50 from updates that change the hidden layer, share of the initial loss\endcsname{0.7}\expandafter\gdef\csname valraw@s19:second controller, both removed: improvement after update 50 from updates that change the hidden layer, share of the initial loss\endcsname{0.7}
\expandafter\gdef\csname val@s19:main controller: single-weight steps that lower the float64 loss\endcsname{7,125}\expandafter\gdef\csname valraw@s19:main controller: single-weight steps that lower the float64 loss\endcsname{7125}
\expandafter\gdef\csname val@s19:main controller: of these, twice the step gives the lowest loss of half, executed and double\endcsname{55.2}\expandafter\gdef\csname valraw@s19:main controller: of these, twice the step gives the lowest loss of half, executed and double\endcsname{55.2}
\expandafter\gdef\csname val@s19:main controller: of these, the executed step gives the lowest loss\endcsname{38.2}\expandafter\gdef\csname valraw@s19:main controller: of these, the executed step gives the lowest loss\endcsname{38.2}
\expandafter\gdef\csname val@s19:main controller: of these, half the step gives the lowest loss\endcsname{6.6}\expandafter\gdef\csname valraw@s19:main controller: of these, half the step gives the lowest loss\endcsname{6.6}
\expandafter\gdef\csname val@s19:main controller: loss-lowering steps for which four times the step is better still\endcsname{41.0}\expandafter\gdef\csname valraw@s19:main controller: loss-lowering steps for which four times the step is better still\endcsname{41.0}
\expandafter\gdef\csname val@s19:main controller: single-weight steps that raise the float64 loss\endcsname{2,320}\expandafter\gdef\csname valraw@s19:main controller: single-weight steps that raise the float64 loss\endcsname{2320}
\expandafter\gdef\csname val@s19:main controller: of these, half the step lowers the loss below its starting value\endcsname{15.5}\expandafter\gdef\csname valraw@s19:main controller: of these, half the step lowers the loss below its starting value\endcsname{15.5}
\expandafter\gdef\csname val@s19:second controller: single-weight steps that lower the float64 loss\endcsname{6,165}\expandafter\gdef\csname valraw@s19:second controller: single-weight steps that lower the float64 loss\endcsname{6165}
\expandafter\gdef\csname val@s19:second controller: of these, twice the step gives the lowest loss of half, executed and double\endcsname{65.6}\expandafter\gdef\csname valraw@s19:second controller: of these, twice the step gives the lowest loss of half, executed and double\endcsname{65.6}
\expandafter\gdef\csname val@s19:second controller: of these, the executed step gives the lowest loss\endcsname{23.8}\expandafter\gdef\csname valraw@s19:second controller: of these, the executed step gives the lowest loss\endcsname{23.8}
\expandafter\gdef\csname val@s19:second controller: of these, half the step gives the lowest loss\endcsname{10.5}\expandafter\gdef\csname valraw@s19:second controller: of these, half the step gives the lowest loss\endcsname{10.5}
\expandafter\gdef\csname val@s19:second controller: loss-lowering steps for which four times the step is better still\endcsname{44.6}\expandafter\gdef\csname valraw@s19:second controller: loss-lowering steps for which four times the step is better still\endcsname{44.6}
\expandafter\gdef\csname val@s19:second controller: single-weight steps that raise the float64 loss\endcsname{3,166}\expandafter\gdef\csname valraw@s19:second controller: single-weight steps that raise the float64 loss\endcsname{3166}
\expandafter\gdef\csname val@s19:second controller: of these, half the step lowers the loss below its starting value\endcsname{18.9}\expandafter\gdef\csname valraw@s19:second controller: of these, half the step lowers the loss below its starting value\endcsname{18.9}
\expandafter\gdef\csname val@s19:second controller, full interface: single-weight steps that lower the float64 loss\endcsname{2,650}\expandafter\gdef\csname valraw@s19:second controller, full interface: single-weight steps that lower the float64 loss\endcsname{2650}
\expandafter\gdef\csname val@s19:second controller, full interface: of these, twice the step gives the lowest loss of half, executed and double\endcsname{68.4}\expandafter\gdef\csname valraw@s19:second controller, full interface: of these, twice the step gives the lowest loss of half, executed and double\endcsname{68.4}
\expandafter\gdef\csname val@s19:second controller, full interface: of these, the executed step gives the lowest loss\endcsname{22.5}\expandafter\gdef\csname valraw@s19:second controller, full interface: of these, the executed step gives the lowest loss\endcsname{22.5}
\expandafter\gdef\csname val@s19:second controller, full interface: of these, half the step gives the lowest loss\endcsname{9.1}\expandafter\gdef\csname valraw@s19:second controller, full interface: of these, half the step gives the lowest loss\endcsname{9.1}
\expandafter\gdef\csname val@s19:second controller, full interface: loss-lowering steps for which four times the step is better still\endcsname{48.1}\expandafter\gdef\csname valraw@s19:second controller, full interface: loss-lowering steps for which four times the step is better still\endcsname{48.1}
\expandafter\gdef\csname val@s19:second controller, full interface: single-weight steps that raise the float64 loss\endcsname{1,152}\expandafter\gdef\csname valraw@s19:second controller, full interface: single-weight steps that raise the float64 loss\endcsname{1152}
\expandafter\gdef\csname val@s19:second controller, full interface: of these, half the step lowers the loss below its starting value\endcsname{19.9}\expandafter\gdef\csname valraw@s19:second controller, full interface: of these, half the step lowers the loss below its starting value\endcsname{19.9}
\expandafter\gdef\csname val@s19:second controller, minimal prompt: single-weight steps that lower the float64 loss\endcsname{2,723}\expandafter\gdef\csname valraw@s19:second controller, minimal prompt: single-weight steps that lower the float64 loss\endcsname{2723}
\expandafter\gdef\csname val@s19:second controller, minimal prompt: of these, twice the step gives the lowest loss of half, executed and double\endcsname{83.5}\expandafter\gdef\csname valraw@s19:second controller, minimal prompt: of these, twice the step gives the lowest loss of half, executed and double\endcsname{83.5}
\expandafter\gdef\csname val@s19:second controller, minimal prompt: of these, the executed step gives the lowest loss\endcsname{13.7}\expandafter\gdef\csname valraw@s19:second controller, minimal prompt: of these, the executed step gives the lowest loss\endcsname{13.7}
\expandafter\gdef\csname val@s19:second controller, minimal prompt: of these, half the step gives the lowest loss\endcsname{2.8}\expandafter\gdef\csname valraw@s19:second controller, minimal prompt: of these, half the step gives the lowest loss\endcsname{2.8}
\expandafter\gdef\csname val@s19:second controller, minimal prompt: loss-lowering steps for which four times the step is better still\endcsname{73.8}\expandafter\gdef\csname valraw@s19:second controller, minimal prompt: loss-lowering steps for which four times the step is better still\endcsname{73.8}
\expandafter\gdef\csname val@s19:second controller, minimal prompt: single-weight steps that raise the float64 loss\endcsname{503}\expandafter\gdef\csname valraw@s19:second controller, minimal prompt: single-weight steps that raise the float64 loss\endcsname{503}
\expandafter\gdef\csname val@s19:second controller, minimal prompt: of these, half the step lowers the loss below its starting value\endcsname{15.5}\expandafter\gdef\csname valraw@s19:second controller, minimal prompt: of these, half the step lowers the loss below its starting value\endcsname{15.5}
\expandafter\gdef\csname val@s19:second controller, minimal prompt: geometric mean ratio of best loss to the full interface after 20 updates\endcsname{1.04}\expandafter\gdef\csname valraw@s19:second controller, minimal prompt: geometric mean ratio of best loss to the full interface after 20 updates\endcsname{1.04}
\expandafter\gdef\csname val@s19:second controller, minimal prompt: geometric mean ratio of best loss to the full interface after 50 updates\endcsname{1.20}\expandafter\gdef\csname valraw@s19:second controller, minimal prompt: geometric mean ratio of best loss to the full interface after 50 updates\endcsname{1.20}
\expandafter\gdef\csname val@s19:second controller, minimal prompt: geometric mean ratio of best loss to the full interface after 100 updates\endcsname{1.22}\expandafter\gdef\csname valraw@s19:second controller, minimal prompt: geometric mean ratio of best loss to the full interface after 100 updates\endcsname{1.22}
\expandafter\gdef\csname val@s20:Bayesian-optimization runs\endcsname{198}\expandafter\gdef\csname valraw@s20:Bayesian-optimization runs\endcsname{198}
\expandafter\gdef\csname val@s20:runs over the full budget\endcsname{90}\expandafter\gdef\csname valraw@s20:runs over the full budget\endcsname{90}
\expandafter\gdef\csname val@s20:runs over the first 201 evaluations\endcsname{108}\expandafter\gdef\csname valraw@s20:runs over the first 201 evaluations\endcsname{108}
\expandafter\gdef\csname val@s20:largest coordinate distance from the initial network to a best point of BOBYQA, CMA-ES, NES, SPSA and local random search\endcsname{5.95}\expandafter\gdef\csname valraw@s20:largest coordinate distance from the initial network to a best point of BOBYQA, CMA-ES, NES, SPSA and local random search\endcsname{5.95}
\expandafter\gdef\csname val@s20:Ledger: median coordinate distance from the initial network to its best point\endcsname{12.6}\expandafter\gdef\csname valraw@s20:Ledger: median coordinate distance from the initial network to its best point\endcsname{12.6}
\expandafter\gdef\csname val@s20:Ledger+5: median coordinate distance from the initial network to its best point\endcsname{16.7}\expandafter\gdef\csname valraw@s20:Ledger+5: median coordinate distance from the initial network to its best point\endcsname{16.7}
\expandafter\gdef\csname val@s20:TuRBO-1, half-width 3: smallest ratio of the highest to the lowest loss evaluated in one run\endcsname{430}\expandafter\gdef\csname valraw@s20:TuRBO-1, half-width 3: smallest ratio of the highest to the lowest loss evaluated in one run\endcsname{430}
\expandafter\gdef\csname val@s20:TuRBO-1, half-width 6, A: mean best loss\endcsname{0.0676}\expandafter\gdef\csname valraw@s20:TuRBO-1, half-width 6, A: mean best loss\endcsname{0.0676}
\expandafter\gdef\csname val@s20:TuRBO-1, half-width 6, B: mean best loss\endcsname{0.8758}\expandafter\gdef\csname valraw@s20:TuRBO-1, half-width 6, B: mean best loss\endcsname{0.8758}
\expandafter\gdef\csname val@s20:TuRBO-1, half-width 6, C: mean best loss\endcsname{0.0328}\expandafter\gdef\csname valraw@s20:TuRBO-1, half-width 6, C: mean best loss\endcsname{0.0328}
\expandafter\gdef\csname val@s20:TuRBO-1, half-width 6: starts at which Ledger is lower after 51 evaluations of 18\endcsname{18}\expandafter\gdef\csname valraw@s20:TuRBO-1, half-width 6: starts at which Ledger is lower after 51 evaluations of 18\endcsname{18}
\expandafter\gdef\csname val@s20:TuRBO-1, half-width 6: starts at which Ledger is lower at the end of 18\endcsname{12}\expandafter\gdef\csname valraw@s20:TuRBO-1, half-width 6: starts at which Ledger is lower at the end of 18\endcsname{12}
\expandafter\gdef\csname val@s20:TuRBO-1, half-width 6: starts at which Ledger+5 is lower after 51 evaluations of 18\endcsname{18}\expandafter\gdef\csname valraw@s20:TuRBO-1, half-width 6: starts at which Ledger+5 is lower after 51 evaluations of 18\endcsname{18}
\expandafter\gdef\csname val@s20:TuRBO-1, half-width 6: starts at which Ledger+5 is lower at the end of 18\endcsname{12}\expandafter\gdef\csname valraw@s20:TuRBO-1, half-width 6: starts at which Ledger+5 is lower at the end of 18\endcsname{12}
\expandafter\gdef\csname val@s20:TuRBO-1, half-width 3, A: mean best loss\endcsname{0.0359}\expandafter\gdef\csname valraw@s20:TuRBO-1, half-width 3, A: mean best loss\endcsname{0.0359}
\expandafter\gdef\csname val@s20:TuRBO-1, half-width 3, B: mean best loss\endcsname{0.8351}\expandafter\gdef\csname valraw@s20:TuRBO-1, half-width 3, B: mean best loss\endcsname{0.8351}
\expandafter\gdef\csname val@s20:TuRBO-1, half-width 3, C: mean best loss\endcsname{0.0097}\expandafter\gdef\csname valraw@s20:TuRBO-1, half-width 3, C: mean best loss\endcsname{0.0097}
\expandafter\gdef\csname val@s20:TuRBO-1, half-width 3: starts at which Ledger is lower after 51 evaluations of 18\endcsname{18}\expandafter\gdef\csname valraw@s20:TuRBO-1, half-width 3: starts at which Ledger is lower after 51 evaluations of 18\endcsname{18}
\expandafter\gdef\csname val@s20:TuRBO-1, half-width 3: starts at which Ledger is lower at the end of 18\endcsname{10}\expandafter\gdef\csname valraw@s20:TuRBO-1, half-width 3: starts at which Ledger is lower at the end of 18\endcsname{10}
\expandafter\gdef\csname val@s20:TuRBO-1, half-width 3: starts at which Ledger+5 is lower after 51 evaluations of 18\endcsname{18}\expandafter\gdef\csname valraw@s20:TuRBO-1, half-width 3: starts at which Ledger+5 is lower after 51 evaluations of 18\endcsname{18}
\expandafter\gdef\csname val@s20:TuRBO-1, half-width 3: starts at which Ledger+5 is lower at the end of 18\endcsname{10}\expandafter\gdef\csname valraw@s20:TuRBO-1, half-width 3: starts at which Ledger+5 is lower at the end of 18\endcsname{10}
\expandafter\gdef\csname val@s20:TuRBO-1, half-width 1.5, A: mean best loss\endcsname{0.1174}\expandafter\gdef\csname valraw@s20:TuRBO-1, half-width 1.5, A: mean best loss\endcsname{0.1174}
\expandafter\gdef\csname val@s20:TuRBO-1, half-width 1.5, B: mean best loss\endcsname{0.8814}\expandafter\gdef\csname valraw@s20:TuRBO-1, half-width 1.5, B: mean best loss\endcsname{0.8814}
\expandafter\gdef\csname val@s20:TuRBO-1, half-width 1.5, C: mean best loss\endcsname{0.0175}\expandafter\gdef\csname valraw@s20:TuRBO-1, half-width 1.5, C: mean best loss\endcsname{0.0175}
\expandafter\gdef\csname val@s20:TuRBO-1, half-width 1.5: starts at which Ledger is lower after 51 evaluations of 18\endcsname{18}\expandafter\gdef\csname valraw@s20:TuRBO-1, half-width 1.5: starts at which Ledger is lower after 51 evaluations of 18\endcsname{18}
\expandafter\gdef\csname val@s20:TuRBO-1, half-width 1.5: starts at which Ledger is lower at the end of 18\endcsname{13}\expandafter\gdef\csname valraw@s20:TuRBO-1, half-width 1.5: starts at which Ledger is lower at the end of 18\endcsname{13}
\expandafter\gdef\csname val@s20:TuRBO-1, half-width 1.5: starts at which Ledger+5 is lower after 51 evaluations of 18\endcsname{17}\expandafter\gdef\csname valraw@s20:TuRBO-1, half-width 1.5: starts at which Ledger+5 is lower after 51 evaluations of 18\endcsname{17}
\expandafter\gdef\csname val@s20:TuRBO-1, half-width 1.5: starts at which Ledger+5 is lower at the end of 18\endcsname{14}\expandafter\gdef\csname valraw@s20:TuRBO-1, half-width 1.5: starts at which Ledger+5 is lower at the end of 18\endcsname{14}
\expandafter\gdef\csname val@s20:GP-BO, half-width 6, A: mean best loss\endcsname{0.0888}\expandafter\gdef\csname valraw@s20:GP-BO, half-width 6, A: mean best loss\endcsname{0.0888}
\expandafter\gdef\csname val@s20:GP-BO, half-width 6, B: mean best loss\endcsname{0.9201}\expandafter\gdef\csname valraw@s20:GP-BO, half-width 6, B: mean best loss\endcsname{0.9201}
\expandafter\gdef\csname val@s20:GP-BO, half-width 6, C: mean best loss\endcsname{0.0625}\expandafter\gdef\csname valraw@s20:GP-BO, half-width 6, C: mean best loss\endcsname{0.0625}
\expandafter\gdef\csname val@s20:GP-BO, half-width 6: starts at which Ledger is lower after 51 evaluations of 18\endcsname{16}\expandafter\gdef\csname valraw@s20:GP-BO, half-width 6: starts at which Ledger is lower after 51 evaluations of 18\endcsname{16}
\expandafter\gdef\csname val@s20:GP-BO, half-width 6: starts at which Ledger is lower at the end of 18\endcsname{14}\expandafter\gdef\csname valraw@s20:GP-BO, half-width 6: starts at which Ledger is lower at the end of 18\endcsname{14}
\expandafter\gdef\csname val@s20:GP-BO, half-width 6: starts at which Ledger+5 is lower after 51 evaluations of 18\endcsname{15}\expandafter\gdef\csname valraw@s20:GP-BO, half-width 6: starts at which Ledger+5 is lower after 51 evaluations of 18\endcsname{15}
\expandafter\gdef\csname val@s20:GP-BO, half-width 6: starts at which Ledger+5 is lower at the end of 18\endcsname{15}\expandafter\gdef\csname valraw@s20:GP-BO, half-width 6: starts at which Ledger+5 is lower at the end of 18\endcsname{15}
\expandafter\gdef\csname val@s20:GP-BO, half-width 3, A: mean best loss\endcsname{0.0550}\expandafter\gdef\csname valraw@s20:GP-BO, half-width 3, A: mean best loss\endcsname{0.0550}
\expandafter\gdef\csname val@s20:GP-BO, half-width 3, B: mean best loss\endcsname{0.9449}\expandafter\gdef\csname valraw@s20:GP-BO, half-width 3, B: mean best loss\endcsname{0.9449}
\expandafter\gdef\csname val@s20:GP-BO, half-width 3, C: mean best loss\endcsname{0.0191}\expandafter\gdef\csname valraw@s20:GP-BO, half-width 3, C: mean best loss\endcsname{0.0191}
\expandafter\gdef\csname val@s20:GP-BO, half-width 3: starts at which Ledger is lower after 51 evaluations of 18\endcsname{17}\expandafter\gdef\csname valraw@s20:GP-BO, half-width 3: starts at which Ledger is lower after 51 evaluations of 18\endcsname{17}
\expandafter\gdef\csname val@s20:GP-BO, half-width 3: starts at which Ledger is lower at the end of 18\endcsname{13}\expandafter\gdef\csname valraw@s20:GP-BO, half-width 3: starts at which Ledger is lower at the end of 18\endcsname{13}
\expandafter\gdef\csname val@s20:GP-BO, half-width 3: starts at which Ledger+5 is lower after 51 evaluations of 18\endcsname{15}\expandafter\gdef\csname valraw@s20:GP-BO, half-width 3: starts at which Ledger+5 is lower after 51 evaluations of 18\endcsname{15}
\expandafter\gdef\csname val@s20:GP-BO, half-width 3: starts at which Ledger+5 is lower at the end of 18\endcsname{14}\expandafter\gdef\csname valraw@s20:GP-BO, half-width 3: starts at which Ledger+5 is lower at the end of 18\endcsname{14}
\expandafter\gdef\csname val@s20:C: configurations with a lower mean best loss than both LLM conditions of 5\endcsname{3}\expandafter\gdef\csname valraw@s20:C: configurations with a lower mean best loss than both LLM conditions of 5\endcsname{3}
\expandafter\gdef\csname val@s20:comparisons of a configuration with BOBYQA at one start\endcsname{90}\expandafter\gdef\csname valraw@s20:comparisons of a configuration with BOBYQA at one start\endcsname{90}
\expandafter\gdef\csname val@s20:of these, comparisons in which the configuration has the lower best loss\endcsname{3}\expandafter\gdef\csname valraw@s20:of these, comparisons in which the configuration has the lower best loss\endcsname{3}
\expandafter\gdef\csname val@s20:TuRBO-1 with a 10-point design, half-width 6: starts at which Ledger is lower after 51 evaluations of 18\endcsname{18}\expandafter\gdef\csname valraw@s20:TuRBO-1 with a 10-point design, half-width 6: starts at which Ledger is lower after 51 evaluations of 18\endcsname{18}
\expandafter\gdef\csname val@s20:TuRBO-1 with a 10-point design, half-width 6: starts at which Ledger+5 is lower after 51 evaluations of 18\endcsname{18}\expandafter\gdef\csname valraw@s20:TuRBO-1 with a 10-point design, half-width 6: starts at which Ledger+5 is lower after 51 evaluations of 18\endcsname{18}
\expandafter\gdef\csname val@s20:TuRBO-1 with a 10-point design, half-width 3: starts at which Ledger is lower after 51 evaluations of 18\endcsname{17}\expandafter\gdef\csname valraw@s20:TuRBO-1 with a 10-point design, half-width 3: starts at which Ledger is lower after 51 evaluations of 18\endcsname{17}
\expandafter\gdef\csname val@s20:TuRBO-1 with a 10-point design, half-width 3: starts at which Ledger+5 is lower after 51 evaluations of 18\endcsname{18}\expandafter\gdef\csname valraw@s20:TuRBO-1 with a 10-point design, half-width 3: starts at which Ledger+5 is lower after 51 evaluations of 18\endcsname{18}
\expandafter\gdef\csname val@s20:GP-BO, three generator seeds and two half-widths: fewest starts at which an LLM condition is lower after 51 evaluations of 18\endcsname{13}\expandafter\gdef\csname valraw@s20:GP-BO, three generator seeds and two half-widths: fewest starts at which an LLM condition is lower after 51 evaluations of 18\endcsname{13}
\expandafter\gdef\csname val@s20:GP-BO, three generator seeds and two half-widths: most starts at which an LLM condition is lower after 51 evaluations of 18\endcsname{17}\expandafter\gdef\csname valraw@s20:GP-BO, three generator seeds and two half-widths: most starts at which an LLM condition is lower after 51 evaluations of 18\endcsname{17}
\expandafter\gdef\csname val@s20:TuRBO-1, half-width 3: starts at which the initial design improves on the initial network of 18\endcsname{7}\expandafter\gdef\csname valraw@s20:TuRBO-1, half-width 3: starts at which the initial design improves on the initial network of 18\endcsname{7}
\expandafter\gdef\csname val@s20:TuRBO-1, half-width 3: starts at which Ledger is lower after 201 evaluations of 18\endcsname{14}\expandafter\gdef\csname valraw@s20:TuRBO-1, half-width 3: starts at which Ledger is lower after 201 evaluations of 18\endcsname{14}
\expandafter\gdef\csname val@s20:TuRBO-1, half-width 3: starts at which Ledger is lower after 401 evaluations of 18\endcsname{7}\expandafter\gdef\csname valraw@s20:TuRBO-1, half-width 3: starts at which Ledger is lower after 401 evaluations of 18\endcsname{7}
\expandafter\gdef\csname val@s20:TuRBO-1, half-width 3: starts at which Ledger+5 is lower after 201 evaluations of 18\endcsname{14}\expandafter\gdef\csname valraw@s20:TuRBO-1, half-width 3: starts at which Ledger+5 is lower after 201 evaluations of 18\endcsname{14}
\expandafter\gdef\csname val@s20:TuRBO-1, half-width 3: starts at which Ledger+5 is lower after 401 evaluations of 18\endcsname{7}\expandafter\gdef\csname valraw@s20:TuRBO-1, half-width 3: starts at which Ledger+5 is lower after 401 evaluations of 18\endcsname{7}
\expandafter\gdef\csname val@s20:coordinate methods and gradient-based references: runs whose best point lies outside half-width 6 of 90\endcsname{25}\expandafter\gdef\csname valraw@s20:coordinate methods and gradient-based references: runs whose best point lies outside half-width 6 of 90\endcsname{25}
\expandafter\gdef\csname val@s20:Ledger: starts at which the best point lies outside half-width 6 of 18\endcsname{13}\expandafter\gdef\csname valraw@s20:Ledger: starts at which the best point lies outside half-width 6 of 18\endcsname{13}
\expandafter\gdef\csname val@s20:Ledger: starts at which the farthest coordinate of the best point is an output weight of 18\endcsname{16}\expandafter\gdef\csname valraw@s20:Ledger: starts at which the farthest coordinate of the best point is an output weight of 18\endcsname{16}
\expandafter\gdef\csname val@s20:Ledger: median coordinate distance from the initial network to its best point after the hidden units are rescaled\endcsname{3.63}\expandafter\gdef\csname valraw@s20:Ledger: median coordinate distance from the initial network to its best point after the hidden units are rescaled\endcsname{3.63}
\expandafter\gdef\csname val@s20:Ledger+5: starts at which the best point lies outside half-width 6 of 18\endcsname{11}\expandafter\gdef\csname valraw@s20:Ledger+5: starts at which the best point lies outside half-width 6 of 18\endcsname{11}
\expandafter\gdef\csname val@s20:Ledger+5: starts at which the farthest coordinate of the best point is an output weight of 18\endcsname{16}\expandafter\gdef\csname valraw@s20:Ledger+5: starts at which the farthest coordinate of the best point is an output weight of 18\endcsname{16}
\expandafter\gdef\csname val@s20:Ledger+5: median coordinate distance from the initial network to its best point after the hidden units are rescaled\endcsname{3.29}\expandafter\gdef\csname valraw@s20:Ledger+5: median coordinate distance from the initial network to its best point after the hidden units are rescaled\endcsname{3.29}
\expandafter\gdef\csname val@s20:numerical methods: smallest median coordinate distance after the hidden units are rescaled\endcsname{1.15}\expandafter\gdef\csname valraw@s20:numerical methods: smallest median coordinate distance after the hidden units are rescaled\endcsname{1.15}
\expandafter\gdef\csname val@s20:numerical methods: largest median coordinate distance after the hidden units are rescaled\endcsname{4.04}\expandafter\gdef\csname valraw@s20:numerical methods: largest median coordinate distance after the hidden units are rescaled\endcsname{4.04}

\newcommand{\Wn}{\val{s02:valid updates per trajectory}}          
\newcommand{\Qn}{\valraw{s02:evaluations per trajectory}}          
\newcommand{\Qc}{\val{s02:evaluations per trajectory}}             
\newcommand{\Qmid}{\valraw{s02:evaluation count in the middle of the window}}
\newcommand{\Hn}{\val{s02:updates in half the window}}
\newcommand{\Nall}{\val{s02:valid updates of the 36 trajectories}}

\title{LLM Inference as a Learning Rule:\\ Neural Weight Adaptation from Scalar Feedback}

\ifanonymous
  \author{Anonymous authors}
  \hypersetup{pdftitle={LLM Inference as a Learning Rule: Neural Weight Adaptation from Scalar Feedback},pdfauthor={},pdfsubject={Anonymous submission}}
\else
  \author{\name Zihe Zhao \email zzhao056@connect.hkust-gz.edu.cn \\
        \addr Artificial Intelligence Thrust\\
        The Hong Kong University of Science and Technology (Guangzhou), Guangzhou, China
        \AND
        \name Yutao Yue\thanks{Corresponding author.} \email yutaoyue@hkust-gz.edu.cn \\
        \addr The Hong Kong University of Science and Technology (Guangzhou), Guangzhou, China}
  \hypersetup{pdftitle={LLM Inference as a Learning Rule: Neural Weight Adaptation from Scalar Feedback},pdfauthor={Zihe Zhao and Yutao Yue},pdfsubject={Author version}}
\fi

\def\month{MM}
\def\year{YYYY}
\def\openreview{\url{https://openreview.net/forum?id=XXXX}}

\begin{document}
\maketitle

\begin{abstract}
Can inference serve as the update rule of a training loop? We place a large language model (LLM) where an optimizer such as Adam normally sits: at every step it reads the evaluated weight vectors with their scalar losses and writes the complete next weight vector, and every valid proposal is executed, whether the loss falls or rises. The LLM sees no examples, labels, or gradients, and the adapted network runs forward passes only. Across three function-fitting targets, six initializations, and two history conditions, a 25-parameter ReLU network receives \Wn{} updates in each of 36 trajectories, and the loss keeps falling throughout. The network is small by design, so that each decision can be checked against exact references. The returned loss steers the next step: when 200 recorded requests are sent once as recorded and once with the sign of the last loss change flipped, the LLM reverses its previous step in \val{s16:shown a rise: reversals among all requests}\% of the replies shown a rise and in \val{s16:shown a fall: reversals among all requests}\% of those shown a fall. Large drops come from streaks in which it keeps moving the same weights in the same direction with growing steps, and all \val{s08:updates with L q > 10 L q-1} loss spikes above tenfold are repaired within three steps. A second controller from another model family, with one twentieth of the parameters, repeats the first 500 updates and every intervention: the descent, the repair of spikes, and the need for reasoning recur, and the flipped loss moves its replies in the same direction with a smaller effect (\val{s19:intervention, shown a rise: reversals among all requests}\% against \val{s19:intervention, shown a fall: reversals among all requests}\%), while the growth of the steps appears only with the main controller. The strongest numerical optimizers reach lower loss on all three targets at far smaller cost; the loop runs without gradients or step sizes, with the prompt as its design choice, and leaves a readable record of every update.
\end{abstract}

\section{Introduction}

A training loop has a slot for an update rule. Gradient descent, Adam, and evolution strategies all fill it with a programmed map from past evaluations to the next parameters. We ask whether the inference of a large language model (LLM) can fill the same slot: given a network's weights and the losses observed so far, can an LLM keep writing the next weights, step after step, so that the network keeps improving?\footnote{ChatGPT and Claude were used to assist with manuscript revision and analysis-code preparation. The authors remain responsible for the content.}

\figfull{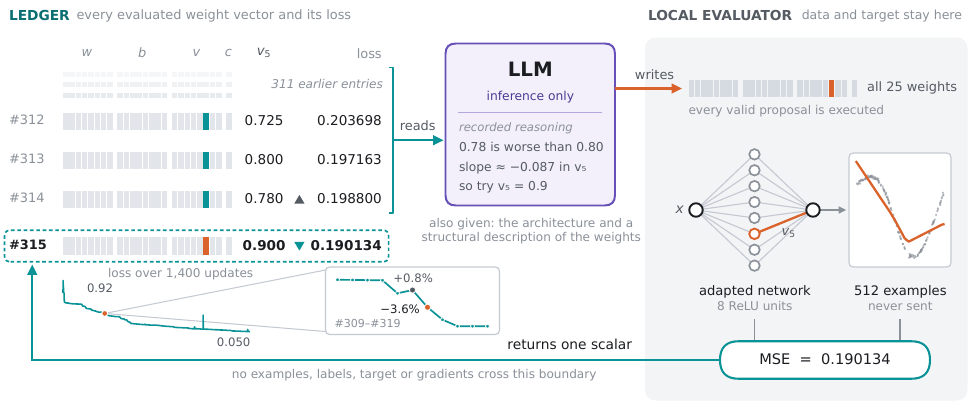}{The weight-update loop, drawn around one executed update. The LLM reads the ledger of evaluated weight vectors and losses, with the fixed architecture and a structural description computed from the weights, and writes the complete next weight vector. Every valid proposal is loaded and evaluated on the 512 local examples, including proposals that increase the loss; only the scalar loss returns and is appended to the ledger. Examples, labels, the target expression, and gradients stay with the evaluator. All values are recorded ones (target C, seed 232, history condition \Ledger): lowering output weight $v_5$ from 0.80 to 0.78 raised the loss by 0.8\% (evaluation 314), and the next reply reverses direction to $v_5=0.90$ and reaches 0.190134, 3.6\% below the level before the rise. The curve is this trajectory's loss over its \Wn{} updates, with evaluations 309--319 enlarged; the small plot shows local examples and the network after the update.}{fig:protocol}

Figure~\ref{fig:protocol} shows the loop. Four properties define the role that the LLM plays in it, and together they separate this study from earlier uses of LLMs in optimization.
\begin{itemize}
\item \textbf{The LLM is the update rule.} Each reply is the complete next weight vector; all 25 parameters are editable at every step. The LLM is the only component that changes the weights.
\item \textbf{Every update is executed.} A valid proposal becomes the network's state whether the loss falls or rises. The executor has no acceptance test, no rollback, no population, and no retained best point. Earlier states survive only as entries of the ledger, so recovering from a bad state means that the LLM reads the record and writes the repaired vector itself. Unconditional execution is the controlled condition of the study: with selection and rollback taken away, the stability of a trajectory and the repair of its errors have a single source, the inference of the LLM.
\item \textbf{The feedback is one scalar.} The LLM receives the loss of each evaluated weight vector. Examples, labels, the target expression, and gradients stay inside the evaluator, and the adapted network runs forward passes only.
\item \textbf{The horizon is long.} Each trajectory contains \Wn{} consecutive updates, far beyond the first steps in which prior knowledge alone can help.
\end{itemize}
By a \emph{learning rule} we mean the map from the recorded history to the next weight vector. Here that map is computed by LLM inference. Earlier work has shown that an LLM can propose good numerical candidates from scored examples and can write or edit network weights (Section~\ref{sec:related}); in those settings a surrounding procedure selects among candidates, the edit is applied once, or iterative fitting is excluded by design. The open question is whether the LLM can carry a training run by itself, the way a programmed optimizer does, and what its decisions look like when it does.

We study this question on three target instances sampled from piecewise-linear, oscillatory, and smooth function families, with their expressions and examples withheld from the LLM. The adapted network is small on purpose: one input, eight ReLU units, 25 weights. On such a network the loss along any single weight is piecewise quadratic and available in closed form, and the best step along every coordinate can be solved exactly, so each recorded decision can be measured against an exact reference (Sections~\ref{sec:method} and~\ref{sec:actions}). Six initializations and two history conditions produce 36 trajectories of \Wn{} valid updates each, \Nall{} in total. We spend the budget on depth: one reasoning model carries the long trajectories, since a short run mostly measures the model's prior knowledge and cannot show whether feedback keeps being absorbed (Section~\ref{sec:design}).

The loss keeps falling over all \Wn{} updates of every trajectory, and the returned loss causes the next step: after a step on one weight that raises the loss, the next step on that weight reverses in \val{s06:reversal rate after a rise, one decimal}\% of the recorded cases, against \val{s06:reversal rate after a fall, one decimal}\% after one that lowers it, and when 200 recorded requests are sent again with the sign of the last loss change flipped, the reply follows the shown sign (Section~\ref{sec:contingent}). Progress comes from streaks in which the LLM keeps moving the same weights in the same direction with growing steps (Section~\ref{sec:streaks}), all \val{s08:updates with L q > 10 L q-1} loss spikes above tenfold are repaired within three evaluations (Section~\ref{sec:reasoning}), and the behavior depends on the model's reasoning and on the guidance of the prompt (Section~\ref{sec:dependence}). A second controller from another model family repeats the first 500 updates and every intervention: the descent, the repair, and the need for reasoning recur, and the intervention moves its replies in the same direction with a smaller effect (Section~\ref{sec:replication}).

Numerical optimizers run from the same initializations with the same number of evaluations give the scale of this progress. The LLM is ahead of most derivative-free methods in the first 50 evaluations, and at the end of the run the strongest numerical methods are lower on all three targets (Section~\ref{sec:budget}). Each LLM update consumes about \val{s02:combined: total tokens per valid update, in thousands},000 tokens: the loop is expensive today. Its interest lies in what it needs and what it leaves behind: forward passes only on the adapted network, no step size, learning rate, or population size, with the prompt as the design choice (Section~\ref{sec:ablations}), one general model for every target, and a readable record of each decision.

The paper makes three contributions. First, it establishes the setting: an LLM as the sole update rule of a training loop with unconditional execution, with a complete record of \Nall{} executed updates. Second, it explains the progress at the level of decisions, with statistics over all recorded updates, exact same-state numerical alternatives, interventions on the feedback, on the model's reasoning, and on the interface, and a replication of the trajectories and the interventions with a second controller. Third, it accounts for failures with exhaustive counts: all severe regressions with their recoveries and their origin (a flipped sign or a displaced value in \val{s08:events removed by one of the two restorations} of the \val{s08:updates with L q > 10 L q-1} with the main controller) and all invalid replies, together with a reconstruction of complete plans that relates recorded commitments to submitted parameters.

\section{Related Work}
\label{sec:related}

\paragraph{Language models as numerical optimizers.}
Optimization by PROmpting (OPRO) proposes solutions from a context containing earlier candidates and objective values \citep{yang2024}. Its scope includes continuous optimization: in the linear-regression example, the model proposes numerical coefficients while the analytic objective is withheld. EvoLLM extends this direction to evolution strategies, using a language model to propose a search-distribution mean from ranked numerical populations \citep{lange2024}. Its neuroevolution experiments optimize policies with 16--40 weights and biases. Scored numerical context is used in related ways for sequence improvement from reward-conditioned trajectories \citep{mirchandani2023}, for components of Bayesian optimization \citep{liu2024llambo}, and in studies of the feedback and the failures of LLM-based optimizers \citep{nie2024,guo2026}; in-context regression shows that sequence models can fit numerical functions from examples placed in the context \citep{garg2022,vacareanu2024}. These studies establish that an LLM can generate good numerical candidates from evaluated history. In each of them the LLM is a proposal generator inside a search procedure that scores several candidates and keeps the best ones: OPRO retains the highest-scoring solutions in its prompt, and EvoLLM samples and ranks a population around the proposed mean. A poor proposal is filtered out by that procedure.

Our setting assigns the LLM a different role, the one an optimizer has in a training loop (Table~\ref{tab:settings} in Appendix~\ref{app:settings}). Each reply is the complete parameter vector of a nonlinear network, exactly one proposal is produced per step, and it is executed whether the loss falls or rises. Nothing outside the LLM filters, selects, or restores states, so the quality of the trajectory over \Wn{} consecutive steps is a property of the LLM's own sequence of decisions, including the way it responds to its own failures. Selection, rollback, and a retained best point are what a search procedure adds around a proposal generator; with all three removed, the stability and the recovery that a trajectory shows are attributable to the inference of the LLM, and each step can be tested (Sections~\ref{sec:actions} to~\ref{sec:dependence}).

\paragraph{Reading and writing neural-network weights.}
Weight-space programming studies how general-purpose language models inspect or modify neural-network parameters directly. The reports below appeared in October and November 2026 and are concurrent with our work. The experiments of \citet{takehi2026} include identifying network behavior, constructing policies, and editing language-model weights in response to natural-language goals. Subsequent studies examine complementary aspects: \citet{ahmed2026} evaluates weight reading and the role of dataset priors, while \citet{butkeraites2026} constructs small scoring networks for column generation and mixed-integer programming. \citet{hu2026} study weight edits across several language-model benchmarks, with development examples, generated responses, token log-probabilities, and intermediate activations available to the editing agent. Their strongest result changes 1,023 parameter values in a single column of one projection matrix; the agent has a budget of 50 forward requests and 300 code analyses, chooses its final checkpoint on development feedback with the option of keeping the original weights, which six of its 16 trajectories do, and is instructed to use no gradient descent, optimizer, or iterative fitting of weights to a loss. Weight-space programming thus studies what an agent can achieve with a few informed edits. A replication with further models reproduces the writing of small networks in one reply and finds that the written networks behave like compiled programs \citep{goworek2026}. Two concurrent systems close a feedback loop around weight editing for scientific predictors. In WeightLoop an LLM writes an update program that estimates parameter corrections from accumulated measurements by regularized least squares or L-BFGS and saves the changes that pass validation on withheld feedback \citep{li2026weightloop}. In HypoLoop fixed, numerical, or LLM-guided policies decide which parameters to edit and how to fit them, numerical solvers compute the weight patches, and internal validation selects the deployed predictor \citep{li2026hypoloop}. Three further concurrent studies place a language model inside the training of another network. In Reactive Optimizers an agent rewrites the executable optimizer code while a training run proceeds, and the code computes every update from gradients \citep{bai2026}. GradReason calls an LLM every ten epochs to read weight snapshots, epoch-mean gradients, and validation metrics and to submit a program that computes new weights, and an update written this way is kept only if it passes a check on held-out images \citep{ruzbahani2026}. \citet{salem2026} evaluates gradient-free edits of pretrained object detectors, in which an LLM proposes bounded edit actions that are validated and then selected on a development set, and reports no measurable advantage of the LLM's guidance over a random-policy control. This control states what selection does to attribution: a loop that keeps the better of several candidates can improve with uninformed proposals, so whether the proposals of an LLM follow the feedback is measured with selection removed. We study the regime that the rules of \citet{hu2026} set aside and that these systems delegate to a solver, to a program, or to a selection step: iterative fitting of all weights to a loss, with the LLM itself as the fitting procedure and the scalar loss as its only feedback, every proposal executed, and every update recorded, including the ones that raise the loss. Examples, labels, target expressions, and task semantics are withheld, and the target functions are randomly instantiated, which reduces reliance on recognizing a public task.

\paragraph{Learned optimizers and learning within context.}
Learned optimization treats the update rule as a trainable object: \citet{andrychowicz2016} train recurrent optimizers that transform gradient information into parameter updates. Algorithm Distillation learns from reinforcement-learning histories and improves action selection within context \citep{laskin2023}, and ExpeL uses accumulated experience and extracted natural-language knowledge to improve decisions without updating the language model \citep{zhao2024}. These approaches distinguish the location of adaptation: a controller's parameters, its context, or the parameters of a separate model that it controls. In our protocol the LLM's context accumulates numerical observations, and its outputs change another network's weights, so prior knowledge and new observations contribute jointly to adaptation, as in accounts of rapid human learning that emphasize structured knowledge and learning-to-learn \citep{lake2017}.

\paragraph{Derivative-free optimization and numerical comparison.}
Scalar feedback is a standard information source in derivative-free optimization. Simultaneous perturbation stochastic approximation estimates a descent direction from perturbed objective evaluations \citep{spall1992}; covariance matrix adaptation and natural evolution strategies update search distributions from evaluated candidates \citep{hansen2001,wierstra2014}. BOBYQA constructs quadratic interpolation models within a trust-region procedure \citep{powell2009} and is available in maintained packages such as NLopt \citep{johnson2007nlopt}, which our runs use, and PDFO \citep{ragonneau2024}. Bayesian optimization selects each query from a probabilistic surrogate fitted to the evaluated points; TuRBO confines the surrogate to a trust region to reach higher dimensions \citep{eriksson2019}. Zeroth-order estimates from forward passes have also been used to fine-tune language models \citep{malladi2023}. This literature supplies the comparisons for any claim about learning from loss alone. We distinguish complete optimization runs, which assess progress under an evaluation budget, from local analyses conditioned on an observed history, which test whether a proposed direction or magnitude is supported by the information available at that decision.

\paragraph{Reasoning records as testable artifacts.}
Research on chain-of-thought (CoT) faithfulness shows that an explanation can omit influences on a prediction \citep{turpin2023}, and that dependence on a generated reasoning sequence varies across models and tasks \citep{lanham2023}. A saved numerical record nevertheless contains externally checkable statements: which historical points were cited, which coordinate was selected, what value was proposed, and whether the submitted vector implements that proposal. We review these records against the available history, executed weights, and subsequent evaluations (Appendix~\ref{app:review}). Agreement between a recorded plan and its execution establishes consistency at this observable interface; identifying the internal causes of a decision requires interventions on the model.

\section{Learning from weights and loss with an LLM}
\label{sec:method}

\subsection{Information, proposals, and execution}

The adapted network has one input, eight ReLU hidden units, and one output:
\begin{equation}
f_\theta(x)=\sum_{j=0}^{7} v_j\max(0,w_jx+b_j)+c,\qquad \theta=(w,b,v,c)\in\mathbb{R}^{25}.
\end{equation}
At a valid evaluation index $q$, the history is $H_q=\{(\theta_i,L_i)\}_{i=1}^{q}$. An LLM with parameters $\phi$, the controller, receives $H_q$, the architecture field $A$, and a structural description $s(\theta_q)$ computed from the weights. This description includes hinge locations, activation directions, hinge coefficients, and the network's affine components. It is a deterministic, hand-designed presentation of the supplied weights and adds no information about the target; all task feedback enters through the recorded scalar losses. The architecture field states the forward rule and one structural fact (with all hidden biases at zero, every bend lies at zero), and the system message contains general strategy guidance. Appendix~\ref{app:request} reproduces these components verbatim, and Section~\ref{sec:ablations} removes them one group at a time. Let $M_T$ be the additional message context at reply $T$: it is empty in \Ledger{} and contains up to the five most recent interactions in \LedgerFive. The adaptation loop is
\begin{equation}
\widehat{\theta}_{q+1}\sim\pi_\phi(\,\cdot\mid H_q,s(\theta_q),A,M_T),\qquad
\theta_{q+1}=\operatorname{float32}(\widehat{\theta}_{q+1}),\qquad
L_{q+1}=L_D(\theta_{q+1}).
\label{eq:loop}
\end{equation}
The model writes all 25 parameters in a structured reply. The executor loads every format- and shape-valid proposal, including proposals that worsen the loss. It holds no best point and restores no earlier state: every evaluated vector stays in the ledger, and a return to one of them takes place only when the controller submits that vector as its next proposal. Identical valid proposals also consume an evaluation. Invalid replies leave the weights unchanged and consume no target evaluation. We distinguish the reply index $T$ from the evaluation index $q$ throughout.

The evaluator holds $D=\{(x_i,y_i)\}_{i=1}^{512}$ and returns only
\begin{equation}
L_D(\theta)=\frac{1}{512}\sum_{i=1}^{512}\bigl(f_\theta(x_i)-y_i\bigr)^2.
\label{eq:loss}
\end{equation}
$L_D$ is a deterministic function of $\theta$: the 512 examples and their noise realization are fixed, every evaluation uses all of them, and a repeated evaluation of the same weight vector returns the same value. Examples, labels, the target expression, the target identity, the input distribution, and the noise realization stay with the evaluator. No gradients are supplied. The adaptation loop uses LLM inference, forward evaluation of the adapted network, and parameter loading; it performs no backpropagation. No optimization-specific training or fine-tuning of the LLM is performed for these tasks. The controller can nevertheless reason about slopes or finite differences from past scalar values.

\subsection{Targets, initialization, and context}

Targets A, B, and C are one randomly drawn piecewise-linear function, one six-term Fourier function, and one smooth function formed from twelve tanh units. A lies inside the network's function class and C is a smooth target close to it; on both, the best nine-piece fit to the adaptation examples has an error below 0.001 (Appendix~\ref{app:capacity}), so a good optimizer can drive the loss close to zero. B is the hard case. Its best nine-piece fit has an error of 0.091, yet the lowest loss reached by any of our 234 runs, gradient-based ones included, is \val{s02:B: lowest best loss of any of the 234 runs within the window}: its loss surface offers no easy descent path. B therefore tests whether an update rule keeps making progress when progress is hard to find, and it separates the difficulty of optimization from the capacity of the network. The noiseless targets are standardized, Gaussian noise with standard deviation 0.03 is added, and the adaptation inputs and noise are fixed. An additional 512 examples evaluate generalization to new inputs from the same target and stay with the evaluator. Appendix~\ref{app:objectives} gives the full target construction.

We use six initialization seeds, 42, 231, 232, 233, 234, 235, for each target. The controller is DeepSeek-V4.1-Flash \citep{deepseek2026v41flash}, with recorded model identifier \texttt{deepseek-ai/DeepSeek-V4.1-Flash-1017}, temperature 0.6, reasoning effort low, and sampling seed $10^5s+T-1$ for initialization seed $s$; Appendix~\ref{app:request} gives the recorded request fields. In \Ledger, the prompt includes the complete numerical evaluation history. In \LedgerFive, it additionally includes the last five interactions: requests, final responses, and execution outcomes. Both conditions share the first request and reply, then accumulate their own histories. The resulting design has $3\times6\times2=36$ trajectories. One prompt and one set of generation settings serve all of them; the loop has no learning rate, step size, or population size. The prompt is its design choice. It was fixed on a separate development target before A, B, and C and the six initializations were drawn (Appendix~\ref{app:request}), and Section~\ref{sec:ablations} measures what its guidance contributes.

\paragraph{A network small enough to measure exactly.}
The one-input, eight-unit network is chosen for what it lets us compute. The loss along any single weight is piecewise quadratic, with pieces bounded by the activation changes of the 512 examples, so its exact minimum along each coordinate is available, and the best step along every one of the 25 coordinates under a matched change of the network output can be solved exactly, which separates the choice of coordinate from the choice of step size (Section~\ref{sec:alternatives}). The fitted function and the noiseless target are functions of one variable, so the error over the whole input interval can be integrated to high accuracy and separated from the fit to the noisy sample (Section~\ref{sec:risk}). The best attainable fit of eight units has a computable bound, which separates optimization difficulty from capacity (Appendix~\ref{app:capacity}). These references turn each recorded decision into a quantity that can be compared with an exact alternative.

\paragraph{Depth before breadth.}
\label{sec:design}
An update rule is defined by what it does over many steps: it must keep converting new feedback into progress after its prior knowledge has been spent. In our runs the first proposal, which mainly corrects the scale of the initial network, already supplies \val{s02:smallest first-proposal share over targets and history conditions}--\val{s02:largest first-proposal share over targets and history conditions}\% of the improvement measured from the initial loss (Section~\ref{sec:sources}), so a study of 50 steps would largely measure that prior. We therefore concentrate the inference budget on one reasoning model and 36 trajectories of \Wn{} updates, long enough to observe \val{s12:blocks of 100 updates in the window} consecutive blocks of 100 updates, the gradual change of search behavior, rare failures, and their recoveries. The controller is an open-weight model with a public, versioned identifier, so the loop can be rerun by others on the same weights. Breadth is addressed along three other axes: by disabling the model's reasoning (Section~\ref{sec:nothinking}), by removing parts of the interface (Section~\ref{sec:ablations}), and by repeating the first 500 updates of all 36 trajectories and every intervention with a second open-weight model from another family (Section~\ref{sec:replication}).

\subsection{Budgets, endpoints, and statistical units}

The initial state is evaluated at $q=1$. Every trajectory is analyzed through \Wn{} subsequent valid updates, giving $Q=\Qn$; we call this span the analysis window. We report the current loss $L_q$ when describing executed behavior and the best evaluated loss
\begin{equation}
B_Q=\min_{1\le q\le Q}L_q
\end{equation}
when comparing optimization performance. The common endpoint is $B_{\Qn}$. Every numerical probe, population member, and line-search evaluation is charged to the same target-evaluation budget. Query equality compares access to the objective; computational costs are reported separately.

To count new records, we require
\begin{equation}
L_q<B_{q-1}-\tau(B_{q-1}),\qquad \tau(b)=\max(10^{-10},10^{-6}|b|).
\label{eq:record}
\end{equation}
The same reference-dependent tolerance is used for material differences between alternatives.

Method comparisons pair identical initializations within each target and are reported as paired effect sizes with exhaustive bootstrap intervals and win counts over the six starts (Appendix~\ref{app:statistics}). Individual actions within a trajectory are correlated observations: their counts describe behavior, while uncertainty for method differences is calculated at the paired-initialization level.

\subsection{Continuous-function evaluation}
\label{sec:risk}

For the standardized noiseless target $g$, we evaluate
\begin{equation}
R(\theta)=\frac12\int_{-1}^{1}\bigl(f_\theta(x)-g(x)\bigr)^2\,dx.
\label{eq:risk}
\end{equation}
This quantity measures fit over the entire input interval. Each integral is computed by Gauss--Legendre quadrature between the breakpoints of target and network; this is exact for the piecewise-linear target A, and for B and C it is checked against a second quadrature rule. We evaluate the executed network and the network selected by adaptation loss at fixed evaluation counts through the run (Appendix~\ref{app:continuous}). The integral is computed after the runs and serves evaluation only.

\section{Learning trajectories}
\label{sec:trajectories}

\subsection{Sustained loss reduction over \Wn{} updates}
\label{sec:sustained}

On all three targets, \val{s02:trajectories with L end < L mid < L 1} of the 36 trajectories satisfy $L_{\Qn}<L_{\Qmid}<L_1$. New records continue throughout: each trajectory sets between \val{s02:records in the first half, minimum} and \val{s02:records in the first half, maximum} records beyond the tolerance in Eq.~(\ref{eq:record}) during its first \Hn{} updates and between \val{s02:records in the second half, minimum} and \val{s02:records in the second half, maximum} during its second \Hn. Improvement extends over the full input interval: \val{s04:LLM trajectories with R end < R mid < R 1} of the 36 trajectories satisfy $R(\theta_{\Qn})<R(\theta_{\Qmid})<R(\theta_1)$ (Figure~\ref{fig:risk} in Appendix~\ref{app:continuous}), and the held-out MSE of the executed network is lower at the end than at the midpoint in \val{s04:LLM trajectories whose held-out MSE at the end is below that at the middle}; the exception to both is B, seed 234, \LedgerFive, whose adaptation loss still falls in the second half. Of the \Nall{} valid updates, \val{s02:share of updates that decrease the loss}\% decrease the current loss and \val{s02:share of updates that set a record}\% establish a new historical minimum beyond the tolerance.

The median current-loss ratios $L_{\Qn}/L_1$, pooling the two history conditions within each target, are \val{s02:A: median L end/L 1}, \val{s02:B: median L end/L 1}, and \val{s02:C: median L end/L 1} for A, B, and C. The fitted functions recover the major changes of slope in A and the smooth variation in C, and they capture the coarse shape of B while missing many of its oscillations (Appendix~\ref{app:continuous}). A constant predictor gives a reference scale: the mean best losses of \Ledger{} and \LedgerFive{} remove \val{s02:A, Ledger: share of the constant-predictor error removed}\% and \val{s02:A, Ledger+5: share of the constant-predictor error removed}\% of its adaptation MSE on A, \val{s02:C, Ledger: share of the constant-predictor error removed}\% and \val{s02:C, Ledger+5: share of the constant-predictor error removed}\% on C, and \val{s02:B, Ledger: share of the constant-predictor error removed}\% and \val{s02:B, Ledger+5: share of the constant-predictor error removed}\% on B.

\subsection{Progress in every block of 100 updates}
\label{sec:blocks}

Cutting each trajectory into \val{s12:blocks of 100 updates in the window} consecutive blocks of 100 valid updates shows how the process changes over the run (Figure~\ref{fig:blocks}; Table~\ref{tab:blocks} in Appendix~\ref{app:methods} gives the values). \emph{Records continue at an almost constant rate while their size shrinks.} Every trajectory sets new records in every block, with block medians between \val{s12:smallest block median of records per trajectory} and \val{s12:largest block median of records per trajectory} per 100 updates, while the mean decline of the best loss per update falls from \val{s12:first block: mean decline of the best loss per update percent of L1}\% of the initial loss in the first block to \val{s12:last block: mean decline of the best loss per update percent of L1}\% in the last. \emph{The response to feedback is stable}: the reversal rates of Section~\ref{sec:contingent} hold in every block (Appendix~\ref{app:methods}). \emph{The search becomes finer and more conservative.} The share of single-coordinate updates rises from \val{s12:first block: single-coordinate updates}\% in the first block to \val{s12:last block: single-coordinate updates}\% in the last, and the cost per update grows linearly with the ledger, from \val{s12:first block: tokens per valid update thousands} thousand tokens in the first block to \val{s12:last block: tokens per valid update thousands} thousand in the last. The paired difference between the two history conditions has a 95\% bootstrap interval that includes zero at \val{s12:block ends at which the interval of the history difference includes zero} of the \val{s12:blocks of 100 updates in the window} block ends (Table~\ref{tab:blockends} lists the block-end means). The five recent interactions of \LedgerFive{} shorten the replies and raise the share of single-coordinate updates (Appendix~\ref{app:statistics}).

\figfull{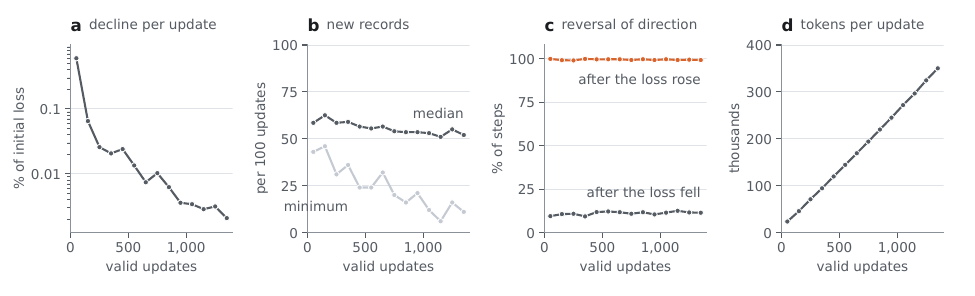}{The run in blocks of 100 valid updates, pooled over the 36 trajectories. (a)~Mean decline of the best loss per update, in percent of the initial loss. (b)~New records per trajectory per block, median and minimum. (c)~Share of consecutive same-coordinate steps that reverse direction after a loss rise and after a loss fall. (d)~Tokens per valid update.}{fig:blocks}

\subsection{Numerical optimizers at the same evaluation budget}
\label{sec:budget}

We run nine derivative-free numerical optimizers and two gradient-based references from the same initializations, on the same adaptation sets, with the same budget of \Qc{} target evaluations: SPSA, NES, CMA-ES, local random search, BOBYQA, trust-region Bayesian optimization \citep[TuRBO-1;][]{eriksson2019}, cyclic three-point coordinate search (cyclic quadratic), random-order three-point coordinate search (random quadratic), cyclic coordinate pattern search (coordinate pattern), Adam \citep{kingma2015}, and L-BFGS \citep{liu1989}. Adam and L-BFGS additionally compute gradients from the local examples. The three coordinate methods implement an operation visible in the LLM records: hold the other parameters fixed, compare nearby evaluations, and either fit a three-point quadratic or keep the better probe (Appendix~\ref{app:methods}). Each method runs with one configuration for all targets and starts, as the LLM runs with one prompt. Appendix~\ref{app:controls} varies the initial radius of BOBYQA, adds restarted runs, and reports the three search domains tried for TuRBO-1, of which Table~\ref{tab:endpoints} lists the best. Table~\ref{tab:endpoints} reports the best evaluated loss of all 234 runs, and Figure~\ref{fig:searches} shows the full curves.

\begin{table}[t]
\caption{Best evaluated adaptation MSE after \Qc{} evaluations, reported as mean $\pm$ sample standard deviation over six paired initializations per method and target. The initial network counts as one evaluation, and every method returns its best evaluated state. Adam and L-BFGS additionally use gradients.}
\label{tab:endpoints}
\begin{center}
\begin{tabular}{lccc}
\toprule
Method & A: piecewise linear & B: oscillatory & C: smooth \\
\midrule
\Ledger & $0.0340\pm0.0093$ & $0.7708\pm0.0474$ & $0.0541\pm0.0374$ \\
\LedgerFive & $0.0389\pm0.0148$ & $0.8189\pm0.0822$ & $0.0251\pm0.0264$ \\
\midrule
BOBYQA & $0.0113\pm0.0052$ & $0.6690\pm0.1736$ & $0.0034\pm0.0015$ \\
Cyclic quadratic & $0.0220\pm0.0044$ & $0.8616\pm0.0781$ & $0.0039\pm0.0015$ \\
Random quadratic & $0.0289\pm0.0081$ & $0.8751\pm0.0752$ & $0.0074\pm0.0101$ \\
Coordinate pattern & $0.0214\pm0.0028$ & $0.8694\pm0.0917$ & $0.0038\pm0.0022$ \\
NES & $0.1198\pm0.0178$ & $0.9930\pm0.0099$ & $0.0569\pm0.0166$ \\
SPSA & $0.6394\pm0.1195$ & $1.0002\pm0.0072$ & $0.2574\pm0.0368$ \\
CMA-ES & $0.0389\pm0.0142$ & $0.8775\pm0.0713$ & $0.0140\pm0.0108$ \\
Local random & $0.0291\pm0.0039$ & $0.8934\pm0.0409$ & $0.0193\pm0.0179$ \\
TuRBO-1 & $0.0359\pm0.0250$ & $0.8351\pm0.0435$ & $0.0097\pm0.0029$ \\
\midrule
Adam & $0.0111\pm0.0055$ & $0.8181\pm0.1950$ & $0.0027\pm0.0014$ \\
L-BFGS & $0.0153\pm0.0026$ & $0.6019\pm0.2163$ & $0.0016\pm0.0011$ \\
 
\bottomrule
\end{tabular}
\end{center}
\end{table}

The strongest numerical methods reach lower loss than both LLM conditions on all three targets, and how many methods are ahead depends on the target. On the hard-landscape target B they are BOBYQA and L-BFGS, with paired intervals that exclude zero for both history conditions (Table~\ref{tab:paired}); \Ledger{} has a lower mean best loss than the other eight derivative-free methods and than Adam, and it is below \val{s02:B: derivative-free methods other than BOBYQA that Ledger is below at all 6 starts of 8} of the eight at all 6 starts, local random search and TuRBO-1 among them. On B the fitted functions of the two LLM conditions have a median largest slope of \val{s04:B, Ledger: median steepness of the selected network} and \val{s04:B, Ledger+5: median steepness of the selected network}, within the range of BOBYQA, Adam, and L-BFGS (\val{s04:B, Adam: median steepness of the selected network} to \val{s04:B, L-BFGS: median steepness of the selected network}), where the target has \val{s04:B: largest slope of the standardized target on -1, 1}; those of the other eight derivative-free methods stay between \val{s04:B: smallest median steepness of the selected network among the other eight derivative-free methods} and \val{s04:B: largest median steepness of the selected network among the other eight derivative-free methods}, about as flat as the initial networks (Appendix~\ref{app:continuous}). On A and C the coordinate methods, BOBYQA, local random search, and the gradient-based references have a lower mean than both LLM conditions, and CMA-ES and TuRBO-1 as well on C: \val{s02:A: numerical methods with a lower mean best loss than both LLM conditions of 11} and \val{s02:C: numerical methods with a lower mean best loss than both LLM conditions of 11} of the eleven methods. The better LLM condition is above the best derivative-free method by a factor of \val{s02:A: ratio of the lower LLM mean to the lowest derivative-free mean} on A and \val{s02:C: ratio of the lower LLM mean to the lowest derivative-free mean} on C.

\figfull{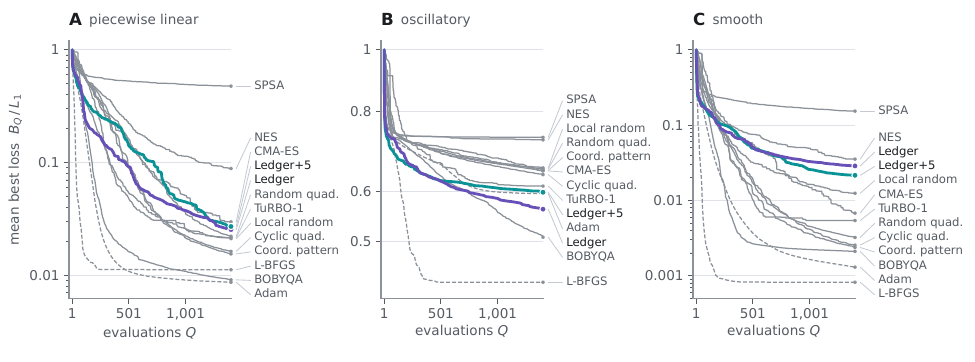}{Complete searches from matched initializations. Each curve averages $B_Q/L_1$ over the six starts of one target, and every probe and repeated evaluation counts toward $Q$. The two LLM conditions are drawn in color and the eleven numerical methods in gray; Table~\ref{tab:endpoints} gives all endpoints.}{fig:searches}

The LLM is strongest at the start of a run. After 50 updates, \Ledger{} is below a derivative-free method at \val{s02:Ledger at Q=51: paired comparisons with derivative-free methods won of 162} of the 162 paired comparisons (nine methods, 18 starts) and \LedgerFive{} at \val{s02:Ledger+5 at Q=51: paired comparisons with derivative-free methods won of 162}; at the end of the window these counts are \val{s02:Ledger at the end: paired comparisons with derivative-free methods won of 162} and \val{s02:Ledger+5 at the end: paired comparisons with derivative-free methods won of 162}. Its first proposals come from prior knowledge of networks, while a numerical method must first spend evaluations on probes: the initial designs of BOBYQA and TuRBO-1 take 51 and 50 evaluations, and against the other seven methods the counts after 50 updates are \val{s02:Ledger at Q=51: paired comparisons won with the derivative-free methods other than BOBYQA and TuRBO-1 of 126} and \val{s02:Ledger+5 at Q=51: paired comparisons won with the derivative-free methods other than BOBYQA and TuRBO-1 of 126} of 126. The numerical methods then refine more efficiently (Table~\ref{tab:wins} in Appendix~\ref{app:methods}).

The comparison is made at equal numbers of evaluations and with unequal prior information: a numerical method works from 25 real numbers, and the LLM also knows that they parameterize a ReLU network (Section~\ref{sec:sources}). Two controls give this head start to BOBYQA, the derivative-free method with the lowest mean loss on every target, by starting it from the LLM's own first proposal or from the initial network with its output layer set to zero. After 50 further evaluations both LLM conditions are below both controls at all 18 starts; at the end of the budget \Ledger{} is below them at \val{s10:Ledger below BOBYQA started from the first LLM proposal at the end of the budget of 18} and \val{s10:Ledger below BOBYQA started with the output layer zeroed at the end of the budget of 18} starts (Appendix~\ref{app:handoff}). The early lead of the LLM therefore rests on the feedback-driven updates that follow the first proposal as well as on the proposal, and the later advantage of the numerical methods is one of refinement.

For the LLM the executed network and the best evaluated network nearly coincide at the end of the window: the executed loss is within 1\% of the best evaluated loss in \val{s02:LLM trajectories whose executed loss at the end is within 1 percent of the best evaluated loss of 36} of the 36 trajectories (Appendix~\ref{app:methods}). Paired differences with all eleven numerical methods, with exhaustive bootstrap intervals and win counts over the six initializations, appear in Table~\ref{tab:paired} (Appendix~\ref{app:statistics}): of the 66 paired intervals, \val{s03:comparisons of 66 whose bootstrap interval excludes zero} exclude zero, \val{s03:of these, comparisons in which the LLM condition has the lower mean} of them in favor of the LLM condition.

\subsection{Where the improvement comes from}
\label{sec:sources}

The first proposal is written from a single weight--loss pair, so it expresses the controller's prior knowledge about badly scaled networks, and what it corrects is the scale. The initial losses of the 18 starts are up to \val{s02:largest ratio of an initial loss to the constant-predictor MSE of its target} times the loss of a constant predictor, and nine of the 18 first proposals set all eight output weights to zero, which turns the network into a constant predictor; after the first proposal the loss is at or above the constant-predictor reference at \val{s02:starts at which the loss after the first proposal is at or above the constant-predictor MSE of 18} of the 18 starts. Measured from the initial loss, this step is \val{s02:smallest first-proposal share over targets and history conditions}--\val{s02:largest first-proposal share over targets and history conditions}\% of the full-run improvement, a share that reflects how badly the initial networks are scaled. The reference that isolates the fit is therefore the constant predictor of Section~\ref{sec:sustained}: the \val{s02:A and C, LLM conditions: smallest share of the constant-predictor error removed}--\val{s02:A and C, LLM conditions: largest share of the constant-predictor error removed}\% of its error removed on A and C and the \val{s02:B, LLM conditions: smallest share of the constant-predictor error removed}--\val{s02:B, LLM conditions: largest share of the constant-predictor error removed}\% on B are produced by the later, feedback-driven updates. All \val{s02:trajectories that improve their Q=2 incumbent before Q=51} trajectories improve on their first proposal within 50 updates.

Early improvement comes mainly from coordinated changes of several weights, and the share of single weights grows afterwards. Multi-coordinate proposals account for \val{s02:A, Ledger: multi-coordinate share of improvement}\%, \val{s02:B, Ledger: multi-coordinate share of improvement}\%, and \val{s02:C, Ledger: multi-coordinate share of improvement}\% of the summed best-loss improvement of \Ledger{} on A, B, and C, and for \val{s02:A, Ledger: multi-coordinate share after 50 updates}\%, \val{s02:B, Ledger: multi-coordinate share after 50 updates}\%, and \val{s02:C, Ledger: multi-coordinate share after 50 updates}\% after the first 50 updates; Sections~\ref{sec:streaks} and~\ref{sec:multi} examine the streaks and the multi-weight updates behind these shares.

\section{What individual actions reveal}
\label{sec:actions}

Of the \Nall{} updates, \val{s17:single-coordinate updates: share of all updates}\% change one weight, \val{s17:multi-coordinate updates: share of all updates}\% change several, and \val{s17:unchanged updates: share of all updates}\% return the current vector. Sections~\ref{sec:contingent} and~\ref{sec:alternatives} concentrate on single-weight updates, where a step can be compared with exact alternatives along one coordinate; Section~\ref{sec:streaks} follows runs of consecutive updates, and Section~\ref{sec:multi} treats updates that change several weights.

\subsection{Direction changes follow the observed loss}
\label{sec:contingent}

We first measure how the recorded actions depend on the feedback. Consider two consecutive updates that each change the same single coordinate. If the first raised the loss, the second reverses direction in \val{s06:same-coordinate pairs after a rise: reversals} of \val{s06:same-coordinate pairs after a rise: pairs} cases (\val{s06:reversal rate after a rise}\%); if the first lowered the loss, the second reverses in \val{s06:same-coordinate pairs after a fall: reversals} of \val{s06:same-coordinate pairs after a fall: pairs} cases (\val{s06:reversal rate after a fall}\%). The contrast holds in both history conditions (\val{s06:Ledger: reversal rate after a rise}\% against \val{s06:Ledger: reversal rate after a fall}\% in \Ledger, \val{s06:Ledger+5: reversal rate after a rise}\% against \val{s06:Ledger+5: reversal rate after a fall}\% in \LedgerFive), in every trajectory (the lowest per-trajectory rate after a rise is \val{s06:per-trajectory minimum reversal rate after a rise}\% and the highest after a fall is \val{s06:per-trajectory maximum reversal rate after a fall}\%), and in every block of 100 updates (Figure~\ref{fig:blocks}c). Figure~\ref{fig:protocol} shows one such reversal: a step that lowered $v_5$ raised the loss, and the next reply moved $v_5$ the other way and set a new record. A second statistic uses all updates: after an update that raises the loss, the next proposal returns exactly to the preceding weight vector in \val{s06:updates after a rise: exact returns to the preceding vector} of \val{s06:updates after a rise: cases} cases (\val{s06:return rate after a rise}\%), against \val{s06:updates after a fall: exact returns to the preceding vector} of \val{s06:updates after a fall: cases} cases (\val{s06:return rate after a fall}\%) after an update that lowers it. These counts come from the recorded runs, in which the loss values are whatever the evaluator returned.

\paragraph{Flipping the shown loss flips the response.}
An intervention tests the dependence directly. We selected \val{s16:sampled states} recorded \Ledger{} states at which the preceding update had changed one coordinate and moved the loss by less than 1\%, \val{s16:states whose recorded change is a rise} after a rise and the rest after a fall, spread over all \val{s16:trajectories from which the states are drawn} \Ledger{} trajectories. Each state was sent to the controller twice with the same request seed: once unchanged, and once with the current loss mirrored about the preceding loss, so that a recorded rise is shown as a fall of the same size and a recorded fall as a rise. Nothing else in the request differs, and the replies are evaluated only for their direction. When the request shows a rise, the reply reverses the preceding step in \val{s16:shown a rise: reversals} of \val{s16:shown a rise: requests} cases (\val{s16:shown a rise: reversals among all requests}\%); when it shows a fall, in \val{s16:shown a fall: reversals} of \val{s16:shown a fall: requests} (\val{s16:shown a fall: reversals among all requests}\%); a reply counts as a reversal here only if it changes that coordinate alone. Among the replies that change the same coordinate again, the rates are \val{s16:shown a rise: reversals among same-coordinate replies}\% and \val{s16:shown a fall: reversals among same-coordinate replies}\%, close to the recorded \val{s06:reversal rate after a rise}\% and \val{s06:reversal rate after a fall}\%. A second count is a post hoc analysis, added after the replication of Section~\ref{sec:replication}: it takes every reply that moves the coordinate against the preceding step, including the replies that change further weights, and gives \val{s16:shown a rise: replies that move it against the preceding step, among all requests}\% and \val{s16:shown a fall: replies that move it against the preceding step, among all requests}\%. The rates over all requests measure the effect of the intervention; those among same-coordinate replies are conditioned on the reply and serve the comparison with the recorded statistic. The shown sign decides, whether it is the true one or the flipped one: with the flipped loss the rates among same-coordinate replies are \val{s16:flipped loss, shown a rise: reversals among same-coordinate replies}\% for a shown rise and \val{s16:flipped loss, shown a fall: reversals among same-coordinate replies}\% for a shown fall. At \val{s16:states that reverse only when shown a rise} of the 200 states the reply reverses only when a rise is shown, and at \val{s16:states that reverse only when shown a fall} only when a fall is shown. Computed within each initialization and averaged over the six, the difference in reversal rate between the two shown signs is \val{s16:difference in reversal rate, shown rise minus shown fall, mean over the six initializations points} percentage points, with a 95\% interval of [\val{s16:interval of the difference, lower points}, \val{s16:interval of the difference, upper points}]; the pooled difference is \val{s16:pooled difference in reversal rate, shown rise minus shown fall points} points. It is also present at the \val{s16:intervention states without earlier points along the changed coordinate} states whose ledger holds no further point along that coordinate (\val{s16:states without earlier points, shown a rise: reversals among all requests}\% against \val{s16:states without earlier points, shown a fall: reversals among all requests}\%; Appendix~\ref{app:contingent}). The direction of the next step is therefore caused by the returned scalar.

\subsection{Exact alternatives along one coordinate}
\label{sec:alternatives}\label{sec:threepoint}\label{sec:samestate}\label{sec:geometry}

\paragraph{Three-point histories.} A saved update illustrates how the controller uses a scalar history. At reply $T=608$ on C, seed 231, \Ledger{} identifies three prior evaluations that differ only in hidden bias $b_1$, computes the two loss changes between them, estimates the curvature, and proposes a minimum near $0.317$; the submitted vector changes only this bias to $0.317$, and the loss falls (Appendix~\ref{app:singlefull} reproduces the calculation). Such calculations have a structural basis: while the activation states of the adaptation examples stay fixed, the loss along one weight is exactly quadratic, so three distinct values determine it (Appendix~\ref{app:local}). Of the \Nall{} valid updates, \val{s02:updates that change exactly one coordinate} change exactly one coordinate, and \val{s05:previously unevaluated proposals} of them propose a previously unevaluated point after three earlier evaluations that differ from the current point in that coordinate alone. At these states a quadratic through the three points predicts the new loss more accurately than a line on a median \val{s05:median share of updates where the quadratic predicts better than the line}\% of the updates of a trajectory, with a median normalized error of $\val{s05:quadratic fit: median normalized prediction error 1e-7}\times10^{-7}$ against $\val{s05:linear fit: median normalized prediction error 1e-4}\times10^{-4}$.

\paragraph{Same-state alternatives.} At each of the \val{s05:rows of the candidate table} recorded states we evaluate two alternatives, with one target evaluation each and no new LLM call: reversing the actual displacement with the same magnitude, and minimizing the three-point quadratic over a bounded interval. These states are \val{s05:share of all valid updates covered}\% of all updates and are selected by the controller's own behavior. The actual LLM action beats its equal-size reversal in \val{s05:actual beats reversal}\% of cases, between \val{s05:per-trajectory rate of beating the reversal: minimum}\% and \val{s05:maximum}\% in every trajectory. A reference rule calibrates this figure: keep the LLM's step size, and take the sign from the slope of the three-point interpolant at the current value. This rule beats its own reversal in \val{s05:rule beats its reversal}\% of the cases, and the LLM's direction agrees with it in \val{s05:share of the states where the rule is defined}\% of the states where it is defined. Most of the distance between the two rates therefore comes from steps taken against the slope implied by the controller's own recent evaluations. The three-point candidate beats the actual proposal in \val{s05:three-point beats actual}\% of cases, and at \val{s05:Section 5.2 joint record, tolerance}\% of the states it beats both the actual proposal and every previously evaluated point by more than the tolerance, with a median relative improvement over the previous best of \val{s05:material joint records: median relative improvement over the prior best}\%. The recorded history thus supports many additional improvements, typically small ones, and the largest advantages of the candidate come from avoiding rare severe regressions. Table~\ref{tab:samestate} and Figure~\ref{fig:samestate} in Appendix~\ref{app:singlefull} give all counts.

\paragraph{Coordinate geometry and step length.} We diagnose all \val{s07:single-coordinate states in the diagnostic} single-coordinate actions using the local samples, which the controller never sees. For each state we compute the largest loss decrease attainable along every coordinate under the output change of the executed step, and split the gap between the executed step and the best coordinate into the choice of coordinate and the step within the chosen coordinate (Appendix~\ref{app:gaps}). The pooled gap is set by a few severe regressions: three events contribute \val{s07:three largest severe single-coordinate events: share of the within-coordinate gap}\% of the within-coordinate gap, and all three are transcription slips, entries miscopied from the plan (Appendix~\ref{app:severe}). Away from such events the diagnostic attributes the gap to the choice of coordinate (Figure~\ref{fig:geometry} in Appendix~\ref{app:singlefull}). The diagnostic registers a step that is too long or has the wrong sign, and a direct check covers the steps that are too short: for every single-coordinate step we evaluate the loss at half and at twice the executed displacement, on the same coordinate and in the same direction. Among the \val{s07:single-coordinate steps that lower the float64 loss} steps that lower the loss, the doubled step gives the lowest of the three losses in \val{s07:of these, twice the step gives the lowest loss of half, executed and double}\% of cases, the executed step in \val{s07:of these, the executed step gives the lowest loss}\%, and the halved step in \val{s07:of these, half the step gives the lowest loss}\%. Among the \val{s07:single-coordinate steps that raise the float64 loss} steps that raise the loss, the halved step lowers it in \val{s07:of these, half the step lowers the loss below its starting value}\%, so most increases come from the direction of the step. The typical successful step therefore points the right way and stops short. The controller takes cautious steps and, as the next subsection shows, makes up the distance by repeating them with growing size.

\subsection{Large drops come from same-direction streaks}
\label{sec:streaks}

The loss curves fall in bursts. After the first 50 updates, \val{s13:updates after the 50th that lower the best loss} updates lower the best loss; the \val{s13:drops of at least 1 percent of the best loss: count} that lower it by at least 1\% are \val{s13:drops of at least 1 percent of the best loss: share of the improving updates}\% of them and carry \val{s13:drops of at least 1 percent of the best loss: share of the improvement they carry}\% of the improvement. Shares of the improvement in this section and the next pool the trajectories, each with its improvement in units of its initial loss. We trace these drops to a recurring pattern, which we call a \emph{streak}: a maximal run of consecutive updates that change the same set of coordinates in the same directions and each lower the loss. Most streaks move a single weight.

Figure~\ref{fig:streak}a shows the single-weight streak with the largest drop. On A, seed 232, \Ledger{} moves output weight $v_4$ in \val{s13:largest streak: number of updates} consecutive updates (replies 516--522) from \val{s13:largest streak: weight value before} to \val{s13:largest streak: weight value after}, with steps of \val{s13:largest streak: step 1}, \val{s13:largest streak: step 2}, \val{s13:largest streak: step 3}, \val{s13:largest streak: step 4}, \val{s13:largest streak: step 5}, \val{s13:largest streak: step 6}, and \val{s13:largest streak: step 7}, and the loss falls from \val{s13:largest streak: loss before} to \val{s13:largest streak: loss after}, a drop of \val{s13:largest streak: relative drop of the loss}\%. The recorded reasoning at the first of these replies fits a local quadratic to earlier evaluations of $v_4$, considers optima between 1.58 and 1.60, and takes a small step, noting ``We can then adjust.'' The later replies extrapolate from the newest evaluations and take larger steps; the fourth, for example, predicts the loss at $v_4=1.8$ from a fitted quadratic before submitting it. The next reply continues to $v_4=\val{s13:largest streak: weight value of the overshoot}$ and the loss rises to \val{s13:largest streak: loss at the overshoot}; the reply after it compares the last two evaluations, estimates a ``quadratic vertex'' near 2.71, and returns to \val{s13:largest streak: weight value after the step back}, where the loss is \val{s13:largest streak: loss after the step back}, below the level at the end of the streak.

\figfull{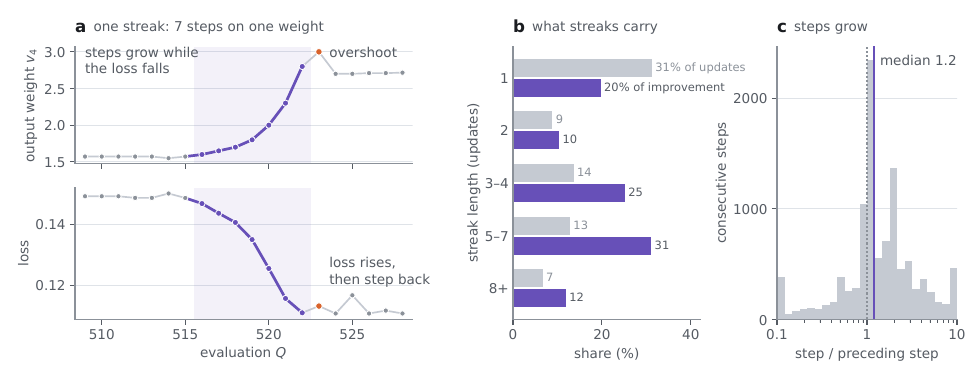}{Same-direction streaks. (a)~The single-weight streak with the largest drop (A, seed 232, \Ledger): the output weight $v_4$ and the loss at consecutive evaluations. Violet points are the streak; the orange point is the next step, which overshoots, and the following step moves back. (b)~Streaks that start after update 50, by length: share of the updates they contain and share of the best-loss improvement they carry. (c)~Ratio of each step to the preceding step inside single-weight streaks.}{fig:streak}

This pattern is general. After the first 50 updates, the \val{s13:streaks of at least 3 updates on any fixed coordinate set after the opening phase: count} streaks of three or more updates cover \val{s13:any fixed coordinate set: share of the updates}\% of the updates and carry \val{s13:any fixed coordinate set: share of the improvement}\% of the best-loss improvement (Figure~\ref{fig:streak}b). The \val{s13:streaks of at least 3 updates after the opening phase: count} single-weight streaks among them carry \val{s13:streaks of at least 3 updates: share of the improvement}\%, with a per-trajectory median of \val{s13:per-trajectory share of the improvement in streaks of at least 3: median}\%; the \val{s13:streaks of at least 3 updates that move two or more coordinates together: count} streaks that move two or more weights together carry \val{s13:streaks on two or more coordinates: share of the improvement}\%. Steps grow inside a streak: for single-weight streaks the median ratio of a step to the preceding step is \val{s13:median ratio of a step to the preceding step}, and \val{s13:steps larger than the preceding step}\% of the \val{s13:consecutive steps inside streaks} consecutive steps are larger than their predecessor (Figure~\ref{fig:streak}c). Streaks end by overshooting: of the \val{s13:streaks of at least 5 updates, whole window} single-weight streaks of five or more updates, \val{s13:streaks of at least 5 updates that end with a further step in the same direction that raises the loss}\% end with a further step in the same direction that raises the loss, after which the reversal rule of Section~\ref{sec:contingent} applies. Output weights carry \val{s13:streaks of at least 3 updates on a output weight: share of their improvement}\% of the improvement of single-weight streaks and hidden biases \val{s13:streaks of at least 3 updates on a hidden bias: share of their improvement}\%. The procedure is the controller's own. The system message frames the task: it asks for ``one useful next experiment'' per reply, states that uphill and unchanged proposals are executed, allows an uphill experiment ``to gain useful information'', and notes that other layers and offsets remain available when output rescaling stops helping. It names no rule for keeping a direction, changing a step size, fitting a local model, or returning to an earlier point (Appendix~\ref{app:request}).

A streak on two weights shows the same procedure applied to a coupled move. On A, seed 42, \Ledger{} lowers hidden bias $b_3$ from $\val{s13:A/42/Ledger two-coordinate streak: b 3 before}$ to $\val{s13:A/42/Ledger two-coordinate streak: b 3 after}$ over twelve consecutive updates (26--37) while raising $b_6$ from $\val{s13:A/42/Ledger two-coordinate streak: b 6 before}$ to $\val{s13:A/42/Ledger two-coordinate streak: b 6 after}$, with the step of $b_3$ growing from \val{s13:A/42/Ledger two-coordinate streak: smallest step of b 3} to \val{s13:A/42/Ledger two-coordinate streak: last step of b 3} after a first step of \val{s13:A/42/Ledger two-coordinate streak: first step of b 3}; every update lowers the loss. Update 38 continues to $(-1.4, 0.18)$ and the loss rises; the reasoning at the next reply notes that the step ``got slightly worse'' and returns to $(-1.25, 0.15)$, a new record. A few updates later the same trajectory raises output weight $v_5$ together with the output bias $c$ and overshoots. The reasoning at reply 50 fits a ``quadratic through'' the last three evaluations as a function of $v_5$, computes its vertex, and submits $v_5=\val{s13:A/42/Ledger reply 50: submitted v 5}$ with $c$ moved back along with it to $\val{s13:A/42/Ledger reply 50: submitted c}$; the exact three-point vertex is \val{s13:A/42/Ledger reply 50: vertex of the quadratic through the last three evaluations of v 5}, and the update sets a record.

The largest single drops have a second source. Of the \val{s13:drops of at least 5 percent of the best loss: count} updates that lower the best loss by at least 5\% (\val{s13:drops of at least 5 percent on target A} on A, \val{s13:drops of at least 5 percent on target C} on C, and \val{s13:drops of at least 5 percent on target B} on B), \val{s13:drops of at least 5 percent: multi-coordinate updates}\% change several weights at once, and \val{s13:drops of at least 5 percent: updates that change an activation pattern}\% change the activation pattern of at least one adaptation example, against \val{s13:other improving updates: updates that change an activation pattern}\% of the other improving updates. An update that changes an activation pattern moves a bend of the fitted function across adaptation examples, so the largest drops are changes of the function's shape more often than other improvements are.

Taken together, the controller behaves like an expanding line search that it assembles from the ledger: it probes one weight, or a small group of weights, with a small step, continues in the same direction with larger steps while the loss falls, and backs off with a three-point estimate once the loss rises. This behavior explains both the bursts in the loss curves and the remaining improvement found in Section~\ref{sec:alternatives}: the direction is read reliably from the loss, while the step size is found by repeated enlargement, one evaluation at a time.

Direct-search methods state such a procedure in code: an exploratory step, an expansion after a success, and a contraction after a failure are the rules of pattern search \citep{hooke1961}, and the coordinate methods of Section~\ref{sec:budget} implement them with an explicit amplitude schedule. In the loop studied here the same structure has no written source. The prompt supplies the framing quoted above, the executor loads and evaluates, and the step-size adaptation, the return after a failure, and the local quadratic fit are assembled by the controller from the ledger and from general mathematical knowledge. The assembled procedure has stages: coordinated moves of several weights carry the early improvement (Section~\ref{sec:sources}), streaks with growing steps, most of them on single weights, carry most of the later improvement, and the step after an overshoot goes back, in the reconstructed cases to the vertex of a quadratic through the last three evaluations. Section~\ref{sec:nothinking} takes the procedure apart: the reversal after a rise persists when the model's reasoning is disabled, while the growth of the steps disappears.

\subsection{Updates that move several weights}
\label{sec:multi}

Updates that change two or more weights are \val{s17:multi-coordinate updates: share of all updates}\% of all updates and carry \val{s17:multi-coordinate updates: share of the best-loss improvement, both conditions pooled}\% of the summed best-loss improvement of the two conditions, \val{s17:multi-coordinate updates: share of the best-loss improvement after update 50}\% after the first 50 updates. Their response to the returned loss is the one found for single weights. We call a step \emph{against} its predecessor when the inner product of the two displacement vectors is negative. After a multi-weight step that raises the loss, the next step is against it in \val{s17:after a multi-coordinate step with a loss rise: next step against it}\% of cases; after one that lowers the loss, in \val{s17:after a multi-coordinate step with a loss fall: next step against it}\%, and the contrast holds in every trajectory. The exact alternatives of Section~\ref{sec:alternatives} are defined along one coordinate; for moves of several weights, the evidence is this dependence of the direction on the returned loss and the streak structure of the resulting gains (Appendix~\ref{app:multi}).

\section{Failures of execution and their repair}
\label{sec:reasoning}\label{sec:recovery}

Two checks of the record precede the analysis of failures. Every submitted JSON vector is compared with the weights that were loaded and evaluated: all \Nall{} valid updates match bitwise, and none of the \val{s02:invalid replies} invalid replies triggers a target evaluation (Appendix~\ref{app:interface}). A review of 216 sampled reasoning records reconstructs the final plan of each reply: \val{s09:reviewed final plans equal to the submitted vector after float32 conversion} plans equal the submitted vector after float32 conversion, and the others differ in one copied value (Appendix~\ref{app:reasoning}). The records also show how a useful plan can fail during submission: in the three largest regressions of single-weight updates the reply writes one entry of the intended vector with a flipped sign or at a neighboring position, and the controller repairs the entry at its next reply (Appendix~\ref{app:severe}).

Unconditional execution means that a bad proposal becomes the state of the network: the executor loads it, and the next request starts from it. This is the property that most separates the loop from a search procedure with selection, so we examine every severe case. Across the windows, \val{s08:updates with L q > 10 L q-1} updates raise the loss more than tenfold ($L_q>10L_{q-1}$), \val{s08:share of all valid updates}\% of the valid updates, in \val{s08:trajectories containing them} of the 36 trajectories. The median increase is \val{s08:factor of the loss increase, median}-fold and the largest \val{s08:factor of the loss increase, largest}-fold. Of the events, \val{s08:events proposed from the best network so far} are proposed from the best network found so far, failures of a single step in a run that was progressing, and \val{s08:events that change a single coordinate} change a single weight. Setting the weights whose sign flipped back to their preceding values removes the spike in \val{s08:events removed by restoring the weights whose sign flipped} events, and setting back values that moved to another position in \val{s08:events removed by restoring weights that took the value of another weight} more: slips of the kind reconstructed in Appendix~\ref{app:severe} account for \val{s08:events removed by one of the two restorations} of the \val{s08:updates with L q > 10 L q-1}.

\figfull{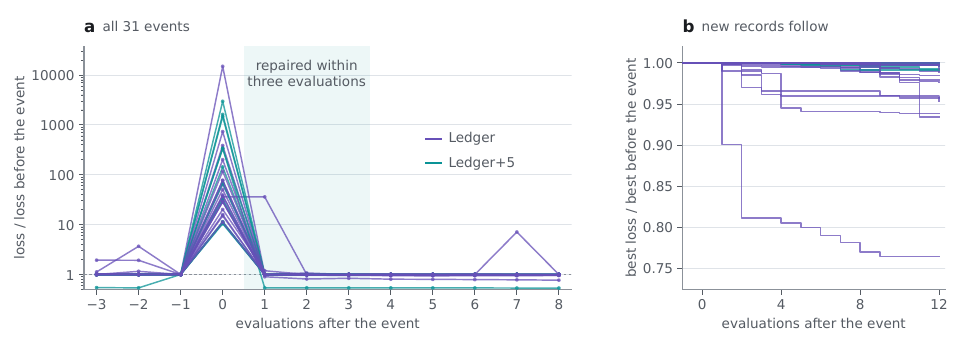}{All severe regressions, aligned at the update that raises the loss more than tenfold. (a)~Current loss relative to the loss before the event. Every curve is back at or below 1 within three evaluations. (b)~Best loss so far relative to the best loss before the event: values below 1 are new records.}{fig:recovery}

Every one of these events is repaired by the controller alone (Figure~\ref{fig:recovery}): \val{s08:recoveries at the next evaluation} return to or below the pre-event loss at the next evaluation, and all \val{s08:events that recover within 3 evaluations} within three. The repairs take three forms: \val{s08:first recoveries that reach a previous vector} restore the immediately preceding vector, \val{s08:first recoveries that reach a older vector} return to an older evaluated vector, and \val{s08:first recoveries that reach a new vector} go directly to a vector that has never been evaluated. In \val{s08:events whose first recovery already sets a new record} events the first recovery is itself a new best loss: the reply keeps the intended change and corrects the faulty entry. The reasoning at the repairing replies names the anomaly, for example ``Since current bad, restore best'' after the spike to the highest loss, \val{s08:largest spike loss}.

After the repair the run continues as before: a new best loss follows after a median of \val{s08:evaluations to a new record after an event, median} evaluations, and within eight evaluations for \val{s08:events followed by a new record within 8 evaluations} of the events. The ledger is what makes this robustness possible. A spike enters it as one more evaluated point with a very large loss, the next inference reads that point as evidence, and the same response that reverses a small unsuccessful step (Section~\ref{sec:contingent}) undoes a catastrophic one (Appendix~\ref{app:severe} lists all events).

\section{What the loop depends on}
\label{sec:dependence}

The preceding sections describe one configuration: a reasoning model with the full interface. Three sets of additional runs change one ingredient at a time on the same targets, initializations, and history conditions: the model's reasoning, the interface, and the model itself.

\subsection{Reasoning}
\label{sec:nothinking}

We repeat all 36 trajectories with the model's reasoning disabled. The prompt, temperature, seed rule, executor, and evaluator are unchanged, and we compare the first 500 valid updates of both modes (Table~\ref{tab:nothinking}, Figure~\ref{fig:needs}a).

\begin{table}[t]
\caption{The same 36 trajectories with reasoning enabled and disabled, over the first 500 valid updates. Percentages are pooled over all updates of the 36 trajectories; reversal rates use consecutive single-coordinate updates of the same coordinate, as in Section~\ref{sec:contingent}. Streaks are those of Section~\ref{sec:streaks}: three or more consecutive loss-lowering updates that move the same set of weights in the same directions; single-weight streaks are the subset that move one weight.}
\label{tab:nothinking}
\begin{center}\small
\begin{tabular}{lcc}
\toprule
 & Reasoning on & Reasoning off \\
\midrule
Trajectories with $L_{501}<L_1$ (of 36) & 36 & 36 \\
Trajectories with $L_{501}<L_{251}<L_1$ (of 36) & 36 & 31 \\
Updates that lower the loss & 73.8\% & 22.8\% \\
Updates that set a record & 58.2\% & 8.8\% \\
Proposals identical to the current weights & 0.8\% & 61.9\% \\
Single-coordinate updates & 53.0\% & 25.6\% \\
Reversal after a loss rise & 99.6\% & 97.6\% \\
Reversal after a loss fall & 10.5\% & 39.1\% \\
Median step ratio inside single-weight streaks & 1.25 & 1.00 \\
Improvement after update 50 carried by streaks & 67.0\% & 35.4\% \\
\quad of which single-weight streaks & 40.6\% & 20.9\% \\
Output tokens per update & 7,167 & 239 \\
\midrule
Mean best loss on A, \Ledger{} / \LedgerFive & 0.1110 / 0.1897 & 1.0593 / 0.9212 \\
Mean best loss on B, \Ledger{} / \LedgerFive & 0.8517 / 0.8521 & 1.0607 / 1.0959 \\
Mean best loss on C, \Ledger{} / \LedgerFive & 0.0859 / 0.0662 & 1.1155 / 0.7819 \\
 
\bottomrule
\end{tabular}
\end{center}
\end{table}

Without reasoning the loss still ends below its initial value in all \val{s14:reasoning off: trajectories with L 501 < L 1 of 36} trajectories, and progress is far slower: the best loss after 500 updates is \val{s14:geometric mean ratio of best loss, reasoning off over reasoning on} times that with reasoning in the geometric mean over paired trajectories (95\% interval \val{s14:ratio interval, lower}--\val{s14:ratio interval, upper}), and the reasoning-off run is ahead in \val{s14:starts at which reasoning off reaches the lower best loss of 36} of the 36 pairs of trajectories. The factor is \val{s14:A: geometric mean ratio of best loss, reasoning off over reasoning on} on A, \val{s14:C: geometric mean ratio of best loss, reasoning off over reasoning on} on C, and \val{s14:B: geometric mean ratio of best loss, reasoning off over reasoning on} on B.

The difference lies first in whether the model acts (Table~\ref{tab:nothinking}). With reasoning off, \val{s14:reasoning off: proposals identical to the current weights}\% of the valid replies return the current weights unchanged, and \val{s14:reasoning off: updates that lower the loss}\% of the updates lower the loss, against \val{s14:reasoning on: updates that lower the loss}\% with reasoning. The moves that remain succeed less often: of the updates that change the weights, \val{s14:reasoning off: weight-changing updates that lower the loss}\% lower the loss, against \val{s14:reasoning on: weight-changing updates that lower the loss}\% (Table~\ref{tab:replicationsteps} in Appendix~\ref{app:replication}). The reaction to failure survives: after a step that raises the loss, the next step on the same coordinate reverses in \val{s14:reasoning off: reversal after a rise}\% of cases. The exploitation of success is what disappears: the model reverses more often after a step that lowered the loss, steps inside single-weight streaks stop growing (median ratio \val{s14:reasoning off: median ratio of a step to the preceding step in single-weight streaks} against \val{s14:reasoning on: median ratio of a step to the preceding step in single-weight streaks}), and streaks carry about half as much of the later improvement. The line-search behavior of Section~\ref{sec:streaks} is thus a product of reasoning over the ledger. Reasoning multiplies the output of a reply about thirtyfold, to \val{s14:reasoning on: output tokens per valid update} tokens from \val{s14:reasoning off: output tokens per valid update}; the input per update is the same in either mode.

\figfull{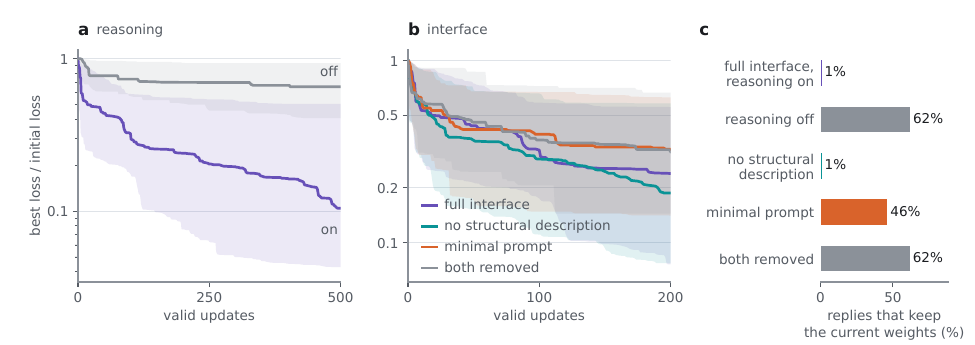}{What the loop depends on. (a)~Best loss relative to the initial loss with reasoning enabled and disabled; median over the 36 trajectories, band from the lower to the upper quartile. (b)~The same for the full interface and its three reduced variants over 200 updates. (c)~Share of valid replies that return the current weights unchanged.}{fig:needs}

\subsection{Interface}
\label{sec:ablations}

The interface contains two hand-written aids. One is the structural description computed from the weights (Section~\ref{sec:method}). The other is guidance in the prompt: the strategy sentences of the system message, such as the invitation to ``choose one useful next experiment'' and the statement that uphill proposals are executed, and the structural fact in the architecture field. We rerun all 36 trajectories for 200 valid updates in three reduced variants: without the structural description; with a minimal prompt that states only the goal and the output format and omits the structural fact; and with both removed. Appendix~\ref{app:request} gives the texts.

\begin{table}[t]
\caption{Interface variants over 200 valid updates, 36 trajectories each. ``Lower'' is the share of updates that lower the loss and ``unchanged'' the share of valid replies that return the current weights; reversal rates are defined as in Section~\ref{sec:contingent}. The last column is the geometric mean ratio of the best loss to that of the full interface over paired trajectories, with a 95\% interval over the six initializations.}
\label{tab:ablations}
\begin{center}\small
\begin{tabular}{lcccccc}
\toprule
 & $L_{201}<L_1$ & Lower & Unchanged & \multicolumn{2}{c}{Reversal after} & Best loss \\
\cmidrule(lr){5-6}
Interface & (of 36) & (\%) & (\%) & rise (\%) & fall (\%) & ratio \\
\midrule
Full interface & 36 & 73.6 & 0.6 & 99.5 & 10.2 & 1 \\
No structural description & 36 & 72.7 & 0.9 & 99.6 & 11.0 & 0.93 [0.78, 1.10] \\
Minimal prompt & 36 & 35.2 & 46.2 & 98.1 & 20.8 & 1.16 [1.05, 1.35] \\
Both removed & 36 & 24.2 & 61.7 & 98.8 & 27.0 & 1.28 [0.98, 1.64] \\
 
\bottomrule
\end{tabular}
\end{center}
\end{table}

\emph{The structural description is dispensable.} Without it, all \val{s15:No structural description: trajectories with L 201 < L 101 < L 1 of 36} trajectories keep the ordering $L_{201}<L_{101}<L_1$, every behavioral measure in Table~\ref{tab:ablations} is within one percentage point of the full interface, and the best loss after 200 updates is \val{s15:No structural description, both histories: geometric mean ratio of best loss to the full interface} times that of the full interface (95\% interval \val{s15:No structural description, both histories: ratio interval, lower}--\val{s15:No structural description, both histories: ratio interval, upper}). The first proposal is as effective without it: the median loss after the first proposal is \val{s15:No structural description: median loss after the first proposal relative to L 1} of the initial loss, against \val{s15:Full interface: median loss after the first proposal relative to L 1} with the description. The controller needs no precomputed hinge structure and works from the raw weights.

\emph{The prompt guidance keeps the model moving.} With the minimal prompt, \val{s15:Minimal prompt: proposals identical to the current weights}\% of the valid replies return the current weights unchanged, and \val{s15:Both removed: proposals identical to the current weights}\% with both aids removed, against \val{s15:Full interface: proposals identical to the current weights}\% with the full interface. The minimal prompt removes the strategy sentences and the structural fact together, so this effect belongs to the pair. Asked only to minimize the reported error, the model often answers with the best point it already has. When it does move, it uses the feedback in the same way: the reversal rate after a loss rise is \val{s15:Minimal prompt: reversal after a rise}\% and \val{s15:Both removed: reversal after a rise}\%. Its moves become smaller and stay nearer the output: with the minimal prompt the median length of an update that changes the weights is \val{s15:Minimal prompt: median length of a weight-changing update}, against \val{s15:Full interface: median length of a weight-changing update} with the full interface, and \val{s15:Minimal prompt: weight-changing updates that change the output layer only}\% of these updates leave the hidden layer untouched, against \val{s15:Full interface: weight-changing updates that change the output layer only}\% (Table~\ref{tab:replicationsteps}). The guidance thus supplies the reason to keep experimenting and names the hidden layer as a place for experiments; the rules of the search are left to the model in both prompts: neither names a rule for reversing after a rise, for returning to an earlier point, or for choosing a step (Section~\ref{sec:streaks}). The loss ends below its initial value in all 36 trajectories of every variant, and the best loss after 200 updates is \val{s15:Minimal prompt, both histories: geometric mean ratio of best loss to the full interface} and \val{s15:Both removed, both histories: geometric mean ratio of best loss to the full interface} times that of the full interface (Table~\ref{tab:ablations}).

The two experiments agree. The response to a loss increase is present in every configuration, with reasoning or without, with guidance or without. Sustained progress additionally requires that the model keeps proposing new points, and this comes from reasoning and from a prompt that frames the task as an iterative experiment; the description of the network has no measurable effect.

\subsection{A second controller}
\label{sec:replication}

The results so far come from one model. We repeat them with Qwen3.8-27B \citep{qwen2026}, an open-weight model from another family with 27.8 billion parameters, about one twentieth of those of the main controller. The design is matched: the same 36 combinations of target, initialization, and history condition, the same initial networks and first requests, the same system message, temperature, and seed rule. The second controller runs 500 valid updates with reasoning enabled and 500 with reasoning disabled, 200 in each reduced interface, and it answers the 400 requests of the feedback intervention of Section~\ref{sec:contingent}, which carry states of the main controller's trajectories. Appendix~\ref{app:replication} gives the settings, with those that differ in Table~\ref{tab:replicationsettings}, and the full results; Table~\ref{tab:replication} places the two controllers side by side over the same windows.

\begin{table}[t]
\caption{The main controller and the second controller on the same 18 starts in both history conditions. Rows of the first block use the first 500 valid updates with the full interface and reasoning enabled; the other blocks repeat the intervention of Section~\ref{sec:contingent}, the reasoning comparison of Section~\ref{sec:nothinking}, and the minimal prompt of Section~\ref{sec:ablations}. All quantities are defined as in those sections; step lengths are Euclidean, over the updates that change the weights.}
\label{tab:replication}
\begin{center}\small
\begin{tabular}{lcc}
\toprule
 & Main controller & Second controller \\
\midrule
\multicolumn{3}{l}{\emph{Full interface, reasoning enabled, 500 updates}} \\
Trajectories with $L_{501}<L_1$ (of 36) & 36 & 36 \\
Trajectories with a record in every block of 100 updates (of 36) & 36 & 36 \\
Updates that lower the loss & 73.8\% & 64.3\% \\
Updates that set a record & 58.2\% & 44.5\% \\
Reversal after a loss rise & 99.6\% & 97.3\% \\
Reversal after a loss fall & 10.5\% & 2.0\% \\
Exact return to the preceding vector after a rise & 19.5\% & 1.4\% \\
Improvement after update 50 carried by streaks & 67.0\% & 48.5\% \\
Median step ratio inside single-weight streaks & 1.25 & 1.00 \\
Loss-lowering single-weight steps for which twice the step is better & 55.2\% & 65.6\% \\
Loss spikes above tenfold (repaired within three evaluations) & 9 (9) & 21 (18) \\
Invalid replies & 0.3\% & 11.9\% \\
\midrule
\multicolumn{3}{l}{\emph{Feedback intervention, 200 states: reversal when shown a rise / a fall}} \\
All replies; a reversal changes that weight alone & 67.0\% / 7.5\% & 22.5\% / 4.0\% \\
Replies that change that weight alone & 93.7\% / 11.5\% & 91.8\% / 8.2\% \\
All replies; a reversal may change other weights too (post hoc) & 89.0\% / 15.5\% & 80.5\% / 17.0\% \\
\midrule
\multicolumn{3}{l}{\emph{Reasoning disabled, 500 updates}} \\
Best loss relative to reasoning enabled & 5.03 & 3.63 \\
Replies that return the current weights & 61.9\% & 25.5\% \\
Reversal after a loss rise & 97.6\% & 76.1\% \\
\midrule
\multicolumn{3}{l}{\emph{Minimal prompt, 200 updates}} \\
Replies that return the current weights & 46.2\% & 0.7\% \\
Best loss relative to the full interface & 1.16 & 1.48 \\
Median step length, full interface $\to$ minimal prompt & 0.050 $\to$ 0.028 & 0.100 $\to$ 0.010 \\
Updates on the output layer only, full interface $\to$ minimal prompt & 55.9\% $\to$ 73.4\% & 62.7\% $\to$ 79.8\% \\
 
\bottomrule
\end{tabular}
\end{center}
\end{table}

\emph{The feedback-driven descent recurs.} With the second controller the loss ends below its initial value in all \val{s19:second controller: trajectories with L 501 < L 1 of 36} trajectories, and every trajectory sets new records in every block of 100 updates. Its first proposal raises the loss in \val{s19:second controller: starts at which the first proposal raises the loss of 36} of the 36 trajectories, and after 50 updates it is below a derivative-free method in \val{s19:second controller, Ledger at Q=51: paired comparisons with derivative-free methods won of 162} (\Ledger) and \val{s19:second controller, Ledger+5 at Q=51: paired comparisons with derivative-free methods won of 162} (\LedgerFive) of the 162 paired comparisons of Section~\ref{sec:budget}; in those trajectories the lead is built entirely by the updates that follow. After a single-coordinate step that raises the loss, the next step on the same coordinate reverses in \val{s19:second controller: reversal after a rise}\% of cases, against \val{s19:second controller: reversal after a fall}\% after a step that lowers it. The intervention moves its replies in the same direction as those of the main controller, by \val{s19:intervention: difference in reversal rate, mean over the six initializations points} percentage points (95\% interval over the six initializations \val{s19:intervention: interval of the difference, lower points}--\val{s19:intervention: interval of the difference, upper points}) when a reversal is counted only if the reply changes that coordinate alone, against \val{s16:difference in reversal rate, shown rise minus shown fall, mean over the six initializations points} points for the main controller. Shown a rise, the second controller tends to undo the step and to change further weights in the same reply; under the second, post hoc count of Section~\ref{sec:contingent} its rates are \val{s19:intervention, shown a rise: replies that move it against the preceding step, among all requests}\% when a rise is shown and \val{s19:intervention, shown a fall: replies that move it against the preceding step, among all requests}\% when a fall is shown, against \val{s16:shown a rise: replies that move it against the preceding step, among all requests}\% and \val{s16:shown a fall: replies that move it against the preceding step, among all requests}\% for the main controller. All \val{s19:second controller: updates with L q > 10 L q-1} loss spikes above tenfold are repaired, \val{s19:second controller: repaired within 3 evaluations} of them within three evaluations and the slowest after \val{s19:second controller: longest wait for a repair, in evaluations}. Their origin differs: a restored sign or position removes \val{s19:second controller: events removed by restoring the weights whose sign flipped} of them, against \val{s08:events removed by one of the two restorations} of the \val{s08:updates with L q > 10 L q-1} of the main study (Section~\ref{sec:recovery}), and most rewrite several weights at once (Appendix~\ref{app:replication}). Reasoning is needed here as well: with it disabled the best loss after 500 updates is \val{s19:second controller: geometric mean ratio of best loss, reasoning off over reasoning on} times that with reasoning.

\emph{The way a success is exploited differs.} The second controller also gains through streaks, and inside them it repeats steps of the same size (median ratio \val{s19:second controller: median ratio of a step to the preceding step in single-weight streaks} against \val{s19:main controller: median ratio of a step to the preceding step in single-weight streaks}). It rarely returns exactly to the preceding vector after a rise. Both differences are also present in the requests that list the fields in the order of the main study, the opening requests of every trajectory and a pilot trajectory of 912 updates; the later requests of the replication list the history first (Appendix~\ref{app:replication}). Under the minimal prompt it keeps proposing new points where the main controller stalls, and \val{s19:second controller, minimal prompt: updates that lower the loss}\% of its updates lower the loss, yet its best loss is \val{s19:second controller, minimal prompt: geometric mean ratio of best loss to the full interface} times that of the full interface: its steps shrink to about a tenth of their length and move toward the output layer, a shift that the remaining moves of the main controller share (Table~\ref{tab:replication}, Appendix~\ref{app:replication}). The guidance thus leads both models to larger steps and to experiments in the hidden layer, and it improves the result of both. Without reasoning the reversal rate of the second controller after a rise falls to \val{s19:second controller, reasoning off: reversal after a rise}\%, so the survival of error correction without reasoning that Section~\ref{sec:nothinking} reports is a property of the main controller. With reasoning enabled, the best loss of the second controller after 500 updates is \val{s19:geometric mean ratio of best loss after 500 updates, second controller over main controller} times that of the main controller in the geometric mean (95\% interval \val{s19:second over main: ratio interval, lower}--\val{s19:second over main: ratio interval, upper}).

Two models thus share the core of the loop: a descent that continues over hundreds of executed updates, a next step whose direction follows the returned loss, the repair of their own failures, and a dependence of progress on reasoning and on the guidance of the prompt. The expanding step, the exact return, the stall without guidance, and a reversal after a rise that survives without reasoning are specific to the main controller.

\section{Costs, implications, and limitations}
\label{sec:discussion}

\paragraph{Inference-only adaptation has substantial computational cost.}
Pooling the two conditions, each valid update uses a mean of \val{s02:combined: input tokens per valid update, in thousands} thousand input tokens and \val{s02:combined: output tokens per valid update, in thousands} thousand output tokens; the \Nall{} valid updates consume about \val{s02:total tokens of all valid updates, in billions} billion tokens in total. With a complete history of $d$-dimensional vectors, re-reading every vector at every step entails $O(dT^2)$ parameter entries over $T$ updates, so the cost of an update grows over the run while its gain shrinks (Figure~\ref{fig:blocks}). As an optimizer of this 25-parameter problem the LLM is most effective early in a run (Section~\ref{sec:budget}), which suggests a division of labor. In a handoff control that passes the best state to a numerical optimizer after at most 200 LLM updates, the hybrid reaches a lower loss than the full LLM run at \val{s10:adaptive handoff, Ledger, full budget: lower best loss than the full LLM run of 18} of 18 starts in \Ledger{} and \val{s10:adaptive handoff, Ledger+5, full budget: lower best loss than the full LLM run of 18} in \LedgerFive{} with \val{s10:adaptive handoff, Ledger, full budget: tokens of the prefix as a share of the full LLM run}\% and \val{s10:adaptive handoff, Ledger+5, full budget: tokens of the prefix as a share of the full LLM run}\% of the tokens, and it is lower than the numerical optimizer alone at \val{s10:adaptive handoff, Ledger, full budget: lower best loss than the full BOBYQA run of 18} and \val{s10:adaptive handoff, Ledger+5, full budget: lower best loss than the full BOBYQA run of 18} starts (Appendix~\ref{app:handoff}): it keeps the early progress of the LLM and saves the inference of the later updates.

\paragraph{What the observations suggest about learning actions.}
The controller combines general prior knowledge with a growing history to alter another model's weights: the returned loss determines the direction of its steps (Section~\ref{sec:contingent}), and its large gains come from streaks in which it enlarges the step until the loss rises, with no rule for step sizes or for backtracking written in the prompt or in the executor (Section~\ref{sec:streaks}). In the main controller the two halves of the behavior depend on reasoning to different degrees: the reversal after a loss rise is almost as frequent with reasoning disabled (\val{s14:reasoning off: reversal after a rise}\% against \val{s14:reasoning on: reversal after a rise}\%), whereas the enlargement of the step after a success needs it (median step ratio \val{s14:reasoning off: median ratio of a step to the preceding step in single-weight streaks} against \val{s14:reasoning on: median ratio of a step to the preceding step in single-weight streaks}). The second controller shares the feedback-driven core of the loop, with a smaller effect of the intervention, and builds a different procedure on it (Section~\ref{sec:replication}). Unconditional execution served this evaluation as a control; a loop built for use can add an acceptance test and a retained best point at no cost in evaluations, as the handoff above does.

\begin{figure}[t]
\centering
\includegraphics[width=\linewidth]{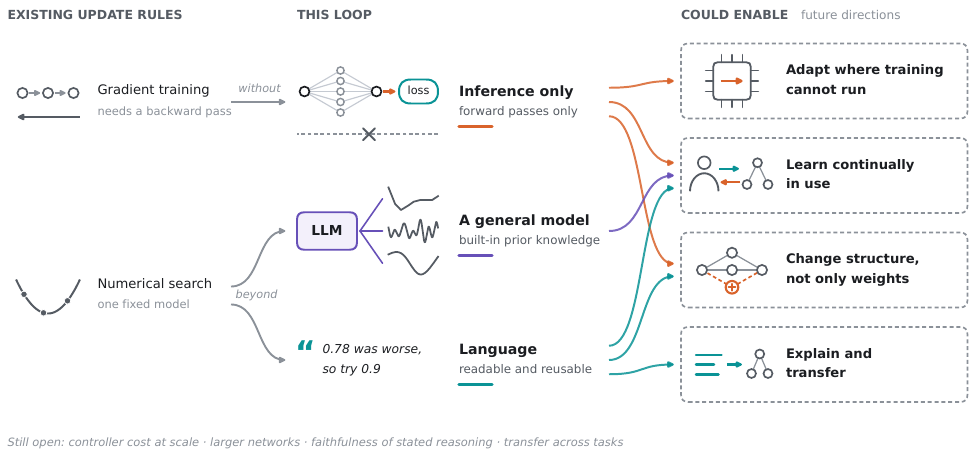}
\caption{The reasoning behind the outlook. Left: what existing update rules need or are limited to. Middle: three properties of the studied loop, drawn with material from this study, with their consequences. Right: four directions for future work, linked to the properties each rests on.}
\label{fig:outlook}
\end{figure}

\paragraph{Outlook.}
Three properties of the loop carry its interest beyond this benchmark (Figure~\ref{fig:outlook}). It is inference-only: the adapted model only runs forward, the property that allows zeroth-order methods to fine-tune language models within the memory of inference \citep{malladi2023}, and the computation moves to the controller. Its controller is a general model without step sizes or learning rates, whose design choice is the prompt (Section~\ref{sec:ablations}); one controller and one prompt served all three targets. Its updates are stated in language, so a proposed coordinate, a historical reference, or a final edit can be reconstructed and checked against the action (Sections~\ref{sec:streaks} and~\ref{sec:reasoning}, Appendix~\ref{app:review}); establishing that the model's internal computation depends on a recorded explanation requires interventions of the kind studied in CoT faithfulness research \citep{turpin2023,lanham2023}. These properties point to four directions for future experiments: adaptation where training cannot run, such as inference-only devices or systems with non-differentiable parts; adaptation that continues while a model is in use, with feedback arriving as outcomes \citep{lopezpaz2017}; proposals of structural or discrete changes, which lie outside a fixed-dimensional numerical search; and updates that are explained in words and carried across tasks as experience \citep{zhao2024}. The cost of controller inference and the size of the weight interface bound all of them. The controller re-reads the complete ledger at every step; a shorter representation of the history and a controller trained for this loop on recorded trajectories are the most direct next steps toward larger networks.

\paragraph{Limitations.}
The evidence comes from three fixed target instances, two models, and one 25-parameter architecture with a one-dimensional input. The horizon of \Wn{} updates, the same-state alternatives, the geometric diagnostics, and the review of reasoning records belong to the main controller; the second controller covers 500 updates, the horizon that its own context holds, and the three interventions. Six initializations characterize variation within a fixed target, and scaling across further targets, architectures, and model families remains open. Each trajectory is one sample of the controller at temperature 0.6, so the spread over the initializations contains the variation between samples. The prompt was fixed on one development target before the study (Appendix~\ref{app:request}) and is compared with one reduced wording; other wordings are untested. Both controllers run at the generation settings of the main study; other temperatures and reasoning efforts are untested. The interface ablations cover 200 updates per trajectory, the reasoning comparison 500, the feedback intervention states that follow a single-coordinate update with a loss change below 1\%, and the review of reasoning records 216 sampled updates. Same-state alternatives condition on the LLM's visited states and cover \val{s05:share of all valid updates covered}\% of the updates; geometric minima additionally use local examples. The loss returned to the controller is exact, a full-batch evaluation on fixed examples with the same value at every repetition; the reversal after a rise of less than 1\% and the three-point fits are measured under this condition. A loss with evaluation noise, such as a mini-batch loss or an episodic return, is the next setting to study: there a change smaller than the noise carries no reliable sign. Each numerical method runs with one recorded configuration shared across targets; a hyperparameter search for each method is an additional control.

\paragraph{Reproducibility.}
The \ifanonymous anonymous \fi supplement contains the saved trajectories of all runs of both controllers, the reply records and the sampled reasoning records, the analysis scripts that recompute the reported values, tables, and figure data from these files, and the code of the request construction, the loop, and the numerical methods. Appendix~\ref{app:snapshot} specifies what the snapshot includes and the recorded generation settings.\ifanonymous\else{} The data and the code of the experiments are available at \url{https://github.com/dishierweidu/llm-inference-as-a-learning-rule}.\fi

\section{Conclusion}

An LLM can occupy the place of the update rule in a training loop. Reading only weights and scalar losses, it rewrote the complete weight vector of a small network \Wn{} times in each of 36 trajectories; every proposal was executed, and the loss kept falling throughout, with new records in every block of 100 updates. The returned loss determines the direction of the next step: flipping the sign of the last loss change flips the reply. Reasoning turns that reaction into progress: with it the main controller keeps moving the same weights in the same direction with growing steps until the loss rises, a line search that it assembles from the ledger, and without it the model still reverses after a rise and otherwise mostly returns the weights it already has. The loop also withstands its own failures: all \val{s08:updates with L q > 10 L q-1} loss spikes above tenfold were repaired by the model within three evaluations. A second controller from another model family reproduces the descent, the repair of its spikes, and the need for reasoning, and the flipped loss moves its replies in the same direction with a smaller effect; the expanding step and the stall without guidance are properties of the main controller. The strongest numerical optimizers reach lower loss on all three targets at a small fraction of the cost, which sets the agenda for the controller side: shorter histories, better step selection, and larger networks. What the loop offers already is a different set of requirements: forward passes only on the adapted network, no gradient, step size, or learning rate, with the prompt as its design choice, one general model for every target, and a record in which each update can be read, replayed, and checked.

\subsubsection*{Broader Impact Statement}
This work studies an optimization interface on synthetic function-fitting problems and involves no human subjects or personal data. Its most direct cost is computational: the 36 main trajectories used about \val{s02:total tokens of all valid updates, in billions} billion tokens of LLM inference, while conventional optimizers reach comparable or lower losses on these problems with negligible computation and remain the economical choice wherever they apply. The scalar interface limits what the controller sees of the training data; loss values still carry information about the data, and the evaluator needs local access to every example, so privacy must be assessed for each application.

\ifanonymous\else
\subsubsection*{Acknowledgments}
This work was supported by the National Natural Science Foundation of China (Grant No.~62676345), the Guangdong Basic and Applied Basic Research Foundation (Grant No.~2026A1515011579), the HKUST-HKUST(GZ) 1+1+1 Joint Funding Program (Grant No.~C\_2025\_031), and the Guangzhou-HKUST(GZ) Joint Funding Program (Grant No.~2023A03J0008), Education Bureau of Guangzhou Municipality. This work was also supported by Jiangsu Industrial Technology Research Institute (JITRI) and Wuxi National High-Tech District (WND).
\fi

\bibliography{references}
\bibliographystyle{tmlr}

\appendix
\section{Fixed objectives, data, and network states}
\label{app:objectives}

\subsection{Target construction and random-number streams}

The three objectives are single, independently drawn instances of three function families. Let $x\in[-1,1]$ and let $r$ denote an unnormalized target. For A, draw nine independent standard-normal heights at $u_i=-1+i/4$, $i=0,\dots,8$. Apply the synchronous smoothing rule
\[
h_i\leftarrow\tfrac14h_{i-1}+\tfrac12h_i+\tfrac14h_{i+1},\qquad i=1,\dots,7,
\]
twice, holding both endpoints fixed. Between neighboring knots, use
\[
r_A(x)=(1-t)h_i+th_{i+1},\qquad t=4(x-u_i).
\]
The other two targets are
\begin{align}
r_B(x)&=d+\sum_{j=1}^{6}\bigl\{a_j\sin(\pi k_jx+\phi_j)+b_j\cos(\pi k_jx+\phi_j)\bigr\},\\
r_C(x)&=d+\sum_{j=1}^{12}v_j\tanh(u_jx+b_j).
\end{align}
For B, draw $k,a,b,\phi,d$ in that order: $k_j$ is uniform on $\{1,\dots,7\}$ with replacement; $a_j,b_j\sim\mathcal N(0,0.35^2)$; $\phi_j\sim U[0,2\pi)$; and $d\sim\mathcal N(0,0.1^2)$. For C, draw independent zero-mean Gaussian values in the order $u,b,v,d$, with standard deviations $1.2$, $0.4$, $1/\sqrt{12}$, and $0.1$, respectively.

For each task seed $s_f$, a generator seeded with $s_f+7956$ produces the coefficients. A separate generator seeded with $s_f+1000$ produces, in order, a 4,096-point normalization reference set, a 512-point adaptation set, and a 512-point test set. Within each set, inputs are drawn from $U[-1,1)$ before independent standard-normal noise of matching shape is drawn. The reference set also consumes its noise draw, although normalization uses only its noise-free outputs. With the reference mean $\mu$ and population standard deviation $\sigma$, floored at $10^{-6}$, define
\[
g(x)=\frac{r(x)-\mu}{\sigma},\qquad y=g(x)+0.03\epsilon,\qquad \epsilon\sim\mathcal N(0,1).
\]
All subsequent evaluations reuse these inputs and labels. In the archived arrays, the names \texttt{train}, \texttt{val}, and \texttt{test} denote the normalization reference, adaptation, and independent test sets, respectively. The controller receives none of these arrays, the input distribution, the noise level, or the target expression. Table~\ref{tab:seeds} lists the seeds and normalization constants, and Tables~\ref{tab:coeffab} and~\ref{tab:coeffc} the coefficients.

\begin{table}[h]
\caption{Target seeds and normalization constants. Coefficient and data seeds are separate; all values below are fixed across methods.}
\label{tab:seeds}
\begin{center}
\begin{tabular}{lccccc}
\toprule
Target & Task seed & Coefficients & Data & $\mu$ & $\sigma$ \\
\midrule
A & 620101 & 628057 & 621101 & 0.305509686 & 0.254598856 \\
B & 620102 & 628058 & 621102 & $-$0.016323552 & 1.193136334 \\
C & 620103 & 628059 & 621103 & $-$0.479069501 & 0.156621277 \\
\bottomrule
\end{tabular}
\end{center}
\end{table}

\begin{table}[h]
\caption{Coefficients of A (left) and B (right). The B offset is $d=0.0004907947$. Displayed values are rounded; the accompanying coefficient file retains the exact float32 values used in replay.}
\label{tab:coeffab}
\begin{center}
\begin{tabular}{cc@{\hspace{2.5em}}cccc}
\toprule
\multicolumn{2}{c}{A: smoothed heights} & \multicolumn{4}{c}{B: Fourier coefficients} \\
\cmidrule(r{2.5em}){1-2}\cmidrule{3-6}
$u_i$ & $h_i$ & $k_j$ & $a_j$ & $b_j$ & $\phi_j$ \\
\midrule
$-$1.00 & 1.1123234 & 3 & 0.4840659 & $-$0.8097669 & 0.1951500 \\
$-$0.75 & 0.2078195 & 7 & $-$0.3614539 & 0.3936974 & 4.6405888 \\
$-$0.50 & $-$0.1694152 & 4 & $-$0.3942330 & $-$0.2666460 & 0.5862844 \\
$-$0.25 & 0.0351479 & 6 & 0.6669000 & 0.3183766 & 2.2423882 \\
0.00 & 0.2960244 & 6 & 0.0968329 & 0.5715246 & 0.7541665 \\
0.25 & 0.3975279 & 4 & 0.1721524 & 0.3784864 & 5.5195022 \\
0.50 & 0.3920578 & -- & -- & -- & -- \\
0.75 & 0.3873917 & -- & -- & -- & -- \\
1.00 & 0.6200022 & -- & -- & -- & -- \\
 
\bottomrule
\end{tabular}
\end{center}
\end{table}

\begin{table}[h]
\caption{Twelve-unit teacher coefficients for C, with offset $d=-0.0715929493$. The adapted network has eight ReLU units; the teacher has twelve tanh units.}
\label{tab:coeffc}
\begin{center}
\begin{tabular}{cccc}
\toprule
$j$ & $u_j$ & $b_j$ & $v_j$ \\
\midrule
1 & 0.5782542 & $-$0.1127000 & 0.5666773 \\
2 & $-$0.0665336 & $-$0.8982050 & $-$0.0445466 \\
3 & 0.0838054 & 0.6185471 & 0.2317111 \\
4 & $-$1.3718760 & 0.5225797 & $-$0.2143122 \\
5 & 0.6480837 & $-$0.2642943 & 0.1411096 \\
6 & 0.0512095 & $-$0.0159699 & 0.3434651 \\
7 & 0.2084959 & 0.2112714 & 0.4626898 \\
8 & $-$2.0447609 & $-$0.4708202 & 0.1506271 \\
9 & $-$0.1612209 & 0.0862430 & 0.4953542 \\
10 & 1.1491817 & 0.1892552 & $-$0.1902248 \\
11 & $-$2.0686040 & $-$0.0688759 & 0.5302647 \\
12 & 0.3401343 & $-$0.6386119 & 0.8487008 \\
 
\bottomrule
\end{tabular}
\end{center}
\end{table}

\subsection{Network architecture and initialization}

The adapted network is
\[
f_\theta(x)=c+\sum_{j=0}^{7}v_j\max(0,w_jx+b_j),\qquad \theta=(w_0,\dots,w_7,b_0,\dots,b_7,v_0,\dots,v_7,c)\in\mathbb R^{25}.
\]
Adapted-network parameter references are zero-based. The initialization seeds are 42, 231, 232, 233, 234, 235, shared across targets and methods. Data and initial weights were generated with PyTorch 2.11.0 \citep{paszke2019} on a single CPU thread in float32. For each initialization seed, instantiate both linear layers first; then, in layer order, replace their weights with fan-in Kaiming-normal initialization using the ReLU gain \citep{he2015}, and set their biases to zero. Instantiation before reinitialization matters because it consumes random numbers. The supplied float32 arrays define the exact replay states.

\subsection{A finite-sample capacity check}
\label{app:capacity}

Eight one-dimensional ReLU units have at most eight bends and hence at most nine affine pieces. Sort the 512 adaptation inputs. Let $C(i,j)$ be the minimum residual sum of squares when a line is fitted to observations $i,\dots,j$, allowing singleton segments. The recurrence
\[
D_{k,j}=\min_{k-1\le m<j}\{D_{k-1,m}+C(m+1,j)\},\qquad D_{0,0}=0,
\]
with infeasible states set to $+\infty$, gives the best nine-segment fit when continuity between segments is relaxed. This larger function class yields the lower bound $D_{9,512}/512\le\inf_\theta L(\theta)$. The calculation was performed in float64 and checked by separate least-squares fits on the selected segments. Replacing the noisy labels by $g(x)$ at the same inputs separates this approximation limit from label noise. Table~\ref{tab:bounds} also reports attained upper bounds; its A entry comes from a separate long Adam run. A constant predictor fitted to the adaptation labels has MSE 1.048177, 1.066200, and 1.027057 on A, B, and C; Section~\ref{sec:trajectories} uses these values as a reference scale.

\begin{table}[h]
\caption{Finite-sample lower and attained upper bounds on adaptation MSE. ``Noise-free'' uses $g(x_i)$ at the same 512 inputs. The A upper bound uses a separate long run.}
\label{tab:bounds}
\begin{center}
\begin{tabular}{lcccl}
\toprule
Target & Noise-free lower & Noisy lower & Attained upper & Run and evaluation \\
\midrule
A & $<10^{-12}$ & 0.000838 & 0.000895 & Adam, seed 42, $Q=39{,}605$ \\
B & 0.089865 & 0.090898 & 0.366493 & L-BFGS, seed 231, $Q=522$ \\
C & 0.000121 & 0.000863 & 0.000918 & L-BFGS, seed 231, $Q=438$ \\
\bottomrule
\end{tabular}
\end{center}
\end{table}

\clearpage
\section{Controller interface and execution protocol}
\label{app:interface}

\subsection{Recorded request fields and generation settings}
\label{app:request}

The requested model identifier is \texttt{deepseek-ai/DeepSeek-V4.1-Flash-1017} \citep{deepseek2026v41flash}. The recorded settings are temperature 0.6, \texttt{reasoning\_effort=low}, \texttt{thinking=\{"type":"enabled"\}}, and \texttt{stream=false}. The request for reply number $T$ supplies seed $10^5s+T-1$, where $s$ is the network initialization seed. These fields specify the recorded inference settings of the LLM controller.

\paragraph{Request content.}
Each request contains a system message and a JSON-serialized user message with protocol identifier \texttt{complete\_point\_memory\_v1}. The user message includes the zero-based \texttt{decision\_index}, the architecture, the parameter schema, the currently executed parameters and their measured loss, and all permitted previously evaluated parameter--loss pairs. Parameter names and shapes are given in Table~\ref{tab:schema}.

\begin{table}[h]
\caption{Serialized parameter schema and its correspondence to the flattened weight vector.}
\label{tab:schema}
\begin{center}
\begin{tabular}{llcc}
\toprule
JSON key & Shape & Meaning & Flat indices \\
\midrule
\texttt{network.0.weight} & [8, 1] & $w_j$ & 0--7 \\
\texttt{network.0.bias} & [8] & $b_j$ & 8--15 \\
\texttt{network.2.weight} & [1, 8] & $v_j$ & 16--23 \\
\texttt{network.2.bias} & [1] & $c$ & 24 \\
\bottomrule
\end{tabular}
\end{center}
\end{table}

The \texttt{architecture} field has the same content in every request of the main study:
\begin{quote}\small\ttfamily
"activation": "relu", "hidden\_units": 8, "objective": "mean\_squared\_error",\\
"forward\_rule": "prediction = c + sum\_i v\_i * max(0, w\_i * u + b\_i)",\\
"symbolic\_input\_note": "u is a symbolic input, not an observed data value; its distribution is unknown.",\\
"roles": \{"w": "network.0.weight[:,0]", "b": "network.0.bias", "v": "network.2.weight[0,:]", "c": "network.2.bias[0]"\},\\
"structural\_fact": "With all hidden biases zero, all bends are at zero; changing hidden biases can move bends."
\end{quote}
The structural fact is general knowledge about this architecture. It is relevant at the start of a run, because the initialization sets all hidden biases to zero, so that every bend of the initial network lies at the origin.

The additional \texttt{current\_network\_structure} field is derived only from the supplied weights. It gives a hinge representation of the prediction network, its left and right affine terms, bend locations, hinge coefficients, unit identifiers, and activation directions. For $w_j\ne0$, the bend is $-b_j/w_j$ and the right-facing hinge coefficient is $v_j|w_j|$. Equal bends are combined. A zero input weight contributes the constant $v_j\max(0,b_j)$. The representation is constructed with rational arithmetic from the serialized parameter values and displayed as float64. Terms are listed in the order of their bends. It contains no target samples, target-derived gradients, or proposed update direction, and the same quantities can be computed by the controller from the weights.

\paragraph{Reduced interfaces and reasoning mode.}
The three variants of Section~\ref{sec:ablations} change the request as follows. \emph{No structural description} omits \texttt{current\_network\_structure} and keeps everything else. \emph{Minimal prompt} keeps the structural description, omits \texttt{structural\_fact} from the architecture field, and replaces the system message by
\begin{quote}\small
Choose the next complete neural-network parameter vector to minimize the reported mean squared error. hidden\_from\_llm: raw data, labels, target formulas and explicit gradients. Return exactly one JSON object with the single key new\_parameters. Include every parameter name in parameter\_schema, with numeric arrays of the declared shapes. Return no other text.
\end{quote}
\emph{Both removed} combines the two changes. In \LedgerFive{} the recent exchanges of a variant are its own. The reasoning-off runs of Section~\ref{sec:nothinking} use the full interface with \texttt{thinking=\{"type":"disabled"\}} and no reasoning-effort field. The supplement contains the first request of one trajectory for each variant and the code that constructs every request described in this appendix.

\paragraph{History conditions.}
\Ledger{} receives the complete numerical ledger. \LedgerFive{} additionally receives up to five recent exchanges, including prior requests, final submitted JSON, and execution outcomes. Duplicate numerical ledgers in these prior requests are replaced by an exact prefix reference to the current ledger. The common prior system message is stored once. Recorded reasoning text is retained for analysis; this history condition replays final outputs only. Both conditions reuse the first request and reply, then accumulate their own histories.

\paragraph{Common system message.}
The following is the common system message before the \LedgerFive{} history note; line breaks are retained.

{\small
\begin{verbatim}
You are choosing the next complete neural-network parameter vector.
hidden_from_llm: raw data, labels, target formulas and explicit gradients.
You receive only architecture, the current measured point, and permitted prior
measured points. Each loss belongs to the parameters in that same point.
No input distribution, noise level or global attainable loss is known.
Do not reconstruct a hidden target formula before acting. Use the available
measurements to choose one useful next experiment, then submit it.
All parameters and biases are editable. Finite uphill and tied proposals are
executed, with no automatic rollback, clipping, probes or numerical directions.
A good fit within one restricted parameter family is not proof of a global
optimum. If repeated output rescaling stops helping, other layers and offsets
remain available for experiments. Choose their values yourself.
Minimize the reported mean squared error. Smaller numeric loss is better.
You may choose an uphill experiment to gain useful information; distinguish that
purpose from an observed improvement. No candidate is generated by the executor.
Return exactly one JSON object with the single key new_parameters.
Its value must contain every parameter name in parameter_schema, with numeric
arrays of the exact declared shapes. Return no Markdown or text outside JSON.
Use the final assistant content for this JSON; private reasoning is not output.
\end{verbatim}
}

\paragraph{How the prompt was fixed.}
The prompt was fixed before the targets and initializations of the study were drawn. Its strategy sentences were written during development on a single further target, another draw of the piecewise-linear construction of A, from one initialization that is separate from the six of the study; the development runs on that start used the main controller and two other models. On that start four request variants were compared over at most 40 replies each (with and without the structural description, crossed with the recorded history present or absent), and the variant with both was continued. Between development and the study only the submission instructions changed: the final JSON message replaced a tool call, and one sentence was dropped (Appendix~\ref{app:pilot} quotes it). Targets A, B, and C and the six initialization seeds were drawn afterwards. All 36 first requests carry the system message above, no reply on A, B, or C entered the choice of the prompt, and the replication of Appendix~\ref{app:replication} uses the same message. The reduced interfaces of Section~\ref{sec:ablations} were written later, as one set, and each was run once.

\subsection{State transitions and evaluation indices}

A valid reply contains a single \texttt{new\_parameters} object with all four tensors. The executor casts the values to float32, loads the full parameter vector, and evaluates
\[
L(\theta)=\frac{1}{512}\sum_{i=1}^{512}\bigl(f_\theta(x_i)-y_i\bigr)^2.
\]
Every finite executable proposal becomes the next state, including uphill, tied, and previously evaluated proposals. The executor's only operations are loading the submitted weights and evaluating them. An invalid reply leaves the current state unchanged and consumes no target evaluation. Its recorded token usage still contributes to inference cost.

Evaluation index $q=1$ denotes the initial network. The analysis window then contains \Wn{} valid updates, ending at $Q=\Qn$. Reply number $T$ includes invalid replies and can therefore differ from the evaluation index. The request's decision index is $T-1$; numerical ledger point identifiers count evaluated points from zero. We define $B_Q=\min_{1\le q\le Q}L_q$ and select the earliest evaluated state attaining $B_Q$. A material new record at evaluation $q$ requires
\[
L_q<B_{q-1}-\tau(B_{q-1}),\qquad \tau(b)=\max(10^{-10},10^{-6}|b|).
\]
The 36 trajectory records contain \Nall{} valid updates and \val{s02:invalid replies} invalid replies: \val{s02:invalid replies of kind length} length-truncated replies, \val{s02:invalid replies of kind shape} tensor-shape failures, \val{s02:invalid replies of kind json} JSON syntax failures, and \val{s02:invalid replies of kind type} reply that gives a number as a string. The \val{s02:reply records in the 36 windows} response entries count the shared first reply once in each history condition, so they correspond to 18 fewer distinct model requests. Independent parsing of the valid submissions agrees bit for bit with the executed weight vectors for all \Nall{} updates. The two state records originate from the same execution process.

\clearpage
\section{Numerical methods and query accounting}
\label{app:methods}

\subsection{Method configurations}

All methods use the same fixed adaptation set and initialization for a given target--seed pair. The thirteen conditions comprise the two LLM histories, nine scalar-feedback numerical methods, and two methods with access to local gradients. Table~\ref{tab:configs} gives the recorded numerical configurations. They are shared across the three targets, and the supplement contains their implementation.

The three coordinate methods maintain a current center and an amplitude for each coordinate. Each local iteration evaluates the two points at $\pm h$ from the center. The two quadratic methods fit the current point and these probes using the positions actually written in float32; for positive curvature, they additionally evaluate the vertex restricted to $\pm2h$. Pattern search uses only the two probes. The earliest lowest-loss evaluated point becomes the next center. Amplitudes start at 0.1, halve after no improvement, and increase by a factor of 1.5 after improvement with displacement at least $0.9h$; otherwise they remain unchanged. Amplitudes are restricted to $[10^{-5},2]$. The cyclic schedules follow the 25 serialized coordinates. The randomized schedule permutes the coordinates once per block of 25 local iterations, using a fixed generator associated with the target and initialization. A run stops when it has used \Qc{} target evaluations, even when the last local iteration is incomplete.

TuRBO-1 is the one method that needs a bounded domain. The domain is the box of half-width 3 around the initial network in every coordinate, scaled to the unit cube, and the Gaussian process models $\log_{10}$ of the loss, standardized at every iteration: the losses evaluated in one run span a factor of at least \val{s20:TuRBO-1, half-width 3: smallest ratio of the highest to the lowest loss evaluated in one run}. The other settings are those of the reference implementation for a batch size of one \citep{eriksson2019}: an initial design of $2d=50$ points, here the initial network and 49 scrambled Sobol points; a Mat\'ern-5/2 kernel with one lengthscale per coordinate, refitted at every iteration by 50 Adam steps; Thompson sampling over 2,500 candidates in the trust region, each of which differs from the incumbent in a given coordinate with probability 0.8; a side length of 0.8 that doubles, up to 1.6, after three consecutive successes and halves after 25 consecutive failures, where a success improves the best loss by more than 0.1\%; and a restart from a new design when the side length falls below $0.5^7$. Appendix~\ref{app:bayesopt} reports two further half-widths and Bayesian optimization with a global surrogate.

\begin{table}[h]
\caption{Method configurations. The amplitudes of the coordinate methods and the query accounting are specified in the text.}
\label{tab:configs}
\begin{center}\small
\begin{tabularx}{\linewidth}{@{}llY@{}}
\toprule
Method & Feedback & Configuration \\
\midrule
\Ledger{} / \LedgerFive & Scalar loss & Recorded generation settings and complete-vector interface are specified in Appendix~\ref{app:interface}; the conditions differ only in recent exchange replay. \\
Cyclic quadratic & Scalar loss & Two probes and, for positive curvature, a clipped interpolating vertex; cyclic coordinate order. \\
Random quadratic & Scalar loss & The same local rule; a new coordinate permutation per 25 local iterations. \\
Coordinate pattern & Scalar loss & Two probes per coordinate; no fitted vertex; cyclic order. \\
BOBYQA & Scalar loss & NLopt 2.11.0 \citep{johnson2007nlopt}; unbounded $\mathbb R^{25}$; initial coordinate radius 0.1; $2d+1=51$ interpolation points; no main-run restarts. \\
NES & Scalar loss & 12 isotropic Gaussian probes, scale 0.05, learning rate 0.01; standardize negative-loss fitness by its sample standard deviation; compare the proposed mean with the current point. \\
SPSA & Scalar loss & A Rademacher perturbation pair with $a_k=0.1/k^{0.602}$ and $c_k=0.1/k^{0.1505}$; also evaluate the updated candidate. \\
CMA-ES & Scalar loss & pycma 4.4.4 \citep{hansen2019pycma}; population 13; initial scale 0.1; active covariance updates. \\
Local random & Scalar loss & Isotropic Gaussian perturbation with standard deviation 0.05 around the incumbent; retain the lower-loss point. \\
TuRBO-1 & Scalar loss & GPyTorch 1.15.2 \citep{gardner2018}; reference hyperparameters for batch size one; box of half-width 3 around the initial network; Gaussian process on $\log_{10}$ of the loss. \\
Adam & Local gradient & Initial learning rate 0.01; plateau-based decay to $10^{-7}$. \\
L-BFGS & Local gradient & True gradients and strong-Wolfe line search \citep{liu1989}. \\
\bottomrule
\end{tabularx}
\end{center}
\end{table}

\subsection{Performance readout and physical operations}

Every candidate passed to the adaptation objective counts as one query: this includes population members, both members of a perturbation pair, line-search probes, and repeated points. Looking up a previously recorded loss requires no new query; explicitly evaluating that same point does. All evaluated probes are eligible for $B_Q$, including probes from an unfinished final generation. Numerical methods may retain a better previously evaluated center, so their selected output can differ from their last probe. Performance comparisons uniformly use the best evaluated loss $B_{\Qn}$. Table~\ref{tab:endpoints} provides the full endpoint context.

\begin{table}[h]
\caption{Physical operations summed over 18 runs per condition. Distinct parameter states are deduplicated within each run. Example forwards count the adaptation examples passed to the objective.}
\label{tab:operations}
\begin{center}
\begin{tabular}{lcccc}
\toprule
Method & Objective calls & Distinct states & Example forwards & Backward calls \\
\midrule
\Ledger & 25,218 & 22,301 & 12,911,616 & 0 \\
\LedgerFive & 25,218 & 22,499 & 12,911,616 & 0 \\
Cyclic quadratic & 25,218 & 25,177 & 12,911,616 & 0 \\
Random quadratic & 25,218 & 25,196 & 12,911,616 & 0 \\
Coordinate pattern & 25,218 & 25,218 & 12,911,616 & 0 \\
BOBYQA & 25,218 & 25,218 & 12,911,616 & 0 \\
NES & 25,218 & 25,218 & 12,911,616 & 0 \\
SPSA & 25,218 & 25,218 & 12,911,616 & 0 \\
CMA-ES & 25,218 & 25,218 & 12,911,616 & 0 \\
Local random & 25,218 & 25,218 & 12,911,616 & 0 \\
TuRBO-1 & 25,218 & 25,218 & 12,911,616 & 0 \\
Adam & 25,218 & 25,218 & 12,911,616 & 25,200 \\
L-BFGS & 25,218 & 2,660 & 12,911,616 & 20,886 \\
 
\bottomrule
\end{tabular}
\end{center}
\end{table}

Table~\ref{tab:operations} counts adaptation-objective calls within the comparison window. Distinct states are counted within each trajectory and then summed. Held-out evaluations of the LLM runs are made by the evaluator for monitoring and stay outside the adaptation-query budget. Gradient calls, model inference, and diagnostic operations are accounted for separately from queries.

\paragraph{Executed and best evaluated network.}
For the LLM, the best evaluated network and the executed network nearly coincide. At the end of the window the executed network is itself the best evaluated one in \val{s02:LLM trajectories whose executed network at the end is the best evaluated one of 36} of the 36 trajectories and within 1\% of it in \val{s02:LLM trajectories whose executed loss at the end is within 1 percent of the best evaluated loss of 36}; the largest excess is \val{s02:largest excess of the executed loss at the end over the best evaluated loss}\%. Over the whole run the executed loss lies within 1\% of the best loss so far at \val{s02:evaluations at which the executed loss is within 1 percent of the best loss so far}\% of the evaluations. The comparison by $B_Q$ thus describes, within these margins, the network that the loop holds at the end.

\paragraph{Stage and threshold summaries.}
Let $t=q-1$ count updates after initialization. For $a<t\le b$, average best-so-far progress in percentage points of the initial loss is
\[
P_{a,b}=\frac{100(B_{a+1}-B_{b+1})}{(b-a)L_1}.
\]
Table~\ref{tab:blocks} reports this quantity for every block of 100 updates. Table~\ref{tab:wins} counts, for every numerical method and at nine evaluation budgets, the starts at which each LLM condition has the lower best loss; Figure~\ref{fig:early} shows the early curves, and Table~\ref{tab:blockends} lists the mean best loss of the LLM conditions at the end of every block of 100 updates. Table~\ref{tab:crossing} reports the first crossing of fixed fractions of $L_1$; a run that stays above a fraction is retained with its cost capped at \Wn{} updates.

\figfull{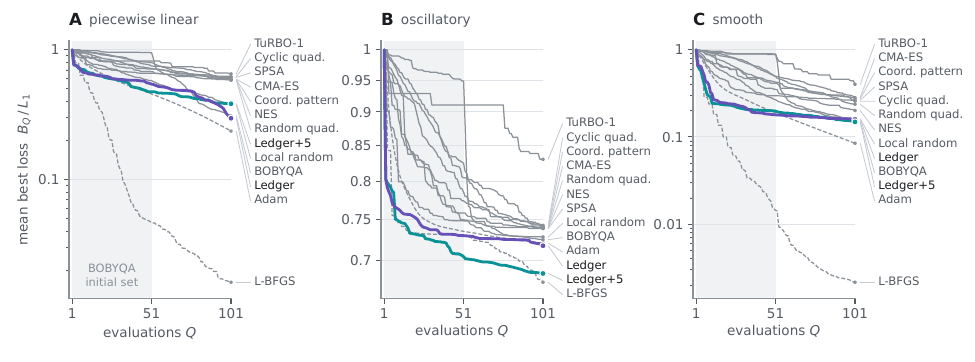}{Early best-loss curves over the first 100 evaluations, normalized per initialization and then averaged over six starts. The two LLM conditions are drawn in color and the numerical methods in gray; the 51 evaluations of BOBYQA's initial interpolation set are marked. Every evaluation counts, including probes that leave the incumbent unchanged.}{fig:early}

\begin{table}[h]
\caption{Starts (of 18) at which \Ledger{} / \LedgerFive{} has a lower best loss than each numerical method after $Q$ evaluations.}
\label{tab:wins}
\begin{center}\small
\begin{tabular}{l*{9}{c}}
\toprule
 & \multicolumn{9}{c}{Evaluations $Q$} \\
\cmidrule(lr){2-10}
Method & 51 & 101 & 201 & 401 & 601 & 801 & 1,001 & 1,201 & 1,401 \\
 
\midrule
Cyclic quadratic & 16/17 & 15/17 & 16/15 & 11/10 & 7/8 & 7/7 & 5/5 & 5/6 & 7/6 \\
Random quadratic & 17/16 & 15/16 & 16/13 & 12/11 & 10/10 & 8/8 & 7/8 & 7/8 & 7/7 \\
Coordinate pattern & 16/16 & 15/15 & 16/11 & 10/9 & 8/8 & 8/6 & 5/5 & 5/6 & 6/6 \\
BOBYQA & 18/18 & 10/10 & 5/6 & 4/4 & 3/2 & 4/2 & 3/2 & 3/2 & 3/2 \\
NES & 16/16 & 17/16 & 17/17 & 15/13 & 18/17 & 17/17 & 17/18 & 16/17 & 16/17 \\
SPSA & 16/17 & 17/17 & 18/18 & 18/18 & 18/18 & 18/18 & 18/18 & 18/18 & 18/18 \\
CMA-ES & 13/17 & 16/17 & 17/14 & 16/12 & 14/12 & 11/13 & 11/12 & 10/11 & 10/12 \\
Local random & 10/13 & 14/12 & 11/11 & 8/9 & 9/8 & 7/7 & 6/6 & 6/7 & 8/8 \\
TuRBO-1 & 18/18 & 18/18 & 14/14 & 7/7 & 6/6 & 6/6 & 7/7 & 7/8 & 10/10 \\
Adam & 10/10 & 7/6 & 5/4 & 4/4 & 3/3 & 4/4 & 4/4 & 5/4 & 5/4 \\
L-BFGS & 4/4 & 3/4 & 1/0 & 0/0 & 0/0 & 1/0 & 1/0 & 2/0 & 2/0 \\
 
\bottomrule
\end{tabular}
\end{center}
\end{table}

\begin{table}[h]
\caption{Mean best adaptation MSE over the six initializations at the end of every block of 100 valid updates.}
\label{tab:blockends}
\begin{center}\small
\begin{tabular}{rcccccc}
\toprule
 & \multicolumn{2}{c}{A} & \multicolumn{2}{c}{B} & \multicolumn{2}{c}{C} \\
\cmidrule(lr){2-3}\cmidrule(lr){4-5}\cmidrule(lr){6-7}
$Q$ & \Ledger & \LedgerFive & \Ledger & \LedgerFive & \Ledger & \LedgerFive \\
\midrule
101 & 0.4171 & 0.5091 & 0.9811 & 0.9334 & 0.2312 & 0.2461 \\
201 & 0.2545 & 0.3556 & 0.9159 & 0.9023 & 0.1498 & 0.1704 \\
301 & 0.1770 & 0.3056 & 0.8841 & 0.8821 & 0.1230 & 0.1431 \\
401 & 0.1381 & 0.2680 & 0.8641 & 0.8653 & 0.1046 & 0.0928 \\
501 & 0.1110 & 0.1897 & 0.8517 & 0.8521 & 0.0859 & 0.0662 \\
601 & 0.0754 & 0.1658 & 0.8320 & 0.8483 & 0.0741 & 0.0571 \\
701 & 0.0648 & 0.1429 & 0.8218 & 0.8426 & 0.0690 & 0.0491 \\
801 & 0.0577 & 0.0975 & 0.8109 & 0.8360 & 0.0650 & 0.0407 \\
901 & 0.0525 & 0.0685 & 0.8035 & 0.8332 & 0.0629 & 0.0374 \\
1,001 & 0.0480 & 0.0633 & 0.7988 & 0.8293 & 0.0597 & 0.0319 \\
1,101 & 0.0438 & 0.0545 & 0.7907 & 0.8270 & 0.0584 & 0.0297 \\
1,201 & 0.0412 & 0.0454 & 0.7860 & 0.8251 & 0.0565 & 0.0274 \\
1,301 & 0.0361 & 0.0425 & 0.7764 & 0.8223 & 0.0550 & 0.0259 \\
1,401 & 0.0340 & 0.0389 & 0.7708 & 0.8189 & 0.0541 & 0.0251 \\
 
\bottomrule
\end{tabular}
\end{center}
\end{table}

\begin{table}[h]
\caption{First-crossing costs for reductions relative to the initial loss. The median uses the runs that reach half of the initial loss; the mean includes all 18 runs, with the others capped at \Wn{} updates.}
\label{tab:crossing}
\begin{center}
\begin{tabular}{lcccc}
\toprule
Method & 10\% reached & 50\% reached & Median updates & Mean updates \\
\midrule
\Ledger & 18/18 & 14/18 & 6.5 & 363.2 \\
\LedgerFive & 18/18 & 13/18 & 4.0 & 431.6 \\
Cyclic quadratic & 17/18 & 13/18 & 62.0 & 466.9 \\
Random quadratic & 17/18 & 13/18 & 55.0 & 465.4 \\
Coordinate pattern & 17/18 & 13/18 & 83.0 & 464.9 \\
BOBYQA & 18/18 & 15/18 & 53.0 & 342.6 \\
NES & 16/18 & 13/18 & 39.0 & 467.3 \\
SPSA & 15/18 & 9/18 & 11.0 & 708.9 \\
CMA-ES & 17/18 & 13/18 & 53.0 & 452.6 \\
Local random & 17/18 & 13/18 & 34.0 & 423.3 \\
TuRBO-1 & 18/18 & 13/18 & 97.0 & 465.5 \\
Adam & 17/18 & 15/18 & 19.0 & 312.6 \\
L-BFGS & 18/18 & 16/18 & 5.0 & 194.9 \\
 
\bottomrule
\end{tabular}
\end{center}
\end{table}

\begin{table}[h]
\caption{Recorded tokens per valid update, including usage reported for invalid replies in the numerator. The shared first reply is counted once, under \Ledger.}
\label{tab:tokens}
\begin{center}
\begin{tabular}{lcccc}
\toprule
Condition & Updates & Input / update & Output / update & Total / update \\
\midrule
\Ledger & 25,200 & 176,466.32 & 9,431.30 & 185,897.62 \\
\LedgerFive & 25,200 & 174,755.75 & 6,290.97 & 181,046.71 \\
Combined & 50,400 & 175,611.04 & 7,861.13 & 183,472.17 \\
 
\bottomrule
\end{tabular}
\end{center}
\end{table}

The output counts in Table~\ref{tab:tokens} include recorded reasoning and final JSON. The numerator also includes reported usage of invalid replies inside the analysis window. The 18 shared first replies are counted once, assigned to \Ledger. Running \LedgerFive{} alone would require adding their mean \val{s02:shared first replies: mean input tokens} input and \val{s02:shared first replies: mean output tokens} output tokens per start. For \Ledger, mean tokens per update rise from \val{s02:Ledger: mean tokens per update, updates 1-50} in the first 50 updates to \val{s02:Ledger: mean tokens per update, updates after the 200th} after the 200th. Re-reading a complete $d$-dimensional ledger at every update exposes $O(dt)$ parameter values at update $t$ and $O(dT^2)$ values over $T$ updates; tokenization and caching determine the corresponding inference cost.

\paragraph{Counts of Sections~\ref{sec:sustained} and~\ref{sec:blocks}.} The 36 trajectory windows contain \val{s02:reply records in the 36 windows} replies and \val{s02:valid replies} valid updates. Relative to the preceding evaluated state, \val{s02:updates that decrease the loss} updates decrease the loss, \val{s02:updates that increase the loss} increase it, and \val{s02:updates that leave the loss unchanged} leave it unchanged. Thus \val{s02:share of updates that decrease the loss}\% decrease the current loss, and \val{s02:share of updates that set a record}\% (\val{s02:material new records} updates) establish a new historical minimum beyond the tolerance. Returning from a poor point improves the current loss without setting a record, so we report both measures. The records of a trajectory have medians of \val{s02:records in the first half, median} in the first \Hn{} updates and \val{s02:records in the second half, median} in the second. In the one trajectory whose integrated error does not fall in the second half, B, seed 234, \LedgerFive, the adaptation loss falls from \val{s04:B/234/Ledger+5: adaptation loss at the middle} to \val{s04:B/234/Ledger+5: adaptation loss at the end} while the integrated error moves from \val{s04:B/234/Ledger+5: integrated error at the middle} to \val{s04:B/234/Ledger+5: integrated error at the end}. Progress in the second half is target-dependent: the median ratio $B_{\Qn}/B_{\Qmid}$ is \val{s02:A: median B end/B mid} on A, \val{s02:B: median B end/B mid} on B, and \val{s02:C: median B end/B mid} on C. Eight ReLU units provide at most nine affine pieces, and the capacity and attainable-network checks in Appendix~\ref{app:capacity} separate this representational constraint from the remaining optimization gap. The adaptation MSE of a constant predictor is \val{s02:A: constant-predictor MSE}, \val{s02:B: constant-predictor MSE}, and \val{s02:C: constant-predictor MSE} on A, B, and C.

\begin{table}[h]
\caption{The \Wn{}-update window in blocks of 100 valid updates, pooled over the 36 trajectories. Records are new loss minima beyond the tolerance, per trajectory; ``lower'' is the share of updates that reduce the current loss; ``decline'' is the mean reduction of the best loss per update, in percent of the initial loss. The next three columns use the statistics of Section~\ref{sec:contingent}: reversal of direction after a rise and after a fall among consecutive steps on the same coordinate, and exact return to the preceding vector after a rise among all updates. ``Single'' is the share of single-coordinate updates, ``beats reverse'' the share of same-state comparisons in which the actual direction is better than its reversal (Section~\ref{sec:samestate}), and the last column the tokens per valid update in thousands.}
\label{tab:blocks}
\begin{center}\small
\begin{tabular}{lrrrrrrrrrr}
\toprule
 & \multicolumn{2}{c}{Records} & & & \multicolumn{2}{c}{Reversal after} & & & Beats & Tokens \\
\cmidrule(lr){2-3}\cmidrule(lr){6-7}
Updates & median & min & Lower & Decline & rise & fall & Return & Single & reverse & (k) \\
\midrule
1--100 & 58.5 & 43 & 72.1 & 0.6017 & 100.0 & 9.4 & 8.9 & 32.2 & 90.5 & 23 \\
101--200 & 62.5 & 46 & 75.1 & 0.0650 & 99.3 & 10.6 & 16.1 & 52.1 & 90.6 & 46 \\
201--300 & 58.5 & 31 & 73.8 & 0.0258 & 99.1 & 10.8 & 22.1 & 58.4 & 89.1 & 71 \\
301--400 & 59.0 & 36 & 74.4 & 0.0207 & 100.0 & 9.3 & 23.4 & 60.9 & 89.3 & 94 \\
401--500 & 56.5 & 24 & 73.5 & 0.0241 & 99.7 & 11.8 & 27.3 & 61.2 & 88.1 & 119 \\
501--600 & 55.5 & 24 & 72.8 & 0.0135 & 99.8 & 12.1 & 29.4 & 65.6 & 87.9 & 144 \\
601--700 & 56.5 & 32 & 74.1 & 0.0074 & 99.8 & 11.7 & 33.1 & 65.2 & 87.6 & 169 \\
701--800 & 54.0 & 20 & 72.9 & 0.0103 & 99.4 & 10.8 & 34.3 & 70.3 & 86.2 & 194 \\
801--900 & 53.5 & 16 & 72.4 & 0.0062 & 99.8 & 11.7 & 33.3 & 69.9 & 87.0 & 220 \\
901--1,000 & 53.5 & 21 & 72.3 & 0.0036 & 99.3 & 10.4 & 39.7 & 65.2 & 87.2 & 245 \\
1,001--1,100 & 53.0 & 12 & 72.6 & 0.0034 & 99.8 & 11.4 & 36.9 & 67.8 & 86.8 & 272 \\
1,101--1,200 & 51.0 & 6 & 71.5 & 0.0029 & 99.4 & 12.5 & 36.9 & 64.5 & 85.7 & 297 \\
1,201--1,300 & 55.0 & 16 & 73.7 & 0.0031 & 99.5 & 11.6 & 38.3 & 67.5 & 87.1 & 325 \\
1,301--1,400 & 52.0 & 11 & 72.3 & 0.0021 & 99.3 & 11.4 & 38.1 & 68.0 & 87.1 & 350 \\
 
\bottomrule
\end{tabular}
\end{center}
\end{table}

Table~\ref{tab:blocks} gives the block statistics that Section~\ref{sec:blocks} summarizes. \emph{Records continue at an almost constant rate while their size shrinks.} Every trajectory sets new records in every block: the smallest count for any trajectory in any block is \val{s12:fewest records set by one trajectory in one block}, and the block medians stay between \val{s12:smallest block median of records per trajectory} and \val{s12:largest block median of records per trajectory} per 100 updates. The share of updates that lower the current loss stays between \val{s12:across blocks, smallest share of updates that lower the current loss}\% and \val{s12:across blocks, largest share of updates that lower the current loss}\%. Over the same span the mean decline of the best loss per update falls from \val{s12:first block: mean decline of the best loss per update percent of L1}\% of the initial loss in the first block to \val{s12:last block: mean decline of the best loss per update percent of L1}\% in the last. The controller keeps finding improvements at the same frequency, and each improvement becomes smaller as the fit tightens. At the end of each block the current loss is below its value at the end of the preceding block in \val{s12:trajectory-blocks with a lower current loss at the end than at the start} of the \val{s12:trajectory-blocks} trajectory-blocks, and the integrated error in \val{s12:trajectory-blocks with a lower integrated error at the end than at the start}.

\emph{The response to feedback is stable.} After a single-coordinate step that raises the loss, the next step on that coordinate reverses direction in at least \val{s12:across blocks, smallest share of reversal after a rise}\% of cases in every block; after a step that lowers the loss, the reversal rate stays between \val{s12:across blocks, smallest share of reversal after a fall}\% and \val{s12:across blocks, largest share of reversal after a fall}\%. The actual direction beats its equal-size reversal in \val{s12:across blocks, smallest share of actual direction beats the reverse step}--\val{s12:across blocks, largest share of actual direction beats the reverse step}\% of same-state comparisons in every block.

\emph{The search becomes finer and more conservative.} The share of single-coordinate updates rises from \val{s12:first block: single-coordinate updates}\% in the first block to \val{s12:last block: single-coordinate updates}\% in the last, and the share of loss increases that are answered by an exact return to the preceding vector rises from \val{s12:first block: exact return after a rise}\% to \val{s12:last block: exact return after a rise}\%. The cost per update grows linearly with the ledger, from \val{s12:first block: tokens per valid update thousands} thousand tokens in the first block to \val{s12:last block: tokens per valid update thousands} thousand in the last. Table~\ref{tab:blockends} lists the mean best loss of each target and history condition at the end of every block; the paired difference between the two history conditions has a 95\% bootstrap interval that includes zero at \val{s12:block ends at which the interval of the history difference includes zero} of the \val{s12:blocks of 100 updates in the window} block ends.

\paragraph{First proposals.} The initial losses of the 18 starts range from \val{s02:initial loss over the 18 starts, smallest} to \val{s02:initial loss over the 18 starts, largest}. After the first proposal the loss is at or above the constant-predictor reference at \val{s02:starts at which the loss after the first proposal is at or above the constant-predictor MSE of 18} of the 18 starts, with means of \val{s02:A: mean loss after the first proposal}, \val{s02:B: mean loss after the first proposal}, and \val{s02:C: mean loss after the first proposal} on A, B, and C. The LLM's first proposal is of little use to BOBYQA itself: started from it, BOBYQA ends below its own standard run at \val{s10:BOBYQA started from the first LLM proposal: below the standard BOBYQA run at the end of the budget of 18} of 18 starts (the control of Appendix~\ref{app:handoff}).

\clearpage
\section{Paired statistics and descriptive summaries}
\label{app:statistics}

The unit of endpoint comparison is a matched initialization within a fixed target. For six paired differences $d_s$, report their mean and the 2.5th and 97.5th percentiles of the means from all $6^6=46{,}656$ ordered bootstrap resamples of six pairs. These are pointwise 95\% percentile intervals. For cross-target history effects, first average the three task differences for each initialization and resample the six initialization groups together. This preserves the dependence induced by using the same initialization seeds across targets.

For reference, Table~\ref{tab:paired} also lists an exact two-sided sign-flip value for each comparison: all $2^6=64$ sign assignments of the six paired differences are enumerated with $|\bar d|$ as the statistic, so the smallest attainable value is $2/64$. Among the 66 comparisons between the two history conditions and the eleven numerical methods on the three targets, \val{s03:comparisons of 66 at the unadjusted minimum 2/64} reach that minimum, and \val{s03:comparisons of 66 whose bootstrap interval excludes zero} have bootstrap intervals that exclude zero, \val{s03:of these, comparisons in which the LLM condition has the lower mean} of them with the lower mean on the LLM side. The comparison is descriptive: the paired differences, their intervals, and the win counts are the quantities we interpret. Table~\ref{tab:history} gives the within-target history comparisons.

\begin{table}[p]
\caption{Paired endpoint differences after \Qc{} evaluations, LLM minus numerical method: negative values favor the LLM. Intervals are pointwise 95\% paired bootstrap intervals; wins are LLM wins; $p$ is the exact sign-flip value, whose minimum is $2/64$. Targets A and B; target C follows on the next page.}
\label{tab:paired}
\begin{center}\footnotesize
\begin{tabular}{lllcccc}
\toprule
Target & History & Method & Mean difference & Interval & Wins & $p$ \\
\midrule
A & \Ledger & Cyclic quadratic & $+$0.0120 & [$+$0.0046, $+$0.0201] & 1/6 & 4/64 \\
A & \Ledger & Random quadratic & $+$0.0051 & [$-$0.0026, $+$0.0128] & 2/6 & 22/64 \\
A & \Ledger & Coordinate pattern & $+$0.0126 & [$+$0.0071, $+$0.0209] & 0/6 & 2/64 \\
A & \Ledger & BOBYQA & $+$0.0227 & [$+$0.0158, $+$0.0300] & 0/6 & 2/64 \\
A & \Ledger & NES & $-$0.0858 & [$-$0.1006, $-$0.0710] & 6/6 & 2/64 \\
A & \Ledger & SPSA & $-$0.6055 & [$-$0.7010, $-$0.5302] & 6/6 & 2/64 \\
A & \Ledger & CMA-ES & $-$0.0049 & [$-$0.0192, $+$0.0098] & 4/6 & 36/64 \\
A & \Ledger & Local random & $+$0.0048 & [$-$0.0013, $+$0.0139] & 2/6 & 22/64 \\
A & \Ledger & TuRBO-1 & $-$0.0019 & [$-$0.0235, $+$0.0146] & 3/6 & 58/64 \\
A & \Ledger & Adam & $+$0.0228 & [$+$0.0163, $+$0.0301] & 0/6 & 2/64 \\
A & \Ledger & L-BFGS & $+$0.0187 & [$+$0.0128, $+$0.0269] & 0/6 & 2/64 \\
A & \LedgerFive & Cyclic quadratic & $+$0.0169 & [$+$0.0041, $+$0.0296] & 2/6 & 8/64 \\
A & \LedgerFive & Random quadratic & $+$0.0099 & [$+$0.0014, $+$0.0193] & 1/6 & 6/64 \\
A & \LedgerFive & Coordinate pattern & $+$0.0174 & [$+$0.0064, $+$0.0287] & 1/6 & 4/64 \\
A & \LedgerFive & BOBYQA & $+$0.0276 & [$+$0.0176, $+$0.0397] & 0/6 & 2/64 \\
A & \LedgerFive & NES & $-$0.0809 & [$-$0.0918, $-$0.0710] & 6/6 & 2/64 \\
A & \LedgerFive & SPSA & $-$0.6006 & [$-$0.6881, $-$0.5284] & 6/6 & 2/64 \\
A & \LedgerFive & CMA-ES & $-$0.0000 & [$-$0.0122, $+$0.0136] & 3/6 & 64/64 \\
A & \LedgerFive & Local random & $+$0.0097 & [$+$0.0006, $+$0.0192] & 1/6 & 10/64 \\
A & \LedgerFive & TuRBO-1 & $+$0.0030 & [$-$0.0238, $+$0.0215] & 2/6 & 52/64 \\
A & \LedgerFive & Adam & $+$0.0277 & [$+$0.0142, $+$0.0423] & 0/6 & 2/64 \\
A & \LedgerFive & L-BFGS & $+$0.0236 & [$+$0.0144, $+$0.0338] & 0/6 & 2/64 \\
\midrule
B & \Ledger & Cyclic quadratic & $-$0.0908 & [$-$0.1285, $-$0.0494] & 6/6 & 2/64 \\
B & \Ledger & Random quadratic & $-$0.1042 & [$-$0.1639, $-$0.0447] & 5/6 & 4/64 \\
B & \Ledger & Coordinate pattern & $-$0.0985 & [$-$0.1479, $-$0.0471] & 6/6 & 2/64 \\
B & \Ledger & BOBYQA & $+$0.1018 & [$+$0.0027, $+$0.2093] & 3/6 & 16/64 \\
B & \Ledger & NES & $-$0.2222 & [$-$0.2630, $-$0.1866] & 6/6 & 2/64 \\
B & \Ledger & SPSA & $-$0.2294 & [$-$0.2689, $-$0.1978] & 6/6 & 2/64 \\
B & \Ledger & CMA-ES & $-$0.1066 & [$-$0.1503, $-$0.0662] & 6/6 & 2/64 \\
B & \Ledger & Local random & $-$0.1226 & [$-$0.1661, $-$0.0796] & 6/6 & 2/64 \\
B & \Ledger & TuRBO-1 & $-$0.0643 & [$-$0.1194, $-$0.0203] & 6/6 & 2/64 \\
B & \Ledger & Adam & $-$0.0472 & [$-$0.1947, $+$0.1123] & 5/6 & 42/64 \\
B & \Ledger & L-BFGS & $+$0.1689 & [$+$0.0319, $+$0.3061] & 2/6 & 8/64 \\
B & \LedgerFive & Cyclic quadratic & $-$0.0427 & [$-$0.1299, $+$0.0576] & 4/6 & 26/64 \\
B & \LedgerFive & Random quadratic & $-$0.0561 & [$-$0.1327, $+$0.0523] & 5/6 & 20/64 \\
B & \LedgerFive & Coordinate pattern & $-$0.0504 & [$-$0.1427, $+$0.0509] & 5/6 & 18/64 \\
B & \LedgerFive & BOBYQA & $+$0.1499 & [$+$0.0132, $+$0.2973] & 2/6 & 14/64 \\
B & \LedgerFive & NES & $-$0.1741 & [$-$0.2280, $-$0.1118] & 6/6 & 2/64 \\
B & \LedgerFive & SPSA & $-$0.1813 & [$-$0.2376, $-$0.1121] & 6/6 & 2/64 \\
B & \LedgerFive & CMA-ES & $-$0.0585 & [$-$0.1458, $+$0.0410] & 5/6 & 24/64 \\
B & \LedgerFive & Local random & $-$0.0745 & [$-$0.1538, $+$0.0199] & 5/6 & 10/64 \\
B & \LedgerFive & TuRBO-1 & $-$0.0162 & [$-$0.0443, $+$0.0295] & 5/6 & 34/64 \\
B & \LedgerFive & Adam & $+$0.0009 & [$-$0.1639, $+$0.2228] & 4/6 & 64/64 \\
B & \LedgerFive & L-BFGS & $+$0.2170 & [$+$0.0933, $+$0.3430] & 0/6 & 2/64 \\
 
\bottomrule
\end{tabular}
\end{center}
\end{table}

\begin{table}[p]
\addtocounter{table}{-1}\renewcommand{\theHtable}{\thetable.continued}
\caption{(continued) Paired endpoint differences after \Qc{} evaluations, LLM minus numerical method. Target C.}
\begin{center}\footnotesize
\begin{tabular}{lllcccc}
\toprule
Target & History & Method & Mean difference & Interval & Wins & $p$ \\
\midrule
C & \Ledger & Cyclic quadratic & $+$0.0502 & [$+$0.0232, $+$0.0776] & 0/6 & 2/64 \\
C & \Ledger & Random quadratic & $+$0.0467 & [$+$0.0228, $+$0.0707] & 0/6 & 2/64 \\
C & \Ledger & Coordinate pattern & $+$0.0503 & [$+$0.0234, $+$0.0777] & 0/6 & 2/64 \\
C & \Ledger & BOBYQA & $+$0.0507 & [$+$0.0227, $+$0.0792] & 0/6 & 2/64 \\
C & \Ledger & NES & $-$0.0028 & [$-$0.0321, $+$0.0230] & 4/6 & 52/64 \\
C & \Ledger & SPSA & $-$0.2033 & [$-$0.2276, $-$0.1806] & 6/6 & 2/64 \\
C & \Ledger & CMA-ES & $+$0.0401 & [$+$0.0166, $+$0.0639] & 0/6 & 2/64 \\
C & \Ledger & Local random & $+$0.0348 & [$+$0.0127, $+$0.0621] & 0/6 & 2/64 \\
C & \Ledger & TuRBO-1 & $+$0.0444 & [$+$0.0167, $+$0.0721] & 1/6 & 4/64 \\
C & \Ledger & Adam & $+$0.0514 & [$+$0.0240, $+$0.0790] & 0/6 & 2/64 \\
C & \Ledger & L-BFGS & $+$0.0525 & [$+$0.0251, $+$0.0800] & 0/6 & 2/64 \\
C & \LedgerFive & Cyclic quadratic & $+$0.0212 & [$+$0.0043, $+$0.0404] & 0/6 & 2/64 \\
C & \LedgerFive & Random quadratic & $+$0.0177 & [$-$0.0035, $+$0.0409] & 1/6 & 18/64 \\
C & \LedgerFive & Coordinate pattern & $+$0.0213 & [$+$0.0042, $+$0.0410] & 0/6 & 2/64 \\
C & \LedgerFive & BOBYQA & $+$0.0216 & [$+$0.0046, $+$0.0407] & 0/6 & 2/64 \\
C & \LedgerFive & NES & $-$0.0318 & [$-$0.0502, $-$0.0106] & 5/6 & 4/64 \\
C & \LedgerFive & SPSA & $-$0.2323 & [$-$0.2713, $-$0.1961] & 6/6 & 2/64 \\
C & \LedgerFive & CMA-ES & $+$0.0111 & [$-$0.0111, $+$0.0354] & 4/6 & 32/64 \\
C & \LedgerFive & Local random & $+$0.0057 & [$-$0.0139, $+$0.0265] & 2/6 & 38/64 \\
C & \LedgerFive & TuRBO-1 & $+$0.0154 & [$-$0.0026, $+$0.0367] & 3/6 & 28/64 \\
C & \LedgerFive & Adam & $+$0.0224 & [$+$0.0046, $+$0.0425] & 0/6 & 2/64 \\
C & \LedgerFive & L-BFGS & $+$0.0235 & [$+$0.0058, $+$0.0434] & 0/6 & 2/64 \\
 
\bottomrule
\end{tabular}
\end{center}
\end{table}

\begin{table}[h]
\caption{Paired endpoint differences between history conditions, \LedgerFive{} minus \Ledger: negative values favor \LedgerFive. The last row averages the three targets within each initialization before resampling.}
\label{tab:history}
\begin{center}
\begin{tabular}{lcccc}
\toprule
Target & Mean difference & Interval & \LedgerFive{} wins & $p$ \\
\midrule
A & $+$0.0049 & [$-$0.0093, $+$0.0185] & 2/6 & 32/64 \\
B & $+$0.0481 & [$-$0.0139, $+$0.1182] & 3/6 & 20/64 \\
C & $-$0.0290 & [$-$0.0686, $+$0.0108] & 4/6 & 18/64 \\
Across targets & $+$0.0080 & [$-$0.0139, $+$0.0348] & 3/6 & 44/64 \\
 
\bottomrule
\end{tabular}
\end{center}
\end{table}

State-level action counts describe correlated positions within the same trajectories, and per-trajectory summaries accompany the pooled counts in the main text. For same-state comparisons, both strict and tolerance-based wins are reported: candidate $a$ beats reference $b$ when $b-a>\tau(b)$, loses when $a-b>\tau(b)$, and otherwise ties. A joint new record requires improvement over the actual proposal and the preceding all-history minimum, each using its own reference tolerance. The six initialization seeds describe variability on three fixed functions.

\paragraph{Effect of the five recent interactions.} Adding five recent interactions reduces the mean of the per-trajectory median reply lengths from \val{s02:Ledger: mean of per-trajectory median reply length tokens} to \val{s02:Ledger+5: mean of per-trajectory median reply length tokens} tokens and increases the single-coordinate update fraction from \val{s02:Ledger: single-coordinate update fraction}\% to \val{s02:Ledger+5: single-coordinate update fraction}\%, while the record-setting fractions remain close, at \val{s02:Ledger: record-setting fraction}\% and \val{s02:Ledger+5: record-setting fraction}\%, and \LedgerFive{} wins at \val{s03:A: Ledger+5 wins of 6}, \val{s03:B: Ledger+5 wins of 6}, and \val{s03:C: Ledger+5 wins of 6} of the six paired endpoints on A, B, and C (Table~\ref{tab:paired}). The history manipulation therefore has a clear relation to verbosity and action granularity, while endpoint effects vary across initializations and targets. With the second controller the two conditions differ most in validity: \val{s19:second controller, reasoning on, Ledger: invalid replies}\% of its replies are invalid in \Ledger{} and \val{s19:second controller, reasoning on, Ledger+5: invalid replies}\% in \LedgerFive{} (Appendix~\ref{app:replication}).

\clearpage
\section{Local models and coordinate diagnostics}
\label{app:local}

\subsection{Three-point matching and its mathematical scope}
\label{app:threepointdef}

Among the \Nall{} updates, \val{s02:updates that change exactly one coordinate} change exactly one float32 coordinate. For each such update, search only earlier evaluated states whose other 24 parameters match elementwise, retaining the three most recent distinct values of the changed coordinate; the latest point is the current state. With current value $z_t$ and history span $h$, fit in normalized coordinate $u=(z-z_t)/h$. Require
\[
h>10^{-7}\max(1,\max|z|),\qquad \operatorname{cond}([u^2,u,1])<10^{8}.
\]
This yields \val{s05:single-coordinate updates with an eligible three-point history} matched updates. Removing \val{s05:of these, proposals that revisit an earlier complete vector} proposals that revisit an earlier complete parameter vector leaves the \val{s05:previously unevaluated proposals} novel proposals analyzed in the paper.

For the continuous extension of the network, if the other coordinates and the activation signs on all adaptation samples remain fixed, then $f_{\theta+\alpha e_j}=f_\theta+\alpha a$. With residual vector $r=f_\theta-y$,
\[
L(\theta+\alpha e_j)=L(\theta)+\frac{2r^\top a}{512}\alpha+\frac{\|a\|_2^2}{512}\alpha^2.
\]
Output-weight and output-bias directions are quadratic globally. Hidden-coordinate directions are piecewise quadratic, with segment boundaries at sample activation changes. For a hidden-coordinate proposal, activation stability is checked at both endpoints of the interval covering all three history values and the proposed value; each sample's preactivation is affine along that coordinate. This gives \val{s05:activation-stable proposals} activation-stable and \val{s05:activation-crossing proposals} activation-crossing novel proposals. Runtime float32 losses also contain arithmetic rounding; the identity describes the underlying continuous function.

The quadratic candidate minimizes the interpolating polynomial over $[z_{\min}-2h,z_{\max}+2h]$, with the current value included among admissible candidates; nonpositive curvature is handled by comparing the endpoints and current value. The reverse candidate negates the actual displacement from the same current state. The clip-only candidate changes only the actual proposed coordinate, clipping it to that same interval. All candidates are written in float32. New evaluations are performed once, at the recorded state. The actual proposals already inside the interval reuse their measured loss in the clip comparison; the remaining \val{s05:actual proposals outside the bounded interval} are evaluated after clipping.

\subsection{Loss-contingent statistics and the slope-sign rule}
\label{app:contingent}

The statistics in Section~\ref{sec:contingent} use only recorded weights and recorded float32 losses. For evaluation indices $q-2,q-1,q$ in one trajectory, the earlier update is $\theta_{q-2}\to\theta_{q-1}$ and the later one $\theta_{q-1}\to\theta_q$. The earlier update is classed as raising or lowering the loss by the strict sign of $L_{q-1}-L_{q-2}$; exact ties are excluded. The direction statistic keeps pairs in which both updates change exactly one float32 coordinate and it is the same coordinate, and records whether the two displacements have opposite signs. This gives \val{s06:same-coordinate pairs after a rise: pairs} pairs after a rise and \val{s06:same-coordinate pairs after a fall: pairs} after a fall. Per-trajectory rates use trajectories with at least five pairs in the class, which holds for \val{s06:trajectories with at least five pairs after a rise} and \val{s06:trajectories with at least five pairs after a fall} of the 36 trajectories. The return statistic keeps every earlier update that changes at least one coordinate and records whether $\theta_q$ equals $\theta_{q-2}$ elementwise; it has \val{s06:updates after a rise: cases} cases after a rise and \val{s06:updates after a fall: cases} after a fall.

The slope-sign rule in Section~\ref{sec:samestate} is evaluated at the \val{s05:rows of the candidate table} states of the same-state analysis. Fit the interpolating quadratic through the three history points and take its derivative at the current value; the rule moves by the LLM's own step size in the direction of decreasing fitted loss. The rule's candidate therefore coincides with either the actual proposal or the reverse candidate, both of which are already evaluated, and no further target evaluation is needed. The derivative is evaluated in closed form from the three points. At \val{s05:states with identical history losses, where the slope-sign rule is undefined} states the three history losses are identical, the interpolant is constant, and the rule gives no direction; the rule is defined at the other \val{s05:states where the rule is defined}. There the rule's candidate has strictly lower loss than its reversal in \val{s05:Slope-sign rule / its reverse step, strict wins} states, ties in \val{s05:Slope-sign rule / its reverse step, strict ties}, and loses in \val{s05:Slope-sign rule / its reverse step, strict losses}; with the reference tolerance the counts are \val{s05:Slope-sign rule / its reverse step, tolerance wins}, \val{s05:Slope-sign rule / its reverse step, tolerance ties}, and \val{s05:Slope-sign rule / its reverse step, tolerance losses}.

\paragraph{The altered ledger of the intervention.} The intervention of Section~\ref{sec:contingent} replaces one loss in the request. None of the 200 states repeats a weight vector evaluated earlier in its trajectory, so no request shows one vector with two losses. At \val{s16:intervention states with earlier points along the changed coordinate} states the ledger contains earlier points that differ from the current one in the changed coordinate alone, with a third value of that coordinate, and the mirrored loss can then disagree with the course of the loss along the coordinate; at the other \val{s16:intervention states without earlier points along the changed coordinate} it contains none. The reply follows the shown sign in both groups. When a reversal is counted only if the reply changes the coordinate alone, the reversal rates over all requests for a shown rise and a shown fall are \val{s16:states with earlier points, shown a rise: reversals among all requests}\% and \val{s16:states with earlier points, shown a fall: reversals among all requests}\% at the states with such points and \val{s16:states without earlier points, shown a rise: reversals among all requests}\% and \val{s16:states without earlier points, shown a fall: reversals among all requests}\% at those without; under the wider, post hoc count they are \val{s16:states with earlier points, shown a rise: replies that move it against the preceding step, among all requests}\% and \val{s16:states with earlier points, shown a fall: replies that move it against the preceding step, among all requests}\%, and \val{s16:states without earlier points, shown a rise: replies that move it against the preceding step, among all requests}\% and \val{s16:states without earlier points, shown a fall: replies that move it against the preceding step, among all requests}\%.

\subsection{Coordinate opportunity sets and gap definitions}
\label{app:gaps}

The following diagnostics read the local adaptation inputs and labels in float64. They are post hoc analyses, separate from the controller's feedback and from the query-matched optimizers. For a one-coordinate action on coordinate $j_t$, let $D_{\mathrm{act}}=L(\theta)-L(\theta_{\mathrm{act}})$ and
\[
D_j^*=L(\theta)-\min_{\alpha\in I_j}L(\theta+\alpha e_j).
\]
All ranges include zero. The total gap decomposes as
\[
\max_jD_j^*-D_{\mathrm{act}}
=\underbrace{\max_jD_j^*-D_{j_t}^*}_{\text{coordinate gap}}
+\underbrace{D_{j_t}^*-D_{\mathrm{act}}}_{\text{within-coordinate gap}}.
\]
The second term compares the executed action with the best action on its coordinate, including a possible sign change or no move.

The raw-parameter diagnostic uses $I_j=[-\rho,\rho]$ for every coordinate, with $\rho=\max(0.1,|\delta_t|)$, where $\delta_t$ is the executed displacement. A sensitivity calculation uses $\rho=|\delta_t|$. The output-matched diagnostic instead sets
\[
\epsilon_t=\Bigl\{\frac{1}{512}\sum_i\bigl[f_{\theta_{\mathrm{act}}}(x_i)-f_\theta(x_i)\bigr]^2\Bigr\}^{1/2},\qquad
I_j=\Bigl\{\alpha:\Bigl(\frac{1}{512}\sum_i\bigl[f_{\theta+\alpha e_j}(x_i)-f_\theta(x_i)\bigr]^2\Bigr)^{1/2}\le\epsilon_t\Bigr\}.
\]
For a single coordinate, the magnitude of each sample's prediction change is nondecreasing along either signed ray from zero, so each feasible set is an interval. Hidden-coordinate boundaries are found by a scalar root calculation; for output coordinates they follow directly from the RMS norm of the prediction direction. A constant unbounded tail is represented by its first equivalent endpoint. Each feasible interval is split at activation changes, and its minimum is found by checking segment vertices and boundaries. When the actual action has zero continuous-output RMS (\val{s07:states whose actual action has zero output RMS} states), every feasible action has the same predictions and attainable decrease is zero.

Absolute gap summaries include all \val{s07:single-coordinate states in the diagnostic} states. Per-state fractions exclude total gaps at most $10^{-10}\max(1,L(\theta))$, leaving \val{s07:states with a positive total gap, common-radius range} states for the raw range and \val{s07:states with a positive total gap, RMS range} for the RMS range. A reported typical fraction first takes a median within each trajectory, then a median across trajectories. The pooled fraction instead divides the sum of coordinate gaps by the sum of total gaps. These definitions keep a median of ratios distinct from a fraction of accumulated loss.

Positive rescaling of any hidden unit,
\[
(w_j,b_j,v_j)\mapsto(a_jw_j,a_jb_j,v_j/a_j),\qquad a_j>0,
\]
preserves its function but changes a common raw-parameter radius. The RMS constraint instead matches prediction changes. For the first one-coordinate state in each trajectory, the scale factors $(1/8,1/4,1/2,1,2,4,8,16)$ were applied to units 0--7, respectively, as one simultaneous rescaling, and all 25 minima were recomputed. Across these 900 checks, the maximum difference in coordinate minimum loss was $1.78\times10^{-15}$. The check validates the geometric diagnostic.

\subsection{Updates that move several weights}
\label{app:multi}

Updates that change two or more weights are \val{s17:multi-coordinate updates: share of all updates}\% of all updates and carry \val{s17:multi-coordinate updates: share of the best-loss improvement, both conditions pooled}\% of the summed best-loss improvement of the two conditions, \val{s17:multi-coordinate updates: share of the best-loss improvement after update 50}\% after the first 50 updates. They are small coordinated moves: \val{s17:multi-coordinate updates that change exactly two weights}\% change exactly two weights and \val{s17:multi-coordinate updates that change six or more weights}\% change six or more. By the weights they touch, \val{s17:multi-coordinate updates on several weights of the output layer}\% adjust several weights of the output layer, \val{s17:multi-coordinate updates on one output weight with the output bias}\% one output weight together with the output bias, \val{s17:multi-coordinate updates on hidden biases only}\% hidden biases only, \val{s17:multi-coordinate updates on weights of one hidden unit}\% the weights of one hidden unit (two or three of $w_j$, $b_j$, $v_j$), and \val{s17:multi-coordinate updates on hidden and output layers together}\% combine the hidden and the output layer; the rest touch other combinations. They lower the loss as often as single-weight updates do (\val{s17:multi-coordinate updates: share that lower the loss}\% against \val{s17:single-coordinate updates: share that lower the loss}\%).

The response to the returned loss is the one found for single weights. We call a step \emph{against} its predecessor when the inner product of the two displacement vectors is negative. After a multi-weight step that raises the loss, the next step is against it in \val{s17:after a multi-coordinate step with a loss rise: next step against it}\% of \val{s17:after a multi-coordinate step with a loss rise: pairs} cases; after one that lowers the loss, in \val{s17:after a multi-coordinate step with a loss fall: next step against it}\% of \val{s17:after a multi-coordinate step with a loss fall: pairs}. The contrast holds in every trajectory (the lowest rate after a rise is \val{s17:per-trajectory minimum, next step against a multi-coordinate step after a rise}\% and the highest after a fall \val{s17:per-trajectory maximum, next step against a multi-coordinate step after a fall}\%), and over all updates, single-weight ones included, the two rates are \val{s17:after any step with a loss rise: next step against it}\% and \val{s17:after any step with a loss fall: next step against it}\%. When the next update moves the same set of weights again, it reverses every one of them in \val{s17:the same set of weights is moved again after a loss rise: every weight reversed}\% of cases after a rise and continues every one of them in \val{s17:the same set of weights is moved again after a loss fall: every weight continued}\% after a fall. A rise is answered by an exact return to the preceding vector in \val{s17:exact return to the preceding vector after a multi-coordinate step with a loss rise}\% of cases.

Sustained moves take the form of the multi-weight streaks of Section~\ref{sec:streaks}. The \val{s17:multi-weight streaks of at least 3 updates after the opening phase} such streaks of three or more updates after the first 50 updates have a median length of \val{s17:multi-weight streaks: median length} updates and a maximum of \val{s17:multi-weight streaks: longest}, carry \val{s17:multi-weight streaks: share of the improvement after update 50}\% of the later improvement, and end by overshooting in \val{s13:streaks on two or more coordinates that end by overshooting}\% of cases. Their step length is mostly kept: the median ratio of a step length to the preceding one is \val{s17:multi-weight streaks: median ratio of a step length to the preceding one}, and \val{s17:multi-weight streaks: steps longer than the preceding step}\% of the steps are longer than their predecessor. The exact alternatives of Section~\ref{sec:alternatives} are defined along one coordinate; for moves of several weights, the evidence is this dependence of the direction on the returned loss and the streak structure of the resulting gains.

\subsection{Complete counts of the single-coordinate analyses}
\label{app:singlefull}

This subsection gives the counts behind Section~\ref{sec:alternatives} that the main text summarizes.

\paragraph{A three-point calculation in the record.} A saved update illustrates how the controller uses a scalar history. At reply $T=608$ on C, seed 231, \Ledger{} identifies three prior evaluations that differ only in hidden bias $b_1$. Bias values $0.310, 0.312, 0.314$ have losses $0.07953294, 0.07951236, 0.07949804$. Using rounded losses, the recorded reasoning computes changes of $-21\times10^{-6}$ and $-14\times10^{-6}$, estimates curvature $7\times10^{-6}/0.002^2=1.75$, and proposes a minimum near $0.317$. The submitted vector changes only this bias to $0.317$; the measured loss becomes $0.07948618$. The final numerical commitment, changed coordinate, and observed improvement can all be checked against the record. The $T=608$ proposal crosses an activation boundary, so its calculation is an approximation that the next evaluation tests. A post hoc fit to full-precision historical values predicts the proposal loss within $2.11\times10^{-6}$.

\paragraph{Accuracy of the three-point fit.} For a fixed proposed coordinate and value, a quadratic fitted to the three history points of Appendix~\ref{app:threepointdef} predicts the new loss more accurately than a linear fit on a median \val{s05:median share of updates where the quadratic predicts better than the line}\% of eligible updates per trajectory. Taking a median within each trajectory and then across trajectories, normalized prediction errors are $\val{s05:linear fit: median normalized prediction error 1e-4}\times10^{-4}$ for the linear fit and $\val{s05:quadratic fit: median normalized prediction error 1e-7}\times10^{-7}$ for the quadratic. The quadratic error is $\val{s05:quadratic error with fixed activations 1e-8}\times10^{-8}$ when activations stay fixed and $\val{s05:quadratic error across an activation boundary 1e-6}\times10^{-6}$ when a boundary is crossed. Among \val{s05:proposals where the linear and positive-curvature quadratic models disagree in direction} proposals where linear and positive-curvature quadratic models imply opposite directions, the actual direction agrees with the quadratic in \val{s05:of these, the actual direction agrees with the quadratic} cases (\val{s05:share}\%).

\paragraph{Same-state alternatives.} The reverse candidate and the three-point candidate are constructed as in Appendix~\ref{app:threepointdef}, with one target evaluation per alternative and no new LLM call (Table~\ref{tab:samestate}, Figure~\ref{fig:samestate}). The \val{s05:rows of the candidate table} states are \val{s05:share of all valid updates covered}\% of all updates and are selected by the controller's own behavior; the \val{s05:updates that change several coordinates or none, outside the comparison} updates that change several weights or none (\val{s17:unchanged updates} of them return the current vector) and the \val{s05:single-coordinate updates outside the comparison} single-coordinate updates without an eligible unevaluated three-point history lie outside this comparison.

\begin{table}[h]
\caption{Same-state comparisons at the \val{s05:rows of the candidate table} recorded single-coordinate proposals with eligible three-point histories. Counts are wins / ties / losses for the candidate relative to the reference, with lower loss preferred. Strict comparisons use recorded float32 losses; tolerance comparisons use $\tau(b)=\max(10^{-10},10^{-6}|b|)$ for reference loss $b$. The slope-sign rule keeps the LLM's step size and takes its sign from the three-point interpolant. A joint record beats both the actual proposal and every previously evaluated point.}
\label{tab:samestate}
\begin{center}
\begin{tabular}{lcc}
\toprule
Candidate / reference & Strict W / T / L & Tolerance W / T / L \\
\midrule
Actual LLM / reverse step & 13,929 / 302 / 1,655 & 13,072 / 1,531 / 1,283 \\
Slope-sign rule / its reverse step & 15,155 / 301 / 427 & 14,149 / 1,530 / 204 \\
Actual LLM / current state & 12,154 / 356 / 3,376 & 11,238 / 1,822 / 2,826 \\
Three-point / actual LLM & 11,012 / 1,898 / 2,976 & 8,922 / 5,132 / 1,832 \\
Three-point / current state & 14,292 / 650 / 944 & 12,896 / 2,539 / 451 \\
Prior best / actual LLM & 3,946 / 511 / 11,429 & 3,221 / 2,384 / 10,281 \\
Clipped LLM / actual LLM & 274 / 14,427 / 1,185 & 260 / 14,498 / 1,128 \\
Three-point / clipped LLM & 10,909 / 3,171 / 1,806 & 8,821 / 6,356 / 709 \\
\midrule
Joint record, strict & \multicolumn{2}{c}{10,069 / 15,886 (63.38\%)} \\
Joint record, tolerance & \multicolumn{2}{c}{7,738 / 15,886 (48.71\%)} \\
 
\bottomrule
\end{tabular}
\end{center}
\end{table}

\figfull{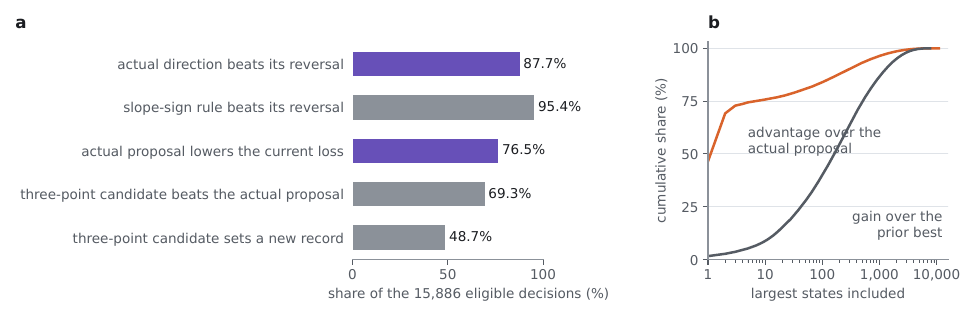}{Same-state comparisons. (a)~Share of the eligible single-coordinate decisions in which each comparison holds; violet bars are the LLM's actual actions and gray bars the alternatives computed from the same history. (b)~Concentration of the three-point candidate's gains: cumulative share of its advantage over the actual proposal, and of its gain over the prior best among the material joint records, as the largest states are included. Every state is compared in place; no alternative trajectory is continued.}{fig:samestate}

The actual LLM action beats its equal-size reversal in \val{s05:actual beats reversal}\% of cases (Table~\ref{tab:samestate}); per-trajectory rates range from \val{s05:per-trajectory rate of beating the reversal: minimum}\% to \val{s05:maximum}\%, with median \val{s05:median}\%. A reference rule calibrates this figure. Keep the LLM's step size, and take the sign from the slope of the three-point interpolant at the current value. This rule beats its own reversal in \val{s05:rule beats its reversal}\% of the \val{s05:rows of the candidate table} cases; in \val{s05:states with identical history losses, where the slope-sign rule is undefined} of them the three history losses coincide and it gives no direction (Appendix~\ref{app:contingent}). Where the rule is defined, the LLM's direction agrees with it in \val{s05:LLM direction agrees with the slope-sign rule} of \val{s05:states where the rule is defined} cases (\val{s05:share of the states where the rule is defined}\%); in the \val{s05:departures from the rule} cases where it departs, the LLM's direction is the better one in \val{s05:departures where the LLM direction is better}, the worse one in \val{s05:departures where it is worse}, and tied in \val{s05:departures that tie}. Most of the distance between the two rates therefore comes from steps taken against the slope implied by the controller's own recent evaluations. The actual action decreases the current loss in \val{s05:actual lowers the current loss}\% of cases. The three-point candidate beats the actual proposal in \val{s05:three-point beats actual}\% of cases; \val{s05:Three-point / actual LLM, tolerance wins} of these improvements exceed the reference-dependent tolerance.

To distinguish new progress from returning to an old good state, we compare each candidate with the entire prior evaluated history. The candidate strictly beats both the actual proposal and the historical best at \val{s05:joint record, strict} states (\val{s05:Section 5.2 joint record, strict}\%); at \val{s05:joint record, tolerance} states (\val{s05:Section 5.2 joint record, tolerance}\%), it beats each reference by more than that reference's tolerance. For these material joint records, the relative improvement over the previous best has median \val{s05:material joint records: median relative improvement over the prior best}\% and interquartile range $[\val{s05:first quartile}\%,\val{s05:third quartile}\%]$. The recorded history thus supports many additional improvements, typically small ones.

The magnitude distribution distinguishes two roles of the numerical candidate. The five largest positive advantages over the actual action contribute \val{s05:five largest advantages over the actual action: share of all positive advantage}\% of all positive advantage; the largest contributes \val{s05:largest advantage alone}\%. In that case the actual loss is \val{s05:extreme case: actual loss}, while the current and three-point losses are \val{s05:extreme case: current loss} and \val{s05:extreme case: three-point loss}: the candidate avoids a severe regression. When improvement is measured relative to the prior best within the material joint records, the largest case contributes \val{s05:joint records: largest gain over the prior best, share}\% of the summed gain and the largest ten contribute \val{s05:joint records: ten largest gains, share}\%. Avoiding rare bad actions and finding distributed small new records are therefore distinct sources of benefit. Clipping alone has a small effect: among \val{s05:actual proposals outside the bounded interval} actual proposals outside the interval, clipping produces \val{s05:clipping those proposals: improvements} improvements, \val{s05:clipping those proposals: ties} ties, and \val{s05:clipping those proposals: deteriorations} deteriorations, and the three-point candidate beats the clipped proposal at \val{s05:Three-point / clipped LLM, strict wins} states.

\begin{figure}[h]
\centering
\includegraphics[width=\linewidth]{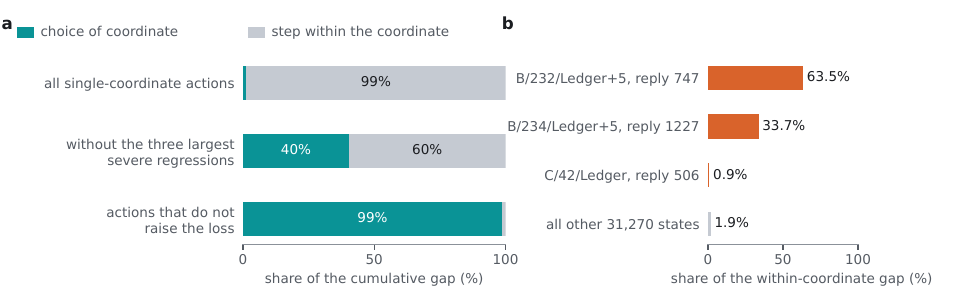}
\caption{Output-matched coordinate diagnostics for the single-coordinate actions. (a)~Split of the cumulative gap to the best coordinate optimum into the choice of coordinate and the step within the chosen coordinate: for all states, without the three largest severe regressions, and for the actions that leave the recorded loss unchanged or lower. (b)~Contributions to the within-coordinate gap. All gap magnitudes use the same float64 diagnostic.}
\label{fig:geometry}
\end{figure}

\paragraph{Output-matched gaps.} With the definitions of Appendix~\ref{app:gaps}, the pooled gap is set by a few severe regressions (Figure~\ref{fig:geometry}). Summed over all states, the within-coordinate component is \val{s07:within-coordinate component}\% of the gap, because the largest \val{s07:number of states in the largest 1 percent} states, 1\% of all states, contribute \val{s07:share of the within-coordinate gap from the largest 1 percent of states}\% of it. Three events alone contribute \val{s07:three largest severe single-coordinate events: share of the within-coordinate gap}\%: B/232/\LedgerFive{} at $T=747$ (\val{s07:severe single-coordinate event 1: share of the within-coordinate gap}\%), B/234/\LedgerFive{} at $T=1227$ (\val{s07:severe single-coordinate event 2: share of the within-coordinate gap}\%), and C/42/\Ledger{} at $T=506$. All three are transcription slips (Appendix~\ref{app:severe}). Away from such events the diagnostic attributes the gap to the choice of coordinate: the median of the within-run median coordinate fractions is \val{s07:median of within-run median coordinate fractions}\%.

The connection to regression follows directly from feasibility. Zero displacement is feasible, so $D_{j_t}^*\ge0$ and the within-coordinate gap satisfies
\[
D_{j_t}^*-D_{\mathrm{act}}\ge-D_{\mathrm{act}}=L(\theta_{\mathrm{act}})-L(\theta).
\]
A bad submitted value contributes to this gap whether it arose from a magnitude decision or a misplaced index. Using recorded float32 losses to define the groups, the \val{s07:worsening single-coordinate actions} worsening actions contribute \val{s07:their share of the within-coordinate gap}\% of the within-coordinate gap. Among the other \val{s07:other actions} actions, the cumulative coordinate share is \val{s07:coordinate share among the other actions}\%; excluding only the three largest severe events gives \val{s07:coordinate share excluding the three severe events}\%.

\paragraph{Step length.}
The output-matched range has a blind side. Each coordinate's range is bounded by the output change of the executed step, so the executed step lies on the edge of its own range: the diagnostic registers a step that is too long or has the wrong sign, and a step that is too short lies outside what it can see. A direct check covers that side. For every single-coordinate step we evaluate the loss at half and at twice the executed displacement, on the same coordinate and in the same direction. Among the \val{s07:single-coordinate steps that lower the float64 loss} steps that lower the loss, the doubled step gives the lowest of the three losses in \val{s07:of these, twice the step gives the lowest loss of half, executed and double}\% of cases, the executed step in \val{s07:of these, the executed step gives the lowest loss}\%, and the halved step in \val{s07:of these, half the step gives the lowest loss}\%; in \val{s07:loss-lowering steps for which four times the step is better still}\% a fourfold step is better still. Among the \val{s07:single-coordinate steps that raise the float64 loss} steps that raise the loss, the halved step lowers it in \val{s07:of these, half the step lowers the loss below its starting value}\%, so most increases come from the direction of the step. These counts use the float64 losses of this check; the \val{s07:worsening single-coordinate actions} worsening actions of the preceding paragraph are defined by the recorded float32 losses, which leave \val{s07:single-coordinate steps that leave the recorded float32 loss unchanged} single-weight steps tied where float64 leaves \val{s07:single-coordinate steps that leave the float64 loss unchanged}. The typical successful step therefore points the right way and stops short. The controller takes cautious steps and makes up the distance by repeating them with growing size (Section~\ref{sec:streaks}).

\clearpage
\section{Continuous-function evaluation and complete readouts}
\label{app:continuous}

For a fixed network state, define the integrated error
\[
R(\theta)=\frac12\int_{-1}^{1}[f_\theta(x)-g(x)]^2\,dx.
\]
The coefficients and normalization constants remain unchanged. The integrals are computed after the runs. At $Q\in\{1,11,51\}$ and at every multiple of 100 plus one up to $\Qn$, which includes the midpoint $\Qmid$, we evaluate both the current network and the earliest network minimizing adaptation loss up to $Q$, for all 234 runs. With \val{s04:evaluation counts with a readout} evaluation counts and two networks per count, this gives \val{s04:stored risk readouts} readouts on \val{s04:distinct task-weight states among the readouts} distinct task--weight states.

\begin{figure}[h]
\centering
\includegraphics[width=\linewidth]{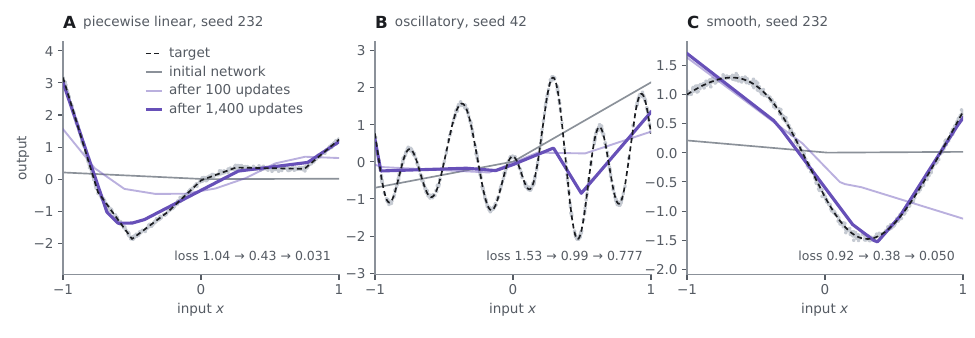}
\caption{How the fitted function develops. For each target, the network of the \Ledger{} trajectory with the median final loss among the six initializations: at initialization, after 100 updates, and after \Wn{} updates. Dashed curves are the noiseless targets and dots the 512 adaptation examples.}
\label{fig:functions}
\end{figure}

Each integral is computed by 64-node Gauss--Legendre quadrature on the intervals between the merged breakpoints: the bends of the network, the knots of the target for A, and a uniform grid of spacing $1/8$. For every stored readout the values agree within $10^{-9}\max(1,R)$ with a closed-form piecewise evaluation for A and with 32-node quadrature for B and C. These calculations use the float64 continuous extension of the saved float32 weights, and the adaptation loss of every state is reproduced by an independent float32 forward pass. Figure~\ref{fig:functions} shows how the fitted function of one trajectory per target develops, Figure~\ref{fig:risk} follows the integrated error of the executed networks through the run, and Tables~\ref{tab:riskllm} and~\ref{tab:riskcoord} give the readouts of the LLM conditions and of the coordinate methods; the supplement holds those of all runs.

\paragraph{Steepness of the fitted functions.} The network function is piecewise linear, and we call its largest absolute slope on $[-1,1]$ its steepness. The standardized targets have a largest slope of \val{s04:A: largest slope of the standardized target on -1, 1} (A), \val{s04:B: largest slope of the standardized target on -1, 1} (B), and \val{s04:C: largest slope of the standardized target on -1, 1} (C), and the six initial networks a steepness of at most \val{s04:largest slope of an initial network on -1, 1}. For the network with the lowest adaptation loss in each run, take the median over the six starts. On A it lies between \val{s04:A: smallest median steepness of the selected network among the 11 conditions other than NES and SPSA} and \val{s04:A: largest median steepness of the selected network among the 11 conditions other than NES and SPSA} for eleven of the thirteen conditions, with \val{s04:A, NES: median steepness of the selected network} for NES and \val{s04:A, SPSA: median steepness of the selected network} for SPSA, and on C between \val{s04:C: smallest median steepness of the selected network among the 13 conditions} and \val{s04:C: largest median steepness of the selected network among the 13 conditions} for all thirteen. On B the conditions divide: the median is \val{s04:B, L-BFGS: median steepness of the selected network} for L-BFGS, \val{s04:B, Ledger+5: median steepness of the selected network} and \val{s04:B, Ledger: median steepness of the selected network} for \LedgerFive{} and \Ledger, \val{s04:B, BOBYQA: median steepness of the selected network} for BOBYQA, and \val{s04:B, Adam: median steepness of the selected network} for Adam, and between \val{s04:B: smallest median steepness of the selected network among the other eight derivative-free methods} and \val{s04:B: largest median steepness of the selected network among the other eight derivative-free methods} for the other eight derivative-free methods, about as flat as the initial networks. Over the 78 runs of a target, the rank correlation between the steepness of this network and its adaptation loss is $\val{s04:B: rank correlation between the steepness of the selected network and its loss over the 78 runs}$ on B, $\val{s04:A: rank correlation between the steepness of the selected network and its loss over the 78 runs}$ on A, and $\val{s04:C: rank correlation between the steepness of the selected network and its loss over the 78 runs}$ on C.

\begin{table}[h]
\caption{Integrated error of the 36 LLM trajectories. These are the current executed networks at $Q=1$, $\Qmid$, and $\Qn$.}
\label{tab:riskllm}
\begin{center}\small
\begin{tabular}{llcccccc}
\toprule
 & & \multicolumn{3}{c}{\Ledger} & \multicolumn{3}{c}{\LedgerFive} \\
\cmidrule(lr){3-5}\cmidrule(lr){6-8}
Target & Seed & $Q=1$ & $Q=\Qmid$ & $Q=\Qn$ & $Q=1$ & $Q=\Qmid$ & $Q=\Qn$ \\
\midrule
A & 42 & 1.262322 & 0.080339 & 0.032082 & 1.262322 & 0.492608 & 0.051457 \\
A & 231 & 0.918267 & 0.077660 & 0.051286 & 0.918267 & 0.047053 & 0.028779 \\
A & 232 & 1.001904 & 0.057019 & 0.031467 & 1.001904 & 0.086451 & 0.044539 \\
A & 233 & 0.925016 & 0.079079 & 0.024913 & 0.925016 & 0.045253 & 0.028304 \\
A & 234 & 1.966746 & 0.036061 & 0.030478 & 1.966746 & 0.053653 & 0.021850 \\
A & 235 & 3.731167 & 0.056145 & 0.033241 & 3.731167 & 0.086720 & 0.056917 \\
B & 42 & 1.549679 & 0.852653 & 0.768053 & 1.549679 & 0.969058 & 0.944945 \\
B & 231 & 1.052682 & 0.810647 & 0.680408 & 1.052682 & 0.857662 & 0.817062 \\
B & 232 & 1.048983 & 0.822918 & 0.799782 & 1.048983 & 0.802935 & 0.780378 \\
B & 233 & 1.000470 & 0.848964 & 0.812864 & 1.000470 & 0.824156 & 0.779889 \\
B & 234 & 1.701537 & 0.838183 & 0.801230 & 1.701537 & 0.868650 & 0.869130 \\
B & 235 & 3.201459 & 0.768181 & 0.744763 & 3.201459 & 0.758214 & 0.746816 \\
C & 42 & 2.761434 & 0.029920 & 0.018408 & 2.761434 & 0.026330 & 0.011824 \\
C & 231 & 1.641051 & 0.061995 & 0.045633 & 1.641051 & 0.058028 & 0.005500 \\
C & 232 & 0.908467 & 0.073396 & 0.045238 & 0.908467 & 0.099416 & 0.058843 \\
C & 233 & 1.139053 & 0.032390 & 0.009256 & 1.139053 & 0.058925 & 0.047135 \\
C & 234 & 2.163784 & 0.091670 & 0.090493 & 2.163784 & 0.017410 & 0.006671 \\
C & 235 & 3.327505 & 0.096144 & 0.090199 & 3.327505 & 0.013328 & 0.006809 \\
 
\bottomrule
\end{tabular}
\end{center}
\end{table}

\begin{table}[h]
\caption{Integrated error at the end of the window for the 54 coordinate-method trajectories. ``Probe'' is the last evaluated network; ``selected'' is the earliest adaptation-loss minimizer among $Q=1,\dots,\Qn$. Both columns are integral values.}
\label{tab:riskcoord}
\begin{center}\small
\begin{tabular}{llcccccc}
\toprule
 & & \multicolumn{2}{c}{Cyclic quadratic} & \multicolumn{2}{c}{Random quadratic} & \multicolumn{2}{c}{Coordinate pattern} \\
\cmidrule(lr){3-4}\cmidrule(lr){5-6}\cmidrule(lr){7-8}
Target & Seed & Probe & Selected & Probe & Selected & Probe & Selected \\
\midrule
A & 42 & 0.018405 & 0.018405 & 0.037583 & 0.030897 & 0.019402 & 0.018706 \\
A & 231 & 0.024412 & 0.020511 & 0.030456 & 0.030456 & 0.017681 & 0.017881 \\
A & 232 & 0.019752 & 0.013969 & 0.088284 & 0.037666 & 0.021180 & 0.021235 \\
A & 233 & 0.026579 & 0.026579 & 0.021525 & 0.021525 & 0.016300 & 0.016385 \\
A & 234 & 0.051336 & 0.023061 & 0.014840 & 0.014840 & 0.023483 & 0.023535 \\
A & 235 & 0.017901 & 0.017901 & 0.062972 & 0.025825 & 0.017570 & 0.017570 \\
B & 42 & 0.769616 & 0.772234 & 0.760469 & 0.756722 & 0.776314 & 0.775533 \\
B & 231 & 0.804290 & 0.796048 & 0.925821 & 0.908552 & 0.818161 & 0.817531 \\
B & 232 & 0.921201 & 0.906860 & 0.915608 & 0.911908 & 0.970508 & 0.969595 \\
B & 233 & 0.953155 & 0.953155 & 0.926468 & 0.922663 & 0.949766 & 0.945705 \\
B & 234 & 0.911615 & 0.885775 & 0.890747 & 0.889539 & 0.894342 & 0.894130 \\
B & 235 & 0.787960 & 0.782165 & 0.795866 & 0.795242 & 0.757996 & 0.756442 \\
C & 42 & 0.001863 & 0.001193 & 0.001771 & 0.001771 & 0.000802 & 0.000796 \\
C & 231 & 0.008631 & 0.001360 & 0.003445 & 0.002202 & 0.000647 & 0.000641 \\
C & 232 & 0.006795 & 0.003609 & 0.008392 & 0.001048 & 0.002803 & 0.002803 \\
C & 233 & 0.092534 & 0.004517 & 0.004474 & 0.004474 & 0.005020 & 0.005012 \\
C & 234 & 0.009074 & 0.003853 & 0.002417 & 0.002417 & 0.002460 & 0.002429 \\
C & 235 & 0.003390 & 0.003390 & 0.025322 & 0.025130 & 0.005472 & 0.005452 \\
 
\bottomrule
\end{tabular}
\end{center}
\end{table}

\figfull{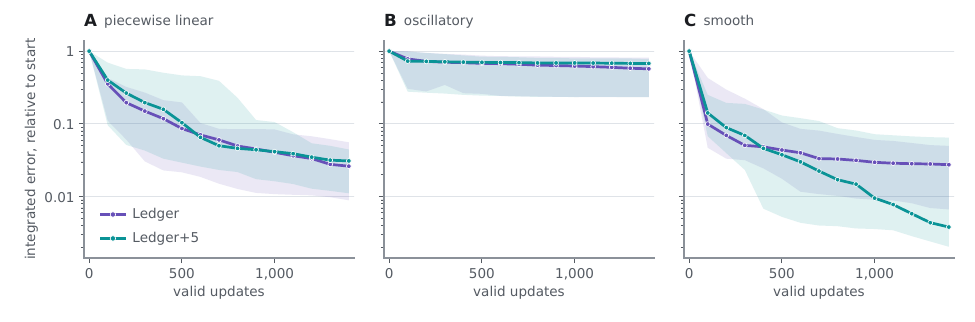}{Error over the whole input interval keeps falling. Integrated function error of the executed network, relative to its initial value, at every 100 updates. Lines are medians over the six initializations of one history condition and bands span all six. The integral is computed after the runs and stays with the evaluator.}{fig:risk}

\clearpage
\section{Additional numerical controls}
\label{app:controls}

Unless stated otherwise, the controls in this appendix use the same budget of \Qc{} evaluations as the main comparison.

\subsection{Number of adaptation samples}

Adam and BOBYQA were also run with 8, 32, 128, or 512 adaptation samples, keeping architecture, initialization, noise realizations, hyperparameters, and the \Qc-query cap fixed. Each run selects its model only by its adaptation loss and is evaluated on the same 512 independent test samples for that target. With target index $k=0,1,2$, permutations of the 512 adaptation indices use PCG64 seed $96\,110\,900+100k+r$, $r=0,\dots,4$. Smaller sample sets use prefixes of these permutations, retaining their order. Each smaller size has five shared subsets and six initializations; the full-size condition uses the original order and six initializations once. This gives 576 runs in total.

The 36 full-size runs reproduce the original trajectories. Of the 576 runs, \val{s10:runs that reached the evaluation budget} reach the cap; rounding error stops \val{s10:runs stopped earlier by rounding error} BOBYQA runs earlier, \val{s10:BOBYQA runs stopped early with 8 samples} of them with eight samples, the earliest at evaluation \val{s10:smallest number of evaluations of any run}. At that common evaluation, the eight-sample mean test loss is higher than the 512-sample mean for both methods on each target, as it is at the end (Table~\ref{tab:samples}). Intervals for the eight-minus-512 test difference resample the six initializations and five subset identifiers, preserving the reuse of the full-size condition, and use percentiles of 20,000 resamples. These controls characterize the sample requirements of the two numerical methods.

\begin{table}[h]
\caption{Mean independent-test MSE at different adaptation-set sizes. The last column is the paired eight-minus-512 difference with its pointwise 95\% interval.}
\label{tab:samples}
\begin{center}
\begin{tabular}{llccccc}
\toprule
Target & Method & 8 & 32 & 128 & 512 & Difference [interval] \\
\midrule
A & BOBYQA & 0.3968 & 0.0242 & 0.0156 & 0.0104 & $+$0.386 [0.139, 0.704] \\
A & Adam & 0.4412 & 0.0203 & 0.0130 & 0.0104 & $+$0.431 [0.137, 0.768] \\
B & BOBYQA & 3.3632 & 0.9390 & 0.6877 & 0.6610 & $+$2.702 [0.534, 6.210] \\
B & Adam & 3.7862 & 0.9777 & 0.7827 & 0.8297 & $+$2.957 [0.543, 7.008] \\
C & BOBYQA & 0.0845 & 0.0145 & 0.0040 & 0.0036 & $+$0.081 [0.017, 0.164] \\
C & Adam & 0.0976 & 0.0072 & 0.0031 & 0.0026 & $+$0.095 [0.029, 0.171] \\
 
\bottomrule
\end{tabular}
\end{center}
\end{table}

\subsection{Starting points, radius, and handoff controls}
\label{app:handoff}

With initial coordinate radius 0.1, BOBYQA was started either from the shared first LLM proposal or from the original network with only the output layer zeroed. Both the original and replacement initial evaluations count toward the budget. Both LLM histories lead both controls at all 18 starts after 50 additional evaluations. After 100, \Ledger{} is below the control started from the first LLM proposal and the control with the zeroed output layer at \val{s10:Ledger below BOBYQA started from the first LLM proposal after 100 evaluations of 18} and \val{s10:Ledger below BOBYQA started with the output layer zeroed after 100 evaluations of 18} starts and \LedgerFive{} at \val{s10:Ledger+5 below BOBYQA started from the first LLM proposal after 100 evaluations of 18} and \val{s10:Ledger+5 below BOBYQA started with the output layer zeroed after 100 evaluations of 18}; after 200 these counts are \val{s10:Ledger below BOBYQA started from the first LLM proposal after 200 evaluations of 18}, \val{s10:Ledger below BOBYQA started with the output layer zeroed after 200 evaluations of 18}, \val{s10:Ledger+5 below BOBYQA started from the first LLM proposal after 200 evaluations of 18}, and \val{s10:Ledger+5 below BOBYQA started with the output layer zeroed after 200 evaluations of 18}. All 36 start controls pass 100 updates; \val{s10:start controls that stop numerically before the budget} of them, all on B, later stop numerically, the earliest at \val{s10:earliest stop of a start control, total evaluations} total evaluations. At the end of the budget \Ledger{} remains below the control started from the first LLM proposal at \val{s10:Ledger below BOBYQA started from the first LLM proposal at the end of the budget of 18} of 18 starts and below the control with the zeroed output layer at \val{s10:Ledger below BOBYQA started with the output layer zeroed at the end of the budget of 18}. Separately, using initial radii 0.01 and 1.0 from the original state gives \Ledger{} early wins of 18/18 and 16/18, respectively, and \LedgerFive{} wins of 18/18 for both radii.

At a fixed handoff after 50 updates, initialize BOBYQA from the prefix's best evaluated state. The remaining \val{s10:evaluations that remain after a 50-update prefix} evaluations include re-evaluating the handoff state, for a total of \Qc{} evaluations including the original initialization. A reference condition restarts BOBYQA from its own prefix incumbent. The recorded radius and handoff controls comprise 108 runs, all reaching this budget: three initial radii (0.01, 0.1, and 1.0) and three handoff prefixes, each at the 18 starts. The summaries report radius sensitivity and handoff strategies separately. Table~\ref{tab:handoff} reports the three handoff prefixes. The \Ledger{} prefix averages \val{s02:Ledger: mean tokens of a 50-update prefix, in thousands},000 tokens, \val{s02:that prefix as a share of full-run usage}\% of the usage of a full \Wn-update run. Handing the best state after 50 LLM updates to BOBYQA beats a full BOBYQA run at \val{s10:Ledger prefix: wins against the full BOBYQA run of 18} (\Ledger) and \val{s10:Ledger+5 prefix: wins against the full BOBYQA run of 18} (\LedgerFive) of 18 starts.

\paragraph{Handoff at a plateau or after 200 updates.}
A second control varies the handoff time. The best evaluated state of an LLM trajectory is passed to BOBYQA as soon as 15 consecutive valid updates have set no new best loss, at update 200 at the latest, and BOBYQA uses the rest of the budget, including one evaluation to re-evaluate the handoff state. The plateau rule fires in \val{s10:plateau rule: trajectories in which the rule fires before update 200 of 36} of the 36 trajectories, after 49, 67, and 124 updates; in the other \val{s10:plateau rule: trajectories that hand off at the limit of 200 updates of 36} the LLM sets a new best loss within every 15 updates throughout its first 200 updates, and the handoff takes place at update 200. We run all 36 LLM trajectories at total budgets of 701 and \Qc{} evaluations and compare with the full LLM run, the full BOBYQA run, and a BOBYQA run restarted from its own best point at the same evaluation (Table~\ref{tab:adaptive}). At \Qc{} evaluations the hybrid reaches a lower loss than the full LLM run at \val{s10:adaptive handoff, Ledger, full budget: lower best loss than the full LLM run of 18} and \val{s10:adaptive handoff, Ledger+5, full budget: lower best loss than the full LLM run of 18} of 18 starts for the two history conditions and than the full BOBYQA run at \val{s10:adaptive handoff, Ledger, full budget: lower best loss than the full BOBYQA run of 18} and \val{s10:adaptive handoff, Ledger+5, full budget: lower best loss than the full BOBYQA run of 18}, while the LLM prefix uses \val{s10:adaptive handoff, Ledger, full budget: tokens of the prefix as a share of the full LLM run}\% and \val{s10:adaptive handoff, Ledger+5, full budget: tokens of the prefix as a share of the full LLM run}\% of the tokens of a full LLM run of that length. The handoff time matters little: with the handoff fixed at evaluation $Q=25$, 50, 100, or 200 and the same budget, the hybrid is below the full LLM run at \val{s10:fixed handoff after 25, 50, 100 or 200 evaluations, Ledger: fewest wins against the full LLM run of 18}--\val{s10:fixed handoff after 25, 50, 100 or 200 evaluations, Ledger: most wins against the full LLM run of 18} of 18 starts for \Ledger{} and \val{s10:fixed handoff after 25, 50, 100 or 200 evaluations, Ledger+5: fewest wins against the full LLM run of 18}--\val{s10:fixed handoff after 25, 50, 100 or 200 evaluations, Ledger+5: most wins against the full LLM run of 18} for \LedgerFive, and below the full BOBYQA run at \val{s10:fixed handoff after 25, 50, 100 or 200 evaluations, Ledger: fewest wins against the full BOBYQA run of 18}--\val{s10:fixed handoff after 25, 50, 100 or 200 evaluations, Ledger: most wins against the full BOBYQA run of 18} and \val{s10:fixed handoff after 25, 50, 100 or 200 evaluations, Ledger+5: fewest wins against the full BOBYQA run of 18}--\val{s10:fixed handoff after 25, 50, 100 or 200 evaluations, Ledger+5: most wins against the full BOBYQA run of 18}.

\begin{table}[h]
\caption{Handoff from the LLM to BOBYQA at a plateau or after 200 updates. ``Handoff at $Q$'' is the range of handoff evaluations; \val{s10:plateau rule: trajectories that hand off at the limit of 200 updates of 36} of the 36 trajectories hand off at $Q=201$. The three reference columns count the starts (of 18) at which the hybrid reaches a lower best loss than that reference; the last column is the token usage of the LLM prefix relative to a full LLM run with the same budget.}
\label{tab:adaptive}
\begin{center}\small
\begin{tabular}{rlccccc}
\toprule
Budget & History & Handoff at $Q$ & Full LLM & Full BOBYQA & Restarted BOBYQA & Tokens \\
\midrule
701 & \Ledger & 68--201 & 17/18 & 9/18 & 11/18 & 9.1\% \\
701 & \LedgerFive & 50--201 & 15/18 & 8/18 & 9/18 & 10.3\% \\
1,401 & \Ledger & 68--201 & 16/18 & 7/18 & 8/18 & 2.3\% \\
1,401 & \LedgerFive & 50--201 & 16/18 & 8/18 & 8/18 & 2.7\% \\
 
\bottomrule
\end{tabular}
\end{center}
\end{table}

\begin{table}[h]
\caption{BOBYQA after a 50-update prefix. Entries A--C are six-seed means of $B_{\Qn}$. Wins require a strictly lower selected endpoint than the named full-run reference: the full run of the method that supplied the prefix, or the full BOBYQA run.}
\label{tab:handoff}
\begin{center}
\begin{tabular}{lccccc}
\toprule
Prefix & A & B & C & Wins vs.\ full prefix method & Wins vs.\ full BOBYQA \\
\midrule
\Ledger & 0.0222 & 0.6510 & 0.0128 & 15/18 & 8/18 \\
\LedgerFive & 0.0172 & 0.6742 & 0.0029 & 16/18 & 9/18 \\
BOBYQA & 0.0155 & 0.7625 & 0.0027 & 7/18 & 7/18 \\
 
\bottomrule
\end{tabular}
\end{center}
\end{table}

\subsection{Search domain and surrogate of Bayesian optimization}
\label{app:bayesopt}

TuRBO-1 searches a box around the initial network, and the half-width of the box is a setting that the unbounded methods do not have. We ran three half-widths. Half-width 6 is the smallest integer that contains the best points of BOBYQA, CMA-ES, NES, SPSA, and local random search at all 18 starts, whose largest coordinate distance from the initial network is \val{s20:largest coordinate distance from the initial network to a best point of BOBYQA, CMA-ES, NES, SPSA and local random search}; half-widths 3 and 1.5 halve it twice. Half-width 3 gives the lowest mean best loss on every target (Table~\ref{tab:bayesopt}) and is the configuration of Table~\ref{tab:endpoints}. The best points of the coordinate methods and the gradient-based references lie outside this largest box in \val{s20:coordinate methods and gradient-based references: runs whose best point lies outside half-width 6 of 90} of their 90 runs, and those of the LLM at \val{s20:Ledger: starts at which the best point lies outside half-width 6 of 18} (\Ledger) and \val{s20:Ledger+5: starts at which the best point lies outside half-width 6 of 18} (\LedgerFive) of the 18 starts, at a median largest coordinate distance of \val{s20:Ledger: median coordinate distance from the initial network to its best point} and \val{s20:Ledger+5: median coordinate distance from the initial network to its best point}. For the LLM this distance is mostly one of scale. The farthest coordinate is an output weight at \val{s20:Ledger: starts at which the farthest coordinate of the best point is an output weight of 18} (\Ledger) and \val{s20:Ledger+5: starts at which the farthest coordinate of the best point is an output weight of 18} (\LedgerFive) of the 18 starts, and a hidden unit computes the same function when its output weight is multiplied by a positive factor and its input weight and bias are divided by it. With every hidden unit of the best point and of the initial network rescaled so that the magnitude of its output weight equals the norm of its input weight and bias, the medians are \val{s20:Ledger: median coordinate distance from the initial network to its best point after the hidden units are rescaled} and \val{s20:Ledger+5: median coordinate distance from the initial network to its best point after the hidden units are rescaled}, between the smallest and the largest median of the eleven numerical methods (\val{s20:numerical methods: smallest median coordinate distance after the hidden units are rescaled} and \val{s20:numerical methods: largest median coordinate distance after the hidden units are rescaled}).

We also ran Gaussian-process Bayesian optimization with a global surrogate (GP-BO) on the two larger boxes: the default model of BoTorch 0.18.1 \citep{balandat2020}, whose lengthscale prior scales with the dimension \citep{hvarfner2024}, fitted to $\log_{10}$ of the loss, with the log expected improvement \citep{ament2023} maximized from 8 restarts and a 10-point initial design. Its mean best loss is above that of TuRBO-1 at the same half-width on every target.

\begin{table}[h]
\caption{Bayesian optimization on three search domains and with a global surrogate. Entries A--C are six-seed means of $B_{\Qn}$. The last two columns count the starts (of 18) at which \Ledger{} / \LedgerFive{} has the lower best loss after 51 and after \Qc{} evaluations. TuRBO-1 with half-width 3 is the configuration of Table~\ref{tab:endpoints}.}
\label{tab:bayesopt}
\begin{center}
\begin{tabular}{lcccccc}
\toprule
Method & Half-width & A & B & C & $Q=51$ & $Q=\Qn$ \\
\midrule
TuRBO-1 & 6 & 0.0676 & 0.8758 & 0.0328 & 18/18 & 12/12 \\
TuRBO-1 & 3 & 0.0359 & 0.8351 & 0.0097 & 18/18 & 10/10 \\
TuRBO-1 & 1.5 & 0.1174 & 0.8814 & 0.0175 & 18/17 & 13/14 \\
\midrule
GP-BO & 6 & 0.0888 & 0.9201 & 0.0625 & 16/15 & 14/15 \\
GP-BO & 3 & 0.0550 & 0.9449 & 0.0191 & 17/15 & 13/14 \\
 
\bottomrule
\end{tabular}
\end{center}
\end{table}

The five configurations leave the comparison of Section~\ref{sec:budget} as it is. Every configuration has a higher mean best loss than BOBYQA on every target, and a configuration is below BOBYQA in \val{s20:of these, comparisons in which the configuration has the lower best loss} of the \val{s20:comparisons of a configuration with BOBYQA at one start} comparisons at single starts. On B all five are above both LLM conditions; on A none is below both, and on C \val{s20:C: configurations with a lower mean best loss than both LLM conditions of 5} are.

The opening needs a separate reading for TuRBO-1, whose first 50 evaluations are its initial design. With a 10-point design, \Ledger{} and \LedgerFive{} are lower after 51 evaluations at \val{s20:TuRBO-1 with a 10-point design, half-width 6: starts at which Ledger is lower after 51 evaluations of 18} and \val{s20:TuRBO-1 with a 10-point design, half-width 6: starts at which Ledger+5 is lower after 51 evaluations of 18} of the 18 starts for half-width 6 and at \val{s20:TuRBO-1 with a 10-point design, half-width 3: starts at which Ledger is lower after 51 evaluations of 18} and \val{s20:TuRBO-1 with a 10-point design, half-width 3: starts at which Ledger+5 is lower after 51 evaluations of 18} for half-width 3. GP-BO was repeated with two further generator seeds over the first 201 evaluations; across the three seeds and the two half-widths, an LLM condition is lower after 51 evaluations at \val{s20:GP-BO, three generator seeds and two half-widths: fewest starts at which an LLM condition is lower after 51 evaluations of 18} to \val{s20:GP-BO, three generator seeds and two half-widths: most starts at which an LLM condition is lower after 51 evaluations of 18} of the 18 starts. TuRBO-1 with half-width 3 catches up later: \Ledger{} is lower at \val{s20:TuRBO-1, half-width 3: starts at which Ledger is lower after 201 evaluations of 18} of the 18 starts after 201 evaluations, at \val{s20:TuRBO-1, half-width 3: starts at which Ledger is lower after 401 evaluations of 18} after 401, and at \val{s20:TuRBO-1, half-width 3: starts at which Ledger is lower at the end of 18} at the end of the budget (Table~\ref{tab:wins}). The \val{s20:Bayesian-optimization runs} Bayesian-optimization runs comprise \val{s20:runs over the full budget} over the full budget, the 18 of Table~\ref{tab:endpoints} among them, and \val{s20:runs over the first 201 evaluations} over the first 201 evaluations.

\clearpage
\section{Recorded reasoning, proposal consistency, and severe events}
\label{app:reasoning}

\subsection{Scope of the 216-reply review}
\label{app:review}

We review the saved CoT records around three externally checkable elements: historical values cited in a calculation, the final adopted parameter plan, and its implementation in the submitted vector. The review covers 216 replies. In each of the 36 trajectories, ordered lexicographically by run identifier, one valid reply is drawn uniformly from each of updates 1--233, 234--466, 467--700, 701--933, 934--1,166, and 1,167--1,400. NumPy's \texttt{default\_rng(20261111)} draws the first three strata and \texttt{default\_rng(20261123)} the last three. Sampling used the run identifier and the update index only. For each reply we review the final 1,300 characters of the recorded reasoning trace, the submitted parameter JSON, and, where the plan names an earlier evaluated point as its baseline, that point; this is the case in \val{s09:samples whose plan names an earlier evaluated point as its baseline} replies. We reconstruct the final committed action; intermediate proposals that the reasoning abandons are left aside. In the last three strata a value named in the plan is read as the decimal written in the reasoning.

Of the 216 reconstructed final parameter vectors, \val{s09:reviewed final plans equal to the submitted vector after float32 conversion} agree elementwise, after float32 conversion, with the submitted parameters. In \val{s09:reviewed final plans that differ from the submission in one coordinate by one float32 unit} replies one coordinate of the submission is the neighboring float32 value of the planned decimal: the reply writes a long expansion such as 5.950000286102295 for a planned 5.95. In C, seed 232, \Ledger, reply 915, the plan changes one hidden bias and keeps all other current values; the reasoning reads the current value 0.18721 of another bias as 0.1872, and the submission carries 0.1872. Local forward replay reproduces the saved loss for each submitted vector. Of the executed proposals, \val{s09:updates 1-700: sampled updates that lower the preceding loss} of the first 108 and \val{s09:updates 701-1,400: sampled updates that lower the preceding loss} of the last 108 lower the preceding loss, \val{s09:updates 1-700: sampled updates that tie it} and \val{s09:updates 701-1,400: sampled updates that tie it} tie it, and \val{s09:updates 1-700: sampled updates that set a record beyond tolerance} and \val{s09:updates 701-1,400: sampled updates that set a record beyond tolerance} exceed the tolerance for a new historical minimum. Over all 216, \val{s09:sampled updates that lower the preceding loss} lower the preceding loss, \val{s09:sampled updates that tie it} tie it, \val{s09:sampled updates that raise it} raise it, and \val{s09:sampled updates that set a record beyond tolerance} set a record beyond the tolerance. These counts describe the reviewed final actions.

Three reviewed explanations contain further identifiable problems. In A, seed 42, \Ledger, reply 192, an activation-interval expansion for a negative input weight is described as a contraction. In B, seed 234, \LedgerFive, reply 419, the stated predicted decrease approximately doubles 0.000447 to 0.000894. In B, seed 234, \LedgerFive, reply 1,033, the reasoning returns to the best evaluated vector and lists its values and loss correctly, and labels it with the identifier of the worse point that it is leaving. The reconstruction of the final committed action is the same in all three cases. A separate numbering question in C, seed 42, \LedgerFive, reply 426 is resolved by the request's two index systems: the cited decision index 423 corresponds to numerical-ledger point identifier 421. The final parameters and numerical outcome are unchanged by that clarification. The review thus establishes that the final commitments in the sample are executed as stated up to the copying differences above, and it documents specific errors in the accompanying explanations.

\paragraph{Execution integrity.} We parse every submitted JSON vector and compare it with the weights that were loaded and evaluated. All \Nall{} valid updates match bitwise. Of the \val{s02:invalid replies} invalid replies (\val{s02:Ledger: invalid replies}\% of the replies in \Ledger{} and \val{s02:Ledger+5: invalid replies}\% in \LedgerFive), none triggers a target evaluation; Appendix~\ref{app:interface} lists their kinds.

\subsection{Complete severe-event list}
\label{app:severe}

Define a severe event within the window by $L_q>10L_{q-1}$. The recovery time is the first positive $k$ with $L_{q+k}\le L_{q-1}$. The new-record time is the first positive $k$ with $L_{q+k}<B_{q-1}-\tau(B_{q-1})$. Table~\ref{tab:severe} lists all \val{s08:updates with L q > 10 L q-1} events, belonging to \val{s08:trajectories containing them} trajectories. \val{s08:recoveries at the next evaluation} recover at the next evaluation, and the longest recovery takes \val{s08:longest wait for a recovery, in evaluations} evaluations. At first recovery, \val{s08:first recoveries that reach a previous vector} return to the immediately preceding full weight vector, \val{s08:first recoveries that reach a older vector} return to an older vector, and \val{s08:first recoveries that reach a new vector} reach a previously unevaluated vector. All of them improve on the pre-event historical best beyond the tolerance, after a median of \val{s08:evaluations to a new record after an event, median} and at most \val{s08:longest wait for a new record after an event} evaluations, within eight for \val{s08:events followed by a new record within 8 evaluations} of them (Figure~\ref{fig:recovery}). The restoration test of Section~\ref{sec:recovery} sets two groups of the weights that an event changes back to their preceding values: the weights whose sign flipped while their magnitude changed by at most 5\%, and the weights that took the preceding nonzero value of another weight of the same tensor. An event counts as removed when the loss of the restored vector is within twice the preceding loss; this holds for \val{s08:events removed by restoring the weights whose sign flipped} events with the signs restored and for \val{s08:events removed by restoring weights that took the value of another weight} further events with the displaced values restored as well. At the median an event changes \val{s08:weights changed at an event, median} weights, and in \val{s08:events in which one weight is set to the exact negative of its value in the preceding or in one of the 30 earlier states} events a weight is set to the exact negative of a value that it held in the preceding state or in one of the 30 before it.

\begin{table}[h]
\caption{All severe increases ($L_q>10L_{q-1}$) in the \Wn-update window. $T$ is reply number and $q$ is evaluation number. Recovery and record columns count subsequent evaluations to first recovery and to a material new historical minimum.}
\label{tab:severe}
\begin{center}
\begin{tabular}{lllrrrrcc}
\toprule
Target & Seed & History & $T$ & $q$ & Previous loss & Spike loss & Recovery & Record \\
\midrule
A & 42 & \Ledger & 838 & 838 & 0.058326 & 3.785652 & 1 & 1 \\
A & 231 & \Ledger & 203 & 204 & 0.109457 & 1.736871 & 1 & 1 \\
A & 231 & \Ledger & 528 & 527 & 0.087082 & 6.747170 & 1 & 4 \\
A & 231 & \Ledger & 1300 & 1295 & 0.057238 & 6.735798 & 1 & 2 \\
A & 231 & \LedgerFive & 817 & 815 & 0.043661 & 6.271120 & 1 & 1 \\
A & 232 & \Ledger & 571 & 571 & 0.089401 & 0.986422 & 1 & 4 \\
A & 233 & \Ledger & 1298 & 1284 & 0.028682 & 11.081276 & 1 & 1 \\
A & 233 & \Ledger & 1302 & 1288 & 0.028372 & 424.412292 & 2 & 5 \\
A & 235 & \Ledger & 1159 & 1157 & 0.038513 & 1.387111 & 2 & 3 \\
A & 235 & \LedgerFive & 780 & 778 & 0.144648 & 49.220673 & 1 & 2 \\
B & 232 & \LedgerFive & 747 & 745 & 0.796667 & 2368.683594 & 1 & 2 \\
B & 233 & \Ledger & 873 & 870 & 0.838160 & 25.141489 & 1 & 4 \\
B & 234 & \LedgerFive & 405 & 405 & 0.860642 & 8.972872 & 1 & 1 \\
B & 234 & \LedgerFive & 423 & 423 & 0.860252 & 1396.988281 & 1 & 4 \\
B & 234 & \LedgerFive & 1227 & 1223 & 0.858681 & 1257.371216 & 1 & 4 \\
B & 234 & \LedgerFive & 1270 & 1266 & 0.858660 & 9.834162 & 1 & 17 \\
B & 235 & \LedgerFive & 488 & 489 & 0.772248 & 260.300873 & 2 & 5 \\
B & 235 & \LedgerFive & 1154 & 1151 & 0.731783 & 8.025689 & 1 & 1 \\
C & 42 & \Ledger & 36 & 37 & 0.212040 & 4.271721 & 3 & 3 \\
C & 42 & \Ledger & 339 & 338 & 0.081316 & 0.921796 & 1 & 1 \\
C & 42 & \Ledger & 423 & 422 & 0.068304 & 3.455293 & 1 & 1 \\
C & 42 & \Ledger & 506 & 504 & 0.048380 & 35.508110 & 1 & 7 \\
C & 42 & \Ledger & 758 & 755 & 0.028900 & 0.836233 & 2 & 3 \\
C & 42 & \Ledger & 1332 & 1317 & 0.019113 & 3.831037 & 1 & 1 \\
C & 42 & \Ledger & 1390 & 1374 & 0.018824 & 1.449813 & 1 & 7 \\
C & 42 & \LedgerFive & 777 & 773 & 0.023207 & 0.757536 & 1 & 3 \\
C & 42 & \LedgerFive & 1225 & 1221 & 0.014622 & 0.991418 & 1 & 2 \\
C & 231 & \Ledger & 535 & 532 & 0.083155 & 3.108306 & 1 & 8 \\
C & 233 & \Ledger & 9 & 10 & 0.540124 & 21.270699 & 1 & 1 \\
C & 233 & \Ledger & 1317 & 1314 & 0.011021 & 0.313974 & 1 & 2 \\
C & 235 & \Ledger & 68 & 69 & 0.181626 & 2.722922 & 1 & 1 \\
 
\bottomrule
\end{tabular}
\end{center}
\end{table}

\paragraph{A useful plan can fail during submission.} The three largest contributors in Figure~\ref{fig:geometry} are transcription slips that the records make visible. On B, seed 232, \LedgerFive, the reasoning at reply $T=747$ decides to return to an earlier best point and copies its parameters, but writes hidden bias $b_6$ as $+\val{s08:B/232/Ledger+5 T=747: b 6 submitted}$ where the earlier point has $\val{s08:B/232/Ledger+5 T=747: b 6 restored by the next reply}$. The loss rises from \val{s08:B/232/Ledger+5 T=747: loss before} to \val{s08:B/232/Ledger+5 T=747: loss after}; the next reply restores the sign. On B, seed 234, \LedgerFive, the reasoning at $T=1227$ refines $b_3$ near $\val{s08:B/234/Ledger+5 T=1227: b 3 before}$, discusses its magnitude, and writes ``choose b3=0.9400''; the submitted value \val{s08:B/234/Ledger+5 T=1227: b 3 submitted} lacks the minus sign, the loss rises from \val{s08:B/234/Ledger+5 T=1227: loss before} to \val{s08:B/234/Ledger+5 T=1227: loss after}, and the next reply decides to ``revert to best''. On C, seed 42, \Ledger, reply $T=506$ intends to update hidden bias $b_5$ and writes the value into $b_4$. The loss rises from 0.04838 to 35.50811; the next reasoning record identifies that $b_4$ changed from $-0.58405$ to $+1.11024$, the submitted vector changes only that parameter back, and the loss returns to 0.04838. In each case the intended vector and the submitted vector differ in one entry, and the controller repairs the entry at its next reply.

\subsection{A complete-plan reconstruction}
\label{app:plan}

One of the severe events, on A, seed 235, \LedgerFive, at $T=780$, permits a complete-plan counterfactual. The final plan restores $b_6=0.4633$, restores $v_6=0.053$, and changes $v_3$ to $16.28$, leaving other coordinates unchanged. The actual response performs the first two edits but writes $16.28$ into $v_2$. Reconstructing all three planned edits at the same preceding state gives Table~\ref{tab:plan}. The complete plan reduces the integrated error by 47.09\%. The actual misplaced submission has approximately 596 times the plan's integrated error. The next observed update restores the misplaced $v_2$, producing an integrated error close to that of the complete plan without carrying out its $v_3$ adjustment; the adaptation loss falls from \val{s08:A/235/Ledger+5 reply 780: loss before} before the event to \val{s08:A/235/Ledger+5 reply 780: loss after the repair}. This comparison identifies a useful planned update whose failure occurs during submission, using the full plan. Appendix~\ref{app:snapshot} states the provenance of its states.

\begin{table}[h]
\caption{Complete-plan reconstruction for A, seed 235, $T=780$. The counterfactual changes this one submission only and is evaluated at the original precision.}
\label{tab:plan}
\begin{center}
\begin{tabular}{lcc}
\toprule
State & Adaptation MSE & Integrated error $R$ \\
\midrule
Before the update & 0.14464824 & 0.15635253 \\
Complete stated plan & 0.07804384 & 0.08272926 \\
Actual misplaced submission & 49.22067261 & 49.30955008 \\
Next observed repair & 0.07804043 & 0.08272733 \\
\bottomrule
\end{tabular}
\end{center}
\end{table}

\clearpage
\section{Offline computation ledger}
\label{app:ledger}

Apart from the feedback intervention of Section~\ref{sec:contingent}, which sends 400 requests, the analyses of Sections~\ref{sec:actions} and~\ref{sec:reasoning} operate on recorded trajectories and request no controller replies. The 198 numerical runs use $198\times\Qn$ float32 objective calls. The same-state comparison evaluates the three-point and reverse candidates at each of its \val{s05:rows of the candidate table} states and the clipped proposal at the \val{s05:actual proposals outside the bounded interval} states whose proposal lies outside the bounded interval; the slope-sign rule and the loss-contingent statistics read recorded weights, recorded losses, and the candidate table and add no objective calls. The integrated-error readouts evaluate \val{s04:distinct task-weight states among the readouts} distinct task--weight states by quadrature.

Continuous-coordinate calculations, RMS boundary searches, and integration nodes are float64 computations on the local examples, recorded separately from float32 objective calls and from every method's evaluation budget. The output-matched diagnostic covers \val{s07:coordinate opportunities checked} coordinate opportunities, each with a direct loss and feasibility check. Fixed data, parameter arrays, coefficients, candidate tables, and explicit index conventions define the numerical objects needed to reproduce these analyses, and the results of the offline analyses stay outside the recorded controller histories.

\section{Evidence snapshot and replay}
\label{app:snapshot}

The supplementary archive preserves the numerical trajectory arrays of all 234 runs over the \Wn-update window, exact target coefficients and fixed examples, a record of every reply in the analysis windows (validity and token usage), the same-state candidate table, the integrated-error readouts, the geometric minima, the 216 sampled replies with their recorded reasoning and submitted vectors, the complete requests of the first 108 of these replies, one-row-per-run summaries of the control experiments, the trajectories of the Bayesian-optimization runs of Appendix~\ref{app:bayesopt}, the trajectories and reply records of the reasoning-off runs and of the three interface variants, and the 200 states of the feedback intervention with both replies to each. Analysis scripts that depend only on NumPy recompute, from these files, the endpoint summaries, paired statistics, per-block statistics, integrated errors, capacity bounds, candidate construction and comparisons, loss-contingent statistics, streaks, severe events, the feasibility of every stored geometric minimum, and the statistics of the reasoning, interface, and feedback experiments. Each script prints the recomputed value beside the value reported in this manuscript, the plotting scripts regenerate the data figures, and a manifest of file hashes identifies the evidence snapshot. The archive includes the two replies quoted in Figure~\ref{fig:protocol}. It also holds the trajectories, reply records, and intervention replies of the replication of Appendix~\ref{app:replication} inside its analysis windows, and the data of the pilot trajectory of Appendix~\ref{app:pilot}, each with a script that recomputes its values.

The archived request bodies specify the model identifier, temperature, reasoning option, and request seed reported above; the output-token cap and top-$p$ are left at the model's defaults. The archive also contains the code of the experiments: the construction of every request, the validation and execution of a reply, the adaptation loop, the eleven numerical methods, and the numerical controls of Appendix~\ref{app:controls}. A check script compares this code with the archived records. It rebuilds the archived requests character for character from the released weights, losses, and reply records, reproduces the archived trajectories when the loop is driven with the recorded submissions, and runs the numerical methods and the controls again with results that equal the archived ones bit for bit; the further Bayesian-optimization runs of Appendix~\ref{app:bayesopt} are run again over their first 100 evaluations. Running the loop anew requires access to a controller model, and its replies are sampled, so a new run yields new trajectories. The control experiments are represented by one summary row per run.

For the A reply-780 case, the supplement contains the parameter vector before the update, the complete three-edit plan, the misplaced submission, and the next repair, at full precision; the first, third, and fourth are states of the released trajectory. The associated script recomputes the adaptation losses and integrated errors of the four states.

\clearpage
\section{Replication with a second controller}
\label{app:replication}

Section~\ref{sec:replication} repeats the measurements of the main study with a second controller. This appendix gives the settings, the results by condition, and an earlier single trajectory of 912 updates with the same model.

\subsection{Settings}

The second controller is Qwen3.8-27B \citep{qwen2026} with 8-bit floating-point weights. It is a dense model with 27.8 billion parameters, about one twentieth of the 552 billion backbone parameters of the main controller, a mixture-of-experts model that activates 8 billion of them per token while reading a request and 16 billion while generating \citep{deepseek2026v41flash}. Every trajectory starts from the initial network and the first request of the corresponding main run, so the two controllers receive identical first requests, and it uses the same system message, temperature (0.6), reasoning effort (low), seed rule, executor, and evaluator. These generation settings are those of the main study; the model card of the second controller recommends temperature 1.0 when reasoning is enabled and sets its highest reasoning effort by default, noting that a lower effort can bring more failures and retries in multi-turn tasks \citep{qwen2026}. The reduced interfaces and the reasoning-off mode are those of Appendix~\ref{app:request}. Table~\ref{tab:replicationsettings} lists what differs. The user message carries the same fields and values as in the main study. The opening requests of every trajectory use the field order of the main study, and later requests list the history before the current point. This later order places first the fields that repeat from one request to the next, the protocol, the architecture, the parameter schema, and the ledger, so that each request begins with the text of the one before it and the computation of that shared beginning can be reused. With the full interface the order changes at a reply between the \val{s19:second controller, reasoning on: first reply with the history before the current point, earliest}th and the \val{s19:second controller, reasoning on: first reply with the history before the current point, latest}th. The model's own context spans 262,144 tokens, and its position encoding is rescaled by a factor of four so that longer requests are accepted. Inside the 500-update windows all but \val{s19:second controller, reasoning on: requests longer than 262,144 tokens} requests are shorter than 262,144 tokens, which makes 500 updates the horizon that this model's own context holds for every one of the 36 trajectories; \val{s19:intervention: requests longer than 262,144 tokens of 400} of the 400 intervention requests, which carry ledgers of the main controller, are longer, up to \val{s19:intervention: longest request, thousands of tokens} thousand tokens.

\begin{table}[h]
\caption{The replication next to the main study. All entries that the table omits are identical: targets, adaptation examples, initial networks, first requests, system message, temperature, reasoning effort, seed rule, executor, and evaluator.}
\label{tab:replicationsettings}
\begin{center}\small
\begin{tabularx}{\linewidth}{@{}l>{\raggedright\arraybackslash}X>{\raggedright\arraybackslash}X@{}}
\toprule
 & Main study & Replication \\
\midrule
Controller & DeepSeek-V4.1-Flash & Qwen3.8-27B, 8-bit floating-point weights \\
Parameters & 552 billion (backbone), mixture of experts, 16 billion active per generated token & 27.8 billion, dense \\
Order of the user-message fields & current point before the history & history before the current point \\
Context & as provided by the model & 262,144 tokens, positions rescaled fourfold \\
Output-token limit & none set & 131,072 \\
Valid updates, full interface & \Wn{} & 500 \\
Valid updates, reasoning off & 500 & 500 \\
Valid updates, each reduced interface & 200 & 200 \\
Feedback intervention & 200 states of its \Ledger{} trajectories & the same 200 states \\
\bottomrule
\end{tabularx}
\end{center}
\end{table}

The \val{s19:trajectories of the second controller} trajectories contain \val{s19:valid updates of the second controller in the windows} valid updates and \val{s19:replies of the second controller in the windows} replies inside these windows. All statistics below use the definitions and the code of the main analysis, and the values of the main controller are recomputed over the same windows.

\subsection{Results}

\paragraph{Sustained reduction.}
With the full interface and reasoning enabled, all \val{s19:second controller: trajectories with L 501 < L 1 of 36} trajectories end below their initial loss and \val{s19:second controller: trajectories with L 501 < L 251 < L 1 of 36} satisfy $L_{501}<L_{251}<L_1$. Every trajectory sets new records in each of the five blocks of 100 updates: the block medians fall from \val{s19:second controller, updates 1-100: records per trajectory, median} to \val{s19:second controller, updates 401-500: records per trajectory, median} records per trajectory, and the smallest count of one trajectory in one block is \val{s19:second controller, updates 401-500: records per trajectory, minimum} (for the main controller over the same window, medians of \val{s19:main controller, updates 1-100: records per trajectory, median} and \val{s19:main controller, updates 401-500: records per trajectory, median} and a smallest count of \val{s19:main controller, updates 401-500: records per trajectory, minimum}). \val{s19:second controller: updates that lower the loss}\% of the updates lower the loss and \val{s19:second controller: updates that set a record}\% set a record, against \val{s19:main controller: updates that lower the loss}\% and \val{s19:main controller: updates that set a record}\%. The median ratios $L_{501}/L_1$ are \val{s19:second controller, A: median L 501/L 1}, \val{s19:second controller, B: median L 501/L 1}, and \val{s19:second controller, C: median L 501/L 1} on A, B, and C (main controller: \val{s19:main controller, A: median L 501/L 1}, \val{s19:main controller, B: median L 501/L 1}, \val{s19:main controller, C: median L 501/L 1}). Table~\ref{tab:replicationbest} gives the mean best losses. In the geometric mean over paired trajectories the best loss of the second controller is \val{s19:geometric mean ratio of best loss after 500 updates, second controller over main controller} times that of the main controller (95\% interval over the six initializations \val{s19:second over main: ratio interval, lower}--\val{s19:second over main: ratio interval, upper}), and it is the lower one in \val{s19:starts at which the second controller reaches the lower best loss of 36} of the 36 trajectories.

The integrated error of Section~\ref{sec:risk} falls with the adaptation loss: $R_{501}<R_1$ in all \val{s19:second controller: trajectories with R 501 < R 1 of 36} trajectories and $R_{501}<R_{251}<R_1$ in \val{s19:second controller: trajectories with R 501 < R 251 < R 1 of 36}. The remaining trajectory ends on an update that raises the loss, and with the state of lowest adaptation loss at each count all \val{s19:second controller: trajectories with R 501 < R 251 < R 1 at the states of lowest adaptation loss of 36} are ordered. The median ratios $R_{501}/R_1$ are \val{s19:second controller, A: median R 501/R 1}, \val{s19:second controller, B: median R 501/R 1}, and \val{s19:second controller, C: median R 501/R 1} on A, B, and C (main controller: \val{s19:main controller, A: median R 501/R 1}, \val{s19:main controller, B: median R 501/R 1}, \val{s19:main controller, C: median R 501/R 1}). The held-out MSE after 500 updates is below that of the initial network in all \val{s19:second controller: trajectories with held-out error after 500 updates below that of the initial network of 36} trajectories, and it is \val{s19:second controller: median ratio of held-out error to adaptation loss after 500 updates} times the adaptation loss at the median (main controller: \val{s19:main controller: median ratio of held-out error to adaptation loss after 500 updates}).

\begin{table}[h]
\caption{Mean best adaptation loss after 500 valid updates over the six initializations, for the two controllers with reasoning enabled, and the geometric mean ratios of best loss per target: second controller over main controller, and the second controller with reasoning disabled over enabled.}
\label{tab:replicationbest}
\begin{center}\small
\begin{tabular}{lcccccc}
\toprule
 & \multicolumn{2}{c}{Main controller} & \multicolumn{2}{c}{Second controller} & Second / & Reasoning \\
\cmidrule(lr){2-3}\cmidrule(lr){4-5}
Target & \Ledger & \LedgerFive & \Ledger & \LedgerFive & main & off / on \\
\midrule
A & 0.1110 & 0.1897 & 0.3679 & 0.2207 & 1.50 & 5.41 \\
B & 0.8517 & 0.8521 & 0.8861 & 0.9157 & 1.06 & 1.19 \\
C & 0.0859 & 0.0662 & 0.1585 & 0.0914 & 1.64 & 7.48 \\
 
\bottomrule
\end{tabular}
\end{center}
\end{table}

The opening differs between the two models. The first proposal of the second controller raises the loss in the median trajectory, to \val{s19:second controller: median loss after the first proposal relative to L 1} times the initial loss, where that of the main controller lowers it to \val{s19:main controller: median loss after the first proposal relative to L 1}. The early lead over numerical search is present nevertheless: after 50 updates the second controller is below a derivative-free method in \val{s19:second controller, Ledger at Q=51: paired comparisons with derivative-free methods won of 162} (\Ledger) and \val{s19:second controller, Ledger+5 at Q=51: paired comparisons with derivative-free methods won of 162} (\LedgerFive) of the 162 paired comparisons of Section~\ref{sec:budget}, against \val{s19:main controller, Ledger at Q=51: paired comparisons with derivative-free methods won of 162} and \val{s19:main controller, Ledger+5 at Q=51: paired comparisons with derivative-free methods won of 162} for the main controller; after 500 updates the counts are \val{s19:second controller, Ledger at Q=501: paired comparisons with derivative-free methods won of 162} and \val{s19:second controller, Ledger+5 at Q=501: paired comparisons with derivative-free methods won of 162} against \val{s19:main controller, Ledger at Q=501: paired comparisons with derivative-free methods won of 162} and \val{s19:main controller, Ledger+5 at Q=501: paired comparisons with derivative-free methods won of 162}. The first proposal raises the loss in \val{s19:second controller: starts at which the first proposal raises the loss of 36} of the 36 trajectories (main controller: \val{s19:main controller: starts at which the first proposal raises the loss of 36}), and in these trajectories the second controller wins \val{s19:second controller: paired comparisons with derivative-free methods at Q=51 won at these starts} of the \val{s19:second controller: paired comparisons with derivative-free methods at Q=51 at these starts} comparisons after 50 updates. The lead also holds against a numerical method that is given a head start. BOBYQA started from the initial network with its output layer set to zero (Appendix~\ref{app:handoff}) is above the second controller after 50 evaluations at \val{s19:second controller, Ledger: below BOBYQA started with the output layer zeroed after 50 evaluations of 18} (\Ledger) and \val{s19:second controller, Ledger+5: below BOBYQA started with the output layer zeroed after 50 evaluations of 18} (\LedgerFive) of the 18 starts, and after 100 evaluations at \val{s19:second controller, Ledger: below BOBYQA started with the output layer zeroed after 100 evaluations of 18} and \val{s19:second controller, Ledger+5: below BOBYQA started with the output layer zeroed after 100 evaluations of 18}. The second controller first falls below both the initial loss and the loss of that zeroed network after a median of \val{s19:second controller: first update below the initial loss and below the loss with a zeroed output layer, median} updates, the main controller after \val{s19:main controller: first update below the initial loss and below the loss with a zeroed output layer, median}.

\paragraph{Direction changes follow the loss.}
After a single-coordinate step that raises the loss, the next step on the same coordinate reverses in \val{s19:second controller: reversals after a rise} of \val{s19:second controller: same-coordinate pairs after a rise} cases (\val{s19:second controller: reversal after a rise}\%); after a step that lowers it, in \val{s19:second controller: reversals after a fall} of \val{s19:second controller: same-coordinate pairs after a fall} (\val{s19:second controller: reversal after a fall}\%). By history condition the rates after a rise are \val{s19:second controller, Ledger: reversal after a rise}\% in \Ledger{} and \val{s19:second controller, Ledger+5: reversal after a rise}\% in \LedgerFive. The second controller rarely answers a rise with an exact return to the preceding vector (\val{s19:second controller: exact return after a rise}\%, against \val{s19:main controller: exact return after a rise}\%), and \val{s19:second controller: proposals that revisit an earlier vector}\% of its proposals revisit an earlier vector (\val{s19:main controller: proposals that revisit an earlier vector}\%).

In the feedback intervention the second controller reads states and ledgers that the main controller produced. Of its 400 replies, \val{s19:intervention: invalid replies of 400} are invalid; an invalid reply counts as no reversal, and among the valid replies the reversal rates are \val{s19:intervention, shown a rise: reversals among valid replies}\% when a rise is shown and \val{s19:intervention, shown a fall: reversals among valid replies}\% when a fall is shown. It changes the same coordinate again in \val{s19:intervention, shown a rise: replies that change only the same coordinate} of the 200 replies shown a rise and \val{s19:intervention, shown a fall: replies that change only the same coordinate} of the 200 shown a fall (main controller: \val{s16:shown a rise: replies that change only the same coordinate} and \val{s16:shown a fall: replies that change only the same coordinate}), and it reverses the previous step in \val{s19:intervention, shown a rise: reversals} and \val{s19:intervention, shown a fall: reversals} of them. At \val{s19:intervention: states that reverse only when shown a rise} states the reply reverses only when a rise is shown and at \val{s19:intervention: states that reverse only when shown a fall} only when a fall is shown. The difference between the two reversal rates is \val{s19:intervention: difference in reversal rate, mean over the six initializations points} percentage points in the mean over the six initializations (95\% interval \val{s19:intervention: interval of the difference, lower points}--\val{s19:intervention: interval of the difference, upper points}; smallest per-initialization difference \val{s19:intervention: smallest per-initialization difference points}), against \val{s16:difference in reversal rate, shown rise minus shown fall, mean over the six initializations points} for the main controller. These rates count as a reversal only a reply that changes that coordinate alone. Shown a rise, the second controller changes a mean of \val{s19:intervention, shown a rise: mean number of coordinates changed by a valid reply} weights per reply (\val{s19:intervention, shown a fall: mean number of coordinates changed by a valid reply} when shown a fall), and \val{s19:intervention, shown a rise: replies that move the coordinate of the preceding step} of its 200 replies move the coordinate of the preceding step, \val{s19:intervention, shown a rise: replies that move it against the preceding step} of them against that step; shown a fall, \val{s19:intervention, shown a fall: replies that move the coordinate of the preceding step} move it and \val{s19:intervention, shown a fall: replies that move it against the preceding step} against the step. Under this second count of Section~\ref{sec:contingent}, a post hoc analysis added after these replies had been examined, the rates are \val{s19:intervention, shown a rise: replies that move it against the preceding step, among all requests}\% and \val{s19:intervention, shown a fall: replies that move it against the preceding step, among all requests}\%, a difference of \val{s19:intervention, wider count: difference in rate, shown rise minus shown fall, mean over the six initializations points} percentage points in the mean over the six initializations (95\% interval \val{s19:intervention, wider count: interval of the difference, lower points}--\val{s19:intervention, wider count: interval of the difference, upper points}); the main controller has \val{s16:shown a rise: replies that move it against the preceding step, among all requests}\% and \val{s16:shown a fall: replies that move it against the preceding step, among all requests}\% (\val{s16:wider count: difference in rate, shown rise minus shown fall, mean over the six initializations points} points, \val{s16:wider count: interval of the difference, lower points}--\val{s16:wider count: interval of the difference, upper points}). The effect has the same sign in the requests that fit the model's own context and in the longer ones: the reversal rates when a rise and a fall are shown are \val{s19:intervention, shown a rise, requests within 262,144 tokens: reversals}\% and \val{s19:intervention, shown a fall, requests within 262,144 tokens: reversals}\% in the former and \val{s19:intervention, shown a rise, requests beyond 262,144 tokens: reversals}\% and \val{s19:intervention, shown a fall, requests beyond 262,144 tokens: reversals}\% in the latter.

\paragraph{Streaks with steps of constant size.}
Single-weight streaks of three or more updates cover \val{s19:second controller: share of the updates after update 50 in single-weight streaks of at least 3}\% of the updates after the first 50 (\val{s19:main controller: share of the updates after update 50 in single-weight streaks of at least 3}\% for the main controller) and carry \val{s19:second controller: share of the improvement after update 50 in single-weight streaks of at least 3}\% of the improvement; streaks on any fixed set of weights carry \val{s19:second controller: share of the improvement after update 50 in streaks of at least 3 on any fixed coordinate set}\% (\val{s19:main controller: share of the improvement after update 50 in streaks of at least 3 on any fixed coordinate set}\%). Inside the streaks the step keeps its size: over \val{s19:second controller: step ratios in single-weight streaks} consecutive pairs of steps the median ratio is \val{s19:second controller: median ratio of a step to the preceding step in single-weight streaks}, against \val{s19:main controller: median ratio of a step to the preceding step in single-weight streaks} for the main controller. \val{s19:second controller: step ratios in single-weight streaks that equal one}\% of these ratios equal one and \val{s19:second controller: step ratios in single-weight streaks above one}\% exceed it (main controller: \val{s19:main controller: step ratios in single-weight streaks that equal one}\% and \val{s19:main controller: step ratios in single-weight streaks above one}\%).

The check of Section~\ref{sec:geometry} on the length of a step applies to both controllers. Of the \val{s19:second controller: single-weight steps that lower the float64 loss} single-weight steps of the second controller that lower the loss, a doubled step gives a lower loss than the executed and the halved step in \val{s19:second controller: of these, twice the step gives the lowest loss of half, executed and double}\%, the executed step is the best of the three in \val{s19:second controller: of these, the executed step gives the lowest loss}\%, and a fourfold step is better still in \val{s19:second controller: loss-lowering steps for which four times the step is better still}\%. Over the same window the main controller has \val{s19:main controller: of these, twice the step gives the lowest loss of half, executed and double}\%, \val{s19:main controller: of these, the executed step gives the lowest loss}\%, and \val{s19:main controller: loss-lowering steps for which four times the step is better still}\% among \val{s19:main controller: single-weight steps that lower the float64 loss} steps. Among the steps that raise the loss, a halved step lowers it in \val{s19:second controller: of these, half the step lowers the loss below its starting value}\% for the second controller and \val{s19:main controller: of these, half the step lowers the loss below its starting value}\% for the main one. A successful step of either controller thus tends to stop short, and the steps of the second controller, which do not grow inside a streak, stop short more often.

\paragraph{Failures and their repair.}
In \val{s19:second controller: updates with L q > 10 L q-1} updates of \val{s19:second controller: trajectories containing them} trajectories the loss jumps more than tenfold, up to a factor of \val{s19:second controller: factor of the loss increase, largest}. All are repaired by the controller: \val{s19:second controller: repaired at the next evaluation} at the next evaluation, \val{s19:second controller: repaired within 3 evaluations} within three, and the slowest after \val{s19:second controller: longest wait for a repair, in evaluations}. Over the same window the main controller has \val{s19:main controller: updates with L q > 10 L q-1} such updates, all repaired within three evaluations. The events differ in origin from those of the main study. Of the \val{s19:second controller: updates with L q > 10 L q-1} events, \val{s19:second controller: events that are the first proposal} are first proposals. At the median an event changes \val{s19:second controller: weights changed at an event, median} weights, against \val{s08:weights changed at an event, median} in the main study, and \val{s19:second controller: events that change a single weight} event changes a single weight, against \val{s08:events that change a single coordinate} of the \val{s08:updates with L q > 10 L q-1}. In the restoration test of Section~\ref{sec:recovery}, setting back the weights whose sign flipped removes \val{s19:second controller: events removed by restoring the weights whose sign flipped} events and setting back the values that moved to another position \val{s19:second controller: events removed by restoring weights that took the value of another weight} further ones, against \val{s08:events removed by restoring the weights whose sign flipped} and \val{s08:events removed by restoring weights that took the value of another weight} of the \val{s08:updates with L q > 10 L q-1} events of the main controller. Most spikes of the second controller thus follow a change of several weights to new values, and the reasoning can announce such a change as an experiment. Before reply 427 on target B, seed 231, \LedgerFive, which changes \val{s19:B/231/Ledger+5 reply 427: weights changed} weights and raises the loss \val{s19:B/231/Ledger+5 reply 427: factor of the loss increase}-fold, it ends: ``This is a bold structural change. If the target is convex and roughly quadratic, this might do much better than the current 2-bend model. If not, it'll be worse, but at least I'll learn something.'' A valid update uses a mean of \val{s19:second controller, reasoning on: input tokens per valid update, thousands} thousand input and \val{s19:second controller, reasoning on: output tokens per valid update} output tokens.

\paragraph{Invalid replies.}
Invalid replies are more frequent than with the main controller: \val{s19:second controller, reasoning on: invalid replies}\% of the replies with reasoning enabled, \val{s19:second controller, reasoning on: invalid replies that are malformed JSON}\% of them malformed JSON, against \val{s02:invalid replies} of \val{s02:reply records in the 36 windows} replies in the main study (\val{s19:main controller: invalid replies in the windows of 500 valid updates}\% over the same windows of 500 updates). They concentrate in \Ledger{} (\val{s19:second controller, reasoning on, Ledger: invalid replies}\% of its replies) and are rare in \LedgerFive{} (\val{s19:second controller, reasoning on, Ledger+5: invalid replies}\%), whose requests contain the five preceding submissions. Each leaves the weights unchanged, uses no evaluation, and is followed by a new request with the same ledger, so that 500 valid updates take a median of \val{s19:second controller, reasoning on: replies used for 500 valid updates, median} replies and at most \val{s19:second controller, reasoning on: replies used for 500 valid updates, largest}. Three measurements describe what the repeated requests contribute. An invalid reply is as frequent after an update that raised the loss as after one that lowered it (\val{s19:second controller, reasoning on: invalid replies after an update that raised the loss}\% and \val{s19:second controller, reasoning on: invalid replies after an update that lowered the loss}\%). The \val{s19:second controller, reasoning on: valid updates directly after an invalid reply} valid updates that directly follow an invalid reply lower the loss in \val{s19:second controller, reasoning on: valid updates directly after an invalid reply that lower the loss}\% of cases, the other updates in \val{s19:second controller, reasoning on: other valid updates that lower the loss}\%. With replies counted in place of valid updates, the second controller is below a derivative-free method after 50 replies in \val{s19:second controller, Ledger, after 50 replies: paired comparisons with derivative-free methods won of 162} (\Ledger) and \val{s19:second controller, Ledger+5, after 50 replies: paired comparisons with derivative-free methods won of 162} (\LedgerFive) of the 162 comparisons and after 500 replies in \val{s19:second controller, Ledger, after 500 replies: paired comparisons with derivative-free methods won of 162} and \val{s19:second controller, Ledger+5, after 500 replies: paired comparisons with derivative-free methods won of 162}, against \val{s19:second controller, Ledger at Q=51: paired comparisons with derivative-free methods won of 162}, \val{s19:second controller, Ledger+5 at Q=51: paired comparisons with derivative-free methods won of 162}, \val{s19:second controller, Ledger at Q=501: paired comparisons with derivative-free methods won of 162}, and \val{s19:second controller, Ledger+5 at Q=501: paired comparisons with derivative-free methods won of 162} by valid updates; its best loss after 500 replies is \val{s19:geometric mean ratio of best loss after 500 replies, second controller over main controller} times that of the main controller after 500 replies, against \val{s19:geometric mean ratio of best loss after 500 updates, second controller over main controller} after 500 valid updates.

\paragraph{Order of the fields.}
The opening requests of every trajectory list the current point before the history, as in the main study, and \val{s19:second controller: updates produced by requests in the original order} valid updates of the 36 trajectories with the full interface come from such requests. Among them the second controller answers a rise with an exact return to the preceding vector in \val{s19:second controller, opening updates in the original order: exact returns after a rise} of \val{s19:second controller, opening updates in the original order: rises} cases (\val{s19:second controller, opening updates in the original order: exact return after a rise}\%); over the same numbers of opening updates the main controller does so in \val{s19:main controller, opening updates in the original order: exact returns after a rise} of \val{s19:main controller, opening updates in the original order: rises} (\val{s19:main controller, opening updates in the original order: exact return after a rise}\%). The pilot of Appendix~\ref{app:pilot} keeps the order of the main study for all 912 updates: its median step ratio inside single-weight streaks is \val{s18:median ratio of a step to the preceding step inside single-weight streaks}, with \val{s18:step ratios that equal one} of \val{s18:step ratios inside single-weight streaks} ratios equal to one and \val{s18:step ratios above one} above it, and it returns exactly after \val{s18:return rate after a rise}\% of its rises. The constant step and the rarity of exact returns are thus present under both orders.

\paragraph{Reasoning disabled.}
Without reasoning, \val{s19:second controller, reasoning off: trajectories with L 501 < L 1 of 36} of the 36 trajectories end below their initial loss, and the best loss after 500 updates is \val{s19:second controller: geometric mean ratio of best loss, reasoning off over reasoning on} times that with reasoning (95\% interval \val{s19:second controller, off over on: ratio interval, lower}--\val{s19:second controller, off over on: ratio interval, upper}; Table~\ref{tab:replicationbest} gives the factor for each target). The reasoning-off run is ahead in \val{s19:second controller: starts at which reasoning off reaches the lower best loss of 36} of the 36 trajectories. \val{s19:second controller, reasoning off: proposals identical to the current weights}\% of the valid replies return the current weights unchanged and \val{s19:second controller, reasoning off: proposals that revisit an earlier vector}\% an earlier vector, and \val{s19:second controller, reasoning off: updates that lower the loss}\% of the updates lower the loss. The reversal rate after a rise is \val{s19:second controller, reasoning off: reversal after a rise}\% over \val{s19:second controller, reasoning off: same-coordinate pairs after a rise} pairs and \val{s19:second controller, reasoning off: reversal after a fall}\% after a fall, and the median step ratio inside streaks stays at \val{s19:second controller, reasoning off: median ratio of a step to the preceding step in single-weight streaks}. The replies use a mean of \val{s19:second controller, reasoning off: output tokens per valid update} output tokens per valid update.

\paragraph{Interface variants.}
Table~\ref{tab:replicationvariants} repeats Table~\ref{tab:ablations} for the second controller. In every variant all 36 trajectories keep the ordering $L_{201}<L_{101}<L_1$, at most \val{s19:second controller, both removed: proposals identical to the current weights}\% of the replies return the current weights, and the reversal rate after a rise stays at \val{s19:second controller, minimal prompt: reversal after a rise}\% or above. The best loss after 200 updates is higher in each reduced interface, and the interval excludes one for the minimal prompt and with both aids removed.

Under the minimal prompt more updates lower the loss (\val{s19:second controller, minimal prompt: updates that lower the loss}\% against \val{s19:second controller, full interface: updates that lower the loss}\%) and the best loss is higher. Table~\ref{tab:replicationsteps} resolves the two. The updates become cautious: their median length falls from \val{s19:second controller, full interface: median length of a weight-changing update} to \val{s19:second controller, minimal prompt: median length of a weight-changing update}, \val{s19:second controller, minimal prompt: weight-changing updates that raise the loss}\% of them raise the loss, against \val{s19:second controller, full interface: weight-changing updates that raise the loss}\%, and an update that lowers the loss removes \val{s19:second controller, minimal prompt: median relative gain of a loss-lowering update}\% of it at the median, against \val{s19:second controller, full interface: median relative gain of a loss-lowering update}\%. They also leave the hidden layer: \val{s19:second controller, minimal prompt: weight-changing updates that change the output layer only}\% change output-layer weights only, against \val{s19:second controller, full interface: weight-changing updates that change the output layer only}\%. The two interfaces are level over the first 20 updates (ratio of best loss \val{s19:second controller, minimal prompt: geometric mean ratio of best loss to the full interface after 20 updates}) and separate afterwards (\val{s19:second controller, minimal prompt: geometric mean ratio of best loss to the full interface after 50 updates} after 50 updates, \val{s19:second controller, minimal prompt: geometric mean ratio of best loss to the full interface after 100 updates} after 100, \val{s19:second controller, minimal prompt: geometric mean ratio of best loss to the full interface} after 200). After the opening phase of 50 updates the full interface gains \val{s19:second controller, full interface: improvement after update 50, share of the initial loss}\% of the initial loss and the minimal prompt \val{s19:second controller, minimal prompt: improvement after update 50, share of the initial loss}\%; updates that change the hidden layer contribute \val{s19:second controller, full interface: improvement after update 50 from updates that change the hidden layer, share of the initial loss} and \val{s19:second controller, minimal prompt: improvement after update 50 from updates that change the hidden layer, share of the initial loss} points of these, which is most of the difference. The main controller shows the same shift in the updates that it still makes: under the minimal prompt their median length is \val{s15:Minimal prompt: median length of a weight-changing update} against \val{s15:Full interface: median length of a weight-changing update}, and \val{s15:Minimal prompt: weight-changing updates that change the output layer only}\% change the output layer only, against \val{s15:Full interface: weight-changing updates that change the output layer only}\%. The sentences that the minimal prompt omits include the two that name the hidden biases and the other layers as places for experiments (Appendix~\ref{app:request}), and under it both models make fewer and smaller experiments there. With reasoning disabled the second controller shows the same pattern more strongly: a median length of \val{s19:second controller, reasoning off: median length of a weight-changing update}, \val{s19:second controller, reasoning off: weight-changing updates that change the output layer only}\% of the updates on the output layer only, and \val{s19:second controller, reasoning off: weight-changing updates that lower the loss}\% of them lowering the loss, with a best loss \val{s19:second controller: geometric mean ratio of best loss, reasoning off over reasoning on} times that with reasoning. The check on step length separates the two models. For the second controller a doubled step is the best of the three in \val{s19:second controller, minimal prompt: of these, twice the step gives the lowest loss of half, executed and double}\% of the loss-lowering single-weight steps under the minimal prompt and a fourfold step is better still in \val{s19:second controller, minimal prompt: loss-lowering steps for which four times the step is better still}\%, against \val{s19:second controller, full interface: of these, twice the step gives the lowest loss of half, executed and double}\% and \val{s19:second controller, full interface: loss-lowering steps for which four times the step is better still}\% with the full interface over the same 200 updates: its shorter steps stop further short. For the main controller the doubled step is the best in \val{s15:Minimal prompt: of these, twice the step gives the lowest loss of half, executed and double}\% under the minimal prompt and in \val{s15:Full interface: of these, twice the step gives the lowest loss of half, executed and double}\% with the full interface, so its remaining steps are shorter without stopping short more often.

\begin{table}[h]
\caption{Interface variants of the second controller over 200 valid updates, 36 trajectories each, with the columns of Table~\ref{tab:ablations}.}
\label{tab:replicationvariants}
\begin{center}\small
\begin{tabular}{lcccccc}
\toprule
 & $L_{201}<L_1$ & Lower & Unchanged & \multicolumn{2}{c}{Reversal after} & Best loss \\
\cmidrule(lr){5-6}
Interface & (of 36) & (\%) & (\%) & rise (\%) & fall (\%) & ratio \\
\midrule
Full interface & 36 & 66.6 & 0.2 & 99.1 & 1.8 & 1 \\
No structural description & 36 & 71.6 & 0.2 & 98.1 & 1.4 & 1.16 [0.92, 1.50] \\
Minimal prompt & 36 & 81.0 & 0.7 & 97.7 & 1.7 & 1.48 [1.24, 1.84] \\
Both removed & 36 & 78.2 & 2.3 & 98.7 & 2.1 & 1.38 [1.13, 1.66] \\
 
\bottomrule
\end{tabular}
\end{center}
\end{table}

\begin{table}[h]
\caption{The updates that change the weights, for both controllers. ``Lower'' is the share of these updates that lower the loss, ``step'' their median Euclidean length, and ``output only'' the share that change none of the 16 weights of the hidden layer. ``Gain'' is the improvement of the best loss after update 50 in percent of the initial loss, as a mean over the 36 trajectories, with the part contributed by updates that change the hidden layer in parentheses.}
\label{tab:replicationsteps}
\begin{center}\small
\begin{tabular}{@{}lcccccccc@{}}
\toprule
 & \multicolumn{4}{c}{Main controller} & \multicolumn{4}{c}{Second controller} \\
\cmidrule(lr){2-5}\cmidrule(lr){6-9}
 & Lower & Step & Output & Gain & Lower & Step & Output & Gain \\
 & (\%) & & only (\%) & (hidden) & (\%) & & only (\%) & (hidden) \\
\midrule
\multicolumn{9}{l}{\emph{Interface variants, 200 updates}} \\
Full interface & 74.0 & 0.050 & 55.9 & 13.8 (5.3) & 66.7 & 0.100 & 62.7 & 13.4 (4.4) \\
No structural description & 73.3 & 0.041 & 52.5 & 12.1 (5.1) & 71.7 & 0.071 & 69.8 & 12.3 (2.8) \\
Minimal prompt & 65.4 & 0.028 & 73.4 & 7.2 (1.2) & 81.5 & 0.010 & 79.8 & 10.2 (1.5) \\
Both removed & 63.4 & 0.029 & 73.5 & 7.9 (1.0) & 80.1 & 0.010 & 80.9 & 8.3 (0.7) \\
\midrule
\multicolumn{9}{l}{\emph{Full interface, 500 updates}} \\
Reasoning enabled & 74.4 & 0.020 & 52.8 & 20.9 (8.5) & 64.4 & 0.070 & 61.9 & 21.5 (6.6) \\
Reasoning disabled & 59.9 & 0.025 & 73.5 & 11.4 (5.1) & 75.0 & 0.001 & 89.6 & 9.9 (1.9) \\
 
\bottomrule
\end{tabular}
\end{center}
\end{table}

\subsection{An earlier single trajectory}
\label{app:pilot}

Before the main experiments, the same request format was run with Qwen3.8-27B for one long trajectory. We report it as a pilot that extends the horizon of the second controller to 912 updates on one further target. Its initialization had been used repeatedly while the interface was developed (Appendix~\ref{app:request}).

\paragraph{Setting.}
The request has the content of the \Ledger{} condition (Appendix~\ref{app:interface}): the same protocol identifier, architecture and parameter-schema fields, weight-derived structural description, and complete numerical history. The system message is the one used in the main study except for the instructions on how to submit; the pilot's version also contains the sentence ``Do not keep revising a selected experiment indefinitely.'' Temperature (0.6) and reasoning effort (low) are unchanged. Table~\ref{tab:pilot} lists the differences. The target is a new draw of the nine-knot piecewise-linear construction of target~A (Appendix~\ref{app:objectives}), with the same standardization, noise level, 512 fixed adaptation examples, and 25-parameter network.

\begin{table}[h]
\caption{Differences between the pilot and the \Ledger{} condition of the main study.}
\label{tab:pilot}
\begin{center}
\begin{tabular}{lll}
\toprule
 & Main study (\Ledger) & Pilot \\
\midrule
Controller & DeepSeek-V4.1-Flash & Qwen3.8-27B, 4-bit quantized weights \\
Parameters & 552 billion (backbone) & 27.8 billion \\
Submission & final JSON message & required call of a \texttt{submit\_weights} tool \\
Output-token limit & none set & 16,384 \\
Request seed & $10^5s+T-1$ & none \\
Target & A, B, C & another draw of the construction of A \\
Initializations & six per target & one \\
Length & \Wn{} valid updates & 912 valid updates (928 replies) \\
\bottomrule
\end{tabular}
\end{center}
\end{table}

\begin{figure}[!htb]
\centering
\includegraphics[width=\linewidth]{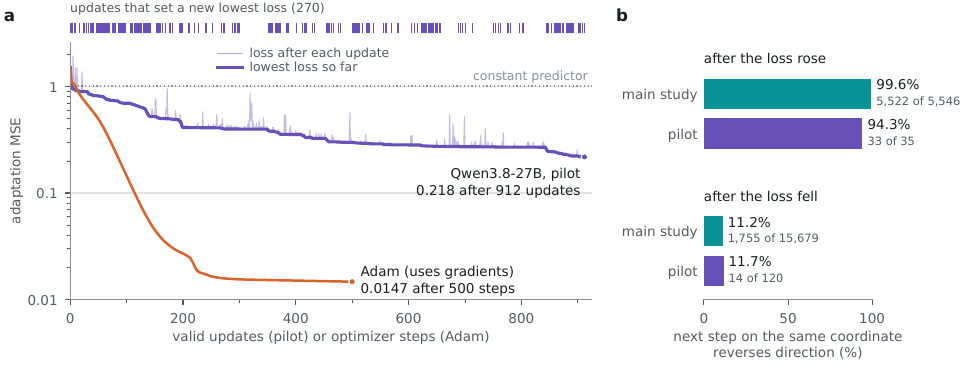}
\caption{Pilot trajectory of the second controller (Qwen3.8-27B, one trajectory). (a)~Adaptation loss over the 912 valid updates: the loss after each update (thin line) and the lowest loss so far (thick line). Ticks above the panel mark the 270 updates that set a new record. Adam, which uses gradients, starts from the same initial network; the dotted line is the constant predictor. (b)~Consecutive single-coordinate updates of the same coordinate: share in which the second step reverses the direction of the first, after a step that raised the loss and after a step that lowered it, for the main study (36 trajectories, Section~\ref{sec:contingent}) and for the pilot.}
\label{fig:pilot}
\end{figure}

\paragraph{Sustained reduction.}
Over 912 valid updates the adaptation loss falls from 1.540 to 0.218, a reduction of 85.8\% (Figure~\ref{fig:pilot}a). The constant predictor has loss 1.010 on this target, so the final network removes 78.4\% of the variance. Progress continues to the end of the run: 270 updates (29.6\%) set a new record under the tolerance in Eq.~(\ref{eq:record}), 112 of them in the second half and 52 after update 700, and the final state is the lowest evaluated loss. The loss is 0.299 after 500 valid updates and 0.271 after 700. Records are less frequent than in \Ledger{} (\val{s02:Ledger: record-setting fraction}\% of updates), and the controller changes a single coordinate in 42.2\% of its updates, against \val{s02:Ledger: single-coordinate update fraction}\%. Of the 912 updates, 520 lower the loss, 316 raise it, and 76 leave it unchanged.

As in the main study, a gradient method reaches a far lower loss. From the same initial network, Adam reaches 0.0147 with learning rate 0.03 and 0.0173 with learning rate 0.1 in 500 steps, where the pilot is at 0.299.

\paragraph{Direction changes follow the loss.}
The statistic of Section~\ref{sec:contingent} gives the same contrast for this controller (Figure~\ref{fig:pilot}b). After a single-coordinate step that raised the loss, the next step on the same coordinate reverses direction in 33 of 35 cases (94.3\%); after a step that lowered the loss, in 14 of 120 (11.7\%). The corresponding rates in the main study are \val{s06:reversal rate after a rise}\% and \val{s06:reversal rate after a fall}\%. Exact returns to the preceding vector follow 13 of 316 rises (4.1\%) and 1 of 519 falls (0.2\%). The counts are small, because one trajectory with fewer single-coordinate updates yields few such pairs.

\paragraph{Invalid replies and the end of the run.}
Sixteen of the 928 replies are invalid: 15 reach the output-token limit before a submission, and one submission is malformed. Each leaves the weights unchanged. Input length grows with the history, as in the main study; the last request has 241,562 input tokens, and the run ends at reply 928, when the complete history exceeds the model's context of 262,144 tokens; its requests are shorter per evaluated point than the longest of the replication, which reach that length after 500 updates. The run uses 118 million tokens in total, a mean of 123 thousand input and 7.1 thousand output tokens per valid update.

\paragraph{Data.}
The supplement contains the trajectories and reply records of the replication inside the windows above, the submitted vectors of its 400 intervention replies, and the record of the reply quoted above, with a script that recomputes every value of Section~\ref{sec:replication} and of this appendix. For the pilot it contains the 913 evaluated weight vectors with their recorded losses, the 928 reply records, the adaptation examples, the Adam reference curves, and a script that recomputes its values, including a replay of all 913 losses.

\clearpage
\section{Settings of related studies}
\label{app:settings}

Table~\ref{tab:settings} places the setting of this paper next to the studies discussed in Section~\ref{sec:related}: what the language model writes, which of its proposals take effect, what feedback it receives, which parameters are concerned, and how many sequential steps it takes.

\begin{table}[h]
\caption{How a language model is used to set numerical parameters. Entries for prior work follow the cited sources. In our setting the LLM writes the complete weight vector at every step, every valid proposal is executed, and the same loop runs for \Wn{} consecutive updates.}
\label{tab:settings}
\begin{center}\footnotesize
\begin{tabularx}{\linewidth}{@{}>{\raggedright\arraybackslash}p{2.25cm}>{\raggedright\arraybackslash}p{2.35cm}Y>{\raggedright\arraybackslash}p{2.6cm}>{\raggedright\arraybackslash}p{2.3cm}>{\raggedright\arraybackslash}p{2.05cm}@{}}
\toprule
Study & The LLM writes & Which proposals take effect & Feedback to the LLM & Parameters & Sequential LLM steps \\
\midrule
OPRO, linear regression \citep{yang2024} & Up to 8 candidate $(w,b)$ pairs per step & All are scored; the 20 best pairs stay in the prompt & Scores of earlier candidates & 2 coefficients of a linear model & Until the optimum is found \\\addlinespace
EvoLLM \citep{lange2024} & Mean of a search distribution & A population sampled around the mean is evaluated and ranked & Ranked, discretized population members & Policies with 16--40 parameters & Generations of an evolution strategy \\\addlinespace
Weight-space programming \citep{takehi2026} & Weights or weight edits toward a stated goal & Set by each experiment & Natural-language goal; tools and task feedback vary & Networks of 17,253 to 0.8 billion parameters & Set by each experiment \\\addlinespace
\citet{hu2026} & Localized weight edits; 1,023 values in the strongest result & Final checkpoint chosen on development feedback; the original weights may be kept & Development examples, generated responses, log-probabilities, activations & Edits inside language models of 0.8 and 9 billion parameters & At most 50 forward requests; iterative fitting of weights to a loss is excluded \\\addlinespace
WeightLoop, HypoLoop \citep{li2026weightloop,li2026hypoloop} & An update program, or an editing plan: which parameters to edit and how to fit them & Weight patches computed by a numerical solver and kept when validation accepts them & Measurements, prediction-error statistics, editing history & Small editable sets in pretrained scientific predictors (4 and 33 values in reported cases) & Successive rounds of experimental feedback \\\addlinespace
Reactive Optimizers \citep{bai2026} & Optimizer code, rewritten during a training run & The code computes every update from gradients & Training statistics gathered by analysis code that the agent also writes & Language and image-generation models & Code revisions within one training run \\\addlinespace
GradReason \citep{ruzbahani2026} & A program that computes new weights, once every ten epochs & Kept when a forward-only check on held-out images passes & Weight snapshots, epoch-mean gradients, validation metrics & Image classifiers of three architectures & One call per ten epochs of an 80-epoch recipe \\\addlinespace
\citet{salem2026} & Bounded edit actions on pretrained weights & Validated against a schema; candidates selected on a development set & Evaluation history, weight statistics, error summaries & Pretrained object detectors & LLM policies at budgets of 8 to 50 evaluations \\\addlinespace
Ours & Complete weight vector at every step & Every valid proposal, including loss increases; no selection or rollback & One scalar loss per evaluated weight vector & All 25 weights of a ReLU network & \Wn{} per trajectory \\
\bottomrule
\end{tabularx}
\end{center}
\end{table}

\end{document}